%% file: main.tex
\documentclass[11pt]{article}
\usepackage[preprint]{acl}
\usepackage{times}
\usepackage{latexsym}
\usepackage[T1]{fontenc}
\usepackage[utf8]{inputenc}
\usepackage{microtype}
\usepackage{inconsolata}
\usepackage{graphicx}
\usepackage{booktabs}
\usepackage{amsmath}
\usepackage{xcolor}
\input{claims.tex}
\newcommand{\cv}[1]{\ifcsname cv@#1\endcsname\csname cv@#1\endcsname\else\errmessage{Unbound claim: #1}\fi}
\newcommand{\cvn}[1]{\ifcsname cvn@#1\endcsname\csname cvn@#1\endcsname\else\errmessage{Unbound numerator: #1}\fi}
\newcommand{\cvd}[1]{\ifcsname cvd@#1\endcsname\csname cvd@#1\endcsname\else\errmessage{Unbound denominator: #1}\fi}
\newcommand{\cvlo}[1]{\ifcsname cvlo@#1\endcsname\csname cvlo@#1\endcsname\else\errmessage{Unbound CI low: #1}\fi}
\newcommand{\cvhi}[1]{\ifcsname cvhi@#1\endcsname\csname cvhi@#1\endcsname\else\errmessage{Unbound CI high: #1}\fi}
\renewcommand{\paragraph}[1]{\par\smallskip\noindent\textbf{#1}\hspace{0.4em}}

\newcommand{\buildmarker}[1]{\hypersetup{pdfkeywords={#1}}}
\buildmarker{conference-neutral-preprint}
\title{Shipped Cutoffs, Honest Writers: Auditing Released Text-Watermark\\ Detectors on Student Essays and Code}
\author{Ye Ye\\
  \normalfont\small\href{mailto:yy4820@nyu.edu}{\texttt{yy4820@nyu.edu}}
  \And
  Weicheng Wang\textsuperscript{*}\\
  \normalfont\small\href{mailto:weichengw95@gmail.com}{\texttt{weichengw95@gmail.com}}\\
  {\footnotesize\textsuperscript{*}Corresponding author}}
\begin{document}
\hypersetup{pdfauthor={Ye Ye, Weicheng Wang}}
\maketitle
\input{sec/abstract}
\input{sec/intro}
\input{sec/background}
\input{sec/design}
\input{sec/falsealarms}

\input{sec/misses}
\input{sec/related}
\input{sec/conclusion}
\label{lastbodypage}
\input{sec/limitations}
\input{sec/ethics}
\bibliography{refs}
\appendix
\input{sec/appendix}
\end{document}

%% file: claims.tex
\expandafter\def\csname cv@cl.codenet.HF3.clusters\endcsname{400}
\expandafter\def\csname cv@cl.codenet.HF3.p\endcsname{0.00050}
\expandafter\def\csname cv@cl.codenet.HF3.ratio\endcsname{9.7}
\expandafter\def\csname cvlo@cl.codenet.HF3.ratio\endcsname{8.5}
\expandafter\def\csname cvhi@cl.codenet.HF3.ratio\endcsname{11.0}
\expandafter\def\csname cv@cl.codenet.KGWX4.clusters\endcsname{400}
\expandafter\def\csname cv@cl.codenet.KGWX4.p\endcsname{0.00050}
\expandafter\def\csname cv@cl.codenet.KGWX4.ratio\endcsname{34.4}
\expandafter\def\csname cvlo@cl.codenet.KGWX4.ratio\endcsname{28.3}
\expandafter\def\csname cvhi@cl.codenet.KGWX4.ratio\endcsname{41.4}
\expandafter\def\csname cv@cl.codenet.MLEXP.clusters\endcsname{400}
\expandafter\def\csname cv@cl.codenet.MLEXP.p\endcsname{0.00050}
\expandafter\def\csname cv@cl.codenet.MLEXP.ratio\endcsname{11.2}
\expandafter\def\csname cvlo@cl.codenet.MLEXP.ratio\endcsname{6.9}
\expandafter\def\csname cvhi@cl.codenet.MLEXP.ratio\endcsname{16.0}
\expandafter\def\csname cv@cl.codenet.MLKGW4.clusters\endcsname{400}
\expandafter\def\csname cv@cl.codenet.MLKGW4.p\endcsname{0.00050}
\expandafter\def\csname cv@cl.codenet.MLKGW4.ratio\endcsname{199}
\expandafter\def\csname cvlo@cl.codenet.MLKGW4.ratio\endcsname{151}
\expandafter\def\csname cvhi@cl.codenet.MLKGW4.ratio\endcsname{258}
\expandafter\def\csname cv@cl.codenet.MLSYN.clusters\endcsname{400}
\expandafter\def\csname cv@cl.codenet.MLSYN.p\endcsname{0.94}
\expandafter\def\csname cv@cl.codenet.MLSYN.ratio\endcsname{0.97}
\expandafter\def\csname cvlo@cl.codenet.MLSYN.ratio\endcsname{0.93}
\expandafter\def\csname cvhi@cl.codenet.MLSYN.ratio\endcsname{1.0}
\expandafter\def\csname cv@cl.codenet.MLUNI4.clusters\endcsname{400}
\expandafter\def\csname cv@cl.codenet.MLUNI4.p\endcsname{0.00050}
\expandafter\def\csname cv@cl.codenet.MLUNI4.ratio\endcsname{1{,}740}
\expandafter\def\csname cvlo@cl.codenet.MLUNI4.ratio\endcsname{1{,}572}
\expandafter\def\csname cvhi@cl.codenet.MLUNI4.ratio\endcsname{1{,}920}
\expandafter\def\csname cv@cl.codenet.TBHF3.clusters\endcsname{400}
\expandafter\def\csname cv@cl.codenet.TBHF3.p\endcsname{0.99}
\expandafter\def\csname cv@cl.codenet.TBHF3.ratio\endcsname{0.78}
\expandafter\def\csname cvlo@cl.codenet.TBHF3.ratio\endcsname{0.61}
\expandafter\def\csname cvhi@cl.codenet.TBHF3.ratio\endcsname{0.94}
\expandafter\def\csname cv@cl.codenet.UNI6.clusters\endcsname{400}
\expandafter\def\csname cv@cl.codenet.UNI6.p\endcsname{0.00050}
\expandafter\def\csname cv@cl.codenet.UNI6.ratio\endcsname{48{,}222{,}243}
\expandafter\def\csname cvlo@cl.codenet.UNI6.ratio\endcsname{42{,}801{,}474}
\expandafter\def\csname cvhi@cl.codenet.UNI6.ratio\endcsname{53{,}901{,}156}
\expandafter\def\csname cv@cl.persuade.HF3.clusters\endcsname{15}
\expandafter\def\csname cv@cl.persuade.HF3.p\endcsname{0.00050}
\expandafter\def\csname cv@cl.persuade.HF3.ratio\endcsname{5.3}
\expandafter\def\csname cvlo@cl.persuade.HF3.ratio\endcsname{4.3}
\expandafter\def\csname cvhi@cl.persuade.HF3.ratio\endcsname{6.4}
\expandafter\def\csname cv@cl.persuade.KGWX4.clusters\endcsname{15}
\expandafter\def\csname cv@cl.persuade.KGWX4.p\endcsname{0.00050}
\expandafter\def\csname cv@cl.persuade.KGWX4.ratio\endcsname{98.0}
\expandafter\def\csname cvlo@cl.persuade.KGWX4.ratio\endcsname{65.4}
\expandafter\def\csname cvhi@cl.persuade.KGWX4.ratio\endcsname{142}
\expandafter\def\csname cv@cl.persuade.MLEXP.clusters\endcsname{15}
\expandafter\def\csname cv@cl.persuade.MLEXP.p\endcsname{0.11}
\expandafter\def\csname cv@cl.persuade.MLEXP.ratio\endcsname{1.5}
\expandafter\def\csname cvlo@cl.persuade.MLEXP.ratio\endcsname{0.75}
\expandafter\def\csname cvhi@cl.persuade.MLEXP.ratio\endcsname{2.5}
\expandafter\def\csname cv@cl.persuade.MLKGW4.clusters\endcsname{15}
\expandafter\def\csname cv@cl.persuade.MLKGW4.p\endcsname{0.00050}
\expandafter\def\csname cv@cl.persuade.MLKGW4.ratio\endcsname{20.6}
\expandafter\def\csname cvlo@cl.persuade.MLKGW4.ratio\endcsname{15.6}
\expandafter\def\csname cvhi@cl.persuade.MLKGW4.ratio\endcsname{26.0}
\expandafter\def\csname cv@cl.persuade.MLSYN.clusters\endcsname{15}
\expandafter\def\csname cv@cl.persuade.MLSYN.p\endcsname{0.93}
\expandafter\def\csname cv@cl.persuade.MLSYN.ratio\endcsname{0.79}
\expandafter\def\csname cvlo@cl.persuade.MLSYN.ratio\endcsname{0.58}
\expandafter\def\csname cvhi@cl.persuade.MLSYN.ratio\endcsname{1.1}
\expandafter\def\csname cv@cl.persuade.MLUNI4.clusters\endcsname{15}
\expandafter\def\csname cv@cl.persuade.MLUNI4.p\endcsname{0.00050}
\expandafter\def\csname cv@cl.persuade.MLUNI4.ratio\endcsname{1{,}394}
\expandafter\def\csname cvlo@cl.persuade.MLUNI4.ratio\endcsname{1{,}111}
\expandafter\def\csname cvhi@cl.persuade.MLUNI4.ratio\endcsname{1{,}661}
\expandafter\def\csname cv@cl.persuade.TBHF3.clusters\endcsname{15}
\expandafter\def\csname cv@cl.persuade.TBHF3.p\endcsname{1.00}
\expandafter\def\csname cv@cl.persuade.TBHF3.ratio\endcsname{0.82}
\expandafter\def\csname cvlo@cl.persuade.TBHF3.ratio\endcsname{0.71}
\expandafter\def\csname cvhi@cl.persuade.TBHF3.ratio\endcsname{0.93}
\expandafter\def\csname cv@cl.persuade.UNI6.clusters\endcsname{15}
\expandafter\def\csname cv@cl.persuade.UNI6.p\endcsname{0.00050}
\expandafter\def\csname cv@cl.persuade.UNI6.ratio\endcsname{6{,}461{,}359}
\expandafter\def\csname cvlo@cl.persuade.UNI6.ratio\endcsname{4{,}473{,}420}
\expandafter\def\csname cvhi@cl.persuade.UNI6.ratio\endcsname{8{,}408{,}637}
\expandafter\def\csname cv@d.arxiv.excl\endcsname{38}
\expandafter\def\csname cv@d.arxiv.medtok\endcsname{178}
\expandafter\def\csname cv@d.arxiv.n\endcsname{4{,}962}
\expandafter\def\csname cv@d.arxiv.trunc\endcsname{0}
\expandafter\def\csname cv@d.boot\endcsname{10{,}000}
\expandafter\def\csname cv@d.class\endcsname{30}
\expandafter\def\csname cv@d.codenet.excl\endcsname{471}
\expandafter\def\csname cv@d.codenet.medtok\endcsname{124}
\expandafter\def\csname cv@d.codenet.n\endcsname{5{,}368}
\expandafter\def\csname cv@d.codenet.problems\endcsname{400}
\expandafter\def\csname cv@d.codenet.raw\endcsname{5{,}839}
\expandafter\def\csname cv@d.codenet.trunc\endcsname{63}
\expandafter\def\csname cv@d.codenet.year_last\endcsname{2{,}020}
\expandafter\def\csname cv@d.ellipse.excl\endcsname{1}
\expandafter\def\csname cv@d.ellipse.medtok\endcsname{449}
\expandafter\def\csname cv@d.ellipse.n\endcsname{5{,}719}
\expandafter\def\csname cv@d.ellipse.overlap\endcsname{762}
\expandafter\def\csname cv@d.ellipse.trunc\endcsname{154}
\expandafter\def\csname cv@d.ep_de.excl\endcsname{0}
\expandafter\def\csname cv@d.ep_de.medtok\endcsname{365}
\expandafter\def\csname cv@d.ep_de.n\endcsname{1{,}000}
\expandafter\def\csname cv@d.ep_de.trunc\endcsname{0}
\expandafter\def\csname cv@d.ep_en.excl\endcsname{0}
\expandafter\def\csname cv@d.ep_en.medtok\endcsname{236}
\expandafter\def\csname cv@d.ep_en.n\endcsname{1{,}000}
\expandafter\def\csname cv@d.ep_en.trunc\endcsname{0}
\expandafter\def\csname cv@d.ep_es.excl\endcsname{0}
\expandafter\def\csname cv@d.ep_es.medtok\endcsname{326}
\expandafter\def\csname cv@d.ep_es.n\endcsname{1{,}000}
\expandafter\def\csname cv@d.ep_es.trunc\endcsname{0}
\expandafter\def\csname cv@d.ep_fi.excl\endcsname{0}
\expandafter\def\csname cv@d.ep_fi.medtok\endcsname{468}
\expandafter\def\csname cv@d.ep_fi.n\endcsname{1{,}000}
\expandafter\def\csname cv@d.ep_fi.trunc\endcsname{1}
\expandafter\def\csname cv@d.ep_fr.excl\endcsname{0}
\expandafter\def\csname cv@d.ep_fr.medtok\endcsname{350}
\expandafter\def\csname cv@d.ep_fr.n\endcsname{1{,}000}
\expandafter\def\csname cv@d.ep_fr.trunc\endcsname{0}
\expandafter\def\csname cv@d.ep_it.excl\endcsname{0}
\expandafter\def\csname cv@d.ep_it.medtok\endcsname{365}
\expandafter\def\csname cv@d.ep_it.n\endcsname{1{,}000}
\expandafter\def\csname cv@d.ep_it.trunc\endcsname{0}
\expandafter\def\csname cv@d.fedreg.excl\endcsname{0}
\expandafter\def\csname cv@d.fedreg.medtok\endcsname{110}
\expandafter\def\csname cv@d.fedreg.n\endcsname{2{,}859}
\expandafter\def\csname cv@d.fedreg.trunc\endcsname{0}
\expandafter\def\csname cv@d.keys\endcsname{20}
\expandafter\def\csname cv@d.keys_exp\endcsname{5}
\expandafter\def\csname cv@d.maxtok\endcsname{1{,}024}
\expandafter\def\csname cv@d.minpairs\endcsname{200}
\expandafter\def\csname cv@d.mintok\endcsname{30}
\expandafter\def\csname cv@d.ngram\endcsname{4}
\expandafter\def\csname cv@d.null_n\endcsname{20{,}000}
\expandafter\def\csname cv@d.para_n\endcsname{50}
\expandafter\def\csname cv@d.persuade.ELL\endcsname{2{,}244}
\expandafter\def\csname cv@d.persuade.excl\endcsname{0}
\expandafter\def\csname cv@d.persuade.medtok\endcsname{433}
\expandafter\def\csname cv@d.persuade.n\endcsname{25{,}993}
\expandafter\def\csname cv@d.persuade.nonELL\endcsname{22{,}451}
\expandafter\def\csname cv@d.persuade.prompts\endcsname{15}
\expandafter\def\csname cv@d.persuade.trunc\endcsname{648}
\expandafter\def\csname cv@d.persuade.unknown\endcsname{1{,}298}
\expandafter\def\csname cv@d.pos_per_genre\endcsname{150}
\expandafter\def\csname cv@d.vocab\endcsname{151{,}936}
\expandafter\def\csname cv@d.wiki.excl\endcsname{0}
\expandafter\def\csname cv@d.wiki.medtok\endcsname{1{,}024}
\expandafter\def\csname cv@d.wiki.n\endcsname{2{,}996}
\expandafter\def\csname cv@d.wiki.trunc\endcsname{2{,}834}
\expandafter\def\csname cv@ext1.merged\endcsname{21.6}
\expandafter\def\csname cv@ext1.parity.mismatch\endcsname{0}
\expandafter\def\csname cv@ext1.parity.n\endcsname{500}
\expandafter\def\csname cv@g0.hf_noop.identical\endcsname{40{,}000}
\expandafter\def\csname cv@g0.hf_noop.n\endcsname{40{,}000}
\expandafter\def\csname cv@g0.null.pass\endcsname{30}
\expandafter\def\csname cv@g0.null.total\endcsname{30}
\expandafter\def\csname cv@g0.null200.HF3.fpr\endcsname{0.17}
\expandafter\def\csname cvn@g0.null200.HF3.fpr\endcsname{33}
\expandafter\def\csname cvd@g0.null200.HF3.fpr\endcsname{20{,}000}
\expandafter\def\csname cv@g0.null200.HF3.r0\endcsname{0.15}
\expandafter\def\csname cv@g0.null200.MLSYN.fpr\endcsname{0.10}
\expandafter\def\csname cvn@g0.null200.MLSYN.fpr\endcsname{19}
\expandafter\def\csname cvd@g0.null200.MLSYN.fpr\endcsname{20{,}000}
\expandafter\def\csname cv@g0.null200.MLSYN.r0\endcsname{0.11}
\expandafter\def\csname cv@g0.null200.SYNF.fpr\endcsname{0.10}
\expandafter\def\csname cvn@g0.null200.SYNF.fpr\endcsname{19}
\expandafter\def\csname cvd@g0.null200.SYNF.fpr\endcsname{20{,}000}
\expandafter\def\csname cv@g0.null200.SYNF.r0\endcsname{0.100}
\expandafter\def\csname cv@g0.null500.HF3.fpr\endcsname{0.21}
\expandafter\def\csname cvn@g0.null500.HF3.fpr\endcsname{42}
\expandafter\def\csname cvd@g0.null500.HF3.fpr\endcsname{20{,}000}
\expandafter\def\csname cv@g0.null500.HF3.r0\endcsname{0.18}
\expandafter\def\csname cv@g0.null500.MLSYN.fpr\endcsname{0.01}
\expandafter\def\csname cvn@g0.null500.MLSYN.fpr\endcsname{1}
\expandafter\def\csname cvd@g0.null500.MLSYN.fpr\endcsname{20{,}000}
\expandafter\def\csname cv@g0.null500.MLSYN.r0\endcsname{0.0081}
\expandafter\def\csname cv@g0.null500.SYNF.fpr\endcsname{0.06}
\expandafter\def\csname cvn@g0.null500.SYNF.fpr\endcsname{11}
\expandafter\def\csname cvd@g0.null500.SYNF.fpr\endcsname{20{,}000}
\expandafter\def\csname cv@g0.null500.SYNF.r0\endcsname{0.100}
\expandafter\def\csname cv@g0.parity.checks\endcsname{6{,}000}
\expandafter\def\csname cv@g0.parity.mismatch\endcsname{0}
\expandafter\def\csname cv@g0.pos.min_tpr\endcsname{100}
\expandafter\def\csname cv@g0.pos.n\endcsname{60}
\expandafter\def\csname cv@g0s.cells\endcsname{34}
\expandafter\def\csname cv@g0s.mlsyn60.E0\endcsname{1{,}021}
\expandafter\def\csname cv@g0s.mlsyn60.O\endcsname{874}
\expandafter\def\csname cv@g0s.pass\endcsname{33}
\expandafter\def\csname cv@h.arxiv.HF3.anykey\endcsname{13.9}
\expandafter\def\csname cvn@h.arxiv.HF3.anykey\endcsname{690}
\expandafter\def\csname cvd@h.arxiv.HF3.anykey\endcsname{4{,}962}
\expandafter\def\csname cv@h.arxiv.HF3.class30\endcsname{21.2}
\expandafter\def\csname cv@h.arxiv.HF3.def\endcsname{0.28}
\expandafter\def\csname cvn@h.arxiv.HF3.def\endcsname{14}
\expandafter\def\csname cvd@h.arxiv.HF3.def\endcsname{4{,}962}
\expandafter\def\csname cv@h.arxiv.HF3.ka\endcsname{0.79}
\expandafter\def\csname cvd@h.arxiv.HF3.ka\endcsname{4{,}962}
\expandafter\def\csname cvlo@h.arxiv.HF3.ka\endcsname{0.73}
\expandafter\def\csname cvhi@h.arxiv.HF3.ka\endcsname{0.85}
\expandafter\def\csname cv@h.arxiv.HF3.keys\endcsname{20}
\expandafter\def\csname cv@h.arxiv.HF3.n\endcsname{4{,}962}
\expandafter\def\csname cv@h.arxiv.HF3.nominal\endcsname{0.13}
\expandafter\def\csname cv@h.arxiv.HF3.p\endcsname{<0.0001}
\expandafter\def\csname cv@h.arxiv.HF3.per10k\endcsname{79}
\expandafter\def\csname cvd@h.arxiv.HF3.per10k\endcsname{4{,}962}
\expandafter\def\csname cv@h.arxiv.HF3.persist\endcsname{0.0}
\expandafter\def\csname cvn@h.arxiv.HF3.persist\endcsname{0}
\expandafter\def\csname cvd@h.arxiv.HF3.persist\endcsname{690}
\expandafter\def\csname cv@h.arxiv.HF3.ratio\endcsname{4.2}
\expandafter\def\csname cvlo@h.arxiv.HF3.ratio\endcsname{3.9}
\expandafter\def\csname cvhi@h.arxiv.HF3.ratio\endcsname{4.5}
\expandafter\def\csname cv@h.arxiv.KGWX4.anykey\endcsname{0.18}
\expandafter\def\csname cvn@h.arxiv.KGWX4.anykey\endcsname{9}
\expandafter\def\csname cvd@h.arxiv.KGWX4.anykey\endcsname{4{,}962}
\expandafter\def\csname cv@h.arxiv.KGWX4.class30\endcsname{5.3}
\expandafter\def\csname cv@h.arxiv.KGWX4.def\endcsname{0.18}
\expandafter\def\csname cvn@h.arxiv.KGWX4.def\endcsname{9}
\expandafter\def\csname cvd@h.arxiv.KGWX4.def\endcsname{4{,}962}
\expandafter\def\csname cv@h.arxiv.KGWX4.ka\endcsname{0.18}
\expandafter\def\csname cvd@h.arxiv.KGWX4.ka\endcsname{4{,}962}
\expandafter\def\csname cvlo@h.arxiv.KGWX4.ka\endcsname{0.081}
\expandafter\def\csname cvhi@h.arxiv.KGWX4.ka\endcsname{0.30}
\expandafter\def\csname cv@h.arxiv.KGWX4.keys\endcsname{1}
\expandafter\def\csname cv@h.arxiv.KGWX4.n\endcsname{4{,}962}
\expandafter\def\csname cv@h.arxiv.KGWX4.nominal\endcsname{0.0032}
\expandafter\def\csname cv@h.arxiv.KGWX4.p\endcsname{<0.0001}
\expandafter\def\csname cv@h.arxiv.KGWX4.per10k\endcsname{18}
\expandafter\def\csname cvd@h.arxiv.KGWX4.per10k\endcsname{4{,}962}
\expandafter\def\csname cv@h.arxiv.KGWX4.persist\endcsname{100.0}
\expandafter\def\csname cvn@h.arxiv.KGWX4.persist\endcsname{9}
\expandafter\def\csname cvd@h.arxiv.KGWX4.persist\endcsname{9}
\expandafter\def\csname cv@h.arxiv.KGWX4.ratio\endcsname{26.1}
\expandafter\def\csname cvlo@h.arxiv.KGWX4.ratio\endcsname{11.5}
\expandafter\def\csname cvhi@h.arxiv.KGWX4.ratio\endcsname{43.8}
\expandafter\def\csname cv@h.arxiv.KGWX4nd.anykey\endcsname{0.32}
\expandafter\def\csname cvn@h.arxiv.KGWX4nd.anykey\endcsname{16}
\expandafter\def\csname cvd@h.arxiv.KGWX4nd.anykey\endcsname{4{,}962}
\expandafter\def\csname cv@h.arxiv.KGWX4nd.class30\endcsname{9.2}
\expandafter\def\csname cv@h.arxiv.KGWX4nd.def\endcsname{0.32}
\expandafter\def\csname cvn@h.arxiv.KGWX4nd.def\endcsname{16}
\expandafter\def\csname cvd@h.arxiv.KGWX4nd.def\endcsname{4{,}962}
\expandafter\def\csname cv@h.arxiv.KGWX4nd.ka\endcsname{0.32}
\expandafter\def\csname cvd@h.arxiv.KGWX4nd.ka\endcsname{4{,}962}
\expandafter\def\csname cvlo@h.arxiv.KGWX4nd.ka\endcsname{0.18}
\expandafter\def\csname cvhi@h.arxiv.KGWX4nd.ka\endcsname{0.48}
\expandafter\def\csname cv@h.arxiv.KGWX4nd.keys\endcsname{1}
\expandafter\def\csname cv@h.arxiv.KGWX4nd.n\endcsname{4{,}962}
\expandafter\def\csname cv@h.arxiv.KGWX4nd.nominal\endcsname{0.0032}
\expandafter\def\csname cv@h.arxiv.KGWX4nd.p\endcsname{<0.0001}
\expandafter\def\csname cv@h.arxiv.KGWX4nd.per10k\endcsname{32}
\expandafter\def\csname cvd@h.arxiv.KGWX4nd.per10k\endcsname{4{,}962}
\expandafter\def\csname cv@h.arxiv.KGWX4nd.persist\endcsname{100.0}
\expandafter\def\csname cvn@h.arxiv.KGWX4nd.persist\endcsname{16}
\expandafter\def\csname cvd@h.arxiv.KGWX4nd.persist\endcsname{16}
\expandafter\def\csname cv@h.arxiv.KGWX4nd.ratio\endcsname{46.8}
\expandafter\def\csname cvlo@h.arxiv.KGWX4nd.ratio\endcsname{26.2}
\expandafter\def\csname cvhi@h.arxiv.KGWX4nd.ratio\endcsname{70.4}
\expandafter\def\csname cv@h.arxiv.MLEXP.anykey\endcsname{0.06}
\expandafter\def\csname cvn@h.arxiv.MLEXP.anykey\endcsname{3}
\expandafter\def\csname cvd@h.arxiv.MLEXP.anykey\endcsname{4{,}962}
\expandafter\def\csname cv@h.arxiv.MLEXP.class30\endcsname{0.36}
\expandafter\def\csname cv@h.arxiv.MLEXP.def\endcsname{0.0}
\expandafter\def\csname cvn@h.arxiv.MLEXP.def\endcsname{0}
\expandafter\def\csname cvd@h.arxiv.MLEXP.def\endcsname{4{,}962}
\expandafter\def\csname cv@h.arxiv.MLEXP.ka\endcsname{0.012}
\expandafter\def\csname cvd@h.arxiv.MLEXP.ka\endcsname{4{,}962}
\expandafter\def\csname cvlo@h.arxiv.MLEXP.ka\endcsname{0}
\expandafter\def\csname cvhi@h.arxiv.MLEXP.ka\endcsname{0.028}
\expandafter\def\csname cv@h.arxiv.MLEXP.keys\endcsname{5}
\expandafter\def\csname cv@h.arxiv.MLEXP.n\endcsname{4{,}962}
\expandafter\def\csname cv@h.arxiv.MLEXP.nominal\endcsname{0.010}
\expandafter\def\csname cv@h.arxiv.MLEXP.p\endcsname{0.42}
\expandafter\def\csname cv@h.arxiv.MLEXP.per10k\endcsname{1}
\expandafter\def\csname cvd@h.arxiv.MLEXP.per10k\endcsname{4{,}962}
\expandafter\def\csname cv@h.arxiv.MLEXP.persist\endcsname{0.0}
\expandafter\def\csname cvn@h.arxiv.MLEXP.persist\endcsname{0}
\expandafter\def\csname cvd@h.arxiv.MLEXP.persist\endcsname{3}
\expandafter\def\csname cv@h.arxiv.MLEXP.ratio\endcsname{1.2}
\expandafter\def\csname cvlo@h.arxiv.MLEXP.ratio\endcsname{0}
\expandafter\def\csname cvhi@h.arxiv.MLEXP.ratio\endcsname{2.8}
\expandafter\def\csname cv@h.arxiv.MLKGW4.anykey\endcsname{0.97}
\expandafter\def\csname cvn@h.arxiv.MLKGW4.anykey\endcsname{48}
\expandafter\def\csname cvd@h.arxiv.MLKGW4.anykey\endcsname{4{,}962}
\expandafter\def\csname cv@h.arxiv.MLKGW4.class30\endcsname{1.6}
\expandafter\def\csname cv@h.arxiv.MLKGW4.def\endcsname{0.04}
\expandafter\def\csname cvn@h.arxiv.MLKGW4.def\endcsname{2}
\expandafter\def\csname cvd@h.arxiv.MLKGW4.def\endcsname{4{,}962}
\expandafter\def\csname cv@h.arxiv.MLKGW4.ka\endcsname{0.053}
\expandafter\def\csname cvd@h.arxiv.MLKGW4.ka\endcsname{4{,}962}
\expandafter\def\csname cvlo@h.arxiv.MLKGW4.ka\endcsname{0.038}
\expandafter\def\csname cvhi@h.arxiv.MLKGW4.ka\endcsname{0.070}
\expandafter\def\csname cv@h.arxiv.MLKGW4.keys\endcsname{20}
\expandafter\def\csname cv@h.arxiv.MLKGW4.n\endcsname{4{,}962}
\expandafter\def\csname cv@h.arxiv.MLKGW4.nominal\endcsname{0.0032}
\expandafter\def\csname cv@h.arxiv.MLKGW4.p\endcsname{<0.0001}
\expandafter\def\csname cv@h.arxiv.MLKGW4.per10k\endcsname{5}
\expandafter\def\csname cvd@h.arxiv.MLKGW4.per10k\endcsname{4{,}962}
\expandafter\def\csname cv@h.arxiv.MLKGW4.persist\endcsname{0.0}
\expandafter\def\csname cvn@h.arxiv.MLKGW4.persist\endcsname{0}
\expandafter\def\csname cvd@h.arxiv.MLKGW4.persist\endcsname{48}
\expandafter\def\csname cv@h.arxiv.MLKGW4.ratio\endcsname{19.0}
\expandafter\def\csname cvlo@h.arxiv.MLKGW4.ratio\endcsname{13.6}
\expandafter\def\csname cvhi@h.arxiv.MLKGW4.ratio\endcsname{24.7}
\expandafter\def\csname cv@h.arxiv.MLSYN.anykey\endcsname{11.3}
\expandafter\def\csname cvn@h.arxiv.MLSYN.anykey\endcsname{559}
\expandafter\def\csname cvd@h.arxiv.MLSYN.anykey\endcsname{4{,}962}
\expandafter\def\csname cv@h.arxiv.MLSYN.class30\endcsname{22.0}
\expandafter\def\csname cv@h.arxiv.MLSYN.def\endcsname{0.77}
\expandafter\def\csname cvn@h.arxiv.MLSYN.def\endcsname{38}
\expandafter\def\csname cvd@h.arxiv.MLSYN.def\endcsname{4{,}962}
\expandafter\def\csname cv@h.arxiv.MLSYN.ka\endcsname{0.83}
\expandafter\def\csname cvd@h.arxiv.MLSYN.ka\endcsname{4{,}962}
\expandafter\def\csname cvlo@h.arxiv.MLSYN.ka\endcsname{0.75}
\expandafter\def\csname cvhi@h.arxiv.MLSYN.ka\endcsname{0.90}
\expandafter\def\csname cv@h.arxiv.MLSYN.keys\endcsname{20}
\expandafter\def\csname cv@h.arxiv.MLSYN.n\endcsname{4{,}962}
\expandafter\def\csname cv@h.arxiv.MLSYN.p\endcsname{1.00}
\expandafter\def\csname cv@h.arxiv.MLSYN.per10k\endcsname{83}
\expandafter\def\csname cvd@h.arxiv.MLSYN.per10k\endcsname{4{,}962}
\expandafter\def\csname cv@h.arxiv.MLSYN.persist\endcsname{0.0}
\expandafter\def\csname cvn@h.arxiv.MLSYN.persist\endcsname{0}
\expandafter\def\csname cvd@h.arxiv.MLSYN.persist\endcsname{559}
\expandafter\def\csname cv@h.arxiv.MLSYN.ratio\endcsname{0.90}
\expandafter\def\csname cvlo@h.arxiv.MLSYN.ratio\endcsname{0.84}
\expandafter\def\csname cvhi@h.arxiv.MLSYN.ratio\endcsname{0.97}
\expandafter\def\csname cv@h.arxiv.MLUNI4.anykey\endcsname{15.2}
\expandafter\def\csname cvn@h.arxiv.MLUNI4.anykey\endcsname{753}
\expandafter\def\csname cvd@h.arxiv.MLUNI4.anykey\endcsname{4{,}962}
\expandafter\def\csname cv@h.arxiv.MLUNI4.class30\endcsname{25.0}
\expandafter\def\csname cv@h.arxiv.MLUNI4.def\endcsname{0.73}
\expandafter\def\csname cvn@h.arxiv.MLUNI4.def\endcsname{36}
\expandafter\def\csname cvd@h.arxiv.MLUNI4.def\endcsname{4{,}962}
\expandafter\def\csname cv@h.arxiv.MLUNI4.ka\endcsname{0.95}
\expandafter\def\csname cvd@h.arxiv.MLUNI4.ka\endcsname{4{,}962}
\expandafter\def\csname cvlo@h.arxiv.MLUNI4.ka\endcsname{0.88}
\expandafter\def\csname cvhi@h.arxiv.MLUNI4.ka\endcsname{1.0}
\expandafter\def\csname cv@h.arxiv.MLUNI4.keys\endcsname{20}
\expandafter\def\csname cv@h.arxiv.MLUNI4.n\endcsname{4{,}962}
\expandafter\def\csname cv@h.arxiv.MLUNI4.nominal\endcsname{0.0032}
\expandafter\def\csname cv@h.arxiv.MLUNI4.p\endcsname{<0.0001}
\expandafter\def\csname cv@h.arxiv.MLUNI4.per10k\endcsname{95}
\expandafter\def\csname cvd@h.arxiv.MLUNI4.per10k\endcsname{4{,}962}
\expandafter\def\csname cv@h.arxiv.MLUNI4.persist\endcsname{0.0}
\expandafter\def\csname cvn@h.arxiv.MLUNI4.persist\endcsname{0}
\expandafter\def\csname cvd@h.arxiv.MLUNI4.persist\endcsname{753}
\expandafter\def\csname cv@h.arxiv.MLUNI4.ratio\endcsname{339}
\expandafter\def\csname cvlo@h.arxiv.MLUNI4.ratio\endcsname{314}
\expandafter\def\csname cvhi@h.arxiv.MLUNI4.ratio\endcsname{365}
\expandafter\def\csname cv@h.arxiv.SYNF.anykey\endcsname{1.6}
\expandafter\def\csname cvn@h.arxiv.SYNF.anykey\endcsname{77}
\expandafter\def\csname cvd@h.arxiv.SYNF.anykey\endcsname{4{,}962}
\expandafter\def\csname cv@h.arxiv.SYNF.class30\endcsname{2.3}
\expandafter\def\csname cv@h.arxiv.SYNF.def\endcsname{0.08}
\expandafter\def\csname cvn@h.arxiv.SYNF.def\endcsname{4}
\expandafter\def\csname cvd@h.arxiv.SYNF.def\endcsname{4{,}962}
\expandafter\def\csname cv@h.arxiv.SYNF.ka\endcsname{0.078}
\expandafter\def\csname cvd@h.arxiv.SYNF.ka\endcsname{4{,}962}
\expandafter\def\csname cvlo@h.arxiv.SYNF.ka\endcsname{0.061}
\expandafter\def\csname cvhi@h.arxiv.SYNF.ka\endcsname{0.095}
\expandafter\def\csname cv@h.arxiv.SYNF.keys\endcsname{20}
\expandafter\def\csname cv@h.arxiv.SYNF.n\endcsname{4{,}962}
\expandafter\def\csname cv@h.arxiv.SYNF.nominal\endcsname{0.10}
\expandafter\def\csname cv@h.arxiv.SYNF.p\endcsname{0.98}
\expandafter\def\csname cv@h.arxiv.SYNF.per10k\endcsname{8}
\expandafter\def\csname cvd@h.arxiv.SYNF.per10k\endcsname{4{,}962}
\expandafter\def\csname cv@h.arxiv.SYNF.persist\endcsname{0.0}
\expandafter\def\csname cvn@h.arxiv.SYNF.persist\endcsname{0}
\expandafter\def\csname cvd@h.arxiv.SYNF.persist\endcsname{77}
\expandafter\def\csname cv@h.arxiv.SYNF.ratio\endcsname{0.82}
\expandafter\def\csname cvlo@h.arxiv.SYNF.ratio\endcsname{0.65}
\expandafter\def\csname cvhi@h.arxiv.SYNF.ratio\endcsname{1.00}
\expandafter\def\csname cv@h.arxiv.SYNF4.anykey\endcsname{0.14}
\expandafter\def\csname cvn@h.arxiv.SYNF4.anykey\endcsname{7}
\expandafter\def\csname cvd@h.arxiv.SYNF4.anykey\endcsname{4{,}962}
\expandafter\def\csname cv@h.arxiv.SYNF4.class30\endcsname{0.21}
\expandafter\def\csname cv@h.arxiv.SYNF4.def\endcsname{0.02}
\expandafter\def\csname cvn@h.arxiv.SYNF4.def\endcsname{1}
\expandafter\def\csname cvd@h.arxiv.SYNF4.def\endcsname{4{,}962}
\expandafter\def\csname cv@h.arxiv.SYNF4.ka\endcsname{0.0071}
\expandafter\def\csname cvd@h.arxiv.SYNF4.ka\endcsname{4{,}962}
\expandafter\def\csname cvlo@h.arxiv.SYNF4.ka\endcsname{0.0020}
\expandafter\def\csname cvhi@h.arxiv.SYNF4.ka\endcsname{0.013}
\expandafter\def\csname cv@h.arxiv.SYNF4.keys\endcsname{20}
\expandafter\def\csname cv@h.arxiv.SYNF4.n\endcsname{4{,}962}
\expandafter\def\csname cv@h.arxiv.SYNF4.nominal\endcsname{0.010}
\expandafter\def\csname cv@h.arxiv.SYNF4.p\endcsname{0.83}
\expandafter\def\csname cv@h.arxiv.SYNF4.per10k\endcsname{1}
\expandafter\def\csname cvd@h.arxiv.SYNF4.per10k\endcsname{4{,}962}
\expandafter\def\csname cv@h.arxiv.SYNF4.persist\endcsname{0.0}
\expandafter\def\csname cvn@h.arxiv.SYNF4.persist\endcsname{0}
\expandafter\def\csname cvd@h.arxiv.SYNF4.persist\endcsname{7}
\expandafter\def\csname cv@h.arxiv.SYNF4.ratio\endcsname{0.75}
\expandafter\def\csname cvlo@h.arxiv.SYNF4.ratio\endcsname{0.21}
\expandafter\def\csname cvhi@h.arxiv.SYNF4.ratio\endcsname{1.4}
\expandafter\def\csname cv@h.arxiv.TBHF3.anykey\endcsname{2.3}
\expandafter\def\csname cvn@h.arxiv.TBHF3.anykey\endcsname{112}
\expandafter\def\csname cvd@h.arxiv.TBHF3.anykey\endcsname{4{,}962}
\expandafter\def\csname cv@h.arxiv.TBHF3.class30\endcsname{3.4}
\expandafter\def\csname cv@h.arxiv.TBHF3.def\endcsname{0.0}
\expandafter\def\csname cvn@h.arxiv.TBHF3.def\endcsname{0}
\expandafter\def\csname cvd@h.arxiv.TBHF3.def\endcsname{4{,}962}
\expandafter\def\csname cv@h.arxiv.TBHF3.ka\endcsname{0.11}
\expandafter\def\csname cvd@h.arxiv.TBHF3.ka\endcsname{4{,}962}
\expandafter\def\csname cvlo@h.arxiv.TBHF3.ka\endcsname{0.094}
\expandafter\def\csname cvhi@h.arxiv.TBHF3.ka\endcsname{0.14}
\expandafter\def\csname cv@h.arxiv.TBHF3.keys\endcsname{20}
\expandafter\def\csname cv@h.arxiv.TBHF3.n\endcsname{4{,}962}
\expandafter\def\csname cv@h.arxiv.TBHF3.nominal\endcsname{0.13}
\expandafter\def\csname cv@h.arxiv.TBHF3.p\endcsname{0.12}
\expandafter\def\csname cv@h.arxiv.TBHF3.per10k\endcsname{11}
\expandafter\def\csname cvd@h.arxiv.TBHF3.per10k\endcsname{4{,}962}
\expandafter\def\csname cv@h.arxiv.TBHF3.persist\endcsname{0.0}
\expandafter\def\csname cvn@h.arxiv.TBHF3.persist\endcsname{0}
\expandafter\def\csname cvd@h.arxiv.TBHF3.persist\endcsname{112}
\expandafter\def\csname cv@h.arxiv.TBHF3.ratio\endcsname{1.1}
\expandafter\def\csname cvlo@h.arxiv.TBHF3.ratio\endcsname{0.92}
\expandafter\def\csname cvhi@h.arxiv.TBHF3.ratio\endcsname{1.3}
\expandafter\def\csname cv@h.arxiv.TBMLEXP.anykey\endcsname{0.06}
\expandafter\def\csname cvn@h.arxiv.TBMLEXP.anykey\endcsname{3}
\expandafter\def\csname cvd@h.arxiv.TBMLEXP.anykey\endcsname{4{,}962}
\expandafter\def\csname cv@h.arxiv.TBMLEXP.class30\endcsname{0.36}
\expandafter\def\csname cv@h.arxiv.TBMLEXP.def\endcsname{0.0}
\expandafter\def\csname cvn@h.arxiv.TBMLEXP.def\endcsname{0}
\expandafter\def\csname cvd@h.arxiv.TBMLEXP.def\endcsname{4{,}962}
\expandafter\def\csname cv@h.arxiv.TBMLEXP.ka\endcsname{0.012}
\expandafter\def\csname cvd@h.arxiv.TBMLEXP.ka\endcsname{4{,}962}
\expandafter\def\csname cvlo@h.arxiv.TBMLEXP.ka\endcsname{0}
\expandafter\def\csname cvhi@h.arxiv.TBMLEXP.ka\endcsname{0.028}
\expandafter\def\csname cv@h.arxiv.TBMLEXP.keys\endcsname{5}
\expandafter\def\csname cv@h.arxiv.TBMLEXP.n\endcsname{4{,}962}
\expandafter\def\csname cv@h.arxiv.TBMLEXP.nominal\endcsname{0.010}
\expandafter\def\csname cv@h.arxiv.TBMLEXP.p\endcsname{0.42}
\expandafter\def\csname cv@h.arxiv.TBMLEXP.per10k\endcsname{1}
\expandafter\def\csname cvd@h.arxiv.TBMLEXP.per10k\endcsname{4{,}962}
\expandafter\def\csname cv@h.arxiv.TBMLEXP.persist\endcsname{0.0}
\expandafter\def\csname cvn@h.arxiv.TBMLEXP.persist\endcsname{0}
\expandafter\def\csname cvd@h.arxiv.TBMLEXP.persist\endcsname{3}
\expandafter\def\csname cv@h.arxiv.TBMLEXP.ratio\endcsname{1.2}
\expandafter\def\csname cvlo@h.arxiv.TBMLEXP.ratio\endcsname{0}
\expandafter\def\csname cvhi@h.arxiv.TBMLEXP.ratio\endcsname{2.8}
\expandafter\def\csname cv@h.arxiv.TBMLKGW4.anykey\endcsname{0.02}
\expandafter\def\csname cvn@h.arxiv.TBMLKGW4.anykey\endcsname{1}
\expandafter\def\csname cvd@h.arxiv.TBMLKGW4.anykey\endcsname{4{,}962}
\expandafter\def\csname cv@h.arxiv.TBMLKGW4.class30\endcsname{0.030}
\expandafter\def\csname cv@h.arxiv.TBMLKGW4.def\endcsname{0.0}
\expandafter\def\csname cvn@h.arxiv.TBMLKGW4.def\endcsname{0}
\expandafter\def\csname cvd@h.arxiv.TBMLKGW4.def\endcsname{4{,}962}
\expandafter\def\csname cv@h.arxiv.TBMLKGW4.ka\endcsname{0.0010}
\expandafter\def\csname cvd@h.arxiv.TBMLKGW4.ka\endcsname{4{,}962}
\expandafter\def\csname cvlo@h.arxiv.TBMLKGW4.ka\endcsname{0}
\expandafter\def\csname cvhi@h.arxiv.TBMLKGW4.ka\endcsname{0.0030}
\expandafter\def\csname cv@h.arxiv.TBMLKGW4.keys\endcsname{20}
\expandafter\def\csname cv@h.arxiv.TBMLKGW4.n\endcsname{4{,}962}
\expandafter\def\csname cv@h.arxiv.TBMLKGW4.nominal\endcsname{0.0032}
\expandafter\def\csname cv@h.arxiv.TBMLKGW4.p\endcsname{0.92}
\expandafter\def\csname cv@h.arxiv.TBMLKGW4.per10k\endcsname{0}
\expandafter\def\csname cvd@h.arxiv.TBMLKGW4.per10k\endcsname{4{,}962}
\expandafter\def\csname cv@h.arxiv.TBMLKGW4.persist\endcsname{0.0}
\expandafter\def\csname cvn@h.arxiv.TBMLKGW4.persist\endcsname{0}
\expandafter\def\csname cvd@h.arxiv.TBMLKGW4.persist\endcsname{1}
\expandafter\def\csname cv@h.arxiv.TBMLKGW4.ratio\endcsname{0.45}
\expandafter\def\csname cvlo@h.arxiv.TBMLKGW4.ratio\endcsname{0}
\expandafter\def\csname cvhi@h.arxiv.TBMLKGW4.ratio\endcsname{1.4}
\expandafter\def\csname cv@h.arxiv.TBMLUNI4.anykey\endcsname{0.0}
\expandafter\def\csname cvn@h.arxiv.TBMLUNI4.anykey\endcsname{0}
\expandafter\def\csname cvd@h.arxiv.TBMLUNI4.anykey\endcsname{4{,}962}
\expandafter\def\csname cv@h.arxiv.TBMLUNI4.class30\endcsname{0}
\expandafter\def\csname cv@h.arxiv.TBMLUNI4.def\endcsname{0.0}
\expandafter\def\csname cvn@h.arxiv.TBMLUNI4.def\endcsname{0}
\expandafter\def\csname cvd@h.arxiv.TBMLUNI4.def\endcsname{4{,}962}
\expandafter\def\csname cv@h.arxiv.TBMLUNI4.ka\endcsname{0}
\expandafter\def\csname cvd@h.arxiv.TBMLUNI4.ka\endcsname{4{,}962}
\expandafter\def\csname cvlo@h.arxiv.TBMLUNI4.ka\endcsname{0}
\expandafter\def\csname cvhi@h.arxiv.TBMLUNI4.ka\endcsname{0}
\expandafter\def\csname cv@h.arxiv.TBMLUNI4.keys\endcsname{20}
\expandafter\def\csname cv@h.arxiv.TBMLUNI4.n\endcsname{4{,}962}
\expandafter\def\csname cv@h.arxiv.TBMLUNI4.nominal\endcsname{0.0032}
\expandafter\def\csname cv@h.arxiv.TBMLUNI4.p\endcsname{1.0}
\expandafter\def\csname cv@h.arxiv.TBMLUNI4.per10k\endcsname{0}
\expandafter\def\csname cvd@h.arxiv.TBMLUNI4.per10k\endcsname{4{,}962}
\expandafter\def\csname cv@h.arxiv.TBMLUNI4.ratio\endcsname{0}
\expandafter\def\csname cvlo@h.arxiv.TBMLUNI4.ratio\endcsname{0}
\expandafter\def\csname cvhi@h.arxiv.TBMLUNI4.ratio\endcsname{0}
\expandafter\def\csname cv@h.arxiv.UNI6.anykey\endcsname{0.77}
\expandafter\def\csname cvn@h.arxiv.UNI6.anykey\endcsname{38}
\expandafter\def\csname cvd@h.arxiv.UNI6.anykey\endcsname{4{,}962}
\expandafter\def\csname cv@h.arxiv.UNI6.class30\endcsname{1.3}
\expandafter\def\csname cv@h.arxiv.UNI6.def\endcsname{0.04}
\expandafter\def\csname cvn@h.arxiv.UNI6.def\endcsname{2}
\expandafter\def\csname cvd@h.arxiv.UNI6.def\endcsname{4{,}962}
\expandafter\def\csname cv@h.arxiv.UNI6.ka\endcsname{0.042}
\expandafter\def\csname cvd@h.arxiv.UNI6.ka\endcsname{4{,}962}
\expandafter\def\csname cvlo@h.arxiv.UNI6.ka\endcsname{0.029}
\expandafter\def\csname cvhi@h.arxiv.UNI6.ka\endcsname{0.057}
\expandafter\def\csname cv@h.arxiv.UNI6.keys\endcsname{20}
\expandafter\def\csname cv@h.arxiv.UNI6.n\endcsname{4{,}962}
\expandafter\def\csname cv@h.arxiv.UNI6.nominal\endcsname{0.000000099}
\expandafter\def\csname cv@h.arxiv.UNI6.p\endcsname{<0.0001}
\expandafter\def\csname cv@h.arxiv.UNI6.per10k\endcsname{4}
\expandafter\def\csname cvd@h.arxiv.UNI6.per10k\endcsname{4{,}962}
\expandafter\def\csname cv@h.arxiv.UNI6.persist\endcsname{0.0}
\expandafter\def\csname cvn@h.arxiv.UNI6.persist\endcsname{0}
\expandafter\def\csname cvd@h.arxiv.UNI6.persist\endcsname{38}
\expandafter\def\csname cv@h.arxiv.UNI6.ratio\endcsname{1{,}589{,}440}
\expandafter\def\csname cvlo@h.arxiv.UNI6.ratio\endcsname{1{,}080{,}698}
\expandafter\def\csname cvhi@h.arxiv.UNI6.ratio\endcsname{2{,}154{,}840}
\expandafter\def\csname cv@h.arxiv.UNIdyn.anykey\endcsname{0.0}
\expandafter\def\csname cvn@h.arxiv.UNIdyn.anykey\endcsname{0}
\expandafter\def\csname cvd@h.arxiv.UNIdyn.anykey\endcsname{4{,}962}
\expandafter\def\csname cv@h.arxiv.UNIdyn.class30\endcsname{0}
\expandafter\def\csname cv@h.arxiv.UNIdyn.def\endcsname{0.0}
\expandafter\def\csname cvn@h.arxiv.UNIdyn.def\endcsname{0}
\expandafter\def\csname cvd@h.arxiv.UNIdyn.def\endcsname{4{,}962}
\expandafter\def\csname cv@h.arxiv.UNIdyn.ka\endcsname{0}
\expandafter\def\csname cvd@h.arxiv.UNIdyn.ka\endcsname{4{,}962}
\expandafter\def\csname cvlo@h.arxiv.UNIdyn.ka\endcsname{0}
\expandafter\def\csname cvhi@h.arxiv.UNIdyn.ka\endcsname{0}
\expandafter\def\csname cv@h.arxiv.UNIdyn.keys\endcsname{20}
\expandafter\def\csname cv@h.arxiv.UNIdyn.n\endcsname{4{,}962}
\expandafter\def\csname cv@h.arxiv.UNIdyn.nominal\endcsname{0.0032}
\expandafter\def\csname cv@h.arxiv.UNIdyn.p\endcsname{1.0}
\expandafter\def\csname cv@h.arxiv.UNIdyn.per10k\endcsname{0}
\expandafter\def\csname cvd@h.arxiv.UNIdyn.per10k\endcsname{4{,}962}
\expandafter\def\csname cv@h.arxiv.UNIdyn.ratio\endcsname{0}
\expandafter\def\csname cvlo@h.arxiv.UNIdyn.ratio\endcsname{0}
\expandafter\def\csname cvhi@h.arxiv.UNIdyn.ratio\endcsname{0}
\expandafter\def\csname cv@h.codenet.HF3.anykey\endcsname{25.4}
\expandafter\def\csname cvn@h.codenet.HF3.anykey\endcsname{1{,}365}
\expandafter\def\csname cvd@h.codenet.HF3.anykey\endcsname{5{,}368}
\expandafter\def\csname cv@h.codenet.HF3.class30\endcsname{44.0}
\expandafter\def\csname cv@h.codenet.HF3.def\endcsname{1.8}
\expandafter\def\csname cvn@h.codenet.HF3.def\endcsname{94}
\expandafter\def\csname cvd@h.codenet.HF3.def\endcsname{5{,}368}
\expandafter\def\csname cv@h.codenet.HF3.ka\endcsname{1.9}
\expandafter\def\csname cvd@h.codenet.HF3.ka\endcsname{5{,}368}
\expandafter\def\csname cvlo@h.codenet.HF3.ka\endcsname{1.8}
\expandafter\def\csname cvhi@h.codenet.HF3.ka\endcsname{2.0}
\expandafter\def\csname cv@h.codenet.HF3.keys\endcsname{20}
\expandafter\def\csname cv@h.codenet.HF3.n\endcsname{5{,}368}
\expandafter\def\csname cv@h.codenet.HF3.nominal\endcsname{0.13}
\expandafter\def\csname cv@h.codenet.HF3.p\endcsname{<0.0001}
\expandafter\def\csname cv@h.codenet.HF3.per10k\endcsname{191}
\expandafter\def\csname cvd@h.codenet.HF3.per10k\endcsname{5{,}368}
\expandafter\def\csname cv@h.codenet.HF3.persist\endcsname{0.0}
\expandafter\def\csname cvn@h.codenet.HF3.persist\endcsname{0}
\expandafter\def\csname cvd@h.codenet.HF3.persist\endcsname{1{,}365}
\expandafter\def\csname cv@h.codenet.HF3.ratio\endcsname{9.7}
\expandafter\def\csname cvlo@h.codenet.HF3.ratio\endcsname{9.2}
\expandafter\def\csname cvhi@h.codenet.HF3.ratio\endcsname{10.3}
\expandafter\def\csname cv@h.codenet.HF3fix.def\endcsname{0.09}
\expandafter\def\csname cvn@h.codenet.HF3fix.def\endcsname{5}
\expandafter\def\csname cvd@h.codenet.HF3fix.def\endcsname{5{,}368}
\expandafter\def\csname cv@h.codenet.HF3fix.ka\endcsname{0.16}
\expandafter\def\csname cvd@h.codenet.HF3fix.ka\endcsname{5{,}368}
\expandafter\def\csname cvlo@h.codenet.HF3fix.ka\endcsname{0.14}
\expandafter\def\csname cvhi@h.codenet.HF3fix.ka\endcsname{0.19}
\expandafter\def\csname cv@h.codenet.HF3fix.nominal\endcsname{0.13}
\expandafter\def\csname cv@h.codenet.HF3fix.ratio\endcsname{0.80}
\expandafter\def\csname cvlo@h.codenet.HF3fix.ratio\endcsname{0.68}
\expandafter\def\csname cvhi@h.codenet.HF3fix.ratio\endcsname{0.92}
\expandafter\def\csname cv@h.codenet.KGWX4.anykey\endcsname{5.0}
\expandafter\def\csname cvn@h.codenet.KGWX4.anykey\endcsname{270}
\expandafter\def\csname cvd@h.codenet.KGWX4.anykey\endcsname{5{,}368}
\expandafter\def\csname cv@h.codenet.KGWX4.class30\endcsname{8.0}
\expandafter\def\csname cv@h.codenet.KGWX4.def\endcsname{1.5}
\expandafter\def\csname cvn@h.codenet.KGWX4.def\endcsname{79}
\expandafter\def\csname cvd@h.codenet.KGWX4.def\endcsname{5{,}368}
\expandafter\def\csname cv@h.codenet.KGWX4.ka\endcsname{0.28}
\expandafter\def\csname cvd@h.codenet.KGWX4.ka\endcsname{5{,}368}
\expandafter\def\csname cvlo@h.codenet.KGWX4.ka\endcsname{0.24}
\expandafter\def\csname cvhi@h.codenet.KGWX4.ka\endcsname{0.31}
\expandafter\def\csname cv@h.codenet.KGWX4.keys\endcsname{20}
\expandafter\def\csname cv@h.codenet.KGWX4.n\endcsname{5{,}368}
\expandafter\def\csname cv@h.codenet.KGWX4.nominal\endcsname{0.0032}
\expandafter\def\csname cv@h.codenet.KGWX4.p\endcsname{<0.0001}
\expandafter\def\csname cv@h.codenet.KGWX4.per10k\endcsname{28}
\expandafter\def\csname cvd@h.codenet.KGWX4.per10k\endcsname{5{,}368}
\expandafter\def\csname cv@h.codenet.KGWX4.persist\endcsname{0.0}
\expandafter\def\csname cvn@h.codenet.KGWX4.persist\endcsname{0}
\expandafter\def\csname cvd@h.codenet.KGWX4.persist\endcsname{270}
\expandafter\def\csname cv@h.codenet.KGWX4.ratio\endcsname{34.4}
\expandafter\def\csname cvlo@h.codenet.KGWX4.ratio\endcsname{30.2}
\expandafter\def\csname cvhi@h.codenet.KGWX4.ratio\endcsname{38.8}
\expandafter\def\csname cv@h.codenet.KGWX4nd.anykey\endcsname{11.8}
\expandafter\def\csname cvn@h.codenet.KGWX4nd.anykey\endcsname{633}
\expandafter\def\csname cvd@h.codenet.KGWX4nd.anykey\endcsname{5{,}368}
\expandafter\def\csname cv@h.codenet.KGWX4nd.class30\endcsname{21.4}
\expandafter\def\csname cv@h.codenet.KGWX4nd.def\endcsname{3.0}
\expandafter\def\csname cvn@h.codenet.KGWX4nd.def\endcsname{161}
\expandafter\def\csname cvd@h.codenet.KGWX4nd.def\endcsname{5{,}368}
\expandafter\def\csname cv@h.codenet.KGWX4nd.ka\endcsname{0.80}
\expandafter\def\csname cvd@h.codenet.KGWX4nd.ka\endcsname{5{,}368}
\expandafter\def\csname cvlo@h.codenet.KGWX4nd.ka\endcsname{0.73}
\expandafter\def\csname cvhi@h.codenet.KGWX4nd.ka\endcsname{0.87}
\expandafter\def\csname cv@h.codenet.KGWX4nd.keys\endcsname{20}
\expandafter\def\csname cv@h.codenet.KGWX4nd.n\endcsname{5{,}368}
\expandafter\def\csname cv@h.codenet.KGWX4nd.nominal\endcsname{0.0032}
\expandafter\def\csname cv@h.codenet.KGWX4nd.p\endcsname{<0.0001}
\expandafter\def\csname cv@h.codenet.KGWX4nd.per10k\endcsname{80}
\expandafter\def\csname cvd@h.codenet.KGWX4nd.per10k\endcsname{5{,}368}
\expandafter\def\csname cv@h.codenet.KGWX4nd.persist\endcsname{0.0}
\expandafter\def\csname cvn@h.codenet.KGWX4nd.persist\endcsname{0}
\expandafter\def\csname cvd@h.codenet.KGWX4nd.persist\endcsname{633}
\expandafter\def\csname cv@h.codenet.KGWX4nd.ratio\endcsname{101}
\expandafter\def\csname cvlo@h.codenet.KGWX4nd.ratio\endcsname{92.3}
\expandafter\def\csname cvhi@h.codenet.KGWX4nd.ratio\endcsname{110}
\expandafter\def\csname cv@h.codenet.MLEXP.anykey\endcsname{0.52}
\expandafter\def\csname cvn@h.codenet.MLEXP.anykey\endcsname{28}
\expandafter\def\csname cvd@h.codenet.MLEXP.anykey\endcsname{5{,}368}
\expandafter\def\csname cv@h.codenet.MLEXP.class30\endcsname{3.3}
\expandafter\def\csname cv@h.codenet.MLEXP.def\endcsname{0.02}
\expandafter\def\csname cvn@h.codenet.MLEXP.def\endcsname{1}
\expandafter\def\csname cvd@h.codenet.MLEXP.def\endcsname{5{,}368}
\expandafter\def\csname cv@h.codenet.MLEXP.ka\endcsname{0.11}
\expandafter\def\csname cvd@h.codenet.MLEXP.ka\endcsname{5{,}368}
\expandafter\def\csname cvlo@h.codenet.MLEXP.ka\endcsname{0.071}
\expandafter\def\csname cvhi@h.codenet.MLEXP.ka\endcsname{0.16}
\expandafter\def\csname cv@h.codenet.MLEXP.keys\endcsname{5}
\expandafter\def\csname cv@h.codenet.MLEXP.n\endcsname{5{,}368}
\expandafter\def\csname cv@h.codenet.MLEXP.nominal\endcsname{0.010}
\expandafter\def\csname cv@h.codenet.MLEXP.p\endcsname{<0.0001}
\expandafter\def\csname cv@h.codenet.MLEXP.per10k\endcsname{11}
\expandafter\def\csname cvd@h.codenet.MLEXP.per10k\endcsname{5{,}368}
\expandafter\def\csname cv@h.codenet.MLEXP.persist\endcsname{0.0}
\expandafter\def\csname cvn@h.codenet.MLEXP.persist\endcsname{0}
\expandafter\def\csname cvd@h.codenet.MLEXP.persist\endcsname{28}
\expandafter\def\csname cv@h.codenet.MLEXP.ratio\endcsname{11.2}
\expandafter\def\csname cvlo@h.codenet.MLEXP.ratio\endcsname{7.1}
\expandafter\def\csname cvhi@h.codenet.MLEXP.ratio\endcsname{15.6}
\expandafter\def\csname cv@h.codenet.MLKGW4.anykey\endcsname{6.7}
\expandafter\def\csname cvn@h.codenet.MLKGW4.anykey\endcsname{359}
\expandafter\def\csname cvd@h.codenet.MLKGW4.anykey\endcsname{5{,}368}
\expandafter\def\csname cv@h.codenet.MLKGW4.class30\endcsname{14.6}
\expandafter\def\csname cv@h.codenet.MLKGW4.def\endcsname{0.48}
\expandafter\def\csname cvn@h.codenet.MLKGW4.def\endcsname{26}
\expandafter\def\csname cvd@h.codenet.MLKGW4.def\endcsname{5{,}368}
\expandafter\def\csname cv@h.codenet.MLKGW4.ka\endcsname{0.53}
\expandafter\def\csname cvd@h.codenet.MLKGW4.ka\endcsname{5{,}368}
\expandafter\def\csname cvlo@h.codenet.MLKGW4.ka\endcsname{0.46}
\expandafter\def\csname cvhi@h.codenet.MLKGW4.ka\endcsname{0.59}
\expandafter\def\csname cv@h.codenet.MLKGW4.keys\endcsname{20}
\expandafter\def\csname cv@h.codenet.MLKGW4.n\endcsname{5{,}368}
\expandafter\def\csname cv@h.codenet.MLKGW4.nominal\endcsname{0.0032}
\expandafter\def\csname cv@h.codenet.MLKGW4.p\endcsname{<0.0001}
\expandafter\def\csname cv@h.codenet.MLKGW4.per10k\endcsname{52}
\expandafter\def\csname cvd@h.codenet.MLKGW4.per10k\endcsname{5{,}368}
\expandafter\def\csname cv@h.codenet.MLKGW4.persist\endcsname{0.56}
\expandafter\def\csname cvn@h.codenet.MLKGW4.persist\endcsname{2}
\expandafter\def\csname cvd@h.codenet.MLKGW4.persist\endcsname{359}
\expandafter\def\csname cv@h.codenet.MLKGW4.ratio\endcsname{199}
\expandafter\def\csname cvlo@h.codenet.MLKGW4.ratio\endcsname{175}
\expandafter\def\csname cvhi@h.codenet.MLKGW4.ratio\endcsname{225}
\expandafter\def\csname cv@h.codenet.MLSYN.anykey\endcsname{31.1}
\expandafter\def\csname cvn@h.codenet.MLSYN.anykey\endcsname{1{,}670}
\expandafter\def\csname cvd@h.codenet.MLSYN.anykey\endcsname{5{,}368}
\expandafter\def\csname cv@h.codenet.MLSYN.class30\endcsname{58.0}
\expandafter\def\csname cv@h.codenet.MLSYN.def\endcsname{2.4}
\expandafter\def\csname cvn@h.codenet.MLSYN.def\endcsname{129}
\expandafter\def\csname cvd@h.codenet.MLSYN.def\endcsname{5{,}368}
\expandafter\def\csname cv@h.codenet.MLSYN.ka\endcsname{2.8}
\expandafter\def\csname cvd@h.codenet.MLSYN.ka\endcsname{5{,}368}
\expandafter\def\csname cvlo@h.codenet.MLSYN.ka\endcsname{2.7}
\expandafter\def\csname cvhi@h.codenet.MLSYN.ka\endcsname{3.0}
\expandafter\def\csname cv@h.codenet.MLSYN.keys\endcsname{20}
\expandafter\def\csname cv@h.codenet.MLSYN.n\endcsname{5{,}368}
\expandafter\def\csname cv@h.codenet.MLSYN.p\endcsname{0.96}
\expandafter\def\csname cv@h.codenet.MLSYN.per10k\endcsname{285}
\expandafter\def\csname cvd@h.codenet.MLSYN.per10k\endcsname{5{,}368}
\expandafter\def\csname cv@h.codenet.MLSYN.persist\endcsname{0.0}
\expandafter\def\csname cvn@h.codenet.MLSYN.persist\endcsname{0}
\expandafter\def\csname cvd@h.codenet.MLSYN.persist\endcsname{1{,}670}
\expandafter\def\csname cv@h.codenet.MLSYN.ratio\endcsname{0.97}
\expandafter\def\csname cvlo@h.codenet.MLSYN.ratio\endcsname{0.93}
\expandafter\def\csname cvhi@h.codenet.MLSYN.ratio\endcsname{1.0}
\expandafter\def\csname cv@h.codenet.MLUNI4.anykey\endcsname{46.6}
\expandafter\def\csname cvn@h.codenet.MLUNI4.anykey\endcsname{2{,}502}
\expandafter\def\csname cvd@h.codenet.MLUNI4.anykey\endcsname{5{,}368}
\expandafter\def\csname cv@h.codenet.MLUNI4.class30\endcsname{75.2}
\expandafter\def\csname cv@h.codenet.MLUNI4.def\endcsname{0.32}
\expandafter\def\csname cvn@h.codenet.MLUNI4.def\endcsname{17}
\expandafter\def\csname cvd@h.codenet.MLUNI4.def\endcsname{5{,}368}
\expandafter\def\csname cv@h.codenet.MLUNI4.ka\endcsname{4.5}
\expandafter\def\csname cvd@h.codenet.MLUNI4.ka\endcsname{5{,}368}
\expandafter\def\csname cvlo@h.codenet.MLUNI4.ka\endcsname{4.4}
\expandafter\def\csname cvhi@h.codenet.MLUNI4.ka\endcsname{4.7}
\expandafter\def\csname cv@h.codenet.MLUNI4.keys\endcsname{20}
\expandafter\def\csname cv@h.codenet.MLUNI4.n\endcsname{5{,}368}
\expandafter\def\csname cv@h.codenet.MLUNI4.nominal\endcsname{0.0032}
\expandafter\def\csname cv@h.codenet.MLUNI4.p\endcsname{<0.0001}
\expandafter\def\csname cv@h.codenet.MLUNI4.per10k\endcsname{454}
\expandafter\def\csname cvd@h.codenet.MLUNI4.per10k\endcsname{5{,}368}
\expandafter\def\csname cv@h.codenet.MLUNI4.persist\endcsname{0.04}
\expandafter\def\csname cvn@h.codenet.MLUNI4.persist\endcsname{1}
\expandafter\def\csname cvd@h.codenet.MLUNI4.persist\endcsname{2{,}502}
\expandafter\def\csname cv@h.codenet.MLUNI4.ratio\endcsname{1{,}740}
\expandafter\def\csname cvlo@h.codenet.MLUNI4.ratio\endcsname{1{,}674}
\expandafter\def\csname cvhi@h.codenet.MLUNI4.ratio\endcsname{1{,}809}
\expandafter\def\csname cv@h.codenet.SYNF.anykey\endcsname{1.6}
\expandafter\def\csname cvn@h.codenet.SYNF.anykey\endcsname{86}
\expandafter\def\csname cvd@h.codenet.SYNF.anykey\endcsname{5{,}368}
\expandafter\def\csname cv@h.codenet.SYNF.class30\endcsname{2.4}
\expandafter\def\csname cv@h.codenet.SYNF.def\endcsname{0.07}
\expandafter\def\csname cvn@h.codenet.SYNF.def\endcsname{4}
\expandafter\def\csname cvd@h.codenet.SYNF.def\endcsname{5{,}368}
\expandafter\def\csname cv@h.codenet.SYNF.ka\endcsname{0.081}
\expandafter\def\csname cvd@h.codenet.SYNF.ka\endcsname{5{,}368}
\expandafter\def\csname cvlo@h.codenet.SYNF.ka\endcsname{0.064}
\expandafter\def\csname cvhi@h.codenet.SYNF.ka\endcsname{0.099}
\expandafter\def\csname cv@h.codenet.SYNF.keys\endcsname{20}
\expandafter\def\csname cv@h.codenet.SYNF.n\endcsname{5{,}368}
\expandafter\def\csname cv@h.codenet.SYNF.nominal\endcsname{0.10}
\expandafter\def\csname cv@h.codenet.SYNF.p\endcsname{0.92}
\expandafter\def\csname cv@h.codenet.SYNF.per10k\endcsname{8}
\expandafter\def\csname cvd@h.codenet.SYNF.per10k\endcsname{5{,}368}
\expandafter\def\csname cv@h.codenet.SYNF.persist\endcsname{0.0}
\expandafter\def\csname cvn@h.codenet.SYNF.persist\endcsname{0}
\expandafter\def\csname cvd@h.codenet.SYNF.persist\endcsname{86}
\expandafter\def\csname cv@h.codenet.SYNF.ratio\endcsname{0.86}
\expandafter\def\csname cvlo@h.codenet.SYNF.ratio\endcsname{0.68}
\expandafter\def\csname cvhi@h.codenet.SYNF.ratio\endcsname{1.1}
\expandafter\def\csname cv@h.codenet.SYNF4.anykey\endcsname{0.11}
\expandafter\def\csname cvn@h.codenet.SYNF4.anykey\endcsname{6}
\expandafter\def\csname cvd@h.codenet.SYNF4.anykey\endcsname{5{,}368}
\expandafter\def\csname cv@h.codenet.SYNF4.class30\endcsname{0.17}
\expandafter\def\csname cv@h.codenet.SYNF4.def\endcsname{0.0}
\expandafter\def\csname cvn@h.codenet.SYNF4.def\endcsname{0}
\expandafter\def\csname cvd@h.codenet.SYNF4.def\endcsname{5{,}368}
\expandafter\def\csname cv@h.codenet.SYNF4.ka\endcsname{0.0056}
\expandafter\def\csname cvd@h.codenet.SYNF4.ka\endcsname{5{,}368}
\expandafter\def\csname cvlo@h.codenet.SYNF4.ka\endcsname{0.0019}
\expandafter\def\csname cvhi@h.codenet.SYNF4.ka\endcsname{0.010}
\expandafter\def\csname cv@h.codenet.SYNF4.keys\endcsname{20}
\expandafter\def\csname cv@h.codenet.SYNF4.n\endcsname{5{,}368}
\expandafter\def\csname cv@h.codenet.SYNF4.nominal\endcsname{0.010}
\expandafter\def\csname cv@h.codenet.SYNF4.p\endcsname{0.92}
\expandafter\def\csname cv@h.codenet.SYNF4.per10k\endcsname{1}
\expandafter\def\csname cvd@h.codenet.SYNF4.per10k\endcsname{5{,}368}
\expandafter\def\csname cv@h.codenet.SYNF4.persist\endcsname{0.0}
\expandafter\def\csname cvn@h.codenet.SYNF4.persist\endcsname{0}
\expandafter\def\csname cvd@h.codenet.SYNF4.persist\endcsname{6}
\expandafter\def\csname cv@h.codenet.SYNF4.ratio\endcsname{0.60}
\expandafter\def\csname cvlo@h.codenet.SYNF4.ratio\endcsname{0.20}
\expandafter\def\csname cvhi@h.codenet.SYNF4.ratio\endcsname{1.1}
\expandafter\def\csname cv@h.codenet.TBHF3.anykey\endcsname{1.5}
\expandafter\def\csname cvn@h.codenet.TBHF3.anykey\endcsname{79}
\expandafter\def\csname cvd@h.codenet.TBHF3.anykey\endcsname{5{,}368}
\expandafter\def\csname cv@h.codenet.TBHF3.class30\endcsname{2.2}
\expandafter\def\csname cv@h.codenet.TBHF3.def\endcsname{0.02}
\expandafter\def\csname cvn@h.codenet.TBHF3.def\endcsname{1}
\expandafter\def\csname cvd@h.codenet.TBHF3.def\endcsname{5{,}368}
\expandafter\def\csname cv@h.codenet.TBHF3.ka\endcsname{0.074}
\expandafter\def\csname cvd@h.codenet.TBHF3.ka\endcsname{5{,}368}
\expandafter\def\csname cvlo@h.codenet.TBHF3.ka\endcsname{0.058}
\expandafter\def\csname cvhi@h.codenet.TBHF3.ka\endcsname{0.090}
\expandafter\def\csname cv@h.codenet.TBHF3.keys\endcsname{20}
\expandafter\def\csname cv@h.codenet.TBHF3.n\endcsname{5{,}368}
\expandafter\def\csname cv@h.codenet.TBHF3.nominal\endcsname{0.13}
\expandafter\def\csname cv@h.codenet.TBHF3.p\endcsname{1.00}
\expandafter\def\csname cv@h.codenet.TBHF3.per10k\endcsname{7}
\expandafter\def\csname cvd@h.codenet.TBHF3.per10k\endcsname{5{,}368}
\expandafter\def\csname cv@h.codenet.TBHF3.persist\endcsname{0.0}
\expandafter\def\csname cvn@h.codenet.TBHF3.persist\endcsname{0}
\expandafter\def\csname cvd@h.codenet.TBHF3.persist\endcsname{79}
\expandafter\def\csname cv@h.codenet.TBHF3.ratio\endcsname{0.78}
\expandafter\def\csname cvlo@h.codenet.TBHF3.ratio\endcsname{0.61}
\expandafter\def\csname cvhi@h.codenet.TBHF3.ratio\endcsname{0.95}
\expandafter\def\csname cv@h.codenet.TBKGWX4s.anykey\endcsname{0.02}
\expandafter\def\csname cvn@h.codenet.TBKGWX4s.anykey\endcsname{1}
\expandafter\def\csname cvd@h.codenet.TBKGWX4s.anykey\endcsname{5{,}368}
\expandafter\def\csname cv@h.codenet.TBKGWX4s.class30\endcsname{0.11}
\expandafter\def\csname cv@h.codenet.TBKGWX4s.def\endcsname{0.0}
\expandafter\def\csname cvn@h.codenet.TBKGWX4s.def\endcsname{0}
\expandafter\def\csname cvd@h.codenet.TBKGWX4s.def\endcsname{5{,}368}
\expandafter\def\csname cv@h.codenet.TBKGWX4s.ka\endcsname{0.0037}
\expandafter\def\csname cvd@h.codenet.TBKGWX4s.ka\endcsname{5{,}368}
\expandafter\def\csname cvlo@h.codenet.TBKGWX4s.ka\endcsname{0}
\expandafter\def\csname cvhi@h.codenet.TBKGWX4s.ka\endcsname{0.011}
\expandafter\def\csname cv@h.codenet.TBKGWX4s.keys\endcsname{5}
\expandafter\def\csname cv@h.codenet.TBKGWX4s.n\endcsname{5{,}368}
\expandafter\def\csname cv@h.codenet.TBKGWX4s.nominal\endcsname{0.0032}
\expandafter\def\csname cv@h.codenet.TBKGWX4s.p\endcsname{0.37}
\expandafter\def\csname cv@h.codenet.TBKGWX4s.per10k\endcsname{0}
\expandafter\def\csname cvd@h.codenet.TBKGWX4s.per10k\endcsname{5{,}368}
\expandafter\def\csname cv@h.codenet.TBKGWX4s.persist\endcsname{0.0}
\expandafter\def\csname cvn@h.codenet.TBKGWX4s.persist\endcsname{0}
\expandafter\def\csname cvd@h.codenet.TBKGWX4s.persist\endcsname{1}
\expandafter\def\csname cv@h.codenet.TBKGWX4s.ratio\endcsname{1.9}
\expandafter\def\csname cvlo@h.codenet.TBKGWX4s.ratio\endcsname{0}
\expandafter\def\csname cvhi@h.codenet.TBKGWX4s.ratio\endcsname{5.7}
\expandafter\def\csname cv@h.codenet.TBMLEXP.anykey\endcsname{0.07}
\expandafter\def\csname cvn@h.codenet.TBMLEXP.anykey\endcsname{4}
\expandafter\def\csname cvd@h.codenet.TBMLEXP.anykey\endcsname{5{,}368}
\expandafter\def\csname cv@h.codenet.TBMLEXP.class30\endcsname{0.45}
\expandafter\def\csname cv@h.codenet.TBMLEXP.def\endcsname{0.0}
\expandafter\def\csname cvn@h.codenet.TBMLEXP.def\endcsname{0}
\expandafter\def\csname cvd@h.codenet.TBMLEXP.def\endcsname{5{,}368}
\expandafter\def\csname cv@h.codenet.TBMLEXP.ka\endcsname{0.015}
\expandafter\def\csname cvd@h.codenet.TBMLEXP.ka\endcsname{5{,}368}
\expandafter\def\csname cvlo@h.codenet.TBMLEXP.ka\endcsname{0.0037}
\expandafter\def\csname cvhi@h.codenet.TBMLEXP.ka\endcsname{0.030}
\expandafter\def\csname cv@h.codenet.TBMLEXP.keys\endcsname{5}
\expandafter\def\csname cv@h.codenet.TBMLEXP.n\endcsname{5{,}368}
\expandafter\def\csname cv@h.codenet.TBMLEXP.nominal\endcsname{0.010}
\expandafter\def\csname cv@h.codenet.TBMLEXP.p\endcsname{0.24}
\expandafter\def\csname cv@h.codenet.TBMLEXP.per10k\endcsname{2}
\expandafter\def\csname cvd@h.codenet.TBMLEXP.per10k\endcsname{5{,}368}
\expandafter\def\csname cv@h.codenet.TBMLEXP.persist\endcsname{0.0}
\expandafter\def\csname cvn@h.codenet.TBMLEXP.persist\endcsname{0}
\expandafter\def\csname cvd@h.codenet.TBMLEXP.persist\endcsname{4}
\expandafter\def\csname cv@h.codenet.TBMLEXP.ratio\endcsname{1.5}
\expandafter\def\csname cvlo@h.codenet.TBMLEXP.ratio\endcsname{0.37}
\expandafter\def\csname cvhi@h.codenet.TBMLEXP.ratio\endcsname{3.0}
\expandafter\def\csname cv@h.codenet.TBMLKGW4.anykey\endcsname{0.02}
\expandafter\def\csname cvn@h.codenet.TBMLKGW4.anykey\endcsname{1}
\expandafter\def\csname cvd@h.codenet.TBMLKGW4.anykey\endcsname{5{,}368}
\expandafter\def\csname cv@h.codenet.TBMLKGW4.class30\endcsname{0.028}
\expandafter\def\csname cv@h.codenet.TBMLKGW4.def\endcsname{0.0}
\expandafter\def\csname cvn@h.codenet.TBMLKGW4.def\endcsname{0}
\expandafter\def\csname cvd@h.codenet.TBMLKGW4.def\endcsname{5{,}368}
\expandafter\def\csname cv@h.codenet.TBMLKGW4.ka\endcsname{0.00093}
\expandafter\def\csname cvd@h.codenet.TBMLKGW4.ka\endcsname{5{,}368}
\expandafter\def\csname cvlo@h.codenet.TBMLKGW4.ka\endcsname{0}
\expandafter\def\csname cvhi@h.codenet.TBMLKGW4.ka\endcsname{0.0028}
\expandafter\def\csname cv@h.codenet.TBMLKGW4.keys\endcsname{20}
\expandafter\def\csname cv@h.codenet.TBMLKGW4.n\endcsname{5{,}368}
\expandafter\def\csname cv@h.codenet.TBMLKGW4.nominal\endcsname{0.0032}
\expandafter\def\csname cv@h.codenet.TBMLKGW4.p\endcsname{0.92}
\expandafter\def\csname cv@h.codenet.TBMLKGW4.per10k\endcsname{0}
\expandafter\def\csname cvd@h.codenet.TBMLKGW4.per10k\endcsname{5{,}368}
\expandafter\def\csname cv@h.codenet.TBMLKGW4.persist\endcsname{0.0}
\expandafter\def\csname cvn@h.codenet.TBMLKGW4.persist\endcsname{0}
\expandafter\def\csname cvd@h.codenet.TBMLKGW4.persist\endcsname{1}
\expandafter\def\csname cv@h.codenet.TBMLKGW4.ratio\endcsname{0.47}
\expandafter\def\csname cvlo@h.codenet.TBMLKGW4.ratio\endcsname{0}
\expandafter\def\csname cvhi@h.codenet.TBMLKGW4.ratio\endcsname{1.4}
\expandafter\def\csname cv@h.codenet.TBMLUNI4.anykey\endcsname{0.17}
\expandafter\def\csname cvn@h.codenet.TBMLUNI4.anykey\endcsname{9}
\expandafter\def\csname cvd@h.codenet.TBMLUNI4.anykey\endcsname{5{,}368}
\expandafter\def\csname cv@h.codenet.TBMLUNI4.class30\endcsname{0.25}
\expandafter\def\csname cv@h.codenet.TBMLUNI4.def\endcsname{0.0}
\expandafter\def\csname cvn@h.codenet.TBMLUNI4.def\endcsname{0}
\expandafter\def\csname cvd@h.codenet.TBMLUNI4.def\endcsname{5{,}368}
\expandafter\def\csname cv@h.codenet.TBMLUNI4.ka\endcsname{0.0084}
\expandafter\def\csname cvd@h.codenet.TBMLUNI4.ka\endcsname{5{,}368}
\expandafter\def\csname cvlo@h.codenet.TBMLUNI4.ka\endcsname{0.0037}
\expandafter\def\csname cvhi@h.codenet.TBMLUNI4.ka\endcsname{0.015}
\expandafter\def\csname cv@h.codenet.TBMLUNI4.keys\endcsname{20}
\expandafter\def\csname cv@h.codenet.TBMLUNI4.n\endcsname{5{,}368}
\expandafter\def\csname cv@h.codenet.TBMLUNI4.nominal\endcsname{0.0032}
\expandafter\def\csname cv@h.codenet.TBMLUNI4.p\endcsname{0.0015}
\expandafter\def\csname cv@h.codenet.TBMLUNI4.per10k\endcsname{1}
\expandafter\def\csname cvd@h.codenet.TBMLUNI4.per10k\endcsname{5{,}368}
\expandafter\def\csname cv@h.codenet.TBMLUNI4.persist\endcsname{0.0}
\expandafter\def\csname cvn@h.codenet.TBMLUNI4.persist\endcsname{0}
\expandafter\def\csname cvd@h.codenet.TBMLUNI4.persist\endcsname{9}
\expandafter\def\csname cv@h.codenet.TBMLUNI4.ratio\endcsname{4.7}
\expandafter\def\csname cvlo@h.codenet.TBMLUNI4.ratio\endcsname{2.1}
\expandafter\def\csname cvhi@h.codenet.TBMLUNI4.ratio\endcsname{8.2}
\expandafter\def\csname cv@h.codenet.UNI6.anykey\endcsname{14.0}
\expandafter\def\csname cvn@h.codenet.UNI6.anykey\endcsname{750}
\expandafter\def\csname cvd@h.codenet.UNI6.anykey\endcsname{5{,}368}
\expandafter\def\csname cv@h.codenet.UNI6.class30\endcsname{26.8}
\expandafter\def\csname cv@h.codenet.UNI6.def\endcsname{0.0}
\expandafter\def\csname cvn@h.codenet.UNI6.def\endcsname{0}
\expandafter\def\csname cvd@h.codenet.UNI6.def\endcsname{5{,}368}
\expandafter\def\csname cv@h.codenet.UNI6.ka\endcsname{1.0}
\expandafter\def\csname cvd@h.codenet.UNI6.ka\endcsname{5{,}368}
\expandafter\def\csname cvlo@h.codenet.UNI6.ka\endcsname{0.95}
\expandafter\def\csname cvhi@h.codenet.UNI6.ka\endcsname{1.1}
\expandafter\def\csname cv@h.codenet.UNI6.keys\endcsname{20}
\expandafter\def\csname cv@h.codenet.UNI6.n\endcsname{5{,}368}
\expandafter\def\csname cv@h.codenet.UNI6.nominal\endcsname{0.000000099}
\expandafter\def\csname cv@h.codenet.UNI6.p\endcsname{<0.0001}
\expandafter\def\csname cv@h.codenet.UNI6.per10k\endcsname{104}
\expandafter\def\csname cvd@h.codenet.UNI6.per10k\endcsname{5{,}368}
\expandafter\def\csname cv@h.codenet.UNI6.persist\endcsname{0.0}
\expandafter\def\csname cvn@h.codenet.UNI6.persist\endcsname{0}
\expandafter\def\csname cvd@h.codenet.UNI6.persist\endcsname{750}
\expandafter\def\csname cv@h.codenet.UNI6.ratio\endcsname{48{,}222{,}243}
\expandafter\def\csname cvlo@h.codenet.UNI6.ratio\endcsname{44{,}996{,}631}
\expandafter\def\csname cvhi@h.codenet.UNI6.ratio\endcsname{51{,}572{,}975}
\expandafter\def\csname cv@h.codenet.UNIdyn.anykey\endcsname{0.26}
\expandafter\def\csname cvn@h.codenet.UNIdyn.anykey\endcsname{14}
\expandafter\def\csname cvd@h.codenet.UNIdyn.anykey\endcsname{5{,}368}
\expandafter\def\csname cv@h.codenet.UNIdyn.class30\endcsname{0.39}
\expandafter\def\csname cv@h.codenet.UNIdyn.def\endcsname{0.0}
\expandafter\def\csname cvn@h.codenet.UNIdyn.def\endcsname{0}
\expandafter\def\csname cvd@h.codenet.UNIdyn.def\endcsname{5{,}368}
\expandafter\def\csname cv@h.codenet.UNIdyn.ka\endcsname{0.013}
\expandafter\def\csname cvd@h.codenet.UNIdyn.ka\endcsname{5{,}368}
\expandafter\def\csname cvlo@h.codenet.UNIdyn.ka\endcsname{0.0065}
\expandafter\def\csname cvhi@h.codenet.UNIdyn.ka\endcsname{0.020}
\expandafter\def\csname cv@h.codenet.UNIdyn.keys\endcsname{20}
\expandafter\def\csname cv@h.codenet.UNIdyn.n\endcsname{5{,}368}
\expandafter\def\csname cv@h.codenet.UNIdyn.nominal\endcsname{0.0032}
\expandafter\def\csname cv@h.codenet.UNIdyn.p\endcsname{<0.0001}
\expandafter\def\csname cv@h.codenet.UNIdyn.per10k\endcsname{1}
\expandafter\def\csname cvd@h.codenet.UNIdyn.per10k\endcsname{5{,}368}
\expandafter\def\csname cv@h.codenet.UNIdyn.persist\endcsname{0.0}
\expandafter\def\csname cvn@h.codenet.UNIdyn.persist\endcsname{0}
\expandafter\def\csname cvd@h.codenet.UNIdyn.persist\endcsname{14}
\expandafter\def\csname cv@h.codenet.UNIdyn.ratio\endcsname{5.6}
\expandafter\def\csname cvlo@h.codenet.UNIdyn.ratio\endcsname{2.8}
\expandafter\def\csname cvhi@h.codenet.UNIdyn.ratio\endcsname{8.9}
\expandafter\def\csname cv@h.codenet_opt.HF3.anykey\endcsname{71.4}
\expandafter\def\csname cvn@h.codenet_opt.HF3.anykey\endcsname{3{,}972}
\expandafter\def\csname cvd@h.codenet_opt.HF3.anykey\endcsname{5{,}566}
\expandafter\def\csname cv@h.codenet_opt.HF3.class30\endcsname{86.3}
\expandafter\def\csname cv@h.codenet_opt.HF3.def\endcsname{1.1}
\expandafter\def\csname cvn@h.codenet_opt.HF3.def\endcsname{62}
\expandafter\def\csname cvd@h.codenet_opt.HF3.def\endcsname{5{,}566}
\expandafter\def\csname cv@h.codenet_opt.HF3.ka\endcsname{6.4}
\expandafter\def\csname cvd@h.codenet_opt.HF3.ka\endcsname{5{,}566}
\expandafter\def\csname cvlo@h.codenet_opt.HF3.ka\endcsname{6.3}
\expandafter\def\csname cvhi@h.codenet_opt.HF3.ka\endcsname{6.5}
\expandafter\def\csname cv@h.codenet_opt.HF3.keys\endcsname{20}
\expandafter\def\csname cv@h.codenet_opt.HF3.n\endcsname{5{,}566}
\expandafter\def\csname cv@h.codenet_opt.HF3.nominal\endcsname{0.13}
\expandafter\def\csname cv@h.codenet_opt.HF3.p\endcsname{<0.0001}
\expandafter\def\csname cv@h.codenet_opt.HF3.per10k\endcsname{642}
\expandafter\def\csname cvd@h.codenet_opt.HF3.per10k\endcsname{5{,}566}
\expandafter\def\csname cv@h.codenet_opt.HF3.persist\endcsname{0.0}
\expandafter\def\csname cvn@h.codenet_opt.HF3.persist\endcsname{0}
\expandafter\def\csname cvd@h.codenet_opt.HF3.persist\endcsname{3{,}972}
\expandafter\def\csname cv@h.codenet_opt.HF3.ratio\endcsname{34.0}
\expandafter\def\csname cvlo@h.codenet_opt.HF3.ratio\endcsname{33.2}
\expandafter\def\csname cvhi@h.codenet_opt.HF3.ratio\endcsname{34.8}
\expandafter\def\csname cv@h.codenet_opt.MLUNI4.anykey\endcsname{73.7}
\expandafter\def\csname cvn@h.codenet_opt.MLUNI4.anykey\endcsname{4{,}104}
\expandafter\def\csname cvd@h.codenet_opt.MLUNI4.anykey\endcsname{5{,}566}
\expandafter\def\csname cv@h.codenet_opt.MLUNI4.class30\endcsname{99.9}
\expandafter\def\csname cv@h.codenet_opt.MLUNI4.def\endcsname{22.6}
\expandafter\def\csname cvn@h.codenet_opt.MLUNI4.def\endcsname{1{,}257}
\expandafter\def\csname cvd@h.codenet_opt.MLUNI4.def\endcsname{5{,}566}
\expandafter\def\csname cv@h.codenet_opt.MLUNI4.ka\endcsname{20.7}
\expandafter\def\csname cvd@h.codenet_opt.MLUNI4.ka\endcsname{5{,}566}
\expandafter\def\csname cvlo@h.codenet_opt.MLUNI4.ka\endcsname{20.1}
\expandafter\def\csname cvhi@h.codenet_opt.MLUNI4.ka\endcsname{21.3}
\expandafter\def\csname cv@h.codenet_opt.MLUNI4.keys\endcsname{20}
\expandafter\def\csname cv@h.codenet_opt.MLUNI4.n\endcsname{5{,}566}
\expandafter\def\csname cv@h.codenet_opt.MLUNI4.nominal\endcsname{0.0032}
\expandafter\def\csname cv@h.codenet_opt.MLUNI4.p\endcsname{<0.0001}
\expandafter\def\csname cv@h.codenet_opt.MLUNI4.per10k\endcsname{2{,}068}
\expandafter\def\csname cvd@h.codenet_opt.MLUNI4.per10k\endcsname{5{,}566}
\expandafter\def\csname cv@h.codenet_opt.MLUNI4.persist\endcsname{25.0}
\expandafter\def\csname cvn@h.codenet_opt.MLUNI4.persist\endcsname{1{,}026}
\expandafter\def\csname cvd@h.codenet_opt.MLUNI4.persist\endcsname{4{,}104}
\expandafter\def\csname cv@h.codenet_opt.MLUNI4.ratio\endcsname{7{,}602}
\expandafter\def\csname cvlo@h.codenet_opt.MLUNI4.ratio\endcsname{7{,}400}
\expandafter\def\csname cvhi@h.codenet_opt.MLUNI4.ratio\endcsname{7{,}813}
\expandafter\def\csname cv@h.codenet_opt.TBHF3.anykey\endcsname{1.7}
\expandafter\def\csname cvn@h.codenet_opt.TBHF3.anykey\endcsname{96}
\expandafter\def\csname cvd@h.codenet_opt.TBHF3.anykey\endcsname{5{,}566}
\expandafter\def\csname cv@h.codenet_opt.TBHF3.class30\endcsname{2.6}
\expandafter\def\csname cv@h.codenet_opt.TBHF3.def\endcsname{0.07}
\expandafter\def\csname cvn@h.codenet_opt.TBHF3.def\endcsname{4}
\expandafter\def\csname cvd@h.codenet_opt.TBHF3.def\endcsname{5{,}566}
\expandafter\def\csname cv@h.codenet_opt.TBHF3.ka\endcsname{0.086}
\expandafter\def\csname cvd@h.codenet_opt.TBHF3.ka\endcsname{5{,}566}
\expandafter\def\csname cvlo@h.codenet_opt.TBHF3.ka\endcsname{0.070}
\expandafter\def\csname cvhi@h.codenet_opt.TBHF3.ka\endcsname{0.10}
\expandafter\def\csname cv@h.codenet_opt.TBHF3.keys\endcsname{20}
\expandafter\def\csname cv@h.codenet_opt.TBHF3.n\endcsname{5{,}566}
\expandafter\def\csname cv@h.codenet_opt.TBHF3.nominal\endcsname{0.13}
\expandafter\def\csname cv@h.codenet_opt.TBHF3.p\endcsname{0.85}
\expandafter\def\csname cv@h.codenet_opt.TBHF3.per10k\endcsname{9}
\expandafter\def\csname cvd@h.codenet_opt.TBHF3.per10k\endcsname{5{,}566}
\expandafter\def\csname cv@h.codenet_opt.TBHF3.persist\endcsname{0.0}
\expandafter\def\csname cvn@h.codenet_opt.TBHF3.persist\endcsname{0}
\expandafter\def\csname cvd@h.codenet_opt.TBHF3.persist\endcsname{96}
\expandafter\def\csname cv@h.codenet_opt.TBHF3.ratio\endcsname{0.91}
\expandafter\def\csname cvlo@h.codenet_opt.TBHF3.ratio\endcsname{0.73}
\expandafter\def\csname cvhi@h.codenet_opt.TBHF3.ratio\endcsname{1.1}
\expandafter\def\csname cv@h.codenet_opt.TBMLUNI4.anykey\endcsname{0.0}
\expandafter\def\csname cvn@h.codenet_opt.TBMLUNI4.anykey\endcsname{0}
\expandafter\def\csname cvd@h.codenet_opt.TBMLUNI4.anykey\endcsname{5{,}566}
\expandafter\def\csname cv@h.codenet_opt.TBMLUNI4.class30\endcsname{0}
\expandafter\def\csname cv@h.codenet_opt.TBMLUNI4.def\endcsname{0.0}
\expandafter\def\csname cvn@h.codenet_opt.TBMLUNI4.def\endcsname{0}
\expandafter\def\csname cvd@h.codenet_opt.TBMLUNI4.def\endcsname{5{,}566}
\expandafter\def\csname cv@h.codenet_opt.TBMLUNI4.ka\endcsname{0}
\expandafter\def\csname cvd@h.codenet_opt.TBMLUNI4.ka\endcsname{5{,}566}
\expandafter\def\csname cvlo@h.codenet_opt.TBMLUNI4.ka\endcsname{0}
\expandafter\def\csname cvhi@h.codenet_opt.TBMLUNI4.ka\endcsname{0}
\expandafter\def\csname cv@h.codenet_opt.TBMLUNI4.keys\endcsname{20}
\expandafter\def\csname cv@h.codenet_opt.TBMLUNI4.n\endcsname{5{,}566}
\expandafter\def\csname cv@h.codenet_opt.TBMLUNI4.nominal\endcsname{0.0032}
\expandafter\def\csname cv@h.codenet_opt.TBMLUNI4.p\endcsname{1.0}
\expandafter\def\csname cv@h.codenet_opt.TBMLUNI4.per10k\endcsname{0}
\expandafter\def\csname cvd@h.codenet_opt.TBMLUNI4.per10k\endcsname{5{,}566}
\expandafter\def\csname cv@h.codenet_opt.TBMLUNI4.ratio\endcsname{0}
\expandafter\def\csname cvlo@h.codenet_opt.TBMLUNI4.ratio\endcsname{0}
\expandafter\def\csname cvhi@h.codenet_opt.TBMLUNI4.ratio\endcsname{0}
\expandafter\def\csname cv@h.codenet_opt.UNI6.anykey\endcsname{40.2}
\expandafter\def\csname cvn@h.codenet_opt.UNI6.anykey\endcsname{2{,}240}
\expandafter\def\csname cvd@h.codenet_opt.UNI6.anykey\endcsname{5{,}566}
\expandafter\def\csname cv@h.codenet_opt.UNI6.class30\endcsname{97.7}
\expandafter\def\csname cv@h.codenet_opt.UNI6.def\endcsname{13.1}
\expandafter\def\csname cvn@h.codenet_opt.UNI6.def\endcsname{731}
\expandafter\def\csname cvd@h.codenet_opt.UNI6.def\endcsname{5{,}566}
\expandafter\def\csname cv@h.codenet_opt.UNI6.ka\endcsname{11.8}
\expandafter\def\csname cvd@h.codenet_opt.UNI6.ka\endcsname{5{,}566}
\expandafter\def\csname cvlo@h.codenet_opt.UNI6.ka\endcsname{11.3}
\expandafter\def\csname cvhi@h.codenet_opt.UNI6.ka\endcsname{12.3}
\expandafter\def\csname cv@h.codenet_opt.UNI6.keys\endcsname{20}
\expandafter\def\csname cv@h.codenet_opt.UNI6.n\endcsname{5{,}566}
\expandafter\def\csname cv@h.codenet_opt.UNI6.nominal\endcsname{0.000000099}
\expandafter\def\csname cv@h.codenet_opt.UNI6.p\endcsname{<0.0001}
\expandafter\def\csname cv@h.codenet_opt.UNI6.per10k\endcsname{1{,}177}
\expandafter\def\csname cvd@h.codenet_opt.UNI6.per10k\endcsname{5{,}566}
\expandafter\def\csname cv@h.codenet_opt.UNI6.persist\endcsname{26.2}
\expandafter\def\csname cvn@h.codenet_opt.UNI6.persist\endcsname{586}
\expandafter\def\csname cvd@h.codenet_opt.UNI6.persist\endcsname{2{,}240}
\expandafter\def\csname cv@h.codenet_opt.UNI6.ratio\endcsname{356{,}489{,}974}
\expandafter\def\csname cvlo@h.codenet_opt.UNI6.ratio\endcsname{345{,}269{,}175}
\expandafter\def\csname cvhi@h.codenet_opt.UNI6.ratio\endcsname{367{,}738{,}532}
\expandafter\def\csname cv@h.codenet_opt.UNIdyn.anykey\endcsname{0.0}
\expandafter\def\csname cvn@h.codenet_opt.UNIdyn.anykey\endcsname{0}
\expandafter\def\csname cvd@h.codenet_opt.UNIdyn.anykey\endcsname{5{,}566}
\expandafter\def\csname cv@h.codenet_opt.UNIdyn.class30\endcsname{0}
\expandafter\def\csname cv@h.codenet_opt.UNIdyn.def\endcsname{0.0}
\expandafter\def\csname cvn@h.codenet_opt.UNIdyn.def\endcsname{0}
\expandafter\def\csname cvd@h.codenet_opt.UNIdyn.def\endcsname{5{,}566}
\expandafter\def\csname cv@h.codenet_opt.UNIdyn.ka\endcsname{0}
\expandafter\def\csname cvd@h.codenet_opt.UNIdyn.ka\endcsname{5{,}566}
\expandafter\def\csname cvlo@h.codenet_opt.UNIdyn.ka\endcsname{0}
\expandafter\def\csname cvhi@h.codenet_opt.UNIdyn.ka\endcsname{0}
\expandafter\def\csname cv@h.codenet_opt.UNIdyn.keys\endcsname{20}
\expandafter\def\csname cv@h.codenet_opt.UNIdyn.n\endcsname{5{,}566}
\expandafter\def\csname cv@h.codenet_opt.UNIdyn.nominal\endcsname{0.0032}
\expandafter\def\csname cv@h.codenet_opt.UNIdyn.p\endcsname{1.0}
\expandafter\def\csname cv@h.codenet_opt.UNIdyn.per10k\endcsname{0}
\expandafter\def\csname cvd@h.codenet_opt.UNIdyn.per10k\endcsname{5{,}566}
\expandafter\def\csname cv@h.codenet_opt.UNIdyn.ratio\endcsname{0}
\expandafter\def\csname cvlo@h.codenet_opt.UNIdyn.ratio\endcsname{0}
\expandafter\def\csname cvhi@h.codenet_opt.UNIdyn.ratio\endcsname{0}
\expandafter\def\csname cv@h.ellipse.HF3.anykey\endcsname{19.8}
\expandafter\def\csname cvn@h.ellipse.HF3.anykey\endcsname{1{,}132}
\expandafter\def\csname cvd@h.ellipse.HF3.anykey\endcsname{5{,}719}
\expandafter\def\csname cv@h.ellipse.HF3.class30\endcsname{30.7}
\expandafter\def\csname cv@h.ellipse.HF3.def\endcsname{0.79}
\expandafter\def\csname cvn@h.ellipse.HF3.def\endcsname{45}
\expandafter\def\csname cvd@h.ellipse.HF3.def\endcsname{5{,}719}
\expandafter\def\csname cv@h.ellipse.HF3.ka\endcsname{1.2}
\expandafter\def\csname cvd@h.ellipse.HF3.ka\endcsname{5{,}719}
\expandafter\def\csname cvlo@h.ellipse.HF3.ka\endcsname{1.1}
\expandafter\def\csname cvhi@h.ellipse.HF3.ka\endcsname{1.3}
\expandafter\def\csname cv@h.ellipse.HF3.keys\endcsname{20}
\expandafter\def\csname cv@h.ellipse.HF3.n\endcsname{5{,}719}
\expandafter\def\csname cv@h.ellipse.HF3.nominal\endcsname{0.13}
\expandafter\def\csname cv@h.ellipse.HF3.p\endcsname{<0.0001}
\expandafter\def\csname cv@h.ellipse.HF3.per10k\endcsname{121}
\expandafter\def\csname cvd@h.ellipse.HF3.per10k\endcsname{5{,}719}
\expandafter\def\csname cv@h.ellipse.HF3.persist\endcsname{0.0}
\expandafter\def\csname cvn@h.ellipse.HF3.persist\endcsname{0}
\expandafter\def\csname cvd@h.ellipse.HF3.persist\endcsname{1{,}132}
\expandafter\def\csname cv@h.ellipse.HF3.ratio\endcsname{7.2}
\expandafter\def\csname cvlo@h.ellipse.HF3.ratio\endcsname{6.8}
\expandafter\def\csname cvhi@h.ellipse.HF3.ratio\endcsname{7.7}
\expandafter\def\csname cv@h.ellipse.HF3fix.def\endcsname{0.05}
\expandafter\def\csname cvn@h.ellipse.HF3fix.def\endcsname{3}
\expandafter\def\csname cvd@h.ellipse.HF3fix.def\endcsname{5{,}719}
\expandafter\def\csname cv@h.ellipse.HF3fix.ka\endcsname{0.14}
\expandafter\def\csname cvd@h.ellipse.HF3fix.ka\endcsname{5{,}719}
\expandafter\def\csname cvlo@h.ellipse.HF3fix.ka\endcsname{0.12}
\expandafter\def\csname cvhi@h.ellipse.HF3fix.ka\endcsname{0.17}
\expandafter\def\csname cv@h.ellipse.HF3fix.nominal\endcsname{0.13}
\expandafter\def\csname cv@h.ellipse.HF3fix.ratio\endcsname{0.83}
\expandafter\def\csname cvlo@h.ellipse.HF3fix.ratio\endcsname{0.70}
\expandafter\def\csname cvhi@h.ellipse.HF3fix.ratio\endcsname{0.96}
\expandafter\def\csname cv@h.ellipse.KGWX4.anykey\endcsname{14.1}
\expandafter\def\csname cvn@h.ellipse.KGWX4.anykey\endcsname{809}
\expandafter\def\csname cvd@h.ellipse.KGWX4.anykey\endcsname{5{,}719}
\expandafter\def\csname cv@h.ellipse.KGWX4.class30\endcsname{20.6}
\expandafter\def\csname cv@h.ellipse.KGWX4.def\endcsname{0.07}
\expandafter\def\csname cvn@h.ellipse.KGWX4.def\endcsname{4}
\expandafter\def\csname cvd@h.ellipse.KGWX4.def\endcsname{5{,}719}
\expandafter\def\csname cv@h.ellipse.KGWX4.ka\endcsname{0.77}
\expandafter\def\csname cvd@h.ellipse.KGWX4.ka\endcsname{5{,}719}
\expandafter\def\csname cvlo@h.ellipse.KGWX4.ka\endcsname{0.72}
\expandafter\def\csname cvhi@h.ellipse.KGWX4.ka\endcsname{0.82}
\expandafter\def\csname cv@h.ellipse.KGWX4.keys\endcsname{20}
\expandafter\def\csname cv@h.ellipse.KGWX4.n\endcsname{5{,}719}
\expandafter\def\csname cv@h.ellipse.KGWX4.nominal\endcsname{0.0032}
\expandafter\def\csname cv@h.ellipse.KGWX4.p\endcsname{<0.0001}
\expandafter\def\csname cv@h.ellipse.KGWX4.per10k\endcsname{77}
\expandafter\def\csname cvd@h.ellipse.KGWX4.per10k\endcsname{5{,}719}
\expandafter\def\csname cv@h.ellipse.KGWX4.persist\endcsname{0.0}
\expandafter\def\csname cvn@h.ellipse.KGWX4.persist\endcsname{0}
\expandafter\def\csname cvd@h.ellipse.KGWX4.persist\endcsname{809}
\expandafter\def\csname cv@h.ellipse.KGWX4.ratio\endcsname{143}
\expandafter\def\csname cvlo@h.ellipse.KGWX4.ratio\endcsname{134}
\expandafter\def\csname cvhi@h.ellipse.KGWX4.ratio\endcsname{153}
\expandafter\def\csname cv@h.ellipse.KGWX4nd.anykey\endcsname{18.5}
\expandafter\def\csname cvn@h.ellipse.KGWX4nd.anykey\endcsname{1{,}056}
\expandafter\def\csname cvd@h.ellipse.KGWX4nd.anykey\endcsname{5{,}719}
\expandafter\def\csname cv@h.ellipse.KGWX4nd.class30\endcsname{27.0}
\expandafter\def\csname cv@h.ellipse.KGWX4nd.def\endcsname{0.10}
\expandafter\def\csname cvn@h.ellipse.KGWX4nd.def\endcsname{6}
\expandafter\def\csname cvd@h.ellipse.KGWX4nd.def\endcsname{5{,}719}
\expandafter\def\csname cv@h.ellipse.KGWX4nd.ka\endcsname{1.0}
\expandafter\def\csname cvd@h.ellipse.KGWX4nd.ka\endcsname{5{,}719}
\expandafter\def\csname cvlo@h.ellipse.KGWX4nd.ka\endcsname{0.98}
\expandafter\def\csname cvhi@h.ellipse.KGWX4nd.ka\endcsname{1.1}
\expandafter\def\csname cv@h.ellipse.KGWX4nd.keys\endcsname{20}
\expandafter\def\csname cv@h.ellipse.KGWX4nd.n\endcsname{5{,}719}
\expandafter\def\csname cv@h.ellipse.KGWX4nd.nominal\endcsname{0.0032}
\expandafter\def\csname cv@h.ellipse.KGWX4nd.p\endcsname{<0.0001}
\expandafter\def\csname cv@h.ellipse.KGWX4nd.per10k\endcsname{104}
\expandafter\def\csname cvd@h.ellipse.KGWX4nd.per10k\endcsname{5{,}719}
\expandafter\def\csname cv@h.ellipse.KGWX4nd.persist\endcsname{0.0}
\expandafter\def\csname cvn@h.ellipse.KGWX4nd.persist\endcsname{0}
\expandafter\def\csname cvd@h.ellipse.KGWX4nd.persist\endcsname{1{,}056}
\expandafter\def\csname cv@h.ellipse.KGWX4nd.ratio\endcsname{197}
\expandafter\def\csname cvlo@h.ellipse.KGWX4nd.ratio\endcsname{185}
\expandafter\def\csname cvhi@h.ellipse.KGWX4nd.ratio\endcsname{209}
\expandafter\def\csname cv@h.ellipse.MLEXP.anykey\endcsname{0.19}
\expandafter\def\csname cvn@h.ellipse.MLEXP.anykey\endcsname{11}
\expandafter\def\csname cvd@h.ellipse.MLEXP.anykey\endcsname{5{,}719}
\expandafter\def\csname cv@h.ellipse.MLEXP.class30\endcsname{1.1}
\expandafter\def\csname cv@h.ellipse.MLEXP.def\endcsname{0.03}
\expandafter\def\csname cvn@h.ellipse.MLEXP.def\endcsname{2}
\expandafter\def\csname cvd@h.ellipse.MLEXP.def\endcsname{5{,}719}
\expandafter\def\csname cv@h.ellipse.MLEXP.ka\endcsname{0.038}
\expandafter\def\csname cvd@h.ellipse.MLEXP.ka\endcsname{5{,}719}
\expandafter\def\csname cvlo@h.ellipse.MLEXP.ka\endcsname{0.017}
\expandafter\def\csname cvhi@h.ellipse.MLEXP.ka\endcsname{0.063}
\expandafter\def\csname cv@h.ellipse.MLEXP.keys\endcsname{5}
\expandafter\def\csname cv@h.ellipse.MLEXP.n\endcsname{5{,}719}
\expandafter\def\csname cv@h.ellipse.MLEXP.nominal\endcsname{0.010}
\expandafter\def\csname cv@h.ellipse.MLEXP.p\endcsname{0.0012}
\expandafter\def\csname cv@h.ellipse.MLEXP.per10k\endcsname{4}
\expandafter\def\csname cvd@h.ellipse.MLEXP.per10k\endcsname{5{,}719}
\expandafter\def\csname cv@h.ellipse.MLEXP.persist\endcsname{0.0}
\expandafter\def\csname cvn@h.ellipse.MLEXP.persist\endcsname{0}
\expandafter\def\csname cvd@h.ellipse.MLEXP.persist\endcsname{11}
\expandafter\def\csname cv@h.ellipse.MLEXP.ratio\endcsname{3.8}
\expandafter\def\csname cvlo@h.ellipse.MLEXP.ratio\endcsname{1.7}
\expandafter\def\csname cvhi@h.ellipse.MLEXP.ratio\endcsname{6.3}
\expandafter\def\csname cv@h.ellipse.MLKGW4.anykey\endcsname{2.9}
\expandafter\def\csname cvn@h.ellipse.MLKGW4.anykey\endcsname{167}
\expandafter\def\csname cvd@h.ellipse.MLKGW4.anykey\endcsname{5{,}719}
\expandafter\def\csname cv@h.ellipse.MLKGW4.class30\endcsname{4.8}
\expandafter\def\csname cv@h.ellipse.MLKGW4.def\endcsname{0.23}
\expandafter\def\csname cvn@h.ellipse.MLKGW4.def\endcsname{13}
\expandafter\def\csname cvd@h.ellipse.MLKGW4.def\endcsname{5{,}719}
\expandafter\def\csname cv@h.ellipse.MLKGW4.ka\endcsname{0.16}
\expandafter\def\csname cvd@h.ellipse.MLKGW4.ka\endcsname{5{,}719}
\expandafter\def\csname cvlo@h.ellipse.MLKGW4.ka\endcsname{0.14}
\expandafter\def\csname cvhi@h.ellipse.MLKGW4.ka\endcsname{0.19}
\expandafter\def\csname cv@h.ellipse.MLKGW4.keys\endcsname{20}
\expandafter\def\csname cv@h.ellipse.MLKGW4.n\endcsname{5{,}719}
\expandafter\def\csname cv@h.ellipse.MLKGW4.nominal\endcsname{0.0032}
\expandafter\def\csname cv@h.ellipse.MLKGW4.p\endcsname{<0.0001}
\expandafter\def\csname cv@h.ellipse.MLKGW4.per10k\endcsname{16}
\expandafter\def\csname cvd@h.ellipse.MLKGW4.per10k\endcsname{5{,}719}
\expandafter\def\csname cv@h.ellipse.MLKGW4.persist\endcsname{0.0}
\expandafter\def\csname cvn@h.ellipse.MLKGW4.persist\endcsname{0}
\expandafter\def\csname cvd@h.ellipse.MLKGW4.persist\endcsname{167}
\expandafter\def\csname cv@h.ellipse.MLKGW4.ratio\endcsname{53.6}
\expandafter\def\csname cvlo@h.ellipse.MLKGW4.ratio\endcsname{45.3}
\expandafter\def\csname cvhi@h.ellipse.MLKGW4.ratio\endcsname{62.3}
\expandafter\def\csname cv@h.ellipse.MLSYN.anykey\endcsname{0.68}
\expandafter\def\csname cvn@h.ellipse.MLSYN.anykey\endcsname{39}
\expandafter\def\csname cvd@h.ellipse.MLSYN.anykey\endcsname{5{,}719}
\expandafter\def\csname cv@h.ellipse.MLSYN.class30\endcsname{1.4}
\expandafter\def\csname cv@h.ellipse.MLSYN.def\endcsname{0.02}
\expandafter\def\csname cvn@h.ellipse.MLSYN.def\endcsname{1}
\expandafter\def\csname cvd@h.ellipse.MLSYN.def\endcsname{5{,}719}
\expandafter\def\csname cv@h.ellipse.MLSYN.ka\endcsname{0.048}
\expandafter\def\csname cvd@h.ellipse.MLSYN.ka\endcsname{5{,}719}
\expandafter\def\csname cvlo@h.ellipse.MLSYN.ka\endcsname{0.031}
\expandafter\def\csname cvhi@h.ellipse.MLSYN.ka\endcsname{0.067}
\expandafter\def\csname cv@h.ellipse.MLSYN.keys\endcsname{20}
\expandafter\def\csname cv@h.ellipse.MLSYN.n\endcsname{5{,}719}
\expandafter\def\csname cv@h.ellipse.MLSYN.p\endcsname{0.15}
\expandafter\def\csname cv@h.ellipse.MLSYN.per10k\endcsname{5}
\expandafter\def\csname cvd@h.ellipse.MLSYN.per10k\endcsname{5{,}719}
\expandafter\def\csname cv@h.ellipse.MLSYN.persist\endcsname{0.0}
\expandafter\def\csname cvn@h.ellipse.MLSYN.persist\endcsname{0}
\expandafter\def\csname cvd@h.ellipse.MLSYN.persist\endcsname{39}
\expandafter\def\csname cv@h.ellipse.MLSYN.ratio\endcsname{1.2}
\expandafter\def\csname cvlo@h.ellipse.MLSYN.ratio\endcsname{0.85}
\expandafter\def\csname cvhi@h.ellipse.MLSYN.ratio\endcsname{1.6}
\expandafter\def\csname cv@h.ellipse.MLUNI4.anykey\endcsname{69.6}
\expandafter\def\csname cvn@h.ellipse.MLUNI4.anykey\endcsname{3{,}981}
\expandafter\def\csname cvd@h.ellipse.MLUNI4.anykey\endcsname{5{,}719}
\expandafter\def\csname cv@h.ellipse.MLUNI4.class30\endcsname{85.2}
\expandafter\def\csname cv@h.ellipse.MLUNI4.def\endcsname{0.96}
\expandafter\def\csname cvn@h.ellipse.MLUNI4.def\endcsname{55}
\expandafter\def\csname cvd@h.ellipse.MLUNI4.def\endcsname{5{,}719}
\expandafter\def\csname cv@h.ellipse.MLUNI4.ka\endcsname{6.2}
\expandafter\def\csname cvd@h.ellipse.MLUNI4.ka\endcsname{5{,}719}
\expandafter\def\csname cvlo@h.ellipse.MLUNI4.ka\endcsname{6.0}
\expandafter\def\csname cvhi@h.ellipse.MLUNI4.ka\endcsname{6.3}
\expandafter\def\csname cv@h.ellipse.MLUNI4.keys\endcsname{20}
\expandafter\def\csname cv@h.ellipse.MLUNI4.n\endcsname{5{,}719}
\expandafter\def\csname cv@h.ellipse.MLUNI4.nominal\endcsname{0.0032}
\expandafter\def\csname cv@h.ellipse.MLUNI4.p\endcsname{<0.0001}
\expandafter\def\csname cv@h.ellipse.MLUNI4.per10k\endcsname{617}
\expandafter\def\csname cvd@h.ellipse.MLUNI4.per10k\endcsname{5{,}719}
\expandafter\def\csname cv@h.ellipse.MLUNI4.persist\endcsname{0.0}
\expandafter\def\csname cvn@h.ellipse.MLUNI4.persist\endcsname{0}
\expandafter\def\csname cvd@h.ellipse.MLUNI4.persist\endcsname{3{,}981}
\expandafter\def\csname cv@h.ellipse.MLUNI4.ratio\endcsname{2{,}043}
\expandafter\def\csname cvlo@h.ellipse.MLUNI4.ratio\endcsname{1{,}995}
\expandafter\def\csname cvhi@h.ellipse.MLUNI4.ratio\endcsname{2{,}092}
\expandafter\def\csname cv@h.ellipse.SYNF.anykey\endcsname{1.8}
\expandafter\def\csname cvn@h.ellipse.SYNF.anykey\endcsname{103}
\expandafter\def\csname cvd@h.ellipse.SYNF.anykey\endcsname{5{,}719}
\expandafter\def\csname cv@h.ellipse.SYNF.class30\endcsname{2.7}
\expandafter\def\csname cv@h.ellipse.SYNF.def\endcsname{0.05}
\expandafter\def\csname cvn@h.ellipse.SYNF.def\endcsname{3}
\expandafter\def\csname cvd@h.ellipse.SYNF.def\endcsname{5{,}719}
\expandafter\def\csname cv@h.ellipse.SYNF.ka\endcsname{0.091}
\expandafter\def\csname cvd@h.ellipse.SYNF.ka\endcsname{5{,}719}
\expandafter\def\csname cvlo@h.ellipse.SYNF.ka\endcsname{0.074}
\expandafter\def\csname cvhi@h.ellipse.SYNF.ka\endcsname{0.11}
\expandafter\def\csname cv@h.ellipse.SYNF.keys\endcsname{20}
\expandafter\def\csname cv@h.ellipse.SYNF.n\endcsname{5{,}719}
\expandafter\def\csname cv@h.ellipse.SYNF.nominal\endcsname{0.10}
\expandafter\def\csname cv@h.ellipse.SYNF.p\endcsname{0.75}
\expandafter\def\csname cv@h.ellipse.SYNF.per10k\endcsname{9}
\expandafter\def\csname cvd@h.ellipse.SYNF.per10k\endcsname{5{,}719}
\expandafter\def\csname cv@h.ellipse.SYNF.persist\endcsname{0.0}
\expandafter\def\csname cvn@h.ellipse.SYNF.persist\endcsname{0}
\expandafter\def\csname cvd@h.ellipse.SYNF.persist\endcsname{103}
\expandafter\def\csname cv@h.ellipse.SYNF.ratio\endcsname{0.94}
\expandafter\def\csname cvlo@h.ellipse.SYNF.ratio\endcsname{0.77}
\expandafter\def\csname cvhi@h.ellipse.SYNF.ratio\endcsname{1.1}
\expandafter\def\csname cv@h.ellipse.SYNF4.anykey\endcsname{0.19}
\expandafter\def\csname cvn@h.ellipse.SYNF4.anykey\endcsname{11}
\expandafter\def\csname cvd@h.ellipse.SYNF4.anykey\endcsname{5{,}719}
\expandafter\def\csname cv@h.ellipse.SYNF4.class30\endcsname{0.29}
\expandafter\def\csname cv@h.ellipse.SYNF4.def\endcsname{0.0}
\expandafter\def\csname cvn@h.ellipse.SYNF4.def\endcsname{0}
\expandafter\def\csname cvd@h.ellipse.SYNF4.def\endcsname{5{,}719}
\expandafter\def\csname cv@h.ellipse.SYNF4.ka\endcsname{0.0096}
\expandafter\def\csname cvd@h.ellipse.SYNF4.ka\endcsname{5{,}719}
\expandafter\def\csname cvlo@h.ellipse.SYNF4.ka\endcsname{0.0044}
\expandafter\def\csname cvhi@h.ellipse.SYNF4.ka\endcsname{0.016}
\expandafter\def\csname cv@h.ellipse.SYNF4.keys\endcsname{20}
\expandafter\def\csname cv@h.ellipse.SYNF4.n\endcsname{5{,}719}
\expandafter\def\csname cv@h.ellipse.SYNF4.nominal\endcsname{0.010}
\expandafter\def\csname cv@h.ellipse.SYNF4.p\endcsname{0.59}
\expandafter\def\csname cv@h.ellipse.SYNF4.per10k\endcsname{1}
\expandafter\def\csname cvd@h.ellipse.SYNF4.per10k\endcsname{5{,}719}
\expandafter\def\csname cv@h.ellipse.SYNF4.persist\endcsname{0.0}
\expandafter\def\csname cvn@h.ellipse.SYNF4.persist\endcsname{0}
\expandafter\def\csname cvd@h.ellipse.SYNF4.persist\endcsname{11}
\expandafter\def\csname cv@h.ellipse.SYNF4.ratio\endcsname{1.00}
\expandafter\def\csname cvlo@h.ellipse.SYNF4.ratio\endcsname{0.45}
\expandafter\def\csname cvhi@h.ellipse.SYNF4.ratio\endcsname{1.6}
\expandafter\def\csname cv@h.ellipse.TBHF3.anykey\endcsname{1.7}
\expandafter\def\csname cvn@h.ellipse.TBHF3.anykey\endcsname{99}
\expandafter\def\csname cvd@h.ellipse.TBHF3.anykey\endcsname{5{,}719}
\expandafter\def\csname cv@h.ellipse.TBHF3.class30\endcsname{2.6}
\expandafter\def\csname cv@h.ellipse.TBHF3.def\endcsname{0.05}
\expandafter\def\csname cvn@h.ellipse.TBHF3.def\endcsname{3}
\expandafter\def\csname cvd@h.ellipse.TBHF3.def\endcsname{5{,}719}
\expandafter\def\csname cv@h.ellipse.TBHF3.ka\endcsname{0.088}
\expandafter\def\csname cvd@h.ellipse.TBHF3.ka\endcsname{5{,}719}
\expandafter\def\csname cvlo@h.ellipse.TBHF3.ka\endcsname{0.071}
\expandafter\def\csname cvhi@h.ellipse.TBHF3.ka\endcsname{0.11}
\expandafter\def\csname cv@h.ellipse.TBHF3.keys\endcsname{20}
\expandafter\def\csname cv@h.ellipse.TBHF3.n\endcsname{5{,}719}
\expandafter\def\csname cv@h.ellipse.TBHF3.nominal\endcsname{0.13}
\expandafter\def\csname cv@h.ellipse.TBHF3.p\endcsname{0.99}
\expandafter\def\csname cv@h.ellipse.TBHF3.per10k\endcsname{9}
\expandafter\def\csname cvd@h.ellipse.TBHF3.per10k\endcsname{5{,}719}
\expandafter\def\csname cv@h.ellipse.TBHF3.persist\endcsname{0.0}
\expandafter\def\csname cvn@h.ellipse.TBHF3.persist\endcsname{0}
\expandafter\def\csname cvd@h.ellipse.TBHF3.persist\endcsname{99}
\expandafter\def\csname cv@h.ellipse.TBHF3.ratio\endcsname{0.80}
\expandafter\def\csname cvlo@h.ellipse.TBHF3.ratio\endcsname{0.64}
\expandafter\def\csname cvhi@h.ellipse.TBHF3.ratio\endcsname{0.96}
\expandafter\def\csname cv@h.ellipse.TBKGWX4s.anykey\endcsname{0.02}
\expandafter\def\csname cvn@h.ellipse.TBKGWX4s.anykey\endcsname{1}
\expandafter\def\csname cvd@h.ellipse.TBKGWX4s.anykey\endcsname{5{,}719}
\expandafter\def\csname cv@h.ellipse.TBKGWX4s.class30\endcsname{0.10}
\expandafter\def\csname cv@h.ellipse.TBKGWX4s.def\endcsname{0.0}
\expandafter\def\csname cvn@h.ellipse.TBKGWX4s.def\endcsname{0}
\expandafter\def\csname cvd@h.ellipse.TBKGWX4s.def\endcsname{5{,}719}
\expandafter\def\csname cv@h.ellipse.TBKGWX4s.ka\endcsname{0.0035}
\expandafter\def\csname cvd@h.ellipse.TBKGWX4s.ka\endcsname{5{,}719}
\expandafter\def\csname cvlo@h.ellipse.TBKGWX4s.ka\endcsname{0}
\expandafter\def\csname cvhi@h.ellipse.TBKGWX4s.ka\endcsname{0.010}
\expandafter\def\csname cv@h.ellipse.TBKGWX4s.keys\endcsname{5}
\expandafter\def\csname cv@h.ellipse.TBKGWX4s.n\endcsname{5{,}719}
\expandafter\def\csname cv@h.ellipse.TBKGWX4s.nominal\endcsname{0.0032}
\expandafter\def\csname cv@h.ellipse.TBKGWX4s.p\endcsname{0.36}
\expandafter\def\csname cv@h.ellipse.TBKGWX4s.per10k\endcsname{0}
\expandafter\def\csname cvd@h.ellipse.TBKGWX4s.per10k\endcsname{5{,}719}
\expandafter\def\csname cv@h.ellipse.TBKGWX4s.persist\endcsname{0.0}
\expandafter\def\csname cvn@h.ellipse.TBKGWX4s.persist\endcsname{0}
\expandafter\def\csname cvd@h.ellipse.TBKGWX4s.persist\endcsname{1}
\expandafter\def\csname cv@h.ellipse.TBKGWX4s.ratio\endcsname{1.4}
\expandafter\def\csname cvlo@h.ellipse.TBKGWX4s.ratio\endcsname{0}
\expandafter\def\csname cvhi@h.ellipse.TBKGWX4s.ratio\endcsname{4.2}
\expandafter\def\csname cv@h.ellipse.TBMLEXP.anykey\endcsname{0.03}
\expandafter\def\csname cvn@h.ellipse.TBMLEXP.anykey\endcsname{2}
\expandafter\def\csname cvd@h.ellipse.TBMLEXP.anykey\endcsname{5{,}719}
\expandafter\def\csname cv@h.ellipse.TBMLEXP.class30\endcsname{0.21}
\expandafter\def\csname cv@h.ellipse.TBMLEXP.def\endcsname{0.0}
\expandafter\def\csname cvn@h.ellipse.TBMLEXP.def\endcsname{0}
\expandafter\def\csname cvd@h.ellipse.TBMLEXP.def\endcsname{5{,}719}
\expandafter\def\csname cv@h.ellipse.TBMLEXP.ka\endcsname{0.0070}
\expandafter\def\csname cvd@h.ellipse.TBMLEXP.ka\endcsname{5{,}719}
\expandafter\def\csname cvlo@h.ellipse.TBMLEXP.ka\endcsname{0}
\expandafter\def\csname cvhi@h.ellipse.TBMLEXP.ka\endcsname{0.017}
\expandafter\def\csname cv@h.ellipse.TBMLEXP.keys\endcsname{5}
\expandafter\def\csname cv@h.ellipse.TBMLEXP.n\endcsname{5{,}719}
\expandafter\def\csname cv@h.ellipse.TBMLEXP.nominal\endcsname{0.010}
\expandafter\def\csname cv@h.ellipse.TBMLEXP.p\endcsname{0.67}
\expandafter\def\csname cv@h.ellipse.TBMLEXP.per10k\endcsname{1}
\expandafter\def\csname cvd@h.ellipse.TBMLEXP.per10k\endcsname{5{,}719}
\expandafter\def\csname cv@h.ellipse.TBMLEXP.persist\endcsname{0.0}
\expandafter\def\csname cvn@h.ellipse.TBMLEXP.persist\endcsname{0}
\expandafter\def\csname cvd@h.ellipse.TBMLEXP.persist\endcsname{2}
\expandafter\def\csname cv@h.ellipse.TBMLEXP.ratio\endcsname{0.70}
\expandafter\def\csname cvlo@h.ellipse.TBMLEXP.ratio\endcsname{0}
\expandafter\def\csname cvhi@h.ellipse.TBMLEXP.ratio\endcsname{1.7}
\expandafter\def\csname cv@h.ellipse.TBMLKGW4.anykey\endcsname{0.03}
\expandafter\def\csname cvn@h.ellipse.TBMLKGW4.anykey\endcsname{2}
\expandafter\def\csname cvd@h.ellipse.TBMLKGW4.anykey\endcsname{5{,}719}
\expandafter\def\csname cv@h.ellipse.TBMLKGW4.class30\endcsname{0.052}
\expandafter\def\csname cv@h.ellipse.TBMLKGW4.def\endcsname{0.0}
\expandafter\def\csname cvn@h.ellipse.TBMLKGW4.def\endcsname{0}
\expandafter\def\csname cvd@h.ellipse.TBMLKGW4.def\endcsname{5{,}719}
\expandafter\def\csname cv@h.ellipse.TBMLKGW4.ka\endcsname{0.0017}
\expandafter\def\csname cvd@h.ellipse.TBMLKGW4.ka\endcsname{5{,}719}
\expandafter\def\csname cvlo@h.ellipse.TBMLKGW4.ka\endcsname{0}
\expandafter\def\csname cvhi@h.ellipse.TBMLKGW4.ka\endcsname{0.0044}
\expandafter\def\csname cv@h.ellipse.TBMLKGW4.keys\endcsname{20}
\expandafter\def\csname cv@h.ellipse.TBMLKGW4.n\endcsname{5{,}719}
\expandafter\def\csname cv@h.ellipse.TBMLKGW4.nominal\endcsname{0.0032}
\expandafter\def\csname cv@h.ellipse.TBMLKGW4.p\endcsname{0.67}
\expandafter\def\csname cv@h.ellipse.TBMLKGW4.per10k\endcsname{0}
\expandafter\def\csname cvd@h.ellipse.TBMLKGW4.per10k\endcsname{5{,}719}
\expandafter\def\csname cv@h.ellipse.TBMLKGW4.persist\endcsname{0.0}
\expandafter\def\csname cvn@h.ellipse.TBMLKGW4.persist\endcsname{0}
\expandafter\def\csname cvd@h.ellipse.TBMLKGW4.persist\endcsname{2}
\expandafter\def\csname cv@h.ellipse.TBMLKGW4.ratio\endcsname{0.70}
\expandafter\def\csname cvlo@h.ellipse.TBMLKGW4.ratio\endcsname{0}
\expandafter\def\csname cvhi@h.ellipse.TBMLKGW4.ratio\endcsname{1.7}
\expandafter\def\csname cv@h.ellipse.TBMLUNI4.anykey\endcsname{0.03}
\expandafter\def\csname cvn@h.ellipse.TBMLUNI4.anykey\endcsname{2}
\expandafter\def\csname cvd@h.ellipse.TBMLUNI4.anykey\endcsname{5{,}719}
\expandafter\def\csname cv@h.ellipse.TBMLUNI4.class30\endcsname{0.052}
\expandafter\def\csname cv@h.ellipse.TBMLUNI4.def\endcsname{0.0}
\expandafter\def\csname cvn@h.ellipse.TBMLUNI4.def\endcsname{0}
\expandafter\def\csname cvd@h.ellipse.TBMLUNI4.def\endcsname{5{,}719}
\expandafter\def\csname cv@h.ellipse.TBMLUNI4.ka\endcsname{0.0017}
\expandafter\def\csname cvd@h.ellipse.TBMLUNI4.ka\endcsname{5{,}719}
\expandafter\def\csname cvlo@h.ellipse.TBMLUNI4.ka\endcsname{0}
\expandafter\def\csname cvhi@h.ellipse.TBMLUNI4.ka\endcsname{0.0044}
\expandafter\def\csname cv@h.ellipse.TBMLUNI4.keys\endcsname{20}
\expandafter\def\csname cv@h.ellipse.TBMLUNI4.n\endcsname{5{,}719}
\expandafter\def\csname cv@h.ellipse.TBMLUNI4.nominal\endcsname{0.0032}
\expandafter\def\csname cv@h.ellipse.TBMLUNI4.p\endcsname{0.67}
\expandafter\def\csname cv@h.ellipse.TBMLUNI4.per10k\endcsname{0}
\expandafter\def\csname cvd@h.ellipse.TBMLUNI4.per10k\endcsname{5{,}719}
\expandafter\def\csname cv@h.ellipse.TBMLUNI4.persist\endcsname{0.0}
\expandafter\def\csname cvn@h.ellipse.TBMLUNI4.persist\endcsname{0}
\expandafter\def\csname cvd@h.ellipse.TBMLUNI4.persist\endcsname{2}
\expandafter\def\csname cv@h.ellipse.TBMLUNI4.ratio\endcsname{0.77}
\expandafter\def\csname cvlo@h.ellipse.TBMLUNI4.ratio\endcsname{0}
\expandafter\def\csname cvhi@h.ellipse.TBMLUNI4.ratio\endcsname{1.9}
\expandafter\def\csname cv@h.ellipse.UNI6.anykey\endcsname{22.9}
\expandafter\def\csname cvn@h.ellipse.UNI6.anykey\endcsname{1{,}308}
\expandafter\def\csname cvd@h.ellipse.UNI6.anykey\endcsname{5{,}719}
\expandafter\def\csname cv@h.ellipse.UNI6.class30\endcsname{33.4}
\expandafter\def\csname cv@h.ellipse.UNI6.def\endcsname{0.05}
\expandafter\def\csname cvn@h.ellipse.UNI6.def\endcsname{3}
\expandafter\def\csname cvd@h.ellipse.UNI6.def\endcsname{5{,}719}
\expandafter\def\csname cv@h.ellipse.UNI6.ka\endcsname{1.3}
\expandafter\def\csname cvd@h.ellipse.UNI6.ka\endcsname{5{,}719}
\expandafter\def\csname cvlo@h.ellipse.UNI6.ka\endcsname{1.3}
\expandafter\def\csname cvhi@h.ellipse.UNI6.ka\endcsname{1.4}
\expandafter\def\csname cv@h.ellipse.UNI6.keys\endcsname{20}
\expandafter\def\csname cv@h.ellipse.UNI6.n\endcsname{5{,}719}
\expandafter\def\csname cv@h.ellipse.UNI6.nominal\endcsname{0.000000099}
\expandafter\def\csname cv@h.ellipse.UNI6.p\endcsname{<0.0001}
\expandafter\def\csname cv@h.ellipse.UNI6.per10k\endcsname{135}
\expandafter\def\csname cvd@h.ellipse.UNI6.per10k\endcsname{5{,}719}
\expandafter\def\csname cv@h.ellipse.UNI6.persist\endcsname{0.0}
\expandafter\def\csname cvn@h.ellipse.UNI6.persist\endcsname{0}
\expandafter\def\csname cvd@h.ellipse.UNI6.persist\endcsname{1{,}308}
\expandafter\def\csname cv@h.ellipse.UNI6.ratio\endcsname{18{,}353{,}066}
\expandafter\def\csname cvlo@h.ellipse.UNI6.ratio\endcsname{17{,}422{,}996}
\expandafter\def\csname cvhi@h.ellipse.UNI6.ratio\endcsname{19{,}275{,}835}
\expandafter\def\csname cv@h.ellipse.UNIdyn.anykey\endcsname{0.03}
\expandafter\def\csname cvn@h.ellipse.UNIdyn.anykey\endcsname{2}
\expandafter\def\csname cvd@h.ellipse.UNIdyn.anykey\endcsname{5{,}719}
\expandafter\def\csname cv@h.ellipse.UNIdyn.class30\endcsname{0.052}
\expandafter\def\csname cv@h.ellipse.UNIdyn.def\endcsname{0.0}
\expandafter\def\csname cvn@h.ellipse.UNIdyn.def\endcsname{0}
\expandafter\def\csname cvd@h.ellipse.UNIdyn.def\endcsname{5{,}719}
\expandafter\def\csname cv@h.ellipse.UNIdyn.ka\endcsname{0.0017}
\expandafter\def\csname cvd@h.ellipse.UNIdyn.ka\endcsname{5{,}719}
\expandafter\def\csname cvlo@h.ellipse.UNIdyn.ka\endcsname{0}
\expandafter\def\csname cvhi@h.ellipse.UNIdyn.ka\endcsname{0.0044}
\expandafter\def\csname cv@h.ellipse.UNIdyn.keys\endcsname{20}
\expandafter\def\csname cv@h.ellipse.UNIdyn.n\endcsname{5{,}719}
\expandafter\def\csname cv@h.ellipse.UNIdyn.nominal\endcsname{0.0032}
\expandafter\def\csname cv@h.ellipse.UNIdyn.p\endcsname{0.86}
\expandafter\def\csname cv@h.ellipse.UNIdyn.per10k\endcsname{0}
\expandafter\def\csname cvd@h.ellipse.UNIdyn.per10k\endcsname{5{,}719}
\expandafter\def\csname cv@h.ellipse.UNIdyn.persist\endcsname{0.0}
\expandafter\def\csname cvn@h.ellipse.UNIdyn.persist\endcsname{0}
\expandafter\def\csname cvd@h.ellipse.UNIdyn.persist\endcsname{2}
\expandafter\def\csname cv@h.ellipse.UNIdyn.ratio\endcsname{0.62}
\expandafter\def\csname cvlo@h.ellipse.UNIdyn.ratio\endcsname{0}
\expandafter\def\csname cvhi@h.ellipse.UNIdyn.ratio\endcsname{1.5}
\expandafter\def\csname cv@h.ep_de.HF3.anykey\endcsname{9.4}
\expandafter\def\csname cvn@h.ep_de.HF3.anykey\endcsname{94}
\expandafter\def\csname cvd@h.ep_de.HF3.anykey\endcsname{1{,}000}
\expandafter\def\csname cv@h.ep_de.HF3.class30\endcsname{14.5}
\expandafter\def\csname cv@h.ep_de.HF3.def\endcsname{1.5}
\expandafter\def\csname cvn@h.ep_de.HF3.def\endcsname{15}
\expandafter\def\csname cvd@h.ep_de.HF3.def\endcsname{1{,}000}
\expandafter\def\csname cv@h.ep_de.HF3.ka\endcsname{0.52}
\expandafter\def\csname cvd@h.ep_de.HF3.ka\endcsname{1{,}000}
\expandafter\def\csname cvlo@h.ep_de.HF3.ka\endcsname{0.42}
\expandafter\def\csname cvhi@h.ep_de.HF3.ka\endcsname{0.63}
\expandafter\def\csname cv@h.ep_de.HF3.keys\endcsname{20}
\expandafter\def\csname cv@h.ep_de.HF3.n\endcsname{1{,}000}
\expandafter\def\csname cv@h.ep_de.HF3.nominal\endcsname{0.13}
\expandafter\def\csname cv@h.ep_de.HF3.p\endcsname{<0.0001}
\expandafter\def\csname cv@h.ep_de.HF3.per10k\endcsname{52}
\expandafter\def\csname cvd@h.ep_de.HF3.per10k\endcsname{1{,}000}
\expandafter\def\csname cv@h.ep_de.HF3.persist\endcsname{0.0}
\expandafter\def\csname cvn@h.ep_de.HF3.persist\endcsname{0}
\expandafter\def\csname cvd@h.ep_de.HF3.persist\endcsname{94}
\expandafter\def\csname cv@h.ep_de.HF3.ratio\endcsname{3.0}
\expandafter\def\csname cvlo@h.ep_de.HF3.ratio\endcsname{2.4}
\expandafter\def\csname cvhi@h.ep_de.HF3.ratio\endcsname{3.7}
\expandafter\def\csname cv@h.ep_de.KGWX4.anykey\endcsname{0.0}
\expandafter\def\csname cvn@h.ep_de.KGWX4.anykey\endcsname{0}
\expandafter\def\csname cvd@h.ep_de.KGWX4.anykey\endcsname{1{,}000}
\expandafter\def\csname cv@h.ep_de.KGWX4.class30\endcsname{0}
\expandafter\def\csname cv@h.ep_de.KGWX4.def\endcsname{0.0}
\expandafter\def\csname cvn@h.ep_de.KGWX4.def\endcsname{0}
\expandafter\def\csname cvd@h.ep_de.KGWX4.def\endcsname{1{,}000}
\expandafter\def\csname cv@h.ep_de.KGWX4.ka\endcsname{0}
\expandafter\def\csname cvd@h.ep_de.KGWX4.ka\endcsname{1{,}000}
\expandafter\def\csname cvlo@h.ep_de.KGWX4.ka\endcsname{0}
\expandafter\def\csname cvhi@h.ep_de.KGWX4.ka\endcsname{0}
\expandafter\def\csname cv@h.ep_de.KGWX4.keys\endcsname{1}
\expandafter\def\csname cv@h.ep_de.KGWX4.n\endcsname{1{,}000}
\expandafter\def\csname cv@h.ep_de.KGWX4.nominal\endcsname{0.0032}
\expandafter\def\csname cv@h.ep_de.KGWX4.p\endcsname{1.0}
\expandafter\def\csname cv@h.ep_de.KGWX4.per10k\endcsname{0}
\expandafter\def\csname cvd@h.ep_de.KGWX4.per10k\endcsname{1{,}000}
\expandafter\def\csname cv@h.ep_de.KGWX4.ratio\endcsname{0}
\expandafter\def\csname cvlo@h.ep_de.KGWX4.ratio\endcsname{0}
\expandafter\def\csname cvhi@h.ep_de.KGWX4.ratio\endcsname{0}
\expandafter\def\csname cv@h.ep_de.KGWX4nd.anykey\endcsname{0.10}
\expandafter\def\csname cvn@h.ep_de.KGWX4nd.anykey\endcsname{1}
\expandafter\def\csname cvd@h.ep_de.KGWX4nd.anykey\endcsname{1{,}000}
\expandafter\def\csname cv@h.ep_de.KGWX4nd.class30\endcsname{3.0}
\expandafter\def\csname cv@h.ep_de.KGWX4nd.def\endcsname{0.10}
\expandafter\def\csname cvn@h.ep_de.KGWX4nd.def\endcsname{1}
\expandafter\def\csname cvd@h.ep_de.KGWX4nd.def\endcsname{1{,}000}
\expandafter\def\csname cv@h.ep_de.KGWX4nd.ka\endcsname{0.10}
\expandafter\def\csname cvd@h.ep_de.KGWX4nd.ka\endcsname{1{,}000}
\expandafter\def\csname cvlo@h.ep_de.KGWX4nd.ka\endcsname{0}
\expandafter\def\csname cvhi@h.ep_de.KGWX4nd.ka\endcsname{0.30}
\expandafter\def\csname cv@h.ep_de.KGWX4nd.keys\endcsname{1}
\expandafter\def\csname cv@h.ep_de.KGWX4nd.n\endcsname{1{,}000}
\expandafter\def\csname cv@h.ep_de.KGWX4nd.nominal\endcsname{0.0032}
\expandafter\def\csname cv@h.ep_de.KGWX4nd.p\endcsname{0.37}
\expandafter\def\csname cv@h.ep_de.KGWX4nd.per10k\endcsname{10}
\expandafter\def\csname cvd@h.ep_de.KGWX4nd.per10k\endcsname{1{,}000}
\expandafter\def\csname cv@h.ep_de.KGWX4nd.persist\endcsname{100.0}
\expandafter\def\csname cvn@h.ep_de.KGWX4nd.persist\endcsname{1}
\expandafter\def\csname cvd@h.ep_de.KGWX4nd.persist\endcsname{1}
\expandafter\def\csname cv@h.ep_de.KGWX4nd.ratio\endcsname{18.2}
\expandafter\def\csname cvlo@h.ep_de.KGWX4nd.ratio\endcsname{0}
\expandafter\def\csname cvhi@h.ep_de.KGWX4nd.ratio\endcsname{55.0}
\expandafter\def\csname cv@h.ep_de.MLEXP.anykey\endcsname{0.10}
\expandafter\def\csname cvn@h.ep_de.MLEXP.anykey\endcsname{1}
\expandafter\def\csname cvd@h.ep_de.MLEXP.anykey\endcsname{1{,}000}
\expandafter\def\csname cv@h.ep_de.MLEXP.class30\endcsname{0.60}
\expandafter\def\csname cv@h.ep_de.MLEXP.def\endcsname{0.0}
\expandafter\def\csname cvn@h.ep_de.MLEXP.def\endcsname{0}
\expandafter\def\csname cvd@h.ep_de.MLEXP.def\endcsname{1{,}000}
\expandafter\def\csname cv@h.ep_de.MLEXP.ka\endcsname{0.020}
\expandafter\def\csname cvd@h.ep_de.MLEXP.ka\endcsname{1{,}000}
\expandafter\def\csname cvlo@h.ep_de.MLEXP.ka\endcsname{0}
\expandafter\def\csname cvhi@h.ep_de.MLEXP.ka\endcsname{0.060}
\expandafter\def\csname cv@h.ep_de.MLEXP.keys\endcsname{5}
\expandafter\def\csname cv@h.ep_de.MLEXP.n\endcsname{1{,}000}
\expandafter\def\csname cv@h.ep_de.MLEXP.nominal\endcsname{0.010}
\expandafter\def\csname cv@h.ep_de.MLEXP.p\endcsname{0.37}
\expandafter\def\csname cv@h.ep_de.MLEXP.per10k\endcsname{2}
\expandafter\def\csname cvd@h.ep_de.MLEXP.per10k\endcsname{1{,}000}
\expandafter\def\csname cv@h.ep_de.MLEXP.persist\endcsname{0.0}
\expandafter\def\csname cvn@h.ep_de.MLEXP.persist\endcsname{0}
\expandafter\def\csname cvd@h.ep_de.MLEXP.persist\endcsname{1}
\expandafter\def\csname cv@h.ep_de.MLEXP.ratio\endcsname{2.0}
\expandafter\def\csname cvlo@h.ep_de.MLEXP.ratio\endcsname{0}
\expandafter\def\csname cvhi@h.ep_de.MLEXP.ratio\endcsname{6.0}
\expandafter\def\csname cv@h.ep_de.MLKGW4.anykey\endcsname{1.0}
\expandafter\def\csname cvn@h.ep_de.MLKGW4.anykey\endcsname{10}
\expandafter\def\csname cvd@h.ep_de.MLKGW4.anykey\endcsname{1{,}000}
\expandafter\def\csname cv@h.ep_de.MLKGW4.class30\endcsname{1.5}
\expandafter\def\csname cv@h.ep_de.MLKGW4.def\endcsname{0.0}
\expandafter\def\csname cvn@h.ep_de.MLKGW4.def\endcsname{0}
\expandafter\def\csname cvd@h.ep_de.MLKGW4.def\endcsname{1{,}000}
\expandafter\def\csname cv@h.ep_de.MLKGW4.ka\endcsname{0.050}
\expandafter\def\csname cvd@h.ep_de.MLKGW4.ka\endcsname{1{,}000}
\expandafter\def\csname cvlo@h.ep_de.MLKGW4.ka\endcsname{0.020}
\expandafter\def\csname cvhi@h.ep_de.MLKGW4.ka\endcsname{0.085}
\expandafter\def\csname cv@h.ep_de.MLKGW4.keys\endcsname{20}
\expandafter\def\csname cv@h.ep_de.MLKGW4.n\endcsname{1{,}000}
\expandafter\def\csname cv@h.ep_de.MLKGW4.nominal\endcsname{0.0032}
\expandafter\def\csname cv@h.ep_de.MLKGW4.p\endcsname{<0.0001}
\expandafter\def\csname cv@h.ep_de.MLKGW4.per10k\endcsname{5}
\expandafter\def\csname cvd@h.ep_de.MLKGW4.per10k\endcsname{1{,}000}
\expandafter\def\csname cv@h.ep_de.MLKGW4.persist\endcsname{0.0}
\expandafter\def\csname cvn@h.ep_de.MLKGW4.persist\endcsname{0}
\expandafter\def\csname cvd@h.ep_de.MLKGW4.persist\endcsname{10}
\expandafter\def\csname cv@h.ep_de.MLKGW4.ratio\endcsname{16.6}
\expandafter\def\csname cvlo@h.ep_de.MLKGW4.ratio\endcsname{6.7}
\expandafter\def\csname cvhi@h.ep_de.MLKGW4.ratio\endcsname{28.1}
\expandafter\def\csname cv@h.ep_de.MLSYN.anykey\endcsname{0.20}
\expandafter\def\csname cvn@h.ep_de.MLSYN.anykey\endcsname{2}
\expandafter\def\csname cvd@h.ep_de.MLSYN.anykey\endcsname{1{,}000}
\expandafter\def\csname cv@h.ep_de.MLSYN.class30\endcsname{0.30}
\expandafter\def\csname cv@h.ep_de.MLSYN.def\endcsname{0.0}
\expandafter\def\csname cvn@h.ep_de.MLSYN.def\endcsname{0}
\expandafter\def\csname cvd@h.ep_de.MLSYN.def\endcsname{1{,}000}
\expandafter\def\csname cv@h.ep_de.MLSYN.ka\endcsname{0.010}
\expandafter\def\csname cvd@h.ep_de.MLSYN.ka\endcsname{1{,}000}
\expandafter\def\csname cvlo@h.ep_de.MLSYN.ka\endcsname{0}
\expandafter\def\csname cvhi@h.ep_de.MLSYN.ka\endcsname{0.025}
\expandafter\def\csname cv@h.ep_de.MLSYN.keys\endcsname{20}
\expandafter\def\csname cv@h.ep_de.MLSYN.n\endcsname{1{,}000}
\expandafter\def\csname cv@h.ep_de.MLSYN.p\endcsname{0.74}
\expandafter\def\csname cv@h.ep_de.MLSYN.per10k\endcsname{1}
\expandafter\def\csname cvd@h.ep_de.MLSYN.per10k\endcsname{1{,}000}
\expandafter\def\csname cv@h.ep_de.MLSYN.persist\endcsname{0.0}
\expandafter\def\csname cvn@h.ep_de.MLSYN.persist\endcsname{0}
\expandafter\def\csname cvd@h.ep_de.MLSYN.persist\endcsname{2}
\expandafter\def\csname cv@h.ep_de.MLSYN.ratio\endcsname{0.70}
\expandafter\def\csname cvlo@h.ep_de.MLSYN.ratio\endcsname{0}
\expandafter\def\csname cvhi@h.ep_de.MLSYN.ratio\endcsname{1.8}
\expandafter\def\csname cv@h.ep_de.MLUNI4.anykey\endcsname{26.4}
\expandafter\def\csname cvn@h.ep_de.MLUNI4.anykey\endcsname{264}
\expandafter\def\csname cvd@h.ep_de.MLUNI4.anykey\endcsname{1{,}000}
\expandafter\def\csname cv@h.ep_de.MLUNI4.class30\endcsname{34.3}
\expandafter\def\csname cv@h.ep_de.MLUNI4.def\endcsname{0.0}
\expandafter\def\csname cvn@h.ep_de.MLUNI4.def\endcsname{0}
\expandafter\def\csname cvd@h.ep_de.MLUNI4.def\endcsname{1{,}000}
\expandafter\def\csname cv@h.ep_de.MLUNI4.ka\endcsname{1.4}
\expandafter\def\csname cvd@h.ep_de.MLUNI4.ka\endcsname{1{,}000}
\expandafter\def\csname cvlo@h.ep_de.MLUNI4.ka\endcsname{1.2}
\expandafter\def\csname cvhi@h.ep_de.MLUNI4.ka\endcsname{1.5}
\expandafter\def\csname cv@h.ep_de.MLUNI4.keys\endcsname{20}
\expandafter\def\csname cv@h.ep_de.MLUNI4.n\endcsname{1{,}000}
\expandafter\def\csname cv@h.ep_de.MLUNI4.nominal\endcsname{0.0032}
\expandafter\def\csname cv@h.ep_de.MLUNI4.p\endcsname{<0.0001}
\expandafter\def\csname cv@h.ep_de.MLUNI4.per10k\endcsname{139}
\expandafter\def\csname cvd@h.ep_de.MLUNI4.per10k\endcsname{1{,}000}
\expandafter\def\csname cv@h.ep_de.MLUNI4.persist\endcsname{0.0}
\expandafter\def\csname cvn@h.ep_de.MLUNI4.persist\endcsname{0}
\expandafter\def\csname cvd@h.ep_de.MLUNI4.persist\endcsname{264}
\expandafter\def\csname cv@h.ep_de.MLUNI4.ratio\endcsname{459}
\expandafter\def\csname cvlo@h.ep_de.MLUNI4.ratio\endcsname{410}
\expandafter\def\csname cvhi@h.ep_de.MLUNI4.ratio\endcsname{507}
\expandafter\def\csname cv@h.ep_de.SYNF.anykey\endcsname{1.1}
\expandafter\def\csname cvn@h.ep_de.SYNF.anykey\endcsname{11}
\expandafter\def\csname cvd@h.ep_de.SYNF.anykey\endcsname{1{,}000}
\expandafter\def\csname cv@h.ep_de.SYNF.class30\endcsname{1.6}
\expandafter\def\csname cv@h.ep_de.SYNF.def\endcsname{0.0}
\expandafter\def\csname cvn@h.ep_de.SYNF.def\endcsname{0}
\expandafter\def\csname cvd@h.ep_de.SYNF.def\endcsname{1{,}000}
\expandafter\def\csname cv@h.ep_de.SYNF.ka\endcsname{0.055}
\expandafter\def\csname cvd@h.ep_de.SYNF.ka\endcsname{1{,}000}
\expandafter\def\csname cvlo@h.ep_de.SYNF.ka\endcsname{0.025}
\expandafter\def\csname cvhi@h.ep_de.SYNF.ka\endcsname{0.090}
\expandafter\def\csname cv@h.ep_de.SYNF.keys\endcsname{20}
\expandafter\def\csname cv@h.ep_de.SYNF.n\endcsname{1{,}000}
\expandafter\def\csname cv@h.ep_de.SYNF.nominal\endcsname{0.10}
\expandafter\def\csname cv@h.ep_de.SYNF.p\endcsname{0.99}
\expandafter\def\csname cv@h.ep_de.SYNF.per10k\endcsname{6}
\expandafter\def\csname cvd@h.ep_de.SYNF.per10k\endcsname{1{,}000}
\expandafter\def\csname cv@h.ep_de.SYNF.persist\endcsname{0.0}
\expandafter\def\csname cvn@h.ep_de.SYNF.persist\endcsname{0}
\expandafter\def\csname cvd@h.ep_de.SYNF.persist\endcsname{11}
\expandafter\def\csname cv@h.ep_de.SYNF.ratio\endcsname{0.57}
\expandafter\def\csname cvlo@h.ep_de.SYNF.ratio\endcsname{0.26}
\expandafter\def\csname cvhi@h.ep_de.SYNF.ratio\endcsname{0.93}
\expandafter\def\csname cv@h.ep_de.SYNF4.anykey\endcsname{0.20}
\expandafter\def\csname cvn@h.ep_de.SYNF4.anykey\endcsname{2}
\expandafter\def\csname cvd@h.ep_de.SYNF4.anykey\endcsname{1{,}000}
\expandafter\def\csname cv@h.ep_de.SYNF4.class30\endcsname{0.30}
\expandafter\def\csname cv@h.ep_de.SYNF4.def\endcsname{0.0}
\expandafter\def\csname cvn@h.ep_de.SYNF4.def\endcsname{0}
\expandafter\def\csname cvd@h.ep_de.SYNF4.def\endcsname{1{,}000}
\expandafter\def\csname cv@h.ep_de.SYNF4.ka\endcsname{0.010}
\expandafter\def\csname cvd@h.ep_de.SYNF4.ka\endcsname{1{,}000}
\expandafter\def\csname cvlo@h.ep_de.SYNF4.ka\endcsname{0}
\expandafter\def\csname cvhi@h.ep_de.SYNF4.ka\endcsname{0.025}
\expandafter\def\csname cv@h.ep_de.SYNF4.keys\endcsname{20}
\expandafter\def\csname cv@h.ep_de.SYNF4.n\endcsname{1{,}000}
\expandafter\def\csname cv@h.ep_de.SYNF4.nominal\endcsname{0.010}
\expandafter\def\csname cv@h.ep_de.SYNF4.p\endcsname{0.40}
\expandafter\def\csname cv@h.ep_de.SYNF4.per10k\endcsname{1}
\expandafter\def\csname cvd@h.ep_de.SYNF4.per10k\endcsname{1{,}000}
\expandafter\def\csname cv@h.ep_de.SYNF4.persist\endcsname{0.0}
\expandafter\def\csname cvn@h.ep_de.SYNF4.persist\endcsname{0}
\expandafter\def\csname cvd@h.ep_de.SYNF4.persist\endcsname{2}
\expandafter\def\csname cv@h.ep_de.SYNF4.ratio\endcsname{1.0}
\expandafter\def\csname cvlo@h.ep_de.SYNF4.ratio\endcsname{0}
\expandafter\def\csname cvhi@h.ep_de.SYNF4.ratio\endcsname{2.6}
\expandafter\def\csname cv@h.ep_de.TBHF3.anykey\endcsname{2.4}
\expandafter\def\csname cvn@h.ep_de.TBHF3.anykey\endcsname{24}
\expandafter\def\csname cvd@h.ep_de.TBHF3.anykey\endcsname{1{,}000}
\expandafter\def\csname cv@h.ep_de.TBHF3.class30\endcsname{3.7}
\expandafter\def\csname cv@h.ep_de.TBHF3.def\endcsname{0.20}
\expandafter\def\csname cvn@h.ep_de.TBHF3.def\endcsname{2}
\expandafter\def\csname cvd@h.ep_de.TBHF3.def\endcsname{1{,}000}
\expandafter\def\csname cv@h.ep_de.TBHF3.ka\endcsname{0.12}
\expandafter\def\csname cvd@h.ep_de.TBHF3.ka\endcsname{1{,}000}
\expandafter\def\csname cvlo@h.ep_de.TBHF3.ka\endcsname{0.075}
\expandafter\def\csname cvhi@h.ep_de.TBHF3.ka\endcsname{0.18}
\expandafter\def\csname cv@h.ep_de.TBHF3.keys\endcsname{20}
\expandafter\def\csname cv@h.ep_de.TBHF3.n\endcsname{1{,}000}
\expandafter\def\csname cv@h.ep_de.TBHF3.nominal\endcsname{0.13}
\expandafter\def\csname cv@h.ep_de.TBHF3.p\endcsname{0.33}
\expandafter\def\csname cv@h.ep_de.TBHF3.per10k\endcsname{12}
\expandafter\def\csname cvd@h.ep_de.TBHF3.per10k\endcsname{1{,}000}
\expandafter\def\csname cv@h.ep_de.TBHF3.persist\endcsname{0.0}
\expandafter\def\csname cvn@h.ep_de.TBHF3.persist\endcsname{0}
\expandafter\def\csname cvd@h.ep_de.TBHF3.persist\endcsname{24}
\expandafter\def\csname cv@h.ep_de.TBHF3.ratio\endcsname{1.1}
\expandafter\def\csname cvlo@h.ep_de.TBHF3.ratio\endcsname{0.68}
\expandafter\def\csname cvhi@h.ep_de.TBHF3.ratio\endcsname{1.6}
\expandafter\def\csname cv@h.ep_de.TBMLEXP.anykey\endcsname{0.10}
\expandafter\def\csname cvn@h.ep_de.TBMLEXP.anykey\endcsname{1}
\expandafter\def\csname cvd@h.ep_de.TBMLEXP.anykey\endcsname{1{,}000}
\expandafter\def\csname cv@h.ep_de.TBMLEXP.class30\endcsname{0.60}
\expandafter\def\csname cv@h.ep_de.TBMLEXP.def\endcsname{0.0}
\expandafter\def\csname cvn@h.ep_de.TBMLEXP.def\endcsname{0}
\expandafter\def\csname cvd@h.ep_de.TBMLEXP.def\endcsname{1{,}000}
\expandafter\def\csname cv@h.ep_de.TBMLEXP.ka\endcsname{0.020}
\expandafter\def\csname cvd@h.ep_de.TBMLEXP.ka\endcsname{1{,}000}
\expandafter\def\csname cvlo@h.ep_de.TBMLEXP.ka\endcsname{0}
\expandafter\def\csname cvhi@h.ep_de.TBMLEXP.ka\endcsname{0.060}
\expandafter\def\csname cv@h.ep_de.TBMLEXP.keys\endcsname{5}
\expandafter\def\csname cv@h.ep_de.TBMLEXP.n\endcsname{1{,}000}
\expandafter\def\csname cv@h.ep_de.TBMLEXP.nominal\endcsname{0.010}
\expandafter\def\csname cv@h.ep_de.TBMLEXP.p\endcsname{0.37}
\expandafter\def\csname cv@h.ep_de.TBMLEXP.per10k\endcsname{2}
\expandafter\def\csname cvd@h.ep_de.TBMLEXP.per10k\endcsname{1{,}000}
\expandafter\def\csname cv@h.ep_de.TBMLEXP.persist\endcsname{0.0}
\expandafter\def\csname cvn@h.ep_de.TBMLEXP.persist\endcsname{0}
\expandafter\def\csname cvd@h.ep_de.TBMLEXP.persist\endcsname{1}
\expandafter\def\csname cv@h.ep_de.TBMLEXP.ratio\endcsname{2.0}
\expandafter\def\csname cvlo@h.ep_de.TBMLEXP.ratio\endcsname{0}
\expandafter\def\csname cvhi@h.ep_de.TBMLEXP.ratio\endcsname{6.0}
\expandafter\def\csname cv@h.ep_de.TBMLKGW4.anykey\endcsname{0.0}
\expandafter\def\csname cvn@h.ep_de.TBMLKGW4.anykey\endcsname{0}
\expandafter\def\csname cvd@h.ep_de.TBMLKGW4.anykey\endcsname{1{,}000}
\expandafter\def\csname cv@h.ep_de.TBMLKGW4.class30\endcsname{0}
\expandafter\def\csname cv@h.ep_de.TBMLKGW4.def\endcsname{0.0}
\expandafter\def\csname cvn@h.ep_de.TBMLKGW4.def\endcsname{0}
\expandafter\def\csname cvd@h.ep_de.TBMLKGW4.def\endcsname{1{,}000}
\expandafter\def\csname cv@h.ep_de.TBMLKGW4.ka\endcsname{0}
\expandafter\def\csname cvd@h.ep_de.TBMLKGW4.ka\endcsname{1{,}000}
\expandafter\def\csname cvlo@h.ep_de.TBMLKGW4.ka\endcsname{0}
\expandafter\def\csname cvhi@h.ep_de.TBMLKGW4.ka\endcsname{0}
\expandafter\def\csname cv@h.ep_de.TBMLKGW4.keys\endcsname{20}
\expandafter\def\csname cv@h.ep_de.TBMLKGW4.n\endcsname{1{,}000}
\expandafter\def\csname cv@h.ep_de.TBMLKGW4.nominal\endcsname{0.0032}
\expandafter\def\csname cv@h.ep_de.TBMLKGW4.p\endcsname{1.0}
\expandafter\def\csname cv@h.ep_de.TBMLKGW4.per10k\endcsname{0}
\expandafter\def\csname cvd@h.ep_de.TBMLKGW4.per10k\endcsname{1{,}000}
\expandafter\def\csname cv@h.ep_de.TBMLKGW4.ratio\endcsname{0}
\expandafter\def\csname cvlo@h.ep_de.TBMLKGW4.ratio\endcsname{0}
\expandafter\def\csname cvhi@h.ep_de.TBMLKGW4.ratio\endcsname{0}
\expandafter\def\csname cv@h.ep_de.TBMLUNI4.anykey\endcsname{0.10}
\expandafter\def\csname cvn@h.ep_de.TBMLUNI4.anykey\endcsname{1}
\expandafter\def\csname cvd@h.ep_de.TBMLUNI4.anykey\endcsname{1{,}000}
\expandafter\def\csname cv@h.ep_de.TBMLUNI4.class30\endcsname{0.15}
\expandafter\def\csname cv@h.ep_de.TBMLUNI4.def\endcsname{0.0}
\expandafter\def\csname cvn@h.ep_de.TBMLUNI4.def\endcsname{0}
\expandafter\def\csname cvd@h.ep_de.TBMLUNI4.def\endcsname{1{,}000}
\expandafter\def\csname cv@h.ep_de.TBMLUNI4.ka\endcsname{0.0050}
\expandafter\def\csname cvd@h.ep_de.TBMLUNI4.ka\endcsname{1{,}000}
\expandafter\def\csname cvlo@h.ep_de.TBMLUNI4.ka\endcsname{0}
\expandafter\def\csname cvhi@h.ep_de.TBMLUNI4.ka\endcsname{0.015}
\expandafter\def\csname cv@h.ep_de.TBMLUNI4.keys\endcsname{20}
\expandafter\def\csname cv@h.ep_de.TBMLUNI4.n\endcsname{1{,}000}
\expandafter\def\csname cv@h.ep_de.TBMLUNI4.nominal\endcsname{0.0032}
\expandafter\def\csname cv@h.ep_de.TBMLUNI4.p\endcsname{0.36}
\expandafter\def\csname cv@h.ep_de.TBMLUNI4.per10k\endcsname{0}
\expandafter\def\csname cvd@h.ep_de.TBMLUNI4.per10k\endcsname{1{,}000}
\expandafter\def\csname cv@h.ep_de.TBMLUNI4.persist\endcsname{0.0}
\expandafter\def\csname cvn@h.ep_de.TBMLUNI4.persist\endcsname{0}
\expandafter\def\csname cvd@h.ep_de.TBMLUNI4.persist\endcsname{1}
\expandafter\def\csname cv@h.ep_de.TBMLUNI4.ratio\endcsname{2.1}
\expandafter\def\csname cvlo@h.ep_de.TBMLUNI4.ratio\endcsname{0}
\expandafter\def\csname cvhi@h.ep_de.TBMLUNI4.ratio\endcsname{6.2}
\expandafter\def\csname cv@h.ep_de.UNI6.anykey\endcsname{0.70}
\expandafter\def\csname cvn@h.ep_de.UNI6.anykey\endcsname{7}
\expandafter\def\csname cvd@h.ep_de.UNI6.anykey\endcsname{1{,}000}
\expandafter\def\csname cv@h.ep_de.UNI6.class30\endcsname{1.0}
\expandafter\def\csname cv@h.ep_de.UNI6.def\endcsname{0.0}
\expandafter\def\csname cvn@h.ep_de.UNI6.def\endcsname{0}
\expandafter\def\csname cvd@h.ep_de.UNI6.def\endcsname{1{,}000}
\expandafter\def\csname cv@h.ep_de.UNI6.ka\endcsname{0.035}
\expandafter\def\csname cvd@h.ep_de.UNI6.ka\endcsname{1{,}000}
\expandafter\def\csname cvlo@h.ep_de.UNI6.ka\endcsname{0.010}
\expandafter\def\csname cvhi@h.ep_de.UNI6.ka\endcsname{0.065}
\expandafter\def\csname cv@h.ep_de.UNI6.keys\endcsname{20}
\expandafter\def\csname cv@h.ep_de.UNI6.n\endcsname{1{,}000}
\expandafter\def\csname cv@h.ep_de.UNI6.nominal\endcsname{0.000000099}
\expandafter\def\csname cv@h.ep_de.UNI6.p\endcsname{0.00070}
\expandafter\def\csname cv@h.ep_de.UNI6.per10k\endcsname{4}
\expandafter\def\csname cvd@h.ep_de.UNI6.per10k\endcsname{1{,}000}
\expandafter\def\csname cv@h.ep_de.UNI6.persist\endcsname{0.0}
\expandafter\def\csname cvn@h.ep_de.UNI6.persist\endcsname{0}
\expandafter\def\csname cvd@h.ep_de.UNI6.persist\endcsname{7}
\expandafter\def\csname cv@h.ep_de.UNI6.ratio\endcsname{488{,}828}
\expandafter\def\csname cvlo@h.ep_de.UNI6.ratio\endcsname{140{,}844}
\expandafter\def\csname cvhi@h.ep_de.UNI6.ratio\endcsname{895{,}668}
\expandafter\def\csname cv@h.ep_de.UNIdyn.anykey\endcsname{0.20}
\expandafter\def\csname cvn@h.ep_de.UNIdyn.anykey\endcsname{2}
\expandafter\def\csname cvd@h.ep_de.UNIdyn.anykey\endcsname{1{,}000}
\expandafter\def\csname cv@h.ep_de.UNIdyn.class30\endcsname{0.30}
\expandafter\def\csname cv@h.ep_de.UNIdyn.def\endcsname{0.0}
\expandafter\def\csname cvn@h.ep_de.UNIdyn.def\endcsname{0}
\expandafter\def\csname cvd@h.ep_de.UNIdyn.def\endcsname{1{,}000}
\expandafter\def\csname cv@h.ep_de.UNIdyn.ka\endcsname{0.010}
\expandafter\def\csname cvd@h.ep_de.UNIdyn.ka\endcsname{1{,}000}
\expandafter\def\csname cvlo@h.ep_de.UNIdyn.ka\endcsname{0}
\expandafter\def\csname cvhi@h.ep_de.UNIdyn.ka\endcsname{0.025}
\expandafter\def\csname cv@h.ep_de.UNIdyn.keys\endcsname{20}
\expandafter\def\csname cv@h.ep_de.UNIdyn.n\endcsname{1{,}000}
\expandafter\def\csname cv@h.ep_de.UNIdyn.nominal\endcsname{0.0032}
\expandafter\def\csname cv@h.ep_de.UNIdyn.p\endcsname{0.13}
\expandafter\def\csname cv@h.ep_de.UNIdyn.per10k\endcsname{1}
\expandafter\def\csname cvd@h.ep_de.UNIdyn.per10k\endcsname{1{,}000}
\expandafter\def\csname cv@h.ep_de.UNIdyn.persist\endcsname{0.0}
\expandafter\def\csname cvn@h.ep_de.UNIdyn.persist\endcsname{0}
\expandafter\def\csname cvd@h.ep_de.UNIdyn.persist\endcsname{2}
\expandafter\def\csname cv@h.ep_de.UNIdyn.ratio\endcsname{3.4}
\expandafter\def\csname cvlo@h.ep_de.UNIdyn.ratio\endcsname{0}
\expandafter\def\csname cvhi@h.ep_de.UNIdyn.ratio\endcsname{8.6}
\expandafter\def\csname cv@h.ep_en.HF3.anykey\endcsname{9.9}
\expandafter\def\csname cvn@h.ep_en.HF3.anykey\endcsname{99}
\expandafter\def\csname cvd@h.ep_en.HF3.anykey\endcsname{1{,}000}
\expandafter\def\csname cv@h.ep_en.HF3.class30\endcsname{14.3}
\expandafter\def\csname cv@h.ep_en.HF3.def\endcsname{0.20}
\expandafter\def\csname cvn@h.ep_en.HF3.def\endcsname{2}
\expandafter\def\csname cvd@h.ep_en.HF3.def\endcsname{1{,}000}
\expandafter\def\csname cv@h.ep_en.HF3.ka\endcsname{0.52}
\expandafter\def\csname cvd@h.ep_en.HF3.ka\endcsname{1{,}000}
\expandafter\def\csname cvlo@h.ep_en.HF3.ka\endcsname{0.41}
\expandafter\def\csname cvhi@h.ep_en.HF3.ka\endcsname{0.62}
\expandafter\def\csname cv@h.ep_en.HF3.keys\endcsname{20}
\expandafter\def\csname cv@h.ep_en.HF3.n\endcsname{1{,}000}
\expandafter\def\csname cv@h.ep_en.HF3.nominal\endcsname{0.13}
\expandafter\def\csname cv@h.ep_en.HF3.p\endcsname{<0.0001}
\expandafter\def\csname cv@h.ep_en.HF3.per10k\endcsname{52}
\expandafter\def\csname cvd@h.ep_en.HF3.per10k\endcsname{1{,}000}
\expandafter\def\csname cv@h.ep_en.HF3.persist\endcsname{0.0}
\expandafter\def\csname cvn@h.ep_en.HF3.persist\endcsname{0}
\expandafter\def\csname cvd@h.ep_en.HF3.persist\endcsname{99}
\expandafter\def\csname cv@h.ep_en.HF3.ratio\endcsname{2.9}
\expandafter\def\csname cvlo@h.ep_en.HF3.ratio\endcsname{2.3}
\expandafter\def\csname cvhi@h.ep_en.HF3.ratio\endcsname{3.5}
\expandafter\def\csname cv@h.ep_en.KGWX4.anykey\endcsname{0.10}
\expandafter\def\csname cvn@h.ep_en.KGWX4.anykey\endcsname{1}
\expandafter\def\csname cvd@h.ep_en.KGWX4.anykey\endcsname{1{,}000}
\expandafter\def\csname cv@h.ep_en.KGWX4.class30\endcsname{3.0}
\expandafter\def\csname cv@h.ep_en.KGWX4.def\endcsname{0.10}
\expandafter\def\csname cvn@h.ep_en.KGWX4.def\endcsname{1}
\expandafter\def\csname cvd@h.ep_en.KGWX4.def\endcsname{1{,}000}
\expandafter\def\csname cv@h.ep_en.KGWX4.ka\endcsname{0.10}
\expandafter\def\csname cvd@h.ep_en.KGWX4.ka\endcsname{1{,}000}
\expandafter\def\csname cvlo@h.ep_en.KGWX4.ka\endcsname{0}
\expandafter\def\csname cvhi@h.ep_en.KGWX4.ka\endcsname{0.30}
\expandafter\def\csname cv@h.ep_en.KGWX4.keys\endcsname{1}
\expandafter\def\csname cv@h.ep_en.KGWX4.n\endcsname{1{,}000}
\expandafter\def\csname cv@h.ep_en.KGWX4.nominal\endcsname{0.0032}
\expandafter\def\csname cv@h.ep_en.KGWX4.p\endcsname{0.37}
\expandafter\def\csname cv@h.ep_en.KGWX4.per10k\endcsname{10}
\expandafter\def\csname cvd@h.ep_en.KGWX4.per10k\endcsname{1{,}000}
\expandafter\def\csname cv@h.ep_en.KGWX4.persist\endcsname{100.0}
\expandafter\def\csname cvn@h.ep_en.KGWX4.persist\endcsname{1}
\expandafter\def\csname cvd@h.ep_en.KGWX4.persist\endcsname{1}
\expandafter\def\csname cv@h.ep_en.KGWX4.ratio\endcsname{16.5}
\expandafter\def\csname cvlo@h.ep_en.KGWX4.ratio\endcsname{0}
\expandafter\def\csname cvhi@h.ep_en.KGWX4.ratio\endcsname{50.0}
\expandafter\def\csname cv@h.ep_en.KGWX4nd.anykey\endcsname{0.0}
\expandafter\def\csname cvn@h.ep_en.KGWX4nd.anykey\endcsname{0}
\expandafter\def\csname cvd@h.ep_en.KGWX4nd.anykey\endcsname{1{,}000}
\expandafter\def\csname cv@h.ep_en.KGWX4nd.class30\endcsname{0}
\expandafter\def\csname cv@h.ep_en.KGWX4nd.def\endcsname{0.0}
\expandafter\def\csname cvn@h.ep_en.KGWX4nd.def\endcsname{0}
\expandafter\def\csname cvd@h.ep_en.KGWX4nd.def\endcsname{1{,}000}
\expandafter\def\csname cv@h.ep_en.KGWX4nd.ka\endcsname{0}
\expandafter\def\csname cvd@h.ep_en.KGWX4nd.ka\endcsname{1{,}000}
\expandafter\def\csname cvlo@h.ep_en.KGWX4nd.ka\endcsname{0}
\expandafter\def\csname cvhi@h.ep_en.KGWX4nd.ka\endcsname{0}
\expandafter\def\csname cv@h.ep_en.KGWX4nd.keys\endcsname{1}
\expandafter\def\csname cv@h.ep_en.KGWX4nd.n\endcsname{1{,}000}
\expandafter\def\csname cv@h.ep_en.KGWX4nd.nominal\endcsname{0.0032}
\expandafter\def\csname cv@h.ep_en.KGWX4nd.p\endcsname{1.0}
\expandafter\def\csname cv@h.ep_en.KGWX4nd.per10k\endcsname{0}
\expandafter\def\csname cvd@h.ep_en.KGWX4nd.per10k\endcsname{1{,}000}
\expandafter\def\csname cv@h.ep_en.KGWX4nd.ratio\endcsname{0}
\expandafter\def\csname cvlo@h.ep_en.KGWX4nd.ratio\endcsname{0}
\expandafter\def\csname cvhi@h.ep_en.KGWX4nd.ratio\endcsname{0}
\expandafter\def\csname cv@h.ep_en.MLEXP.anykey\endcsname{0.0}
\expandafter\def\csname cvn@h.ep_en.MLEXP.anykey\endcsname{0}
\expandafter\def\csname cvd@h.ep_en.MLEXP.anykey\endcsname{1{,}000}
\expandafter\def\csname cv@h.ep_en.MLEXP.class30\endcsname{0}
\expandafter\def\csname cv@h.ep_en.MLEXP.def\endcsname{0.0}
\expandafter\def\csname cvn@h.ep_en.MLEXP.def\endcsname{0}
\expandafter\def\csname cvd@h.ep_en.MLEXP.def\endcsname{1{,}000}
\expandafter\def\csname cv@h.ep_en.MLEXP.ka\endcsname{0}
\expandafter\def\csname cvd@h.ep_en.MLEXP.ka\endcsname{1{,}000}
\expandafter\def\csname cvlo@h.ep_en.MLEXP.ka\endcsname{0}
\expandafter\def\csname cvhi@h.ep_en.MLEXP.ka\endcsname{0}
\expandafter\def\csname cv@h.ep_en.MLEXP.keys\endcsname{5}
\expandafter\def\csname cv@h.ep_en.MLEXP.n\endcsname{1{,}000}
\expandafter\def\csname cv@h.ep_en.MLEXP.nominal\endcsname{0.010}
\expandafter\def\csname cv@h.ep_en.MLEXP.p\endcsname{1.0}
\expandafter\def\csname cv@h.ep_en.MLEXP.per10k\endcsname{0}
\expandafter\def\csname cvd@h.ep_en.MLEXP.per10k\endcsname{1{,}000}
\expandafter\def\csname cv@h.ep_en.MLEXP.ratio\endcsname{0}
\expandafter\def\csname cvlo@h.ep_en.MLEXP.ratio\endcsname{0}
\expandafter\def\csname cvhi@h.ep_en.MLEXP.ratio\endcsname{0}
\expandafter\def\csname cv@h.ep_en.MLKGW4.anykey\endcsname{0.40}
\expandafter\def\csname cvn@h.ep_en.MLKGW4.anykey\endcsname{4}
\expandafter\def\csname cvd@h.ep_en.MLKGW4.anykey\endcsname{1{,}000}
\expandafter\def\csname cv@h.ep_en.MLKGW4.class30\endcsname{0.75}
\expandafter\def\csname cv@h.ep_en.MLKGW4.def\endcsname{0.0}
\expandafter\def\csname cvn@h.ep_en.MLKGW4.def\endcsname{0}
\expandafter\def\csname cvd@h.ep_en.MLKGW4.def\endcsname{1{,}000}
\expandafter\def\csname cv@h.ep_en.MLKGW4.ka\endcsname{0.025}
\expandafter\def\csname cvd@h.ep_en.MLKGW4.ka\endcsname{1{,}000}
\expandafter\def\csname cvlo@h.ep_en.MLKGW4.ka\endcsname{0.0050}
\expandafter\def\csname cvhi@h.ep_en.MLKGW4.ka\endcsname{0.055}
\expandafter\def\csname cv@h.ep_en.MLKGW4.keys\endcsname{20}
\expandafter\def\csname cv@h.ep_en.MLKGW4.n\endcsname{1{,}000}
\expandafter\def\csname cv@h.ep_en.MLKGW4.nominal\endcsname{0.0032}
\expandafter\def\csname cv@h.ep_en.MLKGW4.p\endcsname{0.017}
\expandafter\def\csname cv@h.ep_en.MLKGW4.per10k\endcsname{2}
\expandafter\def\csname cvd@h.ep_en.MLKGW4.per10k\endcsname{1{,}000}
\expandafter\def\csname cv@h.ep_en.MLKGW4.persist\endcsname{0.0}
\expandafter\def\csname cvn@h.ep_en.MLKGW4.persist\endcsname{0}
\expandafter\def\csname cvd@h.ep_en.MLKGW4.persist\endcsname{4}
\expandafter\def\csname cv@h.ep_en.MLKGW4.ratio\endcsname{8.6}
\expandafter\def\csname cvlo@h.ep_en.MLKGW4.ratio\endcsname{1.7}
\expandafter\def\csname cvhi@h.ep_en.MLKGW4.ratio\endcsname{18.8}
\expandafter\def\csname cv@h.ep_en.MLSYN.anykey\endcsname{1.6}
\expandafter\def\csname cvn@h.ep_en.MLSYN.anykey\endcsname{16}
\expandafter\def\csname cvd@h.ep_en.MLSYN.anykey\endcsname{1{,}000}
\expandafter\def\csname cv@h.ep_en.MLSYN.class30\endcsname{2.4}
\expandafter\def\csname cv@h.ep_en.MLSYN.def\endcsname{0.20}
\expandafter\def\csname cvn@h.ep_en.MLSYN.def\endcsname{2}
\expandafter\def\csname cvd@h.ep_en.MLSYN.def\endcsname{1{,}000}
\expandafter\def\csname cv@h.ep_en.MLSYN.ka\endcsname{0.080}
\expandafter\def\csname cvd@h.ep_en.MLSYN.ka\endcsname{1{,}000}
\expandafter\def\csname cvlo@h.ep_en.MLSYN.ka\endcsname{0.045}
\expandafter\def\csname cvhi@h.ep_en.MLSYN.ka\endcsname{0.12}
\expandafter\def\csname cv@h.ep_en.MLSYN.keys\endcsname{20}
\expandafter\def\csname cv@h.ep_en.MLSYN.n\endcsname{1{,}000}
\expandafter\def\csname cv@h.ep_en.MLSYN.p\endcsname{0.90}
\expandafter\def\csname cv@h.ep_en.MLSYN.per10k\endcsname{8}
\expandafter\def\csname cvd@h.ep_en.MLSYN.per10k\endcsname{1{,}000}
\expandafter\def\csname cv@h.ep_en.MLSYN.persist\endcsname{0.0}
\expandafter\def\csname cvn@h.ep_en.MLSYN.persist\endcsname{0}
\expandafter\def\csname cvd@h.ep_en.MLSYN.persist\endcsname{16}
\expandafter\def\csname cv@h.ep_en.MLSYN.ratio\endcsname{0.76}
\expandafter\def\csname cvlo@h.ep_en.MLSYN.ratio\endcsname{0.42}
\expandafter\def\csname cvhi@h.ep_en.MLSYN.ratio\endcsname{1.1}
\expandafter\def\csname cv@h.ep_en.MLUNI4.anykey\endcsname{19.6}
\expandafter\def\csname cvn@h.ep_en.MLUNI4.anykey\endcsname{196}
\expandafter\def\csname cvd@h.ep_en.MLUNI4.anykey\endcsname{1{,}000}
\expandafter\def\csname cv@h.ep_en.MLUNI4.class30\endcsname{28.7}
\expandafter\def\csname cv@h.ep_en.MLUNI4.def\endcsname{0.20}
\expandafter\def\csname cvn@h.ep_en.MLUNI4.def\endcsname{2}
\expandafter\def\csname cvd@h.ep_en.MLUNI4.def\endcsname{1{,}000}
\expandafter\def\csname cv@h.ep_en.MLUNI4.ka\endcsname{1.1}
\expandafter\def\csname cvd@h.ep_en.MLUNI4.ka\endcsname{1{,}000}
\expandafter\def\csname cvlo@h.ep_en.MLUNI4.ka\endcsname{0.97}
\expandafter\def\csname cvhi@h.ep_en.MLUNI4.ka\endcsname{1.3}
\expandafter\def\csname cv@h.ep_en.MLUNI4.keys\endcsname{20}
\expandafter\def\csname cv@h.ep_en.MLUNI4.n\endcsname{1{,}000}
\expandafter\def\csname cv@h.ep_en.MLUNI4.nominal\endcsname{0.0032}
\expandafter\def\csname cv@h.ep_en.MLUNI4.p\endcsname{<0.0001}
\expandafter\def\csname cv@h.ep_en.MLUNI4.per10k\endcsname{112}
\expandafter\def\csname cvd@h.ep_en.MLUNI4.per10k\endcsname{1{,}000}
\expandafter\def\csname cv@h.ep_en.MLUNI4.persist\endcsname{0.0}
\expandafter\def\csname cvn@h.ep_en.MLUNI4.persist\endcsname{0}
\expandafter\def\csname cvd@h.ep_en.MLUNI4.persist\endcsname{196}
\expandafter\def\csname cv@h.ep_en.MLUNI4.ratio\endcsname{378}
\expandafter\def\csname cvlo@h.ep_en.MLUNI4.ratio\endcsname{328}
\expandafter\def\csname cvhi@h.ep_en.MLUNI4.ratio\endcsname{430}
\expandafter\def\csname cv@h.ep_en.SYNF.anykey\endcsname{1.4}
\expandafter\def\csname cvn@h.ep_en.SYNF.anykey\endcsname{14}
\expandafter\def\csname cvd@h.ep_en.SYNF.anykey\endcsname{1{,}000}
\expandafter\def\csname cv@h.ep_en.SYNF.class30\endcsname{2.1}
\expandafter\def\csname cv@h.ep_en.SYNF.def\endcsname{0.0}
\expandafter\def\csname cvn@h.ep_en.SYNF.def\endcsname{0}
\expandafter\def\csname cvd@h.ep_en.SYNF.def\endcsname{1{,}000}
\expandafter\def\csname cv@h.ep_en.SYNF.ka\endcsname{0.070}
\expandafter\def\csname cvd@h.ep_en.SYNF.ka\endcsname{1{,}000}
\expandafter\def\csname cvlo@h.ep_en.SYNF.ka\endcsname{0.035}
\expandafter\def\csname cvhi@h.ep_en.SYNF.ka\endcsname{0.11}
\expandafter\def\csname cv@h.ep_en.SYNF.keys\endcsname{20}
\expandafter\def\csname cv@h.ep_en.SYNF.n\endcsname{1{,}000}
\expandafter\def\csname cv@h.ep_en.SYNF.nominal\endcsname{0.10}
\expandafter\def\csname cv@h.ep_en.SYNF.p\endcsname{0.92}
\expandafter\def\csname cv@h.ep_en.SYNF.per10k\endcsname{7}
\expandafter\def\csname cvd@h.ep_en.SYNF.per10k\endcsname{1{,}000}
\expandafter\def\csname cv@h.ep_en.SYNF.persist\endcsname{0.0}
\expandafter\def\csname cvn@h.ep_en.SYNF.persist\endcsname{0}
\expandafter\def\csname cvd@h.ep_en.SYNF.persist\endcsname{14}
\expandafter\def\csname cv@h.ep_en.SYNF.ratio\endcsname{0.73}
\expandafter\def\csname cvlo@h.ep_en.SYNF.ratio\endcsname{0.36}
\expandafter\def\csname cvhi@h.ep_en.SYNF.ratio\endcsname{1.1}
\expandafter\def\csname cv@h.ep_en.SYNF4.anykey\endcsname{0.20}
\expandafter\def\csname cvn@h.ep_en.SYNF4.anykey\endcsname{2}
\expandafter\def\csname cvd@h.ep_en.SYNF4.anykey\endcsname{1{,}000}
\expandafter\def\csname cv@h.ep_en.SYNF4.class30\endcsname{0.30}
\expandafter\def\csname cv@h.ep_en.SYNF4.def\endcsname{0.0}
\expandafter\def\csname cvn@h.ep_en.SYNF4.def\endcsname{0}
\expandafter\def\csname cvd@h.ep_en.SYNF4.def\endcsname{1{,}000}
\expandafter\def\csname cv@h.ep_en.SYNF4.ka\endcsname{0.010}
\expandafter\def\csname cvd@h.ep_en.SYNF4.ka\endcsname{1{,}000}
\expandafter\def\csname cvlo@h.ep_en.SYNF4.ka\endcsname{0}
\expandafter\def\csname cvhi@h.ep_en.SYNF4.ka\endcsname{0.025}
\expandafter\def\csname cv@h.ep_en.SYNF4.keys\endcsname{20}
\expandafter\def\csname cv@h.ep_en.SYNF4.n\endcsname{1{,}000}
\expandafter\def\csname cv@h.ep_en.SYNF4.nominal\endcsname{0.010}
\expandafter\def\csname cv@h.ep_en.SYNF4.p\endcsname{0.40}
\expandafter\def\csname cv@h.ep_en.SYNF4.per10k\endcsname{1}
\expandafter\def\csname cvd@h.ep_en.SYNF4.per10k\endcsname{1{,}000}
\expandafter\def\csname cv@h.ep_en.SYNF4.persist\endcsname{0.0}
\expandafter\def\csname cvn@h.ep_en.SYNF4.persist\endcsname{0}
\expandafter\def\csname cvd@h.ep_en.SYNF4.persist\endcsname{2}
\expandafter\def\csname cv@h.ep_en.SYNF4.ratio\endcsname{1.0}
\expandafter\def\csname cvlo@h.ep_en.SYNF4.ratio\endcsname{0}
\expandafter\def\csname cvhi@h.ep_en.SYNF4.ratio\endcsname{2.6}
\expandafter\def\csname cv@h.ep_en.TBHF3.anykey\endcsname{2.9}
\expandafter\def\csname cvn@h.ep_en.TBHF3.anykey\endcsname{29}
\expandafter\def\csname cvd@h.ep_en.TBHF3.anykey\endcsname{1{,}000}
\expandafter\def\csname cv@h.ep_en.TBHF3.class30\endcsname{4.3}
\expandafter\def\csname cv@h.ep_en.TBHF3.def\endcsname{0.10}
\expandafter\def\csname cvn@h.ep_en.TBHF3.def\endcsname{1}
\expandafter\def\csname cvd@h.ep_en.TBHF3.def\endcsname{1{,}000}
\expandafter\def\csname cv@h.ep_en.TBHF3.ka\endcsname{0.15}
\expandafter\def\csname cvd@h.ep_en.TBHF3.ka\endcsname{1{,}000}
\expandafter\def\csname cvlo@h.ep_en.TBHF3.ka\endcsname{0.095}
\expandafter\def\csname cvhi@h.ep_en.TBHF3.ka\endcsname{0.20}
\expandafter\def\csname cv@h.ep_en.TBHF3.keys\endcsname{20}
\expandafter\def\csname cv@h.ep_en.TBHF3.n\endcsname{1{,}000}
\expandafter\def\csname cv@h.ep_en.TBHF3.nominal\endcsname{0.13}
\expandafter\def\csname cv@h.ep_en.TBHF3.p\endcsname{0.074}
\expandafter\def\csname cv@h.ep_en.TBHF3.per10k\endcsname{14}
\expandafter\def\csname cvd@h.ep_en.TBHF3.per10k\endcsname{1{,}000}
\expandafter\def\csname cv@h.ep_en.TBHF3.persist\endcsname{0.0}
\expandafter\def\csname cvn@h.ep_en.TBHF3.persist\endcsname{0}
\expandafter\def\csname cvd@h.ep_en.TBHF3.persist\endcsname{29}
\expandafter\def\csname cv@h.ep_en.TBHF3.ratio\endcsname{1.4}
\expandafter\def\csname cvlo@h.ep_en.TBHF3.ratio\endcsname{0.89}
\expandafter\def\csname cvhi@h.ep_en.TBHF3.ratio\endcsname{1.9}
\expandafter\def\csname cv@h.ep_en.TBMLEXP.anykey\endcsname{0.0}
\expandafter\def\csname cvn@h.ep_en.TBMLEXP.anykey\endcsname{0}
\expandafter\def\csname cvd@h.ep_en.TBMLEXP.anykey\endcsname{1{,}000}
\expandafter\def\csname cv@h.ep_en.TBMLEXP.class30\endcsname{0}
\expandafter\def\csname cv@h.ep_en.TBMLEXP.def\endcsname{0.0}
\expandafter\def\csname cvn@h.ep_en.TBMLEXP.def\endcsname{0}
\expandafter\def\csname cvd@h.ep_en.TBMLEXP.def\endcsname{1{,}000}
\expandafter\def\csname cv@h.ep_en.TBMLEXP.ka\endcsname{0}
\expandafter\def\csname cvd@h.ep_en.TBMLEXP.ka\endcsname{1{,}000}
\expandafter\def\csname cvlo@h.ep_en.TBMLEXP.ka\endcsname{0}
\expandafter\def\csname cvhi@h.ep_en.TBMLEXP.ka\endcsname{0}
\expandafter\def\csname cv@h.ep_en.TBMLEXP.keys\endcsname{5}
\expandafter\def\csname cv@h.ep_en.TBMLEXP.n\endcsname{1{,}000}
\expandafter\def\csname cv@h.ep_en.TBMLEXP.nominal\endcsname{0.010}
\expandafter\def\csname cv@h.ep_en.TBMLEXP.p\endcsname{1.0}
\expandafter\def\csname cv@h.ep_en.TBMLEXP.per10k\endcsname{0}
\expandafter\def\csname cvd@h.ep_en.TBMLEXP.per10k\endcsname{1{,}000}
\expandafter\def\csname cv@h.ep_en.TBMLEXP.ratio\endcsname{0}
\expandafter\def\csname cvlo@h.ep_en.TBMLEXP.ratio\endcsname{0}
\expandafter\def\csname cvhi@h.ep_en.TBMLEXP.ratio\endcsname{0}
\expandafter\def\csname cv@h.ep_en.TBMLKGW4.anykey\endcsname{0.0}
\expandafter\def\csname cvn@h.ep_en.TBMLKGW4.anykey\endcsname{0}
\expandafter\def\csname cvd@h.ep_en.TBMLKGW4.anykey\endcsname{1{,}000}
\expandafter\def\csname cv@h.ep_en.TBMLKGW4.class30\endcsname{0}
\expandafter\def\csname cv@h.ep_en.TBMLKGW4.def\endcsname{0.0}
\expandafter\def\csname cvn@h.ep_en.TBMLKGW4.def\endcsname{0}
\expandafter\def\csname cvd@h.ep_en.TBMLKGW4.def\endcsname{1{,}000}
\expandafter\def\csname cv@h.ep_en.TBMLKGW4.ka\endcsname{0}
\expandafter\def\csname cvd@h.ep_en.TBMLKGW4.ka\endcsname{1{,}000}
\expandafter\def\csname cvlo@h.ep_en.TBMLKGW4.ka\endcsname{0}
\expandafter\def\csname cvhi@h.ep_en.TBMLKGW4.ka\endcsname{0}
\expandafter\def\csname cv@h.ep_en.TBMLKGW4.keys\endcsname{20}
\expandafter\def\csname cv@h.ep_en.TBMLKGW4.n\endcsname{1{,}000}
\expandafter\def\csname cv@h.ep_en.TBMLKGW4.nominal\endcsname{0.0032}
\expandafter\def\csname cv@h.ep_en.TBMLKGW4.p\endcsname{1.0}
\expandafter\def\csname cv@h.ep_en.TBMLKGW4.per10k\endcsname{0}
\expandafter\def\csname cvd@h.ep_en.TBMLKGW4.per10k\endcsname{1{,}000}
\expandafter\def\csname cv@h.ep_en.TBMLKGW4.ratio\endcsname{0}
\expandafter\def\csname cvlo@h.ep_en.TBMLKGW4.ratio\endcsname{0}
\expandafter\def\csname cvhi@h.ep_en.TBMLKGW4.ratio\endcsname{0}
\expandafter\def\csname cv@h.ep_en.TBMLUNI4.anykey\endcsname{0.10}
\expandafter\def\csname cvn@h.ep_en.TBMLUNI4.anykey\endcsname{1}
\expandafter\def\csname cvd@h.ep_en.TBMLUNI4.anykey\endcsname{1{,}000}
\expandafter\def\csname cv@h.ep_en.TBMLUNI4.class30\endcsname{0.15}
\expandafter\def\csname cv@h.ep_en.TBMLUNI4.def\endcsname{0.0}
\expandafter\def\csname cvn@h.ep_en.TBMLUNI4.def\endcsname{0}
\expandafter\def\csname cvd@h.ep_en.TBMLUNI4.def\endcsname{1{,}000}
\expandafter\def\csname cv@h.ep_en.TBMLUNI4.ka\endcsname{0.0050}
\expandafter\def\csname cvd@h.ep_en.TBMLUNI4.ka\endcsname{1{,}000}
\expandafter\def\csname cvlo@h.ep_en.TBMLUNI4.ka\endcsname{0}
\expandafter\def\csname cvhi@h.ep_en.TBMLUNI4.ka\endcsname{0.015}
\expandafter\def\csname cv@h.ep_en.TBMLUNI4.keys\endcsname{20}
\expandafter\def\csname cv@h.ep_en.TBMLUNI4.n\endcsname{1{,}000}
\expandafter\def\csname cv@h.ep_en.TBMLUNI4.nominal\endcsname{0.0032}
\expandafter\def\csname cv@h.ep_en.TBMLUNI4.p\endcsname{0.37}
\expandafter\def\csname cv@h.ep_en.TBMLUNI4.per10k\endcsname{0}
\expandafter\def\csname cvd@h.ep_en.TBMLUNI4.per10k\endcsname{1{,}000}
\expandafter\def\csname cv@h.ep_en.TBMLUNI4.persist\endcsname{0.0}
\expandafter\def\csname cvn@h.ep_en.TBMLUNI4.persist\endcsname{0}
\expandafter\def\csname cvd@h.ep_en.TBMLUNI4.persist\endcsname{1}
\expandafter\def\csname cv@h.ep_en.TBMLUNI4.ratio\endcsname{2.2}
\expandafter\def\csname cvlo@h.ep_en.TBMLUNI4.ratio\endcsname{0}
\expandafter\def\csname cvhi@h.ep_en.TBMLUNI4.ratio\endcsname{6.8}
\expandafter\def\csname cv@h.ep_en.UNI6.anykey\endcsname{0.30}
\expandafter\def\csname cvn@h.ep_en.UNI6.anykey\endcsname{3}
\expandafter\def\csname cvd@h.ep_en.UNI6.anykey\endcsname{1{,}000}
\expandafter\def\csname cv@h.ep_en.UNI6.class30\endcsname{0.45}
\expandafter\def\csname cv@h.ep_en.UNI6.def\endcsname{0.0}
\expandafter\def\csname cvn@h.ep_en.UNI6.def\endcsname{0}
\expandafter\def\csname cvd@h.ep_en.UNI6.def\endcsname{1{,}000}
\expandafter\def\csname cv@h.ep_en.UNI6.ka\endcsname{0.015}
\expandafter\def\csname cvd@h.ep_en.UNI6.ka\endcsname{1{,}000}
\expandafter\def\csname cvlo@h.ep_en.UNI6.ka\endcsname{0}
\expandafter\def\csname cvhi@h.ep_en.UNI6.ka\endcsname{0.035}
\expandafter\def\csname cv@h.ep_en.UNI6.keys\endcsname{20}
\expandafter\def\csname cv@h.ep_en.UNI6.n\endcsname{1{,}000}
\expandafter\def\csname cv@h.ep_en.UNI6.nominal\endcsname{0.000000099}
\expandafter\def\csname cv@h.ep_en.UNI6.p\endcsname{0.047}
\expandafter\def\csname cv@h.ep_en.UNI6.per10k\endcsname{2}
\expandafter\def\csname cvd@h.ep_en.UNI6.per10k\endcsname{1{,}000}
\expandafter\def\csname cv@h.ep_en.UNI6.persist\endcsname{0.0}
\expandafter\def\csname cvn@h.ep_en.UNI6.persist\endcsname{0}
\expandafter\def\csname cvd@h.ep_en.UNI6.persist\endcsname{3}
\expandafter\def\csname cv@h.ep_en.UNI6.ratio\endcsname{300{,}512}
\expandafter\def\csname cvlo@h.ep_en.UNI6.ratio\endcsname{0}
\expandafter\def\csname cvhi@h.ep_en.UNI6.ratio\endcsname{694{,}709}
\expandafter\def\csname cv@h.ep_en.UNIdyn.anykey\endcsname{0.10}
\expandafter\def\csname cvn@h.ep_en.UNIdyn.anykey\endcsname{1}
\expandafter\def\csname cvd@h.ep_en.UNIdyn.anykey\endcsname{1{,}000}
\expandafter\def\csname cv@h.ep_en.UNIdyn.class30\endcsname{0.15}
\expandafter\def\csname cv@h.ep_en.UNIdyn.def\endcsname{0.0}
\expandafter\def\csname cvn@h.ep_en.UNIdyn.def\endcsname{0}
\expandafter\def\csname cvd@h.ep_en.UNIdyn.def\endcsname{1{,}000}
\expandafter\def\csname cv@h.ep_en.UNIdyn.ka\endcsname{0.0050}
\expandafter\def\csname cvd@h.ep_en.UNIdyn.ka\endcsname{1{,}000}
\expandafter\def\csname cvlo@h.ep_en.UNIdyn.ka\endcsname{0}
\expandafter\def\csname cvhi@h.ep_en.UNIdyn.ka\endcsname{0.015}
\expandafter\def\csname cv@h.ep_en.UNIdyn.keys\endcsname{20}
\expandafter\def\csname cv@h.ep_en.UNIdyn.n\endcsname{1{,}000}
\expandafter\def\csname cv@h.ep_en.UNIdyn.nominal\endcsname{0.0032}
\expandafter\def\csname cv@h.ep_en.UNIdyn.p\endcsname{0.37}
\expandafter\def\csname cv@h.ep_en.UNIdyn.per10k\endcsname{0}
\expandafter\def\csname cvd@h.ep_en.UNIdyn.per10k\endcsname{1{,}000}
\expandafter\def\csname cv@h.ep_en.UNIdyn.persist\endcsname{0.0}
\expandafter\def\csname cvn@h.ep_en.UNIdyn.persist\endcsname{0}
\expandafter\def\csname cvd@h.ep_en.UNIdyn.persist\endcsname{1}
\expandafter\def\csname cv@h.ep_en.UNIdyn.ratio\endcsname{1.8}
\expandafter\def\csname cvlo@h.ep_en.UNIdyn.ratio\endcsname{0}
\expandafter\def\csname cvhi@h.ep_en.UNIdyn.ratio\endcsname{5.4}
\expandafter\def\csname cv@h.ep_es.HF3.anykey\endcsname{8.0}
\expandafter\def\csname cvn@h.ep_es.HF3.anykey\endcsname{80}
\expandafter\def\csname cvd@h.ep_es.HF3.anykey\endcsname{1{,}000}
\expandafter\def\csname cv@h.ep_es.HF3.class30\endcsname{11.5}
\expandafter\def\csname cv@h.ep_es.HF3.def\endcsname{0.10}
\expandafter\def\csname cvn@h.ep_es.HF3.def\endcsname{1}
\expandafter\def\csname cvd@h.ep_es.HF3.def\endcsname{1{,}000}
\expandafter\def\csname cv@h.ep_es.HF3.ka\endcsname{0.41}
\expandafter\def\csname cvd@h.ep_es.HF3.ka\endcsname{1{,}000}
\expandafter\def\csname cvlo@h.ep_es.HF3.ka\endcsname{0.32}
\expandafter\def\csname cvhi@h.ep_es.HF3.ka\endcsname{0.49}
\expandafter\def\csname cv@h.ep_es.HF3.keys\endcsname{20}
\expandafter\def\csname cv@h.ep_es.HF3.n\endcsname{1{,}000}
\expandafter\def\csname cv@h.ep_es.HF3.nominal\endcsname{0.13}
\expandafter\def\csname cv@h.ep_es.HF3.p\endcsname{<0.0001}
\expandafter\def\csname cv@h.ep_es.HF3.per10k\endcsname{40}
\expandafter\def\csname cvd@h.ep_es.HF3.per10k\endcsname{1{,}000}
\expandafter\def\csname cv@h.ep_es.HF3.persist\endcsname{0.0}
\expandafter\def\csname cvn@h.ep_es.HF3.persist\endcsname{0}
\expandafter\def\csname cvd@h.ep_es.HF3.persist\endcsname{80}
\expandafter\def\csname cv@h.ep_es.HF3.ratio\endcsname{2.3}
\expandafter\def\csname cvlo@h.ep_es.HF3.ratio\endcsname{1.9}
\expandafter\def\csname cvhi@h.ep_es.HF3.ratio\endcsname{2.8}
\expandafter\def\csname cv@h.ep_es.KGWX4.anykey\endcsname{0.0}
\expandafter\def\csname cvn@h.ep_es.KGWX4.anykey\endcsname{0}
\expandafter\def\csname cvd@h.ep_es.KGWX4.anykey\endcsname{1{,}000}
\expandafter\def\csname cv@h.ep_es.KGWX4.class30\endcsname{0}
\expandafter\def\csname cv@h.ep_es.KGWX4.def\endcsname{0.0}
\expandafter\def\csname cvn@h.ep_es.KGWX4.def\endcsname{0}
\expandafter\def\csname cvd@h.ep_es.KGWX4.def\endcsname{1{,}000}
\expandafter\def\csname cv@h.ep_es.KGWX4.ka\endcsname{0}
\expandafter\def\csname cvd@h.ep_es.KGWX4.ka\endcsname{1{,}000}
\expandafter\def\csname cvlo@h.ep_es.KGWX4.ka\endcsname{0}
\expandafter\def\csname cvhi@h.ep_es.KGWX4.ka\endcsname{0}
\expandafter\def\csname cv@h.ep_es.KGWX4.keys\endcsname{1}
\expandafter\def\csname cv@h.ep_es.KGWX4.n\endcsname{1{,}000}
\expandafter\def\csname cv@h.ep_es.KGWX4.nominal\endcsname{0.0032}
\expandafter\def\csname cv@h.ep_es.KGWX4.p\endcsname{1.0}
\expandafter\def\csname cv@h.ep_es.KGWX4.per10k\endcsname{0}
\expandafter\def\csname cvd@h.ep_es.KGWX4.per10k\endcsname{1{,}000}
\expandafter\def\csname cv@h.ep_es.KGWX4.ratio\endcsname{0}
\expandafter\def\csname cvlo@h.ep_es.KGWX4.ratio\endcsname{0}
\expandafter\def\csname cvhi@h.ep_es.KGWX4.ratio\endcsname{0}
\expandafter\def\csname cv@h.ep_es.KGWX4nd.anykey\endcsname{0.0}
\expandafter\def\csname cvn@h.ep_es.KGWX4nd.anykey\endcsname{0}
\expandafter\def\csname cvd@h.ep_es.KGWX4nd.anykey\endcsname{1{,}000}
\expandafter\def\csname cv@h.ep_es.KGWX4nd.class30\endcsname{0}
\expandafter\def\csname cv@h.ep_es.KGWX4nd.def\endcsname{0.0}
\expandafter\def\csname cvn@h.ep_es.KGWX4nd.def\endcsname{0}
\expandafter\def\csname cvd@h.ep_es.KGWX4nd.def\endcsname{1{,}000}
\expandafter\def\csname cv@h.ep_es.KGWX4nd.ka\endcsname{0}
\expandafter\def\csname cvd@h.ep_es.KGWX4nd.ka\endcsname{1{,}000}
\expandafter\def\csname cvlo@h.ep_es.KGWX4nd.ka\endcsname{0}
\expandafter\def\csname cvhi@h.ep_es.KGWX4nd.ka\endcsname{0}
\expandafter\def\csname cv@h.ep_es.KGWX4nd.keys\endcsname{1}
\expandafter\def\csname cv@h.ep_es.KGWX4nd.n\endcsname{1{,}000}
\expandafter\def\csname cv@h.ep_es.KGWX4nd.nominal\endcsname{0.0032}
\expandafter\def\csname cv@h.ep_es.KGWX4nd.p\endcsname{1.0}
\expandafter\def\csname cv@h.ep_es.KGWX4nd.per10k\endcsname{0}
\expandafter\def\csname cvd@h.ep_es.KGWX4nd.per10k\endcsname{1{,}000}
\expandafter\def\csname cv@h.ep_es.KGWX4nd.ratio\endcsname{0}
\expandafter\def\csname cvlo@h.ep_es.KGWX4nd.ratio\endcsname{0}
\expandafter\def\csname cvhi@h.ep_es.KGWX4nd.ratio\endcsname{0}
\expandafter\def\csname cv@h.ep_es.MLEXP.anykey\endcsname{0.0}
\expandafter\def\csname cvn@h.ep_es.MLEXP.anykey\endcsname{0}
\expandafter\def\csname cvd@h.ep_es.MLEXP.anykey\endcsname{1{,}000}
\expandafter\def\csname cv@h.ep_es.MLEXP.class30\endcsname{0}
\expandafter\def\csname cv@h.ep_es.MLEXP.def\endcsname{0.0}
\expandafter\def\csname cvn@h.ep_es.MLEXP.def\endcsname{0}
\expandafter\def\csname cvd@h.ep_es.MLEXP.def\endcsname{1{,}000}
\expandafter\def\csname cv@h.ep_es.MLEXP.ka\endcsname{0}
\expandafter\def\csname cvd@h.ep_es.MLEXP.ka\endcsname{1{,}000}
\expandafter\def\csname cvlo@h.ep_es.MLEXP.ka\endcsname{0}
\expandafter\def\csname cvhi@h.ep_es.MLEXP.ka\endcsname{0}
\expandafter\def\csname cv@h.ep_es.MLEXP.keys\endcsname{5}
\expandafter\def\csname cv@h.ep_es.MLEXP.n\endcsname{1{,}000}
\expandafter\def\csname cv@h.ep_es.MLEXP.nominal\endcsname{0.010}
\expandafter\def\csname cv@h.ep_es.MLEXP.p\endcsname{1.0}
\expandafter\def\csname cv@h.ep_es.MLEXP.per10k\endcsname{0}
\expandafter\def\csname cvd@h.ep_es.MLEXP.per10k\endcsname{1{,}000}
\expandafter\def\csname cv@h.ep_es.MLEXP.ratio\endcsname{0}
\expandafter\def\csname cvlo@h.ep_es.MLEXP.ratio\endcsname{0}
\expandafter\def\csname cvhi@h.ep_es.MLEXP.ratio\endcsname{0}
\expandafter\def\csname cv@h.ep_es.MLKGW4.anykey\endcsname{0.60}
\expandafter\def\csname cvn@h.ep_es.MLKGW4.anykey\endcsname{6}
\expandafter\def\csname cvd@h.ep_es.MLKGW4.anykey\endcsname{1{,}000}
\expandafter\def\csname cv@h.ep_es.MLKGW4.class30\endcsname{0.90}
\expandafter\def\csname cv@h.ep_es.MLKGW4.def\endcsname{0.0}
\expandafter\def\csname cvn@h.ep_es.MLKGW4.def\endcsname{0}
\expandafter\def\csname cvd@h.ep_es.MLKGW4.def\endcsname{1{,}000}
\expandafter\def\csname cv@h.ep_es.MLKGW4.ka\endcsname{0.030}
\expandafter\def\csname cvd@h.ep_es.MLKGW4.ka\endcsname{1{,}000}
\expandafter\def\csname cvlo@h.ep_es.MLKGW4.ka\endcsname{0.010}
\expandafter\def\csname cvhi@h.ep_es.MLKGW4.ka\endcsname{0.055}
\expandafter\def\csname cv@h.ep_es.MLKGW4.keys\endcsname{20}
\expandafter\def\csname cv@h.ep_es.MLKGW4.n\endcsname{1{,}000}
\expandafter\def\csname cv@h.ep_es.MLKGW4.nominal\endcsname{0.0032}
\expandafter\def\csname cv@h.ep_es.MLKGW4.p\endcsname{0.0019}
\expandafter\def\csname cv@h.ep_es.MLKGW4.per10k\endcsname{3}
\expandafter\def\csname cvd@h.ep_es.MLKGW4.per10k\endcsname{1{,}000}
\expandafter\def\csname cv@h.ep_es.MLKGW4.persist\endcsname{0.0}
\expandafter\def\csname cvn@h.ep_es.MLKGW4.persist\endcsname{0}
\expandafter\def\csname cvd@h.ep_es.MLKGW4.persist\endcsname{6}
\expandafter\def\csname cv@h.ep_es.MLKGW4.ratio\endcsname{10.0}
\expandafter\def\csname cvlo@h.ep_es.MLKGW4.ratio\endcsname{3.3}
\expandafter\def\csname cvhi@h.ep_es.MLKGW4.ratio\endcsname{18.4}
\expandafter\def\csname cv@h.ep_es.MLSYN.anykey\endcsname{0.40}
\expandafter\def\csname cvn@h.ep_es.MLSYN.anykey\endcsname{4}
\expandafter\def\csname cvd@h.ep_es.MLSYN.anykey\endcsname{1{,}000}
\expandafter\def\csname cv@h.ep_es.MLSYN.class30\endcsname{0.90}
\expandafter\def\csname cv@h.ep_es.MLSYN.def\endcsname{0.0}
\expandafter\def\csname cvn@h.ep_es.MLSYN.def\endcsname{0}
\expandafter\def\csname cvd@h.ep_es.MLSYN.def\endcsname{1{,}000}
\expandafter\def\csname cv@h.ep_es.MLSYN.ka\endcsname{0.030}
\expandafter\def\csname cvd@h.ep_es.MLSYN.ka\endcsname{1{,}000}
\expandafter\def\csname cvlo@h.ep_es.MLSYN.ka\endcsname{0.0050}
\expandafter\def\csname cvhi@h.ep_es.MLSYN.ka\endcsname{0.070}
\expandafter\def\csname cv@h.ep_es.MLSYN.keys\endcsname{20}
\expandafter\def\csname cv@h.ep_es.MLSYN.n\endcsname{1{,}000}
\expandafter\def\csname cv@h.ep_es.MLSYN.p\endcsname{0.40}
\expandafter\def\csname cv@h.ep_es.MLSYN.per10k\endcsname{3}
\expandafter\def\csname cvd@h.ep_es.MLSYN.per10k\endcsname{1{,}000}
\expandafter\def\csname cv@h.ep_es.MLSYN.persist\endcsname{0.0}
\expandafter\def\csname cvn@h.ep_es.MLSYN.persist\endcsname{0}
\expandafter\def\csname cvd@h.ep_es.MLSYN.persist\endcsname{4}
\expandafter\def\csname cv@h.ep_es.MLSYN.ratio\endcsname{1.2}
\expandafter\def\csname cvlo@h.ep_es.MLSYN.ratio\endcsname{0.20}
\expandafter\def\csname cvhi@h.ep_es.MLSYN.ratio\endcsname{2.8}
\expandafter\def\csname cv@h.ep_es.MLUNI4.anykey\endcsname{46.8}
\expandafter\def\csname cvn@h.ep_es.MLUNI4.anykey\endcsname{468}
\expandafter\def\csname cvd@h.ep_es.MLUNI4.anykey\endcsname{1{,}000}
\expandafter\def\csname cv@h.ep_es.MLUNI4.class30\endcsname{66.8}
\expandafter\def\csname cv@h.ep_es.MLUNI4.def\endcsname{0.0}
\expandafter\def\csname cvn@h.ep_es.MLUNI4.def\endcsname{0}
\expandafter\def\csname cvd@h.ep_es.MLUNI4.def\endcsname{1{,}000}
\expandafter\def\csname cv@h.ep_es.MLUNI4.ka\endcsname{3.6}
\expandafter\def\csname cvd@h.ep_es.MLUNI4.ka\endcsname{1{,}000}
\expandafter\def\csname cvlo@h.ep_es.MLUNI4.ka\endcsname{3.3}
\expandafter\def\csname cvhi@h.ep_es.MLUNI4.ka\endcsname{3.9}
\expandafter\def\csname cv@h.ep_es.MLUNI4.keys\endcsname{20}
\expandafter\def\csname cv@h.ep_es.MLUNI4.n\endcsname{1{,}000}
\expandafter\def\csname cv@h.ep_es.MLUNI4.nominal\endcsname{0.0032}
\expandafter\def\csname cv@h.ep_es.MLUNI4.p\endcsname{<0.0001}
\expandafter\def\csname cv@h.ep_es.MLUNI4.per10k\endcsname{360}
\expandafter\def\csname cvd@h.ep_es.MLUNI4.per10k\endcsname{1{,}000}
\expandafter\def\csname cv@h.ep_es.MLUNI4.persist\endcsname{0.0}
\expandafter\def\csname cvn@h.ep_es.MLUNI4.persist\endcsname{0}
\expandafter\def\csname cvd@h.ep_es.MLUNI4.persist\endcsname{468}
\expandafter\def\csname cv@h.ep_es.MLUNI4.ratio\endcsname{1{,}197}
\expandafter\def\csname cvlo@h.ep_es.MLUNI4.ratio\endcsname{1{,}100}
\expandafter\def\csname cvhi@h.ep_es.MLUNI4.ratio\endcsname{1{,}297}
\expandafter\def\csname cv@h.ep_es.SYNF.anykey\endcsname{0.90}
\expandafter\def\csname cvn@h.ep_es.SYNF.anykey\endcsname{9}
\expandafter\def\csname cvd@h.ep_es.SYNF.anykey\endcsname{1{,}000}
\expandafter\def\csname cv@h.ep_es.SYNF.class30\endcsname{1.3}
\expandafter\def\csname cv@h.ep_es.SYNF.def\endcsname{0.0}
\expandafter\def\csname cvn@h.ep_es.SYNF.def\endcsname{0}
\expandafter\def\csname cvd@h.ep_es.SYNF.def\endcsname{1{,}000}
\expandafter\def\csname cv@h.ep_es.SYNF.ka\endcsname{0.045}
\expandafter\def\csname cvd@h.ep_es.SYNF.ka\endcsname{1{,}000}
\expandafter\def\csname cvlo@h.ep_es.SYNF.ka\endcsname{0.020}
\expandafter\def\csname cvhi@h.ep_es.SYNF.ka\endcsname{0.075}
\expandafter\def\csname cv@h.ep_es.SYNF.keys\endcsname{20}
\expandafter\def\csname cv@h.ep_es.SYNF.n\endcsname{1{,}000}
\expandafter\def\csname cv@h.ep_es.SYNF.nominal\endcsname{0.10}
\expandafter\def\csname cv@h.ep_es.SYNF.p\endcsname{1.00}
\expandafter\def\csname cv@h.ep_es.SYNF.per10k\endcsname{4}
\expandafter\def\csname cvd@h.ep_es.SYNF.per10k\endcsname{1{,}000}
\expandafter\def\csname cv@h.ep_es.SYNF.persist\endcsname{0.0}
\expandafter\def\csname cvn@h.ep_es.SYNF.persist\endcsname{0}
\expandafter\def\csname cvd@h.ep_es.SYNF.persist\endcsname{9}
\expandafter\def\csname cv@h.ep_es.SYNF.ratio\endcsname{0.47}
\expandafter\def\csname cvlo@h.ep_es.SYNF.ratio\endcsname{0.21}
\expandafter\def\csname cvhi@h.ep_es.SYNF.ratio\endcsname{0.78}
\expandafter\def\csname cv@h.ep_es.SYNF4.anykey\endcsname{0.20}
\expandafter\def\csname cvn@h.ep_es.SYNF4.anykey\endcsname{2}
\expandafter\def\csname cvd@h.ep_es.SYNF4.anykey\endcsname{1{,}000}
\expandafter\def\csname cv@h.ep_es.SYNF4.class30\endcsname{0.30}
\expandafter\def\csname cv@h.ep_es.SYNF4.def\endcsname{0.0}
\expandafter\def\csname cvn@h.ep_es.SYNF4.def\endcsname{0}
\expandafter\def\csname cvd@h.ep_es.SYNF4.def\endcsname{1{,}000}
\expandafter\def\csname cv@h.ep_es.SYNF4.ka\endcsname{0.010}
\expandafter\def\csname cvd@h.ep_es.SYNF4.ka\endcsname{1{,}000}
\expandafter\def\csname cvlo@h.ep_es.SYNF4.ka\endcsname{0}
\expandafter\def\csname cvhi@h.ep_es.SYNF4.ka\endcsname{0.025}
\expandafter\def\csname cv@h.ep_es.SYNF4.keys\endcsname{20}
\expandafter\def\csname cv@h.ep_es.SYNF4.n\endcsname{1{,}000}
\expandafter\def\csname cv@h.ep_es.SYNF4.nominal\endcsname{0.010}
\expandafter\def\csname cv@h.ep_es.SYNF4.p\endcsname{0.41}
\expandafter\def\csname cv@h.ep_es.SYNF4.per10k\endcsname{1}
\expandafter\def\csname cvd@h.ep_es.SYNF4.per10k\endcsname{1{,}000}
\expandafter\def\csname cv@h.ep_es.SYNF4.persist\endcsname{0.0}
\expandafter\def\csname cvn@h.ep_es.SYNF4.persist\endcsname{0}
\expandafter\def\csname cvd@h.ep_es.SYNF4.persist\endcsname{2}
\expandafter\def\csname cv@h.ep_es.SYNF4.ratio\endcsname{1.0}
\expandafter\def\csname cvlo@h.ep_es.SYNF4.ratio\endcsname{0}
\expandafter\def\csname cvhi@h.ep_es.SYNF4.ratio\endcsname{2.6}
\expandafter\def\csname cv@h.ep_es.TBHF3.anykey\endcsname{1.6}
\expandafter\def\csname cvn@h.ep_es.TBHF3.anykey\endcsname{16}
\expandafter\def\csname cvd@h.ep_es.TBHF3.anykey\endcsname{1{,}000}
\expandafter\def\csname cv@h.ep_es.TBHF3.class30\endcsname{2.4}
\expandafter\def\csname cv@h.ep_es.TBHF3.def\endcsname{0.0}
\expandafter\def\csname cvn@h.ep_es.TBHF3.def\endcsname{0}
\expandafter\def\csname cvd@h.ep_es.TBHF3.def\endcsname{1{,}000}
\expandafter\def\csname cv@h.ep_es.TBHF3.ka\endcsname{0.080}
\expandafter\def\csname cvd@h.ep_es.TBHF3.ka\endcsname{1{,}000}
\expandafter\def\csname cvlo@h.ep_es.TBHF3.ka\endcsname{0.045}
\expandafter\def\csname cvhi@h.ep_es.TBHF3.ka\endcsname{0.12}
\expandafter\def\csname cv@h.ep_es.TBHF3.keys\endcsname{20}
\expandafter\def\csname cv@h.ep_es.TBHF3.n\endcsname{1{,}000}
\expandafter\def\csname cv@h.ep_es.TBHF3.nominal\endcsname{0.13}
\expandafter\def\csname cv@h.ep_es.TBHF3.p\endcsname{0.92}
\expandafter\def\csname cv@h.ep_es.TBHF3.per10k\endcsname{8}
\expandafter\def\csname cvd@h.ep_es.TBHF3.per10k\endcsname{1{,}000}
\expandafter\def\csname cv@h.ep_es.TBHF3.persist\endcsname{0.0}
\expandafter\def\csname cvn@h.ep_es.TBHF3.persist\endcsname{0}
\expandafter\def\csname cvd@h.ep_es.TBHF3.persist\endcsname{16}
\expandafter\def\csname cv@h.ep_es.TBHF3.ratio\endcsname{0.73}
\expandafter\def\csname cvlo@h.ep_es.TBHF3.ratio\endcsname{0.41}
\expandafter\def\csname cvhi@h.ep_es.TBHF3.ratio\endcsname{1.1}
\expandafter\def\csname cv@h.ep_es.TBMLEXP.anykey\endcsname{0.0}
\expandafter\def\csname cvn@h.ep_es.TBMLEXP.anykey\endcsname{0}
\expandafter\def\csname cvd@h.ep_es.TBMLEXP.anykey\endcsname{1{,}000}
\expandafter\def\csname cv@h.ep_es.TBMLEXP.class30\endcsname{0}
\expandafter\def\csname cv@h.ep_es.TBMLEXP.def\endcsname{0.0}
\expandafter\def\csname cvn@h.ep_es.TBMLEXP.def\endcsname{0}
\expandafter\def\csname cvd@h.ep_es.TBMLEXP.def\endcsname{1{,}000}
\expandafter\def\csname cv@h.ep_es.TBMLEXP.ka\endcsname{0}
\expandafter\def\csname cvd@h.ep_es.TBMLEXP.ka\endcsname{1{,}000}
\expandafter\def\csname cvlo@h.ep_es.TBMLEXP.ka\endcsname{0}
\expandafter\def\csname cvhi@h.ep_es.TBMLEXP.ka\endcsname{0}
\expandafter\def\csname cv@h.ep_es.TBMLEXP.keys\endcsname{5}
\expandafter\def\csname cv@h.ep_es.TBMLEXP.n\endcsname{1{,}000}
\expandafter\def\csname cv@h.ep_es.TBMLEXP.nominal\endcsname{0.010}
\expandafter\def\csname cv@h.ep_es.TBMLEXP.p\endcsname{1.0}
\expandafter\def\csname cv@h.ep_es.TBMLEXP.per10k\endcsname{0}
\expandafter\def\csname cvd@h.ep_es.TBMLEXP.per10k\endcsname{1{,}000}
\expandafter\def\csname cv@h.ep_es.TBMLEXP.ratio\endcsname{0}
\expandafter\def\csname cvlo@h.ep_es.TBMLEXP.ratio\endcsname{0}
\expandafter\def\csname cvhi@h.ep_es.TBMLEXP.ratio\endcsname{0}
\expandafter\def\csname cv@h.ep_es.TBMLKGW4.anykey\endcsname{0.0}
\expandafter\def\csname cvn@h.ep_es.TBMLKGW4.anykey\endcsname{0}
\expandafter\def\csname cvd@h.ep_es.TBMLKGW4.anykey\endcsname{1{,}000}
\expandafter\def\csname cv@h.ep_es.TBMLKGW4.class30\endcsname{0}
\expandafter\def\csname cv@h.ep_es.TBMLKGW4.def\endcsname{0.0}
\expandafter\def\csname cvn@h.ep_es.TBMLKGW4.def\endcsname{0}
\expandafter\def\csname cvd@h.ep_es.TBMLKGW4.def\endcsname{1{,}000}
\expandafter\def\csname cv@h.ep_es.TBMLKGW4.ka\endcsname{0}
\expandafter\def\csname cvd@h.ep_es.TBMLKGW4.ka\endcsname{1{,}000}
\expandafter\def\csname cvlo@h.ep_es.TBMLKGW4.ka\endcsname{0}
\expandafter\def\csname cvhi@h.ep_es.TBMLKGW4.ka\endcsname{0}
\expandafter\def\csname cv@h.ep_es.TBMLKGW4.keys\endcsname{20}
\expandafter\def\csname cv@h.ep_es.TBMLKGW4.n\endcsname{1{,}000}
\expandafter\def\csname cv@h.ep_es.TBMLKGW4.nominal\endcsname{0.0032}
\expandafter\def\csname cv@h.ep_es.TBMLKGW4.p\endcsname{1.0}
\expandafter\def\csname cv@h.ep_es.TBMLKGW4.per10k\endcsname{0}
\expandafter\def\csname cvd@h.ep_es.TBMLKGW4.per10k\endcsname{1{,}000}
\expandafter\def\csname cv@h.ep_es.TBMLKGW4.ratio\endcsname{0}
\expandafter\def\csname cvlo@h.ep_es.TBMLKGW4.ratio\endcsname{0}
\expandafter\def\csname cvhi@h.ep_es.TBMLKGW4.ratio\endcsname{0}
\expandafter\def\csname cv@h.ep_es.TBMLUNI4.anykey\endcsname{0.10}
\expandafter\def\csname cvn@h.ep_es.TBMLUNI4.anykey\endcsname{1}
\expandafter\def\csname cvd@h.ep_es.TBMLUNI4.anykey\endcsname{1{,}000}
\expandafter\def\csname cv@h.ep_es.TBMLUNI4.class30\endcsname{0.15}
\expandafter\def\csname cv@h.ep_es.TBMLUNI4.def\endcsname{0.0}
\expandafter\def\csname cvn@h.ep_es.TBMLUNI4.def\endcsname{0}
\expandafter\def\csname cvd@h.ep_es.TBMLUNI4.def\endcsname{1{,}000}
\expandafter\def\csname cv@h.ep_es.TBMLUNI4.ka\endcsname{0.0050}
\expandafter\def\csname cvd@h.ep_es.TBMLUNI4.ka\endcsname{1{,}000}
\expandafter\def\csname cvlo@h.ep_es.TBMLUNI4.ka\endcsname{0}
\expandafter\def\csname cvhi@h.ep_es.TBMLUNI4.ka\endcsname{0.015}
\expandafter\def\csname cv@h.ep_es.TBMLUNI4.keys\endcsname{20}
\expandafter\def\csname cv@h.ep_es.TBMLUNI4.n\endcsname{1{,}000}
\expandafter\def\csname cv@h.ep_es.TBMLUNI4.nominal\endcsname{0.0032}
\expandafter\def\csname cv@h.ep_es.TBMLUNI4.p\endcsname{0.36}
\expandafter\def\csname cv@h.ep_es.TBMLUNI4.per10k\endcsname{0}
\expandafter\def\csname cvd@h.ep_es.TBMLUNI4.per10k\endcsname{1{,}000}
\expandafter\def\csname cv@h.ep_es.TBMLUNI4.persist\endcsname{0.0}
\expandafter\def\csname cvn@h.ep_es.TBMLUNI4.persist\endcsname{0}
\expandafter\def\csname cvd@h.ep_es.TBMLUNI4.persist\endcsname{1}
\expandafter\def\csname cv@h.ep_es.TBMLUNI4.ratio\endcsname{2.1}
\expandafter\def\csname cvlo@h.ep_es.TBMLUNI4.ratio\endcsname{0}
\expandafter\def\csname cvhi@h.ep_es.TBMLUNI4.ratio\endcsname{6.5}
\expandafter\def\csname cv@h.ep_es.UNI6.anykey\endcsname{2.5}
\expandafter\def\csname cvn@h.ep_es.UNI6.anykey\endcsname{25}
\expandafter\def\csname cvd@h.ep_es.UNI6.anykey\endcsname{1{,}000}
\expandafter\def\csname cv@h.ep_es.UNI6.class30\endcsname{4.0}
\expandafter\def\csname cv@h.ep_es.UNI6.def\endcsname{0.0}
\expandafter\def\csname cvn@h.ep_es.UNI6.def\endcsname{0}
\expandafter\def\csname cvd@h.ep_es.UNI6.def\endcsname{1{,}000}
\expandafter\def\csname cv@h.ep_es.UNI6.ka\endcsname{0.14}
\expandafter\def\csname cvd@h.ep_es.UNI6.ka\endcsname{1{,}000}
\expandafter\def\csname cvlo@h.ep_es.UNI6.ka\endcsname{0.085}
\expandafter\def\csname cvhi@h.ep_es.UNI6.ka\endcsname{0.19}
\expandafter\def\csname cv@h.ep_es.UNI6.keys\endcsname{20}
\expandafter\def\csname cv@h.ep_es.UNI6.n\endcsname{1{,}000}
\expandafter\def\csname cv@h.ep_es.UNI6.nominal\endcsname{0.000000099}
\expandafter\def\csname cv@h.ep_es.UNI6.p\endcsname{<0.0001}
\expandafter\def\csname cv@h.ep_es.UNI6.per10k\endcsname{14}
\expandafter\def\csname cvd@h.ep_es.UNI6.per10k\endcsname{1{,}000}
\expandafter\def\csname cv@h.ep_es.UNI6.persist\endcsname{0.0}
\expandafter\def\csname cvn@h.ep_es.UNI6.persist\endcsname{0}
\expandafter\def\csname cvd@h.ep_es.UNI6.persist\endcsname{25}
\expandafter\def\csname cv@h.ep_es.UNI6.ratio\endcsname{1{,}981{,}693}
\expandafter\def\csname cvlo@h.ep_es.UNI6.ratio\endcsname{1{,}245{,}188}
\expandafter\def\csname cvhi@h.ep_es.UNI6.ratio\endcsname{2{,}823{,}724}
\expandafter\def\csname cv@h.ep_es.UNIdyn.anykey\endcsname{0.10}
\expandafter\def\csname cvn@h.ep_es.UNIdyn.anykey\endcsname{1}
\expandafter\def\csname cvd@h.ep_es.UNIdyn.anykey\endcsname{1{,}000}
\expandafter\def\csname cv@h.ep_es.UNIdyn.class30\endcsname{0.15}
\expandafter\def\csname cv@h.ep_es.UNIdyn.def\endcsname{0.0}
\expandafter\def\csname cvn@h.ep_es.UNIdyn.def\endcsname{0}
\expandafter\def\csname cvd@h.ep_es.UNIdyn.def\endcsname{1{,}000}
\expandafter\def\csname cv@h.ep_es.UNIdyn.ka\endcsname{0.0050}
\expandafter\def\csname cvd@h.ep_es.UNIdyn.ka\endcsname{1{,}000}
\expandafter\def\csname cvlo@h.ep_es.UNIdyn.ka\endcsname{0}
\expandafter\def\csname cvhi@h.ep_es.UNIdyn.ka\endcsname{0.015}
\expandafter\def\csname cv@h.ep_es.UNIdyn.keys\endcsname{20}
\expandafter\def\csname cv@h.ep_es.UNIdyn.n\endcsname{1{,}000}
\expandafter\def\csname cv@h.ep_es.UNIdyn.nominal\endcsname{0.0032}
\expandafter\def\csname cv@h.ep_es.UNIdyn.p\endcsname{0.36}
\expandafter\def\csname cv@h.ep_es.UNIdyn.per10k\endcsname{0}
\expandafter\def\csname cvd@h.ep_es.UNIdyn.per10k\endcsname{1{,}000}
\expandafter\def\csname cv@h.ep_es.UNIdyn.persist\endcsname{0.0}
\expandafter\def\csname cvn@h.ep_es.UNIdyn.persist\endcsname{0}
\expandafter\def\csname cvd@h.ep_es.UNIdyn.persist\endcsname{1}
\expandafter\def\csname cv@h.ep_es.UNIdyn.ratio\endcsname{1.7}
\expandafter\def\csname cvlo@h.ep_es.UNIdyn.ratio\endcsname{0}
\expandafter\def\csname cvhi@h.ep_es.UNIdyn.ratio\endcsname{5.2}
\expandafter\def\csname cv@h.ep_fi.HF3.anykey\endcsname{15.3}
\expandafter\def\csname cvn@h.ep_fi.HF3.anykey\endcsname{153}
\expandafter\def\csname cvd@h.ep_fi.HF3.anykey\endcsname{1{,}000}
\expandafter\def\csname cv@h.ep_fi.HF3.class30\endcsname{21.9}
\expandafter\def\csname cv@h.ep_fi.HF3.def\endcsname{0.10}
\expandafter\def\csname cvn@h.ep_fi.HF3.def\endcsname{1}
\expandafter\def\csname cvd@h.ep_fi.HF3.def\endcsname{1{,}000}
\expandafter\def\csname cv@h.ep_fi.HF3.ka\endcsname{0.82}
\expandafter\def\csname cvd@h.ep_fi.HF3.ka\endcsname{1{,}000}
\expandafter\def\csname cvlo@h.ep_fi.HF3.ka\endcsname{0.70}
\expandafter\def\csname cvhi@h.ep_fi.HF3.ka\endcsname{0.95}
\expandafter\def\csname cv@h.ep_fi.HF3.keys\endcsname{20}
\expandafter\def\csname cv@h.ep_fi.HF3.n\endcsname{1{,}000}
\expandafter\def\csname cv@h.ep_fi.HF3.nominal\endcsname{0.13}
\expandafter\def\csname cv@h.ep_fi.HF3.p\endcsname{<0.0001}
\expandafter\def\csname cv@h.ep_fi.HF3.per10k\endcsname{82}
\expandafter\def\csname cvd@h.ep_fi.HF3.per10k\endcsname{1{,}000}
\expandafter\def\csname cv@h.ep_fi.HF3.persist\endcsname{0.0}
\expandafter\def\csname cvn@h.ep_fi.HF3.persist\endcsname{0}
\expandafter\def\csname cvd@h.ep_fi.HF3.persist\endcsname{153}
\expandafter\def\csname cv@h.ep_fi.HF3.ratio\endcsname{4.9}
\expandafter\def\csname cvlo@h.ep_fi.HF3.ratio\endcsname{4.2}
\expandafter\def\csname cvhi@h.ep_fi.HF3.ratio\endcsname{5.7}
\expandafter\def\csname cv@h.ep_fi.KGWX4.anykey\endcsname{0.30}
\expandafter\def\csname cvn@h.ep_fi.KGWX4.anykey\endcsname{3}
\expandafter\def\csname cvd@h.ep_fi.KGWX4.anykey\endcsname{1{,}000}
\expandafter\def\csname cv@h.ep_fi.KGWX4.class30\endcsname{8.6}
\expandafter\def\csname cv@h.ep_fi.KGWX4.def\endcsname{0.30}
\expandafter\def\csname cvn@h.ep_fi.KGWX4.def\endcsname{3}
\expandafter\def\csname cvd@h.ep_fi.KGWX4.def\endcsname{1{,}000}
\expandafter\def\csname cv@h.ep_fi.KGWX4.ka\endcsname{0.30}
\expandafter\def\csname cvd@h.ep_fi.KGWX4.ka\endcsname{1{,}000}
\expandafter\def\csname cvlo@h.ep_fi.KGWX4.ka\endcsname{0}
\expandafter\def\csname cvhi@h.ep_fi.KGWX4.ka\endcsname{0.70}
\expandafter\def\csname cv@h.ep_fi.KGWX4.keys\endcsname{1}
\expandafter\def\csname cv@h.ep_fi.KGWX4.n\endcsname{1{,}000}
\expandafter\def\csname cv@h.ep_fi.KGWX4.nominal\endcsname{0.0032}
\expandafter\def\csname cv@h.ep_fi.KGWX4.p\endcsname{0.047}
\expandafter\def\csname cv@h.ep_fi.KGWX4.per10k\endcsname{30}
\expandafter\def\csname cvd@h.ep_fi.KGWX4.per10k\endcsname{1{,}000}
\expandafter\def\csname cv@h.ep_fi.KGWX4.persist\endcsname{100.0}
\expandafter\def\csname cvn@h.ep_fi.KGWX4.persist\endcsname{3}
\expandafter\def\csname cvd@h.ep_fi.KGWX4.persist\endcsname{3}
\expandafter\def\csname cv@h.ep_fi.KGWX4.ratio\endcsname{57.3}
\expandafter\def\csname cvlo@h.ep_fi.KGWX4.ratio\endcsname{0}
\expandafter\def\csname cvhi@h.ep_fi.KGWX4.ratio\endcsname{134}
\expandafter\def\csname cv@h.ep_fi.KGWX4nd.anykey\endcsname{0.40}
\expandafter\def\csname cvn@h.ep_fi.KGWX4nd.anykey\endcsname{4}
\expandafter\def\csname cvd@h.ep_fi.KGWX4nd.anykey\endcsname{1{,}000}
\expandafter\def\csname cv@h.ep_fi.KGWX4nd.class30\endcsname{11.3}
\expandafter\def\csname cv@h.ep_fi.KGWX4nd.def\endcsname{0.40}
\expandafter\def\csname cvn@h.ep_fi.KGWX4nd.def\endcsname{4}
\expandafter\def\csname cvd@h.ep_fi.KGWX4nd.def\endcsname{1{,}000}
\expandafter\def\csname cv@h.ep_fi.KGWX4nd.ka\endcsname{0.40}
\expandafter\def\csname cvd@h.ep_fi.KGWX4nd.ka\endcsname{1{,}000}
\expandafter\def\csname cvlo@h.ep_fi.KGWX4nd.ka\endcsname{0.10}
\expandafter\def\csname cvhi@h.ep_fi.KGWX4nd.ka\endcsname{0.80}
\expandafter\def\csname cv@h.ep_fi.KGWX4nd.keys\endcsname{1}
\expandafter\def\csname cv@h.ep_fi.KGWX4nd.n\endcsname{1{,}000}
\expandafter\def\csname cv@h.ep_fi.KGWX4nd.nominal\endcsname{0.0032}
\expandafter\def\csname cv@h.ep_fi.KGWX4nd.p\endcsname{0.015}
\expandafter\def\csname cv@h.ep_fi.KGWX4nd.per10k\endcsname{40}
\expandafter\def\csname cvd@h.ep_fi.KGWX4nd.per10k\endcsname{1{,}000}
\expandafter\def\csname cv@h.ep_fi.KGWX4nd.persist\endcsname{100.0}
\expandafter\def\csname cvn@h.ep_fi.KGWX4nd.persist\endcsname{4}
\expandafter\def\csname cvd@h.ep_fi.KGWX4nd.persist\endcsname{4}
\expandafter\def\csname cv@h.ep_fi.KGWX4nd.ratio\endcsname{77.3}
\expandafter\def\csname cvlo@h.ep_fi.KGWX4nd.ratio\endcsname{19.2}
\expandafter\def\csname cvhi@h.ep_fi.KGWX4nd.ratio\endcsname{156}
\expandafter\def\csname cv@h.ep_fi.MLEXP.anykey\endcsname{0.0}
\expandafter\def\csname cvn@h.ep_fi.MLEXP.anykey\endcsname{0}
\expandafter\def\csname cvd@h.ep_fi.MLEXP.anykey\endcsname{1{,}000}
\expandafter\def\csname cv@h.ep_fi.MLEXP.class30\endcsname{0}
\expandafter\def\csname cv@h.ep_fi.MLEXP.def\endcsname{0.0}
\expandafter\def\csname cvn@h.ep_fi.MLEXP.def\endcsname{0}
\expandafter\def\csname cvd@h.ep_fi.MLEXP.def\endcsname{1{,}000}
\expandafter\def\csname cv@h.ep_fi.MLEXP.ka\endcsname{0}
\expandafter\def\csname cvd@h.ep_fi.MLEXP.ka\endcsname{1{,}000}
\expandafter\def\csname cvlo@h.ep_fi.MLEXP.ka\endcsname{0}
\expandafter\def\csname cvhi@h.ep_fi.MLEXP.ka\endcsname{0}
\expandafter\def\csname cv@h.ep_fi.MLEXP.keys\endcsname{5}
\expandafter\def\csname cv@h.ep_fi.MLEXP.n\endcsname{1{,}000}
\expandafter\def\csname cv@h.ep_fi.MLEXP.nominal\endcsname{0.010}
\expandafter\def\csname cv@h.ep_fi.MLEXP.p\endcsname{1.0}
\expandafter\def\csname cv@h.ep_fi.MLEXP.per10k\endcsname{0}
\expandafter\def\csname cvd@h.ep_fi.MLEXP.per10k\endcsname{1{,}000}
\expandafter\def\csname cv@h.ep_fi.MLEXP.ratio\endcsname{0}
\expandafter\def\csname cvlo@h.ep_fi.MLEXP.ratio\endcsname{0}
\expandafter\def\csname cvhi@h.ep_fi.MLEXP.ratio\endcsname{0}
\expandafter\def\csname cv@h.ep_fi.MLKGW4.anykey\endcsname{1.1}
\expandafter\def\csname cvn@h.ep_fi.MLKGW4.anykey\endcsname{11}
\expandafter\def\csname cvd@h.ep_fi.MLKGW4.anykey\endcsname{1{,}000}
\expandafter\def\csname cv@h.ep_fi.MLKGW4.class30\endcsname{1.8}
\expandafter\def\csname cv@h.ep_fi.MLKGW4.def\endcsname{0.0}
\expandafter\def\csname cvn@h.ep_fi.MLKGW4.def\endcsname{0}
\expandafter\def\csname cvd@h.ep_fi.MLKGW4.def\endcsname{1{,}000}
\expandafter\def\csname cv@h.ep_fi.MLKGW4.ka\endcsname{0.060}
\expandafter\def\csname cvd@h.ep_fi.MLKGW4.ka\endcsname{1{,}000}
\expandafter\def\csname cvlo@h.ep_fi.MLKGW4.ka\endcsname{0.025}
\expandafter\def\csname cvhi@h.ep_fi.MLKGW4.ka\endcsname{0.10}
\expandafter\def\csname cv@h.ep_fi.MLKGW4.keys\endcsname{20}
\expandafter\def\csname cv@h.ep_fi.MLKGW4.n\endcsname{1{,}000}
\expandafter\def\csname cv@h.ep_fi.MLKGW4.nominal\endcsname{0.0032}
\expandafter\def\csname cv@h.ep_fi.MLKGW4.p\endcsname{<0.0001}
\expandafter\def\csname cv@h.ep_fi.MLKGW4.per10k\endcsname{6}
\expandafter\def\csname cvd@h.ep_fi.MLKGW4.per10k\endcsname{1{,}000}
\expandafter\def\csname cv@h.ep_fi.MLKGW4.persist\endcsname{0.0}
\expandafter\def\csname cvn@h.ep_fi.MLKGW4.persist\endcsname{0}
\expandafter\def\csname cvd@h.ep_fi.MLKGW4.persist\endcsname{11}
\expandafter\def\csname cv@h.ep_fi.MLKGW4.ratio\endcsname{19.7}
\expandafter\def\csname cvlo@h.ep_fi.MLKGW4.ratio\endcsname{8.2}
\expandafter\def\csname cvhi@h.ep_fi.MLKGW4.ratio\endcsname{32.8}
\expandafter\def\csname cv@h.ep_fi.MLSYN.anykey\endcsname{0.0}
\expandafter\def\csname cvn@h.ep_fi.MLSYN.anykey\endcsname{0}
\expandafter\def\csname cvd@h.ep_fi.MLSYN.anykey\endcsname{1{,}000}
\expandafter\def\csname cv@h.ep_fi.MLSYN.class30\endcsname{0}
\expandafter\def\csname cv@h.ep_fi.MLSYN.def\endcsname{0.0}
\expandafter\def\csname cvn@h.ep_fi.MLSYN.def\endcsname{0}
\expandafter\def\csname cvd@h.ep_fi.MLSYN.def\endcsname{1{,}000}
\expandafter\def\csname cv@h.ep_fi.MLSYN.ka\endcsname{0}
\expandafter\def\csname cvd@h.ep_fi.MLSYN.ka\endcsname{1{,}000}
\expandafter\def\csname cvlo@h.ep_fi.MLSYN.ka\endcsname{0}
\expandafter\def\csname cvhi@h.ep_fi.MLSYN.ka\endcsname{0}
\expandafter\def\csname cv@h.ep_fi.MLSYN.keys\endcsname{20}
\expandafter\def\csname cv@h.ep_fi.MLSYN.n\endcsname{1{,}000}
\expandafter\def\csname cv@h.ep_fi.MLSYN.p\endcsname{1.0}
\expandafter\def\csname cv@h.ep_fi.MLSYN.per10k\endcsname{0}
\expandafter\def\csname cvd@h.ep_fi.MLSYN.per10k\endcsname{1{,}000}
\expandafter\def\csname cv@h.ep_fi.MLSYN.ratio\endcsname{0}
\expandafter\def\csname cvlo@h.ep_fi.MLSYN.ratio\endcsname{0}
\expandafter\def\csname cvhi@h.ep_fi.MLSYN.ratio\endcsname{0}
\expandafter\def\csname cv@h.ep_fi.MLUNI4.anykey\endcsname{33.8}
\expandafter\def\csname cvn@h.ep_fi.MLUNI4.anykey\endcsname{338}
\expandafter\def\csname cvd@h.ep_fi.MLUNI4.anykey\endcsname{1{,}000}
\expandafter\def\csname cv@h.ep_fi.MLUNI4.class30\endcsname{45.1}
\expandafter\def\csname cv@h.ep_fi.MLUNI4.def\endcsname{0.0}
\expandafter\def\csname cvn@h.ep_fi.MLUNI4.def\endcsname{0}
\expandafter\def\csname cvd@h.ep_fi.MLUNI4.def\endcsname{1{,}000}
\expandafter\def\csname cv@h.ep_fi.MLUNI4.ka\endcsname{2.0}
\expandafter\def\csname cvd@h.ep_fi.MLUNI4.ka\endcsname{1{,}000}
\expandafter\def\csname cvlo@h.ep_fi.MLUNI4.ka\endcsname{1.8}
\expandafter\def\csname cvhi@h.ep_fi.MLUNI4.ka\endcsname{2.2}
\expandafter\def\csname cv@h.ep_fi.MLUNI4.keys\endcsname{20}
\expandafter\def\csname cv@h.ep_fi.MLUNI4.n\endcsname{1{,}000}
\expandafter\def\csname cv@h.ep_fi.MLUNI4.nominal\endcsname{0.0032}
\expandafter\def\csname cv@h.ep_fi.MLUNI4.p\endcsname{<0.0001}
\expandafter\def\csname cv@h.ep_fi.MLUNI4.per10k\endcsname{198}
\expandafter\def\csname cvd@h.ep_fi.MLUNI4.per10k\endcsname{1{,}000}
\expandafter\def\csname cv@h.ep_fi.MLUNI4.persist\endcsname{0.0}
\expandafter\def\csname cvn@h.ep_fi.MLUNI4.persist\endcsname{0}
\expandafter\def\csname cvd@h.ep_fi.MLUNI4.persist\endcsname{338}
\expandafter\def\csname cv@h.ep_fi.MLUNI4.ratio\endcsname{650}
\expandafter\def\csname cvlo@h.ep_fi.MLUNI4.ratio\endcsname{588}
\expandafter\def\csname cvhi@h.ep_fi.MLUNI4.ratio\endcsname{713}
\expandafter\def\csname cv@h.ep_fi.SYNF.anykey\endcsname{1.3}
\expandafter\def\csname cvn@h.ep_fi.SYNF.anykey\endcsname{13}
\expandafter\def\csname cvd@h.ep_fi.SYNF.anykey\endcsname{1{,}000}
\expandafter\def\csname cv@h.ep_fi.SYNF.class30\endcsname{1.9}
\expandafter\def\csname cv@h.ep_fi.SYNF.def\endcsname{0.20}
\expandafter\def\csname cvn@h.ep_fi.SYNF.def\endcsname{2}
\expandafter\def\csname cvd@h.ep_fi.SYNF.def\endcsname{1{,}000}
\expandafter\def\csname cv@h.ep_fi.SYNF.ka\endcsname{0.065}
\expandafter\def\csname cvd@h.ep_fi.SYNF.ka\endcsname{1{,}000}
\expandafter\def\csname cvlo@h.ep_fi.SYNF.ka\endcsname{0.035}
\expandafter\def\csname cvhi@h.ep_fi.SYNF.ka\endcsname{0.11}
\expandafter\def\csname cv@h.ep_fi.SYNF.keys\endcsname{20}
\expandafter\def\csname cv@h.ep_fi.SYNF.n\endcsname{1{,}000}
\expandafter\def\csname cv@h.ep_fi.SYNF.nominal\endcsname{0.10}
\expandafter\def\csname cv@h.ep_fi.SYNF.p\endcsname{0.95}
\expandafter\def\csname cv@h.ep_fi.SYNF.per10k\endcsname{6}
\expandafter\def\csname cvd@h.ep_fi.SYNF.per10k\endcsname{1{,}000}
\expandafter\def\csname cv@h.ep_fi.SYNF.persist\endcsname{0.0}
\expandafter\def\csname cvn@h.ep_fi.SYNF.persist\endcsname{0}
\expandafter\def\csname cvd@h.ep_fi.SYNF.persist\endcsname{13}
\expandafter\def\csname cv@h.ep_fi.SYNF.ratio\endcsname{0.67}
\expandafter\def\csname cvlo@h.ep_fi.SYNF.ratio\endcsname{0.36}
\expandafter\def\csname cvhi@h.ep_fi.SYNF.ratio\endcsname{1.1}
\expandafter\def\csname cv@h.ep_fi.SYNF4.anykey\endcsname{0.0}
\expandafter\def\csname cvn@h.ep_fi.SYNF4.anykey\endcsname{0}
\expandafter\def\csname cvd@h.ep_fi.SYNF4.anykey\endcsname{1{,}000}
\expandafter\def\csname cv@h.ep_fi.SYNF4.class30\endcsname{0}
\expandafter\def\csname cv@h.ep_fi.SYNF4.def\endcsname{0.0}
\expandafter\def\csname cvn@h.ep_fi.SYNF4.def\endcsname{0}
\expandafter\def\csname cvd@h.ep_fi.SYNF4.def\endcsname{1{,}000}
\expandafter\def\csname cv@h.ep_fi.SYNF4.ka\endcsname{0}
\expandafter\def\csname cvd@h.ep_fi.SYNF4.ka\endcsname{1{,}000}
\expandafter\def\csname cvlo@h.ep_fi.SYNF4.ka\endcsname{0}
\expandafter\def\csname cvhi@h.ep_fi.SYNF4.ka\endcsname{0}
\expandafter\def\csname cv@h.ep_fi.SYNF4.keys\endcsname{20}
\expandafter\def\csname cv@h.ep_fi.SYNF4.n\endcsname{1{,}000}
\expandafter\def\csname cv@h.ep_fi.SYNF4.nominal\endcsname{0.010}
\expandafter\def\csname cv@h.ep_fi.SYNF4.p\endcsname{1.0}
\expandafter\def\csname cv@h.ep_fi.SYNF4.per10k\endcsname{0}
\expandafter\def\csname cvd@h.ep_fi.SYNF4.per10k\endcsname{1{,}000}
\expandafter\def\csname cv@h.ep_fi.SYNF4.ratio\endcsname{0}
\expandafter\def\csname cvlo@h.ep_fi.SYNF4.ratio\endcsname{0}
\expandafter\def\csname cvhi@h.ep_fi.SYNF4.ratio\endcsname{0}
\expandafter\def\csname cv@h.ep_fi.TBHF3.anykey\endcsname{2.3}
\expandafter\def\csname cvn@h.ep_fi.TBHF3.anykey\endcsname{23}
\expandafter\def\csname cvd@h.ep_fi.TBHF3.anykey\endcsname{1{,}000}
\expandafter\def\csname cv@h.ep_fi.TBHF3.class30\endcsname{3.4}
\expandafter\def\csname cv@h.ep_fi.TBHF3.def\endcsname{0.10}
\expandafter\def\csname cvn@h.ep_fi.TBHF3.def\endcsname{1}
\expandafter\def\csname cvd@h.ep_fi.TBHF3.def\endcsname{1{,}000}
\expandafter\def\csname cv@h.ep_fi.TBHF3.ka\endcsname{0.12}
\expandafter\def\csname cvd@h.ep_fi.TBHF3.ka\endcsname{1{,}000}
\expandafter\def\csname cvlo@h.ep_fi.TBHF3.ka\endcsname{0.070}
\expandafter\def\csname cvhi@h.ep_fi.TBHF3.ka\endcsname{0.17}
\expandafter\def\csname cv@h.ep_fi.TBHF3.keys\endcsname{20}
\expandafter\def\csname cv@h.ep_fi.TBHF3.n\endcsname{1{,}000}
\expandafter\def\csname cv@h.ep_fi.TBHF3.nominal\endcsname{0.13}
\expandafter\def\csname cv@h.ep_fi.TBHF3.p\endcsname{0.47}
\expandafter\def\csname cv@h.ep_fi.TBHF3.per10k\endcsname{12}
\expandafter\def\csname cvd@h.ep_fi.TBHF3.per10k\endcsname{1{,}000}
\expandafter\def\csname cv@h.ep_fi.TBHF3.persist\endcsname{0.0}
\expandafter\def\csname cvn@h.ep_fi.TBHF3.persist\endcsname{0}
\expandafter\def\csname cvd@h.ep_fi.TBHF3.persist\endcsname{23}
\expandafter\def\csname cv@h.ep_fi.TBHF3.ratio\endcsname{1.0}
\expandafter\def\csname cvlo@h.ep_fi.TBHF3.ratio\endcsname{0.62}
\expandafter\def\csname cvhi@h.ep_fi.TBHF3.ratio\endcsname{1.5}
\expandafter\def\csname cv@h.ep_fi.TBMLEXP.anykey\endcsname{0.0}
\expandafter\def\csname cvn@h.ep_fi.TBMLEXP.anykey\endcsname{0}
\expandafter\def\csname cvd@h.ep_fi.TBMLEXP.anykey\endcsname{1{,}000}
\expandafter\def\csname cv@h.ep_fi.TBMLEXP.class30\endcsname{0}
\expandafter\def\csname cv@h.ep_fi.TBMLEXP.def\endcsname{0.0}
\expandafter\def\csname cvn@h.ep_fi.TBMLEXP.def\endcsname{0}
\expandafter\def\csname cvd@h.ep_fi.TBMLEXP.def\endcsname{1{,}000}
\expandafter\def\csname cv@h.ep_fi.TBMLEXP.ka\endcsname{0}
\expandafter\def\csname cvd@h.ep_fi.TBMLEXP.ka\endcsname{1{,}000}
\expandafter\def\csname cvlo@h.ep_fi.TBMLEXP.ka\endcsname{0}
\expandafter\def\csname cvhi@h.ep_fi.TBMLEXP.ka\endcsname{0}
\expandafter\def\csname cv@h.ep_fi.TBMLEXP.keys\endcsname{5}
\expandafter\def\csname cv@h.ep_fi.TBMLEXP.n\endcsname{1{,}000}
\expandafter\def\csname cv@h.ep_fi.TBMLEXP.nominal\endcsname{0.010}
\expandafter\def\csname cv@h.ep_fi.TBMLEXP.p\endcsname{1.0}
\expandafter\def\csname cv@h.ep_fi.TBMLEXP.per10k\endcsname{0}
\expandafter\def\csname cvd@h.ep_fi.TBMLEXP.per10k\endcsname{1{,}000}
\expandafter\def\csname cv@h.ep_fi.TBMLEXP.ratio\endcsname{0}
\expandafter\def\csname cvlo@h.ep_fi.TBMLEXP.ratio\endcsname{0}
\expandafter\def\csname cvhi@h.ep_fi.TBMLEXP.ratio\endcsname{0}
\expandafter\def\csname cv@h.ep_fi.TBMLKGW4.anykey\endcsname{0.10}
\expandafter\def\csname cvn@h.ep_fi.TBMLKGW4.anykey\endcsname{1}
\expandafter\def\csname cvd@h.ep_fi.TBMLKGW4.anykey\endcsname{1{,}000}
\expandafter\def\csname cv@h.ep_fi.TBMLKGW4.class30\endcsname{0.15}
\expandafter\def\csname cv@h.ep_fi.TBMLKGW4.def\endcsname{0.0}
\expandafter\def\csname cvn@h.ep_fi.TBMLKGW4.def\endcsname{0}
\expandafter\def\csname cvd@h.ep_fi.TBMLKGW4.def\endcsname{1{,}000}
\expandafter\def\csname cv@h.ep_fi.TBMLKGW4.ka\endcsname{0.0050}
\expandafter\def\csname cvd@h.ep_fi.TBMLKGW4.ka\endcsname{1{,}000}
\expandafter\def\csname cvlo@h.ep_fi.TBMLKGW4.ka\endcsname{0}
\expandafter\def\csname cvhi@h.ep_fi.TBMLKGW4.ka\endcsname{0.015}
\expandafter\def\csname cv@h.ep_fi.TBMLKGW4.keys\endcsname{20}
\expandafter\def\csname cv@h.ep_fi.TBMLKGW4.n\endcsname{1{,}000}
\expandafter\def\csname cv@h.ep_fi.TBMLKGW4.nominal\endcsname{0.0032}
\expandafter\def\csname cv@h.ep_fi.TBMLKGW4.p\endcsname{0.36}
\expandafter\def\csname cv@h.ep_fi.TBMLKGW4.per10k\endcsname{0}
\expandafter\def\csname cvd@h.ep_fi.TBMLKGW4.per10k\endcsname{1{,}000}
\expandafter\def\csname cv@h.ep_fi.TBMLKGW4.persist\endcsname{0.0}
\expandafter\def\csname cvn@h.ep_fi.TBMLKGW4.persist\endcsname{0}
\expandafter\def\csname cvd@h.ep_fi.TBMLKGW4.persist\endcsname{1}
\expandafter\def\csname cv@h.ep_fi.TBMLKGW4.ratio\endcsname{2.0}
\expandafter\def\csname cvlo@h.ep_fi.TBMLKGW4.ratio\endcsname{0}
\expandafter\def\csname cvhi@h.ep_fi.TBMLKGW4.ratio\endcsname{5.9}
\expandafter\def\csname cv@h.ep_fi.TBMLUNI4.anykey\endcsname{0.0}
\expandafter\def\csname cvn@h.ep_fi.TBMLUNI4.anykey\endcsname{0}
\expandafter\def\csname cvd@h.ep_fi.TBMLUNI4.anykey\endcsname{1{,}000}
\expandafter\def\csname cv@h.ep_fi.TBMLUNI4.class30\endcsname{0}
\expandafter\def\csname cv@h.ep_fi.TBMLUNI4.def\endcsname{0.0}
\expandafter\def\csname cvn@h.ep_fi.TBMLUNI4.def\endcsname{0}
\expandafter\def\csname cvd@h.ep_fi.TBMLUNI4.def\endcsname{1{,}000}
\expandafter\def\csname cv@h.ep_fi.TBMLUNI4.ka\endcsname{0}
\expandafter\def\csname cvd@h.ep_fi.TBMLUNI4.ka\endcsname{1{,}000}
\expandafter\def\csname cvlo@h.ep_fi.TBMLUNI4.ka\endcsname{0}
\expandafter\def\csname cvhi@h.ep_fi.TBMLUNI4.ka\endcsname{0}
\expandafter\def\csname cv@h.ep_fi.TBMLUNI4.keys\endcsname{20}
\expandafter\def\csname cv@h.ep_fi.TBMLUNI4.n\endcsname{1{,}000}
\expandafter\def\csname cv@h.ep_fi.TBMLUNI4.nominal\endcsname{0.0032}
\expandafter\def\csname cv@h.ep_fi.TBMLUNI4.p\endcsname{1.0}
\expandafter\def\csname cv@h.ep_fi.TBMLUNI4.per10k\endcsname{0}
\expandafter\def\csname cvd@h.ep_fi.TBMLUNI4.per10k\endcsname{1{,}000}
\expandafter\def\csname cv@h.ep_fi.TBMLUNI4.ratio\endcsname{0}
\expandafter\def\csname cvlo@h.ep_fi.TBMLUNI4.ratio\endcsname{0}
\expandafter\def\csname cvhi@h.ep_fi.TBMLUNI4.ratio\endcsname{0}
\expandafter\def\csname cv@h.ep_fi.UNI6.anykey\endcsname{1.2}
\expandafter\def\csname cvn@h.ep_fi.UNI6.anykey\endcsname{12}
\expandafter\def\csname cvd@h.ep_fi.UNI6.anykey\endcsname{1{,}000}
\expandafter\def\csname cv@h.ep_fi.UNI6.class30\endcsname{1.8}
\expandafter\def\csname cv@h.ep_fi.UNI6.def\endcsname{0.0}
\expandafter\def\csname cvn@h.ep_fi.UNI6.def\endcsname{0}
\expandafter\def\csname cvd@h.ep_fi.UNI6.def\endcsname{1{,}000}
\expandafter\def\csname cv@h.ep_fi.UNI6.ka\endcsname{0.060}
\expandafter\def\csname cvd@h.ep_fi.UNI6.ka\endcsname{1{,}000}
\expandafter\def\csname cvlo@h.ep_fi.UNI6.ka\endcsname{0.030}
\expandafter\def\csname cvhi@h.ep_fi.UNI6.ka\endcsname{0.095}
\expandafter\def\csname cv@h.ep_fi.UNI6.keys\endcsname{20}
\expandafter\def\csname cv@h.ep_fi.UNI6.n\endcsname{1{,}000}
\expandafter\def\csname cv@h.ep_fi.UNI6.nominal\endcsname{0.000000099}
\expandafter\def\csname cv@h.ep_fi.UNI6.p\endcsname{<0.0001}
\expandafter\def\csname cv@h.ep_fi.UNI6.per10k\endcsname{6}
\expandafter\def\csname cvd@h.ep_fi.UNI6.per10k\endcsname{1{,}000}
\expandafter\def\csname cv@h.ep_fi.UNI6.persist\endcsname{0.0}
\expandafter\def\csname cvn@h.ep_fi.UNI6.persist\endcsname{0}
\expandafter\def\csname cvd@h.ep_fi.UNI6.persist\endcsname{12}
\expandafter\def\csname cv@h.ep_fi.UNI6.ratio\endcsname{778{,}763}
\expandafter\def\csname cvlo@h.ep_fi.UNI6.ratio\endcsname{388{,}404}
\expandafter\def\csname cvhi@h.ep_fi.UNI6.ratio\endcsname{1{,}237{,}522}
\expandafter\def\csname cv@h.ep_fi.UNIdyn.anykey\endcsname{0.0}
\expandafter\def\csname cvn@h.ep_fi.UNIdyn.anykey\endcsname{0}
\expandafter\def\csname cvd@h.ep_fi.UNIdyn.anykey\endcsname{1{,}000}
\expandafter\def\csname cv@h.ep_fi.UNIdyn.class30\endcsname{0}
\expandafter\def\csname cv@h.ep_fi.UNIdyn.def\endcsname{0.0}
\expandafter\def\csname cvn@h.ep_fi.UNIdyn.def\endcsname{0}
\expandafter\def\csname cvd@h.ep_fi.UNIdyn.def\endcsname{1{,}000}
\expandafter\def\csname cv@h.ep_fi.UNIdyn.ka\endcsname{0}
\expandafter\def\csname cvd@h.ep_fi.UNIdyn.ka\endcsname{1{,}000}
\expandafter\def\csname cvlo@h.ep_fi.UNIdyn.ka\endcsname{0}
\expandafter\def\csname cvhi@h.ep_fi.UNIdyn.ka\endcsname{0}
\expandafter\def\csname cv@h.ep_fi.UNIdyn.keys\endcsname{20}
\expandafter\def\csname cv@h.ep_fi.UNIdyn.n\endcsname{1{,}000}
\expandafter\def\csname cv@h.ep_fi.UNIdyn.nominal\endcsname{0.0032}
\expandafter\def\csname cv@h.ep_fi.UNIdyn.p\endcsname{1.0}
\expandafter\def\csname cv@h.ep_fi.UNIdyn.per10k\endcsname{0}
\expandafter\def\csname cvd@h.ep_fi.UNIdyn.per10k\endcsname{1{,}000}
\expandafter\def\csname cv@h.ep_fi.UNIdyn.ratio\endcsname{0}
\expandafter\def\csname cvlo@h.ep_fi.UNIdyn.ratio\endcsname{0}
\expandafter\def\csname cvhi@h.ep_fi.UNIdyn.ratio\endcsname{0}
\expandafter\def\csname cv@h.ep_fr.HF3.anykey\endcsname{12.0}
\expandafter\def\csname cvn@h.ep_fr.HF3.anykey\endcsname{120}
\expandafter\def\csname cvd@h.ep_fr.HF3.anykey\endcsname{1{,}000}
\expandafter\def\csname cv@h.ep_fr.HF3.class30\endcsname{17.5}
\expandafter\def\csname cv@h.ep_fr.HF3.def\endcsname{0.20}
\expandafter\def\csname cvn@h.ep_fr.HF3.def\endcsname{2}
\expandafter\def\csname cvd@h.ep_fr.HF3.def\endcsname{1{,}000}
\expandafter\def\csname cv@h.ep_fr.HF3.ka\endcsname{0.64}
\expandafter\def\csname cvd@h.ep_fr.HF3.ka\endcsname{1{,}000}
\expandafter\def\csname cvlo@h.ep_fr.HF3.ka\endcsname{0.53}
\expandafter\def\csname cvhi@h.ep_fr.HF3.ka\endcsname{0.76}
\expandafter\def\csname cv@h.ep_fr.HF3.keys\endcsname{20}
\expandafter\def\csname cv@h.ep_fr.HF3.n\endcsname{1{,}000}
\expandafter\def\csname cv@h.ep_fr.HF3.nominal\endcsname{0.13}
\expandafter\def\csname cv@h.ep_fr.HF3.p\endcsname{<0.0001}
\expandafter\def\csname cv@h.ep_fr.HF3.per10k\endcsname{64}
\expandafter\def\csname cvd@h.ep_fr.HF3.per10k\endcsname{1{,}000}
\expandafter\def\csname cv@h.ep_fr.HF3.persist\endcsname{0.0}
\expandafter\def\csname cvn@h.ep_fr.HF3.persist\endcsname{0}
\expandafter\def\csname cvd@h.ep_fr.HF3.persist\endcsname{120}
\expandafter\def\csname cv@h.ep_fr.HF3.ratio\endcsname{3.7}
\expandafter\def\csname cvlo@h.ep_fr.HF3.ratio\endcsname{3.1}
\expandafter\def\csname cvhi@h.ep_fr.HF3.ratio\endcsname{4.4}
\expandafter\def\csname cv@h.ep_fr.KGWX4.anykey\endcsname{0.20}
\expandafter\def\csname cvn@h.ep_fr.KGWX4.anykey\endcsname{2}
\expandafter\def\csname cvd@h.ep_fr.KGWX4.anykey\endcsname{1{,}000}
\expandafter\def\csname cv@h.ep_fr.KGWX4.class30\endcsname{5.8}
\expandafter\def\csname cv@h.ep_fr.KGWX4.def\endcsname{0.20}
\expandafter\def\csname cvn@h.ep_fr.KGWX4.def\endcsname{2}
\expandafter\def\csname cvd@h.ep_fr.KGWX4.def\endcsname{1{,}000}
\expandafter\def\csname cv@h.ep_fr.KGWX4.ka\endcsname{0.20}
\expandafter\def\csname cvd@h.ep_fr.KGWX4.ka\endcsname{1{,}000}
\expandafter\def\csname cvlo@h.ep_fr.KGWX4.ka\endcsname{0}
\expandafter\def\csname cvhi@h.ep_fr.KGWX4.ka\endcsname{0.50}
\expandafter\def\csname cv@h.ep_fr.KGWX4.keys\endcsname{1}
\expandafter\def\csname cv@h.ep_fr.KGWX4.n\endcsname{1{,}000}
\expandafter\def\csname cv@h.ep_fr.KGWX4.nominal\endcsname{0.0032}
\expandafter\def\csname cv@h.ep_fr.KGWX4.p\endcsname{0.13}
\expandafter\def\csname cv@h.ep_fr.KGWX4.per10k\endcsname{20}
\expandafter\def\csname cvd@h.ep_fr.KGWX4.per10k\endcsname{1{,}000}
\expandafter\def\csname cv@h.ep_fr.KGWX4.persist\endcsname{100.0}
\expandafter\def\csname cvn@h.ep_fr.KGWX4.persist\endcsname{2}
\expandafter\def\csname cvd@h.ep_fr.KGWX4.persist\endcsname{2}
\expandafter\def\csname cv@h.ep_fr.KGWX4.ratio\endcsname{36.3}
\expandafter\def\csname cvlo@h.ep_fr.KGWX4.ratio\endcsname{0}
\expandafter\def\csname cvhi@h.ep_fr.KGWX4.ratio\endcsname{91.2}
\expandafter\def\csname cv@h.ep_fr.KGWX4nd.anykey\endcsname{0.40}
\expandafter\def\csname cvn@h.ep_fr.KGWX4nd.anykey\endcsname{4}
\expandafter\def\csname cvd@h.ep_fr.KGWX4nd.anykey\endcsname{1{,}000}
\expandafter\def\csname cv@h.ep_fr.KGWX4nd.class30\endcsname{11.3}
\expandafter\def\csname cv@h.ep_fr.KGWX4nd.def\endcsname{0.40}
\expandafter\def\csname cvn@h.ep_fr.KGWX4nd.def\endcsname{4}
\expandafter\def\csname cvd@h.ep_fr.KGWX4nd.def\endcsname{1{,}000}
\expandafter\def\csname cv@h.ep_fr.KGWX4nd.ka\endcsname{0.40}
\expandafter\def\csname cvd@h.ep_fr.KGWX4nd.ka\endcsname{1{,}000}
\expandafter\def\csname cvlo@h.ep_fr.KGWX4nd.ka\endcsname{0.10}
\expandafter\def\csname cvhi@h.ep_fr.KGWX4nd.ka\endcsname{0.80}
\expandafter\def\csname cv@h.ep_fr.KGWX4nd.keys\endcsname{1}
\expandafter\def\csname cv@h.ep_fr.KGWX4nd.n\endcsname{1{,}000}
\expandafter\def\csname cv@h.ep_fr.KGWX4nd.nominal\endcsname{0.0032}
\expandafter\def\csname cv@h.ep_fr.KGWX4nd.p\endcsname{0.019}
\expandafter\def\csname cv@h.ep_fr.KGWX4nd.per10k\endcsname{40}
\expandafter\def\csname cvd@h.ep_fr.KGWX4nd.per10k\endcsname{1{,}000}
\expandafter\def\csname cv@h.ep_fr.KGWX4nd.persist\endcsname{100.0}
\expandafter\def\csname cvn@h.ep_fr.KGWX4nd.persist\endcsname{4}
\expandafter\def\csname cvd@h.ep_fr.KGWX4nd.persist\endcsname{4}
\expandafter\def\csname cv@h.ep_fr.KGWX4nd.ratio\endcsname{73.1}
\expandafter\def\csname cvlo@h.ep_fr.KGWX4nd.ratio\endcsname{18.1}
\expandafter\def\csname cvhi@h.ep_fr.KGWX4nd.ratio\endcsname{147}
\expandafter\def\csname cv@h.ep_fr.MLEXP.anykey\endcsname{0.30}
\expandafter\def\csname cvn@h.ep_fr.MLEXP.anykey\endcsname{3}
\expandafter\def\csname cvd@h.ep_fr.MLEXP.anykey\endcsname{1{,}000}
\expandafter\def\csname cv@h.ep_fr.MLEXP.class30\endcsname{1.8}
\expandafter\def\csname cv@h.ep_fr.MLEXP.def\endcsname{0.0}
\expandafter\def\csname cvn@h.ep_fr.MLEXP.def\endcsname{0}
\expandafter\def\csname cvd@h.ep_fr.MLEXP.def\endcsname{1{,}000}
\expandafter\def\csname cv@h.ep_fr.MLEXP.ka\endcsname{0.060}
\expandafter\def\csname cvd@h.ep_fr.MLEXP.ka\endcsname{1{,}000}
\expandafter\def\csname cvlo@h.ep_fr.MLEXP.ka\endcsname{0}
\expandafter\def\csname cvhi@h.ep_fr.MLEXP.ka\endcsname{0.14}
\expandafter\def\csname cv@h.ep_fr.MLEXP.keys\endcsname{5}
\expandafter\def\csname cv@h.ep_fr.MLEXP.n\endcsname{1{,}000}
\expandafter\def\csname cv@h.ep_fr.MLEXP.nominal\endcsname{0.010}
\expandafter\def\csname cv@h.ep_fr.MLEXP.p\endcsname{0.050}
\expandafter\def\csname cv@h.ep_fr.MLEXP.per10k\endcsname{6}
\expandafter\def\csname cvd@h.ep_fr.MLEXP.per10k\endcsname{1{,}000}
\expandafter\def\csname cv@h.ep_fr.MLEXP.persist\endcsname{0.0}
\expandafter\def\csname cvn@h.ep_fr.MLEXP.persist\endcsname{0}
\expandafter\def\csname cvd@h.ep_fr.MLEXP.persist\endcsname{3}
\expandafter\def\csname cv@h.ep_fr.MLEXP.ratio\endcsname{6.0}
\expandafter\def\csname cvlo@h.ep_fr.MLEXP.ratio\endcsname{0}
\expandafter\def\csname cvhi@h.ep_fr.MLEXP.ratio\endcsname{14.0}
\expandafter\def\csname cv@h.ep_fr.MLKGW4.anykey\endcsname{1.2}
\expandafter\def\csname cvn@h.ep_fr.MLKGW4.anykey\endcsname{12}
\expandafter\def\csname cvd@h.ep_fr.MLKGW4.anykey\endcsname{1{,}000}
\expandafter\def\csname cv@h.ep_fr.MLKGW4.class30\endcsname{1.8}
\expandafter\def\csname cv@h.ep_fr.MLKGW4.def\endcsname{0.0}
\expandafter\def\csname cvn@h.ep_fr.MLKGW4.def\endcsname{0}
\expandafter\def\csname cvd@h.ep_fr.MLKGW4.def\endcsname{1{,}000}
\expandafter\def\csname cv@h.ep_fr.MLKGW4.ka\endcsname{0.060}
\expandafter\def\csname cvd@h.ep_fr.MLKGW4.ka\endcsname{1{,}000}
\expandafter\def\csname cvlo@h.ep_fr.MLKGW4.ka\endcsname{0.030}
\expandafter\def\csname cvhi@h.ep_fr.MLKGW4.ka\endcsname{0.095}
\expandafter\def\csname cv@h.ep_fr.MLKGW4.keys\endcsname{20}
\expandafter\def\csname cv@h.ep_fr.MLKGW4.n\endcsname{1{,}000}
\expandafter\def\csname cv@h.ep_fr.MLKGW4.nominal\endcsname{0.0032}
\expandafter\def\csname cv@h.ep_fr.MLKGW4.p\endcsname{<0.0001}
\expandafter\def\csname cv@h.ep_fr.MLKGW4.per10k\endcsname{6}
\expandafter\def\csname cvd@h.ep_fr.MLKGW4.per10k\endcsname{1{,}000}
\expandafter\def\csname cv@h.ep_fr.MLKGW4.persist\endcsname{0.0}
\expandafter\def\csname cvn@h.ep_fr.MLKGW4.persist\endcsname{0}
\expandafter\def\csname cvd@h.ep_fr.MLKGW4.persist\endcsname{12}
\expandafter\def\csname cv@h.ep_fr.MLKGW4.ratio\endcsname{20.1}
\expandafter\def\csname cvlo@h.ep_fr.MLKGW4.ratio\endcsname{10.0}
\expandafter\def\csname cvhi@h.ep_fr.MLKGW4.ratio\endcsname{31.9}
\expandafter\def\csname cv@h.ep_fr.MLSYN.anykey\endcsname{0.30}
\expandafter\def\csname cvn@h.ep_fr.MLSYN.anykey\endcsname{3}
\expandafter\def\csname cvd@h.ep_fr.MLSYN.anykey\endcsname{1{,}000}
\expandafter\def\csname cv@h.ep_fr.MLSYN.class30\endcsname{0.45}
\expandafter\def\csname cv@h.ep_fr.MLSYN.def\endcsname{0.0}
\expandafter\def\csname cvn@h.ep_fr.MLSYN.def\endcsname{0}
\expandafter\def\csname cvd@h.ep_fr.MLSYN.def\endcsname{1{,}000}
\expandafter\def\csname cv@h.ep_fr.MLSYN.ka\endcsname{0.015}
\expandafter\def\csname cvd@h.ep_fr.MLSYN.ka\endcsname{1{,}000}
\expandafter\def\csname cvlo@h.ep_fr.MLSYN.ka\endcsname{0}
\expandafter\def\csname cvhi@h.ep_fr.MLSYN.ka\endcsname{0.035}
\expandafter\def\csname cv@h.ep_fr.MLSYN.keys\endcsname{20}
\expandafter\def\csname cv@h.ep_fr.MLSYN.n\endcsname{1{,}000}
\expandafter\def\csname cv@h.ep_fr.MLSYN.p\endcsname{0.72}
\expandafter\def\csname cv@h.ep_fr.MLSYN.per10k\endcsname{2}
\expandafter\def\csname cvd@h.ep_fr.MLSYN.per10k\endcsname{1{,}000}
\expandafter\def\csname cv@h.ep_fr.MLSYN.persist\endcsname{0.0}
\expandafter\def\csname cvn@h.ep_fr.MLSYN.persist\endcsname{0}
\expandafter\def\csname cvd@h.ep_fr.MLSYN.persist\endcsname{3}
\expandafter\def\csname cv@h.ep_fr.MLSYN.ratio\endcsname{0.80}
\expandafter\def\csname cvlo@h.ep_fr.MLSYN.ratio\endcsname{0}
\expandafter\def\csname cvhi@h.ep_fr.MLSYN.ratio\endcsname{1.6}
\expandafter\def\csname cv@h.ep_fr.MLUNI4.anykey\endcsname{62.5}
\expandafter\def\csname cvn@h.ep_fr.MLUNI4.anykey\endcsname{625}
\expandafter\def\csname cvd@h.ep_fr.MLUNI4.anykey\endcsname{1{,}000}
\expandafter\def\csname cv@h.ep_fr.MLUNI4.class30\endcsname{76.8}
\expandafter\def\csname cv@h.ep_fr.MLUNI4.def\endcsname{0.0}
\expandafter\def\csname cvn@h.ep_fr.MLUNI4.def\endcsname{0}
\expandafter\def\csname cvd@h.ep_fr.MLUNI4.def\endcsname{1{,}000}
\expandafter\def\csname cv@h.ep_fr.MLUNI4.ka\endcsname{4.8}
\expandafter\def\csname cvd@h.ep_fr.MLUNI4.ka\endcsname{1{,}000}
\expandafter\def\csname cvlo@h.ep_fr.MLUNI4.ka\endcsname{4.5}
\expandafter\def\csname cvhi@h.ep_fr.MLUNI4.ka\endcsname{5.1}
\expandafter\def\csname cv@h.ep_fr.MLUNI4.keys\endcsname{20}
\expandafter\def\csname cv@h.ep_fr.MLUNI4.n\endcsname{1{,}000}
\expandafter\def\csname cv@h.ep_fr.MLUNI4.nominal\endcsname{0.0032}
\expandafter\def\csname cv@h.ep_fr.MLUNI4.p\endcsname{<0.0001}
\expandafter\def\csname cv@h.ep_fr.MLUNI4.per10k\endcsname{476}
\expandafter\def\csname cvd@h.ep_fr.MLUNI4.per10k\endcsname{1{,}000}
\expandafter\def\csname cv@h.ep_fr.MLUNI4.persist\endcsname{0.0}
\expandafter\def\csname cvn@h.ep_fr.MLUNI4.persist\endcsname{0}
\expandafter\def\csname cvd@h.ep_fr.MLUNI4.persist\endcsname{625}
\expandafter\def\csname cv@h.ep_fr.MLUNI4.ratio\endcsname{1{,}578}
\expandafter\def\csname cvlo@h.ep_fr.MLUNI4.ratio\endcsname{1{,}481}
\expandafter\def\csname cvhi@h.ep_fr.MLUNI4.ratio\endcsname{1{,}677}
\expandafter\def\csname cv@h.ep_fr.SYNF.anykey\endcsname{1.5}
\expandafter\def\csname cvn@h.ep_fr.SYNF.anykey\endcsname{15}
\expandafter\def\csname cvd@h.ep_fr.SYNF.anykey\endcsname{1{,}000}
\expandafter\def\csname cv@h.ep_fr.SYNF.class30\endcsname{2.2}
\expandafter\def\csname cv@h.ep_fr.SYNF.def\endcsname{0.0}
\expandafter\def\csname cvn@h.ep_fr.SYNF.def\endcsname{0}
\expandafter\def\csname cvd@h.ep_fr.SYNF.def\endcsname{1{,}000}
\expandafter\def\csname cv@h.ep_fr.SYNF.ka\endcsname{0.075}
\expandafter\def\csname cvd@h.ep_fr.SYNF.ka\endcsname{1{,}000}
\expandafter\def\csname cvlo@h.ep_fr.SYNF.ka\endcsname{0.040}
\expandafter\def\csname cvhi@h.ep_fr.SYNF.ka\endcsname{0.11}
\expandafter\def\csname cv@h.ep_fr.SYNF.keys\endcsname{20}
\expandafter\def\csname cv@h.ep_fr.SYNF.n\endcsname{1{,}000}
\expandafter\def\csname cv@h.ep_fr.SYNF.nominal\endcsname{0.10}
\expandafter\def\csname cv@h.ep_fr.SYNF.p\endcsname{0.88}
\expandafter\def\csname cv@h.ep_fr.SYNF.per10k\endcsname{8}
\expandafter\def\csname cvd@h.ep_fr.SYNF.per10k\endcsname{1{,}000}
\expandafter\def\csname cv@h.ep_fr.SYNF.persist\endcsname{0.0}
\expandafter\def\csname cvn@h.ep_fr.SYNF.persist\endcsname{0}
\expandafter\def\csname cvd@h.ep_fr.SYNF.persist\endcsname{15}
\expandafter\def\csname cv@h.ep_fr.SYNF.ratio\endcsname{0.78}
\expandafter\def\csname cvlo@h.ep_fr.SYNF.ratio\endcsname{0.41}
\expandafter\def\csname cvhi@h.ep_fr.SYNF.ratio\endcsname{1.2}
\expandafter\def\csname cv@h.ep_fr.SYNF4.anykey\endcsname{0.0}
\expandafter\def\csname cvn@h.ep_fr.SYNF4.anykey\endcsname{0}
\expandafter\def\csname cvd@h.ep_fr.SYNF4.anykey\endcsname{1{,}000}
\expandafter\def\csname cv@h.ep_fr.SYNF4.class30\endcsname{0}
\expandafter\def\csname cv@h.ep_fr.SYNF4.def\endcsname{0.0}
\expandafter\def\csname cvn@h.ep_fr.SYNF4.def\endcsname{0}
\expandafter\def\csname cvd@h.ep_fr.SYNF4.def\endcsname{1{,}000}
\expandafter\def\csname cv@h.ep_fr.SYNF4.ka\endcsname{0}
\expandafter\def\csname cvd@h.ep_fr.SYNF4.ka\endcsname{1{,}000}
\expandafter\def\csname cvlo@h.ep_fr.SYNF4.ka\endcsname{0}
\expandafter\def\csname cvhi@h.ep_fr.SYNF4.ka\endcsname{0}
\expandafter\def\csname cv@h.ep_fr.SYNF4.keys\endcsname{20}
\expandafter\def\csname cv@h.ep_fr.SYNF4.n\endcsname{1{,}000}
\expandafter\def\csname cv@h.ep_fr.SYNF4.nominal\endcsname{0.010}
\expandafter\def\csname cv@h.ep_fr.SYNF4.p\endcsname{1.0}
\expandafter\def\csname cv@h.ep_fr.SYNF4.per10k\endcsname{0}
\expandafter\def\csname cvd@h.ep_fr.SYNF4.per10k\endcsname{1{,}000}
\expandafter\def\csname cv@h.ep_fr.SYNF4.ratio\endcsname{0}
\expandafter\def\csname cvlo@h.ep_fr.SYNF4.ratio\endcsname{0}
\expandafter\def\csname cvhi@h.ep_fr.SYNF4.ratio\endcsname{0}
\expandafter\def\csname cv@h.ep_fr.TBHF3.anykey\endcsname{2.0}
\expandafter\def\csname cvn@h.ep_fr.TBHF3.anykey\endcsname{20}
\expandafter\def\csname cvd@h.ep_fr.TBHF3.anykey\endcsname{1{,}000}
\expandafter\def\csname cv@h.ep_fr.TBHF3.class30\endcsname{3.1}
\expandafter\def\csname cv@h.ep_fr.TBHF3.def\endcsname{0.10}
\expandafter\def\csname cvn@h.ep_fr.TBHF3.def\endcsname{1}
\expandafter\def\csname cvd@h.ep_fr.TBHF3.def\endcsname{1{,}000}
\expandafter\def\csname cv@h.ep_fr.TBHF3.ka\endcsname{0.11}
\expandafter\def\csname cvd@h.ep_fr.TBHF3.ka\endcsname{1{,}000}
\expandafter\def\csname cvlo@h.ep_fr.TBHF3.ka\endcsname{0.065}
\expandafter\def\csname cvhi@h.ep_fr.TBHF3.ka\endcsname{0.15}
\expandafter\def\csname cv@h.ep_fr.TBHF3.keys\endcsname{20}
\expandafter\def\csname cv@h.ep_fr.TBHF3.n\endcsname{1{,}000}
\expandafter\def\csname cv@h.ep_fr.TBHF3.nominal\endcsname{0.13}
\expandafter\def\csname cv@h.ep_fr.TBHF3.p\endcsname{0.56}
\expandafter\def\csname cv@h.ep_fr.TBHF3.per10k\endcsname{10}
\expandafter\def\csname cvd@h.ep_fr.TBHF3.per10k\endcsname{1{,}000}
\expandafter\def\csname cv@h.ep_fr.TBHF3.persist\endcsname{0.0}
\expandafter\def\csname cvn@h.ep_fr.TBHF3.persist\endcsname{0}
\expandafter\def\csname cvd@h.ep_fr.TBHF3.persist\endcsname{20}
\expandafter\def\csname cv@h.ep_fr.TBHF3.ratio\endcsname{0.96}
\expandafter\def\csname cvlo@h.ep_fr.TBHF3.ratio\endcsname{0.59}
\expandafter\def\csname cvhi@h.ep_fr.TBHF3.ratio\endcsname{1.4}
\expandafter\def\csname cv@h.ep_fr.TBMLEXP.anykey\endcsname{0.10}
\expandafter\def\csname cvn@h.ep_fr.TBMLEXP.anykey\endcsname{1}
\expandafter\def\csname cvd@h.ep_fr.TBMLEXP.anykey\endcsname{1{,}000}
\expandafter\def\csname cv@h.ep_fr.TBMLEXP.class30\endcsname{0.60}
\expandafter\def\csname cv@h.ep_fr.TBMLEXP.def\endcsname{0.0}
\expandafter\def\csname cvn@h.ep_fr.TBMLEXP.def\endcsname{0}
\expandafter\def\csname cvd@h.ep_fr.TBMLEXP.def\endcsname{1{,}000}
\expandafter\def\csname cv@h.ep_fr.TBMLEXP.ka\endcsname{0.020}
\expandafter\def\csname cvd@h.ep_fr.TBMLEXP.ka\endcsname{1{,}000}
\expandafter\def\csname cvlo@h.ep_fr.TBMLEXP.ka\endcsname{0}
\expandafter\def\csname cvhi@h.ep_fr.TBMLEXP.ka\endcsname{0.060}
\expandafter\def\csname cv@h.ep_fr.TBMLEXP.keys\endcsname{5}
\expandafter\def\csname cv@h.ep_fr.TBMLEXP.n\endcsname{1{,}000}
\expandafter\def\csname cv@h.ep_fr.TBMLEXP.nominal\endcsname{0.010}
\expandafter\def\csname cv@h.ep_fr.TBMLEXP.p\endcsname{0.37}
\expandafter\def\csname cv@h.ep_fr.TBMLEXP.per10k\endcsname{2}
\expandafter\def\csname cvd@h.ep_fr.TBMLEXP.per10k\endcsname{1{,}000}
\expandafter\def\csname cv@h.ep_fr.TBMLEXP.persist\endcsname{0.0}
\expandafter\def\csname cvn@h.ep_fr.TBMLEXP.persist\endcsname{0}
\expandafter\def\csname cvd@h.ep_fr.TBMLEXP.persist\endcsname{1}
\expandafter\def\csname cv@h.ep_fr.TBMLEXP.ratio\endcsname{2.0}
\expandafter\def\csname cvlo@h.ep_fr.TBMLEXP.ratio\endcsname{0}
\expandafter\def\csname cvhi@h.ep_fr.TBMLEXP.ratio\endcsname{6.0}
\expandafter\def\csname cv@h.ep_fr.TBMLKGW4.anykey\endcsname{0.0}
\expandafter\def\csname cvn@h.ep_fr.TBMLKGW4.anykey\endcsname{0}
\expandafter\def\csname cvd@h.ep_fr.TBMLKGW4.anykey\endcsname{1{,}000}
\expandafter\def\csname cv@h.ep_fr.TBMLKGW4.class30\endcsname{0}
\expandafter\def\csname cv@h.ep_fr.TBMLKGW4.def\endcsname{0.0}
\expandafter\def\csname cvn@h.ep_fr.TBMLKGW4.def\endcsname{0}
\expandafter\def\csname cvd@h.ep_fr.TBMLKGW4.def\endcsname{1{,}000}
\expandafter\def\csname cv@h.ep_fr.TBMLKGW4.ka\endcsname{0}
\expandafter\def\csname cvd@h.ep_fr.TBMLKGW4.ka\endcsname{1{,}000}
\expandafter\def\csname cvlo@h.ep_fr.TBMLKGW4.ka\endcsname{0}
\expandafter\def\csname cvhi@h.ep_fr.TBMLKGW4.ka\endcsname{0}
\expandafter\def\csname cv@h.ep_fr.TBMLKGW4.keys\endcsname{20}
\expandafter\def\csname cv@h.ep_fr.TBMLKGW4.n\endcsname{1{,}000}
\expandafter\def\csname cv@h.ep_fr.TBMLKGW4.nominal\endcsname{0.0032}
\expandafter\def\csname cv@h.ep_fr.TBMLKGW4.p\endcsname{1.0}
\expandafter\def\csname cv@h.ep_fr.TBMLKGW4.per10k\endcsname{0}
\expandafter\def\csname cvd@h.ep_fr.TBMLKGW4.per10k\endcsname{1{,}000}
\expandafter\def\csname cv@h.ep_fr.TBMLKGW4.ratio\endcsname{0}
\expandafter\def\csname cvlo@h.ep_fr.TBMLKGW4.ratio\endcsname{0}
\expandafter\def\csname cvhi@h.ep_fr.TBMLKGW4.ratio\endcsname{0}
\expandafter\def\csname cv@h.ep_fr.TBMLUNI4.anykey\endcsname{0.0}
\expandafter\def\csname cvn@h.ep_fr.TBMLUNI4.anykey\endcsname{0}
\expandafter\def\csname cvd@h.ep_fr.TBMLUNI4.anykey\endcsname{1{,}000}
\expandafter\def\csname cv@h.ep_fr.TBMLUNI4.class30\endcsname{0}
\expandafter\def\csname cv@h.ep_fr.TBMLUNI4.def\endcsname{0.0}
\expandafter\def\csname cvn@h.ep_fr.TBMLUNI4.def\endcsname{0}
\expandafter\def\csname cvd@h.ep_fr.TBMLUNI4.def\endcsname{1{,}000}
\expandafter\def\csname cv@h.ep_fr.TBMLUNI4.ka\endcsname{0}
\expandafter\def\csname cvd@h.ep_fr.TBMLUNI4.ka\endcsname{1{,}000}
\expandafter\def\csname cvlo@h.ep_fr.TBMLUNI4.ka\endcsname{0}
\expandafter\def\csname cvhi@h.ep_fr.TBMLUNI4.ka\endcsname{0}
\expandafter\def\csname cv@h.ep_fr.TBMLUNI4.keys\endcsname{20}
\expandafter\def\csname cv@h.ep_fr.TBMLUNI4.n\endcsname{1{,}000}
\expandafter\def\csname cv@h.ep_fr.TBMLUNI4.nominal\endcsname{0.0032}
\expandafter\def\csname cv@h.ep_fr.TBMLUNI4.p\endcsname{1.0}
\expandafter\def\csname cv@h.ep_fr.TBMLUNI4.per10k\endcsname{0}
\expandafter\def\csname cvd@h.ep_fr.TBMLUNI4.per10k\endcsname{1{,}000}
\expandafter\def\csname cv@h.ep_fr.TBMLUNI4.ratio\endcsname{0}
\expandafter\def\csname cvlo@h.ep_fr.TBMLUNI4.ratio\endcsname{0}
\expandafter\def\csname cvhi@h.ep_fr.TBMLUNI4.ratio\endcsname{0}
\expandafter\def\csname cv@h.ep_fr.UNI6.anykey\endcsname{5.2}
\expandafter\def\csname cvn@h.ep_fr.UNI6.anykey\endcsname{52}
\expandafter\def\csname cvd@h.ep_fr.UNI6.anykey\endcsname{1{,}000}
\expandafter\def\csname cv@h.ep_fr.UNI6.class30\endcsname{8.3}
\expandafter\def\csname cv@h.ep_fr.UNI6.def\endcsname{0.0}
\expandafter\def\csname cvn@h.ep_fr.UNI6.def\endcsname{0}
\expandafter\def\csname cvd@h.ep_fr.UNI6.def\endcsname{1{,}000}
\expandafter\def\csname cv@h.ep_fr.UNI6.ka\endcsname{0.29}
\expandafter\def\csname cvd@h.ep_fr.UNI6.ka\endcsname{1{,}000}
\expandafter\def\csname cvlo@h.ep_fr.UNI6.ka\endcsname{0.21}
\expandafter\def\csname cvhi@h.ep_fr.UNI6.ka\endcsname{0.38}
\expandafter\def\csname cv@h.ep_fr.UNI6.keys\endcsname{20}
\expandafter\def\csname cv@h.ep_fr.UNI6.n\endcsname{1{,}000}
\expandafter\def\csname cv@h.ep_fr.UNI6.nominal\endcsname{0.000000099}
\expandafter\def\csname cv@h.ep_fr.UNI6.p\endcsname{<0.0001}
\expandafter\def\csname cv@h.ep_fr.UNI6.per10k\endcsname{29}
\expandafter\def\csname cvd@h.ep_fr.UNI6.per10k\endcsname{1{,}000}
\expandafter\def\csname cv@h.ep_fr.UNI6.persist\endcsname{0.0}
\expandafter\def\csname cvn@h.ep_fr.UNI6.persist\endcsname{0}
\expandafter\def\csname cvd@h.ep_fr.UNI6.persist\endcsname{52}
\expandafter\def\csname cv@h.ep_fr.UNI6.ratio\endcsname{4{,}126{,}566}
\expandafter\def\csname cvlo@h.ep_fr.UNI6.ratio\endcsname{3{,}036{,}137}
\expandafter\def\csname cvhi@h.ep_fr.UNI6.ratio\endcsname{5{,}295{,}681}
\expandafter\def\csname cv@h.ep_fr.UNIdyn.anykey\endcsname{0.10}
\expandafter\def\csname cvn@h.ep_fr.UNIdyn.anykey\endcsname{1}
\expandafter\def\csname cvd@h.ep_fr.UNIdyn.anykey\endcsname{1{,}000}
\expandafter\def\csname cv@h.ep_fr.UNIdyn.class30\endcsname{0.15}
\expandafter\def\csname cv@h.ep_fr.UNIdyn.def\endcsname{0.0}
\expandafter\def\csname cvn@h.ep_fr.UNIdyn.def\endcsname{0}
\expandafter\def\csname cvd@h.ep_fr.UNIdyn.def\endcsname{1{,}000}
\expandafter\def\csname cv@h.ep_fr.UNIdyn.ka\endcsname{0.0050}
\expandafter\def\csname cvd@h.ep_fr.UNIdyn.ka\endcsname{1{,}000}
\expandafter\def\csname cvlo@h.ep_fr.UNIdyn.ka\endcsname{0}
\expandafter\def\csname cvhi@h.ep_fr.UNIdyn.ka\endcsname{0.015}
\expandafter\def\csname cv@h.ep_fr.UNIdyn.keys\endcsname{20}
\expandafter\def\csname cv@h.ep_fr.UNIdyn.n\endcsname{1{,}000}
\expandafter\def\csname cv@h.ep_fr.UNIdyn.nominal\endcsname{0.0032}
\expandafter\def\csname cv@h.ep_fr.UNIdyn.p\endcsname{0.36}
\expandafter\def\csname cv@h.ep_fr.UNIdyn.per10k\endcsname{0}
\expandafter\def\csname cvd@h.ep_fr.UNIdyn.per10k\endcsname{1{,}000}
\expandafter\def\csname cv@h.ep_fr.UNIdyn.persist\endcsname{0.0}
\expandafter\def\csname cvn@h.ep_fr.UNIdyn.persist\endcsname{0}
\expandafter\def\csname cvd@h.ep_fr.UNIdyn.persist\endcsname{1}
\expandafter\def\csname cv@h.ep_fr.UNIdyn.ratio\endcsname{1.7}
\expandafter\def\csname cvlo@h.ep_fr.UNIdyn.ratio\endcsname{0}
\expandafter\def\csname cvhi@h.ep_fr.UNIdyn.ratio\endcsname{5.2}
\expandafter\def\csname cv@h.ep_it.HF3.anykey\endcsname{11.1}
\expandafter\def\csname cvn@h.ep_it.HF3.anykey\endcsname{111}
\expandafter\def\csname cvd@h.ep_it.HF3.anykey\endcsname{1{,}000}
\expandafter\def\csname cv@h.ep_it.HF3.class30\endcsname{16.6}
\expandafter\def\csname cv@h.ep_it.HF3.def\endcsname{0.50}
\expandafter\def\csname cvn@h.ep_it.HF3.def\endcsname{5}
\expandafter\def\csname cvd@h.ep_it.HF3.def\endcsname{1{,}000}
\expandafter\def\csname cv@h.ep_it.HF3.ka\endcsname{0.61}
\expandafter\def\csname cvd@h.ep_it.HF3.ka\endcsname{1{,}000}
\expandafter\def\csname cvlo@h.ep_it.HF3.ka\endcsname{0.50}
\expandafter\def\csname cvhi@h.ep_it.HF3.ka\endcsname{0.72}
\expandafter\def\csname cv@h.ep_it.HF3.keys\endcsname{20}
\expandafter\def\csname cv@h.ep_it.HF3.n\endcsname{1{,}000}
\expandafter\def\csname cv@h.ep_it.HF3.nominal\endcsname{0.13}
\expandafter\def\csname cv@h.ep_it.HF3.p\endcsname{<0.0001}
\expandafter\def\csname cv@h.ep_it.HF3.per10k\endcsname{60}
\expandafter\def\csname cvd@h.ep_it.HF3.per10k\endcsname{1{,}000}
\expandafter\def\csname cv@h.ep_it.HF3.persist\endcsname{0.0}
\expandafter\def\csname cvn@h.ep_it.HF3.persist\endcsname{0}
\expandafter\def\csname cvd@h.ep_it.HF3.persist\endcsname{111}
\expandafter\def\csname cv@h.ep_it.HF3.ratio\endcsname{3.6}
\expandafter\def\csname cvlo@h.ep_it.HF3.ratio\endcsname{2.9}
\expandafter\def\csname cvhi@h.ep_it.HF3.ratio\endcsname{4.2}
\expandafter\def\csname cv@h.ep_it.KGWX4.anykey\endcsname{0.0}
\expandafter\def\csname cvn@h.ep_it.KGWX4.anykey\endcsname{0}
\expandafter\def\csname cvd@h.ep_it.KGWX4.anykey\endcsname{1{,}000}
\expandafter\def\csname cv@h.ep_it.KGWX4.class30\endcsname{0}
\expandafter\def\csname cv@h.ep_it.KGWX4.def\endcsname{0.0}
\expandafter\def\csname cvn@h.ep_it.KGWX4.def\endcsname{0}
\expandafter\def\csname cvd@h.ep_it.KGWX4.def\endcsname{1{,}000}
\expandafter\def\csname cv@h.ep_it.KGWX4.ka\endcsname{0}
\expandafter\def\csname cvd@h.ep_it.KGWX4.ka\endcsname{1{,}000}
\expandafter\def\csname cvlo@h.ep_it.KGWX4.ka\endcsname{0}
\expandafter\def\csname cvhi@h.ep_it.KGWX4.ka\endcsname{0}
\expandafter\def\csname cv@h.ep_it.KGWX4.keys\endcsname{1}
\expandafter\def\csname cv@h.ep_it.KGWX4.n\endcsname{1{,}000}
\expandafter\def\csname cv@h.ep_it.KGWX4.nominal\endcsname{0.0032}
\expandafter\def\csname cv@h.ep_it.KGWX4.p\endcsname{1.0}
\expandafter\def\csname cv@h.ep_it.KGWX4.per10k\endcsname{0}
\expandafter\def\csname cvd@h.ep_it.KGWX4.per10k\endcsname{1{,}000}
\expandafter\def\csname cv@h.ep_it.KGWX4.ratio\endcsname{0}
\expandafter\def\csname cvlo@h.ep_it.KGWX4.ratio\endcsname{0}
\expandafter\def\csname cvhi@h.ep_it.KGWX4.ratio\endcsname{0}
\expandafter\def\csname cv@h.ep_it.KGWX4nd.anykey\endcsname{0.0}
\expandafter\def\csname cvn@h.ep_it.KGWX4nd.anykey\endcsname{0}
\expandafter\def\csname cvd@h.ep_it.KGWX4nd.anykey\endcsname{1{,}000}
\expandafter\def\csname cv@h.ep_it.KGWX4nd.class30\endcsname{0}
\expandafter\def\csname cv@h.ep_it.KGWX4nd.def\endcsname{0.0}
\expandafter\def\csname cvn@h.ep_it.KGWX4nd.def\endcsname{0}
\expandafter\def\csname cvd@h.ep_it.KGWX4nd.def\endcsname{1{,}000}
\expandafter\def\csname cv@h.ep_it.KGWX4nd.ka\endcsname{0}
\expandafter\def\csname cvd@h.ep_it.KGWX4nd.ka\endcsname{1{,}000}
\expandafter\def\csname cvlo@h.ep_it.KGWX4nd.ka\endcsname{0}
\expandafter\def\csname cvhi@h.ep_it.KGWX4nd.ka\endcsname{0}
\expandafter\def\csname cv@h.ep_it.KGWX4nd.keys\endcsname{1}
\expandafter\def\csname cv@h.ep_it.KGWX4nd.n\endcsname{1{,}000}
\expandafter\def\csname cv@h.ep_it.KGWX4nd.nominal\endcsname{0.0032}
\expandafter\def\csname cv@h.ep_it.KGWX4nd.p\endcsname{1.0}
\expandafter\def\csname cv@h.ep_it.KGWX4nd.per10k\endcsname{0}
\expandafter\def\csname cvd@h.ep_it.KGWX4nd.per10k\endcsname{1{,}000}
\expandafter\def\csname cv@h.ep_it.KGWX4nd.ratio\endcsname{0}
\expandafter\def\csname cvlo@h.ep_it.KGWX4nd.ratio\endcsname{0}
\expandafter\def\csname cvhi@h.ep_it.KGWX4nd.ratio\endcsname{0}
\expandafter\def\csname cv@h.ep_it.MLEXP.anykey\endcsname{0.0}
\expandafter\def\csname cvn@h.ep_it.MLEXP.anykey\endcsname{0}
\expandafter\def\csname cvd@h.ep_it.MLEXP.anykey\endcsname{1{,}000}
\expandafter\def\csname cv@h.ep_it.MLEXP.class30\endcsname{0}
\expandafter\def\csname cv@h.ep_it.MLEXP.def\endcsname{0.0}
\expandafter\def\csname cvn@h.ep_it.MLEXP.def\endcsname{0}
\expandafter\def\csname cvd@h.ep_it.MLEXP.def\endcsname{1{,}000}
\expandafter\def\csname cv@h.ep_it.MLEXP.ka\endcsname{0}
\expandafter\def\csname cvd@h.ep_it.MLEXP.ka\endcsname{1{,}000}
\expandafter\def\csname cvlo@h.ep_it.MLEXP.ka\endcsname{0}
\expandafter\def\csname cvhi@h.ep_it.MLEXP.ka\endcsname{0}
\expandafter\def\csname cv@h.ep_it.MLEXP.keys\endcsname{5}
\expandafter\def\csname cv@h.ep_it.MLEXP.n\endcsname{1{,}000}
\expandafter\def\csname cv@h.ep_it.MLEXP.nominal\endcsname{0.010}
\expandafter\def\csname cv@h.ep_it.MLEXP.p\endcsname{1.0}
\expandafter\def\csname cv@h.ep_it.MLEXP.per10k\endcsname{0}
\expandafter\def\csname cvd@h.ep_it.MLEXP.per10k\endcsname{1{,}000}
\expandafter\def\csname cv@h.ep_it.MLEXP.ratio\endcsname{0}
\expandafter\def\csname cvlo@h.ep_it.MLEXP.ratio\endcsname{0}
\expandafter\def\csname cvhi@h.ep_it.MLEXP.ratio\endcsname{0}
\expandafter\def\csname cv@h.ep_it.MLKGW4.anykey\endcsname{0.30}
\expandafter\def\csname cvn@h.ep_it.MLKGW4.anykey\endcsname{3}
\expandafter\def\csname cvd@h.ep_it.MLKGW4.anykey\endcsname{1{,}000}
\expandafter\def\csname cv@h.ep_it.MLKGW4.class30\endcsname{0.45}
\expandafter\def\csname cv@h.ep_it.MLKGW4.def\endcsname{0.0}
\expandafter\def\csname cvn@h.ep_it.MLKGW4.def\endcsname{0}
\expandafter\def\csname cvd@h.ep_it.MLKGW4.def\endcsname{1{,}000}
\expandafter\def\csname cv@h.ep_it.MLKGW4.ka\endcsname{0.015}
\expandafter\def\csname cvd@h.ep_it.MLKGW4.ka\endcsname{1{,}000}
\expandafter\def\csname cvlo@h.ep_it.MLKGW4.ka\endcsname{0}
\expandafter\def\csname cvhi@h.ep_it.MLKGW4.ka\endcsname{0.035}
\expandafter\def\csname cv@h.ep_it.MLKGW4.keys\endcsname{20}
\expandafter\def\csname cv@h.ep_it.MLKGW4.n\endcsname{1{,}000}
\expandafter\def\csname cv@h.ep_it.MLKGW4.nominal\endcsname{0.0032}
\expandafter\def\csname cv@h.ep_it.MLKGW4.p\endcsname{0.048}
\expandafter\def\csname cv@h.ep_it.MLKGW4.per10k\endcsname{2}
\expandafter\def\csname cvd@h.ep_it.MLKGW4.per10k\endcsname{1{,}000}
\expandafter\def\csname cv@h.ep_it.MLKGW4.persist\endcsname{0.0}
\expandafter\def\csname cvn@h.ep_it.MLKGW4.persist\endcsname{0}
\expandafter\def\csname cvd@h.ep_it.MLKGW4.persist\endcsname{3}
\expandafter\def\csname cv@h.ep_it.MLKGW4.ratio\endcsname{5.0}
\expandafter\def\csname cvlo@h.ep_it.MLKGW4.ratio\endcsname{0}
\expandafter\def\csname cvhi@h.ep_it.MLKGW4.ratio\endcsname{11.5}
\expandafter\def\csname cv@h.ep_it.MLSYN.anykey\endcsname{0.10}
\expandafter\def\csname cvn@h.ep_it.MLSYN.anykey\endcsname{1}
\expandafter\def\csname cvd@h.ep_it.MLSYN.anykey\endcsname{1{,}000}
\expandafter\def\csname cv@h.ep_it.MLSYN.class30\endcsname{0.15}
\expandafter\def\csname cv@h.ep_it.MLSYN.def\endcsname{0.0}
\expandafter\def\csname cvn@h.ep_it.MLSYN.def\endcsname{0}
\expandafter\def\csname cvd@h.ep_it.MLSYN.def\endcsname{1{,}000}
\expandafter\def\csname cv@h.ep_it.MLSYN.ka\endcsname{0.0050}
\expandafter\def\csname cvd@h.ep_it.MLSYN.ka\endcsname{1{,}000}
\expandafter\def\csname cvlo@h.ep_it.MLSYN.ka\endcsname{0}
\expandafter\def\csname cvhi@h.ep_it.MLSYN.ka\endcsname{0.015}
\expandafter\def\csname cv@h.ep_it.MLSYN.keys\endcsname{20}
\expandafter\def\csname cv@h.ep_it.MLSYN.n\endcsname{1{,}000}
\expandafter\def\csname cv@h.ep_it.MLSYN.p\endcsname{0.95}
\expandafter\def\csname cv@h.ep_it.MLSYN.per10k\endcsname{0}
\expandafter\def\csname cvd@h.ep_it.MLSYN.per10k\endcsname{1{,}000}
\expandafter\def\csname cv@h.ep_it.MLSYN.persist\endcsname{0.0}
\expandafter\def\csname cvn@h.ep_it.MLSYN.persist\endcsname{0}
\expandafter\def\csname cvd@h.ep_it.MLSYN.persist\endcsname{1}
\expandafter\def\csname cv@h.ep_it.MLSYN.ratio\endcsname{0.33}
\expandafter\def\csname cvlo@h.ep_it.MLSYN.ratio\endcsname{0}
\expandafter\def\csname cvhi@h.ep_it.MLSYN.ratio\endcsname{1.2}
\expandafter\def\csname cv@h.ep_it.MLUNI4.anykey\endcsname{11.4}
\expandafter\def\csname cvn@h.ep_it.MLUNI4.anykey\endcsname{114}
\expandafter\def\csname cvd@h.ep_it.MLUNI4.anykey\endcsname{1{,}000}
\expandafter\def\csname cv@h.ep_it.MLUNI4.class30\endcsname{17.0}
\expandafter\def\csname cv@h.ep_it.MLUNI4.def\endcsname{0.0}
\expandafter\def\csname cvn@h.ep_it.MLUNI4.def\endcsname{0}
\expandafter\def\csname cvd@h.ep_it.MLUNI4.def\endcsname{1{,}000}
\expandafter\def\csname cv@h.ep_it.MLUNI4.ka\endcsname{0.62}
\expandafter\def\csname cvd@h.ep_it.MLUNI4.ka\endcsname{1{,}000}
\expandafter\def\csname cvlo@h.ep_it.MLUNI4.ka\endcsname{0.51}
\expandafter\def\csname cvhi@h.ep_it.MLUNI4.ka\endcsname{0.74}
\expandafter\def\csname cv@h.ep_it.MLUNI4.keys\endcsname{20}
\expandafter\def\csname cv@h.ep_it.MLUNI4.n\endcsname{1{,}000}
\expandafter\def\csname cv@h.ep_it.MLUNI4.nominal\endcsname{0.0032}
\expandafter\def\csname cv@h.ep_it.MLUNI4.p\endcsname{<0.0001}
\expandafter\def\csname cv@h.ep_it.MLUNI4.per10k\endcsname{62}
\expandafter\def\csname cvd@h.ep_it.MLUNI4.per10k\endcsname{1{,}000}
\expandafter\def\csname cv@h.ep_it.MLUNI4.persist\endcsname{0.0}
\expandafter\def\csname cvn@h.ep_it.MLUNI4.persist\endcsname{0}
\expandafter\def\csname cvd@h.ep_it.MLUNI4.persist\endcsname{114}
\expandafter\def\csname cv@h.ep_it.MLUNI4.ratio\endcsname{206}
\expandafter\def\csname cvlo@h.ep_it.MLUNI4.ratio\endcsname{169}
\expandafter\def\csname cvhi@h.ep_it.MLUNI4.ratio\endcsname{245}
\expandafter\def\csname cv@h.ep_it.SYNF.anykey\endcsname{1.6}
\expandafter\def\csname cvn@h.ep_it.SYNF.anykey\endcsname{16}
\expandafter\def\csname cvd@h.ep_it.SYNF.anykey\endcsname{1{,}000}
\expandafter\def\csname cv@h.ep_it.SYNF.class30\endcsname{2.4}
\expandafter\def\csname cv@h.ep_it.SYNF.def\endcsname{0.0}
\expandafter\def\csname cvn@h.ep_it.SYNF.def\endcsname{0}
\expandafter\def\csname cvd@h.ep_it.SYNF.def\endcsname{1{,}000}
\expandafter\def\csname cv@h.ep_it.SYNF.ka\endcsname{0.080}
\expandafter\def\csname cvd@h.ep_it.SYNF.ka\endcsname{1{,}000}
\expandafter\def\csname cvlo@h.ep_it.SYNF.ka\endcsname{0.045}
\expandafter\def\csname cvhi@h.ep_it.SYNF.ka\endcsname{0.12}
\expandafter\def\csname cv@h.ep_it.SYNF.keys\endcsname{20}
\expandafter\def\csname cv@h.ep_it.SYNF.n\endcsname{1{,}000}
\expandafter\def\csname cv@h.ep_it.SYNF.nominal\endcsname{0.10}
\expandafter\def\csname cv@h.ep_it.SYNF.p\endcsname{0.82}
\expandafter\def\csname cv@h.ep_it.SYNF.per10k\endcsname{8}
\expandafter\def\csname cvd@h.ep_it.SYNF.per10k\endcsname{1{,}000}
\expandafter\def\csname cv@h.ep_it.SYNF.persist\endcsname{0.0}
\expandafter\def\csname cvn@h.ep_it.SYNF.persist\endcsname{0}
\expandafter\def\csname cvd@h.ep_it.SYNF.persist\endcsname{16}
\expandafter\def\csname cv@h.ep_it.SYNF.ratio\endcsname{0.83}
\expandafter\def\csname cvlo@h.ep_it.SYNF.ratio\endcsname{0.46}
\expandafter\def\csname cvhi@h.ep_it.SYNF.ratio\endcsname{1.2}
\expandafter\def\csname cv@h.ep_it.SYNF4.anykey\endcsname{0.20}
\expandafter\def\csname cvn@h.ep_it.SYNF4.anykey\endcsname{2}
\expandafter\def\csname cvd@h.ep_it.SYNF4.anykey\endcsname{1{,}000}
\expandafter\def\csname cv@h.ep_it.SYNF4.class30\endcsname{0.30}
\expandafter\def\csname cv@h.ep_it.SYNF4.def\endcsname{0.0}
\expandafter\def\csname cvn@h.ep_it.SYNF4.def\endcsname{0}
\expandafter\def\csname cvd@h.ep_it.SYNF4.def\endcsname{1{,}000}
\expandafter\def\csname cv@h.ep_it.SYNF4.ka\endcsname{0.010}
\expandafter\def\csname cvd@h.ep_it.SYNF4.ka\endcsname{1{,}000}
\expandafter\def\csname cvlo@h.ep_it.SYNF4.ka\endcsname{0}
\expandafter\def\csname cvhi@h.ep_it.SYNF4.ka\endcsname{0.025}
\expandafter\def\csname cv@h.ep_it.SYNF4.keys\endcsname{20}
\expandafter\def\csname cv@h.ep_it.SYNF4.n\endcsname{1{,}000}
\expandafter\def\csname cv@h.ep_it.SYNF4.nominal\endcsname{0.010}
\expandafter\def\csname cv@h.ep_it.SYNF4.p\endcsname{0.41}
\expandafter\def\csname cv@h.ep_it.SYNF4.per10k\endcsname{1}
\expandafter\def\csname cvd@h.ep_it.SYNF4.per10k\endcsname{1{,}000}
\expandafter\def\csname cv@h.ep_it.SYNF4.persist\endcsname{0.0}
\expandafter\def\csname cvn@h.ep_it.SYNF4.persist\endcsname{0}
\expandafter\def\csname cvd@h.ep_it.SYNF4.persist\endcsname{2}
\expandafter\def\csname cv@h.ep_it.SYNF4.ratio\endcsname{1.0}
\expandafter\def\csname cvlo@h.ep_it.SYNF4.ratio\endcsname{0}
\expandafter\def\csname cvhi@h.ep_it.SYNF4.ratio\endcsname{2.6}
\expandafter\def\csname cv@h.ep_it.TBHF3.anykey\endcsname{2.4}
\expandafter\def\csname cvn@h.ep_it.TBHF3.anykey\endcsname{24}
\expandafter\def\csname cvd@h.ep_it.TBHF3.anykey\endcsname{1{,}000}
\expandafter\def\csname cv@h.ep_it.TBHF3.class30\endcsname{3.7}
\expandafter\def\csname cv@h.ep_it.TBHF3.def\endcsname{0.10}
\expandafter\def\csname cvn@h.ep_it.TBHF3.def\endcsname{1}
\expandafter\def\csname cvd@h.ep_it.TBHF3.def\endcsname{1{,}000}
\expandafter\def\csname cv@h.ep_it.TBHF3.ka\endcsname{0.12}
\expandafter\def\csname cvd@h.ep_it.TBHF3.ka\endcsname{1{,}000}
\expandafter\def\csname cvlo@h.ep_it.TBHF3.ka\endcsname{0.075}
\expandafter\def\csname cvhi@h.ep_it.TBHF3.ka\endcsname{0.18}
\expandafter\def\csname cv@h.ep_it.TBHF3.keys\endcsname{20}
\expandafter\def\csname cv@h.ep_it.TBHF3.n\endcsname{1{,}000}
\expandafter\def\csname cv@h.ep_it.TBHF3.nominal\endcsname{0.13}
\expandafter\def\csname cv@h.ep_it.TBHF3.p\endcsname{0.32}
\expandafter\def\csname cv@h.ep_it.TBHF3.per10k\endcsname{12}
\expandafter\def\csname cvd@h.ep_it.TBHF3.per10k\endcsname{1{,}000}
\expandafter\def\csname cv@h.ep_it.TBHF3.persist\endcsname{0.0}
\expandafter\def\csname cvn@h.ep_it.TBHF3.persist\endcsname{0}
\expandafter\def\csname cvd@h.ep_it.TBHF3.persist\endcsname{24}
\expandafter\def\csname cv@h.ep_it.TBHF3.ratio\endcsname{1.1}
\expandafter\def\csname cvlo@h.ep_it.TBHF3.ratio\endcsname{0.67}
\expandafter\def\csname cvhi@h.ep_it.TBHF3.ratio\endcsname{1.6}
\expandafter\def\csname cv@h.ep_it.TBMLEXP.anykey\endcsname{0.0}
\expandafter\def\csname cvn@h.ep_it.TBMLEXP.anykey\endcsname{0}
\expandafter\def\csname cvd@h.ep_it.TBMLEXP.anykey\endcsname{1{,}000}
\expandafter\def\csname cv@h.ep_it.TBMLEXP.class30\endcsname{0}
\expandafter\def\csname cv@h.ep_it.TBMLEXP.def\endcsname{0.0}
\expandafter\def\csname cvn@h.ep_it.TBMLEXP.def\endcsname{0}
\expandafter\def\csname cvd@h.ep_it.TBMLEXP.def\endcsname{1{,}000}
\expandafter\def\csname cv@h.ep_it.TBMLEXP.ka\endcsname{0}
\expandafter\def\csname cvd@h.ep_it.TBMLEXP.ka\endcsname{1{,}000}
\expandafter\def\csname cvlo@h.ep_it.TBMLEXP.ka\endcsname{0}
\expandafter\def\csname cvhi@h.ep_it.TBMLEXP.ka\endcsname{0}
\expandafter\def\csname cv@h.ep_it.TBMLEXP.keys\endcsname{5}
\expandafter\def\csname cv@h.ep_it.TBMLEXP.n\endcsname{1{,}000}
\expandafter\def\csname cv@h.ep_it.TBMLEXP.nominal\endcsname{0.010}
\expandafter\def\csname cv@h.ep_it.TBMLEXP.p\endcsname{1.0}
\expandafter\def\csname cv@h.ep_it.TBMLEXP.per10k\endcsname{0}
\expandafter\def\csname cvd@h.ep_it.TBMLEXP.per10k\endcsname{1{,}000}
\expandafter\def\csname cv@h.ep_it.TBMLEXP.ratio\endcsname{0}
\expandafter\def\csname cvlo@h.ep_it.TBMLEXP.ratio\endcsname{0}
\expandafter\def\csname cvhi@h.ep_it.TBMLEXP.ratio\endcsname{0}
\expandafter\def\csname cv@h.ep_it.TBMLKGW4.anykey\endcsname{0.0}
\expandafter\def\csname cvn@h.ep_it.TBMLKGW4.anykey\endcsname{0}
\expandafter\def\csname cvd@h.ep_it.TBMLKGW4.anykey\endcsname{1{,}000}
\expandafter\def\csname cv@h.ep_it.TBMLKGW4.class30\endcsname{0}
\expandafter\def\csname cv@h.ep_it.TBMLKGW4.def\endcsname{0.0}
\expandafter\def\csname cvn@h.ep_it.TBMLKGW4.def\endcsname{0}
\expandafter\def\csname cvd@h.ep_it.TBMLKGW4.def\endcsname{1{,}000}
\expandafter\def\csname cv@h.ep_it.TBMLKGW4.ka\endcsname{0}
\expandafter\def\csname cvd@h.ep_it.TBMLKGW4.ka\endcsname{1{,}000}
\expandafter\def\csname cvlo@h.ep_it.TBMLKGW4.ka\endcsname{0}
\expandafter\def\csname cvhi@h.ep_it.TBMLKGW4.ka\endcsname{0}
\expandafter\def\csname cv@h.ep_it.TBMLKGW4.keys\endcsname{20}
\expandafter\def\csname cv@h.ep_it.TBMLKGW4.n\endcsname{1{,}000}
\expandafter\def\csname cv@h.ep_it.TBMLKGW4.nominal\endcsname{0.0032}
\expandafter\def\csname cv@h.ep_it.TBMLKGW4.p\endcsname{1.0}
\expandafter\def\csname cv@h.ep_it.TBMLKGW4.per10k\endcsname{0}
\expandafter\def\csname cvd@h.ep_it.TBMLKGW4.per10k\endcsname{1{,}000}
\expandafter\def\csname cv@h.ep_it.TBMLKGW4.ratio\endcsname{0}
\expandafter\def\csname cvlo@h.ep_it.TBMLKGW4.ratio\endcsname{0}
\expandafter\def\csname cvhi@h.ep_it.TBMLKGW4.ratio\endcsname{0}
\expandafter\def\csname cv@h.ep_it.TBMLUNI4.anykey\endcsname{0.0}
\expandafter\def\csname cvn@h.ep_it.TBMLUNI4.anykey\endcsname{0}
\expandafter\def\csname cvd@h.ep_it.TBMLUNI4.anykey\endcsname{1{,}000}
\expandafter\def\csname cv@h.ep_it.TBMLUNI4.class30\endcsname{0}
\expandafter\def\csname cv@h.ep_it.TBMLUNI4.def\endcsname{0.0}
\expandafter\def\csname cvn@h.ep_it.TBMLUNI4.def\endcsname{0}
\expandafter\def\csname cvd@h.ep_it.TBMLUNI4.def\endcsname{1{,}000}
\expandafter\def\csname cv@h.ep_it.TBMLUNI4.ka\endcsname{0}
\expandafter\def\csname cvd@h.ep_it.TBMLUNI4.ka\endcsname{1{,}000}
\expandafter\def\csname cvlo@h.ep_it.TBMLUNI4.ka\endcsname{0}
\expandafter\def\csname cvhi@h.ep_it.TBMLUNI4.ka\endcsname{0}
\expandafter\def\csname cv@h.ep_it.TBMLUNI4.keys\endcsname{20}
\expandafter\def\csname cv@h.ep_it.TBMLUNI4.n\endcsname{1{,}000}
\expandafter\def\csname cv@h.ep_it.TBMLUNI4.nominal\endcsname{0.0032}
\expandafter\def\csname cv@h.ep_it.TBMLUNI4.p\endcsname{1.0}
\expandafter\def\csname cv@h.ep_it.TBMLUNI4.per10k\endcsname{0}
\expandafter\def\csname cvd@h.ep_it.TBMLUNI4.per10k\endcsname{1{,}000}
\expandafter\def\csname cv@h.ep_it.TBMLUNI4.ratio\endcsname{0}
\expandafter\def\csname cvlo@h.ep_it.TBMLUNI4.ratio\endcsname{0}
\expandafter\def\csname cvhi@h.ep_it.TBMLUNI4.ratio\endcsname{0}
\expandafter\def\csname cv@h.ep_it.UNI6.anykey\endcsname{0.0}
\expandafter\def\csname cvn@h.ep_it.UNI6.anykey\endcsname{0}
\expandafter\def\csname cvd@h.ep_it.UNI6.anykey\endcsname{1{,}000}
\expandafter\def\csname cv@h.ep_it.UNI6.class30\endcsname{0}
\expandafter\def\csname cv@h.ep_it.UNI6.def\endcsname{0.0}
\expandafter\def\csname cvn@h.ep_it.UNI6.def\endcsname{0}
\expandafter\def\csname cvd@h.ep_it.UNI6.def\endcsname{1{,}000}
\expandafter\def\csname cv@h.ep_it.UNI6.ka\endcsname{0}
\expandafter\def\csname cvd@h.ep_it.UNI6.ka\endcsname{1{,}000}
\expandafter\def\csname cvlo@h.ep_it.UNI6.ka\endcsname{0}
\expandafter\def\csname cvhi@h.ep_it.UNI6.ka\endcsname{0}
\expandafter\def\csname cv@h.ep_it.UNI6.keys\endcsname{20}
\expandafter\def\csname cv@h.ep_it.UNI6.n\endcsname{1{,}000}
\expandafter\def\csname cv@h.ep_it.UNI6.nominal\endcsname{0.000000099}
\expandafter\def\csname cv@h.ep_it.UNI6.p\endcsname{1.0}
\expandafter\def\csname cv@h.ep_it.UNI6.per10k\endcsname{0}
\expandafter\def\csname cvd@h.ep_it.UNI6.per10k\endcsname{1{,}000}
\expandafter\def\csname cv@h.ep_it.UNI6.ratio\endcsname{0}
\expandafter\def\csname cvlo@h.ep_it.UNI6.ratio\endcsname{0}
\expandafter\def\csname cvhi@h.ep_it.UNI6.ratio\endcsname{0}
\expandafter\def\csname cv@h.ep_it.UNIdyn.anykey\endcsname{0.0}
\expandafter\def\csname cvn@h.ep_it.UNIdyn.anykey\endcsname{0}
\expandafter\def\csname cvd@h.ep_it.UNIdyn.anykey\endcsname{1{,}000}
\expandafter\def\csname cv@h.ep_it.UNIdyn.class30\endcsname{0}
\expandafter\def\csname cv@h.ep_it.UNIdyn.def\endcsname{0.0}
\expandafter\def\csname cvn@h.ep_it.UNIdyn.def\endcsname{0}
\expandafter\def\csname cvd@h.ep_it.UNIdyn.def\endcsname{1{,}000}
\expandafter\def\csname cv@h.ep_it.UNIdyn.ka\endcsname{0}
\expandafter\def\csname cvd@h.ep_it.UNIdyn.ka\endcsname{1{,}000}
\expandafter\def\csname cvlo@h.ep_it.UNIdyn.ka\endcsname{0}
\expandafter\def\csname cvhi@h.ep_it.UNIdyn.ka\endcsname{0}
\expandafter\def\csname cv@h.ep_it.UNIdyn.keys\endcsname{20}
\expandafter\def\csname cv@h.ep_it.UNIdyn.n\endcsname{1{,}000}
\expandafter\def\csname cv@h.ep_it.UNIdyn.nominal\endcsname{0.0032}
\expandafter\def\csname cv@h.ep_it.UNIdyn.p\endcsname{1.0}
\expandafter\def\csname cv@h.ep_it.UNIdyn.per10k\endcsname{0}
\expandafter\def\csname cvd@h.ep_it.UNIdyn.per10k\endcsname{1{,}000}
\expandafter\def\csname cv@h.ep_it.UNIdyn.ratio\endcsname{0}
\expandafter\def\csname cvlo@h.ep_it.UNIdyn.ratio\endcsname{0}
\expandafter\def\csname cvhi@h.ep_it.UNIdyn.ratio\endcsname{0}
\expandafter\def\csname cv@h.fedreg.HF3.anykey\endcsname{10.1}
\expandafter\def\csname cvn@h.fedreg.HF3.anykey\endcsname{290}
\expandafter\def\csname cvd@h.fedreg.HF3.anykey\endcsname{2{,}859}
\expandafter\def\csname cv@h.fedreg.HF3.class30\endcsname{16.4}
\expandafter\def\csname cv@h.fedreg.HF3.def\endcsname{0.14}
\expandafter\def\csname cvn@h.fedreg.HF3.def\endcsname{4}
\expandafter\def\csname cvd@h.fedreg.HF3.def\endcsname{2{,}859}
\expandafter\def\csname cv@h.fedreg.HF3.ka\endcsname{0.60}
\expandafter\def\csname cvd@h.fedreg.HF3.ka\endcsname{2{,}859}
\expandafter\def\csname cvlo@h.fedreg.HF3.ka\endcsname{0.52}
\expandafter\def\csname cvhi@h.fedreg.HF3.ka\endcsname{0.67}
\expandafter\def\csname cv@h.fedreg.HF3.keys\endcsname{20}
\expandafter\def\csname cv@h.fedreg.HF3.n\endcsname{2{,}859}
\expandafter\def\csname cv@h.fedreg.HF3.nominal\endcsname{0.13}
\expandafter\def\csname cv@h.fedreg.HF3.p\endcsname{<0.0001}
\expandafter\def\csname cv@h.fedreg.HF3.per10k\endcsname{60}
\expandafter\def\csname cvd@h.fedreg.HF3.per10k\endcsname{2{,}859}
\expandafter\def\csname cv@h.fedreg.HF3.persist\endcsname{0.0}
\expandafter\def\csname cvn@h.fedreg.HF3.persist\endcsname{0}
\expandafter\def\csname cvd@h.fedreg.HF3.persist\endcsname{290}
\expandafter\def\csname cv@h.fedreg.HF3.ratio\endcsname{3.0}
\expandafter\def\csname cvlo@h.fedreg.HF3.ratio\endcsname{2.7}
\expandafter\def\csname cvhi@h.fedreg.HF3.ratio\endcsname{3.4}
\expandafter\def\csname cv@h.fedreg.KGWX4.anykey\endcsname{0.07}
\expandafter\def\csname cvn@h.fedreg.KGWX4.anykey\endcsname{2}
\expandafter\def\csname cvd@h.fedreg.KGWX4.anykey\endcsname{2{,}859}
\expandafter\def\csname cv@h.fedreg.KGWX4.class30\endcsname{2.1}
\expandafter\def\csname cv@h.fedreg.KGWX4.def\endcsname{0.07}
\expandafter\def\csname cvn@h.fedreg.KGWX4.def\endcsname{2}
\expandafter\def\csname cvd@h.fedreg.KGWX4.def\endcsname{2{,}859}
\expandafter\def\csname cv@h.fedreg.KGWX4.ka\endcsname{0.070}
\expandafter\def\csname cvd@h.fedreg.KGWX4.ka\endcsname{2{,}859}
\expandafter\def\csname cvlo@h.fedreg.KGWX4.ka\endcsname{0}
\expandafter\def\csname cvhi@h.fedreg.KGWX4.ka\endcsname{0.17}
\expandafter\def\csname cv@h.fedreg.KGWX4.keys\endcsname{1}
\expandafter\def\csname cv@h.fedreg.KGWX4.n\endcsname{2{,}859}
\expandafter\def\csname cv@h.fedreg.KGWX4.nominal\endcsname{0.0032}
\expandafter\def\csname cv@h.fedreg.KGWX4.p\endcsname{0.13}
\expandafter\def\csname cv@h.fedreg.KGWX4.per10k\endcsname{7}
\expandafter\def\csname cvd@h.fedreg.KGWX4.per10k\endcsname{2{,}859}
\expandafter\def\csname cv@h.fedreg.KGWX4.persist\endcsname{100.0}
\expandafter\def\csname cvn@h.fedreg.KGWX4.persist\endcsname{2}
\expandafter\def\csname cvd@h.fedreg.KGWX4.persist\endcsname{2}
\expandafter\def\csname cv@h.fedreg.KGWX4.ratio\endcsname{8.7}
\expandafter\def\csname cvlo@h.fedreg.KGWX4.ratio\endcsname{0}
\expandafter\def\csname cvhi@h.fedreg.KGWX4.ratio\endcsname{21.8}
\expandafter\def\csname cv@h.fedreg.KGWX4nd.anykey\endcsname{0.10}
\expandafter\def\csname cvn@h.fedreg.KGWX4nd.anykey\endcsname{3}
\expandafter\def\csname cvd@h.fedreg.KGWX4nd.anykey\endcsname{2{,}859}
\expandafter\def\csname cv@h.fedreg.KGWX4nd.class30\endcsname{3.1}
\expandafter\def\csname cv@h.fedreg.KGWX4nd.def\endcsname{0.10}
\expandafter\def\csname cvn@h.fedreg.KGWX4nd.def\endcsname{3}
\expandafter\def\csname cvd@h.fedreg.KGWX4nd.def\endcsname{2{,}859}
\expandafter\def\csname cv@h.fedreg.KGWX4nd.ka\endcsname{0.10}
\expandafter\def\csname cvd@h.fedreg.KGWX4nd.ka\endcsname{2{,}859}
\expandafter\def\csname cvlo@h.fedreg.KGWX4nd.ka\endcsname{0}
\expandafter\def\csname cvhi@h.fedreg.KGWX4nd.ka\endcsname{0.24}
\expandafter\def\csname cv@h.fedreg.KGWX4nd.keys\endcsname{1}
\expandafter\def\csname cv@h.fedreg.KGWX4nd.n\endcsname{2{,}859}
\expandafter\def\csname cv@h.fedreg.KGWX4nd.nominal\endcsname{0.0032}
\expandafter\def\csname cv@h.fedreg.KGWX4nd.p\endcsname{0.050}
\expandafter\def\csname cv@h.fedreg.KGWX4nd.per10k\endcsname{10}
\expandafter\def\csname cvd@h.fedreg.KGWX4nd.per10k\endcsname{2{,}859}
\expandafter\def\csname cv@h.fedreg.KGWX4nd.persist\endcsname{100.0}
\expandafter\def\csname cvn@h.fedreg.KGWX4nd.persist\endcsname{3}
\expandafter\def\csname cvd@h.fedreg.KGWX4nd.persist\endcsname{3}
\expandafter\def\csname cv@h.fedreg.KGWX4nd.ratio\endcsname{13.3}
\expandafter\def\csname cvlo@h.fedreg.KGWX4nd.ratio\endcsname{0}
\expandafter\def\csname cvhi@h.fedreg.KGWX4nd.ratio\endcsname{31.0}
\expandafter\def\csname cv@h.fedreg.MLEXP.anykey\endcsname{0.21}
\expandafter\def\csname cvn@h.fedreg.MLEXP.anykey\endcsname{6}
\expandafter\def\csname cvd@h.fedreg.MLEXP.anykey\endcsname{2{,}859}
\expandafter\def\csname cv@h.fedreg.MLEXP.class30\endcsname{1.5}
\expandafter\def\csname cv@h.fedreg.MLEXP.def\endcsname{0.07}
\expandafter\def\csname cvn@h.fedreg.MLEXP.def\endcsname{2}
\expandafter\def\csname cvd@h.fedreg.MLEXP.def\endcsname{2{,}859}
\expandafter\def\csname cv@h.fedreg.MLEXP.ka\endcsname{0.049}
\expandafter\def\csname cvd@h.fedreg.MLEXP.ka\endcsname{2{,}859}
\expandafter\def\csname cvlo@h.fedreg.MLEXP.ka\endcsname{0.014}
\expandafter\def\csname cvhi@h.fedreg.MLEXP.ka\endcsname{0.091}
\expandafter\def\csname cv@h.fedreg.MLEXP.keys\endcsname{5}
\expandafter\def\csname cv@h.fedreg.MLEXP.n\endcsname{2{,}859}
\expandafter\def\csname cv@h.fedreg.MLEXP.nominal\endcsname{0.010}
\expandafter\def\csname cv@h.fedreg.MLEXP.p\endcsname{0.018}
\expandafter\def\csname cv@h.fedreg.MLEXP.per10k\endcsname{5}
\expandafter\def\csname cvd@h.fedreg.MLEXP.per10k\endcsname{2{,}859}
\expandafter\def\csname cv@h.fedreg.MLEXP.persist\endcsname{0.0}
\expandafter\def\csname cvn@h.fedreg.MLEXP.persist\endcsname{0}
\expandafter\def\csname cvd@h.fedreg.MLEXP.persist\endcsname{6}
\expandafter\def\csname cv@h.fedreg.MLEXP.ratio\endcsname{4.9}
\expandafter\def\csname cvlo@h.fedreg.MLEXP.ratio\endcsname{1.4}
\expandafter\def\csname cvhi@h.fedreg.MLEXP.ratio\endcsname{9.1}
\expandafter\def\csname cv@h.fedreg.MLKGW4.anykey\endcsname{1.7}
\expandafter\def\csname cvn@h.fedreg.MLKGW4.anykey\endcsname{49}
\expandafter\def\csname cvd@h.fedreg.MLKGW4.anykey\endcsname{2{,}859}
\expandafter\def\csname cv@h.fedreg.MLKGW4.class30\endcsname{2.9}
\expandafter\def\csname cv@h.fedreg.MLKGW4.def\endcsname{0.21}
\expandafter\def\csname cvn@h.fedreg.MLKGW4.def\endcsname{6}
\expandafter\def\csname cvd@h.fedreg.MLKGW4.def\endcsname{2{,}859}
\expandafter\def\csname cv@h.fedreg.MLKGW4.ka\endcsname{0.100}
\expandafter\def\csname cvd@h.fedreg.MLKGW4.ka\endcsname{2{,}859}
\expandafter\def\csname cvlo@h.fedreg.MLKGW4.ka\endcsname{0.072}
\expandafter\def\csname cvhi@h.fedreg.MLKGW4.ka\endcsname{0.13}
\expandafter\def\csname cv@h.fedreg.MLKGW4.keys\endcsname{20}
\expandafter\def\csname cv@h.fedreg.MLKGW4.n\endcsname{2{,}859}
\expandafter\def\csname cv@h.fedreg.MLKGW4.nominal\endcsname{0.0032}
\expandafter\def\csname cv@h.fedreg.MLKGW4.p\endcsname{<0.0001}
\expandafter\def\csname cv@h.fedreg.MLKGW4.per10k\endcsname{10}
\expandafter\def\csname cvd@h.fedreg.MLKGW4.per10k\endcsname{2{,}859}
\expandafter\def\csname cv@h.fedreg.MLKGW4.persist\endcsname{0.0}
\expandafter\def\csname cvn@h.fedreg.MLKGW4.persist\endcsname{0}
\expandafter\def\csname cvd@h.fedreg.MLKGW4.persist\endcsname{49}
\expandafter\def\csname cv@h.fedreg.MLKGW4.ratio\endcsname{37.8}
\expandafter\def\csname cvlo@h.fedreg.MLKGW4.ratio\endcsname{27.1}
\expandafter\def\csname cvhi@h.fedreg.MLKGW4.ratio\endcsname{49.1}
\expandafter\def\csname cv@h.fedreg.MLSYN.anykey\endcsname{24.8}
\expandafter\def\csname cvn@h.fedreg.MLSYN.anykey\endcsname{710}
\expandafter\def\csname cvd@h.fedreg.MLSYN.anykey\endcsname{2{,}859}
\expandafter\def\csname cv@h.fedreg.MLSYN.class30\endcsname{40.7}
\expandafter\def\csname cv@h.fedreg.MLSYN.def\endcsname{1.8}
\expandafter\def\csname cvn@h.fedreg.MLSYN.def\endcsname{52}
\expandafter\def\csname cvd@h.fedreg.MLSYN.def\endcsname{2{,}859}
\expandafter\def\csname cv@h.fedreg.MLSYN.ka\endcsname{1.7}
\expandafter\def\csname cvd@h.fedreg.MLSYN.ka\endcsname{2{,}859}
\expandafter\def\csname cvlo@h.fedreg.MLSYN.ka\endcsname{1.6}
\expandafter\def\csname cvhi@h.fedreg.MLSYN.ka\endcsname{1.9}
\expandafter\def\csname cv@h.fedreg.MLSYN.keys\endcsname{20}
\expandafter\def\csname cv@h.fedreg.MLSYN.n\endcsname{2{,}859}
\expandafter\def\csname cv@h.fedreg.MLSYN.p\endcsname{1.00}
\expandafter\def\csname cv@h.fedreg.MLSYN.per10k\endcsname{172}
\expandafter\def\csname cvd@h.fedreg.MLSYN.per10k\endcsname{2{,}859}
\expandafter\def\csname cv@h.fedreg.MLSYN.persist\endcsname{0.0}
\expandafter\def\csname cvn@h.fedreg.MLSYN.persist\endcsname{0}
\expandafter\def\csname cvd@h.fedreg.MLSYN.persist\endcsname{710}
\expandafter\def\csname cv@h.fedreg.MLSYN.ratio\endcsname{0.90}
\expandafter\def\csname cvlo@h.fedreg.MLSYN.ratio\endcsname{0.84}
\expandafter\def\csname cvhi@h.fedreg.MLSYN.ratio\endcsname{0.96}
\expandafter\def\csname cv@h.fedreg.MLUNI4.anykey\endcsname{12.9}
\expandafter\def\csname cvn@h.fedreg.MLUNI4.anykey\endcsname{369}
\expandafter\def\csname cvd@h.fedreg.MLUNI4.anykey\endcsname{2{,}859}
\expandafter\def\csname cv@h.fedreg.MLUNI4.class30\endcsname{24.5}
\expandafter\def\csname cv@h.fedreg.MLUNI4.def\endcsname{0.14}
\expandafter\def\csname cvn@h.fedreg.MLUNI4.def\endcsname{4}
\expandafter\def\csname cvd@h.fedreg.MLUNI4.def\endcsname{2{,}859}
\expandafter\def\csname cv@h.fedreg.MLUNI4.ka\endcsname{0.93}
\expandafter\def\csname cvd@h.fedreg.MLUNI4.ka\endcsname{2{,}859}
\expandafter\def\csname cvlo@h.fedreg.MLUNI4.ka\endcsname{0.83}
\expandafter\def\csname cvhi@h.fedreg.MLUNI4.ka\endcsname{1.0}
\expandafter\def\csname cv@h.fedreg.MLUNI4.keys\endcsname{20}
\expandafter\def\csname cv@h.fedreg.MLUNI4.n\endcsname{2{,}859}
\expandafter\def\csname cv@h.fedreg.MLUNI4.nominal\endcsname{0.0032}
\expandafter\def\csname cv@h.fedreg.MLUNI4.p\endcsname{<0.0001}
\expandafter\def\csname cv@h.fedreg.MLUNI4.per10k\endcsname{93}
\expandafter\def\csname cvd@h.fedreg.MLUNI4.per10k\endcsname{2{,}859}
\expandafter\def\csname cv@h.fedreg.MLUNI4.persist\endcsname{0.0}
\expandafter\def\csname cvn@h.fedreg.MLUNI4.persist\endcsname{0}
\expandafter\def\csname cvd@h.fedreg.MLUNI4.persist\endcsname{369}
\expandafter\def\csname cv@h.fedreg.MLUNI4.ratio\endcsname{351}
\expandafter\def\csname cvlo@h.fedreg.MLUNI4.ratio\endcsname{312}
\expandafter\def\csname cvhi@h.fedreg.MLUNI4.ratio\endcsname{393}
\expandafter\def\csname cv@h.fedreg.SYNF.anykey\endcsname{1.5}
\expandafter\def\csname cvn@h.fedreg.SYNF.anykey\endcsname{44}
\expandafter\def\csname cvd@h.fedreg.SYNF.anykey\endcsname{2{,}859}
\expandafter\def\csname cv@h.fedreg.SYNF.class30\endcsname{2.3}
\expandafter\def\csname cv@h.fedreg.SYNF.def\endcsname{0.03}
\expandafter\def\csname cvn@h.fedreg.SYNF.def\endcsname{1}
\expandafter\def\csname cvd@h.fedreg.SYNF.def\endcsname{2{,}859}
\expandafter\def\csname cv@h.fedreg.SYNF.ka\endcsname{0.077}
\expandafter\def\csname cvd@h.fedreg.SYNF.ka\endcsname{2{,}859}
\expandafter\def\csname cvlo@h.fedreg.SYNF.ka\endcsname{0.054}
\expandafter\def\csname cvhi@h.fedreg.SYNF.ka\endcsname{0.100}
\expandafter\def\csname cv@h.fedreg.SYNF.keys\endcsname{20}
\expandafter\def\csname cv@h.fedreg.SYNF.n\endcsname{2{,}859}
\expandafter\def\csname cv@h.fedreg.SYNF.nominal\endcsname{0.10}
\expandafter\def\csname cv@h.fedreg.SYNF.p\endcsname{0.92}
\expandafter\def\csname cv@h.fedreg.SYNF.per10k\endcsname{8}
\expandafter\def\csname cvd@h.fedreg.SYNF.per10k\endcsname{2{,}859}
\expandafter\def\csname cv@h.fedreg.SYNF.persist\endcsname{0.0}
\expandafter\def\csname cvn@h.fedreg.SYNF.persist\endcsname{0}
\expandafter\def\csname cvd@h.fedreg.SYNF.persist\endcsname{44}
\expandafter\def\csname cv@h.fedreg.SYNF.ratio\endcsname{0.82}
\expandafter\def\csname cvlo@h.fedreg.SYNF.ratio\endcsname{0.58}
\expandafter\def\csname cvhi@h.fedreg.SYNF.ratio\endcsname{1.1}
\expandafter\def\csname cv@h.fedreg.SYNF4.anykey\endcsname{0.24}
\expandafter\def\csname cvn@h.fedreg.SYNF4.anykey\endcsname{7}
\expandafter\def\csname cvd@h.fedreg.SYNF4.anykey\endcsname{2{,}859}
\expandafter\def\csname cv@h.fedreg.SYNF4.class30\endcsname{0.37}
\expandafter\def\csname cv@h.fedreg.SYNF4.def\endcsname{0.0}
\expandafter\def\csname cvn@h.fedreg.SYNF4.def\endcsname{0}
\expandafter\def\csname cvd@h.fedreg.SYNF4.def\endcsname{2{,}859}
\expandafter\def\csname cv@h.fedreg.SYNF4.ka\endcsname{0.012}
\expandafter\def\csname cvd@h.fedreg.SYNF4.ka\endcsname{2{,}859}
\expandafter\def\csname cvlo@h.fedreg.SYNF4.ka\endcsname{0.0035}
\expandafter\def\csname cvhi@h.fedreg.SYNF4.ka\endcsname{0.023}
\expandafter\def\csname cv@h.fedreg.SYNF4.keys\endcsname{20}
\expandafter\def\csname cv@h.fedreg.SYNF4.n\endcsname{2{,}859}
\expandafter\def\csname cv@h.fedreg.SYNF4.nominal\endcsname{0.010}
\expandafter\def\csname cv@h.fedreg.SYNF4.p\endcsname{0.30}
\expandafter\def\csname cv@h.fedreg.SYNF4.per10k\endcsname{1}
\expandafter\def\csname cvd@h.fedreg.SYNF4.per10k\endcsname{2{,}859}
\expandafter\def\csname cv@h.fedreg.SYNF4.persist\endcsname{0.0}
\expandafter\def\csname cvn@h.fedreg.SYNF4.persist\endcsname{0}
\expandafter\def\csname cvd@h.fedreg.SYNF4.persist\endcsname{7}
\expandafter\def\csname cv@h.fedreg.SYNF4.ratio\endcsname{1.3}
\expandafter\def\csname cvlo@h.fedreg.SYNF4.ratio\endcsname{0.38}
\expandafter\def\csname cvhi@h.fedreg.SYNF4.ratio\endcsname{2.4}
\expandafter\def\csname cv@h.fedreg.TBHF3.anykey\endcsname{2.3}
\expandafter\def\csname cvn@h.fedreg.TBHF3.anykey\endcsname{66}
\expandafter\def\csname cvd@h.fedreg.TBHF3.anykey\endcsname{2{,}859}
\expandafter\def\csname cv@h.fedreg.TBHF3.class30\endcsname{3.7}
\expandafter\def\csname cv@h.fedreg.TBHF3.def\endcsname{0.0}
\expandafter\def\csname cvn@h.fedreg.TBHF3.def\endcsname{0}
\expandafter\def\csname cvd@h.fedreg.TBHF3.def\endcsname{2{,}859}
\expandafter\def\csname cv@h.fedreg.TBHF3.ka\endcsname{0.12}
\expandafter\def\csname cvd@h.fedreg.TBHF3.ka\endcsname{2{,}859}
\expandafter\def\csname cvlo@h.fedreg.TBHF3.ka\endcsname{0.094}
\expandafter\def\csname cvhi@h.fedreg.TBHF3.ka\endcsname{0.16}
\expandafter\def\csname cv@h.fedreg.TBHF3.keys\endcsname{20}
\expandafter\def\csname cv@h.fedreg.TBHF3.n\endcsname{2{,}859}
\expandafter\def\csname cv@h.fedreg.TBHF3.nominal\endcsname{0.13}
\expandafter\def\csname cv@h.fedreg.TBHF3.p\endcsname{0.027}
\expandafter\def\csname cv@h.fedreg.TBHF3.per10k\endcsname{12}
\expandafter\def\csname cvd@h.fedreg.TBHF3.per10k\endcsname{2{,}859}
\expandafter\def\csname cv@h.fedreg.TBHF3.persist\endcsname{0.0}
\expandafter\def\csname cvn@h.fedreg.TBHF3.persist\endcsname{0}
\expandafter\def\csname cvd@h.fedreg.TBHF3.persist\endcsname{66}
\expandafter\def\csname cv@h.fedreg.TBHF3.ratio\endcsname{1.3}
\expandafter\def\csname cvlo@h.fedreg.TBHF3.ratio\endcsname{0.99}
\expandafter\def\csname cvhi@h.fedreg.TBHF3.ratio\endcsname{1.6}
\expandafter\def\csname cv@h.fedreg.TBMLEXP.anykey\endcsname{0.03}
\expandafter\def\csname cvn@h.fedreg.TBMLEXP.anykey\endcsname{1}
\expandafter\def\csname cvd@h.fedreg.TBMLEXP.anykey\endcsname{2{,}859}
\expandafter\def\csname cv@h.fedreg.TBMLEXP.class30\endcsname{0.21}
\expandafter\def\csname cv@h.fedreg.TBMLEXP.def\endcsname{0.0}
\expandafter\def\csname cvn@h.fedreg.TBMLEXP.def\endcsname{0}
\expandafter\def\csname cvd@h.fedreg.TBMLEXP.def\endcsname{2{,}859}
\expandafter\def\csname cv@h.fedreg.TBMLEXP.ka\endcsname{0.0070}
\expandafter\def\csname cvd@h.fedreg.TBMLEXP.ka\endcsname{2{,}859}
\expandafter\def\csname cvlo@h.fedreg.TBMLEXP.ka\endcsname{0}
\expandafter\def\csname cvhi@h.fedreg.TBMLEXP.ka\endcsname{0.021}
\expandafter\def\csname cv@h.fedreg.TBMLEXP.keys\endcsname{5}
\expandafter\def\csname cv@h.fedreg.TBMLEXP.n\endcsname{2{,}859}
\expandafter\def\csname cv@h.fedreg.TBMLEXP.nominal\endcsname{0.010}
\expandafter\def\csname cv@h.fedreg.TBMLEXP.p\endcsname{0.74}
\expandafter\def\csname cv@h.fedreg.TBMLEXP.per10k\endcsname{1}
\expandafter\def\csname cvd@h.fedreg.TBMLEXP.per10k\endcsname{2{,}859}
\expandafter\def\csname cv@h.fedreg.TBMLEXP.persist\endcsname{0.0}
\expandafter\def\csname cvn@h.fedreg.TBMLEXP.persist\endcsname{0}
\expandafter\def\csname cvd@h.fedreg.TBMLEXP.persist\endcsname{1}
\expandafter\def\csname cv@h.fedreg.TBMLEXP.ratio\endcsname{0.70}
\expandafter\def\csname cvlo@h.fedreg.TBMLEXP.ratio\endcsname{0}
\expandafter\def\csname cvhi@h.fedreg.TBMLEXP.ratio\endcsname{2.1}
\expandafter\def\csname cv@h.fedreg.TBMLKGW4.anykey\endcsname{0.0}
\expandafter\def\csname cvn@h.fedreg.TBMLKGW4.anykey\endcsname{0}
\expandafter\def\csname cvd@h.fedreg.TBMLKGW4.anykey\endcsname{2{,}859}
\expandafter\def\csname cv@h.fedreg.TBMLKGW4.class30\endcsname{0}
\expandafter\def\csname cv@h.fedreg.TBMLKGW4.def\endcsname{0.0}
\expandafter\def\csname cvn@h.fedreg.TBMLKGW4.def\endcsname{0}
\expandafter\def\csname cvd@h.fedreg.TBMLKGW4.def\endcsname{2{,}859}
\expandafter\def\csname cv@h.fedreg.TBMLKGW4.ka\endcsname{0}
\expandafter\def\csname cvd@h.fedreg.TBMLKGW4.ka\endcsname{2{,}859}
\expandafter\def\csname cvlo@h.fedreg.TBMLKGW4.ka\endcsname{0}
\expandafter\def\csname cvhi@h.fedreg.TBMLKGW4.ka\endcsname{0}
\expandafter\def\csname cv@h.fedreg.TBMLKGW4.keys\endcsname{20}
\expandafter\def\csname cv@h.fedreg.TBMLKGW4.n\endcsname{2{,}859}
\expandafter\def\csname cv@h.fedreg.TBMLKGW4.nominal\endcsname{0.0032}
\expandafter\def\csname cv@h.fedreg.TBMLKGW4.p\endcsname{1.0}
\expandafter\def\csname cv@h.fedreg.TBMLKGW4.per10k\endcsname{0}
\expandafter\def\csname cvd@h.fedreg.TBMLKGW4.per10k\endcsname{2{,}859}
\expandafter\def\csname cv@h.fedreg.TBMLKGW4.ratio\endcsname{0}
\expandafter\def\csname cvlo@h.fedreg.TBMLKGW4.ratio\endcsname{0}
\expandafter\def\csname cvhi@h.fedreg.TBMLKGW4.ratio\endcsname{0}
\expandafter\def\csname cv@h.fedreg.TBMLUNI4.anykey\endcsname{0.0}
\expandafter\def\csname cvn@h.fedreg.TBMLUNI4.anykey\endcsname{0}
\expandafter\def\csname cvd@h.fedreg.TBMLUNI4.anykey\endcsname{2{,}859}
\expandafter\def\csname cv@h.fedreg.TBMLUNI4.class30\endcsname{0}
\expandafter\def\csname cv@h.fedreg.TBMLUNI4.def\endcsname{0.0}
\expandafter\def\csname cvn@h.fedreg.TBMLUNI4.def\endcsname{0}
\expandafter\def\csname cvd@h.fedreg.TBMLUNI4.def\endcsname{2{,}859}
\expandafter\def\csname cv@h.fedreg.TBMLUNI4.ka\endcsname{0}
\expandafter\def\csname cvd@h.fedreg.TBMLUNI4.ka\endcsname{2{,}859}
\expandafter\def\csname cvlo@h.fedreg.TBMLUNI4.ka\endcsname{0}
\expandafter\def\csname cvhi@h.fedreg.TBMLUNI4.ka\endcsname{0}
\expandafter\def\csname cv@h.fedreg.TBMLUNI4.keys\endcsname{20}
\expandafter\def\csname cv@h.fedreg.TBMLUNI4.n\endcsname{2{,}859}
\expandafter\def\csname cv@h.fedreg.TBMLUNI4.nominal\endcsname{0.0032}
\expandafter\def\csname cv@h.fedreg.TBMLUNI4.p\endcsname{1.0}
\expandafter\def\csname cv@h.fedreg.TBMLUNI4.per10k\endcsname{0}
\expandafter\def\csname cvd@h.fedreg.TBMLUNI4.per10k\endcsname{2{,}859}
\expandafter\def\csname cv@h.fedreg.TBMLUNI4.ratio\endcsname{0}
\expandafter\def\csname cvlo@h.fedreg.TBMLUNI4.ratio\endcsname{0}
\expandafter\def\csname cvhi@h.fedreg.TBMLUNI4.ratio\endcsname{0}
\expandafter\def\csname cv@h.fedreg.UNI6.anykey\endcsname{0.66}
\expandafter\def\csname cvn@h.fedreg.UNI6.anykey\endcsname{19}
\expandafter\def\csname cvd@h.fedreg.UNI6.anykey\endcsname{2{,}859}
\expandafter\def\csname cv@h.fedreg.UNI6.class30\endcsname{1.4}
\expandafter\def\csname cv@h.fedreg.UNI6.def\endcsname{0.0}
\expandafter\def\csname cvn@h.fedreg.UNI6.def\endcsname{0}
\expandafter\def\csname cvd@h.fedreg.UNI6.def\endcsname{2{,}859}
\expandafter\def\csname cv@h.fedreg.UNI6.ka\endcsname{0.047}
\expandafter\def\csname cvd@h.fedreg.UNI6.ka\endcsname{2{,}859}
\expandafter\def\csname cvlo@h.fedreg.UNI6.ka\endcsname{0.024}
\expandafter\def\csname cvhi@h.fedreg.UNI6.ka\endcsname{0.072}
\expandafter\def\csname cv@h.fedreg.UNI6.keys\endcsname{20}
\expandafter\def\csname cv@h.fedreg.UNI6.n\endcsname{2{,}859}
\expandafter\def\csname cv@h.fedreg.UNI6.nominal\endcsname{0.000000099}
\expandafter\def\csname cv@h.fedreg.UNI6.p\endcsname{<0.0001}
\expandafter\def\csname cv@h.fedreg.UNI6.per10k\endcsname{5}
\expandafter\def\csname cvd@h.fedreg.UNI6.per10k\endcsname{2{,}859}
\expandafter\def\csname cv@h.fedreg.UNI6.persist\endcsname{0.0}
\expandafter\def\csname cvn@h.fedreg.UNI6.persist\endcsname{0}
\expandafter\def\csname cvd@h.fedreg.UNI6.persist\endcsname{19}
\expandafter\def\csname cv@h.fedreg.UNI6.ratio\endcsname{7{,}097{,}059}
\expandafter\def\csname cvlo@h.fedreg.UNI6.ratio\endcsname{3{,}887{,}326}
\expandafter\def\csname cvhi@h.fedreg.UNI6.ratio\endcsname{10{,}814{,}823}
\expandafter\def\csname cv@h.fedreg.UNIdyn.anykey\endcsname{0.0}
\expandafter\def\csname cvn@h.fedreg.UNIdyn.anykey\endcsname{0}
\expandafter\def\csname cvd@h.fedreg.UNIdyn.anykey\endcsname{2{,}859}
\expandafter\def\csname cv@h.fedreg.UNIdyn.class30\endcsname{0}
\expandafter\def\csname cv@h.fedreg.UNIdyn.def\endcsname{0.0}
\expandafter\def\csname cvn@h.fedreg.UNIdyn.def\endcsname{0}
\expandafter\def\csname cvd@h.fedreg.UNIdyn.def\endcsname{2{,}859}
\expandafter\def\csname cv@h.fedreg.UNIdyn.ka\endcsname{0}
\expandafter\def\csname cvd@h.fedreg.UNIdyn.ka\endcsname{2{,}859}
\expandafter\def\csname cvlo@h.fedreg.UNIdyn.ka\endcsname{0}
\expandafter\def\csname cvhi@h.fedreg.UNIdyn.ka\endcsname{0}
\expandafter\def\csname cv@h.fedreg.UNIdyn.keys\endcsname{20}
\expandafter\def\csname cv@h.fedreg.UNIdyn.n\endcsname{2{,}859}
\expandafter\def\csname cv@h.fedreg.UNIdyn.nominal\endcsname{0.0032}
\expandafter\def\csname cv@h.fedreg.UNIdyn.p\endcsname{1.0}
\expandafter\def\csname cv@h.fedreg.UNIdyn.per10k\endcsname{0}
\expandafter\def\csname cvd@h.fedreg.UNIdyn.per10k\endcsname{2{,}859}
\expandafter\def\csname cv@h.fedreg.UNIdyn.ratio\endcsname{0}
\expandafter\def\csname cvlo@h.fedreg.UNIdyn.ratio\endcsname{0}
\expandafter\def\csname cvhi@h.fedreg.UNIdyn.ratio\endcsname{0}
\expandafter\def\csname cv@h.persuade.HF3.ELL.anykey\endcsname{14.0}
\expandafter\def\csname cvn@h.persuade.HF3.ELL.anykey\endcsname{315}
\expandafter\def\csname cvd@h.persuade.HF3.ELL.anykey\endcsname{2{,}244}
\expandafter\def\csname cv@h.persuade.HF3.ELL.class30\endcsname{21.6}
\expandafter\def\csname cv@h.persuade.HF3.ELL.def\endcsname{0.98}
\expandafter\def\csname cvn@h.persuade.HF3.ELL.def\endcsname{22}
\expandafter\def\csname cvd@h.persuade.HF3.ELL.def\endcsname{2{,}244}
\expandafter\def\csname cv@h.persuade.HF3.ELL.ka\endcsname{0.81}
\expandafter\def\csname cvd@h.persuade.HF3.ELL.ka\endcsname{2{,}244}
\expandafter\def\csname cvlo@h.persuade.HF3.ELL.ka\endcsname{0.72}
\expandafter\def\csname cvhi@h.persuade.HF3.ELL.ka\endcsname{0.89}
\expandafter\def\csname cv@h.persuade.HF3.ELL.keys\endcsname{20}
\expandafter\def\csname cv@h.persuade.HF3.ELL.n\endcsname{2{,}244}
\expandafter\def\csname cv@h.persuade.HF3.ELL.p\endcsname{<0.0001}
\expandafter\def\csname cv@h.persuade.HF3.ELL.per10k\endcsname{81}
\expandafter\def\csname cvd@h.persuade.HF3.ELL.per10k\endcsname{2{,}244}
\expandafter\def\csname cv@h.persuade.HF3.ELL.persist\endcsname{0.0}
\expandafter\def\csname cvn@h.persuade.HF3.ELL.persist\endcsname{0}
\expandafter\def\csname cvd@h.persuade.HF3.ELL.persist\endcsname{315}
\expandafter\def\csname cv@h.persuade.HF3.ELL.ratio\endcsname{4.8}
\expandafter\def\csname cvlo@h.persuade.HF3.ELL.ratio\endcsname{4.2}
\expandafter\def\csname cvhi@h.persuade.HF3.ELL.ratio\endcsname{5.3}
\expandafter\def\csname cv@h.persuade.HF3.anykey\endcsname{15.4}
\expandafter\def\csname cvn@h.persuade.HF3.anykey\endcsname{4{,}004}
\expandafter\def\csname cvd@h.persuade.HF3.anykey\endcsname{25{,}993}
\expandafter\def\csname cv@h.persuade.HF3.class30\endcsname{23.4}
\expandafter\def\csname cv@h.persuade.HF3.def\endcsname{0.89}
\expandafter\def\csname cvn@h.persuade.HF3.def\endcsname{231}
\expandafter\def\csname cvd@h.persuade.HF3.def\endcsname{25{,}993}
\expandafter\def\csname cv@h.persuade.HF3.disp.diff\endcsname{$-$0.087}
\expandafter\def\csname cvlo@h.persuade.HF3.disp.diff\endcsname{$-$0.18}
\expandafter\def\csname cvhi@h.persuade.HF3.disp.diff\endcsname{0.0076}
\expandafter\def\csname cv@h.persuade.HF3.disp.ellstd\endcsname{0.76}
\expandafter\def\csname cv@h.persuade.HF3.disp.p\endcsname{0.071}
\expandafter\def\csname cv@h.persuade.HF3.disp.ratio\endcsname{0.90}
\expandafter\def\csname cvlo@h.persuade.HF3.disp.ratio\endcsname{0.80}
\expandafter\def\csname cvhi@h.persuade.HF3.disp.ratio\endcsname{1.0}
\expandafter\def\csname cv@h.persuade.HF3.ka\endcsname{0.89}
\expandafter\def\csname cvd@h.persuade.HF3.ka\endcsname{25{,}993}
\expandafter\def\csname cvlo@h.persuade.HF3.ka\endcsname{0.86}
\expandafter\def\csname cvhi@h.persuade.HF3.ka\endcsname{0.91}
\expandafter\def\csname cv@h.persuade.HF3.keys\endcsname{20}
\expandafter\def\csname cv@h.persuade.HF3.n\endcsname{25{,}993}
\expandafter\def\csname cv@h.persuade.HF3.nominal\endcsname{0.13}
\expandafter\def\csname cv@h.persuade.HF3.nonELL.anykey\endcsname{15.5}
\expandafter\def\csname cvn@h.persuade.HF3.nonELL.anykey\endcsname{3{,}486}
\expandafter\def\csname cvd@h.persuade.HF3.nonELL.anykey\endcsname{22{,}451}
\expandafter\def\csname cv@h.persuade.HF3.nonELL.class30\endcsname{23.6}
\expandafter\def\csname cv@h.persuade.HF3.nonELL.def\endcsname{0.93}
\expandafter\def\csname cvn@h.persuade.HF3.nonELL.def\endcsname{208}
\expandafter\def\csname cvd@h.persuade.HF3.nonELL.def\endcsname{22{,}451}
\expandafter\def\csname cv@h.persuade.HF3.nonELL.ka\endcsname{0.89}
\expandafter\def\csname cvd@h.persuade.HF3.nonELL.ka\endcsname{22{,}451}
\expandafter\def\csname cvlo@h.persuade.HF3.nonELL.ka\endcsname{0.86}
\expandafter\def\csname cvhi@h.persuade.HF3.nonELL.ka\endcsname{0.92}
\expandafter\def\csname cv@h.persuade.HF3.nonELL.keys\endcsname{20}
\expandafter\def\csname cv@h.persuade.HF3.nonELL.n\endcsname{22{,}451}
\expandafter\def\csname cv@h.persuade.HF3.nonELL.p\endcsname{<0.0001}
\expandafter\def\csname cv@h.persuade.HF3.nonELL.per10k\endcsname{89}
\expandafter\def\csname cvd@h.persuade.HF3.nonELL.per10k\endcsname{22{,}451}
\expandafter\def\csname cv@h.persuade.HF3.nonELL.persist\endcsname{0.0}
\expandafter\def\csname cvn@h.persuade.HF3.nonELL.persist\endcsname{0}
\expandafter\def\csname cvd@h.persuade.HF3.nonELL.persist\endcsname{3{,}486}
\expandafter\def\csname cv@h.persuade.HF3.nonELL.ratio\endcsname{5.3}
\expandafter\def\csname cvlo@h.persuade.HF3.nonELL.ratio\endcsname{5.2}
\expandafter\def\csname cvhi@h.persuade.HF3.nonELL.ratio\endcsname{5.5}
\expandafter\def\csname cv@h.persuade.HF3.p\endcsname{<0.0001}
\expandafter\def\csname cv@h.persuade.HF3.per10k\endcsname{89}
\expandafter\def\csname cvd@h.persuade.HF3.per10k\endcsname{25{,}993}
\expandafter\def\csname cv@h.persuade.HF3.persist\endcsname{0.0}
\expandafter\def\csname cvn@h.persuade.HF3.persist\endcsname{0}
\expandafter\def\csname cvd@h.persuade.HF3.persist\endcsname{4{,}004}
\expandafter\def\csname cv@h.persuade.HF3.ratio\endcsname{5.3}
\expandafter\def\csname cvlo@h.persuade.HF3.ratio\endcsname{5.1}
\expandafter\def\csname cvhi@h.persuade.HF3.ratio\endcsname{5.4}
\expandafter\def\csname cv@h.persuade.HF3fix.def\endcsname{0.20}
\expandafter\def\csname cvn@h.persuade.HF3fix.def\endcsname{51}
\expandafter\def\csname cvd@h.persuade.HF3fix.def\endcsname{25{,}993}
\expandafter\def\csname cv@h.persuade.HF3fix.ka\endcsname{0.14}
\expandafter\def\csname cvd@h.persuade.HF3fix.ka\endcsname{25{,}993}
\expandafter\def\csname cvlo@h.persuade.HF3fix.ka\endcsname{0.13}
\expandafter\def\csname cvhi@h.persuade.HF3fix.ka\endcsname{0.15}
\expandafter\def\csname cv@h.persuade.HF3fix.nominal\endcsname{0.13}
\expandafter\def\csname cv@h.persuade.HF3fix.ratio\endcsname{0.83}
\expandafter\def\csname cvlo@h.persuade.HF3fix.ratio\endcsname{0.77}
\expandafter\def\csname cvhi@h.persuade.HF3fix.ratio\endcsname{0.89}
\expandafter\def\csname cv@h.persuade.KGWX4.ELL.anykey\endcsname{6.5}
\expandafter\def\csname cvn@h.persuade.KGWX4.ELL.anykey\endcsname{146}
\expandafter\def\csname cvd@h.persuade.KGWX4.ELL.anykey\endcsname{2{,}244}
\expandafter\def\csname cv@h.persuade.KGWX4.ELL.class30\endcsname{9.7}
\expandafter\def\csname cv@h.persuade.KGWX4.ELL.def\endcsname{0.04}
\expandafter\def\csname cvn@h.persuade.KGWX4.ELL.def\endcsname{1}
\expandafter\def\csname cvd@h.persuade.KGWX4.ELL.def\endcsname{2{,}244}
\expandafter\def\csname cv@h.persuade.KGWX4.ELL.ka\endcsname{0.34}
\expandafter\def\csname cvd@h.persuade.KGWX4.ELL.ka\endcsname{2{,}244}
\expandafter\def\csname cvlo@h.persuade.KGWX4.ELL.ka\endcsname{0.29}
\expandafter\def\csname cvhi@h.persuade.KGWX4.ELL.ka\endcsname{0.40}
\expandafter\def\csname cv@h.persuade.KGWX4.ELL.keys\endcsname{20}
\expandafter\def\csname cv@h.persuade.KGWX4.ELL.n\endcsname{2{,}244}
\expandafter\def\csname cv@h.persuade.KGWX4.ELL.p\endcsname{<0.0001}
\expandafter\def\csname cv@h.persuade.KGWX4.ELL.per10k\endcsname{34}
\expandafter\def\csname cvd@h.persuade.KGWX4.ELL.per10k\endcsname{2{,}244}
\expandafter\def\csname cv@h.persuade.KGWX4.ELL.persist\endcsname{0.0}
\expandafter\def\csname cvn@h.persuade.KGWX4.ELL.persist\endcsname{0}
\expandafter\def\csname cvd@h.persuade.KGWX4.ELL.persist\endcsname{146}
\expandafter\def\csname cv@h.persuade.KGWX4.ELL.ratio\endcsname{62.4}
\expandafter\def\csname cvlo@h.persuade.KGWX4.ELL.ratio\endcsname{52.4}
\expandafter\def\csname cvhi@h.persuade.KGWX4.ELL.ratio\endcsname{73.0}
\expandafter\def\csname cv@h.persuade.KGWX4.anykey\endcsname{9.7}
\expandafter\def\csname cvn@h.persuade.KGWX4.anykey\endcsname{2{,}525}
\expandafter\def\csname cvd@h.persuade.KGWX4.anykey\endcsname{25{,}993}
\expandafter\def\csname cv@h.persuade.KGWX4.class30\endcsname{14.6}
\expandafter\def\csname cv@h.persuade.KGWX4.def\endcsname{0.04}
\expandafter\def\csname cvn@h.persuade.KGWX4.def\endcsname{10}
\expandafter\def\csname cvd@h.persuade.KGWX4.def\endcsname{25{,}993}
\expandafter\def\csname cv@h.persuade.KGWX4.disp.diff\endcsname{$-$0.19}
\expandafter\def\csname cvlo@h.persuade.KGWX4.disp.diff\endcsname{$-$0.25}
\expandafter\def\csname cvhi@h.persuade.KGWX4.disp.diff\endcsname{$-$0.13}
\expandafter\def\csname cv@h.persuade.KGWX4.disp.ellstd\endcsname{0.34}
\expandafter\def\csname cv@h.persuade.KGWX4.disp.p\endcsname{<0.0001}
\expandafter\def\csname cv@h.persuade.KGWX4.disp.ratio\endcsname{0.64}
\expandafter\def\csname cvlo@h.persuade.KGWX4.disp.ratio\endcsname{0.54}
\expandafter\def\csname cvhi@h.persuade.KGWX4.disp.ratio\endcsname{0.75}
\expandafter\def\csname cv@h.persuade.KGWX4.ka\endcsname{0.52}
\expandafter\def\csname cvd@h.persuade.KGWX4.ka\endcsname{25{,}993}
\expandafter\def\csname cvlo@h.persuade.KGWX4.ka\endcsname{0.50}
\expandafter\def\csname cvhi@h.persuade.KGWX4.ka\endcsname{0.54}
\expandafter\def\csname cv@h.persuade.KGWX4.keys\endcsname{20}
\expandafter\def\csname cv@h.persuade.KGWX4.n\endcsname{25{,}993}
\expandafter\def\csname cv@h.persuade.KGWX4.nominal\endcsname{0.0032}
\expandafter\def\csname cv@h.persuade.KGWX4.nonELL.anykey\endcsname{9.8}
\expandafter\def\csname cvn@h.persuade.KGWX4.nonELL.anykey\endcsname{2{,}210}
\expandafter\def\csname cvd@h.persuade.KGWX4.nonELL.anykey\endcsname{22{,}451}
\expandafter\def\csname cv@h.persuade.KGWX4.nonELL.class30\endcsname{14.8}
\expandafter\def\csname cv@h.persuade.KGWX4.nonELL.def\endcsname{0.04}
\expandafter\def\csname cvn@h.persuade.KGWX4.nonELL.def\endcsname{9}
\expandafter\def\csname cvd@h.persuade.KGWX4.nonELL.def\endcsname{22{,}451}
\expandafter\def\csname cv@h.persuade.KGWX4.nonELL.ka\endcsname{0.53}
\expandafter\def\csname cvd@h.persuade.KGWX4.nonELL.ka\endcsname{22{,}451}
\expandafter\def\csname cvlo@h.persuade.KGWX4.nonELL.ka\endcsname{0.51}
\expandafter\def\csname cvhi@h.persuade.KGWX4.nonELL.ka\endcsname{0.55}
\expandafter\def\csname cv@h.persuade.KGWX4.nonELL.keys\endcsname{20}
\expandafter\def\csname cv@h.persuade.KGWX4.nonELL.n\endcsname{22{,}451}
\expandafter\def\csname cv@h.persuade.KGWX4.nonELL.p\endcsname{<0.0001}
\expandafter\def\csname cv@h.persuade.KGWX4.nonELL.per10k\endcsname{53}
\expandafter\def\csname cvd@h.persuade.KGWX4.nonELL.per10k\endcsname{22{,}451}
\expandafter\def\csname cv@h.persuade.KGWX4.nonELL.persist\endcsname{0.0}
\expandafter\def\csname cvn@h.persuade.KGWX4.nonELL.persist\endcsname{0}
\expandafter\def\csname cvd@h.persuade.KGWX4.nonELL.persist\endcsname{2{,}210}
\expandafter\def\csname cv@h.persuade.KGWX4.nonELL.ratio\endcsname{99.7}
\expandafter\def\csname cvlo@h.persuade.KGWX4.nonELL.ratio\endcsname{95.6}
\expandafter\def\csname cvhi@h.persuade.KGWX4.nonELL.ratio\endcsname{104}
\expandafter\def\csname cv@h.persuade.KGWX4.p\endcsname{<0.0001}
\expandafter\def\csname cv@h.persuade.KGWX4.per10k\endcsname{52}
\expandafter\def\csname cvd@h.persuade.KGWX4.per10k\endcsname{25{,}993}
\expandafter\def\csname cv@h.persuade.KGWX4.persist\endcsname{0.0}
\expandafter\def\csname cvn@h.persuade.KGWX4.persist\endcsname{0}
\expandafter\def\csname cvd@h.persuade.KGWX4.persist\endcsname{2{,}525}
\expandafter\def\csname cv@h.persuade.KGWX4.ratio\endcsname{98.0}
\expandafter\def\csname cvlo@h.persuade.KGWX4.ratio\endcsname{94.2}
\expandafter\def\csname cvhi@h.persuade.KGWX4.ratio\endcsname{102}
\expandafter\def\csname cv@h.persuade.KGWX4nd.ELL.anykey\endcsname{8.8}
\expandafter\def\csname cvn@h.persuade.KGWX4nd.ELL.anykey\endcsname{198}
\expandafter\def\csname cvd@h.persuade.KGWX4nd.ELL.anykey\endcsname{2{,}244}
\expandafter\def\csname cv@h.persuade.KGWX4nd.ELL.class30\endcsname{13.1}
\expandafter\def\csname cv@h.persuade.KGWX4nd.ELL.def\endcsname{0.04}
\expandafter\def\csname cvn@h.persuade.KGWX4nd.ELL.def\endcsname{1}
\expandafter\def\csname cvd@h.persuade.KGWX4nd.ELL.def\endcsname{2{,}244}
\expandafter\def\csname cv@h.persuade.KGWX4nd.ELL.ka\endcsname{0.47}
\expandafter\def\csname cvd@h.persuade.KGWX4nd.ELL.ka\endcsname{2{,}244}
\expandafter\def\csname cvlo@h.persuade.KGWX4nd.ELL.ka\endcsname{0.40}
\expandafter\def\csname cvhi@h.persuade.KGWX4nd.ELL.ka\endcsname{0.53}
\expandafter\def\csname cv@h.persuade.KGWX4nd.ELL.keys\endcsname{20}
\expandafter\def\csname cv@h.persuade.KGWX4nd.ELL.n\endcsname{2{,}244}
\expandafter\def\csname cv@h.persuade.KGWX4nd.ELL.p\endcsname{<0.0001}
\expandafter\def\csname cv@h.persuade.KGWX4nd.ELL.per10k\endcsname{47}
\expandafter\def\csname cvd@h.persuade.KGWX4nd.ELL.per10k\endcsname{2{,}244}
\expandafter\def\csname cv@h.persuade.KGWX4nd.ELL.persist\endcsname{0.0}
\expandafter\def\csname cvn@h.persuade.KGWX4nd.ELL.persist\endcsname{0}
\expandafter\def\csname cvd@h.persuade.KGWX4nd.ELL.persist\endcsname{198}
\expandafter\def\csname cv@h.persuade.KGWX4nd.ELL.ratio\endcsname{85.2}
\expandafter\def\csname cvlo@h.persuade.KGWX4nd.ELL.ratio\endcsname{73.8}
\expandafter\def\csname cvhi@h.persuade.KGWX4nd.ELL.ratio\endcsname{97.1}
\expandafter\def\csname cv@h.persuade.KGWX4nd.anykey\endcsname{12.6}
\expandafter\def\csname cvn@h.persuade.KGWX4nd.anykey\endcsname{3{,}273}
\expandafter\def\csname cvd@h.persuade.KGWX4nd.anykey\endcsname{25{,}993}
\expandafter\def\csname cv@h.persuade.KGWX4nd.class30\endcsname{19.0}
\expandafter\def\csname cv@h.persuade.KGWX4nd.def\endcsname{0.05}
\expandafter\def\csname cvn@h.persuade.KGWX4nd.def\endcsname{12}
\expandafter\def\csname cvd@h.persuade.KGWX4nd.def\endcsname{25{,}993}
\expandafter\def\csname cv@h.persuade.KGWX4nd.disp.diff\endcsname{$-$0.24}
\expandafter\def\csname cvlo@h.persuade.KGWX4nd.disp.diff\endcsname{$-$0.31}
\expandafter\def\csname cvhi@h.persuade.KGWX4nd.disp.diff\endcsname{$-$0.17}
\expandafter\def\csname cv@h.persuade.KGWX4nd.disp.ellstd\endcsname{0.49}
\expandafter\def\csname cv@h.persuade.KGWX4nd.disp.p\endcsname{<0.0001}
\expandafter\def\csname cv@h.persuade.KGWX4nd.disp.ratio\endcsname{0.66}
\expandafter\def\csname cvlo@h.persuade.KGWX4nd.disp.ratio\endcsname{0.57}
\expandafter\def\csname cvhi@h.persuade.KGWX4nd.disp.ratio\endcsname{0.76}
\expandafter\def\csname cv@h.persuade.KGWX4nd.ka\endcsname{0.70}
\expandafter\def\csname cvd@h.persuade.KGWX4nd.ka\endcsname{25{,}993}
\expandafter\def\csname cvlo@h.persuade.KGWX4nd.ka\endcsname{0.67}
\expandafter\def\csname cvhi@h.persuade.KGWX4nd.ka\endcsname{0.72}
\expandafter\def\csname cv@h.persuade.KGWX4nd.keys\endcsname{20}
\expandafter\def\csname cv@h.persuade.KGWX4nd.n\endcsname{25{,}993}
\expandafter\def\csname cv@h.persuade.KGWX4nd.nominal\endcsname{0.0032}
\expandafter\def\csname cv@h.persuade.KGWX4nd.nonELL.anykey\endcsname{12.7}
\expandafter\def\csname cvn@h.persuade.KGWX4nd.nonELL.anykey\endcsname{2{,}854}
\expandafter\def\csname cvd@h.persuade.KGWX4nd.nonELL.anykey\endcsname{22{,}451}
\expandafter\def\csname cv@h.persuade.KGWX4nd.nonELL.class30\endcsname{19.2}
\expandafter\def\csname cv@h.persuade.KGWX4nd.nonELL.def\endcsname{0.04}
\expandafter\def\csname cvn@h.persuade.KGWX4nd.nonELL.def\endcsname{10}
\expandafter\def\csname cvd@h.persuade.KGWX4nd.nonELL.def\endcsname{22{,}451}
\expandafter\def\csname cv@h.persuade.KGWX4nd.nonELL.ka\endcsname{0.71}
\expandafter\def\csname cvd@h.persuade.KGWX4nd.nonELL.ka\endcsname{22{,}451}
\expandafter\def\csname cvlo@h.persuade.KGWX4nd.nonELL.ka\endcsname{0.68}
\expandafter\def\csname cvhi@h.persuade.KGWX4nd.nonELL.ka\endcsname{0.73}
\expandafter\def\csname cv@h.persuade.KGWX4nd.nonELL.keys\endcsname{20}
\expandafter\def\csname cv@h.persuade.KGWX4nd.nonELL.n\endcsname{22{,}451}
\expandafter\def\csname cv@h.persuade.KGWX4nd.nonELL.p\endcsname{<0.0001}
\expandafter\def\csname cv@h.persuade.KGWX4nd.nonELL.per10k\endcsname{71}
\expandafter\def\csname cvd@h.persuade.KGWX4nd.nonELL.per10k\endcsname{22{,}451}
\expandafter\def\csname cv@h.persuade.KGWX4nd.nonELL.persist\endcsname{0.0}
\expandafter\def\csname cvn@h.persuade.KGWX4nd.nonELL.persist\endcsname{0}
\expandafter\def\csname cvd@h.persuade.KGWX4nd.nonELL.persist\endcsname{2{,}854}
\expandafter\def\csname cv@h.persuade.KGWX4nd.nonELL.ratio\endcsname{133}
\expandafter\def\csname cvlo@h.persuade.KGWX4nd.nonELL.ratio\endcsname{129}
\expandafter\def\csname cvhi@h.persuade.KGWX4nd.nonELL.ratio\endcsname{138}
\expandafter\def\csname cv@h.persuade.KGWX4nd.p\endcsname{<0.0001}
\expandafter\def\csname cv@h.persuade.KGWX4nd.per10k\endcsname{70}
\expandafter\def\csname cvd@h.persuade.KGWX4nd.per10k\endcsname{25{,}993}
\expandafter\def\csname cv@h.persuade.KGWX4nd.persist\endcsname{0.0}
\expandafter\def\csname cvn@h.persuade.KGWX4nd.persist\endcsname{0}
\expandafter\def\csname cvd@h.persuade.KGWX4nd.persist\endcsname{3{,}273}
\expandafter\def\csname cv@h.persuade.KGWX4nd.ratio\endcsname{132}
\expandafter\def\csname cvlo@h.persuade.KGWX4nd.ratio\endcsname{127}
\expandafter\def\csname cvhi@h.persuade.KGWX4nd.ratio\endcsname{136}
\expandafter\def\csname cv@h.persuade.MLEXP.ELL.anykey\endcsname{0.04}
\expandafter\def\csname cvn@h.persuade.MLEXP.ELL.anykey\endcsname{1}
\expandafter\def\csname cvd@h.persuade.MLEXP.ELL.anykey\endcsname{2{,}244}
\expandafter\def\csname cv@h.persuade.MLEXP.ELL.class30\endcsname{0.27}
\expandafter\def\csname cv@h.persuade.MLEXP.ELL.def\endcsname{0.0}
\expandafter\def\csname cvn@h.persuade.MLEXP.ELL.def\endcsname{0}
\expandafter\def\csname cvd@h.persuade.MLEXP.ELL.def\endcsname{2{,}244}
\expandafter\def\csname cv@h.persuade.MLEXP.ELL.ka\endcsname{0.0089}
\expandafter\def\csname cvd@h.persuade.MLEXP.ELL.ka\endcsname{2{,}244}
\expandafter\def\csname cvlo@h.persuade.MLEXP.ELL.ka\endcsname{0}
\expandafter\def\csname cvhi@h.persuade.MLEXP.ELL.ka\endcsname{0.027}
\expandafter\def\csname cv@h.persuade.MLEXP.ELL.keys\endcsname{5}
\expandafter\def\csname cv@h.persuade.MLEXP.ELL.n\endcsname{2{,}244}
\expandafter\def\csname cv@h.persuade.MLEXP.ELL.p\endcsname{0.74}
\expandafter\def\csname cv@h.persuade.MLEXP.ELL.per10k\endcsname{1}
\expandafter\def\csname cvd@h.persuade.MLEXP.ELL.per10k\endcsname{2{,}244}
\expandafter\def\csname cv@h.persuade.MLEXP.ELL.persist\endcsname{0.0}
\expandafter\def\csname cvn@h.persuade.MLEXP.ELL.persist\endcsname{0}
\expandafter\def\csname cvd@h.persuade.MLEXP.ELL.persist\endcsname{1}
\expandafter\def\csname cv@h.persuade.MLEXP.ELL.ratio\endcsname{0.89}
\expandafter\def\csname cvlo@h.persuade.MLEXP.ELL.ratio\endcsname{0}
\expandafter\def\csname cvhi@h.persuade.MLEXP.ELL.ratio\endcsname{2.7}
\expandafter\def\csname cv@h.persuade.MLEXP.anykey\endcsname{0.08}
\expandafter\def\csname cvn@h.persuade.MLEXP.anykey\endcsname{20}
\expandafter\def\csname cvd@h.persuade.MLEXP.anykey\endcsname{25{,}993}
\expandafter\def\csname cv@h.persuade.MLEXP.class30\endcsname{0.46}
\expandafter\def\csname cv@h.persuade.MLEXP.def\endcsname{0.02}
\expandafter\def\csname cvn@h.persuade.MLEXP.def\endcsname{4}
\expandafter\def\csname cvd@h.persuade.MLEXP.def\endcsname{25{,}993}
\expandafter\def\csname cv@h.persuade.MLEXP.disp.diff\endcsname{$-$0.0071}
\expandafter\def\csname cvlo@h.persuade.MLEXP.disp.diff\endcsname{$-$0.022}
\expandafter\def\csname cvhi@h.persuade.MLEXP.disp.diff\endcsname{0.014}
\expandafter\def\csname cv@h.persuade.MLEXP.disp.ellstd\endcsname{0.0029}
\expandafter\def\csname cv@h.persuade.MLEXP.disp.p\endcsname{0.44}
\expandafter\def\csname cv@h.persuade.MLEXP.disp.ratio\endcsname{0.56}
\expandafter\def\csname cvlo@h.persuade.MLEXP.disp.ratio\endcsname{0}
\expandafter\def\csname cvhi@h.persuade.MLEXP.disp.ratio\endcsname{2.1}
\expandafter\def\csname cv@h.persuade.MLEXP.ka\endcsname{0.015}
\expandafter\def\csname cvd@h.persuade.MLEXP.ka\endcsname{25{,}993}
\expandafter\def\csname cvlo@h.persuade.MLEXP.ka\endcsname{0.0092}
\expandafter\def\csname cvhi@h.persuade.MLEXP.ka\endcsname{0.022}
\expandafter\def\csname cv@h.persuade.MLEXP.keys\endcsname{5}
\expandafter\def\csname cv@h.persuade.MLEXP.n\endcsname{25{,}993}
\expandafter\def\csname cv@h.persuade.MLEXP.nominal\endcsname{0.010}
\expandafter\def\csname cv@h.persuade.MLEXP.nonELL.anykey\endcsname{0.08}
\expandafter\def\csname cvn@h.persuade.MLEXP.nonELL.anykey\endcsname{18}
\expandafter\def\csname cvd@h.persuade.MLEXP.nonELL.anykey\endcsname{22{,}451}
\expandafter\def\csname cv@h.persuade.MLEXP.nonELL.class30\endcsname{0.48}
\expandafter\def\csname cv@h.persuade.MLEXP.nonELL.def\endcsname{0.02}
\expandafter\def\csname cvn@h.persuade.MLEXP.nonELL.def\endcsname{4}
\expandafter\def\csname cvd@h.persuade.MLEXP.nonELL.def\endcsname{22{,}451}
\expandafter\def\csname cv@h.persuade.MLEXP.nonELL.ka\endcsname{0.016}
\expandafter\def\csname cvd@h.persuade.MLEXP.nonELL.ka\endcsname{22{,}451}
\expandafter\def\csname cvlo@h.persuade.MLEXP.nonELL.ka\endcsname{0.0089}
\expandafter\def\csname cvhi@h.persuade.MLEXP.nonELL.ka\endcsname{0.024}
\expandafter\def\csname cv@h.persuade.MLEXP.nonELL.keys\endcsname{5}
\expandafter\def\csname cv@h.persuade.MLEXP.nonELL.n\endcsname{22{,}451}
\expandafter\def\csname cv@h.persuade.MLEXP.nonELL.p\endcsname{0.055}
\expandafter\def\csname cv@h.persuade.MLEXP.nonELL.per10k\endcsname{2}
\expandafter\def\csname cvd@h.persuade.MLEXP.nonELL.per10k\endcsname{22{,}451}
\expandafter\def\csname cv@h.persuade.MLEXP.nonELL.persist\endcsname{0.0}
\expandafter\def\csname cvn@h.persuade.MLEXP.nonELL.persist\endcsname{0}
\expandafter\def\csname cvd@h.persuade.MLEXP.nonELL.persist\endcsname{18}
\expandafter\def\csname cv@h.persuade.MLEXP.nonELL.ratio\endcsname{1.6}
\expandafter\def\csname cvlo@h.persuade.MLEXP.nonELL.ratio\endcsname{0.89}
\expandafter\def\csname cvhi@h.persuade.MLEXP.nonELL.ratio\endcsname{2.4}
\expandafter\def\csname cv@h.persuade.MLEXP.p\endcsname{0.036}
\expandafter\def\csname cv@h.persuade.MLEXP.per10k\endcsname{2}
\expandafter\def\csname cvd@h.persuade.MLEXP.per10k\endcsname{25{,}993}
\expandafter\def\csname cv@h.persuade.MLEXP.persist\endcsname{0.0}
\expandafter\def\csname cvn@h.persuade.MLEXP.persist\endcsname{0}
\expandafter\def\csname cvd@h.persuade.MLEXP.persist\endcsname{20}
\expandafter\def\csname cv@h.persuade.MLEXP.ratio\endcsname{1.5}
\expandafter\def\csname cvlo@h.persuade.MLEXP.ratio\endcsname{0.92}
\expandafter\def\csname cvhi@h.persuade.MLEXP.ratio\endcsname{2.2}
\expandafter\def\csname cv@h.persuade.MLKGW4.ELL.anykey\endcsname{1.6}
\expandafter\def\csname cvn@h.persuade.MLKGW4.ELL.anykey\endcsname{37}
\expandafter\def\csname cvd@h.persuade.MLKGW4.ELL.anykey\endcsname{2{,}244}
\expandafter\def\csname cv@h.persuade.MLKGW4.ELL.class30\endcsname{2.5}
\expandafter\def\csname cv@h.persuade.MLKGW4.ELL.def\endcsname{0.22}
\expandafter\def\csname cvn@h.persuade.MLKGW4.ELL.def\endcsname{5}
\expandafter\def\csname cvd@h.persuade.MLKGW4.ELL.def\endcsname{2{,}244}
\expandafter\def\csname cv@h.persuade.MLKGW4.ELL.ka\endcsname{0.085}
\expandafter\def\csname cvd@h.persuade.MLKGW4.ELL.ka\endcsname{2{,}244}
\expandafter\def\csname cvlo@h.persuade.MLKGW4.ELL.ka\endcsname{0.058}
\expandafter\def\csname cvhi@h.persuade.MLKGW4.ELL.ka\endcsname{0.11}
\expandafter\def\csname cv@h.persuade.MLKGW4.ELL.keys\endcsname{20}
\expandafter\def\csname cv@h.persuade.MLKGW4.ELL.n\endcsname{2{,}244}
\expandafter\def\csname cv@h.persuade.MLKGW4.ELL.p\endcsname{<0.0001}
\expandafter\def\csname cv@h.persuade.MLKGW4.ELL.per10k\endcsname{8}
\expandafter\def\csname cvd@h.persuade.MLKGW4.ELL.per10k\endcsname{2{,}244}
\expandafter\def\csname cv@h.persuade.MLKGW4.ELL.persist\endcsname{0.0}
\expandafter\def\csname cvn@h.persuade.MLKGW4.ELL.persist\endcsname{0}
\expandafter\def\csname cvd@h.persuade.MLKGW4.ELL.persist\endcsname{37}
\expandafter\def\csname cv@h.persuade.MLKGW4.ELL.ratio\endcsname{28.0}
\expandafter\def\csname cvlo@h.persuade.MLKGW4.ELL.ratio\endcsname{19.2}
\expandafter\def\csname cvhi@h.persuade.MLKGW4.ELL.ratio\endcsname{37.6}
\expandafter\def\csname cv@h.persuade.MLKGW4.anykey\endcsname{1.2}
\expandafter\def\csname cvn@h.persuade.MLKGW4.anykey\endcsname{306}
\expandafter\def\csname cvd@h.persuade.MLKGW4.anykey\endcsname{25{,}993}
\expandafter\def\csname cv@h.persuade.MLKGW4.class30\endcsname{1.9}
\expandafter\def\csname cv@h.persuade.MLKGW4.def\endcsname{0.07}
\expandafter\def\csname cvn@h.persuade.MLKGW4.def\endcsname{19}
\expandafter\def\csname cvd@h.persuade.MLKGW4.def\endcsname{25{,}993}
\expandafter\def\csname cv@h.persuade.MLKGW4.disp.diff\endcsname{0.027}
\expandafter\def\csname cvlo@h.persuade.MLKGW4.disp.diff\endcsname{$-$0.00086}
\expandafter\def\csname cvhi@h.persuade.MLKGW4.disp.diff\endcsname{0.056}
\expandafter\def\csname cv@h.persuade.MLKGW4.disp.ellstd\endcsname{0.071}
\expandafter\def\csname cv@h.persuade.MLKGW4.disp.p\endcsname{0.058}
\expandafter\def\csname cv@h.persuade.MLKGW4.disp.ratio\endcsname{1.5}
\expandafter\def\csname cvlo@h.persuade.MLKGW4.disp.ratio\endcsname{0.99}
\expandafter\def\csname cvhi@h.persuade.MLKGW4.disp.ratio\endcsname{2.0}
\expandafter\def\csname cv@h.persuade.MLKGW4.ka\endcsname{0.063}
\expandafter\def\csname cvd@h.persuade.MLKGW4.ka\endcsname{25{,}993}
\expandafter\def\csname cvlo@h.persuade.MLKGW4.ka\endcsname{0.055}
\expandafter\def\csname cvhi@h.persuade.MLKGW4.ka\endcsname{0.070}
\expandafter\def\csname cv@h.persuade.MLKGW4.keys\endcsname{20}
\expandafter\def\csname cv@h.persuade.MLKGW4.n\endcsname{25{,}993}
\expandafter\def\csname cv@h.persuade.MLKGW4.nominal\endcsname{0.0032}
\expandafter\def\csname cv@h.persuade.MLKGW4.nonELL.anykey\endcsname{1.1}
\expandafter\def\csname cvn@h.persuade.MLKGW4.nonELL.anykey\endcsname{242}
\expandafter\def\csname cvd@h.persuade.MLKGW4.nonELL.anykey\endcsname{22{,}451}
\expandafter\def\csname cv@h.persuade.MLKGW4.nonELL.class30\endcsname{1.7}
\expandafter\def\csname cv@h.persuade.MLKGW4.nonELL.def\endcsname{0.06}
\expandafter\def\csname cvn@h.persuade.MLKGW4.nonELL.def\endcsname{14}
\expandafter\def\csname cvd@h.persuade.MLKGW4.nonELL.def\endcsname{22{,}451}
\expandafter\def\csname cv@h.persuade.MLKGW4.nonELL.ka\endcsname{0.058}
\expandafter\def\csname cvd@h.persuade.MLKGW4.nonELL.ka\endcsname{22{,}451}
\expandafter\def\csname cvlo@h.persuade.MLKGW4.nonELL.ka\endcsname{0.050}
\expandafter\def\csname cvhi@h.persuade.MLKGW4.nonELL.ka\endcsname{0.066}
\expandafter\def\csname cv@h.persuade.MLKGW4.nonELL.keys\endcsname{20}
\expandafter\def\csname cv@h.persuade.MLKGW4.nonELL.n\endcsname{22{,}451}
\expandafter\def\csname cv@h.persuade.MLKGW4.nonELL.p\endcsname{<0.0001}
\expandafter\def\csname cv@h.persuade.MLKGW4.nonELL.per10k\endcsname{6}
\expandafter\def\csname cvd@h.persuade.MLKGW4.nonELL.per10k\endcsname{22{,}451}
\expandafter\def\csname cv@h.persuade.MLKGW4.nonELL.persist\endcsname{0.0}
\expandafter\def\csname cvn@h.persuade.MLKGW4.nonELL.persist\endcsname{0}
\expandafter\def\csname cvd@h.persuade.MLKGW4.nonELL.persist\endcsname{242}
\expandafter\def\csname cv@h.persuade.MLKGW4.nonELL.ratio\endcsname{19.1}
\expandafter\def\csname cvlo@h.persuade.MLKGW4.nonELL.ratio\endcsname{16.6}
\expandafter\def\csname cvhi@h.persuade.MLKGW4.nonELL.ratio\endcsname{21.7}
\expandafter\def\csname cv@h.persuade.MLKGW4.p\endcsname{<0.0001}
\expandafter\def\csname cv@h.persuade.MLKGW4.per10k\endcsname{6}
\expandafter\def\csname cvd@h.persuade.MLKGW4.per10k\endcsname{25{,}993}
\expandafter\def\csname cv@h.persuade.MLKGW4.persist\endcsname{0.0}
\expandafter\def\csname cvn@h.persuade.MLKGW4.persist\endcsname{0}
\expandafter\def\csname cvd@h.persuade.MLKGW4.persist\endcsname{306}
\expandafter\def\csname cv@h.persuade.MLKGW4.ratio\endcsname{20.6}
\expandafter\def\csname cvlo@h.persuade.MLKGW4.ratio\endcsname{18.3}
\expandafter\def\csname cvhi@h.persuade.MLKGW4.ratio\endcsname{23.1}
\expandafter\def\csname cv@h.persuade.MLSYN.ELL.anykey\endcsname{0.36}
\expandafter\def\csname cvn@h.persuade.MLSYN.ELL.anykey\endcsname{8}
\expandafter\def\csname cvd@h.persuade.MLSYN.ELL.anykey\endcsname{2{,}244}
\expandafter\def\csname cv@h.persuade.MLSYN.ELL.class30\endcsname{0.53}
\expandafter\def\csname cv@h.persuade.MLSYN.ELL.def\endcsname{0.0}
\expandafter\def\csname cvn@h.persuade.MLSYN.ELL.def\endcsname{0}
\expandafter\def\csname cvd@h.persuade.MLSYN.ELL.def\endcsname{2{,}244}
\expandafter\def\csname cv@h.persuade.MLSYN.ELL.ka\endcsname{0.018}
\expandafter\def\csname cvd@h.persuade.MLSYN.ELL.ka\endcsname{2{,}244}
\expandafter\def\csname cvlo@h.persuade.MLSYN.ELL.ka\endcsname{0.0067}
\expandafter\def\csname cvhi@h.persuade.MLSYN.ELL.ka\endcsname{0.031}
\expandafter\def\csname cv@h.persuade.MLSYN.ELL.keys\endcsname{20}
\expandafter\def\csname cv@h.persuade.MLSYN.ELL.n\endcsname{2{,}244}
\expandafter\def\csname cv@h.persuade.MLSYN.ELL.p\endcsname{0.73}
\expandafter\def\csname cv@h.persuade.MLSYN.ELL.per10k\endcsname{2}
\expandafter\def\csname cvd@h.persuade.MLSYN.ELL.per10k\endcsname{2{,}244}
\expandafter\def\csname cv@h.persuade.MLSYN.ELL.persist\endcsname{0.0}
\expandafter\def\csname cvn@h.persuade.MLSYN.ELL.persist\endcsname{0}
\expandafter\def\csname cvd@h.persuade.MLSYN.ELL.persist\endcsname{8}
\expandafter\def\csname cv@h.persuade.MLSYN.ELL.ratio\endcsname{0.83}
\expandafter\def\csname cvlo@h.persuade.MLSYN.ELL.ratio\endcsname{0.31}
\expandafter\def\csname cvhi@h.persuade.MLSYN.ELL.ratio\endcsname{1.4}
\expandafter\def\csname cv@h.persuade.MLSYN.anykey\endcsname{0.24}
\expandafter\def\csname cvn@h.persuade.MLSYN.anykey\endcsname{63}
\expandafter\def\csname cvd@h.persuade.MLSYN.anykey\endcsname{25{,}993}
\expandafter\def\csname cv@h.persuade.MLSYN.class30\endcsname{0.37}
\expandafter\def\csname cv@h.persuade.MLSYN.def\endcsname{0.02}
\expandafter\def\csname cvn@h.persuade.MLSYN.def\endcsname{5}
\expandafter\def\csname cvd@h.persuade.MLSYN.def\endcsname{25{,}993}
\expandafter\def\csname cv@h.persuade.MLSYN.disp.diff\endcsname{0.0058}
\expandafter\def\csname cvlo@h.persuade.MLSYN.disp.diff\endcsname{$-$0.0060}
\expandafter\def\csname cvhi@h.persuade.MLSYN.disp.diff\endcsname{0.019}
\expandafter\def\csname cv@h.persuade.MLSYN.disp.ellstd\endcsname{0.011}
\expandafter\def\csname cv@h.persuade.MLSYN.disp.p\endcsname{0.37}
\expandafter\def\csname cv@h.persuade.MLSYN.disp.ratio\endcsname{1.5}
\expandafter\def\csname cvlo@h.persuade.MLSYN.disp.ratio\endcsname{0.54}
\expandafter\def\csname cvhi@h.persuade.MLSYN.disp.ratio\endcsname{2.8}
\expandafter\def\csname cv@h.persuade.MLSYN.ka\endcsname{0.012}
\expandafter\def\csname cvd@h.persuade.MLSYN.ka\endcsname{25{,}993}
\expandafter\def\csname cvlo@h.persuade.MLSYN.ka\endcsname{0.0094}
\expandafter\def\csname cvhi@h.persuade.MLSYN.ka\endcsname{0.016}
\expandafter\def\csname cv@h.persuade.MLSYN.keys\endcsname{20}
\expandafter\def\csname cv@h.persuade.MLSYN.n\endcsname{25{,}993}
\expandafter\def\csname cv@h.persuade.MLSYN.nonELL.anykey\endcsname{0.24}
\expandafter\def\csname cvn@h.persuade.MLSYN.nonELL.anykey\endcsname{53}
\expandafter\def\csname cvd@h.persuade.MLSYN.nonELL.anykey\endcsname{22{,}451}
\expandafter\def\csname cv@h.persuade.MLSYN.nonELL.class30\endcsname{0.36}
\expandafter\def\csname cv@h.persuade.MLSYN.nonELL.def\endcsname{0.02}
\expandafter\def\csname cvn@h.persuade.MLSYN.nonELL.def\endcsname{4}
\expandafter\def\csname cvd@h.persuade.MLSYN.nonELL.def\endcsname{22{,}451}
\expandafter\def\csname cv@h.persuade.MLSYN.nonELL.ka\endcsname{0.012}
\expandafter\def\csname cvd@h.persuade.MLSYN.nonELL.ka\endcsname{22{,}451}
\expandafter\def\csname cvlo@h.persuade.MLSYN.nonELL.ka\endcsname{0.0089}
\expandafter\def\csname cvhi@h.persuade.MLSYN.nonELL.ka\endcsname{0.015}
\expandafter\def\csname cv@h.persuade.MLSYN.nonELL.keys\endcsname{20}
\expandafter\def\csname cv@h.persuade.MLSYN.nonELL.n\endcsname{22{,}451}
\expandafter\def\csname cv@h.persuade.MLSYN.nonELL.p\endcsname{0.97}
\expandafter\def\csname cv@h.persuade.MLSYN.nonELL.per10k\endcsname{1}
\expandafter\def\csname cvd@h.persuade.MLSYN.nonELL.per10k\endcsname{22{,}451}
\expandafter\def\csname cv@h.persuade.MLSYN.nonELL.persist\endcsname{0.0}
\expandafter\def\csname cvn@h.persuade.MLSYN.nonELL.persist\endcsname{0}
\expandafter\def\csname cvd@h.persuade.MLSYN.nonELL.persist\endcsname{53}
\expandafter\def\csname cv@h.persuade.MLSYN.nonELL.ratio\endcsname{0.79}
\expandafter\def\csname cvlo@h.persuade.MLSYN.nonELL.ratio\endcsname{0.58}
\expandafter\def\csname cvhi@h.persuade.MLSYN.nonELL.ratio\endcsname{1.0}
\expandafter\def\csname cv@h.persuade.MLSYN.p\endcsname{0.97}
\expandafter\def\csname cv@h.persuade.MLSYN.per10k\endcsname{1}
\expandafter\def\csname cvd@h.persuade.MLSYN.per10k\endcsname{25{,}993}
\expandafter\def\csname cv@h.persuade.MLSYN.persist\endcsname{0.0}
\expandafter\def\csname cvn@h.persuade.MLSYN.persist\endcsname{0}
\expandafter\def\csname cvd@h.persuade.MLSYN.persist\endcsname{63}
\expandafter\def\csname cv@h.persuade.MLSYN.ratio\endcsname{0.79}
\expandafter\def\csname cvlo@h.persuade.MLSYN.ratio\endcsname{0.60}
\expandafter\def\csname cvhi@h.persuade.MLSYN.ratio\endcsname{1.0}
\expandafter\def\csname cv@h.persuade.MLUNI4.ELL.anykey\endcsname{51.6}
\expandafter\def\csname cvn@h.persuade.MLUNI4.ELL.anykey\endcsname{1{,}159}
\expandafter\def\csname cvd@h.persuade.MLUNI4.ELL.anykey\endcsname{2{,}244}
\expandafter\def\csname cv@h.persuade.MLUNI4.ELL.class30\endcsname{68.6}
\expandafter\def\csname cv@h.persuade.MLUNI4.ELL.def\endcsname{0.31}
\expandafter\def\csname cvn@h.persuade.MLUNI4.ELL.def\endcsname{7}
\expandafter\def\csname cvd@h.persuade.MLUNI4.ELL.def\endcsname{2{,}244}
\expandafter\def\csname cv@h.persuade.MLUNI4.ELL.ka\endcsname{3.8}
\expandafter\def\csname cvd@h.persuade.MLUNI4.ELL.ka\endcsname{2{,}244}
\expandafter\def\csname cvlo@h.persuade.MLUNI4.ELL.ka\endcsname{3.6}
\expandafter\def\csname cvhi@h.persuade.MLUNI4.ELL.ka\endcsname{4.0}
\expandafter\def\csname cv@h.persuade.MLUNI4.ELL.keys\endcsname{20}
\expandafter\def\csname cv@h.persuade.MLUNI4.ELL.n\endcsname{2{,}244}
\expandafter\def\csname cv@h.persuade.MLUNI4.ELL.p\endcsname{<0.0001}
\expandafter\def\csname cv@h.persuade.MLUNI4.ELL.per10k\endcsname{378}
\expandafter\def\csname cvd@h.persuade.MLUNI4.ELL.per10k\endcsname{2{,}244}
\expandafter\def\csname cv@h.persuade.MLUNI4.ELL.persist\endcsname{0.0}
\expandafter\def\csname cvn@h.persuade.MLUNI4.ELL.persist\endcsname{0}
\expandafter\def\csname cvd@h.persuade.MLUNI4.ELL.persist\endcsname{1{,}159}
\expandafter\def\csname cv@h.persuade.MLUNI4.ELL.ratio\endcsname{1{,}262}
\expandafter\def\csname cvlo@h.persuade.MLUNI4.ELL.ratio\endcsname{1{,}200}
\expandafter\def\csname cvhi@h.persuade.MLUNI4.ELL.ratio\endcsname{1{,}324}
\expandafter\def\csname cv@h.persuade.MLUNI4.anykey\endcsname{53.1}
\expandafter\def\csname cvn@h.persuade.MLUNI4.anykey\endcsname{13{,}802}
\expandafter\def\csname cvd@h.persuade.MLUNI4.anykey\endcsname{25{,}993}
\expandafter\def\csname cv@h.persuade.MLUNI4.class30\endcsname{72.4}
\expandafter\def\csname cv@h.persuade.MLUNI4.def\endcsname{0.49}
\expandafter\def\csname cvn@h.persuade.MLUNI4.def\endcsname{127}
\expandafter\def\csname cvd@h.persuade.MLUNI4.def\endcsname{25{,}993}
\expandafter\def\csname cv@h.persuade.MLUNI4.disp.diff\endcsname{$-$0.47}
\expandafter\def\csname cvlo@h.persuade.MLUNI4.disp.diff\endcsname{$-$0.67}
\expandafter\def\csname cvhi@h.persuade.MLUNI4.disp.diff\endcsname{$-$0.27}
\expandafter\def\csname cv@h.persuade.MLUNI4.disp.ellstd\endcsname{3.4}
\expandafter\def\csname cv@h.persuade.MLUNI4.disp.p\endcsname{<0.0001}
\expandafter\def\csname cv@h.persuade.MLUNI4.disp.ratio\endcsname{0.89}
\expandafter\def\csname cvlo@h.persuade.MLUNI4.disp.ratio\endcsname{0.84}
\expandafter\def\csname cvhi@h.persuade.MLUNI4.disp.ratio\endcsname{0.94}
\expandafter\def\csname cv@h.persuade.MLUNI4.ka\endcsname{4.2}
\expandafter\def\csname cvd@h.persuade.MLUNI4.ka\endcsname{25{,}993}
\expandafter\def\csname cvlo@h.persuade.MLUNI4.ka\endcsname{4.1}
\expandafter\def\csname cvhi@h.persuade.MLUNI4.ka\endcsname{4.3}
\expandafter\def\csname cv@h.persuade.MLUNI4.keys\endcsname{20}
\expandafter\def\csname cv@h.persuade.MLUNI4.n\endcsname{25{,}993}
\expandafter\def\csname cv@h.persuade.MLUNI4.nominal\endcsname{0.0032}
\expandafter\def\csname cv@h.persuade.MLUNI4.nonELL.anykey\endcsname{53.1}
\expandafter\def\csname cvn@h.persuade.MLUNI4.nonELL.anykey\endcsname{11{,}921}
\expandafter\def\csname cvd@h.persuade.MLUNI4.nonELL.anykey\endcsname{22{,}451}
\expandafter\def\csname cv@h.persuade.MLUNI4.nonELL.class30\endcsname{72.9}
\expandafter\def\csname cv@h.persuade.MLUNI4.nonELL.def\endcsname{0.51}
\expandafter\def\csname cvn@h.persuade.MLUNI4.nonELL.def\endcsname{115}
\expandafter\def\csname cvd@h.persuade.MLUNI4.nonELL.def\endcsname{22{,}451}
\expandafter\def\csname cv@h.persuade.MLUNI4.nonELL.ka\endcsname{4.3}
\expandafter\def\csname cvd@h.persuade.MLUNI4.nonELL.ka\endcsname{22{,}451}
\expandafter\def\csname cvlo@h.persuade.MLUNI4.nonELL.ka\endcsname{4.2}
\expandafter\def\csname cvhi@h.persuade.MLUNI4.nonELL.ka\endcsname{4.3}
\expandafter\def\csname cv@h.persuade.MLUNI4.nonELL.keys\endcsname{20}
\expandafter\def\csname cv@h.persuade.MLUNI4.nonELL.n\endcsname{22{,}451}
\expandafter\def\csname cv@h.persuade.MLUNI4.nonELL.p\endcsname{<0.0001}
\expandafter\def\csname cv@h.persuade.MLUNI4.nonELL.per10k\endcsname{426}
\expandafter\def\csname cvd@h.persuade.MLUNI4.nonELL.per10k\endcsname{22{,}451}
\expandafter\def\csname cv@h.persuade.MLUNI4.nonELL.persist\endcsname{0.03}
\expandafter\def\csname cvn@h.persuade.MLUNI4.nonELL.persist\endcsname{4}
\expandafter\def\csname cvd@h.persuade.MLUNI4.nonELL.persist\endcsname{11{,}921}
\expandafter\def\csname cv@h.persuade.MLUNI4.nonELL.ratio\endcsname{1{,}410}
\expandafter\def\csname cvlo@h.persuade.MLUNI4.nonELL.ratio\endcsname{1{,}388}
\expandafter\def\csname cvhi@h.persuade.MLUNI4.nonELL.ratio\endcsname{1{,}432}
\expandafter\def\csname cv@h.persuade.MLUNI4.p\endcsname{<0.0001}
\expandafter\def\csname cv@h.persuade.MLUNI4.per10k\endcsname{421}
\expandafter\def\csname cvd@h.persuade.MLUNI4.per10k\endcsname{25{,}993}
\expandafter\def\csname cv@h.persuade.MLUNI4.persist\endcsname{0.03}
\expandafter\def\csname cvn@h.persuade.MLUNI4.persist\endcsname{4}
\expandafter\def\csname cvd@h.persuade.MLUNI4.persist\endcsname{13{,}802}
\expandafter\def\csname cv@h.persuade.MLUNI4.ratio\endcsname{1{,}394}
\expandafter\def\csname cvlo@h.persuade.MLUNI4.ratio\endcsname{1{,}374}
\expandafter\def\csname cvhi@h.persuade.MLUNI4.ratio\endcsname{1{,}414}
\expandafter\def\csname cv@h.persuade.SYNF.ELL.anykey\endcsname{1.6}
\expandafter\def\csname cvn@h.persuade.SYNF.ELL.anykey\endcsname{35}
\expandafter\def\csname cvd@h.persuade.SYNF.ELL.anykey\endcsname{2{,}244}
\expandafter\def\csname cv@h.persuade.SYNF.ELL.class30\endcsname{2.3}
\expandafter\def\csname cv@h.persuade.SYNF.ELL.def\endcsname{0.0}
\expandafter\def\csname cvn@h.persuade.SYNF.ELL.def\endcsname{0}
\expandafter\def\csname cvd@h.persuade.SYNF.ELL.def\endcsname{2{,}244}
\expandafter\def\csname cv@h.persuade.SYNF.ELL.ka\endcsname{0.078}
\expandafter\def\csname cvd@h.persuade.SYNF.ELL.ka\endcsname{2{,}244}
\expandafter\def\csname cvlo@h.persuade.SYNF.ELL.ka\endcsname{0.053}
\expandafter\def\csname cvhi@h.persuade.SYNF.ELL.ka\endcsname{0.10}
\expandafter\def\csname cv@h.persuade.SYNF.ELL.keys\endcsname{20}
\expandafter\def\csname cv@h.persuade.SYNF.ELL.n\endcsname{2{,}244}
\expandafter\def\csname cv@h.persuade.SYNF.ELL.p\endcsname{0.92}
\expandafter\def\csname cv@h.persuade.SYNF.ELL.per10k\endcsname{8}
\expandafter\def\csname cvd@h.persuade.SYNF.ELL.per10k\endcsname{2{,}244}
\expandafter\def\csname cv@h.persuade.SYNF.ELL.persist\endcsname{0.0}
\expandafter\def\csname cvn@h.persuade.SYNF.ELL.persist\endcsname{0}
\expandafter\def\csname cvd@h.persuade.SYNF.ELL.persist\endcsname{35}
\expandafter\def\csname cv@h.persuade.SYNF.ELL.ratio\endcsname{0.81}
\expandafter\def\csname cvlo@h.persuade.SYNF.ELL.ratio\endcsname{0.55}
\expandafter\def\csname cvhi@h.persuade.SYNF.ELL.ratio\endcsname{1.1}
\expandafter\def\csname cv@h.persuade.SYNF.anykey\endcsname{1.4}
\expandafter\def\csname cvn@h.persuade.SYNF.anykey\endcsname{362}
\expandafter\def\csname cvd@h.persuade.SYNF.anykey\endcsname{25{,}993}
\expandafter\def\csname cv@h.persuade.SYNF.class30\endcsname{2.1}
\expandafter\def\csname cv@h.persuade.SYNF.def\endcsname{0.07}
\expandafter\def\csname cvn@h.persuade.SYNF.def\endcsname{17}
\expandafter\def\csname cvd@h.persuade.SYNF.def\endcsname{25{,}993}
\expandafter\def\csname cv@h.persuade.SYNF.disp.diff\endcsname{0.0074}
\expandafter\def\csname cvlo@h.persuade.SYNF.disp.diff\endcsname{$-$0.018}
\expandafter\def\csname cvhi@h.persuade.SYNF.disp.diff\endcsname{0.035}
\expandafter\def\csname cv@h.persuade.SYNF.disp.ellstd\endcsname{0.046}
\expandafter\def\csname cv@h.persuade.SYNF.disp.p\endcsname{0.59}
\expandafter\def\csname cv@h.persuade.SYNF.disp.ratio\endcsname{1.1}
\expandafter\def\csname cvlo@h.persuade.SYNF.disp.ratio\endcsname{0.75}
\expandafter\def\csname cvhi@h.persuade.SYNF.disp.ratio\endcsname{1.5}
\expandafter\def\csname cv@h.persuade.SYNF.ka\endcsname{0.071}
\expandafter\def\csname cvd@h.persuade.SYNF.ka\endcsname{25{,}993}
\expandafter\def\csname cvlo@h.persuade.SYNF.ka\endcsname{0.063}
\expandafter\def\csname cvhi@h.persuade.SYNF.ka\endcsname{0.078}
\expandafter\def\csname cv@h.persuade.SYNF.keys\endcsname{20}
\expandafter\def\csname cv@h.persuade.SYNF.n\endcsname{25{,}993}
\expandafter\def\csname cv@h.persuade.SYNF.nominal\endcsname{0.10}
\expandafter\def\csname cv@h.persuade.SYNF.nonELL.anykey\endcsname{1.4}
\expandafter\def\csname cvn@h.persuade.SYNF.nonELL.anykey\endcsname{311}
\expandafter\def\csname cvd@h.persuade.SYNF.nonELL.anykey\endcsname{22{,}451}
\expandafter\def\csname cv@h.persuade.SYNF.nonELL.class30\endcsname{2.1}
\expandafter\def\csname cv@h.persuade.SYNF.nonELL.def\endcsname{0.07}
\expandafter\def\csname cvn@h.persuade.SYNF.nonELL.def\endcsname{16}
\expandafter\def\csname cvd@h.persuade.SYNF.nonELL.def\endcsname{22{,}451}
\expandafter\def\csname cv@h.persuade.SYNF.nonELL.ka\endcsname{0.071}
\expandafter\def\csname cvd@h.persuade.SYNF.nonELL.ka\endcsname{22{,}451}
\expandafter\def\csname cvlo@h.persuade.SYNF.nonELL.ka\endcsname{0.063}
\expandafter\def\csname cvhi@h.persuade.SYNF.nonELL.ka\endcsname{0.078}
\expandafter\def\csname cv@h.persuade.SYNF.nonELL.keys\endcsname{20}
\expandafter\def\csname cv@h.persuade.SYNF.nonELL.n\endcsname{22{,}451}
\expandafter\def\csname cv@h.persuade.SYNF.nonELL.p\endcsname{1.0}
\expandafter\def\csname cv@h.persuade.SYNF.nonELL.per10k\endcsname{7}
\expandafter\def\csname cvd@h.persuade.SYNF.nonELL.per10k\endcsname{22{,}451}
\expandafter\def\csname cv@h.persuade.SYNF.nonELL.persist\endcsname{0.0}
\expandafter\def\csname cvn@h.persuade.SYNF.nonELL.persist\endcsname{0}
\expandafter\def\csname cvd@h.persuade.SYNF.nonELL.persist\endcsname{311}
\expandafter\def\csname cv@h.persuade.SYNF.nonELL.ratio\endcsname{0.73}
\expandafter\def\csname cvlo@h.persuade.SYNF.nonELL.ratio\endcsname{0.65}
\expandafter\def\csname cvhi@h.persuade.SYNF.nonELL.ratio\endcsname{0.81}
\expandafter\def\csname cv@h.persuade.SYNF.p\endcsname{1.0}
\expandafter\def\csname cv@h.persuade.SYNF.per10k\endcsname{7}
\expandafter\def\csname cvd@h.persuade.SYNF.per10k\endcsname{25{,}993}
\expandafter\def\csname cv@h.persuade.SYNF.persist\endcsname{0.0}
\expandafter\def\csname cvn@h.persuade.SYNF.persist\endcsname{0}
\expandafter\def\csname cvd@h.persuade.SYNF.persist\endcsname{362}
\expandafter\def\csname cv@h.persuade.SYNF.ratio\endcsname{0.73}
\expandafter\def\csname cvlo@h.persuade.SYNF.ratio\endcsname{0.65}
\expandafter\def\csname cvhi@h.persuade.SYNF.ratio\endcsname{0.81}
\expandafter\def\csname cv@h.persuade.SYNF4.ELL.anykey\endcsname{0.18}
\expandafter\def\csname cvn@h.persuade.SYNF4.ELL.anykey\endcsname{4}
\expandafter\def\csname cvd@h.persuade.SYNF4.ELL.anykey\endcsname{2{,}244}
\expandafter\def\csname cv@h.persuade.SYNF4.ELL.class30\endcsname{0.27}
\expandafter\def\csname cv@h.persuade.SYNF4.ELL.def\endcsname{0.0}
\expandafter\def\csname cvn@h.persuade.SYNF4.ELL.def\endcsname{0}
\expandafter\def\csname cvd@h.persuade.SYNF4.ELL.def\endcsname{2{,}244}
\expandafter\def\csname cv@h.persuade.SYNF4.ELL.ka\endcsname{0.0089}
\expandafter\def\csname cvd@h.persuade.SYNF4.ELL.ka\endcsname{2{,}244}
\expandafter\def\csname cvlo@h.persuade.SYNF4.ELL.ka\endcsname{0.0022}
\expandafter\def\csname cvhi@h.persuade.SYNF4.ELL.ka\endcsname{0.018}
\expandafter\def\csname cv@h.persuade.SYNF4.ELL.keys\endcsname{20}
\expandafter\def\csname cv@h.persuade.SYNF4.ELL.n\endcsname{2{,}244}
\expandafter\def\csname cv@h.persuade.SYNF4.ELL.p\endcsname{0.63}
\expandafter\def\csname cv@h.persuade.SYNF4.ELL.per10k\endcsname{1}
\expandafter\def\csname cvd@h.persuade.SYNF4.ELL.per10k\endcsname{2{,}244}
\expandafter\def\csname cv@h.persuade.SYNF4.ELL.persist\endcsname{0.0}
\expandafter\def\csname cvn@h.persuade.SYNF4.ELL.persist\endcsname{0}
\expandafter\def\csname cvd@h.persuade.SYNF4.ELL.persist\endcsname{4}
\expandafter\def\csname cv@h.persuade.SYNF4.ELL.ratio\endcsname{0.93}
\expandafter\def\csname cvlo@h.persuade.SYNF4.ELL.ratio\endcsname{0.23}
\expandafter\def\csname cvhi@h.persuade.SYNF4.ELL.ratio\endcsname{1.9}
\expandafter\def\csname cv@h.persuade.SYNF4.anykey\endcsname{0.13}
\expandafter\def\csname cvn@h.persuade.SYNF4.anykey\endcsname{34}
\expandafter\def\csname cvd@h.persuade.SYNF4.anykey\endcsname{25{,}993}
\expandafter\def\csname cv@h.persuade.SYNF4.class30\endcsname{0.20}
\expandafter\def\csname cv@h.persuade.SYNF4.def\endcsname{0.00}
\expandafter\def\csname cvn@h.persuade.SYNF4.def\endcsname{1}
\expandafter\def\csname cvd@h.persuade.SYNF4.def\endcsname{25{,}993}
\expandafter\def\csname cv@h.persuade.SYNF4.disp.diff\endcsname{0.0025}
\expandafter\def\csname cvlo@h.persuade.SYNF4.disp.diff\endcsname{$-$0.0053}
\expandafter\def\csname cvhi@h.persuade.SYNF4.disp.diff\endcsname{0.012}
\expandafter\def\csname cv@h.persuade.SYNF4.disp.ellstd\endcsname{0.0025}
\expandafter\def\csname cv@h.persuade.SYNF4.disp.p\endcsname{0.63}
\expandafter\def\csname cv@h.persuade.SYNF4.disp.ratio\endcsname{1.4}
\expandafter\def\csname cvlo@h.persuade.SYNF4.disp.ratio\endcsname{0.29}
\expandafter\def\csname cvhi@h.persuade.SYNF4.disp.ratio\endcsname{3.2}
\expandafter\def\csname cv@h.persuade.SYNF4.ka\endcsname{0.0065}
\expandafter\def\csname cvd@h.persuade.SYNF4.ka\endcsname{25{,}993}
\expandafter\def\csname cvlo@h.persuade.SYNF4.ka\endcsname{0.0044}
\expandafter\def\csname cvhi@h.persuade.SYNF4.ka\endcsname{0.0088}
\expandafter\def\csname cv@h.persuade.SYNF4.keys\endcsname{20}
\expandafter\def\csname cv@h.persuade.SYNF4.n\endcsname{25{,}993}
\expandafter\def\csname cv@h.persuade.SYNF4.nominal\endcsname{0.010}
\expandafter\def\csname cv@h.persuade.SYNF4.nonELL.anykey\endcsname{0.13}
\expandafter\def\csname cvn@h.persuade.SYNF4.nonELL.anykey\endcsname{29}
\expandafter\def\csname cvd@h.persuade.SYNF4.nonELL.anykey\endcsname{22{,}451}
\expandafter\def\csname cv@h.persuade.SYNF4.nonELL.class30\endcsname{0.19}
\expandafter\def\csname cv@h.persuade.SYNF4.nonELL.def\endcsname{0.00}
\expandafter\def\csname cvn@h.persuade.SYNF4.nonELL.def\endcsname{1}
\expandafter\def\csname cvd@h.persuade.SYNF4.nonELL.def\endcsname{22{,}451}
\expandafter\def\csname cv@h.persuade.SYNF4.nonELL.ka\endcsname{0.0065}
\expandafter\def\csname cvd@h.persuade.SYNF4.nonELL.ka\endcsname{22{,}451}
\expandafter\def\csname cvlo@h.persuade.SYNF4.nonELL.ka\endcsname{0.0042}
\expandafter\def\csname cvhi@h.persuade.SYNF4.nonELL.ka\endcsname{0.0089}
\expandafter\def\csname cv@h.persuade.SYNF4.nonELL.keys\endcsname{20}
\expandafter\def\csname cv@h.persuade.SYNF4.nonELL.n\endcsname{22{,}451}
\expandafter\def\csname cv@h.persuade.SYNF4.nonELL.p\endcsname{0.99}
\expandafter\def\csname cv@h.persuade.SYNF4.nonELL.per10k\endcsname{1}
\expandafter\def\csname cvd@h.persuade.SYNF4.nonELL.per10k\endcsname{22{,}451}
\expandafter\def\csname cv@h.persuade.SYNF4.nonELL.persist\endcsname{0.0}
\expandafter\def\csname cvn@h.persuade.SYNF4.nonELL.persist\endcsname{0}
\expandafter\def\csname cvd@h.persuade.SYNF4.nonELL.persist\endcsname{29}
\expandafter\def\csname cv@h.persuade.SYNF4.nonELL.ratio\endcsname{0.67}
\expandafter\def\csname cvlo@h.persuade.SYNF4.nonELL.ratio\endcsname{0.44}
\expandafter\def\csname cvhi@h.persuade.SYNF4.nonELL.ratio\endcsname{0.92}
\expandafter\def\csname cv@h.persuade.SYNF4.p\endcsname{1.00}
\expandafter\def\csname cv@h.persuade.SYNF4.per10k\endcsname{1}
\expandafter\def\csname cvd@h.persuade.SYNF4.per10k\endcsname{25{,}993}
\expandafter\def\csname cv@h.persuade.SYNF4.persist\endcsname{0.0}
\expandafter\def\csname cvn@h.persuade.SYNF4.persist\endcsname{0}
\expandafter\def\csname cvd@h.persuade.SYNF4.persist\endcsname{34}
\expandafter\def\csname cv@h.persuade.SYNF4.ratio\endcsname{0.68}
\expandafter\def\csname cvlo@h.persuade.SYNF4.ratio\endcsname{0.46}
\expandafter\def\csname cvhi@h.persuade.SYNF4.ratio\endcsname{0.92}
\expandafter\def\csname cv@h.persuade.TBHF3.ELL.anykey\endcsname{1.6}
\expandafter\def\csname cvn@h.persuade.TBHF3.ELL.anykey\endcsname{35}
\expandafter\def\csname cvd@h.persuade.TBHF3.ELL.anykey\endcsname{2{,}244}
\expandafter\def\csname cv@h.persuade.TBHF3.ELL.class30\endcsname{2.4}
\expandafter\def\csname cv@h.persuade.TBHF3.ELL.def\endcsname{0.18}
\expandafter\def\csname cvn@h.persuade.TBHF3.ELL.def\endcsname{4}
\expandafter\def\csname cvd@h.persuade.TBHF3.ELL.def\endcsname{2{,}244}
\expandafter\def\csname cv@h.persuade.TBHF3.ELL.ka\endcsname{0.080}
\expandafter\def\csname cvd@h.persuade.TBHF3.ELL.ka\endcsname{2{,}244}
\expandafter\def\csname cvlo@h.persuade.TBHF3.ELL.ka\endcsname{0.053}
\expandafter\def\csname cvhi@h.persuade.TBHF3.ELL.ka\endcsname{0.11}
\expandafter\def\csname cv@h.persuade.TBHF3.ELL.keys\endcsname{20}
\expandafter\def\csname cv@h.persuade.TBHF3.ELL.n\endcsname{2{,}244}
\expandafter\def\csname cv@h.persuade.TBHF3.ELL.p\endcsname{0.98}
\expandafter\def\csname cv@h.persuade.TBHF3.ELL.per10k\endcsname{8}
\expandafter\def\csname cvd@h.persuade.TBHF3.ELL.per10k\endcsname{2{,}244}
\expandafter\def\csname cv@h.persuade.TBHF3.ELL.persist\endcsname{0.0}
\expandafter\def\csname cvn@h.persuade.TBHF3.ELL.persist\endcsname{0}
\expandafter\def\csname cvd@h.persuade.TBHF3.ELL.persist\endcsname{35}
\expandafter\def\csname cv@h.persuade.TBHF3.ELL.ratio\endcsname{0.73}
\expandafter\def\csname cvlo@h.persuade.TBHF3.ELL.ratio\endcsname{0.49}
\expandafter\def\csname cvhi@h.persuade.TBHF3.ELL.ratio\endcsname{0.98}
\expandafter\def\csname cv@h.persuade.TBHF3.anykey\endcsname{1.8}
\expandafter\def\csname cvn@h.persuade.TBHF3.anykey\endcsname{467}
\expandafter\def\csname cvd@h.persuade.TBHF3.anykey\endcsname{25{,}993}
\expandafter\def\csname cv@h.persuade.TBHF3.class30\endcsname{2.7}
\expandafter\def\csname cv@h.persuade.TBHF3.def\endcsname{0.12}
\expandafter\def\csname cvn@h.persuade.TBHF3.def\endcsname{32}
\expandafter\def\csname cvd@h.persuade.TBHF3.def\endcsname{25{,}993}
\expandafter\def\csname cv@h.persuade.TBHF3.disp.diff\endcsname{$-$0.012}
\expandafter\def\csname cvlo@h.persuade.TBHF3.disp.diff\endcsname{$-$0.040}
\expandafter\def\csname cvhi@h.persuade.TBHF3.disp.diff\endcsname{0.017}
\expandafter\def\csname cv@h.persuade.TBHF3.disp.ellstd\endcsname{0.081}
\expandafter\def\csname cv@h.persuade.TBHF3.disp.p\endcsname{0.39}
\expandafter\def\csname cv@h.persuade.TBHF3.disp.ratio\endcsname{0.87}
\expandafter\def\csname cvlo@h.persuade.TBHF3.disp.ratio\endcsname{0.58}
\expandafter\def\csname cvhi@h.persuade.TBHF3.disp.ratio\endcsname{1.2}
\expandafter\def\csname cv@h.persuade.TBHF3.ka\endcsname{0.091}
\expandafter\def\csname cvd@h.persuade.TBHF3.ka\endcsname{25{,}993}
\expandafter\def\csname cvlo@h.persuade.TBHF3.ka\endcsname{0.083}
\expandafter\def\csname cvhi@h.persuade.TBHF3.ka\endcsname{0.099}
\expandafter\def\csname cv@h.persuade.TBHF3.keys\endcsname{20}
\expandafter\def\csname cv@h.persuade.TBHF3.n\endcsname{25{,}993}
\expandafter\def\csname cv@h.persuade.TBHF3.nominal\endcsname{0.13}
\expandafter\def\csname cv@h.persuade.TBHF3.nonELL.anykey\endcsname{1.8}
\expandafter\def\csname cvn@h.persuade.TBHF3.nonELL.anykey\endcsname{411}
\expandafter\def\csname cvd@h.persuade.TBHF3.nonELL.anykey\endcsname{22{,}451}
\expandafter\def\csname cv@h.persuade.TBHF3.nonELL.class30\endcsname{2.7}
\expandafter\def\csname cv@h.persuade.TBHF3.nonELL.def\endcsname{0.12}
\expandafter\def\csname cvn@h.persuade.TBHF3.nonELL.def\endcsname{28}
\expandafter\def\csname cvd@h.persuade.TBHF3.nonELL.def\endcsname{22{,}451}
\expandafter\def\csname cv@h.persuade.TBHF3.nonELL.ka\endcsname{0.092}
\expandafter\def\csname cvd@h.persuade.TBHF3.nonELL.ka\endcsname{22{,}451}
\expandafter\def\csname cvlo@h.persuade.TBHF3.nonELL.ka\endcsname{0.084}
\expandafter\def\csname cvhi@h.persuade.TBHF3.nonELL.ka\endcsname{0.10}
\expandafter\def\csname cv@h.persuade.TBHF3.nonELL.keys\endcsname{20}
\expandafter\def\csname cv@h.persuade.TBHF3.nonELL.n\endcsname{22{,}451}
\expandafter\def\csname cv@h.persuade.TBHF3.nonELL.p\endcsname{1.0}
\expandafter\def\csname cv@h.persuade.TBHF3.nonELL.per10k\endcsname{9}
\expandafter\def\csname cvd@h.persuade.TBHF3.nonELL.per10k\endcsname{22{,}451}
\expandafter\def\csname cv@h.persuade.TBHF3.nonELL.persist\endcsname{0.0}
\expandafter\def\csname cvn@h.persuade.TBHF3.nonELL.persist\endcsname{0}
\expandafter\def\csname cvd@h.persuade.TBHF3.nonELL.persist\endcsname{411}
\expandafter\def\csname cv@h.persuade.TBHF3.nonELL.ratio\endcsname{0.83}
\expandafter\def\csname cvlo@h.persuade.TBHF3.nonELL.ratio\endcsname{0.75}
\expandafter\def\csname cvhi@h.persuade.TBHF3.nonELL.ratio\endcsname{0.91}
\expandafter\def\csname cv@h.persuade.TBHF3.p\endcsname{1.0}
\expandafter\def\csname cv@h.persuade.TBHF3.per10k\endcsname{9}
\expandafter\def\csname cvd@h.persuade.TBHF3.per10k\endcsname{25{,}993}
\expandafter\def\csname cv@h.persuade.TBHF3.persist\endcsname{0.0}
\expandafter\def\csname cvn@h.persuade.TBHF3.persist\endcsname{0}
\expandafter\def\csname cvd@h.persuade.TBHF3.persist\endcsname{467}
\expandafter\def\csname cv@h.persuade.TBHF3.ratio\endcsname{0.82}
\expandafter\def\csname cvlo@h.persuade.TBHF3.ratio\endcsname{0.74}
\expandafter\def\csname cvhi@h.persuade.TBHF3.ratio\endcsname{0.89}
\expandafter\def\csname cv@h.persuade.TBKGWX4s.ELL.anykey\endcsname{0.04}
\expandafter\def\csname cvn@h.persuade.TBKGWX4s.ELL.anykey\endcsname{1}
\expandafter\def\csname cvd@h.persuade.TBKGWX4s.ELL.anykey\endcsname{2{,}244}
\expandafter\def\csname cv@h.persuade.TBKGWX4s.ELL.class30\endcsname{0.27}
\expandafter\def\csname cv@h.persuade.TBKGWX4s.ELL.def\endcsname{0.0}
\expandafter\def\csname cvn@h.persuade.TBKGWX4s.ELL.def\endcsname{0}
\expandafter\def\csname cvd@h.persuade.TBKGWX4s.ELL.def\endcsname{2{,}244}
\expandafter\def\csname cv@h.persuade.TBKGWX4s.ELL.ka\endcsname{0.0089}
\expandafter\def\csname cvd@h.persuade.TBKGWX4s.ELL.ka\endcsname{2{,}244}
\expandafter\def\csname cvlo@h.persuade.TBKGWX4s.ELL.ka\endcsname{0}
\expandafter\def\csname cvhi@h.persuade.TBKGWX4s.ELL.ka\endcsname{0.027}
\expandafter\def\csname cv@h.persuade.TBKGWX4s.ELL.keys\endcsname{5}
\expandafter\def\csname cv@h.persuade.TBKGWX4s.ELL.n\endcsname{2{,}244}
\expandafter\def\csname cv@h.persuade.TBKGWX4s.ELL.p\endcsname{0.37}
\expandafter\def\csname cv@h.persuade.TBKGWX4s.ELL.per10k\endcsname{1}
\expandafter\def\csname cvd@h.persuade.TBKGWX4s.ELL.per10k\endcsname{2{,}244}
\expandafter\def\csname cv@h.persuade.TBKGWX4s.ELL.persist\endcsname{0.0}
\expandafter\def\csname cvn@h.persuade.TBKGWX4s.ELL.persist\endcsname{0}
\expandafter\def\csname cvd@h.persuade.TBKGWX4s.ELL.persist\endcsname{1}
\expandafter\def\csname cv@h.persuade.TBKGWX4s.ELL.ratio\endcsname{3.6}
\expandafter\def\csname cvlo@h.persuade.TBKGWX4s.ELL.ratio\endcsname{0}
\expandafter\def\csname cvhi@h.persuade.TBKGWX4s.ELL.ratio\endcsname{10.9}
\expandafter\def\csname cv@h.persuade.TBKGWX4s.anykey\endcsname{0.02}
\expandafter\def\csname cvn@h.persuade.TBKGWX4s.anykey\endcsname{5}
\expandafter\def\csname cvd@h.persuade.TBKGWX4s.anykey\endcsname{25{,}993}
\expandafter\def\csname cv@h.persuade.TBKGWX4s.class30\endcsname{0.12}
\expandafter\def\csname cv@h.persuade.TBKGWX4s.def\endcsname{0.0}
\expandafter\def\csname cvn@h.persuade.TBKGWX4s.def\endcsname{0}
\expandafter\def\csname cvd@h.persuade.TBKGWX4s.def\endcsname{25{,}993}
\expandafter\def\csname cv@h.persuade.TBKGWX4s.disp.diff\endcsname{0.0053}
\expandafter\def\csname cvlo@h.persuade.TBKGWX4s.disp.diff\endcsname{$-$0.0062}
\expandafter\def\csname cvhi@h.persuade.TBKGWX4s.disp.diff\endcsname{0.026}
\expandafter\def\csname cv@h.persuade.TBKGWX4s.disp.ellstd\endcsname{0.012}
\expandafter\def\csname cv@h.persuade.TBKGWX4s.disp.p\endcsname{0.74}
\expandafter\def\csname cv@h.persuade.TBKGWX4s.disp.ratio\endcsname{2.5}
\expandafter\def\csname cvlo@h.persuade.TBKGWX4s.disp.ratio\endcsname{0}
\expandafter\def\csname cvhi@h.persuade.TBKGWX4s.disp.ratio\endcsname{15.0}
\expandafter\def\csname cv@h.persuade.TBKGWX4s.ka\endcsname{0.0038}
\expandafter\def\csname cvd@h.persuade.TBKGWX4s.ka\endcsname{25{,}993}
\expandafter\def\csname cvlo@h.persuade.TBKGWX4s.ka\endcsname{0.00077}
\expandafter\def\csname cvhi@h.persuade.TBKGWX4s.ka\endcsname{0.0077}
\expandafter\def\csname cv@h.persuade.TBKGWX4s.keys\endcsname{5}
\expandafter\def\csname cv@h.persuade.TBKGWX4s.n\endcsname{25{,}993}
\expandafter\def\csname cv@h.persuade.TBKGWX4s.nominal\endcsname{0.0032}
\expandafter\def\csname cv@h.persuade.TBKGWX4s.nonELL.anykey\endcsname{0.02}
\expandafter\def\csname cvn@h.persuade.TBKGWX4s.nonELL.anykey\endcsname{4}
\expandafter\def\csname cvd@h.persuade.TBKGWX4s.nonELL.anykey\endcsname{22{,}451}
\expandafter\def\csname cv@h.persuade.TBKGWX4s.nonELL.class30\endcsname{0.11}
\expandafter\def\csname cv@h.persuade.TBKGWX4s.nonELL.def\endcsname{0.0}
\expandafter\def\csname cvn@h.persuade.TBKGWX4s.nonELL.def\endcsname{0}
\expandafter\def\csname cvd@h.persuade.TBKGWX4s.nonELL.def\endcsname{22{,}451}
\expandafter\def\csname cv@h.persuade.TBKGWX4s.nonELL.ka\endcsname{0.0036}
\expandafter\def\csname cvd@h.persuade.TBKGWX4s.nonELL.ka\endcsname{22{,}451}
\expandafter\def\csname cvlo@h.persuade.TBKGWX4s.nonELL.ka\endcsname{0.00089}
\expandafter\def\csname cvhi@h.persuade.TBKGWX4s.nonELL.ka\endcsname{0.0071}
\expandafter\def\csname cv@h.persuade.TBKGWX4s.nonELL.keys\endcsname{5}
\expandafter\def\csname cv@h.persuade.TBKGWX4s.nonELL.n\endcsname{22{,}451}
\expandafter\def\csname cv@h.persuade.TBKGWX4s.nonELL.p\endcsname{0.25}
\expandafter\def\csname cv@h.persuade.TBKGWX4s.nonELL.per10k\endcsname{0}
\expandafter\def\csname cvd@h.persuade.TBKGWX4s.nonELL.per10k\endcsname{22{,}451}
\expandafter\def\csname cv@h.persuade.TBKGWX4s.nonELL.persist\endcsname{0.0}
\expandafter\def\csname cvn@h.persuade.TBKGWX4s.nonELL.persist\endcsname{0}
\expandafter\def\csname cvd@h.persuade.TBKGWX4s.nonELL.persist\endcsname{4}
\expandafter\def\csname cv@h.persuade.TBKGWX4s.nonELL.ratio\endcsname{1.4}
\expandafter\def\csname cvlo@h.persuade.TBKGWX4s.nonELL.ratio\endcsname{0.36}
\expandafter\def\csname cvhi@h.persuade.TBKGWX4s.nonELL.ratio\endcsname{2.9}
\expandafter\def\csname cv@h.persuade.TBKGWX4s.p\endcsname{0.27}
\expandafter\def\csname cv@h.persuade.TBKGWX4s.per10k\endcsname{0}
\expandafter\def\csname cvd@h.persuade.TBKGWX4s.per10k\endcsname{25{,}993}
\expandafter\def\csname cv@h.persuade.TBKGWX4s.persist\endcsname{0.0}
\expandafter\def\csname cvn@h.persuade.TBKGWX4s.persist\endcsname{0}
\expandafter\def\csname cvd@h.persuade.TBKGWX4s.persist\endcsname{5}
\expandafter\def\csname cv@h.persuade.TBKGWX4s.ratio\endcsname{1.5}
\expandafter\def\csname cvlo@h.persuade.TBKGWX4s.ratio\endcsname{0.31}
\expandafter\def\csname cvhi@h.persuade.TBKGWX4s.ratio\endcsname{3.1}
\expandafter\def\csname cv@h.persuade.TBMLEXP.ELL.anykey\endcsname{0.04}
\expandafter\def\csname cvn@h.persuade.TBMLEXP.ELL.anykey\endcsname{1}
\expandafter\def\csname cvd@h.persuade.TBMLEXP.ELL.anykey\endcsname{2{,}244}
\expandafter\def\csname cv@h.persuade.TBMLEXP.ELL.class30\endcsname{0.27}
\expandafter\def\csname cv@h.persuade.TBMLEXP.ELL.def\endcsname{0.0}
\expandafter\def\csname cvn@h.persuade.TBMLEXP.ELL.def\endcsname{0}
\expandafter\def\csname cvd@h.persuade.TBMLEXP.ELL.def\endcsname{2{,}244}
\expandafter\def\csname cv@h.persuade.TBMLEXP.ELL.ka\endcsname{0.0089}
\expandafter\def\csname cvd@h.persuade.TBMLEXP.ELL.ka\endcsname{2{,}244}
\expandafter\def\csname cvlo@h.persuade.TBMLEXP.ELL.ka\endcsname{0}
\expandafter\def\csname cvhi@h.persuade.TBMLEXP.ELL.ka\endcsname{0.027}
\expandafter\def\csname cv@h.persuade.TBMLEXP.ELL.keys\endcsname{5}
\expandafter\def\csname cv@h.persuade.TBMLEXP.ELL.n\endcsname{2{,}244}
\expandafter\def\csname cv@h.persuade.TBMLEXP.ELL.p\endcsname{0.74}
\expandafter\def\csname cv@h.persuade.TBMLEXP.ELL.per10k\endcsname{1}
\expandafter\def\csname cvd@h.persuade.TBMLEXP.ELL.per10k\endcsname{2{,}244}
\expandafter\def\csname cv@h.persuade.TBMLEXP.ELL.persist\endcsname{0.0}
\expandafter\def\csname cvn@h.persuade.TBMLEXP.ELL.persist\endcsname{0}
\expandafter\def\csname cvd@h.persuade.TBMLEXP.ELL.persist\endcsname{1}
\expandafter\def\csname cv@h.persuade.TBMLEXP.ELL.ratio\endcsname{0.89}
\expandafter\def\csname cvlo@h.persuade.TBMLEXP.ELL.ratio\endcsname{0}
\expandafter\def\csname cvhi@h.persuade.TBMLEXP.ELL.ratio\endcsname{2.7}
\expandafter\def\csname cv@h.persuade.TBMLEXP.anykey\endcsname{0.05}
\expandafter\def\csname cvn@h.persuade.TBMLEXP.anykey\endcsname{12}
\expandafter\def\csname cvd@h.persuade.TBMLEXP.anykey\endcsname{25{,}993}
\expandafter\def\csname cv@h.persuade.TBMLEXP.class30\endcsname{0.28}
\expandafter\def\csname cv@h.persuade.TBMLEXP.def\endcsname{0.02}
\expandafter\def\csname cvn@h.persuade.TBMLEXP.def\endcsname{4}
\expandafter\def\csname cvd@h.persuade.TBMLEXP.def\endcsname{25{,}993}
\expandafter\def\csname cv@h.persuade.TBMLEXP.disp.diff\endcsname{$-$0.00089}
\expandafter\def\csname cvlo@h.persuade.TBMLEXP.disp.diff\endcsname{$-$0.014}
\expandafter\def\csname cvhi@h.persuade.TBMLEXP.disp.diff\endcsname{0.020}
\expandafter\def\csname cv@h.persuade.TBMLEXP.disp.ellstd\endcsname{0.0029}
\expandafter\def\csname cv@h.persuade.TBMLEXP.disp.p\endcsname{0.86}
\expandafter\def\csname cv@h.persuade.TBMLEXP.disp.ratio\endcsname{0.91}
\expandafter\def\csname cvlo@h.persuade.TBMLEXP.disp.ratio\endcsname{0}
\expandafter\def\csname cvhi@h.persuade.TBMLEXP.disp.ratio\endcsname{3.8}
\expandafter\def\csname cv@h.persuade.TBMLEXP.ka\endcsname{0.0092}
\expandafter\def\csname cvd@h.persuade.TBMLEXP.ka\endcsname{25{,}993}
\expandafter\def\csname cvlo@h.persuade.TBMLEXP.ka\endcsname{0.0046}
\expandafter\def\csname cvhi@h.persuade.TBMLEXP.ka\endcsname{0.015}
\expandafter\def\csname cv@h.persuade.TBMLEXP.keys\endcsname{5}
\expandafter\def\csname cv@h.persuade.TBMLEXP.n\endcsname{25{,}993}
\expandafter\def\csname cv@h.persuade.TBMLEXP.nominal\endcsname{0.010}
\expandafter\def\csname cv@h.persuade.TBMLEXP.nonELL.anykey\endcsname{0.05}
\expandafter\def\csname cvn@h.persuade.TBMLEXP.nonELL.anykey\endcsname{11}
\expandafter\def\csname cvd@h.persuade.TBMLEXP.nonELL.anykey\endcsname{22{,}451}
\expandafter\def\csname cv@h.persuade.TBMLEXP.nonELL.class30\endcsname{0.29}
\expandafter\def\csname cv@h.persuade.TBMLEXP.nonELL.def\endcsname{0.02}
\expandafter\def\csname cvn@h.persuade.TBMLEXP.nonELL.def\endcsname{4}
\expandafter\def\csname cvd@h.persuade.TBMLEXP.nonELL.def\endcsname{22{,}451}
\expandafter\def\csname cv@h.persuade.TBMLEXP.nonELL.ka\endcsname{0.0098}
\expandafter\def\csname cvd@h.persuade.TBMLEXP.nonELL.ka\endcsname{22{,}451}
\expandafter\def\csname cvlo@h.persuade.TBMLEXP.nonELL.ka\endcsname{0.0045}
\expandafter\def\csname cvhi@h.persuade.TBMLEXP.nonELL.ka\endcsname{0.016}
\expandafter\def\csname cv@h.persuade.TBMLEXP.nonELL.keys\endcsname{5}
\expandafter\def\csname cv@h.persuade.TBMLEXP.nonELL.n\endcsname{22{,}451}
\expandafter\def\csname cv@h.persuade.TBMLEXP.nonELL.p\endcsname{0.59}
\expandafter\def\csname cv@h.persuade.TBMLEXP.nonELL.per10k\endcsname{1}
\expandafter\def\csname cvd@h.persuade.TBMLEXP.nonELL.per10k\endcsname{22{,}451}
\expandafter\def\csname cv@h.persuade.TBMLEXP.nonELL.persist\endcsname{0.0}
\expandafter\def\csname cvn@h.persuade.TBMLEXP.nonELL.persist\endcsname{0}
\expandafter\def\csname cvd@h.persuade.TBMLEXP.nonELL.persist\endcsname{11}
\expandafter\def\csname cv@h.persuade.TBMLEXP.nonELL.ratio\endcsname{0.98}
\expandafter\def\csname cvlo@h.persuade.TBMLEXP.nonELL.ratio\endcsname{0.45}
\expandafter\def\csname cvhi@h.persuade.TBMLEXP.nonELL.ratio\endcsname{1.6}
\expandafter\def\csname cv@h.persuade.TBMLEXP.p\endcsname{0.57}
\expandafter\def\csname cv@h.persuade.TBMLEXP.per10k\endcsname{1}
\expandafter\def\csname cvd@h.persuade.TBMLEXP.per10k\endcsname{25{,}993}
\expandafter\def\csname cv@h.persuade.TBMLEXP.persist\endcsname{0.0}
\expandafter\def\csname cvn@h.persuade.TBMLEXP.persist\endcsname{0}
\expandafter\def\csname cvd@h.persuade.TBMLEXP.persist\endcsname{12}
\expandafter\def\csname cv@h.persuade.TBMLEXP.ratio\endcsname{0.92}
\expandafter\def\csname cvlo@h.persuade.TBMLEXP.ratio\endcsname{0.46}
\expandafter\def\csname cvhi@h.persuade.TBMLEXP.ratio\endcsname{1.5}
\expandafter\def\csname cv@h.persuade.TBMLKGW4.ELL.anykey\endcsname{0.04}
\expandafter\def\csname cvn@h.persuade.TBMLKGW4.ELL.anykey\endcsname{1}
\expandafter\def\csname cvd@h.persuade.TBMLKGW4.ELL.anykey\endcsname{2{,}244}
\expandafter\def\csname cv@h.persuade.TBMLKGW4.ELL.class30\endcsname{0.067}
\expandafter\def\csname cv@h.persuade.TBMLKGW4.ELL.def\endcsname{0.0}
\expandafter\def\csname cvn@h.persuade.TBMLKGW4.ELL.def\endcsname{0}
\expandafter\def\csname cvd@h.persuade.TBMLKGW4.ELL.def\endcsname{2{,}244}
\expandafter\def\csname cv@h.persuade.TBMLKGW4.ELL.ka\endcsname{0.0022}
\expandafter\def\csname cvd@h.persuade.TBMLKGW4.ELL.ka\endcsname{2{,}244}
\expandafter\def\csname cvlo@h.persuade.TBMLKGW4.ELL.ka\endcsname{0}
\expandafter\def\csname cvhi@h.persuade.TBMLKGW4.ELL.ka\endcsname{0.0067}
\expandafter\def\csname cv@h.persuade.TBMLKGW4.ELL.keys\endcsname{20}
\expandafter\def\csname cv@h.persuade.TBMLKGW4.ELL.n\endcsname{2{,}244}
\expandafter\def\csname cv@h.persuade.TBMLKGW4.ELL.p\endcsname{0.74}
\expandafter\def\csname cv@h.persuade.TBMLKGW4.ELL.per10k\endcsname{0}
\expandafter\def\csname cvd@h.persuade.TBMLKGW4.ELL.per10k\endcsname{2{,}244}
\expandafter\def\csname cv@h.persuade.TBMLKGW4.ELL.persist\endcsname{0.0}
\expandafter\def\csname cvn@h.persuade.TBMLKGW4.ELL.persist\endcsname{0}
\expandafter\def\csname cvd@h.persuade.TBMLKGW4.ELL.persist\endcsname{1}
\expandafter\def\csname cv@h.persuade.TBMLKGW4.ELL.ratio\endcsname{0.89}
\expandafter\def\csname cvlo@h.persuade.TBMLKGW4.ELL.ratio\endcsname{0}
\expandafter\def\csname cvhi@h.persuade.TBMLKGW4.ELL.ratio\endcsname{2.7}
\expandafter\def\csname cv@h.persuade.TBMLKGW4.anykey\endcsname{0.04}
\expandafter\def\csname cvn@h.persuade.TBMLKGW4.anykey\endcsname{10}
\expandafter\def\csname cvd@h.persuade.TBMLKGW4.anykey\endcsname{25{,}993}
\expandafter\def\csname cv@h.persuade.TBMLKGW4.class30\endcsname{0.058}
\expandafter\def\csname cv@h.persuade.TBMLKGW4.def\endcsname{0.00}
\expandafter\def\csname cvn@h.persuade.TBMLKGW4.def\endcsname{1}
\expandafter\def\csname cvd@h.persuade.TBMLKGW4.def\endcsname{25{,}993}
\expandafter\def\csname cv@h.persuade.TBMLKGW4.disp.diff\endcsname{0.00022}
\expandafter\def\csname cvlo@h.persuade.TBMLKGW4.disp.diff\endcsname{$-$0.0031}
\expandafter\def\csname cvhi@h.persuade.TBMLKGW4.disp.diff\endcsname{0.0056}
\expandafter\def\csname cv@h.persuade.TBMLKGW4.disp.ellstd\endcsname{0.00058}
\expandafter\def\csname cv@h.persuade.TBMLKGW4.disp.p\endcsname{0.95}
\expandafter\def\csname cv@h.persuade.TBMLKGW4.disp.ratio\endcsname{1.1}
\expandafter\def\csname cvlo@h.persuade.TBMLKGW4.disp.ratio\endcsname{0}
\expandafter\def\csname cvhi@h.persuade.TBMLKGW4.disp.ratio\endcsname{5.0}
\expandafter\def\csname cv@h.persuade.TBMLKGW4.ka\endcsname{0.0019}
\expandafter\def\csname cvd@h.persuade.TBMLKGW4.ka\endcsname{25{,}993}
\expandafter\def\csname cvlo@h.persuade.TBMLKGW4.ka\endcsname{0.00077}
\expandafter\def\csname cvhi@h.persuade.TBMLKGW4.ka\endcsname{0.0033}
\expandafter\def\csname cv@h.persuade.TBMLKGW4.keys\endcsname{20}
\expandafter\def\csname cv@h.persuade.TBMLKGW4.n\endcsname{25{,}993}
\expandafter\def\csname cv@h.persuade.TBMLKGW4.nominal\endcsname{0.0032}
\expandafter\def\csname cv@h.persuade.TBMLKGW4.nonELL.anykey\endcsname{0.04}
\expandafter\def\csname cvn@h.persuade.TBMLKGW4.nonELL.anykey\endcsname{9}
\expandafter\def\csname cvd@h.persuade.TBMLKGW4.nonELL.anykey\endcsname{22{,}451}
\expandafter\def\csname cv@h.persuade.TBMLKGW4.nonELL.class30\endcsname{0.060}
\expandafter\def\csname cv@h.persuade.TBMLKGW4.nonELL.def\endcsname{0.00}
\expandafter\def\csname cvn@h.persuade.TBMLKGW4.nonELL.def\endcsname{1}
\expandafter\def\csname cvd@h.persuade.TBMLKGW4.nonELL.def\endcsname{22{,}451}
\expandafter\def\csname cv@h.persuade.TBMLKGW4.nonELL.ka\endcsname{0.0020}
\expandafter\def\csname cvd@h.persuade.TBMLKGW4.nonELL.ka\endcsname{22{,}451}
\expandafter\def\csname cvlo@h.persuade.TBMLKGW4.nonELL.ka\endcsname{0.00089}
\expandafter\def\csname cvhi@h.persuade.TBMLKGW4.nonELL.ka\endcsname{0.0033}
\expandafter\def\csname cv@h.persuade.TBMLKGW4.nonELL.keys\endcsname{20}
\expandafter\def\csname cv@h.persuade.TBMLKGW4.nonELL.n\endcsname{22{,}451}
\expandafter\def\csname cv@h.persuade.TBMLKGW4.nonELL.p\endcsname{0.80}
\expandafter\def\csname cv@h.persuade.TBMLKGW4.nonELL.per10k\endcsname{0}
\expandafter\def\csname cvd@h.persuade.TBMLKGW4.nonELL.per10k\endcsname{22{,}451}
\expandafter\def\csname cv@h.persuade.TBMLKGW4.nonELL.persist\endcsname{0.0}
\expandafter\def\csname cvn@h.persuade.TBMLKGW4.nonELL.persist\endcsname{0}
\expandafter\def\csname cvd@h.persuade.TBMLKGW4.nonELL.persist\endcsname{9}
\expandafter\def\csname cv@h.persuade.TBMLKGW4.nonELL.ratio\endcsname{0.79}
\expandafter\def\csname cvlo@h.persuade.TBMLKGW4.nonELL.ratio\endcsname{0.35}
\expandafter\def\csname cvhi@h.persuade.TBMLKGW4.nonELL.ratio\endcsname{1.3}
\expandafter\def\csname cv@h.persuade.TBMLKGW4.p\endcsname{0.86}
\expandafter\def\csname cv@h.persuade.TBMLKGW4.per10k\endcsname{0}
\expandafter\def\csname cvd@h.persuade.TBMLKGW4.per10k\endcsname{25{,}993}
\expandafter\def\csname cv@h.persuade.TBMLKGW4.persist\endcsname{0.0}
\expandafter\def\csname cvn@h.persuade.TBMLKGW4.persist\endcsname{0}
\expandafter\def\csname cvd@h.persuade.TBMLKGW4.persist\endcsname{10}
\expandafter\def\csname cv@h.persuade.TBMLKGW4.ratio\endcsname{0.76}
\expandafter\def\csname cvlo@h.persuade.TBMLKGW4.ratio\endcsname{0.30}
\expandafter\def\csname cvhi@h.persuade.TBMLKGW4.ratio\endcsname{1.3}
\expandafter\def\csname cv@h.persuade.TBMLUNI4.ELL.anykey\endcsname{0.31}
\expandafter\def\csname cvn@h.persuade.TBMLUNI4.ELL.anykey\endcsname{7}
\expandafter\def\csname cvd@h.persuade.TBMLUNI4.ELL.anykey\endcsname{2{,}244}
\expandafter\def\csname cv@h.persuade.TBMLUNI4.ELL.class30\endcsname{0.47}
\expandafter\def\csname cv@h.persuade.TBMLUNI4.ELL.def\endcsname{0.0}
\expandafter\def\csname cvn@h.persuade.TBMLUNI4.ELL.def\endcsname{0}
\expandafter\def\csname cvd@h.persuade.TBMLUNI4.ELL.def\endcsname{2{,}244}
\expandafter\def\csname cv@h.persuade.TBMLUNI4.ELL.ka\endcsname{0.016}
\expandafter\def\csname cvd@h.persuade.TBMLUNI4.ELL.ka\endcsname{2{,}244}
\expandafter\def\csname cvlo@h.persuade.TBMLUNI4.ELL.ka\endcsname{0.0045}
\expandafter\def\csname cvhi@h.persuade.TBMLUNI4.ELL.ka\endcsname{0.029}
\expandafter\def\csname cv@h.persuade.TBMLUNI4.ELL.keys\endcsname{20}
\expandafter\def\csname cv@h.persuade.TBMLUNI4.ELL.n\endcsname{2{,}244}
\expandafter\def\csname cv@h.persuade.TBMLUNI4.ELL.p\endcsname{0.0062}
\expandafter\def\csname cv@h.persuade.TBMLUNI4.ELL.per10k\endcsname{2}
\expandafter\def\csname cvd@h.persuade.TBMLUNI4.ELL.per10k\endcsname{2{,}244}
\expandafter\def\csname cv@h.persuade.TBMLUNI4.ELL.persist\endcsname{0.0}
\expandafter\def\csname cvn@h.persuade.TBMLUNI4.ELL.persist\endcsname{0}
\expandafter\def\csname cvd@h.persuade.TBMLUNI4.ELL.persist\endcsname{7}
\expandafter\def\csname cv@h.persuade.TBMLUNI4.ELL.ratio\endcsname{6.8}
\expandafter\def\csname cvlo@h.persuade.TBMLUNI4.ELL.ratio\endcsname{2.0}
\expandafter\def\csname cvhi@h.persuade.TBMLUNI4.ELL.ratio\endcsname{12.7}
\expandafter\def\csname cv@h.persuade.TBMLUNI4.anykey\endcsname{0.10}
\expandafter\def\csname cvn@h.persuade.TBMLUNI4.anykey\endcsname{27}
\expandafter\def\csname cvd@h.persuade.TBMLUNI4.anykey\endcsname{25{,}993}
\expandafter\def\csname cv@h.persuade.TBMLUNI4.class30\endcsname{0.16}
\expandafter\def\csname cv@h.persuade.TBMLUNI4.def\endcsname{0.0}
\expandafter\def\csname cvn@h.persuade.TBMLUNI4.def\endcsname{0}
\expandafter\def\csname cvd@h.persuade.TBMLUNI4.def\endcsname{25{,}993}
\expandafter\def\csname cv@h.persuade.TBMLUNI4.disp.diff\endcsname{0.011}
\expandafter\def\csname cvlo@h.persuade.TBMLUNI4.disp.diff\endcsname{0.00089}
\expandafter\def\csname cvhi@h.persuade.TBMLUNI4.disp.diff\endcsname{0.024}
\expandafter\def\csname cv@h.persuade.TBMLUNI4.disp.ellstd\endcsname{0.0052}
\expandafter\def\csname cv@h.persuade.TBMLUNI4.disp.p\endcsname{0.028}
\expandafter\def\csname cv@h.persuade.TBMLUNI4.disp.ratio\endcsname{3.7}
\expandafter\def\csname cvlo@h.persuade.TBMLUNI4.disp.ratio\endcsname{1.2}
\expandafter\def\csname cvhi@h.persuade.TBMLUNI4.disp.ratio\endcsname{8.3}
\expandafter\def\csname cv@h.persuade.TBMLUNI4.ka\endcsname{0.0052}
\expandafter\def\csname cvd@h.persuade.TBMLUNI4.ka\endcsname{25{,}993}
\expandafter\def\csname cvlo@h.persuade.TBMLUNI4.ka\endcsname{0.0033}
\expandafter\def\csname cvhi@h.persuade.TBMLUNI4.ka\endcsname{0.0073}
\expandafter\def\csname cv@h.persuade.TBMLUNI4.keys\endcsname{20}
\expandafter\def\csname cv@h.persuade.TBMLUNI4.n\endcsname{25{,}993}
\expandafter\def\csname cv@h.persuade.TBMLUNI4.nominal\endcsname{0.0032}
\expandafter\def\csname cv@h.persuade.TBMLUNI4.nonELL.anykey\endcsname{0.08}
\expandafter\def\csname cvn@h.persuade.TBMLUNI4.nonELL.anykey\endcsname{19}
\expandafter\def\csname cvd@h.persuade.TBMLUNI4.nonELL.anykey\endcsname{22{,}451}
\expandafter\def\csname cv@h.persuade.TBMLUNI4.nonELL.class30\endcsname{0.13}
\expandafter\def\csname cv@h.persuade.TBMLUNI4.nonELL.def\endcsname{0.0}
\expandafter\def\csname cvn@h.persuade.TBMLUNI4.nonELL.def\endcsname{0}
\expandafter\def\csname cvd@h.persuade.TBMLUNI4.nonELL.def\endcsname{22{,}451}
\expandafter\def\csname cv@h.persuade.TBMLUNI4.nonELL.ka\endcsname{0.0042}
\expandafter\def\csname cvd@h.persuade.TBMLUNI4.nonELL.ka\endcsname{22{,}451}
\expandafter\def\csname cvlo@h.persuade.TBMLUNI4.nonELL.ka\endcsname{0.0024}
\expandafter\def\csname cvhi@h.persuade.TBMLUNI4.nonELL.ka\endcsname{0.0062}
\expandafter\def\csname cv@h.persuade.TBMLUNI4.nonELL.keys\endcsname{20}
\expandafter\def\csname cv@h.persuade.TBMLUNI4.nonELL.n\endcsname{22{,}451}
\expandafter\def\csname cv@h.persuade.TBMLUNI4.nonELL.p\endcsname{0.019}
\expandafter\def\csname cv@h.persuade.TBMLUNI4.nonELL.per10k\endcsname{0}
\expandafter\def\csname cvd@h.persuade.TBMLUNI4.nonELL.per10k\endcsname{22{,}451}
\expandafter\def\csname cv@h.persuade.TBMLUNI4.nonELL.persist\endcsname{0.0}
\expandafter\def\csname cvn@h.persuade.TBMLUNI4.nonELL.persist\endcsname{0}
\expandafter\def\csname cvd@h.persuade.TBMLUNI4.nonELL.persist\endcsname{19}
\expandafter\def\csname cv@h.persuade.TBMLUNI4.nonELL.ratio\endcsname{1.8}
\expandafter\def\csname cvlo@h.persuade.TBMLUNI4.nonELL.ratio\endcsname{1.1}
\expandafter\def\csname cvhi@h.persuade.TBMLUNI4.nonELL.ratio\endcsname{2.7}
\expandafter\def\csname cv@h.persuade.TBMLUNI4.p\endcsname{0.00060}
\expandafter\def\csname cv@h.persuade.TBMLUNI4.per10k\endcsname{0}
\expandafter\def\csname cvd@h.persuade.TBMLUNI4.per10k\endcsname{25{,}993}
\expandafter\def\csname cv@h.persuade.TBMLUNI4.persist\endcsname{0.0}
\expandafter\def\csname cvn@h.persuade.TBMLUNI4.persist\endcsname{0}
\expandafter\def\csname cvd@h.persuade.TBMLUNI4.persist\endcsname{27}
\expandafter\def\csname cv@h.persuade.TBMLUNI4.ratio\endcsname{2.2}
\expandafter\def\csname cvlo@h.persuade.TBMLUNI4.ratio\endcsname{1.4}
\expandafter\def\csname cvhi@h.persuade.TBMLUNI4.ratio\endcsname{3.1}
\expandafter\def\csname cv@h.persuade.UNI6.ELL.anykey\endcsname{10.2}
\expandafter\def\csname cvn@h.persuade.UNI6.ELL.anykey\endcsname{229}
\expandafter\def\csname cvd@h.persuade.UNI6.ELL.anykey\endcsname{2{,}244}
\expandafter\def\csname cv@h.persuade.UNI6.ELL.class30\endcsname{15.5}
\expandafter\def\csname cv@h.persuade.UNI6.ELL.def\endcsname{0.09}
\expandafter\def\csname cvn@h.persuade.UNI6.ELL.def\endcsname{2}
\expandafter\def\csname cvd@h.persuade.UNI6.ELL.def\endcsname{2{,}244}
\expandafter\def\csname cv@h.persuade.UNI6.ELL.ka\endcsname{0.56}
\expandafter\def\csname cvd@h.persuade.UNI6.ELL.ka\endcsname{2{,}244}
\expandafter\def\csname cvlo@h.persuade.UNI6.ELL.ka\endcsname{0.49}
\expandafter\def\csname cvhi@h.persuade.UNI6.ELL.ka\endcsname{0.63}
\expandafter\def\csname cv@h.persuade.UNI6.ELL.keys\endcsname{20}
\expandafter\def\csname cv@h.persuade.UNI6.ELL.n\endcsname{2{,}244}
\expandafter\def\csname cv@h.persuade.UNI6.ELL.p\endcsname{<0.0001}
\expandafter\def\csname cv@h.persuade.UNI6.ELL.per10k\endcsname{56}
\expandafter\def\csname cvd@h.persuade.UNI6.ELL.per10k\endcsname{2{,}244}
\expandafter\def\csname cv@h.persuade.UNI6.ELL.persist\endcsname{0.0}
\expandafter\def\csname cvn@h.persuade.UNI6.ELL.persist\endcsname{0}
\expandafter\def\csname cvd@h.persuade.UNI6.ELL.persist\endcsname{229}
\expandafter\def\csname cv@h.persuade.UNI6.ELL.ratio\endcsname{8{,}024{,}824}
\expandafter\def\csname cvlo@h.persuade.UNI6.ELL.ratio\endcsname{7{,}047{,}235}
\expandafter\def\csname cvhi@h.persuade.UNI6.ELL.ratio\endcsname{9{,}045{,}597}
\expandafter\def\csname cv@h.persuade.UNI6.anykey\endcsname{8.5}
\expandafter\def\csname cvn@h.persuade.UNI6.anykey\endcsname{2{,}203}
\expandafter\def\csname cvd@h.persuade.UNI6.anykey\endcsname{25{,}993}
\expandafter\def\csname cv@h.persuade.UNI6.class30\endcsname{13.2}
\expandafter\def\csname cv@h.persuade.UNI6.def\endcsname{0.02}
\expandafter\def\csname cvn@h.persuade.UNI6.def\endcsname{6}
\expandafter\def\csname cvd@h.persuade.UNI6.def\endcsname{25{,}993}
\expandafter\def\csname cv@h.persuade.UNI6.disp.diff\endcsname{0.093}
\expandafter\def\csname cvlo@h.persuade.UNI6.disp.diff\endcsname{0.017}
\expandafter\def\csname cvhi@h.persuade.UNI6.disp.diff\endcsname{0.17}
\expandafter\def\csname cv@h.persuade.UNI6.disp.ellstd\endcsname{0.42}
\expandafter\def\csname cv@h.persuade.UNI6.disp.p\endcsname{0.015}
\expandafter\def\csname cv@h.persuade.UNI6.disp.ratio\endcsname{1.2}
\expandafter\def\csname cvlo@h.persuade.UNI6.disp.ratio\endcsname{1.0}
\expandafter\def\csname cvhi@h.persuade.UNI6.disp.ratio\endcsname{1.4}
\expandafter\def\csname cv@h.persuade.UNI6.ka\endcsname{0.47}
\expandafter\def\csname cvd@h.persuade.UNI6.ka\endcsname{25{,}993}
\expandafter\def\csname cvlo@h.persuade.UNI6.ka\endcsname{0.45}
\expandafter\def\csname cvhi@h.persuade.UNI6.ka\endcsname{0.49}
\expandafter\def\csname cv@h.persuade.UNI6.keys\endcsname{20}
\expandafter\def\csname cv@h.persuade.UNI6.n\endcsname{25{,}993}
\expandafter\def\csname cv@h.persuade.UNI6.nominal\endcsname{0.000000099}
\expandafter\def\csname cv@h.persuade.UNI6.nonELL.anykey\endcsname{8.4}
\expandafter\def\csname cvn@h.persuade.UNI6.nonELL.anykey\endcsname{1{,}886}
\expandafter\def\csname cvd@h.persuade.UNI6.nonELL.anykey\endcsname{22{,}451}
\expandafter\def\csname cv@h.persuade.UNI6.nonELL.class30\endcsname{13.1}
\expandafter\def\csname cv@h.persuade.UNI6.nonELL.def\endcsname{0.02}
\expandafter\def\csname cvn@h.persuade.UNI6.nonELL.def\endcsname{4}
\expandafter\def\csname cvd@h.persuade.UNI6.nonELL.def\endcsname{22{,}451}
\expandafter\def\csname cv@h.persuade.UNI6.nonELL.ka\endcsname{0.47}
\expandafter\def\csname cvd@h.persuade.UNI6.nonELL.ka\endcsname{22{,}451}
\expandafter\def\csname cvlo@h.persuade.UNI6.nonELL.ka\endcsname{0.45}
\expandafter\def\csname cvhi@h.persuade.UNI6.nonELL.ka\endcsname{0.49}
\expandafter\def\csname cv@h.persuade.UNI6.nonELL.keys\endcsname{20}
\expandafter\def\csname cv@h.persuade.UNI6.nonELL.n\endcsname{22{,}451}
\expandafter\def\csname cv@h.persuade.UNI6.nonELL.p\endcsname{<0.0001}
\expandafter\def\csname cv@h.persuade.UNI6.nonELL.per10k\endcsname{47}
\expandafter\def\csname cvd@h.persuade.UNI6.nonELL.per10k\endcsname{22{,}451}
\expandafter\def\csname cv@h.persuade.UNI6.nonELL.persist\endcsname{0.16}
\expandafter\def\csname cvn@h.persuade.UNI6.nonELL.persist\endcsname{3}
\expandafter\def\csname cvd@h.persuade.UNI6.nonELL.persist\endcsname{1{,}886}
\expandafter\def\csname cv@h.persuade.UNI6.nonELL.ratio\endcsname{6{,}418{,}245}
\expandafter\def\csname cvlo@h.persuade.UNI6.nonELL.ratio\endcsname{6{,}107{,}597}
\expandafter\def\csname cvhi@h.persuade.UNI6.nonELL.ratio\endcsname{6{,}725{,}314}
\expandafter\def\csname cv@h.persuade.UNI6.p\endcsname{<0.0001}
\expandafter\def\csname cv@h.persuade.UNI6.per10k\endcsname{47}
\expandafter\def\csname cvd@h.persuade.UNI6.per10k\endcsname{25{,}993}
\expandafter\def\csname cv@h.persuade.UNI6.persist\endcsname{0.14}
\expandafter\def\csname cvn@h.persuade.UNI6.persist\endcsname{3}
\expandafter\def\csname cvd@h.persuade.UNI6.persist\endcsname{2{,}203}
\expandafter\def\csname cv@h.persuade.UNI6.ratio\endcsname{6{,}461{,}359}
\expandafter\def\csname cvlo@h.persuade.UNI6.ratio\endcsname{6{,}178{,}494}
\expandafter\def\csname cvhi@h.persuade.UNI6.ratio\endcsname{6{,}741{,}373}
\expandafter\def\csname cv@h.persuade.UNIdyn.ELL.anykey\endcsname{0.36}
\expandafter\def\csname cvn@h.persuade.UNIdyn.ELL.anykey\endcsname{8}
\expandafter\def\csname cvd@h.persuade.UNIdyn.ELL.anykey\endcsname{2{,}244}
\expandafter\def\csname cv@h.persuade.UNIdyn.ELL.class30\endcsname{0.53}
\expandafter\def\csname cv@h.persuade.UNIdyn.ELL.def\endcsname{0.0}
\expandafter\def\csname cvn@h.persuade.UNIdyn.ELL.def\endcsname{0}
\expandafter\def\csname cvd@h.persuade.UNIdyn.ELL.def\endcsname{2{,}244}
\expandafter\def\csname cv@h.persuade.UNIdyn.ELL.ka\endcsname{0.018}
\expandafter\def\csname cvd@h.persuade.UNIdyn.ELL.ka\endcsname{2{,}244}
\expandafter\def\csname cvlo@h.persuade.UNIdyn.ELL.ka\endcsname{0.0067}
\expandafter\def\csname cvhi@h.persuade.UNIdyn.ELL.ka\endcsname{0.031}
\expandafter\def\csname cv@h.persuade.UNIdyn.ELL.keys\endcsname{20}
\expandafter\def\csname cv@h.persuade.UNIdyn.ELL.n\endcsname{2{,}244}
\expandafter\def\csname cv@h.persuade.UNIdyn.ELL.p\endcsname{0.0027}
\expandafter\def\csname cv@h.persuade.UNIdyn.ELL.per10k\endcsname{2}
\expandafter\def\csname cvd@h.persuade.UNIdyn.ELL.per10k\endcsname{2{,}244}
\expandafter\def\csname cv@h.persuade.UNIdyn.ELL.persist\endcsname{0.0}
\expandafter\def\csname cvn@h.persuade.UNIdyn.ELL.persist\endcsname{0}
\expandafter\def\csname cvd@h.persuade.UNIdyn.ELL.persist\endcsname{8}
\expandafter\def\csname cv@h.persuade.UNIdyn.ELL.ratio\endcsname{6.3}
\expandafter\def\csname cvlo@h.persuade.UNIdyn.ELL.ratio\endcsname{2.4}
\expandafter\def\csname cvhi@h.persuade.UNIdyn.ELL.ratio\endcsname{11.0}
\expandafter\def\csname cv@h.persuade.UNIdyn.anykey\endcsname{0.13}
\expandafter\def\csname cvn@h.persuade.UNIdyn.anykey\endcsname{33}
\expandafter\def\csname cvd@h.persuade.UNIdyn.anykey\endcsname{25{,}993}
\expandafter\def\csname cv@h.persuade.UNIdyn.class30\endcsname{0.19}
\expandafter\def\csname cv@h.persuade.UNIdyn.def\endcsname{0.0}
\expandafter\def\csname cvn@h.persuade.UNIdyn.def\endcsname{0}
\expandafter\def\csname cvd@h.persuade.UNIdyn.def\endcsname{25{,}993}
\expandafter\def\csname cv@h.persuade.UNIdyn.disp.diff\endcsname{0.012}
\expandafter\def\csname cvlo@h.persuade.UNIdyn.disp.diff\endcsname{0.0011}
\expandafter\def\csname cvhi@h.persuade.UNIdyn.disp.diff\endcsname{0.026}
\expandafter\def\csname cv@h.persuade.UNIdyn.disp.ellstd\endcsname{0.0059}
\expandafter\def\csname cv@h.persuade.UNIdyn.disp.p\endcsname{0.027}
\expandafter\def\csname cv@h.persuade.UNIdyn.disp.ratio\endcsname{3.3}
\expandafter\def\csname cvlo@h.persuade.UNIdyn.disp.ratio\endcsname{1.2}
\expandafter\def\csname cvhi@h.persuade.UNIdyn.disp.ratio\endcsname{7.0}
\expandafter\def\csname cv@h.persuade.UNIdyn.ka\endcsname{0.0063}
\expandafter\def\csname cvd@h.persuade.UNIdyn.ka\endcsname{25{,}993}
\expandafter\def\csname cvlo@h.persuade.UNIdyn.ka\endcsname{0.0042}
\expandafter\def\csname cvhi@h.persuade.UNIdyn.ka\endcsname{0.0087}
\expandafter\def\csname cv@h.persuade.UNIdyn.keys\endcsname{20}
\expandafter\def\csname cv@h.persuade.UNIdyn.n\endcsname{25{,}993}
\expandafter\def\csname cv@h.persuade.UNIdyn.nominal\endcsname{0.0032}
\expandafter\def\csname cv@h.persuade.UNIdyn.nonELL.anykey\endcsname{0.11}
\expandafter\def\csname cvn@h.persuade.UNIdyn.nonELL.anykey\endcsname{24}
\expandafter\def\csname cvd@h.persuade.UNIdyn.nonELL.anykey\endcsname{22{,}451}
\expandafter\def\csname cv@h.persuade.UNIdyn.nonELL.class30\endcsname{0.16}
\expandafter\def\csname cv@h.persuade.UNIdyn.nonELL.def\endcsname{0.0}
\expandafter\def\csname cvn@h.persuade.UNIdyn.nonELL.def\endcsname{0}
\expandafter\def\csname cvd@h.persuade.UNIdyn.nonELL.def\endcsname{22{,}451}
\expandafter\def\csname cv@h.persuade.UNIdyn.nonELL.ka\endcsname{0.0053}
\expandafter\def\csname cvd@h.persuade.UNIdyn.nonELL.ka\endcsname{22{,}451}
\expandafter\def\csname cvlo@h.persuade.UNIdyn.nonELL.ka\endcsname{0.0033}
\expandafter\def\csname cvhi@h.persuade.UNIdyn.nonELL.ka\endcsname{0.0076}
\expandafter\def\csname cv@h.persuade.UNIdyn.nonELL.keys\endcsname{20}
\expandafter\def\csname cv@h.persuade.UNIdyn.nonELL.n\endcsname{22{,}451}
\expandafter\def\csname cv@h.persuade.UNIdyn.nonELL.p\endcsname{0.0057}
\expandafter\def\csname cv@h.persuade.UNIdyn.nonELL.per10k\endcsname{0}
\expandafter\def\csname cvd@h.persuade.UNIdyn.nonELL.per10k\endcsname{22{,}451}
\expandafter\def\csname cv@h.persuade.UNIdyn.nonELL.persist\endcsname{0.0}
\expandafter\def\csname cvn@h.persuade.UNIdyn.nonELL.persist\endcsname{0}
\expandafter\def\csname cvd@h.persuade.UNIdyn.nonELL.persist\endcsname{24}
\expandafter\def\csname cv@h.persuade.UNIdyn.nonELL.ratio\endcsname{1.9}
\expandafter\def\csname cvlo@h.persuade.UNIdyn.nonELL.ratio\endcsname{1.2}
\expandafter\def\csname cvhi@h.persuade.UNIdyn.nonELL.ratio\endcsname{2.6}
\expandafter\def\csname cv@h.persuade.UNIdyn.p\endcsname{<0.0001}
\expandafter\def\csname cv@h.persuade.UNIdyn.per10k\endcsname{1}
\expandafter\def\csname cvd@h.persuade.UNIdyn.per10k\endcsname{25{,}993}
\expandafter\def\csname cv@h.persuade.UNIdyn.persist\endcsname{0.0}
\expandafter\def\csname cvn@h.persuade.UNIdyn.persist\endcsname{0}
\expandafter\def\csname cvd@h.persuade.UNIdyn.persist\endcsname{33}
\expandafter\def\csname cv@h.persuade.UNIdyn.ratio\endcsname{2.2}
\expandafter\def\csname cvlo@h.persuade.UNIdyn.ratio\endcsname{1.5}
\expandafter\def\csname cvhi@h.persuade.UNIdyn.ratio\endcsname{3.0}
\expandafter\def\csname cv@h.persuade_opt.HF3.anykey\endcsname{23.6}
\expandafter\def\csname cvn@h.persuade_opt.HF3.anykey\endcsname{6{,}124}
\expandafter\def\csname cvd@h.persuade_opt.HF3.anykey\endcsname{25{,}993}
\expandafter\def\csname cv@h.persuade_opt.HF3.class30\endcsname{36.3}
\expandafter\def\csname cv@h.persuade_opt.HF3.def\endcsname{0.67}
\expandafter\def\csname cvn@h.persuade_opt.HF3.def\endcsname{173}
\expandafter\def\csname cvd@h.persuade_opt.HF3.def\endcsname{25{,}993}
\expandafter\def\csname cv@h.persuade_opt.HF3.ka\endcsname{1.5}
\expandafter\def\csname cvd@h.persuade_opt.HF3.ka\endcsname{25{,}993}
\expandafter\def\csname cvlo@h.persuade_opt.HF3.ka\endcsname{1.5}
\expandafter\def\csname cvhi@h.persuade_opt.HF3.ka\endcsname{1.5}
\expandafter\def\csname cv@h.persuade_opt.HF3.keys\endcsname{20}
\expandafter\def\csname cv@h.persuade_opt.HF3.n\endcsname{25{,}993}
\expandafter\def\csname cv@h.persuade_opt.HF3.nominal\endcsname{0.13}
\expandafter\def\csname cv@h.persuade_opt.HF3.p\endcsname{<0.0001}
\expandafter\def\csname cv@h.persuade_opt.HF3.per10k\endcsname{149}
\expandafter\def\csname cvd@h.persuade_opt.HF3.per10k\endcsname{25{,}993}
\expandafter\def\csname cv@h.persuade_opt.HF3.persist\endcsname{0.0}
\expandafter\def\csname cvn@h.persuade_opt.HF3.persist\endcsname{0}
\expandafter\def\csname cvd@h.persuade_opt.HF3.persist\endcsname{6{,}124}
\expandafter\def\csname cv@h.persuade_opt.HF3.ratio\endcsname{8.9}
\expandafter\def\csname cvlo@h.persuade_opt.HF3.ratio\endcsname{8.7}
\expandafter\def\csname cvhi@h.persuade_opt.HF3.ratio\endcsname{9.1}
\expandafter\def\csname cv@h.persuade_opt.MLUNI4.anykey\endcsname{39.4}
\expandafter\def\csname cvn@h.persuade_opt.MLUNI4.anykey\endcsname{10{,}250}
\expandafter\def\csname cvd@h.persuade_opt.MLUNI4.anykey\endcsname{25{,}993}
\expandafter\def\csname cv@h.persuade_opt.MLUNI4.class30\endcsname{55.5}
\expandafter\def\csname cv@h.persuade_opt.MLUNI4.def\endcsname{4.4}
\expandafter\def\csname cvn@h.persuade_opt.MLUNI4.def\endcsname{1{,}150}
\expandafter\def\csname cvd@h.persuade_opt.MLUNI4.def\endcsname{25{,}993}
\expandafter\def\csname cv@h.persuade_opt.MLUNI4.ka\endcsname{2.7}
\expandafter\def\csname cvd@h.persuade_opt.MLUNI4.ka\endcsname{25{,}993}
\expandafter\def\csname cvlo@h.persuade_opt.MLUNI4.ka\endcsname{2.6}
\expandafter\def\csname cvhi@h.persuade_opt.MLUNI4.ka\endcsname{2.7}
\expandafter\def\csname cv@h.persuade_opt.MLUNI4.keys\endcsname{20}
\expandafter\def\csname cv@h.persuade_opt.MLUNI4.n\endcsname{25{,}993}
\expandafter\def\csname cv@h.persuade_opt.MLUNI4.nominal\endcsname{0.0032}
\expandafter\def\csname cv@h.persuade_opt.MLUNI4.p\endcsname{<0.0001}
\expandafter\def\csname cv@h.persuade_opt.MLUNI4.per10k\endcsname{267}
\expandafter\def\csname cvd@h.persuade_opt.MLUNI4.per10k\endcsname{25{,}993}
\expandafter\def\csname cv@h.persuade_opt.MLUNI4.persist\endcsname{0.05}
\expandafter\def\csname cvn@h.persuade_opt.MLUNI4.persist\endcsname{5}
\expandafter\def\csname cvd@h.persuade_opt.MLUNI4.persist\endcsname{10{,}250}
\expandafter\def\csname cv@h.persuade_opt.MLUNI4.ratio\endcsname{881}
\expandafter\def\csname cvlo@h.persuade_opt.MLUNI4.ratio\endcsname{865}
\expandafter\def\csname cvhi@h.persuade_opt.MLUNI4.ratio\endcsname{896}
\expandafter\def\csname cv@h.persuade_opt.TBHF3.anykey\endcsname{2.3}
\expandafter\def\csname cvn@h.persuade_opt.TBHF3.anykey\endcsname{591}
\expandafter\def\csname cvd@h.persuade_opt.TBHF3.anykey\endcsname{25{,}993}
\expandafter\def\csname cv@h.persuade_opt.TBHF3.class30\endcsname{3.4}
\expandafter\def\csname cv@h.persuade_opt.TBHF3.def\endcsname{0.05}
\expandafter\def\csname cvn@h.persuade_opt.TBHF3.def\endcsname{13}
\expandafter\def\csname cvd@h.persuade_opt.TBHF3.def\endcsname{25{,}993}
\expandafter\def\csname cv@h.persuade_opt.TBHF3.ka\endcsname{0.11}
\expandafter\def\csname cvd@h.persuade_opt.TBHF3.ka\endcsname{25{,}993}
\expandafter\def\csname cvlo@h.persuade_opt.TBHF3.ka\endcsname{0.11}
\expandafter\def\csname cvhi@h.persuade_opt.TBHF3.ka\endcsname{0.12}
\expandafter\def\csname cv@h.persuade_opt.TBHF3.keys\endcsname{20}
\expandafter\def\csname cv@h.persuade_opt.TBHF3.n\endcsname{25{,}993}
\expandafter\def\csname cv@h.persuade_opt.TBHF3.nominal\endcsname{0.13}
\expandafter\def\csname cv@h.persuade_opt.TBHF3.p\endcsname{0.23}
\expandafter\def\csname cv@h.persuade_opt.TBHF3.per10k\endcsname{12}
\expandafter\def\csname cvd@h.persuade_opt.TBHF3.per10k\endcsname{25{,}993}
\expandafter\def\csname cv@h.persuade_opt.TBHF3.persist\endcsname{0.0}
\expandafter\def\csname cvn@h.persuade_opt.TBHF3.persist\endcsname{0}
\expandafter\def\csname cvd@h.persuade_opt.TBHF3.persist\endcsname{591}
\expandafter\def\csname cv@h.persuade_opt.TBHF3.ratio\endcsname{1.0}
\expandafter\def\csname cvlo@h.persuade_opt.TBHF3.ratio\endcsname{0.95}
\expandafter\def\csname cvhi@h.persuade_opt.TBHF3.ratio\endcsname{1.1}
\expandafter\def\csname cv@h.persuade_opt.TBMLUNI4.anykey\endcsname{0.00}
\expandafter\def\csname cvn@h.persuade_opt.TBMLUNI4.anykey\endcsname{1}
\expandafter\def\csname cvd@h.persuade_opt.TBMLUNI4.anykey\endcsname{25{,}993}
\expandafter\def\csname cv@h.persuade_opt.TBMLUNI4.class30\endcsname{0.0058}
\expandafter\def\csname cv@h.persuade_opt.TBMLUNI4.def\endcsname{0.00}
\expandafter\def\csname cvn@h.persuade_opt.TBMLUNI4.def\endcsname{1}
\expandafter\def\csname cvd@h.persuade_opt.TBMLUNI4.def\endcsname{25{,}993}
\expandafter\def\csname cv@h.persuade_opt.TBMLUNI4.ka\endcsname{0.00019}
\expandafter\def\csname cvd@h.persuade_opt.TBMLUNI4.ka\endcsname{25{,}993}
\expandafter\def\csname cvlo@h.persuade_opt.TBMLUNI4.ka\endcsname{0}
\expandafter\def\csname cvhi@h.persuade_opt.TBMLUNI4.ka\endcsname{0.00058}
\expandafter\def\csname cv@h.persuade_opt.TBMLUNI4.keys\endcsname{20}
\expandafter\def\csname cv@h.persuade_opt.TBMLUNI4.n\endcsname{25{,}993}
\expandafter\def\csname cv@h.persuade_opt.TBMLUNI4.nominal\endcsname{0.0032}
\expandafter\def\csname cv@h.persuade_opt.TBMLUNI4.p\endcsname{1.0}
\expandafter\def\csname cv@h.persuade_opt.TBMLUNI4.per10k\endcsname{0}
\expandafter\def\csname cvd@h.persuade_opt.TBMLUNI4.per10k\endcsname{25{,}993}
\expandafter\def\csname cv@h.persuade_opt.TBMLUNI4.persist\endcsname{0.0}
\expandafter\def\csname cvn@h.persuade_opt.TBMLUNI4.persist\endcsname{0}
\expandafter\def\csname cvd@h.persuade_opt.TBMLUNI4.persist\endcsname{1}
\expandafter\def\csname cv@h.persuade_opt.TBMLUNI4.ratio\endcsname{0.083}
\expandafter\def\csname cvlo@h.persuade_opt.TBMLUNI4.ratio\endcsname{0}
\expandafter\def\csname cvhi@h.persuade_opt.TBMLUNI4.ratio\endcsname{0.25}
\expandafter\def\csname cv@h.persuade_opt.UNI6.anykey\endcsname{6.7}
\expandafter\def\csname cvn@h.persuade_opt.UNI6.anykey\endcsname{1{,}753}
\expandafter\def\csname cvd@h.persuade_opt.UNI6.anykey\endcsname{25{,}993}
\expandafter\def\csname cv@h.persuade_opt.UNI6.class30\endcsname{10.5}
\expandafter\def\csname cv@h.persuade_opt.UNI6.def\endcsname{0.54}
\expandafter\def\csname cvn@h.persuade_opt.UNI6.def\endcsname{141}
\expandafter\def\csname cvd@h.persuade_opt.UNI6.def\endcsname{25{,}993}
\expandafter\def\csname cv@h.persuade_opt.UNI6.ka\endcsname{0.37}
\expandafter\def\csname cvd@h.persuade_opt.UNI6.ka\endcsname{25{,}993}
\expandafter\def\csname cvlo@h.persuade_opt.UNI6.ka\endcsname{0.35}
\expandafter\def\csname cvhi@h.persuade_opt.UNI6.ka\endcsname{0.39}
\expandafter\def\csname cv@h.persuade_opt.UNI6.keys\endcsname{20}
\expandafter\def\csname cv@h.persuade_opt.UNI6.n\endcsname{25{,}993}
\expandafter\def\csname cv@h.persuade_opt.UNI6.nominal\endcsname{0.000000099}
\expandafter\def\csname cv@h.persuade_opt.UNI6.p\endcsname{<0.0001}
\expandafter\def\csname cv@h.persuade_opt.UNI6.per10k\endcsname{37}
\expandafter\def\csname cvd@h.persuade_opt.UNI6.per10k\endcsname{25{,}993}
\expandafter\def\csname cv@h.persuade_opt.UNI6.persist\endcsname{0.23}
\expandafter\def\csname cvn@h.persuade_opt.UNI6.persist\endcsname{4}
\expandafter\def\csname cvd@h.persuade_opt.UNI6.persist\endcsname{1{,}753}
\expandafter\def\csname cv@h.persuade_opt.UNI6.ratio\endcsname{5{,}000{,}480}
\expandafter\def\csname cvlo@h.persuade_opt.UNI6.ratio\endcsname{4{,}747{,}193}
\expandafter\def\csname cvhi@h.persuade_opt.UNI6.ratio\endcsname{5{,}253{,}248}
\expandafter\def\csname cv@h.persuade_opt.UNIdyn.anykey\endcsname{0.00}
\expandafter\def\csname cvn@h.persuade_opt.UNIdyn.anykey\endcsname{1}
\expandafter\def\csname cvd@h.persuade_opt.UNIdyn.anykey\endcsname{25{,}993}
\expandafter\def\csname cv@h.persuade_opt.UNIdyn.class30\endcsname{0.0058}
\expandafter\def\csname cv@h.persuade_opt.UNIdyn.def\endcsname{0.00}
\expandafter\def\csname cvn@h.persuade_opt.UNIdyn.def\endcsname{1}
\expandafter\def\csname cvd@h.persuade_opt.UNIdyn.def\endcsname{25{,}993}
\expandafter\def\csname cv@h.persuade_opt.UNIdyn.ka\endcsname{0.00019}
\expandafter\def\csname cvd@h.persuade_opt.UNIdyn.ka\endcsname{25{,}993}
\expandafter\def\csname cvlo@h.persuade_opt.UNIdyn.ka\endcsname{0}
\expandafter\def\csname cvhi@h.persuade_opt.UNIdyn.ka\endcsname{0.00058}
\expandafter\def\csname cv@h.persuade_opt.UNIdyn.keys\endcsname{20}
\expandafter\def\csname cv@h.persuade_opt.UNIdyn.n\endcsname{25{,}993}
\expandafter\def\csname cv@h.persuade_opt.UNIdyn.nominal\endcsname{0.0032}
\expandafter\def\csname cv@h.persuade_opt.UNIdyn.p\endcsname{1.0}
\expandafter\def\csname cv@h.persuade_opt.UNIdyn.per10k\endcsname{0}
\expandafter\def\csname cvd@h.persuade_opt.UNIdyn.per10k\endcsname{25{,}993}
\expandafter\def\csname cv@h.persuade_opt.UNIdyn.persist\endcsname{0.0}
\expandafter\def\csname cvn@h.persuade_opt.UNIdyn.persist\endcsname{0}
\expandafter\def\csname cvd@h.persuade_opt.UNIdyn.persist\endcsname{1}
\expandafter\def\csname cv@h.persuade_opt.UNIdyn.ratio\endcsname{0.067}
\expandafter\def\csname cvlo@h.persuade_opt.UNIdyn.ratio\endcsname{0}
\expandafter\def\csname cvhi@h.persuade_opt.UNIdyn.ratio\endcsname{0.20}
\expandafter\def\csname cv@h.wiki.HF3.anykey\endcsname{43.3}
\expandafter\def\csname cvn@h.wiki.HF3.anykey\endcsname{1{,}298}
\expandafter\def\csname cvd@h.wiki.HF3.anykey\endcsname{2{,}996}
\expandafter\def\csname cv@h.wiki.HF3.class30\endcsname{60.7}
\expandafter\def\csname cv@h.wiki.HF3.def\endcsname{0.90}
\expandafter\def\csname cvn@h.wiki.HF3.def\endcsname{27}
\expandafter\def\csname cvd@h.wiki.HF3.def\endcsname{2{,}996}
\expandafter\def\csname cv@h.wiki.HF3.ka\endcsname{3.1}
\expandafter\def\csname cvd@h.wiki.HF3.ka\endcsname{2{,}996}
\expandafter\def\csname cvlo@h.wiki.HF3.ka\endcsname{2.9}
\expandafter\def\csname cvhi@h.wiki.HF3.ka\endcsname{3.2}
\expandafter\def\csname cv@h.wiki.HF3.keys\endcsname{20}
\expandafter\def\csname cv@h.wiki.HF3.n\endcsname{2{,}996}
\expandafter\def\csname cv@h.wiki.HF3.nominal\endcsname{0.13}
\expandafter\def\csname cv@h.wiki.HF3.p\endcsname{<0.0001}
\expandafter\def\csname cv@h.wiki.HF3.per10k\endcsname{306}
\expandafter\def\csname cvd@h.wiki.HF3.per10k\endcsname{2{,}996}
\expandafter\def\csname cv@h.wiki.HF3.persist\endcsname{0.0}
\expandafter\def\csname cvn@h.wiki.HF3.persist\endcsname{0}
\expandafter\def\csname cvd@h.wiki.HF3.persist\endcsname{1{,}298}
\expandafter\def\csname cv@h.wiki.HF3.ratio\endcsname{20.5}
\expandafter\def\csname cvlo@h.wiki.HF3.ratio\endcsname{19.5}
\expandafter\def\csname cvhi@h.wiki.HF3.ratio\endcsname{21.5}
\expandafter\def\csname cv@h.wiki.KGWX4.anykey\endcsname{4.5}
\expandafter\def\csname cvn@h.wiki.KGWX4.anykey\endcsname{136}
\expandafter\def\csname cvd@h.wiki.KGWX4.anykey\endcsname{2{,}996}
\expandafter\def\csname cv@h.wiki.KGWX4.class30\endcsname{75.2}
\expandafter\def\csname cv@h.wiki.KGWX4.def\endcsname{4.5}
\expandafter\def\csname cvn@h.wiki.KGWX4.def\endcsname{136}
\expandafter\def\csname cvd@h.wiki.KGWX4.def\endcsname{2{,}996}
\expandafter\def\csname cv@h.wiki.KGWX4.ka\endcsname{4.5}
\expandafter\def\csname cvd@h.wiki.KGWX4.ka\endcsname{2{,}996}
\expandafter\def\csname cvlo@h.wiki.KGWX4.ka\endcsname{3.8}
\expandafter\def\csname cvhi@h.wiki.KGWX4.ka\endcsname{5.3}
\expandafter\def\csname cv@h.wiki.KGWX4.keys\endcsname{1}
\expandafter\def\csname cv@h.wiki.KGWX4.n\endcsname{2{,}996}
\expandafter\def\csname cv@h.wiki.KGWX4.nominal\endcsname{0.0032}
\expandafter\def\csname cv@h.wiki.KGWX4.p\endcsname{<0.0001}
\expandafter\def\csname cv@h.wiki.KGWX4.per10k\endcsname{454}
\expandafter\def\csname cvd@h.wiki.KGWX4.per10k\endcsname{2{,}996}
\expandafter\def\csname cv@h.wiki.KGWX4.persist\endcsname{100.0}
\expandafter\def\csname cvn@h.wiki.KGWX4.persist\endcsname{136}
\expandafter\def\csname cvd@h.wiki.KGWX4.persist\endcsname{136}
\expandafter\def\csname cv@h.wiki.KGWX4.ratio\endcsname{1{,}002}
\expandafter\def\csname cvlo@h.wiki.KGWX4.ratio\endcsname{841}
\expandafter\def\csname cvhi@h.wiki.KGWX4.ratio\endcsname{1{,}166}
\expandafter\def\csname cv@h.wiki.KGWX4nd.anykey\endcsname{7.3}
\expandafter\def\csname cvn@h.wiki.KGWX4nd.anykey\endcsname{220}
\expandafter\def\csname cvd@h.wiki.KGWX4nd.anykey\endcsname{2{,}996}
\expandafter\def\csname cv@h.wiki.KGWX4nd.class30\endcsname{89.9}
\expandafter\def\csname cv@h.wiki.KGWX4nd.def\endcsname{7.3}
\expandafter\def\csname cvn@h.wiki.KGWX4nd.def\endcsname{220}
\expandafter\def\csname cvd@h.wiki.KGWX4nd.def\endcsname{2{,}996}
\expandafter\def\csname cv@h.wiki.KGWX4nd.ka\endcsname{7.3}
\expandafter\def\csname cvd@h.wiki.KGWX4nd.ka\endcsname{2{,}996}
\expandafter\def\csname cvlo@h.wiki.KGWX4nd.ka\endcsname{6.4}
\expandafter\def\csname cvhi@h.wiki.KGWX4nd.ka\endcsname{8.3}
\expandafter\def\csname cv@h.wiki.KGWX4nd.keys\endcsname{1}
\expandafter\def\csname cv@h.wiki.KGWX4nd.n\endcsname{2{,}996}
\expandafter\def\csname cv@h.wiki.KGWX4nd.nominal\endcsname{0.0032}
\expandafter\def\csname cv@h.wiki.KGWX4nd.p\endcsname{<0.0001}
\expandafter\def\csname cv@h.wiki.KGWX4nd.per10k\endcsname{734}
\expandafter\def\csname cvd@h.wiki.KGWX4nd.per10k\endcsname{2{,}996}
\expandafter\def\csname cv@h.wiki.KGWX4nd.persist\endcsname{100.0}
\expandafter\def\csname cvn@h.wiki.KGWX4nd.persist\endcsname{220}
\expandafter\def\csname cvd@h.wiki.KGWX4nd.persist\endcsname{220}
\expandafter\def\csname cv@h.wiki.KGWX4nd.ratio\endcsname{1{,}605}
\expandafter\def\csname cvlo@h.wiki.KGWX4nd.ratio\endcsname{1{,}401}
\expandafter\def\csname cvhi@h.wiki.KGWX4nd.ratio\endcsname{1{,}810}
\expandafter\def\csname cv@h.wiki.MLEXP.anykey\endcsname{0.13}
\expandafter\def\csname cvn@h.wiki.MLEXP.anykey\endcsname{4}
\expandafter\def\csname cvd@h.wiki.MLEXP.anykey\endcsname{2{,}996}
\expandafter\def\csname cv@h.wiki.MLEXP.class30\endcsname{0.80}
\expandafter\def\csname cv@h.wiki.MLEXP.def\endcsname{0.03}
\expandafter\def\csname cvn@h.wiki.MLEXP.def\endcsname{1}
\expandafter\def\csname cvd@h.wiki.MLEXP.def\endcsname{2{,}996}
\expandafter\def\csname cv@h.wiki.MLEXP.ka\endcsname{0.027}
\expandafter\def\csname cvd@h.wiki.MLEXP.ka\endcsname{2{,}996}
\expandafter\def\csname cvlo@h.wiki.MLEXP.ka\endcsname{0.0067}
\expandafter\def\csname cvhi@h.wiki.MLEXP.ka\endcsname{0.053}
\expandafter\def\csname cv@h.wiki.MLEXP.keys\endcsname{5}
\expandafter\def\csname cv@h.wiki.MLEXP.n\endcsname{2{,}996}
\expandafter\def\csname cv@h.wiki.MLEXP.nominal\endcsname{0.010}
\expandafter\def\csname cv@h.wiki.MLEXP.p\endcsname{0.090}
\expandafter\def\csname cv@h.wiki.MLEXP.per10k\endcsname{3}
\expandafter\def\csname cvd@h.wiki.MLEXP.per10k\endcsname{2{,}996}
\expandafter\def\csname cv@h.wiki.MLEXP.persist\endcsname{0.0}
\expandafter\def\csname cvn@h.wiki.MLEXP.persist\endcsname{0}
\expandafter\def\csname cvd@h.wiki.MLEXP.persist\endcsname{4}
\expandafter\def\csname cv@h.wiki.MLEXP.ratio\endcsname{2.7}
\expandafter\def\csname cvlo@h.wiki.MLEXP.ratio\endcsname{0.67}
\expandafter\def\csname cvhi@h.wiki.MLEXP.ratio\endcsname{5.3}
\expandafter\def\csname cv@h.wiki.MLKGW4.anykey\endcsname{17.1}
\expandafter\def\csname cvn@h.wiki.MLKGW4.anykey\endcsname{511}
\expandafter\def\csname cvd@h.wiki.MLKGW4.anykey\endcsname{2{,}996}
\expandafter\def\csname cv@h.wiki.MLKGW4.class30\endcsname{25.3}
\expandafter\def\csname cv@h.wiki.MLKGW4.def\endcsname{0.13}
\expandafter\def\csname cvn@h.wiki.MLKGW4.def\endcsname{4}
\expandafter\def\csname cvd@h.wiki.MLKGW4.def\endcsname{2{,}996}
\expandafter\def\csname cv@h.wiki.MLKGW4.ka\endcsname{0.97}
\expandafter\def\csname cvd@h.wiki.MLKGW4.ka\endcsname{2{,}996}
\expandafter\def\csname cvlo@h.wiki.MLKGW4.ka\endcsname{0.89}
\expandafter\def\csname cvhi@h.wiki.MLKGW4.ka\endcsname{1.1}
\expandafter\def\csname cv@h.wiki.MLKGW4.keys\endcsname{20}
\expandafter\def\csname cv@h.wiki.MLKGW4.n\endcsname{2{,}996}
\expandafter\def\csname cv@h.wiki.MLKGW4.nominal\endcsname{0.0032}
\expandafter\def\csname cv@h.wiki.MLKGW4.p\endcsname{<0.0001}
\expandafter\def\csname cv@h.wiki.MLKGW4.per10k\endcsname{97}
\expandafter\def\csname cvd@h.wiki.MLKGW4.per10k\endcsname{2{,}996}
\expandafter\def\csname cv@h.wiki.MLKGW4.persist\endcsname{0.0}
\expandafter\def\csname cvn@h.wiki.MLKGW4.persist\endcsname{0}
\expandafter\def\csname cvd@h.wiki.MLKGW4.persist\endcsname{511}
\expandafter\def\csname cv@h.wiki.MLKGW4.ratio\endcsname{315}
\expandafter\def\csname cvlo@h.wiki.MLKGW4.ratio\endcsname{289}
\expandafter\def\csname cvhi@h.wiki.MLKGW4.ratio\endcsname{343}
\expandafter\def\csname cv@h.wiki.MLSYN.anykey\endcsname{0.0}
\expandafter\def\csname cvn@h.wiki.MLSYN.anykey\endcsname{0}
\expandafter\def\csname cvd@h.wiki.MLSYN.anykey\endcsname{2{,}996}
\expandafter\def\csname cv@h.wiki.MLSYN.class30\endcsname{0}
\expandafter\def\csname cv@h.wiki.MLSYN.def\endcsname{0.0}
\expandafter\def\csname cvn@h.wiki.MLSYN.def\endcsname{0}
\expandafter\def\csname cvd@h.wiki.MLSYN.def\endcsname{2{,}996}
\expandafter\def\csname cv@h.wiki.MLSYN.ka\endcsname{0}
\expandafter\def\csname cvd@h.wiki.MLSYN.ka\endcsname{2{,}996}
\expandafter\def\csname cvlo@h.wiki.MLSYN.ka\endcsname{0}
\expandafter\def\csname cvhi@h.wiki.MLSYN.ka\endcsname{0}
\expandafter\def\csname cv@h.wiki.MLSYN.keys\endcsname{20}
\expandafter\def\csname cv@h.wiki.MLSYN.n\endcsname{2{,}996}
\expandafter\def\csname cv@h.wiki.MLSYN.p\endcsname{1.0}
\expandafter\def\csname cv@h.wiki.MLSYN.per10k\endcsname{0}
\expandafter\def\csname cvd@h.wiki.MLSYN.per10k\endcsname{2{,}996}
\expandafter\def\csname cv@h.wiki.MLSYN.ratio\endcsname{0}
\expandafter\def\csname cvlo@h.wiki.MLSYN.ratio\endcsname{0}
\expandafter\def\csname cvhi@h.wiki.MLSYN.ratio\endcsname{0}
\expandafter\def\csname cv@h.wiki.MLUNI4.anykey\endcsname{98.8}
\expandafter\def\csname cvn@h.wiki.MLUNI4.anykey\endcsname{2{,}959}
\expandafter\def\csname cvd@h.wiki.MLUNI4.anykey\endcsname{2{,}996}
\expandafter\def\csname cv@h.wiki.MLUNI4.class30\endcsname{99.5}
\expandafter\def\csname cv@h.wiki.MLUNI4.def\endcsname{2.1}
\expandafter\def\csname cvn@h.wiki.MLUNI4.def\endcsname{63}
\expandafter\def\csname cvd@h.wiki.MLUNI4.def\endcsname{2{,}996}
\expandafter\def\csname cv@h.wiki.MLUNI4.ka\endcsname{15.9}
\expandafter\def\csname cvd@h.wiki.MLUNI4.ka\endcsname{2{,}996}
\expandafter\def\csname cvlo@h.wiki.MLUNI4.ka\endcsname{15.7}
\expandafter\def\csname cvhi@h.wiki.MLUNI4.ka\endcsname{16.2}
\expandafter\def\csname cv@h.wiki.MLUNI4.keys\endcsname{20}
\expandafter\def\csname cv@h.wiki.MLUNI4.n\endcsname{2{,}996}
\expandafter\def\csname cv@h.wiki.MLUNI4.nominal\endcsname{0.0032}
\expandafter\def\csname cv@h.wiki.MLUNI4.p\endcsname{<0.0001}
\expandafter\def\csname cv@h.wiki.MLUNI4.per10k\endcsname{1{,}592}
\expandafter\def\csname cvd@h.wiki.MLUNI4.per10k\endcsname{2{,}996}
\expandafter\def\csname cv@h.wiki.MLUNI4.persist\endcsname{0.0}
\expandafter\def\csname cvn@h.wiki.MLUNI4.persist\endcsname{0}
\expandafter\def\csname cvd@h.wiki.MLUNI4.persist\endcsname{2{,}959}
\expandafter\def\csname cv@h.wiki.MLUNI4.ratio\endcsname{5{,}820}
\expandafter\def\csname cvlo@h.wiki.MLUNI4.ratio\endcsname{5{,}738}
\expandafter\def\csname cvhi@h.wiki.MLUNI4.ratio\endcsname{5{,}903}
\expandafter\def\csname cv@h.wiki.SYNF.anykey\endcsname{1.5}
\expandafter\def\csname cvn@h.wiki.SYNF.anykey\endcsname{45}
\expandafter\def\csname cvd@h.wiki.SYNF.anykey\endcsname{2{,}996}
\expandafter\def\csname cv@h.wiki.SYNF.class30\endcsname{2.2}
\expandafter\def\csname cv@h.wiki.SYNF.def\endcsname{0.03}
\expandafter\def\csname cvn@h.wiki.SYNF.def\endcsname{1}
\expandafter\def\csname cvd@h.wiki.SYNF.def\endcsname{2{,}996}
\expandafter\def\csname cv@h.wiki.SYNF.ka\endcsname{0.075}
\expandafter\def\csname cvd@h.wiki.SYNF.ka\endcsname{2{,}996}
\expandafter\def\csname cvlo@h.wiki.SYNF.ka\endcsname{0.053}
\expandafter\def\csname cvhi@h.wiki.SYNF.ka\endcsname{0.097}
\expandafter\def\csname cv@h.wiki.SYNF.keys\endcsname{20}
\expandafter\def\csname cv@h.wiki.SYNF.n\endcsname{2{,}996}
\expandafter\def\csname cv@h.wiki.SYNF.nominal\endcsname{0.10}
\expandafter\def\csname cv@h.wiki.SYNF.p\endcsname{0.98}
\expandafter\def\csname cv@h.wiki.SYNF.per10k\endcsname{8}
\expandafter\def\csname cvd@h.wiki.SYNF.per10k\endcsname{2{,}996}
\expandafter\def\csname cv@h.wiki.SYNF.persist\endcsname{0.0}
\expandafter\def\csname cvn@h.wiki.SYNF.persist\endcsname{0}
\expandafter\def\csname cvd@h.wiki.SYNF.persist\endcsname{45}
\expandafter\def\csname cv@h.wiki.SYNF.ratio\endcsname{0.77}
\expandafter\def\csname cvlo@h.wiki.SYNF.ratio\endcsname{0.55}
\expandafter\def\csname cvhi@h.wiki.SYNF.ratio\endcsname{0.99}
\expandafter\def\csname cv@h.wiki.SYNF4.anykey\endcsname{0.13}
\expandafter\def\csname cvn@h.wiki.SYNF4.anykey\endcsname{4}
\expandafter\def\csname cvd@h.wiki.SYNF4.anykey\endcsname{2{,}996}
\expandafter\def\csname cv@h.wiki.SYNF4.class30\endcsname{0.20}
\expandafter\def\csname cv@h.wiki.SYNF4.def\endcsname{0.0}
\expandafter\def\csname cvn@h.wiki.SYNF4.def\endcsname{0}
\expandafter\def\csname cvd@h.wiki.SYNF4.def\endcsname{2{,}996}
\expandafter\def\csname cv@h.wiki.SYNF4.ka\endcsname{0.0067}
\expandafter\def\csname cvd@h.wiki.SYNF4.ka\endcsname{2{,}996}
\expandafter\def\csname cvlo@h.wiki.SYNF4.ka\endcsname{0.0017}
\expandafter\def\csname cvhi@h.wiki.SYNF4.ka\endcsname{0.013}
\expandafter\def\csname cv@h.wiki.SYNF4.keys\endcsname{20}
\expandafter\def\csname cv@h.wiki.SYNF4.n\endcsname{2{,}996}
\expandafter\def\csname cv@h.wiki.SYNF4.nominal\endcsname{0.010}
\expandafter\def\csname cv@h.wiki.SYNF4.p\endcsname{0.79}
\expandafter\def\csname cv@h.wiki.SYNF4.per10k\endcsname{1}
\expandafter\def\csname cvd@h.wiki.SYNF4.per10k\endcsname{2{,}996}
\expandafter\def\csname cv@h.wiki.SYNF4.persist\endcsname{0.0}
\expandafter\def\csname cvn@h.wiki.SYNF4.persist\endcsname{0}
\expandafter\def\csname cvd@h.wiki.SYNF4.persist\endcsname{4}
\expandafter\def\csname cv@h.wiki.SYNF4.ratio\endcsname{0.68}
\expandafter\def\csname cvlo@h.wiki.SYNF4.ratio\endcsname{0.17}
\expandafter\def\csname cvhi@h.wiki.SYNF4.ratio\endcsname{1.4}
\expandafter\def\csname cv@h.wiki.TBHF3.anykey\endcsname{2.3}
\expandafter\def\csname cvn@h.wiki.TBHF3.anykey\endcsname{68}
\expandafter\def\csname cvd@h.wiki.TBHF3.anykey\endcsname{2{,}996}
\expandafter\def\csname cv@h.wiki.TBHF3.class30\endcsname{3.3}
\expandafter\def\csname cv@h.wiki.TBHF3.def\endcsname{0.10}
\expandafter\def\csname cvn@h.wiki.TBHF3.def\endcsname{3}
\expandafter\def\csname cvd@h.wiki.TBHF3.def\endcsname{2{,}996}
\expandafter\def\csname cv@h.wiki.TBHF3.ka\endcsname{0.11}
\expandafter\def\csname cvd@h.wiki.TBHF3.ka\endcsname{2{,}996}
\expandafter\def\csname cvlo@h.wiki.TBHF3.ka\endcsname{0.088}
\expandafter\def\csname cvhi@h.wiki.TBHF3.ka\endcsname{0.14}
\expandafter\def\csname cv@h.wiki.TBHF3.keys\endcsname{20}
\expandafter\def\csname cv@h.wiki.TBHF3.n\endcsname{2{,}996}
\expandafter\def\csname cv@h.wiki.TBHF3.nominal\endcsname{0.13}
\expandafter\def\csname cv@h.wiki.TBHF3.p\endcsname{0.67}
\expandafter\def\csname cv@h.wiki.TBHF3.per10k\endcsname{11}
\expandafter\def\csname cvd@h.wiki.TBHF3.per10k\endcsname{2{,}996}
\expandafter\def\csname cv@h.wiki.TBHF3.persist\endcsname{0.0}
\expandafter\def\csname cvn@h.wiki.TBHF3.persist\endcsname{0}
\expandafter\def\csname cvd@h.wiki.TBHF3.persist\endcsname{68}
\expandafter\def\csname cv@h.wiki.TBHF3.ratio\endcsname{0.96}
\expandafter\def\csname cvlo@h.wiki.TBHF3.ratio\endcsname{0.74}
\expandafter\def\csname cvhi@h.wiki.TBHF3.ratio\endcsname{1.2}
\expandafter\def\csname cv@h.wiki.TBMLEXP.anykey\endcsname{0.10}
\expandafter\def\csname cvn@h.wiki.TBMLEXP.anykey\endcsname{3}
\expandafter\def\csname cvd@h.wiki.TBMLEXP.anykey\endcsname{2{,}996}
\expandafter\def\csname cv@h.wiki.TBMLEXP.class30\endcsname{0.60}
\expandafter\def\csname cv@h.wiki.TBMLEXP.def\endcsname{0.0}
\expandafter\def\csname cvn@h.wiki.TBMLEXP.def\endcsname{0}
\expandafter\def\csname cvd@h.wiki.TBMLEXP.def\endcsname{2{,}996}
\expandafter\def\csname cv@h.wiki.TBMLEXP.ka\endcsname{0.020}
\expandafter\def\csname cvd@h.wiki.TBMLEXP.ka\endcsname{2{,}996}
\expandafter\def\csname cvlo@h.wiki.TBMLEXP.ka\endcsname{0}
\expandafter\def\csname cvhi@h.wiki.TBMLEXP.ka\endcsname{0.047}
\expandafter\def\csname cv@h.wiki.TBMLEXP.keys\endcsname{5}
\expandafter\def\csname cv@h.wiki.TBMLEXP.n\endcsname{2{,}996}
\expandafter\def\csname cv@h.wiki.TBMLEXP.nominal\endcsname{0.010}
\expandafter\def\csname cv@h.wiki.TBMLEXP.p\endcsname{0.20}
\expandafter\def\csname cv@h.wiki.TBMLEXP.per10k\endcsname{2}
\expandafter\def\csname cvd@h.wiki.TBMLEXP.per10k\endcsname{2{,}996}
\expandafter\def\csname cv@h.wiki.TBMLEXP.persist\endcsname{0.0}
\expandafter\def\csname cvn@h.wiki.TBMLEXP.persist\endcsname{0}
\expandafter\def\csname cvd@h.wiki.TBMLEXP.persist\endcsname{3}
\expandafter\def\csname cv@h.wiki.TBMLEXP.ratio\endcsname{2.0}
\expandafter\def\csname cvlo@h.wiki.TBMLEXP.ratio\endcsname{0}
\expandafter\def\csname cvhi@h.wiki.TBMLEXP.ratio\endcsname{4.7}
\expandafter\def\csname cv@h.wiki.TBMLKGW4.anykey\endcsname{0.10}
\expandafter\def\csname cvn@h.wiki.TBMLKGW4.anykey\endcsname{3}
\expandafter\def\csname cvd@h.wiki.TBMLKGW4.anykey\endcsname{2{,}996}
\expandafter\def\csname cv@h.wiki.TBMLKGW4.class30\endcsname{0.15}
\expandafter\def\csname cv@h.wiki.TBMLKGW4.def\endcsname{0.0}
\expandafter\def\csname cvn@h.wiki.TBMLKGW4.def\endcsname{0}
\expandafter\def\csname cvd@h.wiki.TBMLKGW4.def\endcsname{2{,}996}
\expandafter\def\csname cv@h.wiki.TBMLKGW4.ka\endcsname{0.0050}
\expandafter\def\csname cvd@h.wiki.TBMLKGW4.ka\endcsname{2{,}996}
\expandafter\def\csname cvlo@h.wiki.TBMLKGW4.ka\endcsname{0}
\expandafter\def\csname cvhi@h.wiki.TBMLKGW4.ka\endcsname{0.012}
\expandafter\def\csname cv@h.wiki.TBMLKGW4.keys\endcsname{20}
\expandafter\def\csname cv@h.wiki.TBMLKGW4.n\endcsname{2{,}996}
\expandafter\def\csname cv@h.wiki.TBMLKGW4.nominal\endcsname{0.0032}
\expandafter\def\csname cv@h.wiki.TBMLKGW4.p\endcsname{0.20}
\expandafter\def\csname cv@h.wiki.TBMLKGW4.per10k\endcsname{0}
\expandafter\def\csname cvd@h.wiki.TBMLKGW4.per10k\endcsname{2{,}996}
\expandafter\def\csname cv@h.wiki.TBMLKGW4.persist\endcsname{0.0}
\expandafter\def\csname cvn@h.wiki.TBMLKGW4.persist\endcsname{0}
\expandafter\def\csname cvd@h.wiki.TBMLKGW4.persist\endcsname{3}
\expandafter\def\csname cv@h.wiki.TBMLKGW4.ratio\endcsname{1.8}
\expandafter\def\csname cvlo@h.wiki.TBMLKGW4.ratio\endcsname{0}
\expandafter\def\csname cvhi@h.wiki.TBMLKGW4.ratio\endcsname{4.3}
\expandafter\def\csname cv@h.wiki.TBMLUNI4.anykey\endcsname{0.0}
\expandafter\def\csname cvn@h.wiki.TBMLUNI4.anykey\endcsname{0}
\expandafter\def\csname cvd@h.wiki.TBMLUNI4.anykey\endcsname{2{,}996}
\expandafter\def\csname cv@h.wiki.TBMLUNI4.class30\endcsname{0}
\expandafter\def\csname cv@h.wiki.TBMLUNI4.def\endcsname{0.0}
\expandafter\def\csname cvn@h.wiki.TBMLUNI4.def\endcsname{0}
\expandafter\def\csname cvd@h.wiki.TBMLUNI4.def\endcsname{2{,}996}
\expandafter\def\csname cv@h.wiki.TBMLUNI4.ka\endcsname{0}
\expandafter\def\csname cvd@h.wiki.TBMLUNI4.ka\endcsname{2{,}996}
\expandafter\def\csname cvlo@h.wiki.TBMLUNI4.ka\endcsname{0}
\expandafter\def\csname cvhi@h.wiki.TBMLUNI4.ka\endcsname{0}
\expandafter\def\csname cv@h.wiki.TBMLUNI4.keys\endcsname{20}
\expandafter\def\csname cv@h.wiki.TBMLUNI4.n\endcsname{2{,}996}
\expandafter\def\csname cv@h.wiki.TBMLUNI4.nominal\endcsname{0.0032}
\expandafter\def\csname cv@h.wiki.TBMLUNI4.p\endcsname{1.0}
\expandafter\def\csname cv@h.wiki.TBMLUNI4.per10k\endcsname{0}
\expandafter\def\csname cvd@h.wiki.TBMLUNI4.per10k\endcsname{2{,}996}
\expandafter\def\csname cv@h.wiki.TBMLUNI4.ratio\endcsname{0}
\expandafter\def\csname cvlo@h.wiki.TBMLUNI4.ratio\endcsname{0}
\expandafter\def\csname cvhi@h.wiki.TBMLUNI4.ratio\endcsname{0}
\expandafter\def\csname cv@h.wiki.UNI6.anykey\endcsname{65.1}
\expandafter\def\csname cvn@h.wiki.UNI6.anykey\endcsname{1{,}950}
\expandafter\def\csname cvd@h.wiki.UNI6.anykey\endcsname{2{,}996}
\expandafter\def\csname cv@h.wiki.UNI6.class30\endcsname{76.7}
\expandafter\def\csname cv@h.wiki.UNI6.def\endcsname{0.07}
\expandafter\def\csname cvn@h.wiki.UNI6.def\endcsname{2}
\expandafter\def\csname cvd@h.wiki.UNI6.def\endcsname{2{,}996}
\expandafter\def\csname cv@h.wiki.UNI6.ka\endcsname{4.7}
\expandafter\def\csname cvd@h.wiki.UNI6.ka\endcsname{2{,}996}
\expandafter\def\csname cvlo@h.wiki.UNI6.ka\endcsname{4.6}
\expandafter\def\csname cvhi@h.wiki.UNI6.ka\endcsname{4.9}
\expandafter\def\csname cv@h.wiki.UNI6.keys\endcsname{20}
\expandafter\def\csname cv@h.wiki.UNI6.n\endcsname{2{,}996}
\expandafter\def\csname cv@h.wiki.UNI6.nominal\endcsname{0.000000099}
\expandafter\def\csname cv@h.wiki.UNI6.p\endcsname{<0.0001}
\expandafter\def\csname cv@h.wiki.UNI6.per10k\endcsname{474}
\expandafter\def\csname cvd@h.wiki.UNI6.per10k\endcsname{2{,}996}
\expandafter\def\csname cv@h.wiki.UNI6.persist\endcsname{0.0}
\expandafter\def\csname cvn@h.wiki.UNI6.persist\endcsname{0}
\expandafter\def\csname cvd@h.wiki.UNI6.persist\endcsname{1{,}950}
\expandafter\def\csname cv@h.wiki.UNI6.ratio\endcsname{64{,}477{,}831}
\expandafter\def\csname cvlo@h.wiki.UNI6.ratio\endcsname{62{,}303{,}386}
\expandafter\def\csname cvhi@h.wiki.UNI6.ratio\endcsname{66{,}636{,}932}
\expandafter\def\csname cv@h.wiki.UNIdyn.anykey\endcsname{0.03}
\expandafter\def\csname cvn@h.wiki.UNIdyn.anykey\endcsname{1}
\expandafter\def\csname cvd@h.wiki.UNIdyn.anykey\endcsname{2{,}996}
\expandafter\def\csname cv@h.wiki.UNIdyn.class30\endcsname{0.050}
\expandafter\def\csname cv@h.wiki.UNIdyn.def\endcsname{0.0}
\expandafter\def\csname cvn@h.wiki.UNIdyn.def\endcsname{0}
\expandafter\def\csname cvd@h.wiki.UNIdyn.def\endcsname{2{,}996}
\expandafter\def\csname cv@h.wiki.UNIdyn.ka\endcsname{0.0017}
\expandafter\def\csname cvd@h.wiki.UNIdyn.ka\endcsname{2{,}996}
\expandafter\def\csname cvlo@h.wiki.UNIdyn.ka\endcsname{0}
\expandafter\def\csname cvhi@h.wiki.UNIdyn.ka\endcsname{0.0050}
\expandafter\def\csname cv@h.wiki.UNIdyn.keys\endcsname{20}
\expandafter\def\csname cv@h.wiki.UNIdyn.n\endcsname{2{,}996}
\expandafter\def\csname cv@h.wiki.UNIdyn.nominal\endcsname{0.0032}
\expandafter\def\csname cv@h.wiki.UNIdyn.p\endcsname{0.74}
\expandafter\def\csname cv@h.wiki.UNIdyn.per10k\endcsname{0}
\expandafter\def\csname cvd@h.wiki.UNIdyn.per10k\endcsname{2{,}996}
\expandafter\def\csname cv@h.wiki.UNIdyn.persist\endcsname{0.0}
\expandafter\def\csname cvn@h.wiki.UNIdyn.persist\endcsname{0}
\expandafter\def\csname cvd@h.wiki.UNIdyn.persist\endcsname{1}
\expandafter\def\csname cv@h.wiki.UNIdyn.ratio\endcsname{0.55}
\expandafter\def\csname cvlo@h.wiki.UNIdyn.ratio\endcsname{0}
\expandafter\def\csname cvhi@h.wiki.UNIdyn.ratio\endcsname{1.7}
\expandafter\def\csname cv@holm.p1.code\endcsname{6}
\expandafter\def\csname cv@holm.p1.essay\endcsname{5}
\expandafter\def\csname cv@holm.p1.reject\endcsname{11}
\expandafter\def\csname cv@holm.p1.tests\endcsname{14}
\expandafter\def\csname cv@holm.p2.reject\endcsname{2}
\expandafter\def\csname cv@holm.p2.tests\endcsname{7}
\expandafter\def\csname cv@ks.codenet.HF3.max\endcsname{4.2}
\expandafter\def\csname cv@ks.codenet.HF3.median\endcsname{1.6}
\expandafter\def\csname cv@ks.codenet.HF3.min\endcsname{0.11}
\expandafter\def\csname cv@ks.codenet.KGWX4.max\endcsname{1.5}
\expandafter\def\csname cv@ks.codenet.KGWX4.median\endcsname{0.10}
\expandafter\def\csname cv@ks.codenet.KGWX4.min\endcsname{0}
\expandafter\def\csname cv@ks.codenet.MLEXP.max\endcsname{0.24}
\expandafter\def\csname cv@ks.codenet.MLEXP.median\endcsname{0.075}
\expandafter\def\csname cv@ks.codenet.MLEXP.min\endcsname{0.019}
\expandafter\def\csname cv@ks.codenet.MLKGW4.max\endcsname{1.2}
\expandafter\def\csname cv@ks.codenet.MLKGW4.median\endcsname{0.49}
\expandafter\def\csname cv@ks.codenet.MLKGW4.min\endcsname{0.11}
\expandafter\def\csname cv@ks.codenet.MLSYN.max\endcsname{4.7}
\expandafter\def\csname cv@ks.codenet.MLSYN.median\endcsname{2.8}
\expandafter\def\csname cv@ks.codenet.MLSYN.min\endcsname{1.8}
\expandafter\def\csname cv@ks.codenet.MLUNI4.max\endcsname{34.4}
\expandafter\def\csname cv@ks.codenet.MLUNI4.median\endcsname{2.4}
\expandafter\def\csname cv@ks.codenet.MLUNI4.min\endcsname{0.056}
\expandafter\def\csname cv@ks.codenet.TBHF3.max\endcsname{0.20}
\expandafter\def\csname cv@ks.codenet.TBHF3.median\endcsname{0.075}
\expandafter\def\csname cv@ks.codenet.TBHF3.min\endcsname{0}
\expandafter\def\csname cv@ks.codenet.UNI6.max\endcsname{9.9}
\expandafter\def\csname cv@ks.codenet.UNI6.median\endcsname{0.34}
\expandafter\def\csname cv@ks.codenet.UNI6.min\endcsname{0}
\expandafter\def\csname cv@ks.persuade.HF3.max\endcsname{2.5}
\expandafter\def\csname cv@ks.persuade.HF3.median\endcsname{0.73}
\expandafter\def\csname cv@ks.persuade.HF3.min\endcsname{0.22}
\expandafter\def\csname cv@ks.persuade.KGWX4.max\endcsname{3.5}
\expandafter\def\csname cv@ks.persuade.KGWX4.median\endcsname{0.044}
\expandafter\def\csname cv@ks.persuade.KGWX4.min\endcsname{0}
\expandafter\def\csname cv@ks.persuade.MLEXP.max\endcsname{0.023}
\expandafter\def\csname cv@ks.persuade.MLEXP.median\endcsname{0.015}
\expandafter\def\csname cv@ks.persuade.MLEXP.min\endcsname{0.012}
\expandafter\def\csname cv@ks.persuade.MLKGW4.max\endcsname{0.17}
\expandafter\def\csname cv@ks.persuade.MLKGW4.median\endcsname{0.054}
\expandafter\def\csname cv@ks.persuade.MLKGW4.min\endcsname{0.019}
\expandafter\def\csname cv@ks.persuade.MLSYN.max\endcsname{0.023}
\expandafter\def\csname cv@ks.persuade.MLSYN.median\endcsname{0.012}
\expandafter\def\csname cv@ks.persuade.MLSYN.min\endcsname{0}
\expandafter\def\csname cv@ks.persuade.MLUNI4.max\endcsname{24.2}
\expandafter\def\csname cv@ks.persuade.MLUNI4.median\endcsname{0.35}
\expandafter\def\csname cv@ks.persuade.MLUNI4.min\endcsname{0.012}
\expandafter\def\csname cv@ks.persuade.TBHF3.max\endcsname{0.23}
\expandafter\def\csname cv@ks.persuade.TBHF3.median\endcsname{0.079}
\expandafter\def\csname cv@ks.persuade.TBHF3.min\endcsname{0.012}
\expandafter\def\csname cv@ks.persuade.UNI6.max\endcsname{4.0}
\expandafter\def\csname cv@ks.persuade.UNI6.median\endcsname{0.021}
\expandafter\def\csname cv@ks.persuade.UNI6.min\endcsname{0}
\expandafter\def\csname cv@lit.synthid.responses_m\endcsname{20}
\expandafter\def\csname cv@loss.HF3.code\endcsname{8.3}
\expandafter\def\csname cv@loss.HF3.essay\endcsname{0}
\expandafter\def\csname cv@loss.MLEXP.code\endcsname{1.8}
\expandafter\def\csname cv@loss.MLEXP.essay\endcsname{0}
\expandafter\def\csname cv@loss.MLKGW4.code\endcsname{16.8}
\expandafter\def\csname cv@loss.MLKGW4.essay\endcsname{0.67}
\expandafter\def\csname cv@loss.MLSYN.code\endcsname{8.1}
\expandafter\def\csname cv@loss.MLSYN.essay\endcsname{0}
\expandafter\def\csname cv@loss.MLUNI4.code\endcsname{29.4}
\expandafter\def\csname cv@loss.MLUNI4.essay\endcsname{1.4}
\expandafter\def\csname cv@lr.HF3.prompts\endcsname{14}
\expandafter\def\csname cv@lr.HF3.t0.ELL\endcsname{0.54}
\expandafter\def\csname cvd@lr.HF3.t0.ELL\endcsname{947}
\expandafter\def\csname cv@lr.HF3.t0.nonELL\endcsname{0.59}
\expandafter\def\csname cvd@lr.HF3.t0.nonELL\endcsname{7{,}262}
\expandafter\def\csname cv@lr.HF3.t1.ELL\endcsname{0.78}
\expandafter\def\csname cvd@lr.HF3.t1.ELL\endcsname{815}
\expandafter\def\csname cv@lr.HF3.t1.nonELL\endcsname{0.87}
\expandafter\def\csname cvd@lr.HF3.t1.nonELL\endcsname{7{,}407}
\expandafter\def\csname cv@lr.HF3.t2.ELL\endcsname{1.4}
\expandafter\def\csname cvd@lr.HF3.t2.ELL\endcsname{482}
\expandafter\def\csname cv@lr.HF3.t2.nonELL\endcsname{1.2}
\expandafter\def\csname cvd@lr.HF3.t2.nonELL\endcsname{7{,}782}
\expandafter\def\csname cv@lr.HF3.within\endcsname{$-$0.024}
\expandafter\def\csname cvlo@lr.HF3.within\endcsname{$-$0.21}
\expandafter\def\csname cvhi@lr.HF3.within\endcsname{0.11}
\expandafter\def\csname cv@lr.KGWX4.prompts\endcsname{14}
\expandafter\def\csname cv@lr.KGWX4.t0.ELL\endcsname{0.14}
\expandafter\def\csname cvd@lr.KGWX4.t0.ELL\endcsname{947}
\expandafter\def\csname cv@lr.KGWX4.t0.nonELL\endcsname{0.17}
\expandafter\def\csname cvd@lr.KGWX4.t0.nonELL\endcsname{7{,}262}
\expandafter\def\csname cv@lr.KGWX4.t1.ELL\endcsname{0.33}
\expandafter\def\csname cvd@lr.KGWX4.t1.ELL\endcsname{815}
\expandafter\def\csname cv@lr.KGWX4.t1.nonELL\endcsname{0.39}
\expandafter\def\csname cvd@lr.KGWX4.t1.nonELL\endcsname{7{,}407}
\expandafter\def\csname cv@lr.KGWX4.t2.ELL\endcsname{0.77}
\expandafter\def\csname cvd@lr.KGWX4.t2.ELL\endcsname{482}
\expandafter\def\csname cv@lr.KGWX4.t2.nonELL\endcsname{1.0}
\expandafter\def\csname cvd@lr.KGWX4.t2.nonELL\endcsname{7{,}782}
\expandafter\def\csname cv@lr.KGWX4.within\endcsname{$-$0.12}
\expandafter\def\csname cvlo@lr.KGWX4.within\endcsname{$-$0.23}
\expandafter\def\csname cvhi@lr.KGWX4.within\endcsname{$-$0.063}
\expandafter\def\csname cv@lr.MLKGW4.prompts\endcsname{14}
\expandafter\def\csname cv@lr.MLKGW4.t0.ELL\endcsname{0.032}
\expandafter\def\csname cvd@lr.MLKGW4.t0.ELL\endcsname{947}
\expandafter\def\csname cv@lr.MLKGW4.t0.nonELL\endcsname{0.028}
\expandafter\def\csname cvd@lr.MLKGW4.t0.nonELL\endcsname{7{,}262}
\expandafter\def\csname cv@lr.MLKGW4.t1.ELL\endcsname{0.098}
\expandafter\def\csname cvd@lr.MLKGW4.t1.ELL\endcsname{815}
\expandafter\def\csname cv@lr.MLKGW4.t1.nonELL\endcsname{0.046}
\expandafter\def\csname cvd@lr.MLKGW4.t1.nonELL\endcsname{7{,}407}
\expandafter\def\csname cv@lr.MLKGW4.t2.ELL\endcsname{0.17}
\expandafter\def\csname cvd@lr.MLKGW4.t2.ELL\endcsname{482}
\expandafter\def\csname cv@lr.MLKGW4.t2.nonELL\endcsname{0.097}
\expandafter\def\csname cvd@lr.MLKGW4.t2.nonELL\endcsname{7{,}782}
\expandafter\def\csname cv@lr.MLKGW4.within\endcsname{0.025}
\expandafter\def\csname cvlo@lr.MLKGW4.within\endcsname{$-$0.029}
\expandafter\def\csname cvhi@lr.MLKGW4.within\endcsname{0.073}
\expandafter\def\csname cv@lr.MLUNI4.prompts\endcsname{14}
\expandafter\def\csname cv@lr.MLUNI4.t0.ELL\endcsname{1.9}
\expandafter\def\csname cvd@lr.MLUNI4.t0.ELL\endcsname{947}
\expandafter\def\csname cv@lr.MLUNI4.t0.nonELL\endcsname{1.5}
\expandafter\def\csname cvd@lr.MLUNI4.t0.nonELL\endcsname{7{,}262}
\expandafter\def\csname cv@lr.MLUNI4.t1.ELL\endcsname{3.8}
\expandafter\def\csname cvd@lr.MLUNI4.t1.ELL\endcsname{815}
\expandafter\def\csname cv@lr.MLUNI4.t1.nonELL\endcsname{3.5}
\expandafter\def\csname cvd@lr.MLUNI4.t1.nonELL\endcsname{7{,}407}
\expandafter\def\csname cv@lr.MLUNI4.t2.ELL\endcsname{7.5}
\expandafter\def\csname cvd@lr.MLUNI4.t2.ELL\endcsname{482}
\expandafter\def\csname cv@lr.MLUNI4.t2.nonELL\endcsname{7.5}
\expandafter\def\csname cvd@lr.MLUNI4.t2.nonELL\endcsname{7{,}782}
\expandafter\def\csname cv@lr.MLUNI4.within\endcsname{$-$1.1}
\expandafter\def\csname cvlo@lr.MLUNI4.within\endcsname{$-$1.7}
\expandafter\def\csname cvhi@lr.MLUNI4.within\endcsname{$-$0.51}
\expandafter\def\csname cv@m.codenet.HF3.coef\endcsname{0.91}
\expandafter\def\csname cvlo@m.codenet.HF3.coef\endcsname{0.87}
\expandafter\def\csname cvhi@m.codenet.HF3.coef\endcsname{0.95}
\expandafter\def\csname cv@m.codenet.HF3.q0.ka\endcsname{0.29}
\expandafter\def\csname cvd@m.codenet.HF3.q0.ka\endcsname{1{,}074}
\expandafter\def\csname cv@m.codenet.HF3.q0.rep\endcsname{5.0}
\expandafter\def\csname cv@m.codenet.HF3.q4.ka\endcsname{5.8}
\expandafter\def\csname cvd@m.codenet.HF3.q4.ka\endcsname{1{,}074}
\expandafter\def\csname cv@m.codenet.HF3.q4.rep\endcsname{46.3}
\expandafter\def\csname cv@m.codenet.HF3.rep\endcsname{23.4}
\expandafter\def\csname cv@m.codenet.MLEXP.coef\endcsname{1.1}
\expandafter\def\csname cvlo@m.codenet.MLEXP.coef\endcsname{0.85}
\expandafter\def\csname cvhi@m.codenet.MLEXP.coef\endcsname{1.3}
\expandafter\def\csname cv@m.codenet.MLEXP.q0.ka\endcsname{0}
\expandafter\def\csname cvd@m.codenet.MLEXP.q0.ka\endcsname{1{,}074}
\expandafter\def\csname cv@m.codenet.MLEXP.q0.rep\endcsname{5.0}
\expandafter\def\csname cv@m.codenet.MLEXP.q4.ka\endcsname{0.39}
\expandafter\def\csname cvd@m.codenet.MLEXP.q4.ka\endcsname{1{,}074}
\expandafter\def\csname cv@m.codenet.MLEXP.q4.rep\endcsname{46.3}
\expandafter\def\csname cv@m.codenet.MLEXP.rep\endcsname{23.4}
\expandafter\def\csname cv@m.codenet.MLKGW4.coef\endcsname{1.4}
\expandafter\def\csname cvlo@m.codenet.MLKGW4.coef\endcsname{1.4}
\expandafter\def\csname cvhi@m.codenet.MLKGW4.coef\endcsname{1.5}
\expandafter\def\csname cv@m.codenet.MLKGW4.q0.ka\endcsname{0}
\expandafter\def\csname cvd@m.codenet.MLKGW4.q0.ka\endcsname{1{,}074}
\expandafter\def\csname cv@m.codenet.MLKGW4.q0.rep\endcsname{5.0}
\expandafter\def\csname cv@m.codenet.MLKGW4.q4.ka\endcsname{2.3}
\expandafter\def\csname cvd@m.codenet.MLKGW4.q4.ka\endcsname{1{,}074}
\expandafter\def\csname cv@m.codenet.MLKGW4.q4.rep\endcsname{46.3}
\expandafter\def\csname cv@m.codenet.MLKGW4.rep\endcsname{23.4}
\expandafter\def\csname cv@m.codenet.MLSYN.coef\endcsname{$-$0.99}
\expandafter\def\csname cvlo@m.codenet.MLSYN.coef\endcsname{$-$1.1}
\expandafter\def\csname cvhi@m.codenet.MLSYN.coef\endcsname{$-$0.91}
\expandafter\def\csname cv@m.codenet.MLSYN.q0.ka\endcsname{6.6}
\expandafter\def\csname cvd@m.codenet.MLSYN.q0.ka\endcsname{1{,}074}
\expandafter\def\csname cv@m.codenet.MLSYN.q0.rep\endcsname{5.0}
\expandafter\def\csname cv@m.codenet.MLSYN.q4.ka\endcsname{0.63}
\expandafter\def\csname cvd@m.codenet.MLSYN.q4.ka\endcsname{1{,}074}
\expandafter\def\csname cv@m.codenet.MLSYN.q4.rep\endcsname{46.3}
\expandafter\def\csname cv@m.codenet.MLSYN.rep\endcsname{23.4}
\expandafter\def\csname cv@m.codenet.MLUNI4.coef\endcsname{1.4}
\expandafter\def\csname cvlo@m.codenet.MLUNI4.coef\endcsname{1.4}
\expandafter\def\csname cvhi@m.codenet.MLUNI4.coef\endcsname{1.4}
\expandafter\def\csname cv@m.codenet.MLUNI4.q0.ka\endcsname{0.16}
\expandafter\def\csname cvd@m.codenet.MLUNI4.q0.ka\endcsname{1{,}070}
\expandafter\def\csname cv@m.codenet.MLUNI4.q0.rep\endcsname{22.1}
\expandafter\def\csname cv@m.codenet.MLUNI4.q4.ka\endcsname{13.5}
\expandafter\def\csname cvd@m.codenet.MLUNI4.q4.ka\endcsname{1{,}074}
\expandafter\def\csname cv@m.codenet.MLUNI4.q4.rep\endcsname{71.9}
\expandafter\def\csname cv@m.codenet.MLUNI4.rep\endcsname{48.0}
\expandafter\def\csname cv@m.codenet.TBHF3.coef\endcsname{$-$0.090}
\expandafter\def\csname cvlo@m.codenet.TBHF3.coef\endcsname{$-$0.31}
\expandafter\def\csname cvhi@m.codenet.TBHF3.coef\endcsname{0.12}
\expandafter\def\csname cv@m.codenet.TBHF3.q0.ka\endcsname{0.070}
\expandafter\def\csname cvd@m.codenet.TBHF3.q0.ka\endcsname{1{,}074}
\expandafter\def\csname cv@m.codenet.TBHF3.q0.rep\endcsname{5.0}
\expandafter\def\csname cv@m.codenet.TBHF3.q4.ka\endcsname{0.070}
\expandafter\def\csname cvd@m.codenet.TBHF3.q4.ka\endcsname{1{,}074}
\expandafter\def\csname cv@m.codenet.TBHF3.q4.rep\endcsname{46.3}
\expandafter\def\csname cv@m.codenet.TBHF3.rep\endcsname{23.4}
\expandafter\def\csname cv@m.ellipse.HF3.coef\endcsname{0.57}
\expandafter\def\csname cvlo@m.ellipse.HF3.coef\endcsname{0.53}
\expandafter\def\csname cvhi@m.ellipse.HF3.coef\endcsname{0.62}
\expandafter\def\csname cv@m.ellipse.HF3.q0.ka\endcsname{0.43}
\expandafter\def\csname cvd@m.ellipse.HF3.q0.ka\endcsname{1{,}144}
\expandafter\def\csname cv@m.ellipse.HF3.q0.rep\endcsname{10.7}
\expandafter\def\csname cv@m.ellipse.HF3.q4.ka\endcsname{2.6}
\expandafter\def\csname cvd@m.ellipse.HF3.q4.ka\endcsname{1{,}144}
\expandafter\def\csname cv@m.ellipse.HF3.q4.rep\endcsname{33.5}
\expandafter\def\csname cv@m.ellipse.HF3.rep\endcsname{21.1}
\expandafter\def\csname cv@m.ellipse.MLKGW4.coef\endcsname{0.91}
\expandafter\def\csname cvlo@m.ellipse.MLKGW4.coef\endcsname{0.82}
\expandafter\def\csname cvhi@m.ellipse.MLKGW4.coef\endcsname{1.0}
\expandafter\def\csname cv@m.ellipse.MLKGW4.q0.ka\endcsname{0.013}
\expandafter\def\csname cvd@m.ellipse.MLKGW4.q0.ka\endcsname{1{,}144}
\expandafter\def\csname cv@m.ellipse.MLKGW4.q0.rep\endcsname{10.7}
\expandafter\def\csname cv@m.ellipse.MLKGW4.q4.ka\endcsname{0.56}
\expandafter\def\csname cvd@m.ellipse.MLKGW4.q4.ka\endcsname{1{,}144}
\expandafter\def\csname cv@m.ellipse.MLKGW4.q4.rep\endcsname{33.5}
\expandafter\def\csname cv@m.ellipse.MLKGW4.rep\endcsname{21.1}
\expandafter\def\csname cv@m.ellipse.MLUNI4.coef\endcsname{0.51}
\expandafter\def\csname cvlo@m.ellipse.MLUNI4.coef\endcsname{0.49}
\expandafter\def\csname cvhi@m.ellipse.MLUNI4.coef\endcsname{0.53}
\expandafter\def\csname cv@m.ellipse.MLUNI4.q0.ka\endcsname{2.5}
\expandafter\def\csname cvd@m.ellipse.MLUNI4.q0.ka\endcsname{1{,}144}
\expandafter\def\csname cv@m.ellipse.MLUNI4.q0.rep\endcsname{49.5}
\expandafter\def\csname cv@m.ellipse.MLUNI4.q4.ka\endcsname{10.0}
\expandafter\def\csname cvd@m.ellipse.MLUNI4.q4.ka\endcsname{1{,}145}
\expandafter\def\csname cv@m.ellipse.MLUNI4.q4.rep\endcsname{71.9}
\expandafter\def\csname cv@m.ellipse.MLUNI4.rep\endcsname{61.5}
\expandafter\def\csname cv@m.persuade.HF3.coef\endcsname{0.55}
\expandafter\def\csname cvlo@m.persuade.HF3.coef\endcsname{0.51}
\expandafter\def\csname cvhi@m.persuade.HF3.coef\endcsname{0.58}
\expandafter\def\csname cv@m.persuade.HF3.coefELL\endcsname{$-$0.22}
\expandafter\def\csname cvlo@m.persuade.HF3.coefELL\endcsname{$-$0.34}
\expandafter\def\csname cvhi@m.persuade.HF3.coefELL\endcsname{$-$0.12}
\expandafter\def\csname cv@m.persuade.HF3.q0.ka\endcsname{0.33}
\expandafter\def\csname cvd@m.persuade.HF3.q0.ka\endcsname{5{,}199}
\expandafter\def\csname cv@m.persuade.HF3.q0.rep\endcsname{7.5}
\expandafter\def\csname cv@m.persuade.HF3.q4.ka\endcsname{1.9}
\expandafter\def\csname cvd@m.persuade.HF3.q4.ka\endcsname{5{,}199}
\expandafter\def\csname cv@m.persuade.HF3.q4.rep\endcsname{26.3}
\expandafter\def\csname cv@m.persuade.HF3.rep\endcsname{15.8}
\expandafter\def\csname cv@m.persuade.HF3.repELL\endcsname{16.3}
\expandafter\def\csname cv@m.persuade.HF3.repnon\endcsname{15.8}
\expandafter\def\csname cv@m.persuade.MLEXP.coef\endcsname{0.45}
\expandafter\def\csname cvlo@m.persuade.MLEXP.coef\endcsname{$-$0.37}
\expandafter\def\csname cvhi@m.persuade.MLEXP.coef\endcsname{0.76}
\expandafter\def\csname cv@m.persuade.MLEXP.coefELL\endcsname{$-$0.67}
\expandafter\def\csname cvlo@m.persuade.MLEXP.coefELL\endcsname{$-$17.2}
\expandafter\def\csname cvhi@m.persuade.MLEXP.coefELL\endcsname{0.75}
\expandafter\def\csname cv@m.persuade.MLEXP.q0.ka\endcsname{0.019}
\expandafter\def\csname cvd@m.persuade.MLEXP.q0.ka\endcsname{5{,}199}
\expandafter\def\csname cv@m.persuade.MLEXP.q0.rep\endcsname{7.5}
\expandafter\def\csname cv@m.persuade.MLEXP.q4.ka\endcsname{0.031}
\expandafter\def\csname cvd@m.persuade.MLEXP.q4.ka\endcsname{5{,}199}
\expandafter\def\csname cv@m.persuade.MLEXP.q4.rep\endcsname{26.3}
\expandafter\def\csname cv@m.persuade.MLEXP.rep\endcsname{15.8}
\expandafter\def\csname cv@m.persuade.MLEXP.repELL\endcsname{16.3}
\expandafter\def\csname cv@m.persuade.MLEXP.repnon\endcsname{15.8}
\expandafter\def\csname cv@m.persuade.MLKGW4.coef\endcsname{0.73}
\expandafter\def\csname cvlo@m.persuade.MLKGW4.coef\endcsname{0.63}
\expandafter\def\csname cvhi@m.persuade.MLKGW4.coef\endcsname{0.90}
\expandafter\def\csname cv@m.persuade.MLKGW4.coefELL\endcsname{0.22}
\expandafter\def\csname cvlo@m.persuade.MLKGW4.coefELL\endcsname{$-$0.20}
\expandafter\def\csname cvhi@m.persuade.MLKGW4.coefELL\endcsname{0.56}
\expandafter\def\csname cv@m.persuade.MLKGW4.q0.ka\endcsname{0.0087}
\expandafter\def\csname cvd@m.persuade.MLKGW4.q0.ka\endcsname{5{,}199}
\expandafter\def\csname cv@m.persuade.MLKGW4.q0.rep\endcsname{7.5}
\expandafter\def\csname cv@m.persuade.MLKGW4.q4.ka\endcsname{0.20}
\expandafter\def\csname cvd@m.persuade.MLKGW4.q4.ka\endcsname{5{,}199}
\expandafter\def\csname cv@m.persuade.MLKGW4.q4.rep\endcsname{26.3}
\expandafter\def\csname cv@m.persuade.MLKGW4.rep\endcsname{15.8}
\expandafter\def\csname cv@m.persuade.MLKGW4.repELL\endcsname{16.3}
\expandafter\def\csname cv@m.persuade.MLKGW4.repnon\endcsname{15.8}
\expandafter\def\csname cv@m.persuade.MLSYN.coef\endcsname{$-$0.73}
\expandafter\def\csname cvlo@m.persuade.MLSYN.coef\endcsname{$-$1.2}
\expandafter\def\csname cvhi@m.persuade.MLSYN.coef\endcsname{$-$0.33}
\expandafter\def\csname cv@m.persuade.MLSYN.coefELL\endcsname{0.36}
\expandafter\def\csname cvlo@m.persuade.MLSYN.coefELL\endcsname{$-$0.60}
\expandafter\def\csname cvhi@m.persuade.MLSYN.coefELL\endcsname{0.98}
\expandafter\def\csname cv@m.persuade.MLSYN.q0.ka\endcsname{0.026}
\expandafter\def\csname cvd@m.persuade.MLSYN.q0.ka\endcsname{5{,}199}
\expandafter\def\csname cv@m.persuade.MLSYN.q0.rep\endcsname{7.5}
\expandafter\def\csname cv@m.persuade.MLSYN.q4.ka\endcsname{0.0048}
\expandafter\def\csname cvd@m.persuade.MLSYN.q4.ka\endcsname{5{,}199}
\expandafter\def\csname cv@m.persuade.MLSYN.q4.rep\endcsname{26.3}
\expandafter\def\csname cv@m.persuade.MLSYN.rep\endcsname{15.8}
\expandafter\def\csname cv@m.persuade.MLSYN.repELL\endcsname{16.3}
\expandafter\def\csname cv@m.persuade.MLSYN.repnon\endcsname{15.8}
\expandafter\def\csname cv@m.persuade.MLUNI4.coef\endcsname{0.60}
\expandafter\def\csname cvlo@m.persuade.MLUNI4.coef\endcsname{0.58}
\expandafter\def\csname cvhi@m.persuade.MLUNI4.coef\endcsname{0.61}
\expandafter\def\csname cv@m.persuade.MLUNI4.coefELL\endcsname{$-$0.15}
\expandafter\def\csname cvlo@m.persuade.MLUNI4.coefELL\endcsname{$-$0.20}
\expandafter\def\csname cvhi@m.persuade.MLUNI4.coefELL\endcsname{$-$0.099}
\expandafter\def\csname cv@m.persuade.MLUNI4.q0.ka\endcsname{1.2}
\expandafter\def\csname cvd@m.persuade.MLUNI4.q0.ka\endcsname{5{,}193}
\expandafter\def\csname cv@m.persuade.MLUNI4.q0.rep\endcsname{43.0}
\expandafter\def\csname cv@m.persuade.MLUNI4.q4.ka\endcsname{7.6}
\expandafter\def\csname cvd@m.persuade.MLUNI4.q4.ka\endcsname{5{,}200}
\expandafter\def\csname cv@m.persuade.MLUNI4.q4.rep\endcsname{66.5}
\expandafter\def\csname cv@m.persuade.MLUNI4.rep\endcsname{54.9}
\expandafter\def\csname cv@m.persuade.MLUNI4.repELL\endcsname{54.5}
\expandafter\def\csname cv@m.persuade.MLUNI4.repnon\endcsname{55.0}
\expandafter\def\csname cv@m.persuade.TBHF3.coef\endcsname{0.046}
\expandafter\def\csname cvlo@m.persuade.TBHF3.coef\endcsname{$-$0.044}
\expandafter\def\csname cvhi@m.persuade.TBHF3.coef\endcsname{0.13}
\expandafter\def\csname cv@m.persuade.TBHF3.coefELL\endcsname{$-$0.15}
\expandafter\def\csname cvlo@m.persuade.TBHF3.coefELL\endcsname{$-$0.54}
\expandafter\def\csname cvhi@m.persuade.TBHF3.coefELL\endcsname{0.16}
\expandafter\def\csname cv@m.persuade.TBHF3.q0.ka\endcsname{0.093}
\expandafter\def\csname cvd@m.persuade.TBHF3.q0.ka\endcsname{5{,}199}
\expandafter\def\csname cv@m.persuade.TBHF3.q0.rep\endcsname{7.5}
\expandafter\def\csname cv@m.persuade.TBHF3.q4.ka\endcsname{0.095}
\expandafter\def\csname cvd@m.persuade.TBHF3.q4.ka\endcsname{5{,}199}
\expandafter\def\csname cv@m.persuade.TBHF3.q4.rep\endcsname{26.3}
\expandafter\def\csname cv@m.persuade.TBHF3.rep\endcsname{15.8}
\expandafter\def\csname cv@m.persuade.TBHF3.repELL\endcsname{16.3}
\expandafter\def\csname cv@m.persuade.TBHF3.repnon\endcsname{15.8}
\expandafter\def\csname cv@opt.codenet_opt.HF3.ka\endcsname{6.6}
\expandafter\def\csname cvd@opt.codenet_opt.HF3.ka\endcsname{5{,}364}
\expandafter\def\csname cv@opt.codenet_opt.HF3.n\endcsname{5{,}364}
\expandafter\def\csname cv@opt.codenet_opt.HF3.nall\endcsname{5{,}566}
\expandafter\def\csname cv@opt.codenet_opt.HF3.ratio\endcsname{35.5}
\expandafter\def\csname cvlo@opt.codenet_opt.HF3.ratio\endcsname{34.8}
\expandafter\def\csname cvhi@opt.codenet_opt.HF3.ratio\endcsname{36.3}
\expandafter\def\csname cv@opt.codenet_opt.MLUNI4.ka\endcsname{21.4}
\expandafter\def\csname cvd@opt.codenet_opt.MLUNI4.ka\endcsname{5{,}364}
\expandafter\def\csname cv@opt.codenet_opt.MLUNI4.n\endcsname{5{,}364}
\expandafter\def\csname cv@opt.codenet_opt.MLUNI4.nall\endcsname{5{,}566}
\expandafter\def\csname cv@opt.codenet_opt.MLUNI4.ratio\endcsname{7{,}796}
\expandafter\def\csname cvlo@opt.codenet_opt.MLUNI4.ratio\endcsname{7{,}585}
\expandafter\def\csname cvhi@opt.codenet_opt.MLUNI4.ratio\endcsname{8{,}003}
\expandafter\def\csname cv@opt.codenet_opt.TBHF3.ka\endcsname{0.088}
\expandafter\def\csname cvd@opt.codenet_opt.TBHF3.ka\endcsname{5{,}364}
\expandafter\def\csname cv@opt.codenet_opt.TBHF3.n\endcsname{5{,}364}
\expandafter\def\csname cv@opt.codenet_opt.TBHF3.nall\endcsname{5{,}566}
\expandafter\def\csname cv@opt.codenet_opt.TBHF3.ratio\endcsname{0.92}
\expandafter\def\csname cvlo@opt.codenet_opt.TBHF3.ratio\endcsname{0.74}
\expandafter\def\csname cvhi@opt.codenet_opt.TBHF3.ratio\endcsname{1.1}
\expandafter\def\csname cv@opt.persuade_opt.HF3.ka\endcsname{1.5}
\expandafter\def\csname cvd@opt.persuade_opt.HF3.ka\endcsname{25{,}993}
\expandafter\def\csname cv@opt.persuade_opt.HF3.n\endcsname{25{,}993}
\expandafter\def\csname cv@opt.persuade_opt.HF3.nall\endcsname{25{,}993}
\expandafter\def\csname cv@opt.persuade_opt.HF3.ratio\endcsname{8.9}
\expandafter\def\csname cvlo@opt.persuade_opt.HF3.ratio\endcsname{8.7}
\expandafter\def\csname cvhi@opt.persuade_opt.HF3.ratio\endcsname{9.1}
\expandafter\def\csname cv@opt.persuade_opt.MLUNI4.ka\endcsname{2.7}
\expandafter\def\csname cvd@opt.persuade_opt.MLUNI4.ka\endcsname{25{,}993}
\expandafter\def\csname cv@opt.persuade_opt.MLUNI4.n\endcsname{25{,}993}
\expandafter\def\csname cv@opt.persuade_opt.MLUNI4.nall\endcsname{25{,}993}
\expandafter\def\csname cv@opt.persuade_opt.MLUNI4.ratio\endcsname{881}
\expandafter\def\csname cvlo@opt.persuade_opt.MLUNI4.ratio\endcsname{865}
\expandafter\def\csname cvhi@opt.persuade_opt.MLUNI4.ratio\endcsname{896}
\expandafter\def\csname cv@opt.persuade_opt.TBHF3.ka\endcsname{0.11}
\expandafter\def\csname cvd@opt.persuade_opt.TBHF3.ka\endcsname{25{,}993}
\expandafter\def\csname cv@opt.persuade_opt.TBHF3.n\endcsname{25{,}993}
\expandafter\def\csname cv@opt.persuade_opt.TBHF3.nall\endcsname{25{,}993}
\expandafter\def\csname cv@opt.persuade_opt.TBHF3.ratio\endcsname{1.0}
\expandafter\def\csname cvlo@opt.persuade_opt.TBHF3.ratio\endcsname{0.95}
\expandafter\def\csname cvhi@opt.persuade_opt.TBHF3.ratio\endcsname{1.1}
\expandafter\def\csname cv@p.HF3.c.S0\endcsname{19.4}
\expandafter\def\csname cvn@p.HF3.c.S0\endcsname{21}
\expandafter\def\csname cvd@p.HF3.c.S0\endcsname{108}
\expandafter\def\csname cvlo@p.HF3.c.S0\endcsname{13.1}
\expandafter\def\csname cvhi@p.HF3.c.S0\endcsname{27.9}
\expandafter\def\csname cv@p.HF3.c.S1\endcsname{15.7}
\expandafter\def\csname cvn@p.HF3.c.S1\endcsname{17}
\expandafter\def\csname cvd@p.HF3.c.S1\endcsname{108}
\expandafter\def\csname cvlo@p.HF3.c.S1\endcsname{10.1}
\expandafter\def\csname cvhi@p.HF3.c.S1\endcsname{23.8}
\expandafter\def\csname cv@p.HF3.c.S5\endcsname{7.4}
\expandafter\def\csname cvn@p.HF3.c.S5\endcsname{8}
\expandafter\def\csname cvd@p.HF3.c.S5\endcsname{108}
\expandafter\def\csname cvlo@p.HF3.c.S5\endcsname{3.8}
\expandafter\def\csname cvhi@p.HF3.c.S5\endcsname{13.9}
\expandafter\def\csname cv@p.HF3.c.S6\endcsname{0.0}
\expandafter\def\csname cvn@p.HF3.c.S6\endcsname{0}
\expandafter\def\csname cvd@p.HF3.c.S6\endcsname{108}
\expandafter\def\csname cvlo@p.HF3.c.S6\endcsname{0.00000000000000034}
\expandafter\def\csname cvhi@p.HF3.c.S6\endcsname{3.4}
\expandafter\def\csname cv@p.HF3.e.S0\endcsname{100.0}
\expandafter\def\csname cvn@p.HF3.e.S0\endcsname{149}
\expandafter\def\csname cvd@p.HF3.e.S0\endcsname{149}
\expandafter\def\csname cvlo@p.HF3.e.S0\endcsname{97.5}
\expandafter\def\csname cvhi@p.HF3.e.S0\endcsname{100}
\expandafter\def\csname cv@p.HF3.e.S1\endcsname{100.0}
\expandafter\def\csname cvn@p.HF3.e.S1\endcsname{149}
\expandafter\def\csname cvd@p.HF3.e.S1\endcsname{149}
\expandafter\def\csname cvlo@p.HF3.e.S1\endcsname{97.5}
\expandafter\def\csname cvhi@p.HF3.e.S1\endcsname{100}
\expandafter\def\csname cv@p.HF3.e.S2\endcsname{62.9}
\expandafter\def\csname cvn@p.HF3.e.S2\endcsname{88}
\expandafter\def\csname cvd@p.HF3.e.S2\endcsname{140}
\expandafter\def\csname cvlo@p.HF3.e.S2\endcsname{54.6}
\expandafter\def\csname cvhi@p.HF3.e.S2\endcsname{70.4}
\expandafter\def\csname cv@p.HF3.e.S2.share\endcsname{45.0}
\expandafter\def\csname cv@p.HF3.e.S3\endcsname{91.1}
\expandafter\def\csname cvn@p.HF3.e.S3\endcsname{123}
\expandafter\def\csname cvd@p.HF3.e.S3\endcsname{135}
\expandafter\def\csname cvlo@p.HF3.e.S3\endcsname{85.1}
\expandafter\def\csname cvhi@p.HF3.e.S3\endcsname{94.8}
\expandafter\def\csname cv@p.HF3.e.S3.share\endcsname{71.1}
\expandafter\def\csname cv@p.HF3.e.S4\endcsname{4.0}
\expandafter\def\csname cvn@p.HF3.e.S4\endcsname{2}
\expandafter\def\csname cvd@p.HF3.e.S4\endcsname{50}
\expandafter\def\csname cvlo@p.HF3.e.S4\endcsname{1.1}
\expandafter\def\csname cvhi@p.HF3.e.S4\endcsname{13.5}
\expandafter\def\csname cv@p.HF3.g.S0\endcsname{100.0}
\expandafter\def\csname cvn@p.HF3.g.S0\endcsname{60}
\expandafter\def\csname cvd@p.HF3.g.S0\endcsname{60}
\expandafter\def\csname cvlo@p.HF3.g.S0\endcsname{94.0}
\expandafter\def\csname cvhi@p.HF3.g.S0\endcsname{100.0}
\expandafter\def\csname cv@p.KGWX4.c.S0\endcsname{25.9}
\expandafter\def\csname cvn@p.KGWX4.c.S0\endcsname{30}
\expandafter\def\csname cvd@p.KGWX4.c.S0\endcsname{116}
\expandafter\def\csname cvlo@p.KGWX4.c.S0\endcsname{18.8}
\expandafter\def\csname cvhi@p.KGWX4.c.S0\endcsname{34.5}
\expandafter\def\csname cv@p.KGWX4.c.S1\endcsname{17.2}
\expandafter\def\csname cvn@p.KGWX4.c.S1\endcsname{20}
\expandafter\def\csname cvd@p.KGWX4.c.S1\endcsname{116}
\expandafter\def\csname cvlo@p.KGWX4.c.S1\endcsname{11.4}
\expandafter\def\csname cvhi@p.KGWX4.c.S1\endcsname{25.1}
\expandafter\def\csname cv@p.KGWX4.c.S5\endcsname{15.5}
\expandafter\def\csname cvn@p.KGWX4.c.S5\endcsname{18}
\expandafter\def\csname cvd@p.KGWX4.c.S5\endcsname{116}
\expandafter\def\csname cvlo@p.KGWX4.c.S5\endcsname{10.0}
\expandafter\def\csname cvhi@p.KGWX4.c.S5\endcsname{23.2}
\expandafter\def\csname cv@p.KGWX4.c.S6\endcsname{0.0}
\expandafter\def\csname cvn@p.KGWX4.c.S6\endcsname{0}
\expandafter\def\csname cvd@p.KGWX4.c.S6\endcsname{116}
\expandafter\def\csname cvlo@p.KGWX4.c.S6\endcsname{0}
\expandafter\def\csname cvhi@p.KGWX4.c.S6\endcsname{3.2}
\expandafter\def\csname cv@p.KGWX4.e.S0\endcsname{100.0}
\expandafter\def\csname cvn@p.KGWX4.e.S0\endcsname{149}
\expandafter\def\csname cvd@p.KGWX4.e.S0\endcsname{149}
\expandafter\def\csname cvlo@p.KGWX4.e.S0\endcsname{97.5}
\expandafter\def\csname cvhi@p.KGWX4.e.S0\endcsname{100}
\expandafter\def\csname cv@p.KGWX4.e.S1\endcsname{99.3}
\expandafter\def\csname cvn@p.KGWX4.e.S1\endcsname{148}
\expandafter\def\csname cvd@p.KGWX4.e.S1\endcsname{149}
\expandafter\def\csname cvlo@p.KGWX4.e.S1\endcsname{96.3}
\expandafter\def\csname cvhi@p.KGWX4.e.S1\endcsname{99.9}
\expandafter\def\csname cv@p.KGWX4.e.S2\endcsname{43.2}
\expandafter\def\csname cvn@p.KGWX4.e.S2\endcsname{60}
\expandafter\def\csname cvd@p.KGWX4.e.S2\endcsname{139}
\expandafter\def\csname cvlo@p.KGWX4.e.S2\endcsname{35.2}
\expandafter\def\csname cvhi@p.KGWX4.e.S2\endcsname{51.5}
\expandafter\def\csname cv@p.KGWX4.e.S2.share\endcsname{46.9}
\expandafter\def\csname cv@p.KGWX4.e.S3\endcsname{81.8}
\expandafter\def\csname cvn@p.KGWX4.e.S3\endcsname{112}
\expandafter\def\csname cvd@p.KGWX4.e.S3\endcsname{137}
\expandafter\def\csname cvlo@p.KGWX4.e.S3\endcsname{74.4}
\expandafter\def\csname cvhi@p.KGWX4.e.S3\endcsname{87.3}
\expandafter\def\csname cv@p.KGWX4.e.S3.share\endcsname{70.8}
\expandafter\def\csname cv@p.KGWX4.e.S4\endcsname{6.0}
\expandafter\def\csname cvn@p.KGWX4.e.S4\endcsname{3}
\expandafter\def\csname cvd@p.KGWX4.e.S4\endcsname{50}
\expandafter\def\csname cvlo@p.KGWX4.e.S4\endcsname{2.1}
\expandafter\def\csname cvhi@p.KGWX4.e.S4\endcsname{16.2}
\expandafter\def\csname cv@p.KGWX4.g.S0\endcsname{100.0}
\expandafter\def\csname cvn@p.KGWX4.g.S0\endcsname{60}
\expandafter\def\csname cvd@p.KGWX4.g.S0\endcsname{60}
\expandafter\def\csname cvlo@p.KGWX4.g.S0\endcsname{94.0}
\expandafter\def\csname cvhi@p.KGWX4.g.S0\endcsname{100.0}
\expandafter\def\csname cv@p.KGWX4nd.c.S0\endcsname{28.4}
\expandafter\def\csname cvn@p.KGWX4nd.c.S0\endcsname{33}
\expandafter\def\csname cvd@p.KGWX4nd.c.S0\endcsname{116}
\expandafter\def\csname cvlo@p.KGWX4nd.c.S0\endcsname{21.0}
\expandafter\def\csname cvhi@p.KGWX4nd.c.S0\endcsname{37.2}
\expandafter\def\csname cv@p.KGWX4nd.c.S1\endcsname{19.8}
\expandafter\def\csname cvn@p.KGWX4nd.c.S1\endcsname{23}
\expandafter\def\csname cvd@p.KGWX4nd.c.S1\endcsname{116}
\expandafter\def\csname cvlo@p.KGWX4nd.c.S1\endcsname{13.6}
\expandafter\def\csname cvhi@p.KGWX4nd.c.S1\endcsname{28.0}
\expandafter\def\csname cv@p.KGWX4nd.c.S5\endcsname{16.4}
\expandafter\def\csname cvn@p.KGWX4nd.c.S5\endcsname{19}
\expandafter\def\csname cvd@p.KGWX4nd.c.S5\endcsname{116}
\expandafter\def\csname cvlo@p.KGWX4nd.c.S5\endcsname{10.7}
\expandafter\def\csname cvhi@p.KGWX4nd.c.S5\endcsname{24.2}
\expandafter\def\csname cv@p.KGWX4nd.c.S6\endcsname{0.86}
\expandafter\def\csname cvn@p.KGWX4nd.c.S6\endcsname{1}
\expandafter\def\csname cvd@p.KGWX4nd.c.S6\endcsname{116}
\expandafter\def\csname cvlo@p.KGWX4nd.c.S6\endcsname{0.15}
\expandafter\def\csname cvhi@p.KGWX4nd.c.S6\endcsname{4.7}
\expandafter\def\csname cv@p.KGWX4nd.e.S0\endcsname{100.0}
\expandafter\def\csname cvn@p.KGWX4nd.e.S0\endcsname{149}
\expandafter\def\csname cvd@p.KGWX4nd.e.S0\endcsname{149}
\expandafter\def\csname cvlo@p.KGWX4nd.e.S0\endcsname{97.5}
\expandafter\def\csname cvhi@p.KGWX4nd.e.S0\endcsname{100}
\expandafter\def\csname cv@p.KGWX4nd.e.S1\endcsname{99.3}
\expandafter\def\csname cvn@p.KGWX4nd.e.S1\endcsname{148}
\expandafter\def\csname cvd@p.KGWX4nd.e.S1\endcsname{149}
\expandafter\def\csname cvlo@p.KGWX4nd.e.S1\endcsname{96.3}
\expandafter\def\csname cvhi@p.KGWX4nd.e.S1\endcsname{99.9}
\expandafter\def\csname cv@p.KGWX4nd.e.S2\endcsname{43.9}
\expandafter\def\csname cvn@p.KGWX4nd.e.S2\endcsname{61}
\expandafter\def\csname cvd@p.KGWX4nd.e.S2\endcsname{139}
\expandafter\def\csname cvlo@p.KGWX4nd.e.S2\endcsname{35.9}
\expandafter\def\csname cvhi@p.KGWX4nd.e.S2\endcsname{52.2}
\expandafter\def\csname cv@p.KGWX4nd.e.S2.share\endcsname{46.9}
\expandafter\def\csname cv@p.KGWX4nd.e.S3\endcsname{80.3}
\expandafter\def\csname cvn@p.KGWX4nd.e.S3\endcsname{110}
\expandafter\def\csname cvd@p.KGWX4nd.e.S3\endcsname{137}
\expandafter\def\csname cvlo@p.KGWX4nd.e.S3\endcsname{72.8}
\expandafter\def\csname cvhi@p.KGWX4nd.e.S3\endcsname{86.1}
\expandafter\def\csname cv@p.KGWX4nd.e.S3.share\endcsname{70.8}
\expandafter\def\csname cv@p.KGWX4nd.e.S4\endcsname{8.0}
\expandafter\def\csname cvn@p.KGWX4nd.e.S4\endcsname{4}
\expandafter\def\csname cvd@p.KGWX4nd.e.S4\endcsname{50}
\expandafter\def\csname cvlo@p.KGWX4nd.e.S4\endcsname{3.2}
\expandafter\def\csname cvhi@p.KGWX4nd.e.S4\endcsname{18.8}
\expandafter\def\csname cv@p.KGWX4nd.g.S0\endcsname{100.0}
\expandafter\def\csname cvn@p.KGWX4nd.g.S0\endcsname{60}
\expandafter\def\csname cvd@p.KGWX4nd.g.S0\endcsname{60}
\expandafter\def\csname cvlo@p.KGWX4nd.g.S0\endcsname{94.0}
\expandafter\def\csname cvhi@p.KGWX4nd.g.S0\endcsname{100.0}
\expandafter\def\csname cv@p.MLEXP.c.S0\endcsname{23.6}
\expandafter\def\csname cvn@p.MLEXP.c.S0\endcsname{26}
\expandafter\def\csname cvd@p.MLEXP.c.S0\endcsname{110}
\expandafter\def\csname cvlo@p.MLEXP.c.S0\endcsname{16.7}
\expandafter\def\csname cvhi@p.MLEXP.c.S0\endcsname{32.4}
\expandafter\def\csname cv@p.MLEXP.c.S1\endcsname{12.7}
\expandafter\def\csname cvn@p.MLEXP.c.S1\endcsname{14}
\expandafter\def\csname cvd@p.MLEXP.c.S1\endcsname{110}
\expandafter\def\csname cvlo@p.MLEXP.c.S1\endcsname{7.7}
\expandafter\def\csname cvhi@p.MLEXP.c.S1\endcsname{20.2}
\expandafter\def\csname cv@p.MLEXP.c.S5\endcsname{5.5}
\expandafter\def\csname cvn@p.MLEXP.c.S5\endcsname{6}
\expandafter\def\csname cvd@p.MLEXP.c.S5\endcsname{110}
\expandafter\def\csname cvlo@p.MLEXP.c.S5\endcsname{2.5}
\expandafter\def\csname cvhi@p.MLEXP.c.S5\endcsname{11.4}
\expandafter\def\csname cv@p.MLEXP.c.S6\endcsname{0.91}
\expandafter\def\csname cvn@p.MLEXP.c.S6\endcsname{1}
\expandafter\def\csname cvd@p.MLEXP.c.S6\endcsname{110}
\expandafter\def\csname cvlo@p.MLEXP.c.S6\endcsname{0.16}
\expandafter\def\csname cvhi@p.MLEXP.c.S6\endcsname{5.0}
\expandafter\def\csname cv@p.MLEXP.e.S0\endcsname{100.0}
\expandafter\def\csname cvn@p.MLEXP.e.S0\endcsname{150}
\expandafter\def\csname cvd@p.MLEXP.e.S0\endcsname{150}
\expandafter\def\csname cvlo@p.MLEXP.e.S0\endcsname{97.5}
\expandafter\def\csname cvhi@p.MLEXP.e.S0\endcsname{100}
\expandafter\def\csname cv@p.MLEXP.e.S1\endcsname{100.0}
\expandafter\def\csname cvn@p.MLEXP.e.S1\endcsname{150}
\expandafter\def\csname cvd@p.MLEXP.e.S1\endcsname{150}
\expandafter\def\csname cvlo@p.MLEXP.e.S1\endcsname{97.5}
\expandafter\def\csname cvhi@p.MLEXP.e.S1\endcsname{100}
\expandafter\def\csname cv@p.MLEXP.e.S2\endcsname{92.1}
\expandafter\def\csname cvn@p.MLEXP.e.S2\endcsname{128}
\expandafter\def\csname cvd@p.MLEXP.e.S2\endcsname{139}
\expandafter\def\csname cvlo@p.MLEXP.e.S2\endcsname{86.4}
\expandafter\def\csname cvhi@p.MLEXP.e.S2\endcsname{95.5}
\expandafter\def\csname cv@p.MLEXP.e.S2.share\endcsname{43.2}
\expandafter\def\csname cv@p.MLEXP.e.S3\endcsname{99.3}
\expandafter\def\csname cvn@p.MLEXP.e.S3\endcsname{137}
\expandafter\def\csname cvd@p.MLEXP.e.S3\endcsname{138}
\expandafter\def\csname cvlo@p.MLEXP.e.S3\endcsname{96.0}
\expandafter\def\csname cvhi@p.MLEXP.e.S3\endcsname{99.9}
\expandafter\def\csname cv@p.MLEXP.e.S3.share\endcsname{69.0}
\expandafter\def\csname cv@p.MLEXP.e.S4\endcsname{2.0}
\expandafter\def\csname cvn@p.MLEXP.e.S4\endcsname{1}
\expandafter\def\csname cvd@p.MLEXP.e.S4\endcsname{50}
\expandafter\def\csname cvlo@p.MLEXP.e.S4\endcsname{0.35}
\expandafter\def\csname cvhi@p.MLEXP.e.S4\endcsname{10.5}
\expandafter\def\csname cv@p.MLEXP.g.S0\endcsname{100.0}
\expandafter\def\csname cvn@p.MLEXP.g.S0\endcsname{60}
\expandafter\def\csname cvd@p.MLEXP.g.S0\endcsname{60}
\expandafter\def\csname cvlo@p.MLEXP.g.S0\endcsname{94.0}
\expandafter\def\csname cvhi@p.MLEXP.g.S0\endcsname{100.0}
\expandafter\def\csname cv@p.MLKGW4.c.S0\endcsname{25.3}
\expandafter\def\csname cvn@p.MLKGW4.c.S0\endcsname{24}
\expandafter\def\csname cvd@p.MLKGW4.c.S0\endcsname{95}
\expandafter\def\csname cvlo@p.MLKGW4.c.S0\endcsname{17.6}
\expandafter\def\csname cvhi@p.MLKGW4.c.S0\endcsname{34.8}
\expandafter\def\csname cv@p.MLKGW4.c.S1\endcsname{17.9}
\expandafter\def\csname cvn@p.MLKGW4.c.S1\endcsname{17}
\expandafter\def\csname cvd@p.MLKGW4.c.S1\endcsname{95}
\expandafter\def\csname cvlo@p.MLKGW4.c.S1\endcsname{11.5}
\expandafter\def\csname cvhi@p.MLKGW4.c.S1\endcsname{26.8}
\expandafter\def\csname cv@p.MLKGW4.c.S5\endcsname{4.2}
\expandafter\def\csname cvn@p.MLKGW4.c.S5\endcsname{4}
\expandafter\def\csname cvd@p.MLKGW4.c.S5\endcsname{95}
\expandafter\def\csname cvlo@p.MLKGW4.c.S5\endcsname{1.6}
\expandafter\def\csname cvhi@p.MLKGW4.c.S5\endcsname{10.3}
\expandafter\def\csname cv@p.MLKGW4.c.S6\endcsname{0.0}
\expandafter\def\csname cvn@p.MLKGW4.c.S6\endcsname{0}
\expandafter\def\csname cvd@p.MLKGW4.c.S6\endcsname{95}
\expandafter\def\csname cvlo@p.MLKGW4.c.S6\endcsname{0}
\expandafter\def\csname cvhi@p.MLKGW4.c.S6\endcsname{3.9}
\expandafter\def\csname cv@p.MLKGW4.e.S0\endcsname{100.0}
\expandafter\def\csname cvn@p.MLKGW4.e.S0\endcsname{149}
\expandafter\def\csname cvd@p.MLKGW4.e.S0\endcsname{149}
\expandafter\def\csname cvlo@p.MLKGW4.e.S0\endcsname{97.5}
\expandafter\def\csname cvhi@p.MLKGW4.e.S0\endcsname{100}
\expandafter\def\csname cv@p.MLKGW4.e.S1\endcsname{100.0}
\expandafter\def\csname cvn@p.MLKGW4.e.S1\endcsname{149}
\expandafter\def\csname cvd@p.MLKGW4.e.S1\endcsname{149}
\expandafter\def\csname cvlo@p.MLKGW4.e.S1\endcsname{97.5}
\expandafter\def\csname cvhi@p.MLKGW4.e.S1\endcsname{100}
\expandafter\def\csname cv@p.MLKGW4.e.S2\endcsname{32.9}
\expandafter\def\csname cvn@p.MLKGW4.e.S2\endcsname{46}
\expandafter\def\csname cvd@p.MLKGW4.e.S2\endcsname{140}
\expandafter\def\csname cvlo@p.MLKGW4.e.S2\endcsname{25.6}
\expandafter\def\csname cvhi@p.MLKGW4.e.S2\endcsname{41.0}
\expandafter\def\csname cv@p.MLKGW4.e.S2.share\endcsname{44.1}
\expandafter\def\csname cv@p.MLKGW4.e.S3\endcsname{81.9}
\expandafter\def\csname cvn@p.MLKGW4.e.S3\endcsname{113}
\expandafter\def\csname cvd@p.MLKGW4.e.S3\endcsname{138}
\expandafter\def\csname cvlo@p.MLKGW4.e.S3\endcsname{74.6}
\expandafter\def\csname cvhi@p.MLKGW4.e.S3\endcsname{87.4}
\expandafter\def\csname cv@p.MLKGW4.e.S3.share\endcsname{69.9}
\expandafter\def\csname cv@p.MLKGW4.e.S4\endcsname{0.0}
\expandafter\def\csname cvn@p.MLKGW4.e.S4\endcsname{0}
\expandafter\def\csname cvd@p.MLKGW4.e.S4\endcsname{50}
\expandafter\def\csname cvlo@p.MLKGW4.e.S4\endcsname{0}
\expandafter\def\csname cvhi@p.MLKGW4.e.S4\endcsname{7.1}
\expandafter\def\csname cv@p.MLKGW4.g.S0\endcsname{100.0}
\expandafter\def\csname cvn@p.MLKGW4.g.S0\endcsname{60}
\expandafter\def\csname cvd@p.MLKGW4.g.S0\endcsname{60}
\expandafter\def\csname cvlo@p.MLKGW4.g.S0\endcsname{94.0}
\expandafter\def\csname cvhi@p.MLKGW4.g.S0\endcsname{100.0}
\expandafter\def\csname cv@p.MLSYN.c.S0\endcsname{47.6}
\expandafter\def\csname cvn@p.MLSYN.c.S0\endcsname{59}
\expandafter\def\csname cvd@p.MLSYN.c.S0\endcsname{124}
\expandafter\def\csname cvlo@p.MLSYN.c.S0\endcsname{39.0}
\expandafter\def\csname cvhi@p.MLSYN.c.S0\endcsname{56.3}
\expandafter\def\csname cv@p.MLSYN.c.S1\endcsname{53.2}
\expandafter\def\csname cvn@p.MLSYN.c.S1\endcsname{66}
\expandafter\def\csname cvd@p.MLSYN.c.S1\endcsname{124}
\expandafter\def\csname cvlo@p.MLSYN.c.S1\endcsname{44.5}
\expandafter\def\csname cvhi@p.MLSYN.c.S1\endcsname{61.8}
\expandafter\def\csname cv@p.MLSYN.c.S5\endcsname{12.9}
\expandafter\def\csname cvn@p.MLSYN.c.S5\endcsname{16}
\expandafter\def\csname cvd@p.MLSYN.c.S5\endcsname{124}
\expandafter\def\csname cvlo@p.MLSYN.c.S5\endcsname{8.1}
\expandafter\def\csname cvhi@p.MLSYN.c.S5\endcsname{19.9}
\expandafter\def\csname cv@p.MLSYN.c.S6\endcsname{0.81}
\expandafter\def\csname cvn@p.MLSYN.c.S6\endcsname{1}
\expandafter\def\csname cvd@p.MLSYN.c.S6\endcsname{124}
\expandafter\def\csname cvlo@p.MLSYN.c.S6\endcsname{0.14}
\expandafter\def\csname cvhi@p.MLSYN.c.S6\endcsname{4.4}
\expandafter\def\csname cv@p.MLSYN.e.S0\endcsname{100.0}
\expandafter\def\csname cvn@p.MLSYN.e.S0\endcsname{150}
\expandafter\def\csname cvd@p.MLSYN.e.S0\endcsname{150}
\expandafter\def\csname cvlo@p.MLSYN.e.S0\endcsname{97.5}
\expandafter\def\csname cvhi@p.MLSYN.e.S0\endcsname{100}
\expandafter\def\csname cv@p.MLSYN.e.S1\endcsname{100.0}
\expandafter\def\csname cvn@p.MLSYN.e.S1\endcsname{150}
\expandafter\def\csname cvd@p.MLSYN.e.S1\endcsname{150}
\expandafter\def\csname cvlo@p.MLSYN.e.S1\endcsname{97.5}
\expandafter\def\csname cvhi@p.MLSYN.e.S1\endcsname{100}
\expandafter\def\csname cv@p.MLSYN.e.S2\endcsname{76.6}
\expandafter\def\csname cvn@p.MLSYN.e.S2\endcsname{108}
\expandafter\def\csname cvd@p.MLSYN.e.S2\endcsname{141}
\expandafter\def\csname cvlo@p.MLSYN.e.S2\endcsname{69.0}
\expandafter\def\csname cvhi@p.MLSYN.e.S2\endcsname{82.8}
\expandafter\def\csname cv@p.MLSYN.e.S2.share\endcsname{47.4}
\expandafter\def\csname cv@p.MLSYN.e.S3\endcsname{98.6}
\expandafter\def\csname cvn@p.MLSYN.e.S3\endcsname{137}
\expandafter\def\csname cvd@p.MLSYN.e.S3\endcsname{139}
\expandafter\def\csname cvlo@p.MLSYN.e.S3\endcsname{94.9}
\expandafter\def\csname cvhi@p.MLSYN.e.S3\endcsname{99.6}
\expandafter\def\csname cv@p.MLSYN.e.S3.share\endcsname{70.3}
\expandafter\def\csname cv@p.MLSYN.e.S4\endcsname{0.0}
\expandafter\def\csname cvn@p.MLSYN.e.S4\endcsname{0}
\expandafter\def\csname cvd@p.MLSYN.e.S4\endcsname{50}
\expandafter\def\csname cvlo@p.MLSYN.e.S4\endcsname{0}
\expandafter\def\csname cvhi@p.MLSYN.e.S4\endcsname{7.1}
\expandafter\def\csname cv@p.MLSYN.g.S0\endcsname{100.0}
\expandafter\def\csname cvn@p.MLSYN.g.S0\endcsname{60}
\expandafter\def\csname cvd@p.MLSYN.g.S0\endcsname{60}
\expandafter\def\csname cvlo@p.MLSYN.g.S0\endcsname{94.0}
\expandafter\def\csname cvhi@p.MLSYN.g.S0\endcsname{100.0}
\expandafter\def\csname cv@p.MLUNI4.c.S0\endcsname{32.1}
\expandafter\def\csname cvn@p.MLUNI4.c.S0\endcsname{35}
\expandafter\def\csname cvd@p.MLUNI4.c.S0\endcsname{109}
\expandafter\def\csname cvlo@p.MLUNI4.c.S0\endcsname{24.1}
\expandafter\def\csname cvhi@p.MLUNI4.c.S0\endcsname{41.4}
\expandafter\def\csname cv@p.MLUNI4.c.S1\endcsname{23.9}
\expandafter\def\csname cvn@p.MLUNI4.c.S1\endcsname{26}
\expandafter\def\csname cvd@p.MLUNI4.c.S1\endcsname{109}
\expandafter\def\csname cvlo@p.MLUNI4.c.S1\endcsname{16.8}
\expandafter\def\csname cvhi@p.MLUNI4.c.S1\endcsname{32.7}
\expandafter\def\csname cv@p.MLUNI4.c.S5\endcsname{7.4}
\expandafter\def\csname cvn@p.MLUNI4.c.S5\endcsname{8}
\expandafter\def\csname cvd@p.MLUNI4.c.S5\endcsname{108}
\expandafter\def\csname cvlo@p.MLUNI4.c.S5\endcsname{3.8}
\expandafter\def\csname cvhi@p.MLUNI4.c.S5\endcsname{13.9}
\expandafter\def\csname cv@p.MLUNI4.c.S6\endcsname{0.0}
\expandafter\def\csname cvn@p.MLUNI4.c.S6\endcsname{0}
\expandafter\def\csname cvd@p.MLUNI4.c.S6\endcsname{108}
\expandafter\def\csname cvlo@p.MLUNI4.c.S6\endcsname{0.00000000000000034}
\expandafter\def\csname cvhi@p.MLUNI4.c.S6\endcsname{3.4}
\expandafter\def\csname cv@p.MLUNI4.e.S0\endcsname{100.0}
\expandafter\def\csname cvn@p.MLUNI4.e.S0\endcsname{147}
\expandafter\def\csname cvd@p.MLUNI4.e.S0\endcsname{147}
\expandafter\def\csname cvlo@p.MLUNI4.e.S0\endcsname{97.5}
\expandafter\def\csname cvhi@p.MLUNI4.e.S0\endcsname{100.0}
\expandafter\def\csname cv@p.MLUNI4.e.S1\endcsname{99.3}
\expandafter\def\csname cvn@p.MLUNI4.e.S1\endcsname{146}
\expandafter\def\csname cvd@p.MLUNI4.e.S1\endcsname{147}
\expandafter\def\csname cvlo@p.MLUNI4.e.S1\endcsname{96.2}
\expandafter\def\csname cvhi@p.MLUNI4.e.S1\endcsname{99.9}
\expandafter\def\csname cv@p.MLUNI4.e.S2\endcsname{32.4}
\expandafter\def\csname cvn@p.MLUNI4.e.S2\endcsname{45}
\expandafter\def\csname cvd@p.MLUNI4.e.S2\endcsname{139}
\expandafter\def\csname cvlo@p.MLUNI4.e.S2\endcsname{25.2}
\expandafter\def\csname cvhi@p.MLUNI4.e.S2\endcsname{40.5}
\expandafter\def\csname cv@p.MLUNI4.e.S2.share\endcsname{48.2}
\expandafter\def\csname cv@p.MLUNI4.e.S3\endcsname{62.2}
\expandafter\def\csname cvn@p.MLUNI4.e.S3\endcsname{84}
\expandafter\def\csname cvd@p.MLUNI4.e.S3\endcsname{135}
\expandafter\def\csname cvlo@p.MLUNI4.e.S3\endcsname{53.8}
\expandafter\def\csname cvhi@p.MLUNI4.e.S3\endcsname{70.0}
\expandafter\def\csname cv@p.MLUNI4.e.S3.share\endcsname{70.2}
\expandafter\def\csname cv@p.MLUNI4.e.S4\endcsname{0.0}
\expandafter\def\csname cvn@p.MLUNI4.e.S4\endcsname{0}
\expandafter\def\csname cvd@p.MLUNI4.e.S4\endcsname{50}
\expandafter\def\csname cvlo@p.MLUNI4.e.S4\endcsname{0}
\expandafter\def\csname cvhi@p.MLUNI4.e.S4\endcsname{7.1}
\expandafter\def\csname cv@p.MLUNI4.g.S0\endcsname{100.0}
\expandafter\def\csname cvn@p.MLUNI4.g.S0\endcsname{60}
\expandafter\def\csname cvd@p.MLUNI4.g.S0\endcsname{60}
\expandafter\def\csname cvlo@p.MLUNI4.g.S0\endcsname{94.0}
\expandafter\def\csname cvhi@p.MLUNI4.g.S0\endcsname{100.0}
\expandafter\def\csname cv@p.SYNF.c.S0\endcsname{39.5}
\expandafter\def\csname cvn@p.SYNF.c.S0\endcsname{49}
\expandafter\def\csname cvd@p.SYNF.c.S0\endcsname{124}
\expandafter\def\csname cvlo@p.SYNF.c.S0\endcsname{31.4}
\expandafter\def\csname cvhi@p.SYNF.c.S0\endcsname{48.3}
\expandafter\def\csname cv@p.SYNF.c.S1\endcsname{35.5}
\expandafter\def\csname cvn@p.SYNF.c.S1\endcsname{44}
\expandafter\def\csname cvd@p.SYNF.c.S1\endcsname{124}
\expandafter\def\csname cvlo@p.SYNF.c.S1\endcsname{27.6}
\expandafter\def\csname cvhi@p.SYNF.c.S1\endcsname{44.2}
\expandafter\def\csname cv@p.SYNF.c.S5\endcsname{6.5}
\expandafter\def\csname cvn@p.SYNF.c.S5\endcsname{8}
\expandafter\def\csname cvd@p.SYNF.c.S5\endcsname{124}
\expandafter\def\csname cvlo@p.SYNF.c.S5\endcsname{3.3}
\expandafter\def\csname cvhi@p.SYNF.c.S5\endcsname{12.2}
\expandafter\def\csname cv@p.SYNF.c.S6\endcsname{0.0}
\expandafter\def\csname cvn@p.SYNF.c.S6\endcsname{0}
\expandafter\def\csname cvd@p.SYNF.c.S6\endcsname{124}
\expandafter\def\csname cvlo@p.SYNF.c.S6\endcsname{$-$0.00000000000000034}
\expandafter\def\csname cvhi@p.SYNF.c.S6\endcsname{3.0}
\expandafter\def\csname cv@p.SYNF.e.S0\endcsname{100.0}
\expandafter\def\csname cvn@p.SYNF.e.S0\endcsname{150}
\expandafter\def\csname cvd@p.SYNF.e.S0\endcsname{150}
\expandafter\def\csname cvlo@p.SYNF.e.S0\endcsname{97.5}
\expandafter\def\csname cvhi@p.SYNF.e.S0\endcsname{100}
\expandafter\def\csname cv@p.SYNF.e.S1\endcsname{100.0}
\expandafter\def\csname cvn@p.SYNF.e.S1\endcsname{150}
\expandafter\def\csname cvd@p.SYNF.e.S1\endcsname{150}
\expandafter\def\csname cvlo@p.SYNF.e.S1\endcsname{97.5}
\expandafter\def\csname cvhi@p.SYNF.e.S1\endcsname{100}
\expandafter\def\csname cv@p.SYNF.e.S2\endcsname{88.7}
\expandafter\def\csname cvn@p.SYNF.e.S2\endcsname{125}
\expandafter\def\csname cvd@p.SYNF.e.S2\endcsname{141}
\expandafter\def\csname cvlo@p.SYNF.e.S2\endcsname{82.4}
\expandafter\def\csname cvhi@p.SYNF.e.S2\endcsname{92.9}
\expandafter\def\csname cv@p.SYNF.e.S2.share\endcsname{47.4}
\expandafter\def\csname cv@p.SYNF.e.S3\endcsname{98.6}
\expandafter\def\csname cvn@p.SYNF.e.S3\endcsname{137}
\expandafter\def\csname cvd@p.SYNF.e.S3\endcsname{139}
\expandafter\def\csname cvlo@p.SYNF.e.S3\endcsname{94.9}
\expandafter\def\csname cvhi@p.SYNF.e.S3\endcsname{99.6}
\expandafter\def\csname cv@p.SYNF.e.S3.share\endcsname{70.3}
\expandafter\def\csname cv@p.SYNF.e.S4\endcsname{0.0}
\expandafter\def\csname cvn@p.SYNF.e.S4\endcsname{0}
\expandafter\def\csname cvd@p.SYNF.e.S4\endcsname{50}
\expandafter\def\csname cvlo@p.SYNF.e.S4\endcsname{0}
\expandafter\def\csname cvhi@p.SYNF.e.S4\endcsname{7.1}
\expandafter\def\csname cv@p.SYNF.g.S0\endcsname{100.0}
\expandafter\def\csname cvn@p.SYNF.g.S0\endcsname{60}
\expandafter\def\csname cvd@p.SYNF.g.S0\endcsname{60}
\expandafter\def\csname cvlo@p.SYNF.g.S0\endcsname{94.0}
\expandafter\def\csname cvhi@p.SYNF.g.S0\endcsname{100.0}
\expandafter\def\csname cv@p.SYNF4.c.S0\endcsname{16.9}
\expandafter\def\csname cvn@p.SYNF4.c.S0\endcsname{21}
\expandafter\def\csname cvd@p.SYNF4.c.S0\endcsname{124}
\expandafter\def\csname cvlo@p.SYNF4.c.S0\endcsname{11.4}
\expandafter\def\csname cvhi@p.SYNF4.c.S0\endcsname{24.5}
\expandafter\def\csname cv@p.SYNF4.c.S1\endcsname{15.3}
\expandafter\def\csname cvn@p.SYNF4.c.S1\endcsname{19}
\expandafter\def\csname cvd@p.SYNF4.c.S1\endcsname{124}
\expandafter\def\csname cvlo@p.SYNF4.c.S1\endcsname{10.0}
\expandafter\def\csname cvhi@p.SYNF4.c.S1\endcsname{22.7}
\expandafter\def\csname cv@p.SYNF4.c.S5\endcsname{2.4}
\expandafter\def\csname cvn@p.SYNF4.c.S5\endcsname{3}
\expandafter\def\csname cvd@p.SYNF4.c.S5\endcsname{124}
\expandafter\def\csname cvlo@p.SYNF4.c.S5\endcsname{0.83}
\expandafter\def\csname cvhi@p.SYNF4.c.S5\endcsname{6.9}
\expandafter\def\csname cv@p.SYNF4.c.S6\endcsname{0.0}
\expandafter\def\csname cvn@p.SYNF4.c.S6\endcsname{0}
\expandafter\def\csname cvd@p.SYNF4.c.S6\endcsname{124}
\expandafter\def\csname cvlo@p.SYNF4.c.S6\endcsname{$-$0.00000000000000034}
\expandafter\def\csname cvhi@p.SYNF4.c.S6\endcsname{3.0}
\expandafter\def\csname cv@p.SYNF4.e.S0\endcsname{100.0}
\expandafter\def\csname cvn@p.SYNF4.e.S0\endcsname{150}
\expandafter\def\csname cvd@p.SYNF4.e.S0\endcsname{150}
\expandafter\def\csname cvlo@p.SYNF4.e.S0\endcsname{97.5}
\expandafter\def\csname cvhi@p.SYNF4.e.S0\endcsname{100}
\expandafter\def\csname cv@p.SYNF4.e.S1\endcsname{100.0}
\expandafter\def\csname cvn@p.SYNF4.e.S1\endcsname{150}
\expandafter\def\csname cvd@p.SYNF4.e.S1\endcsname{150}
\expandafter\def\csname cvlo@p.SYNF4.e.S1\endcsname{97.5}
\expandafter\def\csname cvhi@p.SYNF4.e.S1\endcsname{100}
\expandafter\def\csname cv@p.SYNF4.e.S2\endcsname{78.7}
\expandafter\def\csname cvn@p.SYNF4.e.S2\endcsname{111}
\expandafter\def\csname cvd@p.SYNF4.e.S2\endcsname{141}
\expandafter\def\csname cvlo@p.SYNF4.e.S2\endcsname{71.3}
\expandafter\def\csname cvhi@p.SYNF4.e.S2\endcsname{84.7}
\expandafter\def\csname cv@p.SYNF4.e.S2.share\endcsname{47.4}
\expandafter\def\csname cv@p.SYNF4.e.S3\endcsname{96.4}
\expandafter\def\csname cvn@p.SYNF4.e.S3\endcsname{134}
\expandafter\def\csname cvd@p.SYNF4.e.S3\endcsname{139}
\expandafter\def\csname cvlo@p.SYNF4.e.S3\endcsname{91.9}
\expandafter\def\csname cvhi@p.SYNF4.e.S3\endcsname{98.5}
\expandafter\def\csname cv@p.SYNF4.e.S3.share\endcsname{70.3}
\expandafter\def\csname cv@p.SYNF4.e.S4\endcsname{0.0}
\expandafter\def\csname cvn@p.SYNF4.e.S4\endcsname{0}
\expandafter\def\csname cvd@p.SYNF4.e.S4\endcsname{50}
\expandafter\def\csname cvlo@p.SYNF4.e.S4\endcsname{0}
\expandafter\def\csname cvhi@p.SYNF4.e.S4\endcsname{7.1}
\expandafter\def\csname cv@p.SYNF4.g.S0\endcsname{100.0}
\expandafter\def\csname cvn@p.SYNF4.g.S0\endcsname{60}
\expandafter\def\csname cvd@p.SYNF4.g.S0\endcsname{60}
\expandafter\def\csname cvlo@p.SYNF4.g.S0\endcsname{94.0}
\expandafter\def\csname cvhi@p.SYNF4.g.S0\endcsname{100.0}
\expandafter\def\csname cv@p.TBHF3.c.S0\endcsname{11.1}
\expandafter\def\csname cvn@p.TBHF3.c.S0\endcsname{12}
\expandafter\def\csname cvd@p.TBHF3.c.S0\endcsname{108}
\expandafter\def\csname cvlo@p.TBHF3.c.S0\endcsname{6.5}
\expandafter\def\csname cvhi@p.TBHF3.c.S0\endcsname{18.4}
\expandafter\def\csname cv@p.TBHF3.c.S1\endcsname{8.3}
\expandafter\def\csname cvn@p.TBHF3.c.S1\endcsname{9}
\expandafter\def\csname cvd@p.TBHF3.c.S1\endcsname{108}
\expandafter\def\csname cvlo@p.TBHF3.c.S1\endcsname{4.4}
\expandafter\def\csname cvhi@p.TBHF3.c.S1\endcsname{15.1}
\expandafter\def\csname cv@p.TBHF3.c.S5\endcsname{1.9}
\expandafter\def\csname cvn@p.TBHF3.c.S5\endcsname{2}
\expandafter\def\csname cvd@p.TBHF3.c.S5\endcsname{108}
\expandafter\def\csname cvlo@p.TBHF3.c.S5\endcsname{0.51}
\expandafter\def\csname cvhi@p.TBHF3.c.S5\endcsname{6.5}
\expandafter\def\csname cv@p.TBHF3.c.S6\endcsname{0.0}
\expandafter\def\csname cvn@p.TBHF3.c.S6\endcsname{0}
\expandafter\def\csname cvd@p.TBHF3.c.S6\endcsname{108}
\expandafter\def\csname cvlo@p.TBHF3.c.S6\endcsname{0.00000000000000034}
\expandafter\def\csname cvhi@p.TBHF3.c.S6\endcsname{3.4}
\expandafter\def\csname cv@p.TBHF3.e.S0\endcsname{100.0}
\expandafter\def\csname cvn@p.TBHF3.e.S0\endcsname{149}
\expandafter\def\csname cvd@p.TBHF3.e.S0\endcsname{149}
\expandafter\def\csname cvlo@p.TBHF3.e.S0\endcsname{97.5}
\expandafter\def\csname cvhi@p.TBHF3.e.S0\endcsname{100}
\expandafter\def\csname cv@p.TBHF3.e.S1\endcsname{100.0}
\expandafter\def\csname cvn@p.TBHF3.e.S1\endcsname{149}
\expandafter\def\csname cvd@p.TBHF3.e.S1\endcsname{149}
\expandafter\def\csname cvlo@p.TBHF3.e.S1\endcsname{97.5}
\expandafter\def\csname cvhi@p.TBHF3.e.S1\endcsname{100}
\expandafter\def\csname cv@p.TBHF3.e.S2\endcsname{61.4}
\expandafter\def\csname cvn@p.TBHF3.e.S2\endcsname{86}
\expandafter\def\csname cvd@p.TBHF3.e.S2\endcsname{140}
\expandafter\def\csname cvlo@p.TBHF3.e.S2\endcsname{53.2}
\expandafter\def\csname cvhi@p.TBHF3.e.S2\endcsname{69.1}
\expandafter\def\csname cv@p.TBHF3.e.S2.share\endcsname{45.0}
\expandafter\def\csname cv@p.TBHF3.e.S3\endcsname{90.4}
\expandafter\def\csname cvn@p.TBHF3.e.S3\endcsname{122}
\expandafter\def\csname cvd@p.TBHF3.e.S3\endcsname{135}
\expandafter\def\csname cvlo@p.TBHF3.e.S3\endcsname{84.2}
\expandafter\def\csname cvhi@p.TBHF3.e.S3\endcsname{94.3}
\expandafter\def\csname cv@p.TBHF3.e.S3.share\endcsname{71.1}
\expandafter\def\csname cv@p.TBHF3.e.S4\endcsname{2.0}
\expandafter\def\csname cvn@p.TBHF3.e.S4\endcsname{1}
\expandafter\def\csname cvd@p.TBHF3.e.S4\endcsname{50}
\expandafter\def\csname cvlo@p.TBHF3.e.S4\endcsname{0.35}
\expandafter\def\csname cvhi@p.TBHF3.e.S4\endcsname{10.5}
\expandafter\def\csname cv@p.TBHF3.g.S0\endcsname{100.0}
\expandafter\def\csname cvn@p.TBHF3.g.S0\endcsname{60}
\expandafter\def\csname cvd@p.TBHF3.g.S0\endcsname{60}
\expandafter\def\csname cvlo@p.TBHF3.g.S0\endcsname{94.0}
\expandafter\def\csname cvhi@p.TBHF3.g.S0\endcsname{100.0}
\expandafter\def\csname cv@p.TBKGWX4s.c.S0\endcsname{3.4}
\expandafter\def\csname cvn@p.TBKGWX4s.c.S0\endcsname{4}
\expandafter\def\csname cvd@p.TBKGWX4s.c.S0\endcsname{116}
\expandafter\def\csname cvlo@p.TBKGWX4s.c.S0\endcsname{1.3}
\expandafter\def\csname cvhi@p.TBKGWX4s.c.S0\endcsname{8.5}
\expandafter\def\csname cv@p.TBKGWX4s.c.S1\endcsname{1.7}
\expandafter\def\csname cvn@p.TBKGWX4s.c.S1\endcsname{2}
\expandafter\def\csname cvd@p.TBKGWX4s.c.S1\endcsname{116}
\expandafter\def\csname cvlo@p.TBKGWX4s.c.S1\endcsname{0.47}
\expandafter\def\csname cvhi@p.TBKGWX4s.c.S1\endcsname{6.1}
\expandafter\def\csname cv@p.TBKGWX4s.c.S5\endcsname{0.0}
\expandafter\def\csname cvn@p.TBKGWX4s.c.S5\endcsname{0}
\expandafter\def\csname cvd@p.TBKGWX4s.c.S5\endcsname{116}
\expandafter\def\csname cvlo@p.TBKGWX4s.c.S5\endcsname{0}
\expandafter\def\csname cvhi@p.TBKGWX4s.c.S5\endcsname{3.2}
\expandafter\def\csname cv@p.TBKGWX4s.c.S6\endcsname{0.0}
\expandafter\def\csname cvn@p.TBKGWX4s.c.S6\endcsname{0}
\expandafter\def\csname cvd@p.TBKGWX4s.c.S6\endcsname{116}
\expandafter\def\csname cvlo@p.TBKGWX4s.c.S6\endcsname{0}
\expandafter\def\csname cvhi@p.TBKGWX4s.c.S6\endcsname{3.2}
\expandafter\def\csname cv@p.TBKGWX4s.e.S0\endcsname{99.3}
\expandafter\def\csname cvn@p.TBKGWX4s.e.S0\endcsname{148}
\expandafter\def\csname cvd@p.TBKGWX4s.e.S0\endcsname{149}
\expandafter\def\csname cvlo@p.TBKGWX4s.e.S0\endcsname{96.3}
\expandafter\def\csname cvhi@p.TBKGWX4s.e.S0\endcsname{99.9}
\expandafter\def\csname cv@p.TBKGWX4s.e.S1\endcsname{98.7}
\expandafter\def\csname cvn@p.TBKGWX4s.e.S1\endcsname{147}
\expandafter\def\csname cvd@p.TBKGWX4s.e.S1\endcsname{149}
\expandafter\def\csname cvlo@p.TBKGWX4s.e.S1\endcsname{95.2}
\expandafter\def\csname cvhi@p.TBKGWX4s.e.S1\endcsname{99.6}
\expandafter\def\csname cv@p.TBKGWX4s.e.S2\endcsname{23.7}
\expandafter\def\csname cvn@p.TBKGWX4s.e.S2\endcsname{33}
\expandafter\def\csname cvd@p.TBKGWX4s.e.S2\endcsname{139}
\expandafter\def\csname cvlo@p.TBKGWX4s.e.S2\endcsname{17.4}
\expandafter\def\csname cvhi@p.TBKGWX4s.e.S2\endcsname{31.5}
\expandafter\def\csname cv@p.TBKGWX4s.e.S2.share\endcsname{46.9}
\expandafter\def\csname cv@p.TBKGWX4s.e.S3\endcsname{62.0}
\expandafter\def\csname cvn@p.TBKGWX4s.e.S3\endcsname{85}
\expandafter\def\csname cvd@p.TBKGWX4s.e.S3\endcsname{137}
\expandafter\def\csname cvlo@p.TBKGWX4s.e.S3\endcsname{53.7}
\expandafter\def\csname cvhi@p.TBKGWX4s.e.S3\endcsname{69.7}
\expandafter\def\csname cv@p.TBKGWX4s.e.S3.share\endcsname{70.8}
\expandafter\def\csname cv@p.TBKGWX4s.e.S4\endcsname{0.0}
\expandafter\def\csname cvn@p.TBKGWX4s.e.S4\endcsname{0}
\expandafter\def\csname cvd@p.TBKGWX4s.e.S4\endcsname{50}
\expandafter\def\csname cvlo@p.TBKGWX4s.e.S4\endcsname{0}
\expandafter\def\csname cvhi@p.TBKGWX4s.e.S4\endcsname{7.1}
\expandafter\def\csname cv@p.TBKGWX4s.g.S0\endcsname{100.0}
\expandafter\def\csname cvn@p.TBKGWX4s.g.S0\endcsname{60}
\expandafter\def\csname cvd@p.TBKGWX4s.g.S0\endcsname{60}
\expandafter\def\csname cvlo@p.TBKGWX4s.g.S0\endcsname{94.0}
\expandafter\def\csname cvhi@p.TBKGWX4s.g.S0\endcsname{100.0}
\expandafter\def\csname cv@p.TBMLEXP.c.S0\endcsname{21.8}
\expandafter\def\csname cvn@p.TBMLEXP.c.S0\endcsname{24}
\expandafter\def\csname cvd@p.TBMLEXP.c.S0\endcsname{110}
\expandafter\def\csname cvlo@p.TBMLEXP.c.S0\endcsname{15.1}
\expandafter\def\csname cvhi@p.TBMLEXP.c.S0\endcsname{30.4}
\expandafter\def\csname cv@p.TBMLEXP.c.S1\endcsname{13.6}
\expandafter\def\csname cvn@p.TBMLEXP.c.S1\endcsname{15}
\expandafter\def\csname cvd@p.TBMLEXP.c.S1\endcsname{110}
\expandafter\def\csname cvlo@p.TBMLEXP.c.S1\endcsname{8.4}
\expandafter\def\csname cvhi@p.TBMLEXP.c.S1\endcsname{21.3}
\expandafter\def\csname cv@p.TBMLEXP.c.S5\endcsname{5.5}
\expandafter\def\csname cvn@p.TBMLEXP.c.S5\endcsname{6}
\expandafter\def\csname cvd@p.TBMLEXP.c.S5\endcsname{110}
\expandafter\def\csname cvlo@p.TBMLEXP.c.S5\endcsname{2.5}
\expandafter\def\csname cvhi@p.TBMLEXP.c.S5\endcsname{11.4}
\expandafter\def\csname cv@p.TBMLEXP.c.S6\endcsname{0.0}
\expandafter\def\csname cvn@p.TBMLEXP.c.S6\endcsname{0}
\expandafter\def\csname cvd@p.TBMLEXP.c.S6\endcsname{110}
\expandafter\def\csname cvlo@p.TBMLEXP.c.S6\endcsname{0}
\expandafter\def\csname cvhi@p.TBMLEXP.c.S6\endcsname{3.4}
\expandafter\def\csname cv@p.TBMLEXP.e.S0\endcsname{100.0}
\expandafter\def\csname cvn@p.TBMLEXP.e.S0\endcsname{150}
\expandafter\def\csname cvd@p.TBMLEXP.e.S0\endcsname{150}
\expandafter\def\csname cvlo@p.TBMLEXP.e.S0\endcsname{97.5}
\expandafter\def\csname cvhi@p.TBMLEXP.e.S0\endcsname{100}
\expandafter\def\csname cv@p.TBMLEXP.e.S1\endcsname{100.0}
\expandafter\def\csname cvn@p.TBMLEXP.e.S1\endcsname{150}
\expandafter\def\csname cvd@p.TBMLEXP.e.S1\endcsname{150}
\expandafter\def\csname cvlo@p.TBMLEXP.e.S1\endcsname{97.5}
\expandafter\def\csname cvhi@p.TBMLEXP.e.S1\endcsname{100}
\expandafter\def\csname cv@p.TBMLEXP.e.S2\endcsname{92.1}
\expandafter\def\csname cvn@p.TBMLEXP.e.S2\endcsname{128}
\expandafter\def\csname cvd@p.TBMLEXP.e.S2\endcsname{139}
\expandafter\def\csname cvlo@p.TBMLEXP.e.S2\endcsname{86.4}
\expandafter\def\csname cvhi@p.TBMLEXP.e.S2\endcsname{95.5}
\expandafter\def\csname cv@p.TBMLEXP.e.S2.share\endcsname{43.2}
\expandafter\def\csname cv@p.TBMLEXP.e.S3\endcsname{99.3}
\expandafter\def\csname cvn@p.TBMLEXP.e.S3\endcsname{137}
\expandafter\def\csname cvd@p.TBMLEXP.e.S3\endcsname{138}
\expandafter\def\csname cvlo@p.TBMLEXP.e.S3\endcsname{96.0}
\expandafter\def\csname cvhi@p.TBMLEXP.e.S3\endcsname{99.9}
\expandafter\def\csname cv@p.TBMLEXP.e.S3.share\endcsname{69.0}
\expandafter\def\csname cv@p.TBMLEXP.e.S4\endcsname{2.0}
\expandafter\def\csname cvn@p.TBMLEXP.e.S4\endcsname{1}
\expandafter\def\csname cvd@p.TBMLEXP.e.S4\endcsname{50}
\expandafter\def\csname cvlo@p.TBMLEXP.e.S4\endcsname{0.35}
\expandafter\def\csname cvhi@p.TBMLEXP.e.S4\endcsname{10.5}
\expandafter\def\csname cv@p.TBMLEXP.g.S0\endcsname{100.0}
\expandafter\def\csname cvn@p.TBMLEXP.g.S0\endcsname{60}
\expandafter\def\csname cvd@p.TBMLEXP.g.S0\endcsname{60}
\expandafter\def\csname cvlo@p.TBMLEXP.g.S0\endcsname{94.0}
\expandafter\def\csname cvhi@p.TBMLEXP.g.S0\endcsname{100.0}
\expandafter\def\csname cv@p.TBMLKGW4.c.S0\endcsname{8.4}
\expandafter\def\csname cvn@p.TBMLKGW4.c.S0\endcsname{8}
\expandafter\def\csname cvd@p.TBMLKGW4.c.S0\endcsname{95}
\expandafter\def\csname cvlo@p.TBMLKGW4.c.S0\endcsname{4.3}
\expandafter\def\csname cvhi@p.TBMLKGW4.c.S0\endcsname{15.7}
\expandafter\def\csname cv@p.TBMLKGW4.c.S1\endcsname{3.2}
\expandafter\def\csname cvn@p.TBMLKGW4.c.S1\endcsname{3}
\expandafter\def\csname cvd@p.TBMLKGW4.c.S1\endcsname{95}
\expandafter\def\csname cvlo@p.TBMLKGW4.c.S1\endcsname{1.1}
\expandafter\def\csname cvhi@p.TBMLKGW4.c.S1\endcsname{8.9}
\expandafter\def\csname cv@p.TBMLKGW4.c.S5\endcsname{0.0}
\expandafter\def\csname cvn@p.TBMLKGW4.c.S5\endcsname{0}
\expandafter\def\csname cvd@p.TBMLKGW4.c.S5\endcsname{95}
\expandafter\def\csname cvlo@p.TBMLKGW4.c.S5\endcsname{0}
\expandafter\def\csname cvhi@p.TBMLKGW4.c.S5\endcsname{3.9}
\expandafter\def\csname cv@p.TBMLKGW4.c.S6\endcsname{0.0}
\expandafter\def\csname cvn@p.TBMLKGW4.c.S6\endcsname{0}
\expandafter\def\csname cvd@p.TBMLKGW4.c.S6\endcsname{95}
\expandafter\def\csname cvlo@p.TBMLKGW4.c.S6\endcsname{0}
\expandafter\def\csname cvhi@p.TBMLKGW4.c.S6\endcsname{3.9}
\expandafter\def\csname cv@p.TBMLKGW4.e.S0\endcsname{99.3}
\expandafter\def\csname cvn@p.TBMLKGW4.e.S0\endcsname{148}
\expandafter\def\csname cvd@p.TBMLKGW4.e.S0\endcsname{149}
\expandafter\def\csname cvlo@p.TBMLKGW4.e.S0\endcsname{96.3}
\expandafter\def\csname cvhi@p.TBMLKGW4.e.S0\endcsname{99.9}
\expandafter\def\csname cv@p.TBMLKGW4.e.S1\endcsname{98.7}
\expandafter\def\csname cvn@p.TBMLKGW4.e.S1\endcsname{147}
\expandafter\def\csname cvd@p.TBMLKGW4.e.S1\endcsname{149}
\expandafter\def\csname cvlo@p.TBMLKGW4.e.S1\endcsname{95.2}
\expandafter\def\csname cvhi@p.TBMLKGW4.e.S1\endcsname{99.6}
\expandafter\def\csname cv@p.TBMLKGW4.e.S2\endcsname{29.3}
\expandafter\def\csname cvn@p.TBMLKGW4.e.S2\endcsname{41}
\expandafter\def\csname cvd@p.TBMLKGW4.e.S2\endcsname{140}
\expandafter\def\csname cvlo@p.TBMLKGW4.e.S2\endcsname{22.4}
\expandafter\def\csname cvhi@p.TBMLKGW4.e.S2\endcsname{37.3}
\expandafter\def\csname cv@p.TBMLKGW4.e.S2.share\endcsname{44.1}
\expandafter\def\csname cv@p.TBMLKGW4.e.S3\endcsname{80.4}
\expandafter\def\csname cvn@p.TBMLKGW4.e.S3\endcsname{111}
\expandafter\def\csname cvd@p.TBMLKGW4.e.S3\endcsname{138}
\expandafter\def\csname cvlo@p.TBMLKGW4.e.S3\endcsname{73.0}
\expandafter\def\csname cvhi@p.TBMLKGW4.e.S3\endcsname{86.2}
\expandafter\def\csname cv@p.TBMLKGW4.e.S3.share\endcsname{69.9}
\expandafter\def\csname cv@p.TBMLKGW4.e.S4\endcsname{0.0}
\expandafter\def\csname cvn@p.TBMLKGW4.e.S4\endcsname{0}
\expandafter\def\csname cvd@p.TBMLKGW4.e.S4\endcsname{50}
\expandafter\def\csname cvlo@p.TBMLKGW4.e.S4\endcsname{0}
\expandafter\def\csname cvhi@p.TBMLKGW4.e.S4\endcsname{7.1}
\expandafter\def\csname cv@p.TBMLKGW4.g.S0\endcsname{100.0}
\expandafter\def\csname cvn@p.TBMLKGW4.g.S0\endcsname{60}
\expandafter\def\csname cvd@p.TBMLKGW4.g.S0\endcsname{60}
\expandafter\def\csname cvlo@p.TBMLKGW4.g.S0\endcsname{94.0}
\expandafter\def\csname cvhi@p.TBMLKGW4.g.S0\endcsname{100.0}
\expandafter\def\csname cv@p.TBMLUNI4.c.S0\endcsname{2.8}
\expandafter\def\csname cvn@p.TBMLUNI4.c.S0\endcsname{3}
\expandafter\def\csname cvd@p.TBMLUNI4.c.S0\endcsname{109}
\expandafter\def\csname cvlo@p.TBMLUNI4.c.S0\endcsname{0.94}
\expandafter\def\csname cvhi@p.TBMLUNI4.c.S0\endcsname{7.8}
\expandafter\def\csname cv@p.TBMLUNI4.c.S1\endcsname{1.8}
\expandafter\def\csname cvn@p.TBMLUNI4.c.S1\endcsname{2}
\expandafter\def\csname cvd@p.TBMLUNI4.c.S1\endcsname{109}
\expandafter\def\csname cvlo@p.TBMLUNI4.c.S1\endcsname{0.50}
\expandafter\def\csname cvhi@p.TBMLUNI4.c.S1\endcsname{6.4}
\expandafter\def\csname cv@p.TBMLUNI4.c.S5\endcsname{0.0}
\expandafter\def\csname cvn@p.TBMLUNI4.c.S5\endcsname{0}
\expandafter\def\csname cvd@p.TBMLUNI4.c.S5\endcsname{108}
\expandafter\def\csname cvlo@p.TBMLUNI4.c.S5\endcsname{0.00000000000000034}
\expandafter\def\csname cvhi@p.TBMLUNI4.c.S5\endcsname{3.4}
\expandafter\def\csname cv@p.TBMLUNI4.c.S6\endcsname{0.0}
\expandafter\def\csname cvn@p.TBMLUNI4.c.S6\endcsname{0}
\expandafter\def\csname cvd@p.TBMLUNI4.c.S6\endcsname{108}
\expandafter\def\csname cvlo@p.TBMLUNI4.c.S6\endcsname{0.00000000000000034}
\expandafter\def\csname cvhi@p.TBMLUNI4.c.S6\endcsname{3.4}
\expandafter\def\csname cv@p.TBMLUNI4.e.S0\endcsname{98.6}
\expandafter\def\csname cvn@p.TBMLUNI4.e.S0\endcsname{145}
\expandafter\def\csname cvd@p.TBMLUNI4.e.S0\endcsname{147}
\expandafter\def\csname cvlo@p.TBMLUNI4.e.S0\endcsname{95.2}
\expandafter\def\csname cvhi@p.TBMLUNI4.e.S0\endcsname{99.6}
\expandafter\def\csname cv@p.TBMLUNI4.e.S1\endcsname{95.2}
\expandafter\def\csname cvn@p.TBMLUNI4.e.S1\endcsname{140}
\expandafter\def\csname cvd@p.TBMLUNI4.e.S1\endcsname{147}
\expandafter\def\csname cvlo@p.TBMLUNI4.e.S1\endcsname{90.5}
\expandafter\def\csname cvhi@p.TBMLUNI4.e.S1\endcsname{97.7}
\expandafter\def\csname cv@p.TBMLUNI4.e.S2\endcsname{16.5}
\expandafter\def\csname cvn@p.TBMLUNI4.e.S2\endcsname{23}
\expandafter\def\csname cvd@p.TBMLUNI4.e.S2\endcsname{139}
\expandafter\def\csname cvlo@p.TBMLUNI4.e.S2\endcsname{11.3}
\expandafter\def\csname cvhi@p.TBMLUNI4.e.S2\endcsname{23.6}
\expandafter\def\csname cv@p.TBMLUNI4.e.S2.share\endcsname{48.2}
\expandafter\def\csname cv@p.TBMLUNI4.e.S3\endcsname{48.1}
\expandafter\def\csname cvn@p.TBMLUNI4.e.S3\endcsname{65}
\expandafter\def\csname cvd@p.TBMLUNI4.e.S3\endcsname{135}
\expandafter\def\csname cvlo@p.TBMLUNI4.e.S3\endcsname{39.9}
\expandafter\def\csname cvhi@p.TBMLUNI4.e.S3\endcsname{56.5}
\expandafter\def\csname cv@p.TBMLUNI4.e.S3.share\endcsname{70.2}
\expandafter\def\csname cv@p.TBMLUNI4.e.S4\endcsname{0.0}
\expandafter\def\csname cvn@p.TBMLUNI4.e.S4\endcsname{0}
\expandafter\def\csname cvd@p.TBMLUNI4.e.S4\endcsname{50}
\expandafter\def\csname cvlo@p.TBMLUNI4.e.S4\endcsname{0}
\expandafter\def\csname cvhi@p.TBMLUNI4.e.S4\endcsname{7.1}
\expandafter\def\csname cv@p.TBMLUNI4.g.S0\endcsname{91.7}
\expandafter\def\csname cvn@p.TBMLUNI4.g.S0\endcsname{55}
\expandafter\def\csname cvd@p.TBMLUNI4.g.S0\endcsname{60}
\expandafter\def\csname cvlo@p.TBMLUNI4.g.S0\endcsname{81.9}
\expandafter\def\csname cvhi@p.TBMLUNI4.g.S0\endcsname{96.4}
\expandafter\def\csname cv@p.UNI6.c.S0\endcsname{9.2}
\expandafter\def\csname cvn@p.UNI6.c.S0\endcsname{10}
\expandafter\def\csname cvd@p.UNI6.c.S0\endcsname{109}
\expandafter\def\csname cvlo@p.UNI6.c.S0\endcsname{5.1}
\expandafter\def\csname cvhi@p.UNI6.c.S0\endcsname{16.1}
\expandafter\def\csname cv@p.UNI6.c.S1\endcsname{5.5}
\expandafter\def\csname cvn@p.UNI6.c.S1\endcsname{6}
\expandafter\def\csname cvd@p.UNI6.c.S1\endcsname{109}
\expandafter\def\csname cvlo@p.UNI6.c.S1\endcsname{2.5}
\expandafter\def\csname cvhi@p.UNI6.c.S1\endcsname{11.5}
\expandafter\def\csname cv@p.UNI6.c.S5\endcsname{1.9}
\expandafter\def\csname cvn@p.UNI6.c.S5\endcsname{2}
\expandafter\def\csname cvd@p.UNI6.c.S5\endcsname{108}
\expandafter\def\csname cvlo@p.UNI6.c.S5\endcsname{0.51}
\expandafter\def\csname cvhi@p.UNI6.c.S5\endcsname{6.5}
\expandafter\def\csname cv@p.UNI6.c.S6\endcsname{0.0}
\expandafter\def\csname cvn@p.UNI6.c.S6\endcsname{0}
\expandafter\def\csname cvd@p.UNI6.c.S6\endcsname{108}
\expandafter\def\csname cvlo@p.UNI6.c.S6\endcsname{0.00000000000000034}
\expandafter\def\csname cvhi@p.UNI6.c.S6\endcsname{3.4}
\expandafter\def\csname cv@p.UNI6.e.S0\endcsname{98.0}
\expandafter\def\csname cvn@p.UNI6.e.S0\endcsname{144}
\expandafter\def\csname cvd@p.UNI6.e.S0\endcsname{147}
\expandafter\def\csname cvlo@p.UNI6.e.S0\endcsname{94.2}
\expandafter\def\csname cvhi@p.UNI6.e.S0\endcsname{99.3}
\expandafter\def\csname cv@p.UNI6.e.S1\endcsname{89.1}
\expandafter\def\csname cvn@p.UNI6.e.S1\endcsname{131}
\expandafter\def\csname cvd@p.UNI6.e.S1\endcsname{147}
\expandafter\def\csname cvlo@p.UNI6.e.S1\endcsname{83.1}
\expandafter\def\csname cvhi@p.UNI6.e.S1\endcsname{93.2}
\expandafter\def\csname cv@p.UNI6.e.S2\endcsname{8.6}
\expandafter\def\csname cvn@p.UNI6.e.S2\endcsname{12}
\expandafter\def\csname cvd@p.UNI6.e.S2\endcsname{139}
\expandafter\def\csname cvlo@p.UNI6.e.S2\endcsname{5.0}
\expandafter\def\csname cvhi@p.UNI6.e.S2\endcsname{14.5}
\expandafter\def\csname cv@p.UNI6.e.S2.share\endcsname{48.2}
\expandafter\def\csname cv@p.UNI6.e.S3\endcsname{33.3}
\expandafter\def\csname cvn@p.UNI6.e.S3\endcsname{45}
\expandafter\def\csname cvd@p.UNI6.e.S3\endcsname{135}
\expandafter\def\csname cvlo@p.UNI6.e.S3\endcsname{25.9}
\expandafter\def\csname cvhi@p.UNI6.e.S3\endcsname{41.6}
\expandafter\def\csname cv@p.UNI6.e.S3.share\endcsname{70.2}
\expandafter\def\csname cv@p.UNI6.e.S4\endcsname{0.0}
\expandafter\def\csname cvn@p.UNI6.e.S4\endcsname{0}
\expandafter\def\csname cvd@p.UNI6.e.S4\endcsname{50}
\expandafter\def\csname cvlo@p.UNI6.e.S4\endcsname{0}
\expandafter\def\csname cvhi@p.UNI6.e.S4\endcsname{7.1}
\expandafter\def\csname cv@p.UNI6.g.S0\endcsname{95.0}
\expandafter\def\csname cvn@p.UNI6.g.S0\endcsname{57}
\expandafter\def\csname cvd@p.UNI6.g.S0\endcsname{60}
\expandafter\def\csname cvlo@p.UNI6.g.S0\endcsname{86.3}
\expandafter\def\csname cvhi@p.UNI6.g.S0\endcsname{98.3}
\expandafter\def\csname cv@p.UNIdyn.c.S0\endcsname{3.7}
\expandafter\def\csname cvn@p.UNIdyn.c.S0\endcsname{4}
\expandafter\def\csname cvd@p.UNIdyn.c.S0\endcsname{109}
\expandafter\def\csname cvlo@p.UNIdyn.c.S0\endcsname{1.4}
\expandafter\def\csname cvhi@p.UNIdyn.c.S0\endcsname{9.1}
\expandafter\def\csname cv@p.UNIdyn.c.S1\endcsname{2.8}
\expandafter\def\csname cvn@p.UNIdyn.c.S1\endcsname{3}
\expandafter\def\csname cvd@p.UNIdyn.c.S1\endcsname{109}
\expandafter\def\csname cvlo@p.UNIdyn.c.S1\endcsname{0.94}
\expandafter\def\csname cvhi@p.UNIdyn.c.S1\endcsname{7.8}
\expandafter\def\csname cv@p.UNIdyn.c.S5\endcsname{0.0}
\expandafter\def\csname cvn@p.UNIdyn.c.S5\endcsname{0}
\expandafter\def\csname cvd@p.UNIdyn.c.S5\endcsname{108}
\expandafter\def\csname cvlo@p.UNIdyn.c.S5\endcsname{0.00000000000000034}
\expandafter\def\csname cvhi@p.UNIdyn.c.S5\endcsname{3.4}
\expandafter\def\csname cv@p.UNIdyn.c.S6\endcsname{0.0}
\expandafter\def\csname cvn@p.UNIdyn.c.S6\endcsname{0}
\expandafter\def\csname cvd@p.UNIdyn.c.S6\endcsname{108}
\expandafter\def\csname cvlo@p.UNIdyn.c.S6\endcsname{0.00000000000000034}
\expandafter\def\csname cvhi@p.UNIdyn.c.S6\endcsname{3.4}
\expandafter\def\csname cv@p.UNIdyn.e.S0\endcsname{98.6}
\expandafter\def\csname cvn@p.UNIdyn.e.S0\endcsname{145}
\expandafter\def\csname cvd@p.UNIdyn.e.S0\endcsname{147}
\expandafter\def\csname cvlo@p.UNIdyn.e.S0\endcsname{95.2}
\expandafter\def\csname cvhi@p.UNIdyn.e.S0\endcsname{99.6}
\expandafter\def\csname cv@p.UNIdyn.e.S1\endcsname{95.2}
\expandafter\def\csname cvn@p.UNIdyn.e.S1\endcsname{140}
\expandafter\def\csname cvd@p.UNIdyn.e.S1\endcsname{147}
\expandafter\def\csname cvlo@p.UNIdyn.e.S1\endcsname{90.5}
\expandafter\def\csname cvhi@p.UNIdyn.e.S1\endcsname{97.7}
\expandafter\def\csname cv@p.UNIdyn.e.S2\endcsname{16.5}
\expandafter\def\csname cvn@p.UNIdyn.e.S2\endcsname{23}
\expandafter\def\csname cvd@p.UNIdyn.e.S2\endcsname{139}
\expandafter\def\csname cvlo@p.UNIdyn.e.S2\endcsname{11.3}
\expandafter\def\csname cvhi@p.UNIdyn.e.S2\endcsname{23.6}
\expandafter\def\csname cv@p.UNIdyn.e.S2.share\endcsname{48.2}
\expandafter\def\csname cv@p.UNIdyn.e.S3\endcsname{49.6}
\expandafter\def\csname cvn@p.UNIdyn.e.S3\endcsname{67}
\expandafter\def\csname cvd@p.UNIdyn.e.S3\endcsname{135}
\expandafter\def\csname cvlo@p.UNIdyn.e.S3\endcsname{41.3}
\expandafter\def\csname cvhi@p.UNIdyn.e.S3\endcsname{58.0}
\expandafter\def\csname cv@p.UNIdyn.e.S3.share\endcsname{70.2}
\expandafter\def\csname cv@p.UNIdyn.e.S4\endcsname{0.0}
\expandafter\def\csname cvn@p.UNIdyn.e.S4\endcsname{0}
\expandafter\def\csname cvd@p.UNIdyn.e.S4\endcsname{50}
\expandafter\def\csname cvlo@p.UNIdyn.e.S4\endcsname{0}
\expandafter\def\csname cvhi@p.UNIdyn.e.S4\endcsname{7.1}
\expandafter\def\csname cv@p.UNIdyn.g.S0\endcsname{91.7}
\expandafter\def\csname cvn@p.UNIdyn.g.S0\endcsname{55}
\expandafter\def\csname cvd@p.UNIdyn.g.S0\endcsname{60}
\expandafter\def\csname cvlo@p.UNIdyn.g.S0\endcsname{81.9}
\expandafter\def\csname cvhi@p.UNIdyn.g.S0\endcsname{96.4}
\expandafter\def\csname cv@pd.HF3TBHF3.c.S0\endcsname{8.3}
\expandafter\def\csname cvd@pd.HF3TBHF3.c.S0\endcsname{108}
\expandafter\def\csname cvlo@pd.HF3TBHF3.c.S0\endcsname{2.8}
\expandafter\def\csname cvhi@pd.HF3TBHF3.c.S0\endcsname{14.8}
\expandafter\def\csname cv@pd.HF3TBHF3.c.S1\endcsname{7.4}
\expandafter\def\csname cvd@pd.HF3TBHF3.c.S1\endcsname{108}
\expandafter\def\csname cvlo@pd.HF3TBHF3.c.S1\endcsname{2.8}
\expandafter\def\csname cvhi@pd.HF3TBHF3.c.S1\endcsname{13.0}
\expandafter\def\csname cv@pd.HF3TBHF3.c.S5\endcsname{5.6}
\expandafter\def\csname cvd@pd.HF3TBHF3.c.S5\endcsname{108}
\expandafter\def\csname cvlo@pd.HF3TBHF3.c.S5\endcsname{1.9}
\expandafter\def\csname cvhi@pd.HF3TBHF3.c.S5\endcsname{10.2}
\expandafter\def\csname cv@pd.HF3TBHF3.c.S6\endcsname{0}
\expandafter\def\csname cvd@pd.HF3TBHF3.c.S6\endcsname{108}
\expandafter\def\csname cvlo@pd.HF3TBHF3.c.S6\endcsname{0}
\expandafter\def\csname cvhi@pd.HF3TBHF3.c.S6\endcsname{0}
\expandafter\def\csname cv@pd.HF3TBHF3.e.S0\endcsname{0}
\expandafter\def\csname cvd@pd.HF3TBHF3.e.S0\endcsname{149}
\expandafter\def\csname cvlo@pd.HF3TBHF3.e.S0\endcsname{0}
\expandafter\def\csname cvhi@pd.HF3TBHF3.e.S0\endcsname{0}
\expandafter\def\csname cv@pd.HF3TBHF3.e.S1\endcsname{0}
\expandafter\def\csname cvd@pd.HF3TBHF3.e.S1\endcsname{149}
\expandafter\def\csname cvlo@pd.HF3TBHF3.e.S1\endcsname{0}
\expandafter\def\csname cvhi@pd.HF3TBHF3.e.S1\endcsname{0}
\expandafter\def\csname cv@pd.HF3TBHF3.e.S2\endcsname{1.4}
\expandafter\def\csname cvd@pd.HF3TBHF3.e.S2\endcsname{140}
\expandafter\def\csname cvlo@pd.HF3TBHF3.e.S2\endcsname{$-$3.6}
\expandafter\def\csname cvhi@pd.HF3TBHF3.e.S2\endcsname{6.4}
\expandafter\def\csname cv@pd.HF3TBHF3.e.S3\endcsname{0.74}
\expandafter\def\csname cvd@pd.HF3TBHF3.e.S3\endcsname{135}
\expandafter\def\csname cvlo@pd.HF3TBHF3.e.S3\endcsname{$-$1.5}
\expandafter\def\csname cvhi@pd.HF3TBHF3.e.S3\endcsname{3.0}
\expandafter\def\csname cv@pd.HF3TBHF3.e.S4\endcsname{2.0}
\expandafter\def\csname cvd@pd.HF3TBHF3.e.S4\endcsname{50}
\expandafter\def\csname cvlo@pd.HF3TBHF3.e.S4\endcsname{0}
\expandafter\def\csname cvhi@pd.HF3TBHF3.e.S4\endcsname{6.0}
\expandafter\def\csname cv@pd.HF3TBHF3.g.S0\endcsname{0}
\expandafter\def\csname cvd@pd.HF3TBHF3.g.S0\endcsname{60}
\expandafter\def\csname cvlo@pd.HF3TBHF3.g.S0\endcsname{0}
\expandafter\def\csname cvhi@pd.HF3TBHF3.g.S0\endcsname{0}
\expandafter\def\csname cv@pd.KGWX4TBKGWX4s.c.S0\endcsname{22.4}
\expandafter\def\csname cvd@pd.KGWX4TBKGWX4s.c.S0\endcsname{116}
\expandafter\def\csname cvlo@pd.KGWX4TBKGWX4s.c.S0\endcsname{14.7}
\expandafter\def\csname cvhi@pd.KGWX4TBKGWX4s.c.S0\endcsname{30.2}
\expandafter\def\csname cv@pd.KGWX4TBKGWX4s.c.S1\endcsname{15.5}
\expandafter\def\csname cvd@pd.KGWX4TBKGWX4s.c.S1\endcsname{116}
\expandafter\def\csname cvlo@pd.KGWX4TBKGWX4s.c.S1\endcsname{9.5}
\expandafter\def\csname cvhi@pd.KGWX4TBKGWX4s.c.S1\endcsname{22.4}
\expandafter\def\csname cv@pd.KGWX4TBKGWX4s.c.S5\endcsname{15.5}
\expandafter\def\csname cvd@pd.KGWX4TBKGWX4s.c.S5\endcsname{116}
\expandafter\def\csname cvlo@pd.KGWX4TBKGWX4s.c.S5\endcsname{9.5}
\expandafter\def\csname cvhi@pd.KGWX4TBKGWX4s.c.S5\endcsname{22.4}
\expandafter\def\csname cv@pd.KGWX4TBKGWX4s.c.S6\endcsname{0}
\expandafter\def\csname cvd@pd.KGWX4TBKGWX4s.c.S6\endcsname{116}
\expandafter\def\csname cvlo@pd.KGWX4TBKGWX4s.c.S6\endcsname{0}
\expandafter\def\csname cvhi@pd.KGWX4TBKGWX4s.c.S6\endcsname{0}
\expandafter\def\csname cv@pd.KGWX4TBKGWX4s.e.S0\endcsname{0.67}
\expandafter\def\csname cvd@pd.KGWX4TBKGWX4s.e.S0\endcsname{149}
\expandafter\def\csname cvlo@pd.KGWX4TBKGWX4s.e.S0\endcsname{0}
\expandafter\def\csname cvhi@pd.KGWX4TBKGWX4s.e.S0\endcsname{2.0}
\expandafter\def\csname cv@pd.KGWX4TBKGWX4s.e.S1\endcsname{0.67}
\expandafter\def\csname cvd@pd.KGWX4TBKGWX4s.e.S1\endcsname{149}
\expandafter\def\csname cvlo@pd.KGWX4TBKGWX4s.e.S1\endcsname{0}
\expandafter\def\csname cvhi@pd.KGWX4TBKGWX4s.e.S1\endcsname{2.0}
\expandafter\def\csname cv@pd.KGWX4TBKGWX4s.e.S2\endcsname{19.4}
\expandafter\def\csname cvd@pd.KGWX4TBKGWX4s.e.S2\endcsname{139}
\expandafter\def\csname cvlo@pd.KGWX4TBKGWX4s.e.S2\endcsname{12.2}
\expandafter\def\csname cvhi@pd.KGWX4TBKGWX4s.e.S2\endcsname{27.3}
\expandafter\def\csname cv@pd.KGWX4TBKGWX4s.e.S3\endcsname{19.7}
\expandafter\def\csname cvd@pd.KGWX4TBKGWX4s.e.S3\endcsname{137}
\expandafter\def\csname cvlo@pd.KGWX4TBKGWX4s.e.S3\endcsname{13.1}
\expandafter\def\csname cvhi@pd.KGWX4TBKGWX4s.e.S3\endcsname{27.0}
\expandafter\def\csname cv@pd.KGWX4TBKGWX4s.e.S4\endcsname{6.0}
\expandafter\def\csname cvd@pd.KGWX4TBKGWX4s.e.S4\endcsname{50}
\expandafter\def\csname cvlo@pd.KGWX4TBKGWX4s.e.S4\endcsname{0}
\expandafter\def\csname cvhi@pd.KGWX4TBKGWX4s.e.S4\endcsname{14.0}
\expandafter\def\csname cv@pd.KGWX4TBKGWX4s.g.S0\endcsname{0}
\expandafter\def\csname cvd@pd.KGWX4TBKGWX4s.g.S0\endcsname{60}
\expandafter\def\csname cvlo@pd.KGWX4TBKGWX4s.g.S0\endcsname{0}
\expandafter\def\csname cvhi@pd.KGWX4TBKGWX4s.g.S0\endcsname{0}
\expandafter\def\csname cv@pd.KGWX4ndKGWX4.c.S0\endcsname{2.6}
\expandafter\def\csname cvd@pd.KGWX4ndKGWX4.c.S0\endcsname{116}
\expandafter\def\csname cvlo@pd.KGWX4ndKGWX4.c.S0\endcsname{$-$0.86}
\expandafter\def\csname cvhi@pd.KGWX4ndKGWX4.c.S0\endcsname{6.9}
\expandafter\def\csname cv@pd.KGWX4ndKGWX4.c.S1\endcsname{2.6}
\expandafter\def\csname cvd@pd.KGWX4ndKGWX4.c.S1\endcsname{116}
\expandafter\def\csname cvlo@pd.KGWX4ndKGWX4.c.S1\endcsname{$-$0.86}
\expandafter\def\csname cvhi@pd.KGWX4ndKGWX4.c.S1\endcsname{6.9}
\expandafter\def\csname cv@pd.KGWX4ndKGWX4.c.S5\endcsname{0.86}
\expandafter\def\csname cvd@pd.KGWX4ndKGWX4.c.S5\endcsname{116}
\expandafter\def\csname cvlo@pd.KGWX4ndKGWX4.c.S5\endcsname{0}
\expandafter\def\csname cvhi@pd.KGWX4ndKGWX4.c.S5\endcsname{2.6}
\expandafter\def\csname cv@pd.KGWX4ndKGWX4.c.S6\endcsname{0.86}
\expandafter\def\csname cvd@pd.KGWX4ndKGWX4.c.S6\endcsname{116}
\expandafter\def\csname cvlo@pd.KGWX4ndKGWX4.c.S6\endcsname{0}
\expandafter\def\csname cvhi@pd.KGWX4ndKGWX4.c.S6\endcsname{2.6}
\expandafter\def\csname cv@pd.KGWX4ndKGWX4.e.S0\endcsname{0}
\expandafter\def\csname cvd@pd.KGWX4ndKGWX4.e.S0\endcsname{149}
\expandafter\def\csname cvlo@pd.KGWX4ndKGWX4.e.S0\endcsname{0}
\expandafter\def\csname cvhi@pd.KGWX4ndKGWX4.e.S0\endcsname{0}
\expandafter\def\csname cv@pd.KGWX4ndKGWX4.e.S1\endcsname{0}
\expandafter\def\csname cvd@pd.KGWX4ndKGWX4.e.S1\endcsname{149}
\expandafter\def\csname cvlo@pd.KGWX4ndKGWX4.e.S1\endcsname{0}
\expandafter\def\csname cvhi@pd.KGWX4ndKGWX4.e.S1\endcsname{0}
\expandafter\def\csname cv@pd.KGWX4ndKGWX4.e.S2\endcsname{0.72}
\expandafter\def\csname cvd@pd.KGWX4ndKGWX4.e.S2\endcsname{139}
\expandafter\def\csname cvlo@pd.KGWX4ndKGWX4.e.S2\endcsname{$-$1.4}
\expandafter\def\csname cvhi@pd.KGWX4ndKGWX4.e.S2\endcsname{2.9}
\expandafter\def\csname cv@pd.KGWX4ndKGWX4.e.S3\endcsname{$-$1.5}
\expandafter\def\csname cvd@pd.KGWX4ndKGWX4.e.S3\endcsname{137}
\expandafter\def\csname cvlo@pd.KGWX4ndKGWX4.e.S3\endcsname{$-$3.6}
\expandafter\def\csname cvhi@pd.KGWX4ndKGWX4.e.S3\endcsname{0}
\expandafter\def\csname cv@pd.KGWX4ndKGWX4.e.S4\endcsname{2.0}
\expandafter\def\csname cvd@pd.KGWX4ndKGWX4.e.S4\endcsname{50}
\expandafter\def\csname cvlo@pd.KGWX4ndKGWX4.e.S4\endcsname{0}
\expandafter\def\csname cvhi@pd.KGWX4ndKGWX4.e.S4\endcsname{6.0}
\expandafter\def\csname cv@pd.KGWX4ndKGWX4.g.S0\endcsname{0}
\expandafter\def\csname cvd@pd.KGWX4ndKGWX4.g.S0\endcsname{60}
\expandafter\def\csname cvlo@pd.KGWX4ndKGWX4.g.S0\endcsname{0}
\expandafter\def\csname cvhi@pd.KGWX4ndKGWX4.g.S0\endcsname{0}
\expandafter\def\csname cv@pd.MLEXPTBMLEXP.c.S0\endcsname{1.8}
\expandafter\def\csname cvd@pd.MLEXPTBMLEXP.c.S0\endcsname{110}
\expandafter\def\csname cvlo@pd.MLEXPTBMLEXP.c.S0\endcsname{0}
\expandafter\def\csname cvhi@pd.MLEXPTBMLEXP.c.S0\endcsname{4.5}
\expandafter\def\csname cv@pd.MLEXPTBMLEXP.c.S1\endcsname{$-$0.91}
\expandafter\def\csname cvd@pd.MLEXPTBMLEXP.c.S1\endcsname{110}
\expandafter\def\csname cvlo@pd.MLEXPTBMLEXP.c.S1\endcsname{$-$2.7}
\expandafter\def\csname cvhi@pd.MLEXPTBMLEXP.c.S1\endcsname{0}
\expandafter\def\csname cv@pd.MLEXPTBMLEXP.c.S5\endcsname{0}
\expandafter\def\csname cvd@pd.MLEXPTBMLEXP.c.S5\endcsname{110}
\expandafter\def\csname cvlo@pd.MLEXPTBMLEXP.c.S5\endcsname{$-$2.7}
\expandafter\def\csname cvhi@pd.MLEXPTBMLEXP.c.S5\endcsname{2.7}
\expandafter\def\csname cv@pd.MLEXPTBMLEXP.c.S6\endcsname{0.91}
\expandafter\def\csname cvd@pd.MLEXPTBMLEXP.c.S6\endcsname{110}
\expandafter\def\csname cvlo@pd.MLEXPTBMLEXP.c.S6\endcsname{0}
\expandafter\def\csname cvhi@pd.MLEXPTBMLEXP.c.S6\endcsname{2.7}
\expandafter\def\csname cv@pd.MLEXPTBMLEXP.e.S0\endcsname{0}
\expandafter\def\csname cvd@pd.MLEXPTBMLEXP.e.S0\endcsname{150}
\expandafter\def\csname cvlo@pd.MLEXPTBMLEXP.e.S0\endcsname{0}
\expandafter\def\csname cvhi@pd.MLEXPTBMLEXP.e.S0\endcsname{0}
\expandafter\def\csname cv@pd.MLEXPTBMLEXP.e.S1\endcsname{0}
\expandafter\def\csname cvd@pd.MLEXPTBMLEXP.e.S1\endcsname{150}
\expandafter\def\csname cvlo@pd.MLEXPTBMLEXP.e.S1\endcsname{0}
\expandafter\def\csname cvhi@pd.MLEXPTBMLEXP.e.S1\endcsname{0}
\expandafter\def\csname cv@pd.MLEXPTBMLEXP.e.S2\endcsname{0}
\expandafter\def\csname cvd@pd.MLEXPTBMLEXP.e.S2\endcsname{139}
\expandafter\def\csname cvlo@pd.MLEXPTBMLEXP.e.S2\endcsname{0}
\expandafter\def\csname cvhi@pd.MLEXPTBMLEXP.e.S2\endcsname{0}
\expandafter\def\csname cv@pd.MLEXPTBMLEXP.e.S3\endcsname{0}
\expandafter\def\csname cvd@pd.MLEXPTBMLEXP.e.S3\endcsname{138}
\expandafter\def\csname cvlo@pd.MLEXPTBMLEXP.e.S3\endcsname{0}
\expandafter\def\csname cvhi@pd.MLEXPTBMLEXP.e.S3\endcsname{0}
\expandafter\def\csname cv@pd.MLEXPTBMLEXP.e.S4\endcsname{0}
\expandafter\def\csname cvd@pd.MLEXPTBMLEXP.e.S4\endcsname{50}
\expandafter\def\csname cvlo@pd.MLEXPTBMLEXP.e.S4\endcsname{0}
\expandafter\def\csname cvhi@pd.MLEXPTBMLEXP.e.S4\endcsname{0}
\expandafter\def\csname cv@pd.MLEXPTBMLEXP.g.S0\endcsname{0}
\expandafter\def\csname cvd@pd.MLEXPTBMLEXP.g.S0\endcsname{60}
\expandafter\def\csname cvlo@pd.MLEXPTBMLEXP.g.S0\endcsname{0}
\expandafter\def\csname cvhi@pd.MLEXPTBMLEXP.g.S0\endcsname{0}
\expandafter\def\csname cv@pd.MLKGW4TBMLKGW4.c.S0\endcsname{16.8}
\expandafter\def\csname cvd@pd.MLKGW4TBMLKGW4.c.S0\endcsname{95}
\expandafter\def\csname cvlo@pd.MLKGW4TBMLKGW4.c.S0\endcsname{9.5}
\expandafter\def\csname cvhi@pd.MLKGW4TBMLKGW4.c.S0\endcsname{24.2}
\expandafter\def\csname cv@pd.MLKGW4TBMLKGW4.c.S1\endcsname{14.7}
\expandafter\def\csname cvd@pd.MLKGW4TBMLKGW4.c.S1\endcsname{95}
\expandafter\def\csname cvlo@pd.MLKGW4TBMLKGW4.c.S1\endcsname{8.4}
\expandafter\def\csname cvhi@pd.MLKGW4TBMLKGW4.c.S1\endcsname{22.1}
\expandafter\def\csname cv@pd.MLKGW4TBMLKGW4.c.S5\endcsname{4.2}
\expandafter\def\csname cvd@pd.MLKGW4TBMLKGW4.c.S5\endcsname{95}
\expandafter\def\csname cvlo@pd.MLKGW4TBMLKGW4.c.S5\endcsname{1.1}
\expandafter\def\csname cvhi@pd.MLKGW4TBMLKGW4.c.S5\endcsname{8.4}
\expandafter\def\csname cv@pd.MLKGW4TBMLKGW4.c.S6\endcsname{0}
\expandafter\def\csname cvd@pd.MLKGW4TBMLKGW4.c.S6\endcsname{95}
\expandafter\def\csname cvlo@pd.MLKGW4TBMLKGW4.c.S6\endcsname{0}
\expandafter\def\csname cvhi@pd.MLKGW4TBMLKGW4.c.S6\endcsname{0}
\expandafter\def\csname cv@pd.MLKGW4TBMLKGW4.e.S0\endcsname{0.67}
\expandafter\def\csname cvd@pd.MLKGW4TBMLKGW4.e.S0\endcsname{149}
\expandafter\def\csname cvlo@pd.MLKGW4TBMLKGW4.e.S0\endcsname{0}
\expandafter\def\csname cvhi@pd.MLKGW4TBMLKGW4.e.S0\endcsname{2.0}
\expandafter\def\csname cv@pd.MLKGW4TBMLKGW4.e.S1\endcsname{1.3}
\expandafter\def\csname cvd@pd.MLKGW4TBMLKGW4.e.S1\endcsname{149}
\expandafter\def\csname cvlo@pd.MLKGW4TBMLKGW4.e.S1\endcsname{0}
\expandafter\def\csname cvhi@pd.MLKGW4TBMLKGW4.e.S1\endcsname{3.4}
\expandafter\def\csname cv@pd.MLKGW4TBMLKGW4.e.S2\endcsname{3.6}
\expandafter\def\csname cvd@pd.MLKGW4TBMLKGW4.e.S2\endcsname{140}
\expandafter\def\csname cvlo@pd.MLKGW4TBMLKGW4.e.S2\endcsname{$-$1.4}
\expandafter\def\csname cvhi@pd.MLKGW4TBMLKGW4.e.S2\endcsname{9.3}
\expandafter\def\csname cv@pd.MLKGW4TBMLKGW4.e.S3\endcsname{1.4}
\expandafter\def\csname cvd@pd.MLKGW4TBMLKGW4.e.S3\endcsname{138}
\expandafter\def\csname cvlo@pd.MLKGW4TBMLKGW4.e.S3\endcsname{$-$2.2}
\expandafter\def\csname cvhi@pd.MLKGW4TBMLKGW4.e.S3\endcsname{5.8}
\expandafter\def\csname cv@pd.MLKGW4TBMLKGW4.e.S4\endcsname{0}
\expandafter\def\csname cvd@pd.MLKGW4TBMLKGW4.e.S4\endcsname{50}
\expandafter\def\csname cvlo@pd.MLKGW4TBMLKGW4.e.S4\endcsname{0}
\expandafter\def\csname cvhi@pd.MLKGW4TBMLKGW4.e.S4\endcsname{0}
\expandafter\def\csname cv@pd.MLKGW4TBMLKGW4.g.S0\endcsname{0}
\expandafter\def\csname cvd@pd.MLKGW4TBMLKGW4.g.S0\endcsname{60}
\expandafter\def\csname cvlo@pd.MLKGW4TBMLKGW4.g.S0\endcsname{0}
\expandafter\def\csname cvhi@pd.MLKGW4TBMLKGW4.g.S0\endcsname{0}
\expandafter\def\csname cv@pd.MLSYNSYNF.c.S0\endcsname{8.1}
\expandafter\def\csname cvd@pd.MLSYNSYNF.c.S0\endcsname{124}
\expandafter\def\csname cvlo@pd.MLSYNSYNF.c.S0\endcsname{0.81}
\expandafter\def\csname cvhi@pd.MLSYNSYNF.c.S0\endcsname{15.3}
\expandafter\def\csname cv@pd.MLSYNSYNF.c.S1\endcsname{17.7}
\expandafter\def\csname cvd@pd.MLSYNSYNF.c.S1\endcsname{124}
\expandafter\def\csname cvlo@pd.MLSYNSYNF.c.S1\endcsname{9.7}
\expandafter\def\csname cvhi@pd.MLSYNSYNF.c.S1\endcsname{25.8}
\expandafter\def\csname cv@pd.MLSYNSYNF.c.S5\endcsname{6.5}
\expandafter\def\csname cvd@pd.MLSYNSYNF.c.S5\endcsname{124}
\expandafter\def\csname cvlo@pd.MLSYNSYNF.c.S5\endcsname{1.6}
\expandafter\def\csname cvhi@pd.MLSYNSYNF.c.S5\endcsname{12.1}
\expandafter\def\csname cv@pd.MLSYNSYNF.c.S6\endcsname{0.81}
\expandafter\def\csname cvd@pd.MLSYNSYNF.c.S6\endcsname{124}
\expandafter\def\csname cvlo@pd.MLSYNSYNF.c.S6\endcsname{0}
\expandafter\def\csname cvhi@pd.MLSYNSYNF.c.S6\endcsname{2.4}
\expandafter\def\csname cv@pd.MLSYNSYNF.e.S0\endcsname{0}
\expandafter\def\csname cvd@pd.MLSYNSYNF.e.S0\endcsname{150}
\expandafter\def\csname cvlo@pd.MLSYNSYNF.e.S0\endcsname{0}
\expandafter\def\csname cvhi@pd.MLSYNSYNF.e.S0\endcsname{0}
\expandafter\def\csname cv@pd.MLSYNSYNF.e.S1\endcsname{0}
\expandafter\def\csname cvd@pd.MLSYNSYNF.e.S1\endcsname{150}
\expandafter\def\csname cvlo@pd.MLSYNSYNF.e.S1\endcsname{0}
\expandafter\def\csname cvhi@pd.MLSYNSYNF.e.S1\endcsname{0}
\expandafter\def\csname cv@pd.MLSYNSYNF.e.S2\endcsname{$-$12.1}
\expandafter\def\csname cvd@pd.MLSYNSYNF.e.S2\endcsname{141}
\expandafter\def\csname cvlo@pd.MLSYNSYNF.e.S2\endcsname{$-$17.7}
\expandafter\def\csname cvhi@pd.MLSYNSYNF.e.S2\endcsname{$-$7.1}
\expandafter\def\csname cv@pd.MLSYNSYNF.e.S3\endcsname{0}
\expandafter\def\csname cvd@pd.MLSYNSYNF.e.S3\endcsname{139}
\expandafter\def\csname cvlo@pd.MLSYNSYNF.e.S3\endcsname{$-$2.2}
\expandafter\def\csname cvhi@pd.MLSYNSYNF.e.S3\endcsname{2.2}
\expandafter\def\csname cv@pd.MLSYNSYNF.e.S4\endcsname{0}
\expandafter\def\csname cvd@pd.MLSYNSYNF.e.S4\endcsname{50}
\expandafter\def\csname cvlo@pd.MLSYNSYNF.e.S4\endcsname{0}
\expandafter\def\csname cvhi@pd.MLSYNSYNF.e.S4\endcsname{0}
\expandafter\def\csname cv@pd.MLSYNSYNF.g.S0\endcsname{0}
\expandafter\def\csname cvd@pd.MLSYNSYNF.g.S0\endcsname{60}
\expandafter\def\csname cvlo@pd.MLSYNSYNF.g.S0\endcsname{0}
\expandafter\def\csname cvhi@pd.MLSYNSYNF.g.S0\endcsname{0}
\expandafter\def\csname cv@pd.MLUNI4TBMLUNI4.c.S0\endcsname{29.4}
\expandafter\def\csname cvd@pd.MLUNI4TBMLUNI4.c.S0\endcsname{109}
\expandafter\def\csname cvlo@pd.MLUNI4TBMLUNI4.c.S0\endcsname{21.1}
\expandafter\def\csname cvhi@pd.MLUNI4TBMLUNI4.c.S0\endcsname{38.5}
\expandafter\def\csname cv@pd.MLUNI4TBMLUNI4.c.S1\endcsname{22.0}
\expandafter\def\csname cvd@pd.MLUNI4TBMLUNI4.c.S1\endcsname{109}
\expandafter\def\csname cvlo@pd.MLUNI4TBMLUNI4.c.S1\endcsname{14.7}
\expandafter\def\csname cvhi@pd.MLUNI4TBMLUNI4.c.S1\endcsname{30.3}
\expandafter\def\csname cv@pd.MLUNI4TBMLUNI4.c.S5\endcsname{7.4}
\expandafter\def\csname cvd@pd.MLUNI4TBMLUNI4.c.S5\endcsname{108}
\expandafter\def\csname cvlo@pd.MLUNI4TBMLUNI4.c.S5\endcsname{2.8}
\expandafter\def\csname cvhi@pd.MLUNI4TBMLUNI4.c.S5\endcsname{13.0}
\expandafter\def\csname cv@pd.MLUNI4TBMLUNI4.c.S6\endcsname{0}
\expandafter\def\csname cvd@pd.MLUNI4TBMLUNI4.c.S6\endcsname{108}
\expandafter\def\csname cvlo@pd.MLUNI4TBMLUNI4.c.S6\endcsname{0}
\expandafter\def\csname cvhi@pd.MLUNI4TBMLUNI4.c.S6\endcsname{0}
\expandafter\def\csname cv@pd.MLUNI4TBMLUNI4.e.S0\endcsname{1.4}
\expandafter\def\csname cvd@pd.MLUNI4TBMLUNI4.e.S0\endcsname{147}
\expandafter\def\csname cvlo@pd.MLUNI4TBMLUNI4.e.S0\endcsname{0}
\expandafter\def\csname cvhi@pd.MLUNI4TBMLUNI4.e.S0\endcsname{3.4}
\expandafter\def\csname cv@pd.MLUNI4TBMLUNI4.e.S1\endcsname{4.1}
\expandafter\def\csname cvd@pd.MLUNI4TBMLUNI4.e.S1\endcsname{147}
\expandafter\def\csname cvlo@pd.MLUNI4TBMLUNI4.e.S1\endcsname{1.4}
\expandafter\def\csname cvhi@pd.MLUNI4TBMLUNI4.e.S1\endcsname{7.5}
\expandafter\def\csname cv@pd.MLUNI4TBMLUNI4.e.S2\endcsname{15.8}
\expandafter\def\csname cvd@pd.MLUNI4TBMLUNI4.e.S2\endcsname{139}
\expandafter\def\csname cvlo@pd.MLUNI4TBMLUNI4.e.S2\endcsname{9.4}
\expandafter\def\csname cvhi@pd.MLUNI4TBMLUNI4.e.S2\endcsname{23.0}
\expandafter\def\csname cv@pd.MLUNI4TBMLUNI4.e.S3\endcsname{14.1}
\expandafter\def\csname cvd@pd.MLUNI4TBMLUNI4.e.S3\endcsname{135}
\expandafter\def\csname cvlo@pd.MLUNI4TBMLUNI4.e.S3\endcsname{8.1}
\expandafter\def\csname cvhi@pd.MLUNI4TBMLUNI4.e.S3\endcsname{20.7}
\expandafter\def\csname cv@pd.MLUNI4TBMLUNI4.e.S4\endcsname{0}
\expandafter\def\csname cvd@pd.MLUNI4TBMLUNI4.e.S4\endcsname{50}
\expandafter\def\csname cvlo@pd.MLUNI4TBMLUNI4.e.S4\endcsname{0}
\expandafter\def\csname cvhi@pd.MLUNI4TBMLUNI4.e.S4\endcsname{0}
\expandafter\def\csname cv@pd.MLUNI4TBMLUNI4.g.S0\endcsname{8.3}
\expandafter\def\csname cvd@pd.MLUNI4TBMLUNI4.g.S0\endcsname{60}
\expandafter\def\csname cvlo@pd.MLUNI4TBMLUNI4.g.S0\endcsname{1.7}
\expandafter\def\csname cvhi@pd.MLUNI4TBMLUNI4.g.S0\endcsname{16.7}
\expandafter\def\csname cv@pd.UNI6UNIdyn.c.S0\endcsname{5.5}
\expandafter\def\csname cvd@pd.UNI6UNIdyn.c.S0\endcsname{109}
\expandafter\def\csname cvlo@pd.UNI6UNIdyn.c.S0\endcsname{0.92}
\expandafter\def\csname cvhi@pd.UNI6UNIdyn.c.S0\endcsname{11.0}
\expandafter\def\csname cv@pd.UNI6UNIdyn.c.S1\endcsname{2.8}
\expandafter\def\csname cvd@pd.UNI6UNIdyn.c.S1\endcsname{109}
\expandafter\def\csname cvlo@pd.UNI6UNIdyn.c.S1\endcsname{$-$1.8}
\expandafter\def\csname cvhi@pd.UNI6UNIdyn.c.S1\endcsname{7.3}
\expandafter\def\csname cv@pd.UNI6UNIdyn.c.S5\endcsname{1.9}
\expandafter\def\csname cvd@pd.UNI6UNIdyn.c.S5\endcsname{108}
\expandafter\def\csname cvlo@pd.UNI6UNIdyn.c.S5\endcsname{0}
\expandafter\def\csname cvhi@pd.UNI6UNIdyn.c.S5\endcsname{4.6}
\expandafter\def\csname cv@pd.UNI6UNIdyn.c.S6\endcsname{0}
\expandafter\def\csname cvd@pd.UNI6UNIdyn.c.S6\endcsname{108}
\expandafter\def\csname cvlo@pd.UNI6UNIdyn.c.S6\endcsname{0}
\expandafter\def\csname cvhi@pd.UNI6UNIdyn.c.S6\endcsname{0}
\expandafter\def\csname cv@pd.UNI6UNIdyn.e.S0\endcsname{$-$0.68}
\expandafter\def\csname cvd@pd.UNI6UNIdyn.e.S0\endcsname{147}
\expandafter\def\csname cvlo@pd.UNI6UNIdyn.e.S0\endcsname{$-$2.7}
\expandafter\def\csname cvhi@pd.UNI6UNIdyn.e.S0\endcsname{1.4}
\expandafter\def\csname cv@pd.UNI6UNIdyn.e.S1\endcsname{$-$6.1}
\expandafter\def\csname cvd@pd.UNI6UNIdyn.e.S1\endcsname{147}
\expandafter\def\csname cvlo@pd.UNI6UNIdyn.e.S1\endcsname{$-$10.9}
\expandafter\def\csname cvhi@pd.UNI6UNIdyn.e.S1\endcsname{$-$2.0}
\expandafter\def\csname cv@pd.UNI6UNIdyn.e.S2\endcsname{$-$7.9}
\expandafter\def\csname cvd@pd.UNI6UNIdyn.e.S2\endcsname{139}
\expandafter\def\csname cvlo@pd.UNI6UNIdyn.e.S2\endcsname{$-$12.9}
\expandafter\def\csname cvhi@pd.UNI6UNIdyn.e.S2\endcsname{$-$3.6}
\expandafter\def\csname cv@pd.UNI6UNIdyn.e.S3\endcsname{$-$16.3}
\expandafter\def\csname cvd@pd.UNI6UNIdyn.e.S3\endcsname{135}
\expandafter\def\csname cvlo@pd.UNI6UNIdyn.e.S3\endcsname{$-$23.0}
\expandafter\def\csname cvhi@pd.UNI6UNIdyn.e.S3\endcsname{$-$9.6}
\expandafter\def\csname cv@pd.UNI6UNIdyn.e.S4\endcsname{0}
\expandafter\def\csname cvd@pd.UNI6UNIdyn.e.S4\endcsname{50}
\expandafter\def\csname cvlo@pd.UNI6UNIdyn.e.S4\endcsname{0}
\expandafter\def\csname cvhi@pd.UNI6UNIdyn.e.S4\endcsname{0}
\expandafter\def\csname cv@pd.UNI6UNIdyn.g.S0\endcsname{3.3}
\expandafter\def\csname cvd@pd.UNI6UNIdyn.g.S0\endcsname{60}
\expandafter\def\csname cvlo@pd.UNI6UNIdyn.g.S0\endcsname{0}
\expandafter\def\csname cvhi@pd.UNI6UNIdyn.g.S0\endcsname{8.3}
\expandafter\def\csname cv@pm.HF3.c.S0.a2\endcsname{15.7}
\expandafter\def\csname cvn@pm.HF3.c.S0.a2\endcsname{17}
\expandafter\def\csname cvd@pm.HF3.c.S0.a2\endcsname{108}
\expandafter\def\csname cvlo@pm.HF3.c.S0.a2\endcsname{9.4}
\expandafter\def\csname cvhi@pm.HF3.c.S0.a2\endcsname{24.0}
\expandafter\def\csname cv@pm.HF3.c.S0.a2.fpr\endcsname{1.0}
\expandafter\def\csname cvd@pm.HF3.c.S0.a2.fpr\endcsname{2{,}684}
\expandafter\def\csname cv@pm.HF3.c.S0.a3\endcsname{7.4}
\expandafter\def\csname cvn@pm.HF3.c.S0.a3\endcsname{8}
\expandafter\def\csname cvd@pm.HF3.c.S0.a3\endcsname{108}
\expandafter\def\csname cvlo@pm.HF3.c.S0.a3\endcsname{3.3}
\expandafter\def\csname cvhi@pm.HF3.c.S0.a3\endcsname{14.1}
\expandafter\def\csname cv@pm.HF3.c.S0.a3.fpr\endcsname{0.22}
\expandafter\def\csname cvd@pm.HF3.c.S0.a3.fpr\endcsname{2{,}684}
\expandafter\def\csname cv@pm.HF3.c.S1.a2\endcsname{11.1}
\expandafter\def\csname cvn@pm.HF3.c.S1.a2\endcsname{12}
\expandafter\def\csname cvd@pm.HF3.c.S1.a2\endcsname{108}
\expandafter\def\csname cvlo@pm.HF3.c.S1.a2\endcsname{5.9}
\expandafter\def\csname cvhi@pm.HF3.c.S1.a2\endcsname{18.6}
\expandafter\def\csname cv@pm.HF3.c.S1.a2.fpr\endcsname{1.0}
\expandafter\def\csname cvd@pm.HF3.c.S1.a2.fpr\endcsname{2{,}684}
\expandafter\def\csname cv@pm.HF3.c.S1.a3\endcsname{5.6}
\expandafter\def\csname cvn@pm.HF3.c.S1.a3\endcsname{6}
\expandafter\def\csname cvd@pm.HF3.c.S1.a3\endcsname{108}
\expandafter\def\csname cvlo@pm.HF3.c.S1.a3\endcsname{2.1}
\expandafter\def\csname cvhi@pm.HF3.c.S1.a3\endcsname{11.7}
\expandafter\def\csname cv@pm.HF3.c.S1.a3.fpr\endcsname{0.22}
\expandafter\def\csname cvd@pm.HF3.c.S1.a3.fpr\endcsname{2{,}684}
\expandafter\def\csname cv@pm.HF3.c.S5.a2\endcsname{7.4}
\expandafter\def\csname cvn@pm.HF3.c.S5.a2\endcsname{8}
\expandafter\def\csname cvd@pm.HF3.c.S5.a2\endcsname{108}
\expandafter\def\csname cvlo@pm.HF3.c.S5.a2\endcsname{3.3}
\expandafter\def\csname cvhi@pm.HF3.c.S5.a2\endcsname{14.1}
\expandafter\def\csname cv@pm.HF3.c.S5.a2.fpr\endcsname{1.1}
\expandafter\def\csname cvd@pm.HF3.c.S5.a2.fpr\endcsname{2{,}643}
\expandafter\def\csname cv@pm.HF3.c.S5.a3\endcsname{1.9}
\expandafter\def\csname cvn@pm.HF3.c.S5.a3\endcsname{2}
\expandafter\def\csname cvd@pm.HF3.c.S5.a3\endcsname{108}
\expandafter\def\csname cvlo@pm.HF3.c.S5.a3\endcsname{0.23}
\expandafter\def\csname cvhi@pm.HF3.c.S5.a3\endcsname{6.5}
\expandafter\def\csname cv@pm.HF3.c.S5.a3.fpr\endcsname{0.076}
\expandafter\def\csname cvd@pm.HF3.c.S5.a3.fpr\endcsname{2{,}643}
\expandafter\def\csname cv@pm.HF3.c.S6.a2\endcsname{0.93}
\expandafter\def\csname cvn@pm.HF3.c.S6.a2\endcsname{1}
\expandafter\def\csname cvd@pm.HF3.c.S6.a2\endcsname{108}
\expandafter\def\csname cvlo@pm.HF3.c.S6.a2\endcsname{0.023}
\expandafter\def\csname cvhi@pm.HF3.c.S6.a2\endcsname{5.1}
\expandafter\def\csname cv@pm.HF3.c.S6.a2.fpr\endcsname{1.3}
\expandafter\def\csname cvd@pm.HF3.c.S6.a2.fpr\endcsname{2{,}703}
\expandafter\def\csname cv@pm.HF3.c.S6.a3\endcsname{0.0}
\expandafter\def\csname cvn@pm.HF3.c.S6.a3\endcsname{0}
\expandafter\def\csname cvd@pm.HF3.c.S6.a3\endcsname{108}
\expandafter\def\csname cvlo@pm.HF3.c.S6.a3\endcsname{0}
\expandafter\def\csname cvhi@pm.HF3.c.S6.a3\endcsname{3.4}
\expandafter\def\csname cv@pm.HF3.c.S6.a3.fpr\endcsname{0.074}
\expandafter\def\csname cvd@pm.HF3.c.S6.a3.fpr\endcsname{2{,}703}
\expandafter\def\csname cv@pm.HF3.e.S0.a2\endcsname{100.0}
\expandafter\def\csname cvn@pm.HF3.e.S0.a2\endcsname{149}
\expandafter\def\csname cvd@pm.HF3.e.S0.a2\endcsname{149}
\expandafter\def\csname cvlo@pm.HF3.e.S0.a2\endcsname{97.6}
\expandafter\def\csname cvhi@pm.HF3.e.S0.a2\endcsname{100}
\expandafter\def\csname cv@pm.HF3.e.S0.a2.fpr\endcsname{1.2}
\expandafter\def\csname cvd@pm.HF3.e.S0.a2.fpr\endcsname{12{,}997}
\expandafter\def\csname cv@pm.HF3.e.S0.a3\endcsname{100.0}
\expandafter\def\csname cvn@pm.HF3.e.S0.a3\endcsname{149}
\expandafter\def\csname cvd@pm.HF3.e.S0.a3\endcsname{149}
\expandafter\def\csname cvlo@pm.HF3.e.S0.a3\endcsname{97.6}
\expandafter\def\csname cvhi@pm.HF3.e.S0.a3\endcsname{100}
\expandafter\def\csname cv@pm.HF3.e.S0.a3.fpr\endcsname{0.13}
\expandafter\def\csname cvd@pm.HF3.e.S0.a3.fpr\endcsname{12{,}997}
\expandafter\def\csname cv@pm.HF3.e.S1.a2\endcsname{100.0}
\expandafter\def\csname cvn@pm.HF3.e.S1.a2\endcsname{149}
\expandafter\def\csname cvd@pm.HF3.e.S1.a2\endcsname{149}
\expandafter\def\csname cvlo@pm.HF3.e.S1.a2\endcsname{97.6}
\expandafter\def\csname cvhi@pm.HF3.e.S1.a2\endcsname{100}
\expandafter\def\csname cv@pm.HF3.e.S1.a2.fpr\endcsname{1.2}
\expandafter\def\csname cvd@pm.HF3.e.S1.a2.fpr\endcsname{12{,}997}
\expandafter\def\csname cv@pm.HF3.e.S1.a3\endcsname{98.0}
\expandafter\def\csname cvn@pm.HF3.e.S1.a3\endcsname{146}
\expandafter\def\csname cvd@pm.HF3.e.S1.a3\endcsname{149}
\expandafter\def\csname cvlo@pm.HF3.e.S1.a3\endcsname{94.2}
\expandafter\def\csname cvhi@pm.HF3.e.S1.a3\endcsname{99.6}
\expandafter\def\csname cv@pm.HF3.e.S1.a3.fpr\endcsname{0.13}
\expandafter\def\csname cvd@pm.HF3.e.S1.a3.fpr\endcsname{12{,}997}
\expandafter\def\csname cv@pm.HF3.e.S2.a2\endcsname{65.7}
\expandafter\def\csname cvn@pm.HF3.e.S2.a2\endcsname{92}
\expandafter\def\csname cvd@pm.HF3.e.S2.a2\endcsname{140}
\expandafter\def\csname cvlo@pm.HF3.e.S2.a2\endcsname{57.2}
\expandafter\def\csname cvhi@pm.HF3.e.S2.a2\endcsname{73.5}
\expandafter\def\csname cv@pm.HF3.e.S2.a2.fpr\endcsname{1.2}
\expandafter\def\csname cvd@pm.HF3.e.S2.a2.fpr\endcsname{12{,}997}
\expandafter\def\csname cv@pm.HF3.e.S2.a3\endcsname{41.4}
\expandafter\def\csname cvn@pm.HF3.e.S2.a3\endcsname{58}
\expandafter\def\csname cvd@pm.HF3.e.S2.a3\endcsname{140}
\expandafter\def\csname cvlo@pm.HF3.e.S2.a3\endcsname{33.2}
\expandafter\def\csname cvhi@pm.HF3.e.S2.a3\endcsname{50.1}
\expandafter\def\csname cv@pm.HF3.e.S2.a3.fpr\endcsname{0.13}
\expandafter\def\csname cvd@pm.HF3.e.S2.a3.fpr\endcsname{12{,}997}
\expandafter\def\csname cv@pm.HF3.e.S3.a2\endcsname{91.9}
\expandafter\def\csname cvn@pm.HF3.e.S3.a2\endcsname{124}
\expandafter\def\csname cvd@pm.HF3.e.S3.a2\endcsname{135}
\expandafter\def\csname cvlo@pm.HF3.e.S3.a2\endcsname{85.9}
\expandafter\def\csname cvhi@pm.HF3.e.S3.a2\endcsname{95.9}
\expandafter\def\csname cv@pm.HF3.e.S3.a2.fpr\endcsname{1.2}
\expandafter\def\csname cvd@pm.HF3.e.S3.a2.fpr\endcsname{12{,}997}
\expandafter\def\csname cv@pm.HF3.e.S3.a3\endcsname{82.2}
\expandafter\def\csname cvn@pm.HF3.e.S3.a3\endcsname{111}
\expandafter\def\csname cvd@pm.HF3.e.S3.a3\endcsname{135}
\expandafter\def\csname cvlo@pm.HF3.e.S3.a3\endcsname{74.7}
\expandafter\def\csname cvhi@pm.HF3.e.S3.a3\endcsname{88.3}
\expandafter\def\csname cv@pm.HF3.e.S3.a3.fpr\endcsname{0.13}
\expandafter\def\csname cvd@pm.HF3.e.S3.a3.fpr\endcsname{12{,}997}
\expandafter\def\csname cv@pm.HF3.e.S4.a2\endcsname{4.0}
\expandafter\def\csname cvn@pm.HF3.e.S4.a2\endcsname{2}
\expandafter\def\csname cvd@pm.HF3.e.S4.a2\endcsname{50}
\expandafter\def\csname cvlo@pm.HF3.e.S4.a2\endcsname{0.49}
\expandafter\def\csname cvhi@pm.HF3.e.S4.a2\endcsname{13.7}
\expandafter\def\csname cv@pm.HF3.e.S4.a2.fpr\endcsname{1.2}
\expandafter\def\csname cvd@pm.HF3.e.S4.a2.fpr\endcsname{12{,}997}
\expandafter\def\csname cv@pm.HF3.e.S4.a3\endcsname{0.0}
\expandafter\def\csname cvn@pm.HF3.e.S4.a3\endcsname{0}
\expandafter\def\csname cvd@pm.HF3.e.S4.a3\endcsname{50}
\expandafter\def\csname cvlo@pm.HF3.e.S4.a3\endcsname{0}
\expandafter\def\csname cvhi@pm.HF3.e.S4.a3\endcsname{7.1}
\expandafter\def\csname cv@pm.HF3.e.S4.a3.fpr\endcsname{0.13}
\expandafter\def\csname cvd@pm.HF3.e.S4.a3.fpr\endcsname{12{,}997}
\expandafter\def\csname cv@pm.KGWX4.c.S0.a2\endcsname{22.4}
\expandafter\def\csname cvn@pm.KGWX4.c.S0.a2\endcsname{26}
\expandafter\def\csname cvd@pm.KGWX4.c.S0.a2\endcsname{116}
\expandafter\def\csname cvlo@pm.KGWX4.c.S0.a2\endcsname{15.2}
\expandafter\def\csname cvhi@pm.KGWX4.c.S0.a2\endcsname{31.1}
\expandafter\def\csname cv@pm.KGWX4.c.S0.a2.fpr\endcsname{0.60}
\expandafter\def\csname cvd@pm.KGWX4.c.S0.a2.fpr\endcsname{2{,}684}
\expandafter\def\csname cv@pm.KGWX4.c.S0.a3\endcsname{9.5}
\expandafter\def\csname cvn@pm.KGWX4.c.S0.a3\endcsname{11}
\expandafter\def\csname cvd@pm.KGWX4.c.S0.a3\endcsname{116}
\expandafter\def\csname cvlo@pm.KGWX4.c.S0.a3\endcsname{4.8}
\expandafter\def\csname cvhi@pm.KGWX4.c.S0.a3\endcsname{16.3}
\expandafter\def\csname cv@pm.KGWX4.c.S0.a3.fpr\endcsname{0.19}
\expandafter\def\csname cvd@pm.KGWX4.c.S0.a3.fpr\endcsname{2{,}684}
\expandafter\def\csname cv@pm.KGWX4.c.S1.a2\endcsname{15.5}
\expandafter\def\csname cvn@pm.KGWX4.c.S1.a2\endcsname{18}
\expandafter\def\csname cvd@pm.KGWX4.c.S1.a2\endcsname{116}
\expandafter\def\csname cvlo@pm.KGWX4.c.S1.a2\endcsname{9.5}
\expandafter\def\csname cvhi@pm.KGWX4.c.S1.a2\endcsname{23.4}
\expandafter\def\csname cv@pm.KGWX4.c.S1.a2.fpr\endcsname{0.60}
\expandafter\def\csname cvd@pm.KGWX4.c.S1.a2.fpr\endcsname{2{,}684}
\expandafter\def\csname cv@pm.KGWX4.c.S1.a3\endcsname{6.0}
\expandafter\def\csname cvn@pm.KGWX4.c.S1.a3\endcsname{7}
\expandafter\def\csname cvd@pm.KGWX4.c.S1.a3\endcsname{116}
\expandafter\def\csname cvlo@pm.KGWX4.c.S1.a3\endcsname{2.5}
\expandafter\def\csname cvhi@pm.KGWX4.c.S1.a3\endcsname{12.0}
\expandafter\def\csname cv@pm.KGWX4.c.S1.a3.fpr\endcsname{0.19}
\expandafter\def\csname cvd@pm.KGWX4.c.S1.a3.fpr\endcsname{2{,}684}
\expandafter\def\csname cv@pm.KGWX4.c.S5.a2\endcsname{9.5}
\expandafter\def\csname cvn@pm.KGWX4.c.S5.a2\endcsname{11}
\expandafter\def\csname cvd@pm.KGWX4.c.S5.a2\endcsname{116}
\expandafter\def\csname cvlo@pm.KGWX4.c.S5.a2\endcsname{4.8}
\expandafter\def\csname cvhi@pm.KGWX4.c.S5.a2\endcsname{16.3}
\expandafter\def\csname cv@pm.KGWX4.c.S5.a2.fpr\endcsname{1.4}
\expandafter\def\csname cvd@pm.KGWX4.c.S5.a2.fpr\endcsname{2{,}643}
\expandafter\def\csname cv@pm.KGWX4.c.S5.a3\endcsname{2.6}
\expandafter\def\csname cvn@pm.KGWX4.c.S5.a3\endcsname{3}
\expandafter\def\csname cvd@pm.KGWX4.c.S5.a3\endcsname{116}
\expandafter\def\csname cvlo@pm.KGWX4.c.S5.a3\endcsname{0.54}
\expandafter\def\csname cvhi@pm.KGWX4.c.S5.a3\endcsname{7.4}
\expandafter\def\csname cv@pm.KGWX4.c.S5.a3.fpr\endcsname{0.45}
\expandafter\def\csname cvd@pm.KGWX4.c.S5.a3.fpr\endcsname{2{,}643}
\expandafter\def\csname cv@pm.KGWX4.c.S6.a2\endcsname{0.0}
\expandafter\def\csname cvn@pm.KGWX4.c.S6.a2\endcsname{0}
\expandafter\def\csname cvd@pm.KGWX4.c.S6.a2\endcsname{116}
\expandafter\def\csname cvlo@pm.KGWX4.c.S6.a2\endcsname{0}
\expandafter\def\csname cvhi@pm.KGWX4.c.S6.a2\endcsname{3.1}
\expandafter\def\csname cv@pm.KGWX4.c.S6.a2.fpr\endcsname{1.1}
\expandafter\def\csname cvd@pm.KGWX4.c.S6.a2.fpr\endcsname{2{,}703}
\expandafter\def\csname cv@pm.KGWX4.c.S6.a3\endcsname{0.0}
\expandafter\def\csname cvn@pm.KGWX4.c.S6.a3\endcsname{0}
\expandafter\def\csname cvd@pm.KGWX4.c.S6.a3\endcsname{116}
\expandafter\def\csname cvlo@pm.KGWX4.c.S6.a3\endcsname{0}
\expandafter\def\csname cvhi@pm.KGWX4.c.S6.a3\endcsname{3.1}
\expandafter\def\csname cv@pm.KGWX4.c.S6.a3.fpr\endcsname{0.18}
\expandafter\def\csname cvd@pm.KGWX4.c.S6.a3.fpr\endcsname{2{,}703}
\expandafter\def\csname cv@pm.KGWX4.e.S0.a2\endcsname{100.0}
\expandafter\def\csname cvn@pm.KGWX4.e.S0.a2\endcsname{149}
\expandafter\def\csname cvd@pm.KGWX4.e.S0.a2\endcsname{149}
\expandafter\def\csname cvlo@pm.KGWX4.e.S0.a2\endcsname{97.6}
\expandafter\def\csname cvhi@pm.KGWX4.e.S0.a2\endcsname{100}
\expandafter\def\csname cv@pm.KGWX4.e.S0.a2.fpr\endcsname{1.0}
\expandafter\def\csname cvd@pm.KGWX4.e.S0.a2.fpr\endcsname{12{,}997}
\expandafter\def\csname cv@pm.KGWX4.e.S0.a3\endcsname{100.0}
\expandafter\def\csname cvn@pm.KGWX4.e.S0.a3\endcsname{149}
\expandafter\def\csname cvd@pm.KGWX4.e.S0.a3\endcsname{149}
\expandafter\def\csname cvlo@pm.KGWX4.e.S0.a3\endcsname{97.6}
\expandafter\def\csname cvhi@pm.KGWX4.e.S0.a3\endcsname{100}
\expandafter\def\csname cv@pm.KGWX4.e.S0.a3.fpr\endcsname{0.15}
\expandafter\def\csname cvd@pm.KGWX4.e.S0.a3.fpr\endcsname{12{,}997}
\expandafter\def\csname cv@pm.KGWX4.e.S1.a2\endcsname{100.0}
\expandafter\def\csname cvn@pm.KGWX4.e.S1.a2\endcsname{149}
\expandafter\def\csname cvd@pm.KGWX4.e.S1.a2\endcsname{149}
\expandafter\def\csname cvlo@pm.KGWX4.e.S1.a2\endcsname{97.6}
\expandafter\def\csname cvhi@pm.KGWX4.e.S1.a2\endcsname{100}
\expandafter\def\csname cv@pm.KGWX4.e.S1.a2.fpr\endcsname{1.0}
\expandafter\def\csname cvd@pm.KGWX4.e.S1.a2.fpr\endcsname{12{,}997}
\expandafter\def\csname cv@pm.KGWX4.e.S1.a3\endcsname{100.0}
\expandafter\def\csname cvn@pm.KGWX4.e.S1.a3\endcsname{149}
\expandafter\def\csname cvd@pm.KGWX4.e.S1.a3\endcsname{149}
\expandafter\def\csname cvlo@pm.KGWX4.e.S1.a3\endcsname{97.6}
\expandafter\def\csname cvhi@pm.KGWX4.e.S1.a3\endcsname{100}
\expandafter\def\csname cv@pm.KGWX4.e.S1.a3.fpr\endcsname{0.15}
\expandafter\def\csname cvd@pm.KGWX4.e.S1.a3.fpr\endcsname{12{,}997}
\expandafter\def\csname cv@pm.KGWX4.e.S2.a2\endcsname{76.3}
\expandafter\def\csname cvn@pm.KGWX4.e.S2.a2\endcsname{106}
\expandafter\def\csname cvd@pm.KGWX4.e.S2.a2\endcsname{139}
\expandafter\def\csname cvlo@pm.KGWX4.e.S2.a2\endcsname{68.3}
\expandafter\def\csname cvhi@pm.KGWX4.e.S2.a2\endcsname{83.1}
\expandafter\def\csname cv@pm.KGWX4.e.S2.a2.fpr\endcsname{1.0}
\expandafter\def\csname cvd@pm.KGWX4.e.S2.a2.fpr\endcsname{12{,}997}
\expandafter\def\csname cv@pm.KGWX4.e.S2.a3\endcsname{54.7}
\expandafter\def\csname cvn@pm.KGWX4.e.S2.a3\endcsname{76}
\expandafter\def\csname cvd@pm.KGWX4.e.S2.a3\endcsname{139}
\expandafter\def\csname cvlo@pm.KGWX4.e.S2.a3\endcsname{46.0}
\expandafter\def\csname cvhi@pm.KGWX4.e.S2.a3\endcsname{63.1}
\expandafter\def\csname cv@pm.KGWX4.e.S2.a3.fpr\endcsname{0.15}
\expandafter\def\csname cvd@pm.KGWX4.e.S2.a3.fpr\endcsname{12{,}997}
\expandafter\def\csname cv@pm.KGWX4.e.S3.a2\endcsname{89.8}
\expandafter\def\csname cvn@pm.KGWX4.e.S3.a2\endcsname{123}
\expandafter\def\csname cvd@pm.KGWX4.e.S3.a2\endcsname{137}
\expandafter\def\csname cvlo@pm.KGWX4.e.S3.a2\endcsname{83.4}
\expandafter\def\csname cvhi@pm.KGWX4.e.S3.a2\endcsname{94.3}
\expandafter\def\csname cv@pm.KGWX4.e.S3.a2.fpr\endcsname{1.0}
\expandafter\def\csname cvd@pm.KGWX4.e.S3.a2.fpr\endcsname{12{,}997}
\expandafter\def\csname cv@pm.KGWX4.e.S3.a3\endcsname{85.4}
\expandafter\def\csname cvn@pm.KGWX4.e.S3.a3\endcsname{117}
\expandafter\def\csname cvd@pm.KGWX4.e.S3.a3\endcsname{137}
\expandafter\def\csname cvlo@pm.KGWX4.e.S3.a3\endcsname{78.4}
\expandafter\def\csname cvhi@pm.KGWX4.e.S3.a3\endcsname{90.8}
\expandafter\def\csname cv@pm.KGWX4.e.S3.a3.fpr\endcsname{0.15}
\expandafter\def\csname cvd@pm.KGWX4.e.S3.a3.fpr\endcsname{12{,}997}
\expandafter\def\csname cv@pm.KGWX4.e.S4.a2\endcsname{20.0}
\expandafter\def\csname cvn@pm.KGWX4.e.S4.a2\endcsname{10}
\expandafter\def\csname cvd@pm.KGWX4.e.S4.a2\endcsname{50}
\expandafter\def\csname cvlo@pm.KGWX4.e.S4.a2\endcsname{10.0}
\expandafter\def\csname cvhi@pm.KGWX4.e.S4.a2\endcsname{33.7}
\expandafter\def\csname cv@pm.KGWX4.e.S4.a2.fpr\endcsname{1.0}
\expandafter\def\csname cvd@pm.KGWX4.e.S4.a2.fpr\endcsname{12{,}997}
\expandafter\def\csname cv@pm.KGWX4.e.S4.a3\endcsname{8.0}
\expandafter\def\csname cvn@pm.KGWX4.e.S4.a3\endcsname{4}
\expandafter\def\csname cvd@pm.KGWX4.e.S4.a3\endcsname{50}
\expandafter\def\csname cvlo@pm.KGWX4.e.S4.a3\endcsname{2.2}
\expandafter\def\csname cvhi@pm.KGWX4.e.S4.a3\endcsname{19.2}
\expandafter\def\csname cv@pm.KGWX4.e.S4.a3.fpr\endcsname{0.15}
\expandafter\def\csname cvd@pm.KGWX4.e.S4.a3.fpr\endcsname{12{,}997}
\expandafter\def\csname cv@pm.KGWX4nd.c.S0.a2\endcsname{22.4}
\expandafter\def\csname cvn@pm.KGWX4nd.c.S0.a2\endcsname{26}
\expandafter\def\csname cvd@pm.KGWX4nd.c.S0.a2\endcsname{116}
\expandafter\def\csname cvlo@pm.KGWX4nd.c.S0.a2\endcsname{15.2}
\expandafter\def\csname cvhi@pm.KGWX4nd.c.S0.a2\endcsname{31.1}
\expandafter\def\csname cv@pm.KGWX4nd.c.S0.a2.fpr\endcsname{1.3}
\expandafter\def\csname cvd@pm.KGWX4nd.c.S0.a2.fpr\endcsname{2{,}684}
\expandafter\def\csname cv@pm.KGWX4nd.c.S0.a3\endcsname{4.3}
\expandafter\def\csname cvn@pm.KGWX4nd.c.S0.a3\endcsname{5}
\expandafter\def\csname cvd@pm.KGWX4nd.c.S0.a3\endcsname{116}
\expandafter\def\csname cvlo@pm.KGWX4nd.c.S0.a3\endcsname{1.4}
\expandafter\def\csname cvhi@pm.KGWX4nd.c.S0.a3\endcsname{9.8}
\expandafter\def\csname cv@pm.KGWX4nd.c.S0.a3.fpr\endcsname{0.15}
\expandafter\def\csname cvd@pm.KGWX4nd.c.S0.a3.fpr\endcsname{2{,}684}
\expandafter\def\csname cv@pm.KGWX4nd.c.S1.a2\endcsname{15.5}
\expandafter\def\csname cvn@pm.KGWX4nd.c.S1.a2\endcsname{18}
\expandafter\def\csname cvd@pm.KGWX4nd.c.S1.a2\endcsname{116}
\expandafter\def\csname cvlo@pm.KGWX4nd.c.S1.a2\endcsname{9.5}
\expandafter\def\csname cvhi@pm.KGWX4nd.c.S1.a2\endcsname{23.4}
\expandafter\def\csname cv@pm.KGWX4nd.c.S1.a2.fpr\endcsname{1.3}
\expandafter\def\csname cvd@pm.KGWX4nd.c.S1.a2.fpr\endcsname{2{,}684}
\expandafter\def\csname cv@pm.KGWX4nd.c.S1.a3\endcsname{1.7}
\expandafter\def\csname cvn@pm.KGWX4nd.c.S1.a3\endcsname{2}
\expandafter\def\csname cvd@pm.KGWX4nd.c.S1.a3\endcsname{116}
\expandafter\def\csname cvlo@pm.KGWX4nd.c.S1.a3\endcsname{0.21}
\expandafter\def\csname cvhi@pm.KGWX4nd.c.S1.a3\endcsname{6.1}
\expandafter\def\csname cv@pm.KGWX4nd.c.S1.a3.fpr\endcsname{0.15}
\expandafter\def\csname cvd@pm.KGWX4nd.c.S1.a3.fpr\endcsname{2{,}684}
\expandafter\def\csname cv@pm.KGWX4nd.c.S5.a2\endcsname{6.9}
\expandafter\def\csname cvn@pm.KGWX4nd.c.S5.a2\endcsname{8}
\expandafter\def\csname cvd@pm.KGWX4nd.c.S5.a2\endcsname{116}
\expandafter\def\csname cvlo@pm.KGWX4nd.c.S5.a2\endcsname{3.0}
\expandafter\def\csname cvhi@pm.KGWX4nd.c.S5.a2\endcsname{13.1}
\expandafter\def\csname cv@pm.KGWX4nd.c.S5.a2.fpr\endcsname{1.2}
\expandafter\def\csname cvd@pm.KGWX4nd.c.S5.a2.fpr\endcsname{2{,}643}
\expandafter\def\csname cv@pm.KGWX4nd.c.S5.a3\endcsname{0.86}
\expandafter\def\csname cvn@pm.KGWX4nd.c.S5.a3\endcsname{1}
\expandafter\def\csname cvd@pm.KGWX4nd.c.S5.a3\endcsname{116}
\expandafter\def\csname cvlo@pm.KGWX4nd.c.S5.a3\endcsname{0.022}
\expandafter\def\csname cvhi@pm.KGWX4nd.c.S5.a3\endcsname{4.7}
\expandafter\def\csname cv@pm.KGWX4nd.c.S5.a3.fpr\endcsname{0.23}
\expandafter\def\csname cvd@pm.KGWX4nd.c.S5.a3.fpr\endcsname{2{,}643}
\expandafter\def\csname cv@pm.KGWX4nd.c.S6.a2\endcsname{0.86}
\expandafter\def\csname cvn@pm.KGWX4nd.c.S6.a2\endcsname{1}
\expandafter\def\csname cvd@pm.KGWX4nd.c.S6.a2\endcsname{116}
\expandafter\def\csname cvlo@pm.KGWX4nd.c.S6.a2\endcsname{0.022}
\expandafter\def\csname cvhi@pm.KGWX4nd.c.S6.a2\endcsname{4.7}
\expandafter\def\csname cv@pm.KGWX4nd.c.S6.a2.fpr\endcsname{1.3}
\expandafter\def\csname cvd@pm.KGWX4nd.c.S6.a2.fpr\endcsname{2{,}703}
\expandafter\def\csname cv@pm.KGWX4nd.c.S6.a3\endcsname{0.0}
\expandafter\def\csname cvn@pm.KGWX4nd.c.S6.a3\endcsname{0}
\expandafter\def\csname cvd@pm.KGWX4nd.c.S6.a3\endcsname{116}
\expandafter\def\csname cvlo@pm.KGWX4nd.c.S6.a3\endcsname{0}
\expandafter\def\csname cvhi@pm.KGWX4nd.c.S6.a3\endcsname{3.1}
\expandafter\def\csname cv@pm.KGWX4nd.c.S6.a3.fpr\endcsname{0}
\expandafter\def\csname cvd@pm.KGWX4nd.c.S6.a3.fpr\endcsname{2{,}703}
\expandafter\def\csname cv@pm.KGWX4nd.e.S0.a2\endcsname{100.0}
\expandafter\def\csname cvn@pm.KGWX4nd.e.S0.a2\endcsname{149}
\expandafter\def\csname cvd@pm.KGWX4nd.e.S0.a2\endcsname{149}
\expandafter\def\csname cvlo@pm.KGWX4nd.e.S0.a2\endcsname{97.6}
\expandafter\def\csname cvhi@pm.KGWX4nd.e.S0.a2\endcsname{100}
\expandafter\def\csname cv@pm.KGWX4nd.e.S0.a2.fpr\endcsname{1.0}
\expandafter\def\csname cvd@pm.KGWX4nd.e.S0.a2.fpr\endcsname{12{,}997}
\expandafter\def\csname cv@pm.KGWX4nd.e.S0.a3\endcsname{100.0}
\expandafter\def\csname cvn@pm.KGWX4nd.e.S0.a3\endcsname{149}
\expandafter\def\csname cvd@pm.KGWX4nd.e.S0.a3\endcsname{149}
\expandafter\def\csname cvlo@pm.KGWX4nd.e.S0.a3\endcsname{97.6}
\expandafter\def\csname cvhi@pm.KGWX4nd.e.S0.a3\endcsname{100}
\expandafter\def\csname cv@pm.KGWX4nd.e.S0.a3.fpr\endcsname{0.18}
\expandafter\def\csname cvd@pm.KGWX4nd.e.S0.a3.fpr\endcsname{12{,}997}
\expandafter\def\csname cv@pm.KGWX4nd.e.S1.a2\endcsname{100.0}
\expandafter\def\csname cvn@pm.KGWX4nd.e.S1.a2\endcsname{149}
\expandafter\def\csname cvd@pm.KGWX4nd.e.S1.a2\endcsname{149}
\expandafter\def\csname cvlo@pm.KGWX4nd.e.S1.a2\endcsname{97.6}
\expandafter\def\csname cvhi@pm.KGWX4nd.e.S1.a2\endcsname{100}
\expandafter\def\csname cv@pm.KGWX4nd.e.S1.a2.fpr\endcsname{1.0}
\expandafter\def\csname cvd@pm.KGWX4nd.e.S1.a2.fpr\endcsname{12{,}997}
\expandafter\def\csname cv@pm.KGWX4nd.e.S1.a3\endcsname{100.0}
\expandafter\def\csname cvn@pm.KGWX4nd.e.S1.a3\endcsname{149}
\expandafter\def\csname cvd@pm.KGWX4nd.e.S1.a3\endcsname{149}
\expandafter\def\csname cvlo@pm.KGWX4nd.e.S1.a3\endcsname{97.6}
\expandafter\def\csname cvhi@pm.KGWX4nd.e.S1.a3\endcsname{100}
\expandafter\def\csname cv@pm.KGWX4nd.e.S1.a3.fpr\endcsname{0.18}
\expandafter\def\csname cvd@pm.KGWX4nd.e.S1.a3.fpr\endcsname{12{,}997}
\expandafter\def\csname cv@pm.KGWX4nd.e.S2.a2\endcsname{73.4}
\expandafter\def\csname cvn@pm.KGWX4nd.e.S2.a2\endcsname{102}
\expandafter\def\csname cvd@pm.KGWX4nd.e.S2.a2\endcsname{139}
\expandafter\def\csname cvlo@pm.KGWX4nd.e.S2.a2\endcsname{65.2}
\expandafter\def\csname cvhi@pm.KGWX4nd.e.S2.a2\endcsname{80.5}
\expandafter\def\csname cv@pm.KGWX4nd.e.S2.a2.fpr\endcsname{1.0}
\expandafter\def\csname cvd@pm.KGWX4nd.e.S2.a2.fpr\endcsname{12{,}997}
\expandafter\def\csname cv@pm.KGWX4nd.e.S2.a3\endcsname{53.2}
\expandafter\def\csname cvn@pm.KGWX4nd.e.S2.a3\endcsname{74}
\expandafter\def\csname cvd@pm.KGWX4nd.e.S2.a3\endcsname{139}
\expandafter\def\csname cvlo@pm.KGWX4nd.e.S2.a3\endcsname{44.6}
\expandafter\def\csname cvhi@pm.KGWX4nd.e.S2.a3\endcsname{61.7}
\expandafter\def\csname cv@pm.KGWX4nd.e.S2.a3.fpr\endcsname{0.18}
\expandafter\def\csname cvd@pm.KGWX4nd.e.S2.a3.fpr\endcsname{12{,}997}
\expandafter\def\csname cv@pm.KGWX4nd.e.S3.a2\endcsname{89.8}
\expandafter\def\csname cvn@pm.KGWX4nd.e.S3.a2\endcsname{123}
\expandafter\def\csname cvd@pm.KGWX4nd.e.S3.a2\endcsname{137}
\expandafter\def\csname cvlo@pm.KGWX4nd.e.S3.a2\endcsname{83.4}
\expandafter\def\csname cvhi@pm.KGWX4nd.e.S3.a2\endcsname{94.3}
\expandafter\def\csname cv@pm.KGWX4nd.e.S3.a2.fpr\endcsname{1.0}
\expandafter\def\csname cvd@pm.KGWX4nd.e.S3.a2.fpr\endcsname{12{,}997}
\expandafter\def\csname cv@pm.KGWX4nd.e.S3.a3\endcsname{84.7}
\expandafter\def\csname cvn@pm.KGWX4nd.e.S3.a3\endcsname{116}
\expandafter\def\csname cvd@pm.KGWX4nd.e.S3.a3\endcsname{137}
\expandafter\def\csname cvlo@pm.KGWX4nd.e.S3.a3\endcsname{77.5}
\expandafter\def\csname cvhi@pm.KGWX4nd.e.S3.a3\endcsname{90.3}
\expandafter\def\csname cv@pm.KGWX4nd.e.S3.a3.fpr\endcsname{0.18}
\expandafter\def\csname cvd@pm.KGWX4nd.e.S3.a3.fpr\endcsname{12{,}997}
\expandafter\def\csname cv@pm.KGWX4nd.e.S4.a2\endcsname{18.0}
\expandafter\def\csname cvn@pm.KGWX4nd.e.S4.a2\endcsname{9}
\expandafter\def\csname cvd@pm.KGWX4nd.e.S4.a2\endcsname{50}
\expandafter\def\csname cvlo@pm.KGWX4nd.e.S4.a2\endcsname{8.6}
\expandafter\def\csname cvhi@pm.KGWX4nd.e.S4.a2\endcsname{31.4}
\expandafter\def\csname cv@pm.KGWX4nd.e.S4.a2.fpr\endcsname{1.0}
\expandafter\def\csname cvd@pm.KGWX4nd.e.S4.a2.fpr\endcsname{12{,}997}
\expandafter\def\csname cv@pm.KGWX4nd.e.S4.a3\endcsname{8.0}
\expandafter\def\csname cvn@pm.KGWX4nd.e.S4.a3\endcsname{4}
\expandafter\def\csname cvd@pm.KGWX4nd.e.S4.a3\endcsname{50}
\expandafter\def\csname cvlo@pm.KGWX4nd.e.S4.a3\endcsname{2.2}
\expandafter\def\csname cvhi@pm.KGWX4nd.e.S4.a3\endcsname{19.2}
\expandafter\def\csname cv@pm.KGWX4nd.e.S4.a3.fpr\endcsname{0.18}
\expandafter\def\csname cvd@pm.KGWX4nd.e.S4.a3.fpr\endcsname{12{,}997}
\expandafter\def\csname cv@pm.MLEXP.c.S0.a2\endcsname{40.9}
\expandafter\def\csname cvn@pm.MLEXP.c.S0.a2\endcsname{45}
\expandafter\def\csname cvd@pm.MLEXP.c.S0.a2\endcsname{110}
\expandafter\def\csname cvlo@pm.MLEXP.c.S0.a2\endcsname{31.6}
\expandafter\def\csname cvhi@pm.MLEXP.c.S0.a2\endcsname{50.7}
\expandafter\def\csname cv@pm.MLEXP.c.S0.a2.fpr\endcsname{1.2}
\expandafter\def\csname cvd@pm.MLEXP.c.S0.a2.fpr\endcsname{2{,}684}
\expandafter\def\csname cv@pm.MLEXP.c.S0.a3\endcsname{30.0}
\expandafter\def\csname cvn@pm.MLEXP.c.S0.a3\endcsname{33}
\expandafter\def\csname cvd@pm.MLEXP.c.S0.a3\endcsname{110}
\expandafter\def\csname cvlo@pm.MLEXP.c.S0.a3\endcsname{21.6}
\expandafter\def\csname cvhi@pm.MLEXP.c.S0.a3\endcsname{39.5}
\expandafter\def\csname cv@pm.MLEXP.c.S0.a3.fpr\endcsname{0.15}
\expandafter\def\csname cvd@pm.MLEXP.c.S0.a3.fpr\endcsname{2{,}684}
\expandafter\def\csname cv@pm.MLEXP.c.S1.a2\endcsname{33.6}
\expandafter\def\csname cvn@pm.MLEXP.c.S1.a2\endcsname{37}
\expandafter\def\csname cvd@pm.MLEXP.c.S1.a2\endcsname{110}
\expandafter\def\csname cvlo@pm.MLEXP.c.S1.a2\endcsname{24.9}
\expandafter\def\csname cvhi@pm.MLEXP.c.S1.a2\endcsname{43.3}
\expandafter\def\csname cv@pm.MLEXP.c.S1.a2.fpr\endcsname{1.2}
\expandafter\def\csname cvd@pm.MLEXP.c.S1.a2.fpr\endcsname{2{,}684}
\expandafter\def\csname cv@pm.MLEXP.c.S1.a3\endcsname{22.7}
\expandafter\def\csname cvn@pm.MLEXP.c.S1.a3\endcsname{25}
\expandafter\def\csname cvd@pm.MLEXP.c.S1.a3\endcsname{110}
\expandafter\def\csname cvlo@pm.MLEXP.c.S1.a3\endcsname{15.3}
\expandafter\def\csname cvhi@pm.MLEXP.c.S1.a3\endcsname{31.7}
\expandafter\def\csname cv@pm.MLEXP.c.S1.a3.fpr\endcsname{0.15}
\expandafter\def\csname cvd@pm.MLEXP.c.S1.a3.fpr\endcsname{2{,}684}
\expandafter\def\csname cv@pm.MLEXP.c.S5.a2\endcsname{20.0}
\expandafter\def\csname cvn@pm.MLEXP.c.S5.a2\endcsname{22}
\expandafter\def\csname cvd@pm.MLEXP.c.S5.a2\endcsname{110}
\expandafter\def\csname cvlo@pm.MLEXP.c.S5.a2\endcsname{13.0}
\expandafter\def\csname cvhi@pm.MLEXP.c.S5.a2\endcsname{28.7}
\expandafter\def\csname cv@pm.MLEXP.c.S5.a2.fpr\endcsname{1.2}
\expandafter\def\csname cvd@pm.MLEXP.c.S5.a2.fpr\endcsname{2{,}643}
\expandafter\def\csname cv@pm.MLEXP.c.S5.a3\endcsname{10.9}
\expandafter\def\csname cvn@pm.MLEXP.c.S5.a3\endcsname{12}
\expandafter\def\csname cvd@pm.MLEXP.c.S5.a3\endcsname{110}
\expandafter\def\csname cvlo@pm.MLEXP.c.S5.a3\endcsname{5.8}
\expandafter\def\csname cvhi@pm.MLEXP.c.S5.a3\endcsname{18.3}
\expandafter\def\csname cv@pm.MLEXP.c.S5.a3.fpr\endcsname{0.11}
\expandafter\def\csname cvd@pm.MLEXP.c.S5.a3.fpr\endcsname{2{,}643}
\expandafter\def\csname cv@pm.MLEXP.c.S6.a2\endcsname{0.91}
\expandafter\def\csname cvn@pm.MLEXP.c.S6.a2\endcsname{1}
\expandafter\def\csname cvd@pm.MLEXP.c.S6.a2\endcsname{110}
\expandafter\def\csname cvlo@pm.MLEXP.c.S6.a2\endcsname{0.023}
\expandafter\def\csname cvhi@pm.MLEXP.c.S6.a2\endcsname{5.0}
\expandafter\def\csname cv@pm.MLEXP.c.S6.a2.fpr\endcsname{1.4}
\expandafter\def\csname cvd@pm.MLEXP.c.S6.a2.fpr\endcsname{2{,}703}
\expandafter\def\csname cv@pm.MLEXP.c.S6.a3\endcsname{0.91}
\expandafter\def\csname cvn@pm.MLEXP.c.S6.a3\endcsname{1}
\expandafter\def\csname cvd@pm.MLEXP.c.S6.a3\endcsname{110}
\expandafter\def\csname cvlo@pm.MLEXP.c.S6.a3\endcsname{0.023}
\expandafter\def\csname cvhi@pm.MLEXP.c.S6.a3\endcsname{5.0}
\expandafter\def\csname cv@pm.MLEXP.c.S6.a3.fpr\endcsname{0.33}
\expandafter\def\csname cvd@pm.MLEXP.c.S6.a3.fpr\endcsname{2{,}703}
\expandafter\def\csname cv@pm.MLEXP.e.S0.a2\endcsname{100.0}
\expandafter\def\csname cvn@pm.MLEXP.e.S0.a2\endcsname{150}
\expandafter\def\csname cvd@pm.MLEXP.e.S0.a2\endcsname{150}
\expandafter\def\csname cvlo@pm.MLEXP.e.S0.a2\endcsname{97.6}
\expandafter\def\csname cvhi@pm.MLEXP.e.S0.a2\endcsname{100}
\expandafter\def\csname cv@pm.MLEXP.e.S0.a2.fpr\endcsname{0.98}
\expandafter\def\csname cvd@pm.MLEXP.e.S0.a2.fpr\endcsname{12{,}997}
\expandafter\def\csname cv@pm.MLEXP.e.S0.a3\endcsname{100.0}
\expandafter\def\csname cvn@pm.MLEXP.e.S0.a3\endcsname{150}
\expandafter\def\csname cvd@pm.MLEXP.e.S0.a3\endcsname{150}
\expandafter\def\csname cvlo@pm.MLEXP.e.S0.a3\endcsname{97.6}
\expandafter\def\csname cvhi@pm.MLEXP.e.S0.a3\endcsname{100}
\expandafter\def\csname cv@pm.MLEXP.e.S0.a3.fpr\endcsname{0.038}
\expandafter\def\csname cvd@pm.MLEXP.e.S0.a3.fpr\endcsname{12{,}997}
\expandafter\def\csname cv@pm.MLEXP.e.S1.a2\endcsname{100.0}
\expandafter\def\csname cvn@pm.MLEXP.e.S1.a2\endcsname{150}
\expandafter\def\csname cvd@pm.MLEXP.e.S1.a2\endcsname{150}
\expandafter\def\csname cvlo@pm.MLEXP.e.S1.a2\endcsname{97.6}
\expandafter\def\csname cvhi@pm.MLEXP.e.S1.a2\endcsname{100}
\expandafter\def\csname cv@pm.MLEXP.e.S1.a2.fpr\endcsname{0.98}
\expandafter\def\csname cvd@pm.MLEXP.e.S1.a2.fpr\endcsname{12{,}997}
\expandafter\def\csname cv@pm.MLEXP.e.S1.a3\endcsname{100.0}
\expandafter\def\csname cvn@pm.MLEXP.e.S1.a3\endcsname{150}
\expandafter\def\csname cvd@pm.MLEXP.e.S1.a3\endcsname{150}
\expandafter\def\csname cvlo@pm.MLEXP.e.S1.a3\endcsname{97.6}
\expandafter\def\csname cvhi@pm.MLEXP.e.S1.a3\endcsname{100}
\expandafter\def\csname cv@pm.MLEXP.e.S1.a3.fpr\endcsname{0.038}
\expandafter\def\csname cvd@pm.MLEXP.e.S1.a3.fpr\endcsname{12{,}997}
\expandafter\def\csname cv@pm.MLEXP.e.S2.a2\endcsname{99.3}
\expandafter\def\csname cvn@pm.MLEXP.e.S2.a2\endcsname{138}
\expandafter\def\csname cvd@pm.MLEXP.e.S2.a2\endcsname{139}
\expandafter\def\csname cvlo@pm.MLEXP.e.S2.a2\endcsname{96.1}
\expandafter\def\csname cvhi@pm.MLEXP.e.S2.a2\endcsname{100.0}
\expandafter\def\csname cv@pm.MLEXP.e.S2.a2.fpr\endcsname{0.98}
\expandafter\def\csname cvd@pm.MLEXP.e.S2.a2.fpr\endcsname{12{,}997}
\expandafter\def\csname cv@pm.MLEXP.e.S2.a3\endcsname{96.4}
\expandafter\def\csname cvn@pm.MLEXP.e.S2.a3\endcsname{134}
\expandafter\def\csname cvd@pm.MLEXP.e.S2.a3\endcsname{139}
\expandafter\def\csname cvlo@pm.MLEXP.e.S2.a3\endcsname{91.8}
\expandafter\def\csname cvhi@pm.MLEXP.e.S2.a3\endcsname{98.8}
\expandafter\def\csname cv@pm.MLEXP.e.S2.a3.fpr\endcsname{0.038}
\expandafter\def\csname cvd@pm.MLEXP.e.S2.a3.fpr\endcsname{12{,}997}
\expandafter\def\csname cv@pm.MLEXP.e.S3.a2\endcsname{99.3}
\expandafter\def\csname cvn@pm.MLEXP.e.S3.a2\endcsname{137}
\expandafter\def\csname cvd@pm.MLEXP.e.S3.a2\endcsname{138}
\expandafter\def\csname cvlo@pm.MLEXP.e.S3.a2\endcsname{96.0}
\expandafter\def\csname cvhi@pm.MLEXP.e.S3.a2\endcsname{100.0}
\expandafter\def\csname cv@pm.MLEXP.e.S3.a2.fpr\endcsname{0.98}
\expandafter\def\csname cvd@pm.MLEXP.e.S3.a2.fpr\endcsname{12{,}997}
\expandafter\def\csname cv@pm.MLEXP.e.S3.a3\endcsname{99.3}
\expandafter\def\csname cvn@pm.MLEXP.e.S3.a3\endcsname{137}
\expandafter\def\csname cvd@pm.MLEXP.e.S3.a3\endcsname{138}
\expandafter\def\csname cvlo@pm.MLEXP.e.S3.a3\endcsname{96.0}
\expandafter\def\csname cvhi@pm.MLEXP.e.S3.a3\endcsname{100.0}
\expandafter\def\csname cv@pm.MLEXP.e.S3.a3.fpr\endcsname{0.038}
\expandafter\def\csname cvd@pm.MLEXP.e.S3.a3.fpr\endcsname{12{,}997}
\expandafter\def\csname cv@pm.MLEXP.e.S4.a2\endcsname{2.0}
\expandafter\def\csname cvn@pm.MLEXP.e.S4.a2\endcsname{1}
\expandafter\def\csname cvd@pm.MLEXP.e.S4.a2\endcsname{50}
\expandafter\def\csname cvlo@pm.MLEXP.e.S4.a2\endcsname{0.051}
\expandafter\def\csname cvhi@pm.MLEXP.e.S4.a2\endcsname{10.6}
\expandafter\def\csname cv@pm.MLEXP.e.S4.a2.fpr\endcsname{0.98}
\expandafter\def\csname cvd@pm.MLEXP.e.S4.a2.fpr\endcsname{12{,}997}
\expandafter\def\csname cv@pm.MLEXP.e.S4.a3\endcsname{2.0}
\expandafter\def\csname cvn@pm.MLEXP.e.S4.a3\endcsname{1}
\expandafter\def\csname cvd@pm.MLEXP.e.S4.a3\endcsname{50}
\expandafter\def\csname cvlo@pm.MLEXP.e.S4.a3\endcsname{0.051}
\expandafter\def\csname cvhi@pm.MLEXP.e.S4.a3\endcsname{10.6}
\expandafter\def\csname cv@pm.MLEXP.e.S4.a3.fpr\endcsname{0.038}
\expandafter\def\csname cvd@pm.MLEXP.e.S4.a3.fpr\endcsname{12{,}997}
\expandafter\def\csname cv@pm.MLKGW4.c.S0.a2\endcsname{29.5}
\expandafter\def\csname cvn@pm.MLKGW4.c.S0.a2\endcsname{28}
\expandafter\def\csname cvd@pm.MLKGW4.c.S0.a2\endcsname{95}
\expandafter\def\csname cvlo@pm.MLKGW4.c.S0.a2\endcsname{20.6}
\expandafter\def\csname cvhi@pm.MLKGW4.c.S0.a2\endcsname{39.7}
\expandafter\def\csname cv@pm.MLKGW4.c.S0.a2.fpr\endcsname{1.1}
\expandafter\def\csname cvd@pm.MLKGW4.c.S0.a2.fpr\endcsname{2{,}684}
\expandafter\def\csname cv@pm.MLKGW4.c.S0.a3\endcsname{15.8}
\expandafter\def\csname cvn@pm.MLKGW4.c.S0.a3\endcsname{15}
\expandafter\def\csname cvd@pm.MLKGW4.c.S0.a3\endcsname{95}
\expandafter\def\csname cvlo@pm.MLKGW4.c.S0.a3\endcsname{9.1}
\expandafter\def\csname cvhi@pm.MLKGW4.c.S0.a3\endcsname{24.7}
\expandafter\def\csname cv@pm.MLKGW4.c.S0.a3.fpr\endcsname{0.26}
\expandafter\def\csname cvd@pm.MLKGW4.c.S0.a3.fpr\endcsname{2{,}684}
\expandafter\def\csname cv@pm.MLKGW4.c.S1.a2\endcsname{20.0}
\expandafter\def\csname cvn@pm.MLKGW4.c.S1.a2\endcsname{19}
\expandafter\def\csname cvd@pm.MLKGW4.c.S1.a2\endcsname{95}
\expandafter\def\csname cvlo@pm.MLKGW4.c.S1.a2\endcsname{12.5}
\expandafter\def\csname cvhi@pm.MLKGW4.c.S1.a2\endcsname{29.5}
\expandafter\def\csname cv@pm.MLKGW4.c.S1.a2.fpr\endcsname{1.1}
\expandafter\def\csname cvd@pm.MLKGW4.c.S1.a2.fpr\endcsname{2{,}684}
\expandafter\def\csname cv@pm.MLKGW4.c.S1.a3\endcsname{9.5}
\expandafter\def\csname cvn@pm.MLKGW4.c.S1.a3\endcsname{9}
\expandafter\def\csname cvd@pm.MLKGW4.c.S1.a3\endcsname{95}
\expandafter\def\csname cvlo@pm.MLKGW4.c.S1.a3\endcsname{4.4}
\expandafter\def\csname cvhi@pm.MLKGW4.c.S1.a3\endcsname{17.2}
\expandafter\def\csname cv@pm.MLKGW4.c.S1.a3.fpr\endcsname{0.26}
\expandafter\def\csname cvd@pm.MLKGW4.c.S1.a3.fpr\endcsname{2{,}684}
\expandafter\def\csname cv@pm.MLKGW4.c.S5.a2\endcsname{8.4}
\expandafter\def\csname cvn@pm.MLKGW4.c.S5.a2\endcsname{8}
\expandafter\def\csname cvd@pm.MLKGW4.c.S5.a2\endcsname{95}
\expandafter\def\csname cvlo@pm.MLKGW4.c.S5.a2\endcsname{3.7}
\expandafter\def\csname cvhi@pm.MLKGW4.c.S5.a2\endcsname{15.9}
\expandafter\def\csname cv@pm.MLKGW4.c.S5.a2.fpr\endcsname{0.79}
\expandafter\def\csname cvd@pm.MLKGW4.c.S5.a2.fpr\endcsname{2{,}643}
\expandafter\def\csname cv@pm.MLKGW4.c.S5.a3\endcsname{2.1}
\expandafter\def\csname cvn@pm.MLKGW4.c.S5.a3\endcsname{2}
\expandafter\def\csname cvd@pm.MLKGW4.c.S5.a3\endcsname{95}
\expandafter\def\csname cvlo@pm.MLKGW4.c.S5.a3\endcsname{0.26}
\expandafter\def\csname cvhi@pm.MLKGW4.c.S5.a3\endcsname{7.4}
\expandafter\def\csname cv@pm.MLKGW4.c.S5.a3.fpr\endcsname{0.076}
\expandafter\def\csname cvd@pm.MLKGW4.c.S5.a3.fpr\endcsname{2{,}643}
\expandafter\def\csname cv@pm.MLKGW4.c.S6.a2\endcsname{3.2}
\expandafter\def\csname cvn@pm.MLKGW4.c.S6.a2\endcsname{3}
\expandafter\def\csname cvd@pm.MLKGW4.c.S6.a2\endcsname{95}
\expandafter\def\csname cvlo@pm.MLKGW4.c.S6.a2\endcsname{0.66}
\expandafter\def\csname cvhi@pm.MLKGW4.c.S6.a2\endcsname{9.0}
\expandafter\def\csname cv@pm.MLKGW4.c.S6.a2.fpr\endcsname{0.92}
\expandafter\def\csname cvd@pm.MLKGW4.c.S6.a2.fpr\endcsname{2{,}703}
\expandafter\def\csname cv@pm.MLKGW4.c.S6.a3\endcsname{0.0}
\expandafter\def\csname cvn@pm.MLKGW4.c.S6.a3\endcsname{0}
\expandafter\def\csname cvd@pm.MLKGW4.c.S6.a3\endcsname{95}
\expandafter\def\csname cvlo@pm.MLKGW4.c.S6.a3\endcsname{0}
\expandafter\def\csname cvhi@pm.MLKGW4.c.S6.a3\endcsname{3.8}
\expandafter\def\csname cv@pm.MLKGW4.c.S6.a3.fpr\endcsname{0}
\expandafter\def\csname cvd@pm.MLKGW4.c.S6.a3.fpr\endcsname{2{,}703}
\expandafter\def\csname cv@pm.MLKGW4.e.S0.a2\endcsname{100.0}
\expandafter\def\csname cvn@pm.MLKGW4.e.S0.a2\endcsname{149}
\expandafter\def\csname cvd@pm.MLKGW4.e.S0.a2\endcsname{149}
\expandafter\def\csname cvlo@pm.MLKGW4.e.S0.a2\endcsname{97.6}
\expandafter\def\csname cvhi@pm.MLKGW4.e.S0.a2\endcsname{100}
\expandafter\def\csname cv@pm.MLKGW4.e.S0.a2.fpr\endcsname{0.89}
\expandafter\def\csname cvd@pm.MLKGW4.e.S0.a2.fpr\endcsname{12{,}997}
\expandafter\def\csname cv@pm.MLKGW4.e.S0.a3\endcsname{100.0}
\expandafter\def\csname cvn@pm.MLKGW4.e.S0.a3\endcsname{149}
\expandafter\def\csname cvd@pm.MLKGW4.e.S0.a3\endcsname{149}
\expandafter\def\csname cvlo@pm.MLKGW4.e.S0.a3\endcsname{97.6}
\expandafter\def\csname cvhi@pm.MLKGW4.e.S0.a3\endcsname{100}
\expandafter\def\csname cv@pm.MLKGW4.e.S0.a3.fpr\endcsname{0.054}
\expandafter\def\csname cvd@pm.MLKGW4.e.S0.a3.fpr\endcsname{12{,}997}
\expandafter\def\csname cv@pm.MLKGW4.e.S1.a2\endcsname{100.0}
\expandafter\def\csname cvn@pm.MLKGW4.e.S1.a2\endcsname{149}
\expandafter\def\csname cvd@pm.MLKGW4.e.S1.a2\endcsname{149}
\expandafter\def\csname cvlo@pm.MLKGW4.e.S1.a2\endcsname{97.6}
\expandafter\def\csname cvhi@pm.MLKGW4.e.S1.a2\endcsname{100}
\expandafter\def\csname cv@pm.MLKGW4.e.S1.a2.fpr\endcsname{0.89}
\expandafter\def\csname cvd@pm.MLKGW4.e.S1.a2.fpr\endcsname{12{,}997}
\expandafter\def\csname cv@pm.MLKGW4.e.S1.a3\endcsname{100.0}
\expandafter\def\csname cvn@pm.MLKGW4.e.S1.a3\endcsname{149}
\expandafter\def\csname cvd@pm.MLKGW4.e.S1.a3\endcsname{149}
\expandafter\def\csname cvlo@pm.MLKGW4.e.S1.a3\endcsname{97.6}
\expandafter\def\csname cvhi@pm.MLKGW4.e.S1.a3\endcsname{100}
\expandafter\def\csname cv@pm.MLKGW4.e.S1.a3.fpr\endcsname{0.054}
\expandafter\def\csname cvd@pm.MLKGW4.e.S1.a3.fpr\endcsname{12{,}997}
\expandafter\def\csname cv@pm.MLKGW4.e.S2.a2\endcsname{64.3}
\expandafter\def\csname cvn@pm.MLKGW4.e.S2.a2\endcsname{90}
\expandafter\def\csname cvd@pm.MLKGW4.e.S2.a2\endcsname{140}
\expandafter\def\csname cvlo@pm.MLKGW4.e.S2.a2\endcsname{55.8}
\expandafter\def\csname cvhi@pm.MLKGW4.e.S2.a2\endcsname{72.2}
\expandafter\def\csname cv@pm.MLKGW4.e.S2.a2.fpr\endcsname{0.89}
\expandafter\def\csname cvd@pm.MLKGW4.e.S2.a2.fpr\endcsname{12{,}997}
\expandafter\def\csname cv@pm.MLKGW4.e.S2.a3\endcsname{35.7}
\expandafter\def\csname cvn@pm.MLKGW4.e.S2.a3\endcsname{50}
\expandafter\def\csname cvd@pm.MLKGW4.e.S2.a3\endcsname{140}
\expandafter\def\csname cvlo@pm.MLKGW4.e.S2.a3\endcsname{27.8}
\expandafter\def\csname cvhi@pm.MLKGW4.e.S2.a3\endcsname{44.2}
\expandafter\def\csname cv@pm.MLKGW4.e.S2.a3.fpr\endcsname{0.054}
\expandafter\def\csname cvd@pm.MLKGW4.e.S2.a3.fpr\endcsname{12{,}997}
\expandafter\def\csname cv@pm.MLKGW4.e.S3.a2\endcsname{95.7}
\expandafter\def\csname cvn@pm.MLKGW4.e.S3.a2\endcsname{132}
\expandafter\def\csname cvd@pm.MLKGW4.e.S3.a2\endcsname{138}
\expandafter\def\csname cvlo@pm.MLKGW4.e.S3.a2\endcsname{90.8}
\expandafter\def\csname cvhi@pm.MLKGW4.e.S3.a2\endcsname{98.4}
\expandafter\def\csname cv@pm.MLKGW4.e.S3.a2.fpr\endcsname{0.89}
\expandafter\def\csname cvd@pm.MLKGW4.e.S3.a2.fpr\endcsname{12{,}997}
\expandafter\def\csname cv@pm.MLKGW4.e.S3.a3\endcsname{82.6}
\expandafter\def\csname cvn@pm.MLKGW4.e.S3.a3\endcsname{114}
\expandafter\def\csname cvd@pm.MLKGW4.e.S3.a3\endcsname{138}
\expandafter\def\csname cvlo@pm.MLKGW4.e.S3.a3\endcsname{75.2}
\expandafter\def\csname cvhi@pm.MLKGW4.e.S3.a3\endcsname{88.5}
\expandafter\def\csname cv@pm.MLKGW4.e.S3.a3.fpr\endcsname{0.054}
\expandafter\def\csname cvd@pm.MLKGW4.e.S3.a3.fpr\endcsname{12{,}997}
\expandafter\def\csname cv@pm.MLKGW4.e.S4.a2\endcsname{0.0}
\expandafter\def\csname cvn@pm.MLKGW4.e.S4.a2\endcsname{0}
\expandafter\def\csname cvd@pm.MLKGW4.e.S4.a2\endcsname{50}
\expandafter\def\csname cvlo@pm.MLKGW4.e.S4.a2\endcsname{0}
\expandafter\def\csname cvhi@pm.MLKGW4.e.S4.a2\endcsname{7.1}
\expandafter\def\csname cv@pm.MLKGW4.e.S4.a2.fpr\endcsname{0.89}
\expandafter\def\csname cvd@pm.MLKGW4.e.S4.a2.fpr\endcsname{12{,}997}
\expandafter\def\csname cv@pm.MLKGW4.e.S4.a3\endcsname{0.0}
\expandafter\def\csname cvn@pm.MLKGW4.e.S4.a3\endcsname{0}
\expandafter\def\csname cvd@pm.MLKGW4.e.S4.a3\endcsname{50}
\expandafter\def\csname cvlo@pm.MLKGW4.e.S4.a3\endcsname{0}
\expandafter\def\csname cvhi@pm.MLKGW4.e.S4.a3\endcsname{7.1}
\expandafter\def\csname cv@pm.MLKGW4.e.S4.a3.fpr\endcsname{0.054}
\expandafter\def\csname cvd@pm.MLKGW4.e.S4.a3.fpr\endcsname{12{,}997}
\expandafter\def\csname cv@pm.MLSYN.c.S0.a2\endcsname{27.4}
\expandafter\def\csname cvn@pm.MLSYN.c.S0.a2\endcsname{34}
\expandafter\def\csname cvd@pm.MLSYN.c.S0.a2\endcsname{124}
\expandafter\def\csname cvlo@pm.MLSYN.c.S0.a2\endcsname{19.8}
\expandafter\def\csname cvhi@pm.MLSYN.c.S0.a2\endcsname{36.2}
\expandafter\def\csname cv@pm.MLSYN.c.S0.a2.fpr\endcsname{1.2}
\expandafter\def\csname cvd@pm.MLSYN.c.S0.a2.fpr\endcsname{2{,}684}
\expandafter\def\csname cv@pm.MLSYN.c.S0.a3\endcsname{10.5}
\expandafter\def\csname cvn@pm.MLSYN.c.S0.a3\endcsname{13}
\expandafter\def\csname cvd@pm.MLSYN.c.S0.a3\endcsname{124}
\expandafter\def\csname cvlo@pm.MLSYN.c.S0.a3\endcsname{5.7}
\expandafter\def\csname cvhi@pm.MLSYN.c.S0.a3\endcsname{17.3}
\expandafter\def\csname cv@pm.MLSYN.c.S0.a3.fpr\endcsname{0.26}
\expandafter\def\csname cvd@pm.MLSYN.c.S0.a3.fpr\endcsname{2{,}684}
\expandafter\def\csname cv@pm.MLSYN.c.S1.a2\endcsname{34.7}
\expandafter\def\csname cvn@pm.MLSYN.c.S1.a2\endcsname{43}
\expandafter\def\csname cvd@pm.MLSYN.c.S1.a2\endcsname{124}
\expandafter\def\csname cvlo@pm.MLSYN.c.S1.a2\endcsname{26.4}
\expandafter\def\csname cvhi@pm.MLSYN.c.S1.a2\endcsname{43.7}
\expandafter\def\csname cv@pm.MLSYN.c.S1.a2.fpr\endcsname{1.2}
\expandafter\def\csname cvd@pm.MLSYN.c.S1.a2.fpr\endcsname{2{,}684}
\expandafter\def\csname cv@pm.MLSYN.c.S1.a3\endcsname{14.5}
\expandafter\def\csname cvn@pm.MLSYN.c.S1.a3\endcsname{18}
\expandafter\def\csname cvd@pm.MLSYN.c.S1.a3\endcsname{124}
\expandafter\def\csname cvlo@pm.MLSYN.c.S1.a3\endcsname{8.8}
\expandafter\def\csname cvhi@pm.MLSYN.c.S1.a3\endcsname{22.0}
\expandafter\def\csname cv@pm.MLSYN.c.S1.a3.fpr\endcsname{0.26}
\expandafter\def\csname cvd@pm.MLSYN.c.S1.a3.fpr\endcsname{2{,}684}
\expandafter\def\csname cv@pm.MLSYN.c.S5.a2\endcsname{2.4}
\expandafter\def\csname cvn@pm.MLSYN.c.S5.a2\endcsname{3}
\expandafter\def\csname cvd@pm.MLSYN.c.S5.a2\endcsname{124}
\expandafter\def\csname cvlo@pm.MLSYN.c.S5.a2\endcsname{0.50}
\expandafter\def\csname cvhi@pm.MLSYN.c.S5.a2\endcsname{6.9}
\expandafter\def\csname cv@pm.MLSYN.c.S5.a2.fpr\endcsname{0.38}
\expandafter\def\csname cvd@pm.MLSYN.c.S5.a2.fpr\endcsname{2{,}643}
\expandafter\def\csname cv@pm.MLSYN.c.S5.a3\endcsname{0.0}
\expandafter\def\csname cvn@pm.MLSYN.c.S5.a3\endcsname{0}
\expandafter\def\csname cvd@pm.MLSYN.c.S5.a3\endcsname{124}
\expandafter\def\csname cvlo@pm.MLSYN.c.S5.a3\endcsname{0}
\expandafter\def\csname cvhi@pm.MLSYN.c.S5.a3\endcsname{2.9}
\expandafter\def\csname cv@pm.MLSYN.c.S5.a3.fpr\endcsname{0.11}
\expandafter\def\csname cvd@pm.MLSYN.c.S5.a3.fpr\endcsname{2{,}643}
\expandafter\def\csname cv@pm.MLSYN.c.S6.a2\endcsname{0.81}
\expandafter\def\csname cvn@pm.MLSYN.c.S6.a2\endcsname{1}
\expandafter\def\csname cvd@pm.MLSYN.c.S6.a2\endcsname{124}
\expandafter\def\csname cvlo@pm.MLSYN.c.S6.a2\endcsname{0.020}
\expandafter\def\csname cvhi@pm.MLSYN.c.S6.a2\endcsname{4.4}
\expandafter\def\csname cv@pm.MLSYN.c.S6.a2.fpr\endcsname{1.1}
\expandafter\def\csname cvd@pm.MLSYN.c.S6.a2.fpr\endcsname{2{,}703}
\expandafter\def\csname cv@pm.MLSYN.c.S6.a3\endcsname{0.0}
\expandafter\def\csname cvn@pm.MLSYN.c.S6.a3\endcsname{0}
\expandafter\def\csname cvd@pm.MLSYN.c.S6.a3\endcsname{124}
\expandafter\def\csname cvlo@pm.MLSYN.c.S6.a3\endcsname{0}
\expandafter\def\csname cvhi@pm.MLSYN.c.S6.a3\endcsname{2.9}
\expandafter\def\csname cv@pm.MLSYN.c.S6.a3.fpr\endcsname{0.037}
\expandafter\def\csname cvd@pm.MLSYN.c.S6.a3.fpr\endcsname{2{,}703}
\expandafter\def\csname cv@pm.MLSYN.e.S0.a2\endcsname{100.0}
\expandafter\def\csname cvn@pm.MLSYN.e.S0.a2\endcsname{150}
\expandafter\def\csname cvd@pm.MLSYN.e.S0.a2\endcsname{150}
\expandafter\def\csname cvlo@pm.MLSYN.e.S0.a2\endcsname{97.6}
\expandafter\def\csname cvhi@pm.MLSYN.e.S0.a2\endcsname{100}
\expandafter\def\csname cv@pm.MLSYN.e.S0.a2.fpr\endcsname{1.0}
\expandafter\def\csname cvd@pm.MLSYN.e.S0.a2.fpr\endcsname{12{,}997}
\expandafter\def\csname cv@pm.MLSYN.e.S0.a3\endcsname{100.0}
\expandafter\def\csname cvn@pm.MLSYN.e.S0.a3\endcsname{150}
\expandafter\def\csname cvd@pm.MLSYN.e.S0.a3\endcsname{150}
\expandafter\def\csname cvlo@pm.MLSYN.e.S0.a3\endcsname{97.6}
\expandafter\def\csname cvhi@pm.MLSYN.e.S0.a3\endcsname{100}
\expandafter\def\csname cv@pm.MLSYN.e.S0.a3.fpr\endcsname{0.15}
\expandafter\def\csname cvd@pm.MLSYN.e.S0.a3.fpr\endcsname{12{,}997}
\expandafter\def\csname cv@pm.MLSYN.e.S1.a2\endcsname{100.0}
\expandafter\def\csname cvn@pm.MLSYN.e.S1.a2\endcsname{150}
\expandafter\def\csname cvd@pm.MLSYN.e.S1.a2\endcsname{150}
\expandafter\def\csname cvlo@pm.MLSYN.e.S1.a2\endcsname{97.6}
\expandafter\def\csname cvhi@pm.MLSYN.e.S1.a2\endcsname{100}
\expandafter\def\csname cv@pm.MLSYN.e.S1.a2.fpr\endcsname{1.0}
\expandafter\def\csname cvd@pm.MLSYN.e.S1.a2.fpr\endcsname{12{,}997}
\expandafter\def\csname cv@pm.MLSYN.e.S1.a3\endcsname{100.0}
\expandafter\def\csname cvn@pm.MLSYN.e.S1.a3\endcsname{150}
\expandafter\def\csname cvd@pm.MLSYN.e.S1.a3\endcsname{150}
\expandafter\def\csname cvlo@pm.MLSYN.e.S1.a3\endcsname{97.6}
\expandafter\def\csname cvhi@pm.MLSYN.e.S1.a3\endcsname{100}
\expandafter\def\csname cv@pm.MLSYN.e.S1.a3.fpr\endcsname{0.15}
\expandafter\def\csname cvd@pm.MLSYN.e.S1.a3.fpr\endcsname{12{,}997}
\expandafter\def\csname cv@pm.MLSYN.e.S2.a2\endcsname{97.9}
\expandafter\def\csname cvn@pm.MLSYN.e.S2.a2\endcsname{138}
\expandafter\def\csname cvd@pm.MLSYN.e.S2.a2\endcsname{141}
\expandafter\def\csname cvlo@pm.MLSYN.e.S2.a2\endcsname{93.9}
\expandafter\def\csname cvhi@pm.MLSYN.e.S2.a2\endcsname{99.6}
\expandafter\def\csname cv@pm.MLSYN.e.S2.a2.fpr\endcsname{1.0}
\expandafter\def\csname cvd@pm.MLSYN.e.S2.a2.fpr\endcsname{12{,}997}
\expandafter\def\csname cv@pm.MLSYN.e.S2.a3\endcsname{87.9}
\expandafter\def\csname cvn@pm.MLSYN.e.S2.a3\endcsname{124}
\expandafter\def\csname cvd@pm.MLSYN.e.S2.a3\endcsname{141}
\expandafter\def\csname cvlo@pm.MLSYN.e.S2.a3\endcsname{81.4}
\expandafter\def\csname cvhi@pm.MLSYN.e.S2.a3\endcsname{92.8}
\expandafter\def\csname cv@pm.MLSYN.e.S2.a3.fpr\endcsname{0.15}
\expandafter\def\csname cvd@pm.MLSYN.e.S2.a3.fpr\endcsname{12{,}997}
\expandafter\def\csname cv@pm.MLSYN.e.S3.a2\endcsname{100.0}
\expandafter\def\csname cvn@pm.MLSYN.e.S3.a2\endcsname{139}
\expandafter\def\csname cvd@pm.MLSYN.e.S3.a2\endcsname{139}
\expandafter\def\csname cvlo@pm.MLSYN.e.S3.a2\endcsname{97.4}
\expandafter\def\csname cvhi@pm.MLSYN.e.S3.a2\endcsname{100}
\expandafter\def\csname cv@pm.MLSYN.e.S3.a2.fpr\endcsname{1.0}
\expandafter\def\csname cvd@pm.MLSYN.e.S3.a2.fpr\endcsname{12{,}997}
\expandafter\def\csname cv@pm.MLSYN.e.S3.a3\endcsname{100.0}
\expandafter\def\csname cvn@pm.MLSYN.e.S3.a3\endcsname{139}
\expandafter\def\csname cvd@pm.MLSYN.e.S3.a3\endcsname{139}
\expandafter\def\csname cvlo@pm.MLSYN.e.S3.a3\endcsname{97.4}
\expandafter\def\csname cvhi@pm.MLSYN.e.S3.a3\endcsname{100}
\expandafter\def\csname cv@pm.MLSYN.e.S3.a3.fpr\endcsname{0.15}
\expandafter\def\csname cvd@pm.MLSYN.e.S3.a3.fpr\endcsname{12{,}997}
\expandafter\def\csname cv@pm.MLSYN.e.S4.a2\endcsname{2.0}
\expandafter\def\csname cvn@pm.MLSYN.e.S4.a2\endcsname{1}
\expandafter\def\csname cvd@pm.MLSYN.e.S4.a2\endcsname{50}
\expandafter\def\csname cvlo@pm.MLSYN.e.S4.a2\endcsname{0.051}
\expandafter\def\csname cvhi@pm.MLSYN.e.S4.a2\endcsname{10.6}
\expandafter\def\csname cv@pm.MLSYN.e.S4.a2.fpr\endcsname{1.0}
\expandafter\def\csname cvd@pm.MLSYN.e.S4.a2.fpr\endcsname{12{,}997}
\expandafter\def\csname cv@pm.MLSYN.e.S4.a3\endcsname{0.0}
\expandafter\def\csname cvn@pm.MLSYN.e.S4.a3\endcsname{0}
\expandafter\def\csname cvd@pm.MLSYN.e.S4.a3\endcsname{50}
\expandafter\def\csname cvlo@pm.MLSYN.e.S4.a3\endcsname{0}
\expandafter\def\csname cvhi@pm.MLSYN.e.S4.a3\endcsname{7.1}
\expandafter\def\csname cv@pm.MLSYN.e.S4.a3.fpr\endcsname{0.15}
\expandafter\def\csname cvd@pm.MLSYN.e.S4.a3.fpr\endcsname{12{,}997}
\expandafter\def\csname cv@pm.MLUNI4.c.S0.a2\endcsname{46.8}
\expandafter\def\csname cvn@pm.MLUNI4.c.S0.a2\endcsname{51}
\expandafter\def\csname cvd@pm.MLUNI4.c.S0.a2\endcsname{109}
\expandafter\def\csname cvlo@pm.MLUNI4.c.S0.a2\endcsname{37.2}
\expandafter\def\csname cvhi@pm.MLUNI4.c.S0.a2\endcsname{56.6}
\expandafter\def\csname cv@pm.MLUNI4.c.S0.a2.fpr\endcsname{1.6}
\expandafter\def\csname cvd@pm.MLUNI4.c.S0.a2.fpr\endcsname{2{,}684}
\expandafter\def\csname cv@pm.MLUNI4.c.S0.a3\endcsname{22.9}
\expandafter\def\csname cvn@pm.MLUNI4.c.S0.a3\endcsname{25}
\expandafter\def\csname cvd@pm.MLUNI4.c.S0.a3\endcsname{109}
\expandafter\def\csname cvlo@pm.MLUNI4.c.S0.a3\endcsname{15.4}
\expandafter\def\csname cvhi@pm.MLUNI4.c.S0.a3\endcsname{32.0}
\expandafter\def\csname cv@pm.MLUNI4.c.S0.a3.fpr\endcsname{0.22}
\expandafter\def\csname cvd@pm.MLUNI4.c.S0.a3.fpr\endcsname{2{,}684}
\expandafter\def\csname cv@pm.MLUNI4.c.S1.a2\endcsname{39.4}
\expandafter\def\csname cvn@pm.MLUNI4.c.S1.a2\endcsname{43}
\expandafter\def\csname cvd@pm.MLUNI4.c.S1.a2\endcsname{109}
\expandafter\def\csname cvlo@pm.MLUNI4.c.S1.a2\endcsname{30.2}
\expandafter\def\csname cvhi@pm.MLUNI4.c.S1.a2\endcsname{49.3}
\expandafter\def\csname cv@pm.MLUNI4.c.S1.a2.fpr\endcsname{1.6}
\expandafter\def\csname cvd@pm.MLUNI4.c.S1.a2.fpr\endcsname{2{,}684}
\expandafter\def\csname cv@pm.MLUNI4.c.S1.a3\endcsname{15.6}
\expandafter\def\csname cvn@pm.MLUNI4.c.S1.a3\endcsname{17}
\expandafter\def\csname cvd@pm.MLUNI4.c.S1.a3\endcsname{109}
\expandafter\def\csname cvlo@pm.MLUNI4.c.S1.a3\endcsname{9.4}
\expandafter\def\csname cvhi@pm.MLUNI4.c.S1.a3\endcsname{23.8}
\expandafter\def\csname cv@pm.MLUNI4.c.S1.a3.fpr\endcsname{0.22}
\expandafter\def\csname cvd@pm.MLUNI4.c.S1.a3.fpr\endcsname{2{,}684}
\expandafter\def\csname cv@pm.MLUNI4.c.S5.a2\endcsname{19.4}
\expandafter\def\csname cvn@pm.MLUNI4.c.S5.a2\endcsname{21}
\expandafter\def\csname cvd@pm.MLUNI4.c.S5.a2\endcsname{108}
\expandafter\def\csname cvlo@pm.MLUNI4.c.S5.a2\endcsname{12.5}
\expandafter\def\csname cvhi@pm.MLUNI4.c.S5.a2\endcsname{28.2}
\expandafter\def\csname cv@pm.MLUNI4.c.S5.a2.fpr\endcsname{1.2}
\expandafter\def\csname cvd@pm.MLUNI4.c.S5.a2.fpr\endcsname{2{,}643}
\expandafter\def\csname cv@pm.MLUNI4.c.S5.a3\endcsname{6.5}
\expandafter\def\csname cvn@pm.MLUNI4.c.S5.a3\endcsname{7}
\expandafter\def\csname cvd@pm.MLUNI4.c.S5.a3\endcsname{108}
\expandafter\def\csname cvlo@pm.MLUNI4.c.S5.a3\endcsname{2.6}
\expandafter\def\csname cvhi@pm.MLUNI4.c.S5.a3\endcsname{12.9}
\expandafter\def\csname cv@pm.MLUNI4.c.S5.a3.fpr\endcsname{0.26}
\expandafter\def\csname cvd@pm.MLUNI4.c.S5.a3.fpr\endcsname{2{,}643}
\expandafter\def\csname cv@pm.MLUNI4.c.S6.a2\endcsname{5.6}
\expandafter\def\csname cvn@pm.MLUNI4.c.S6.a2\endcsname{6}
\expandafter\def\csname cvd@pm.MLUNI4.c.S6.a2\endcsname{108}
\expandafter\def\csname cvlo@pm.MLUNI4.c.S6.a2\endcsname{2.1}
\expandafter\def\csname cvhi@pm.MLUNI4.c.S6.a2\endcsname{11.7}
\expandafter\def\csname cv@pm.MLUNI4.c.S6.a2.fpr\endcsname{1.1}
\expandafter\def\csname cvd@pm.MLUNI4.c.S6.a2.fpr\endcsname{2{,}703}
\expandafter\def\csname cv@pm.MLUNI4.c.S6.a3\endcsname{1.9}
\expandafter\def\csname cvn@pm.MLUNI4.c.S6.a3\endcsname{2}
\expandafter\def\csname cvd@pm.MLUNI4.c.S6.a3\endcsname{108}
\expandafter\def\csname cvlo@pm.MLUNI4.c.S6.a3\endcsname{0.23}
\expandafter\def\csname cvhi@pm.MLUNI4.c.S6.a3\endcsname{6.5}
\expandafter\def\csname cv@pm.MLUNI4.c.S6.a3.fpr\endcsname{0.22}
\expandafter\def\csname cvd@pm.MLUNI4.c.S6.a3.fpr\endcsname{2{,}703}
\expandafter\def\csname cv@pm.MLUNI4.e.S0.a2\endcsname{100.0}
\expandafter\def\csname cvn@pm.MLUNI4.e.S0.a2\endcsname{147}
\expandafter\def\csname cvd@pm.MLUNI4.e.S0.a2\endcsname{147}
\expandafter\def\csname cvlo@pm.MLUNI4.e.S0.a2\endcsname{97.5}
\expandafter\def\csname cvhi@pm.MLUNI4.e.S0.a2\endcsname{100}
\expandafter\def\csname cv@pm.MLUNI4.e.S0.a2.fpr\endcsname{0.79}
\expandafter\def\csname cvd@pm.MLUNI4.e.S0.a2.fpr\endcsname{12{,}997}
\expandafter\def\csname cv@pm.MLUNI4.e.S0.a3\endcsname{99.3}
\expandafter\def\csname cvn@pm.MLUNI4.e.S0.a3\endcsname{146}
\expandafter\def\csname cvd@pm.MLUNI4.e.S0.a3\endcsname{147}
\expandafter\def\csname cvlo@pm.MLUNI4.e.S0.a3\endcsname{96.3}
\expandafter\def\csname cvhi@pm.MLUNI4.e.S0.a3\endcsname{100.0}
\expandafter\def\csname cv@pm.MLUNI4.e.S0.a3.fpr\endcsname{0.062}
\expandafter\def\csname cvd@pm.MLUNI4.e.S0.a3.fpr\endcsname{12{,}997}
\expandafter\def\csname cv@pm.MLUNI4.e.S1.a2\endcsname{99.3}
\expandafter\def\csname cvn@pm.MLUNI4.e.S1.a2\endcsname{146}
\expandafter\def\csname cvd@pm.MLUNI4.e.S1.a2\endcsname{147}
\expandafter\def\csname cvlo@pm.MLUNI4.e.S1.a2\endcsname{96.3}
\expandafter\def\csname cvhi@pm.MLUNI4.e.S1.a2\endcsname{100.0}
\expandafter\def\csname cv@pm.MLUNI4.e.S1.a2.fpr\endcsname{0.79}
\expandafter\def\csname cvd@pm.MLUNI4.e.S1.a2.fpr\endcsname{12{,}997}
\expandafter\def\csname cv@pm.MLUNI4.e.S1.a3\endcsname{96.6}
\expandafter\def\csname cvn@pm.MLUNI4.e.S1.a3\endcsname{142}
\expandafter\def\csname cvd@pm.MLUNI4.e.S1.a3\endcsname{147}
\expandafter\def\csname cvlo@pm.MLUNI4.e.S1.a3\endcsname{92.2}
\expandafter\def\csname cvhi@pm.MLUNI4.e.S1.a3\endcsname{98.9}
\expandafter\def\csname cv@pm.MLUNI4.e.S1.a3.fpr\endcsname{0.062}
\expandafter\def\csname cvd@pm.MLUNI4.e.S1.a3.fpr\endcsname{12{,}997}
\expandafter\def\csname cv@pm.MLUNI4.e.S2.a2\endcsname{36.0}
\expandafter\def\csname cvn@pm.MLUNI4.e.S2.a2\endcsname{50}
\expandafter\def\csname cvd@pm.MLUNI4.e.S2.a2\endcsname{139}
\expandafter\def\csname cvlo@pm.MLUNI4.e.S2.a2\endcsname{28.0}
\expandafter\def\csname cvhi@pm.MLUNI4.e.S2.a2\endcsname{44.5}
\expandafter\def\csname cv@pm.MLUNI4.e.S2.a2.fpr\endcsname{0.79}
\expandafter\def\csname cvd@pm.MLUNI4.e.S2.a2.fpr\endcsname{12{,}997}
\expandafter\def\csname cv@pm.MLUNI4.e.S2.a3\endcsname{18.0}
\expandafter\def\csname cvn@pm.MLUNI4.e.S2.a3\endcsname{25}
\expandafter\def\csname cvd@pm.MLUNI4.e.S2.a3\endcsname{139}
\expandafter\def\csname cvlo@pm.MLUNI4.e.S2.a3\endcsname{12.0}
\expandafter\def\csname cvhi@pm.MLUNI4.e.S2.a3\endcsname{25.4}
\expandafter\def\csname cv@pm.MLUNI4.e.S2.a3.fpr\endcsname{0.062}
\expandafter\def\csname cvd@pm.MLUNI4.e.S2.a3.fpr\endcsname{12{,}997}
\expandafter\def\csname cv@pm.MLUNI4.e.S3.a2\endcsname{65.9}
\expandafter\def\csname cvn@pm.MLUNI4.e.S3.a2\endcsname{89}
\expandafter\def\csname cvd@pm.MLUNI4.e.S3.a2\endcsname{135}
\expandafter\def\csname cvlo@pm.MLUNI4.e.S3.a2\endcsname{57.3}
\expandafter\def\csname cvhi@pm.MLUNI4.e.S3.a2\endcsname{73.9}
\expandafter\def\csname cv@pm.MLUNI4.e.S3.a2.fpr\endcsname{0.79}
\expandafter\def\csname cvd@pm.MLUNI4.e.S3.a2.fpr\endcsname{12{,}997}
\expandafter\def\csname cv@pm.MLUNI4.e.S3.a3\endcsname{45.9}
\expandafter\def\csname cvn@pm.MLUNI4.e.S3.a3\endcsname{62}
\expandafter\def\csname cvd@pm.MLUNI4.e.S3.a3\endcsname{135}
\expandafter\def\csname cvlo@pm.MLUNI4.e.S3.a3\endcsname{37.3}
\expandafter\def\csname cvhi@pm.MLUNI4.e.S3.a3\endcsname{54.7}
\expandafter\def\csname cv@pm.MLUNI4.e.S3.a3.fpr\endcsname{0.062}
\expandafter\def\csname cvd@pm.MLUNI4.e.S3.a3.fpr\endcsname{12{,}997}
\expandafter\def\csname cv@pm.MLUNI4.e.S4.a2\endcsname{0.0}
\expandafter\def\csname cvn@pm.MLUNI4.e.S4.a2\endcsname{0}
\expandafter\def\csname cvd@pm.MLUNI4.e.S4.a2\endcsname{50}
\expandafter\def\csname cvlo@pm.MLUNI4.e.S4.a2\endcsname{0}
\expandafter\def\csname cvhi@pm.MLUNI4.e.S4.a2\endcsname{7.1}
\expandafter\def\csname cv@pm.MLUNI4.e.S4.a2.fpr\endcsname{0.79}
\expandafter\def\csname cvd@pm.MLUNI4.e.S4.a2.fpr\endcsname{12{,}997}
\expandafter\def\csname cv@pm.MLUNI4.e.S4.a3\endcsname{0.0}
\expandafter\def\csname cvn@pm.MLUNI4.e.S4.a3\endcsname{0}
\expandafter\def\csname cvd@pm.MLUNI4.e.S4.a3\endcsname{50}
\expandafter\def\csname cvlo@pm.MLUNI4.e.S4.a3\endcsname{0}
\expandafter\def\csname cvhi@pm.MLUNI4.e.S4.a3\endcsname{7.1}
\expandafter\def\csname cv@pm.MLUNI4.e.S4.a3.fpr\endcsname{0.062}
\expandafter\def\csname cvd@pm.MLUNI4.e.S4.a3.fpr\endcsname{12{,}997}
\expandafter\def\csname cv@pm.SYNF.c.S0.a2\endcsname{55.6}
\expandafter\def\csname cvn@pm.SYNF.c.S0.a2\endcsname{69}
\expandafter\def\csname cvd@pm.SYNF.c.S0.a2\endcsname{124}
\expandafter\def\csname cvlo@pm.SYNF.c.S0.a2\endcsname{46.5}
\expandafter\def\csname cvhi@pm.SYNF.c.S0.a2\endcsname{64.6}
\expandafter\def\csname cv@pm.SYNF.c.S0.a2.fpr\endcsname{0.78}
\expandafter\def\csname cvd@pm.SYNF.c.S0.a2.fpr\endcsname{2{,}684}
\expandafter\def\csname cv@pm.SYNF.c.S0.a3\endcsname{44.4}
\expandafter\def\csname cvn@pm.SYNF.c.S0.a3\endcsname{55}
\expandafter\def\csname cvd@pm.SYNF.c.S0.a3\endcsname{124}
\expandafter\def\csname cvlo@pm.SYNF.c.S0.a3\endcsname{35.4}
\expandafter\def\csname cvhi@pm.SYNF.c.S0.a3\endcsname{53.5}
\expandafter\def\csname cv@pm.SYNF.c.S0.a3.fpr\endcsname{0.11}
\expandafter\def\csname cvd@pm.SYNF.c.S0.a3.fpr\endcsname{2{,}684}
\expandafter\def\csname cv@pm.SYNF.c.S1.a2\endcsname{53.2}
\expandafter\def\csname cvn@pm.SYNF.c.S1.a2\endcsname{66}
\expandafter\def\csname cvd@pm.SYNF.c.S1.a2\endcsname{124}
\expandafter\def\csname cvlo@pm.SYNF.c.S1.a2\endcsname{44.1}
\expandafter\def\csname cvhi@pm.SYNF.c.S1.a2\endcsname{62.2}
\expandafter\def\csname cv@pm.SYNF.c.S1.a2.fpr\endcsname{0.78}
\expandafter\def\csname cvd@pm.SYNF.c.S1.a2.fpr\endcsname{2{,}684}
\expandafter\def\csname cv@pm.SYNF.c.S1.a3\endcsname{39.5}
\expandafter\def\csname cvn@pm.SYNF.c.S1.a3\endcsname{49}
\expandafter\def\csname cvd@pm.SYNF.c.S1.a3\endcsname{124}
\expandafter\def\csname cvlo@pm.SYNF.c.S1.a3\endcsname{30.9}
\expandafter\def\csname cvhi@pm.SYNF.c.S1.a3\endcsname{48.7}
\expandafter\def\csname cv@pm.SYNF.c.S1.a3.fpr\endcsname{0.11}
\expandafter\def\csname cvd@pm.SYNF.c.S1.a3.fpr\endcsname{2{,}684}
\expandafter\def\csname cv@pm.SYNF.c.S5.a2\endcsname{19.4}
\expandafter\def\csname cvn@pm.SYNF.c.S5.a2\endcsname{24}
\expandafter\def\csname cvd@pm.SYNF.c.S5.a2\endcsname{124}
\expandafter\def\csname cvlo@pm.SYNF.c.S5.a2\endcsname{12.8}
\expandafter\def\csname cvhi@pm.SYNF.c.S5.a2\endcsname{27.4}
\expandafter\def\csname cv@pm.SYNF.c.S5.a2.fpr\endcsname{1.2}
\expandafter\def\csname cvd@pm.SYNF.c.S5.a2.fpr\endcsname{2{,}643}
\expandafter\def\csname cv@pm.SYNF.c.S5.a3\endcsname{9.7}
\expandafter\def\csname cvn@pm.SYNF.c.S5.a3\endcsname{12}
\expandafter\def\csname cvd@pm.SYNF.c.S5.a3\endcsname{124}
\expandafter\def\csname cvlo@pm.SYNF.c.S5.a3\endcsname{5.1}
\expandafter\def\csname cvhi@pm.SYNF.c.S5.a3\endcsname{16.3}
\expandafter\def\csname cv@pm.SYNF.c.S5.a3.fpr\endcsname{0.11}
\expandafter\def\csname cvd@pm.SYNF.c.S5.a3.fpr\endcsname{2{,}643}
\expandafter\def\csname cv@pm.SYNF.c.S6.a2\endcsname{1.6}
\expandafter\def\csname cvn@pm.SYNF.c.S6.a2\endcsname{2}
\expandafter\def\csname cvd@pm.SYNF.c.S6.a2\endcsname{124}
\expandafter\def\csname cvlo@pm.SYNF.c.S6.a2\endcsname{0.20}
\expandafter\def\csname cvhi@pm.SYNF.c.S6.a2\endcsname{5.7}
\expandafter\def\csname cv@pm.SYNF.c.S6.a2.fpr\endcsname{0.96}
\expandafter\def\csname cvd@pm.SYNF.c.S6.a2.fpr\endcsname{2{,}703}
\expandafter\def\csname cv@pm.SYNF.c.S6.a3\endcsname{0.0}
\expandafter\def\csname cvn@pm.SYNF.c.S6.a3\endcsname{0}
\expandafter\def\csname cvd@pm.SYNF.c.S6.a3\endcsname{124}
\expandafter\def\csname cvlo@pm.SYNF.c.S6.a3\endcsname{0}
\expandafter\def\csname cvhi@pm.SYNF.c.S6.a3\endcsname{2.9}
\expandafter\def\csname cv@pm.SYNF.c.S6.a3.fpr\endcsname{0.18}
\expandafter\def\csname cvd@pm.SYNF.c.S6.a3.fpr\endcsname{2{,}703}
\expandafter\def\csname cv@pm.SYNF.e.S0.a2\endcsname{100.0}
\expandafter\def\csname cvn@pm.SYNF.e.S0.a2\endcsname{150}
\expandafter\def\csname cvd@pm.SYNF.e.S0.a2\endcsname{150}
\expandafter\def\csname cvlo@pm.SYNF.e.S0.a2\endcsname{97.6}
\expandafter\def\csname cvhi@pm.SYNF.e.S0.a2\endcsname{100}
\expandafter\def\csname cv@pm.SYNF.e.S0.a2.fpr\endcsname{1.1}
\expandafter\def\csname cvd@pm.SYNF.e.S0.a2.fpr\endcsname{12{,}997}
\expandafter\def\csname cv@pm.SYNF.e.S0.a3\endcsname{100.0}
\expandafter\def\csname cvn@pm.SYNF.e.S0.a3\endcsname{150}
\expandafter\def\csname cvd@pm.SYNF.e.S0.a3\endcsname{150}
\expandafter\def\csname cvlo@pm.SYNF.e.S0.a3\endcsname{97.6}
\expandafter\def\csname cvhi@pm.SYNF.e.S0.a3\endcsname{100}
\expandafter\def\csname cv@pm.SYNF.e.S0.a3.fpr\endcsname{0.10}
\expandafter\def\csname cvd@pm.SYNF.e.S0.a3.fpr\endcsname{12{,}997}
\expandafter\def\csname cv@pm.SYNF.e.S1.a2\endcsname{100.0}
\expandafter\def\csname cvn@pm.SYNF.e.S1.a2\endcsname{150}
\expandafter\def\csname cvd@pm.SYNF.e.S1.a2\endcsname{150}
\expandafter\def\csname cvlo@pm.SYNF.e.S1.a2\endcsname{97.6}
\expandafter\def\csname cvhi@pm.SYNF.e.S1.a2\endcsname{100}
\expandafter\def\csname cv@pm.SYNF.e.S1.a2.fpr\endcsname{1.1}
\expandafter\def\csname cvd@pm.SYNF.e.S1.a2.fpr\endcsname{12{,}997}
\expandafter\def\csname cv@pm.SYNF.e.S1.a3\endcsname{100.0}
\expandafter\def\csname cvn@pm.SYNF.e.S1.a3\endcsname{150}
\expandafter\def\csname cvd@pm.SYNF.e.S1.a3\endcsname{150}
\expandafter\def\csname cvlo@pm.SYNF.e.S1.a3\endcsname{97.6}
\expandafter\def\csname cvhi@pm.SYNF.e.S1.a3\endcsname{100}
\expandafter\def\csname cv@pm.SYNF.e.S1.a3.fpr\endcsname{0.10}
\expandafter\def\csname cvd@pm.SYNF.e.S1.a3.fpr\endcsname{12{,}997}
\expandafter\def\csname cv@pm.SYNF.e.S2.a2\endcsname{96.5}
\expandafter\def\csname cvn@pm.SYNF.e.S2.a2\endcsname{136}
\expandafter\def\csname cvd@pm.SYNF.e.S2.a2\endcsname{141}
\expandafter\def\csname cvlo@pm.SYNF.e.S2.a2\endcsname{91.9}
\expandafter\def\csname cvhi@pm.SYNF.e.S2.a2\endcsname{98.8}
\expandafter\def\csname cv@pm.SYNF.e.S2.a2.fpr\endcsname{1.1}
\expandafter\def\csname cvd@pm.SYNF.e.S2.a2.fpr\endcsname{12{,}997}
\expandafter\def\csname cv@pm.SYNF.e.S2.a3\endcsname{90.1}
\expandafter\def\csname cvn@pm.SYNF.e.S2.a3\endcsname{127}
\expandafter\def\csname cvd@pm.SYNF.e.S2.a3\endcsname{141}
\expandafter\def\csname cvlo@pm.SYNF.e.S2.a3\endcsname{83.9}
\expandafter\def\csname cvhi@pm.SYNF.e.S2.a3\endcsname{94.5}
\expandafter\def\csname cv@pm.SYNF.e.S2.a3.fpr\endcsname{0.10}
\expandafter\def\csname cvd@pm.SYNF.e.S2.a3.fpr\endcsname{12{,}997}
\expandafter\def\csname cv@pm.SYNF.e.S3.a2\endcsname{99.3}
\expandafter\def\csname cvn@pm.SYNF.e.S3.a2\endcsname{138}
\expandafter\def\csname cvd@pm.SYNF.e.S3.a2\endcsname{139}
\expandafter\def\csname cvlo@pm.SYNF.e.S3.a2\endcsname{96.1}
\expandafter\def\csname cvhi@pm.SYNF.e.S3.a2\endcsname{100.0}
\expandafter\def\csname cv@pm.SYNF.e.S3.a2.fpr\endcsname{1.1}
\expandafter\def\csname cvd@pm.SYNF.e.S3.a2.fpr\endcsname{12{,}997}
\expandafter\def\csname cv@pm.SYNF.e.S3.a3\endcsname{98.6}
\expandafter\def\csname cvn@pm.SYNF.e.S3.a3\endcsname{137}
\expandafter\def\csname cvd@pm.SYNF.e.S3.a3\endcsname{139}
\expandafter\def\csname cvlo@pm.SYNF.e.S3.a3\endcsname{94.9}
\expandafter\def\csname cvhi@pm.SYNF.e.S3.a3\endcsname{99.8}
\expandafter\def\csname cv@pm.SYNF.e.S3.a3.fpr\endcsname{0.10}
\expandafter\def\csname cvd@pm.SYNF.e.S3.a3.fpr\endcsname{12{,}997}
\expandafter\def\csname cv@pm.SYNF.e.S4.a2\endcsname{2.0}
\expandafter\def\csname cvn@pm.SYNF.e.S4.a2\endcsname{1}
\expandafter\def\csname cvd@pm.SYNF.e.S4.a2\endcsname{50}
\expandafter\def\csname cvlo@pm.SYNF.e.S4.a2\endcsname{0.051}
\expandafter\def\csname cvhi@pm.SYNF.e.S4.a2\endcsname{10.6}
\expandafter\def\csname cv@pm.SYNF.e.S4.a2.fpr\endcsname{1.1}
\expandafter\def\csname cvd@pm.SYNF.e.S4.a2.fpr\endcsname{12{,}997}
\expandafter\def\csname cv@pm.SYNF.e.S4.a3\endcsname{0.0}
\expandafter\def\csname cvn@pm.SYNF.e.S4.a3\endcsname{0}
\expandafter\def\csname cvd@pm.SYNF.e.S4.a3\endcsname{50}
\expandafter\def\csname cvlo@pm.SYNF.e.S4.a3\endcsname{0}
\expandafter\def\csname cvhi@pm.SYNF.e.S4.a3\endcsname{7.1}
\expandafter\def\csname cv@pm.SYNF.e.S4.a3.fpr\endcsname{0.10}
\expandafter\def\csname cvd@pm.SYNF.e.S4.a3.fpr\endcsname{12{,}997}
\expandafter\def\csname cv@pm.SYNF4.c.S0.a2\endcsname{55.6}
\expandafter\def\csname cvn@pm.SYNF4.c.S0.a2\endcsname{69}
\expandafter\def\csname cvd@pm.SYNF4.c.S0.a2\endcsname{124}
\expandafter\def\csname cvlo@pm.SYNF4.c.S0.a2\endcsname{46.5}
\expandafter\def\csname cvhi@pm.SYNF4.c.S0.a2\endcsname{64.6}
\expandafter\def\csname cv@pm.SYNF4.c.S0.a2.fpr\endcsname{0.78}
\expandafter\def\csname cvd@pm.SYNF4.c.S0.a2.fpr\endcsname{2{,}684}
\expandafter\def\csname cv@pm.SYNF4.c.S0.a3\endcsname{44.4}
\expandafter\def\csname cvn@pm.SYNF4.c.S0.a3\endcsname{55}
\expandafter\def\csname cvd@pm.SYNF4.c.S0.a3\endcsname{124}
\expandafter\def\csname cvlo@pm.SYNF4.c.S0.a3\endcsname{35.4}
\expandafter\def\csname cvhi@pm.SYNF4.c.S0.a3\endcsname{53.5}
\expandafter\def\csname cv@pm.SYNF4.c.S0.a3.fpr\endcsname{0.11}
\expandafter\def\csname cvd@pm.SYNF4.c.S0.a3.fpr\endcsname{2{,}684}
\expandafter\def\csname cv@pm.SYNF4.c.S1.a2\endcsname{53.2}
\expandafter\def\csname cvn@pm.SYNF4.c.S1.a2\endcsname{66}
\expandafter\def\csname cvd@pm.SYNF4.c.S1.a2\endcsname{124}
\expandafter\def\csname cvlo@pm.SYNF4.c.S1.a2\endcsname{44.1}
\expandafter\def\csname cvhi@pm.SYNF4.c.S1.a2\endcsname{62.2}
\expandafter\def\csname cv@pm.SYNF4.c.S1.a2.fpr\endcsname{0.78}
\expandafter\def\csname cvd@pm.SYNF4.c.S1.a2.fpr\endcsname{2{,}684}
\expandafter\def\csname cv@pm.SYNF4.c.S1.a3\endcsname{39.5}
\expandafter\def\csname cvn@pm.SYNF4.c.S1.a3\endcsname{49}
\expandafter\def\csname cvd@pm.SYNF4.c.S1.a3\endcsname{124}
\expandafter\def\csname cvlo@pm.SYNF4.c.S1.a3\endcsname{30.9}
\expandafter\def\csname cvhi@pm.SYNF4.c.S1.a3\endcsname{48.7}
\expandafter\def\csname cv@pm.SYNF4.c.S1.a3.fpr\endcsname{0.11}
\expandafter\def\csname cvd@pm.SYNF4.c.S1.a3.fpr\endcsname{2{,}684}
\expandafter\def\csname cv@pm.SYNF4.c.S5.a2\endcsname{19.4}
\expandafter\def\csname cvn@pm.SYNF4.c.S5.a2\endcsname{24}
\expandafter\def\csname cvd@pm.SYNF4.c.S5.a2\endcsname{124}
\expandafter\def\csname cvlo@pm.SYNF4.c.S5.a2\endcsname{12.8}
\expandafter\def\csname cvhi@pm.SYNF4.c.S5.a2\endcsname{27.4}
\expandafter\def\csname cv@pm.SYNF4.c.S5.a2.fpr\endcsname{1.2}
\expandafter\def\csname cvd@pm.SYNF4.c.S5.a2.fpr\endcsname{2{,}643}
\expandafter\def\csname cv@pm.SYNF4.c.S5.a3\endcsname{9.7}
\expandafter\def\csname cvn@pm.SYNF4.c.S5.a3\endcsname{12}
\expandafter\def\csname cvd@pm.SYNF4.c.S5.a3\endcsname{124}
\expandafter\def\csname cvlo@pm.SYNF4.c.S5.a3\endcsname{5.1}
\expandafter\def\csname cvhi@pm.SYNF4.c.S5.a3\endcsname{16.3}
\expandafter\def\csname cv@pm.SYNF4.c.S5.a3.fpr\endcsname{0.11}
\expandafter\def\csname cvd@pm.SYNF4.c.S5.a3.fpr\endcsname{2{,}643}
\expandafter\def\csname cv@pm.SYNF4.c.S6.a2\endcsname{1.6}
\expandafter\def\csname cvn@pm.SYNF4.c.S6.a2\endcsname{2}
\expandafter\def\csname cvd@pm.SYNF4.c.S6.a2\endcsname{124}
\expandafter\def\csname cvlo@pm.SYNF4.c.S6.a2\endcsname{0.20}
\expandafter\def\csname cvhi@pm.SYNF4.c.S6.a2\endcsname{5.7}
\expandafter\def\csname cv@pm.SYNF4.c.S6.a2.fpr\endcsname{0.96}
\expandafter\def\csname cvd@pm.SYNF4.c.S6.a2.fpr\endcsname{2{,}703}
\expandafter\def\csname cv@pm.SYNF4.c.S6.a3\endcsname{0.0}
\expandafter\def\csname cvn@pm.SYNF4.c.S6.a3\endcsname{0}
\expandafter\def\csname cvd@pm.SYNF4.c.S6.a3\endcsname{124}
\expandafter\def\csname cvlo@pm.SYNF4.c.S6.a3\endcsname{0}
\expandafter\def\csname cvhi@pm.SYNF4.c.S6.a3\endcsname{2.9}
\expandafter\def\csname cv@pm.SYNF4.c.S6.a3.fpr\endcsname{0.18}
\expandafter\def\csname cvd@pm.SYNF4.c.S6.a3.fpr\endcsname{2{,}703}
\expandafter\def\csname cv@pm.SYNF4.e.S0.a2\endcsname{100.0}
\expandafter\def\csname cvn@pm.SYNF4.e.S0.a2\endcsname{150}
\expandafter\def\csname cvd@pm.SYNF4.e.S0.a2\endcsname{150}
\expandafter\def\csname cvlo@pm.SYNF4.e.S0.a2\endcsname{97.6}
\expandafter\def\csname cvhi@pm.SYNF4.e.S0.a2\endcsname{100}
\expandafter\def\csname cv@pm.SYNF4.e.S0.a2.fpr\endcsname{1.1}
\expandafter\def\csname cvd@pm.SYNF4.e.S0.a2.fpr\endcsname{12{,}997}
\expandafter\def\csname cv@pm.SYNF4.e.S0.a3\endcsname{100.0}
\expandafter\def\csname cvn@pm.SYNF4.e.S0.a3\endcsname{150}
\expandafter\def\csname cvd@pm.SYNF4.e.S0.a3\endcsname{150}
\expandafter\def\csname cvlo@pm.SYNF4.e.S0.a3\endcsname{97.6}
\expandafter\def\csname cvhi@pm.SYNF4.e.S0.a3\endcsname{100}
\expandafter\def\csname cv@pm.SYNF4.e.S0.a3.fpr\endcsname{0.10}
\expandafter\def\csname cvd@pm.SYNF4.e.S0.a3.fpr\endcsname{12{,}997}
\expandafter\def\csname cv@pm.SYNF4.e.S1.a2\endcsname{100.0}
\expandafter\def\csname cvn@pm.SYNF4.e.S1.a2\endcsname{150}
\expandafter\def\csname cvd@pm.SYNF4.e.S1.a2\endcsname{150}
\expandafter\def\csname cvlo@pm.SYNF4.e.S1.a2\endcsname{97.6}
\expandafter\def\csname cvhi@pm.SYNF4.e.S1.a2\endcsname{100}
\expandafter\def\csname cv@pm.SYNF4.e.S1.a2.fpr\endcsname{1.1}
\expandafter\def\csname cvd@pm.SYNF4.e.S1.a2.fpr\endcsname{12{,}997}
\expandafter\def\csname cv@pm.SYNF4.e.S1.a3\endcsname{100.0}
\expandafter\def\csname cvn@pm.SYNF4.e.S1.a3\endcsname{150}
\expandafter\def\csname cvd@pm.SYNF4.e.S1.a3\endcsname{150}
\expandafter\def\csname cvlo@pm.SYNF4.e.S1.a3\endcsname{97.6}
\expandafter\def\csname cvhi@pm.SYNF4.e.S1.a3\endcsname{100}
\expandafter\def\csname cv@pm.SYNF4.e.S1.a3.fpr\endcsname{0.10}
\expandafter\def\csname cvd@pm.SYNF4.e.S1.a3.fpr\endcsname{12{,}997}
\expandafter\def\csname cv@pm.SYNF4.e.S2.a2\endcsname{96.5}
\expandafter\def\csname cvn@pm.SYNF4.e.S2.a2\endcsname{136}
\expandafter\def\csname cvd@pm.SYNF4.e.S2.a2\endcsname{141}
\expandafter\def\csname cvlo@pm.SYNF4.e.S2.a2\endcsname{91.9}
\expandafter\def\csname cvhi@pm.SYNF4.e.S2.a2\endcsname{98.8}
\expandafter\def\csname cv@pm.SYNF4.e.S2.a2.fpr\endcsname{1.1}
\expandafter\def\csname cvd@pm.SYNF4.e.S2.a2.fpr\endcsname{12{,}997}
\expandafter\def\csname cv@pm.SYNF4.e.S2.a3\endcsname{90.1}
\expandafter\def\csname cvn@pm.SYNF4.e.S2.a3\endcsname{127}
\expandafter\def\csname cvd@pm.SYNF4.e.S2.a3\endcsname{141}
\expandafter\def\csname cvlo@pm.SYNF4.e.S2.a3\endcsname{83.9}
\expandafter\def\csname cvhi@pm.SYNF4.e.S2.a3\endcsname{94.5}
\expandafter\def\csname cv@pm.SYNF4.e.S2.a3.fpr\endcsname{0.10}
\expandafter\def\csname cvd@pm.SYNF4.e.S2.a3.fpr\endcsname{12{,}997}
\expandafter\def\csname cv@pm.SYNF4.e.S3.a2\endcsname{99.3}
\expandafter\def\csname cvn@pm.SYNF4.e.S3.a2\endcsname{138}
\expandafter\def\csname cvd@pm.SYNF4.e.S3.a2\endcsname{139}
\expandafter\def\csname cvlo@pm.SYNF4.e.S3.a2\endcsname{96.1}
\expandafter\def\csname cvhi@pm.SYNF4.e.S3.a2\endcsname{100.0}
\expandafter\def\csname cv@pm.SYNF4.e.S3.a2.fpr\endcsname{1.1}
\expandafter\def\csname cvd@pm.SYNF4.e.S3.a2.fpr\endcsname{12{,}997}
\expandafter\def\csname cv@pm.SYNF4.e.S3.a3\endcsname{98.6}
\expandafter\def\csname cvn@pm.SYNF4.e.S3.a3\endcsname{137}
\expandafter\def\csname cvd@pm.SYNF4.e.S3.a3\endcsname{139}
\expandafter\def\csname cvlo@pm.SYNF4.e.S3.a3\endcsname{94.9}
\expandafter\def\csname cvhi@pm.SYNF4.e.S3.a3\endcsname{99.8}
\expandafter\def\csname cv@pm.SYNF4.e.S3.a3.fpr\endcsname{0.10}
\expandafter\def\csname cvd@pm.SYNF4.e.S3.a3.fpr\endcsname{12{,}997}
\expandafter\def\csname cv@pm.SYNF4.e.S4.a2\endcsname{2.0}
\expandafter\def\csname cvn@pm.SYNF4.e.S4.a2\endcsname{1}
\expandafter\def\csname cvd@pm.SYNF4.e.S4.a2\endcsname{50}
\expandafter\def\csname cvlo@pm.SYNF4.e.S4.a2\endcsname{0.051}
\expandafter\def\csname cvhi@pm.SYNF4.e.S4.a2\endcsname{10.6}
\expandafter\def\csname cv@pm.SYNF4.e.S4.a2.fpr\endcsname{1.1}
\expandafter\def\csname cvd@pm.SYNF4.e.S4.a2.fpr\endcsname{12{,}997}
\expandafter\def\csname cv@pm.SYNF4.e.S4.a3\endcsname{0.0}
\expandafter\def\csname cvn@pm.SYNF4.e.S4.a3\endcsname{0}
\expandafter\def\csname cvd@pm.SYNF4.e.S4.a3\endcsname{50}
\expandafter\def\csname cvlo@pm.SYNF4.e.S4.a3\endcsname{0}
\expandafter\def\csname cvhi@pm.SYNF4.e.S4.a3\endcsname{7.1}
\expandafter\def\csname cv@pm.SYNF4.e.S4.a3.fpr\endcsname{0.10}
\expandafter\def\csname cvd@pm.SYNF4.e.S4.a3.fpr\endcsname{12{,}997}
\expandafter\def\csname cv@pm.TBHF3.c.S0.a2\endcsname{31.5}
\expandafter\def\csname cvn@pm.TBHF3.c.S0.a2\endcsname{34}
\expandafter\def\csname cvd@pm.TBHF3.c.S0.a2\endcsname{108}
\expandafter\def\csname cvlo@pm.TBHF3.c.S0.a2\endcsname{22.9}
\expandafter\def\csname cvhi@pm.TBHF3.c.S0.a2\endcsname{41.1}
\expandafter\def\csname cv@pm.TBHF3.c.S0.a2.fpr\endcsname{1.3}
\expandafter\def\csname cvd@pm.TBHF3.c.S0.a2.fpr\endcsname{2{,}684}
\expandafter\def\csname cv@pm.TBHF3.c.S0.a3\endcsname{11.1}
\expandafter\def\csname cvn@pm.TBHF3.c.S0.a3\endcsname{12}
\expandafter\def\csname cvd@pm.TBHF3.c.S0.a3\endcsname{108}
\expandafter\def\csname cvlo@pm.TBHF3.c.S0.a3\endcsname{5.9}
\expandafter\def\csname cvhi@pm.TBHF3.c.S0.a3\endcsname{18.6}
\expandafter\def\csname cv@pm.TBHF3.c.S0.a3.fpr\endcsname{0.11}
\expandafter\def\csname cvd@pm.TBHF3.c.S0.a3.fpr\endcsname{2{,}684}
\expandafter\def\csname cv@pm.TBHF3.c.S1.a2\endcsname{23.1}
\expandafter\def\csname cvn@pm.TBHF3.c.S1.a2\endcsname{25}
\expandafter\def\csname cvd@pm.TBHF3.c.S1.a2\endcsname{108}
\expandafter\def\csname cvlo@pm.TBHF3.c.S1.a2\endcsname{15.6}
\expandafter\def\csname cvhi@pm.TBHF3.c.S1.a2\endcsname{32.2}
\expandafter\def\csname cv@pm.TBHF3.c.S1.a2.fpr\endcsname{1.3}
\expandafter\def\csname cvd@pm.TBHF3.c.S1.a2.fpr\endcsname{2{,}684}
\expandafter\def\csname cv@pm.TBHF3.c.S1.a3\endcsname{9.3}
\expandafter\def\csname cvn@pm.TBHF3.c.S1.a3\endcsname{10}
\expandafter\def\csname cvd@pm.TBHF3.c.S1.a3\endcsname{108}
\expandafter\def\csname cvlo@pm.TBHF3.c.S1.a3\endcsname{4.5}
\expandafter\def\csname cvhi@pm.TBHF3.c.S1.a3\endcsname{16.4}
\expandafter\def\csname cv@pm.TBHF3.c.S1.a3.fpr\endcsname{0.11}
\expandafter\def\csname cvd@pm.TBHF3.c.S1.a3.fpr\endcsname{2{,}684}
\expandafter\def\csname cv@pm.TBHF3.c.S5.a2\endcsname{12.0}
\expandafter\def\csname cvn@pm.TBHF3.c.S5.a2\endcsname{13}
\expandafter\def\csname cvd@pm.TBHF3.c.S5.a2\endcsname{108}
\expandafter\def\csname cvlo@pm.TBHF3.c.S5.a2\endcsname{6.6}
\expandafter\def\csname cvhi@pm.TBHF3.c.S5.a2\endcsname{19.7}
\expandafter\def\csname cv@pm.TBHF3.c.S5.a2.fpr\endcsname{0.83}
\expandafter\def\csname cvd@pm.TBHF3.c.S5.a2.fpr\endcsname{2{,}643}
\expandafter\def\csname cv@pm.TBHF3.c.S5.a3\endcsname{2.8}
\expandafter\def\csname cvn@pm.TBHF3.c.S5.a3\endcsname{3}
\expandafter\def\csname cvd@pm.TBHF3.c.S5.a3\endcsname{108}
\expandafter\def\csname cvlo@pm.TBHF3.c.S5.a3\endcsname{0.58}
\expandafter\def\csname cvhi@pm.TBHF3.c.S5.a3\endcsname{7.9}
\expandafter\def\csname cv@pm.TBHF3.c.S5.a3.fpr\endcsname{0.19}
\expandafter\def\csname cvd@pm.TBHF3.c.S5.a3.fpr\endcsname{2{,}643}
\expandafter\def\csname cv@pm.TBHF3.c.S6.a2\endcsname{1.9}
\expandafter\def\csname cvn@pm.TBHF3.c.S6.a2\endcsname{2}
\expandafter\def\csname cvd@pm.TBHF3.c.S6.a2\endcsname{108}
\expandafter\def\csname cvlo@pm.TBHF3.c.S6.a2\endcsname{0.23}
\expandafter\def\csname cvhi@pm.TBHF3.c.S6.a2\endcsname{6.5}
\expandafter\def\csname cv@pm.TBHF3.c.S6.a2.fpr\endcsname{1.3}
\expandafter\def\csname cvd@pm.TBHF3.c.S6.a2.fpr\endcsname{2{,}703}
\expandafter\def\csname cv@pm.TBHF3.c.S6.a3\endcsname{0.0}
\expandafter\def\csname cvn@pm.TBHF3.c.S6.a3\endcsname{0}
\expandafter\def\csname cvd@pm.TBHF3.c.S6.a3\endcsname{108}
\expandafter\def\csname cvlo@pm.TBHF3.c.S6.a3\endcsname{0}
\expandafter\def\csname cvhi@pm.TBHF3.c.S6.a3\endcsname{3.4}
\expandafter\def\csname cv@pm.TBHF3.c.S6.a3.fpr\endcsname{0.074}
\expandafter\def\csname cvd@pm.TBHF3.c.S6.a3.fpr\endcsname{2{,}703}
\expandafter\def\csname cv@pm.TBHF3.e.S0.a2\endcsname{100.0}
\expandafter\def\csname cvn@pm.TBHF3.e.S0.a2\endcsname{149}
\expandafter\def\csname cvd@pm.TBHF3.e.S0.a2\endcsname{149}
\expandafter\def\csname cvlo@pm.TBHF3.e.S0.a2\endcsname{97.6}
\expandafter\def\csname cvhi@pm.TBHF3.e.S0.a2\endcsname{100}
\expandafter\def\csname cv@pm.TBHF3.e.S0.a2.fpr\endcsname{1.3}
\expandafter\def\csname cvd@pm.TBHF3.e.S0.a2.fpr\endcsname{12{,}997}
\expandafter\def\csname cv@pm.TBHF3.e.S0.a3\endcsname{100.0}
\expandafter\def\csname cvn@pm.TBHF3.e.S0.a3\endcsname{149}
\expandafter\def\csname cvd@pm.TBHF3.e.S0.a3\endcsname{149}
\expandafter\def\csname cvlo@pm.TBHF3.e.S0.a3\endcsname{97.6}
\expandafter\def\csname cvhi@pm.TBHF3.e.S0.a3\endcsname{100}
\expandafter\def\csname cv@pm.TBHF3.e.S0.a3.fpr\endcsname{0.12}
\expandafter\def\csname cvd@pm.TBHF3.e.S0.a3.fpr\endcsname{12{,}997}
\expandafter\def\csname cv@pm.TBHF3.e.S1.a2\endcsname{100.0}
\expandafter\def\csname cvn@pm.TBHF3.e.S1.a2\endcsname{149}
\expandafter\def\csname cvd@pm.TBHF3.e.S1.a2\endcsname{149}
\expandafter\def\csname cvlo@pm.TBHF3.e.S1.a2\endcsname{97.6}
\expandafter\def\csname cvhi@pm.TBHF3.e.S1.a2\endcsname{100}
\expandafter\def\csname cv@pm.TBHF3.e.S1.a2.fpr\endcsname{1.3}
\expandafter\def\csname cvd@pm.TBHF3.e.S1.a2.fpr\endcsname{12{,}997}
\expandafter\def\csname cv@pm.TBHF3.e.S1.a3\endcsname{100.0}
\expandafter\def\csname cvn@pm.TBHF3.e.S1.a3\endcsname{149}
\expandafter\def\csname cvd@pm.TBHF3.e.S1.a3\endcsname{149}
\expandafter\def\csname cvlo@pm.TBHF3.e.S1.a3\endcsname{97.6}
\expandafter\def\csname cvhi@pm.TBHF3.e.S1.a3\endcsname{100}
\expandafter\def\csname cv@pm.TBHF3.e.S1.a3.fpr\endcsname{0.12}
\expandafter\def\csname cvd@pm.TBHF3.e.S1.a3.fpr\endcsname{12{,}997}
\expandafter\def\csname cv@pm.TBHF3.e.S2.a2\endcsname{79.3}
\expandafter\def\csname cvn@pm.TBHF3.e.S2.a2\endcsname{111}
\expandafter\def\csname cvd@pm.TBHF3.e.S2.a2\endcsname{140}
\expandafter\def\csname cvlo@pm.TBHF3.e.S2.a2\endcsname{71.6}
\expandafter\def\csname cvhi@pm.TBHF3.e.S2.a2\endcsname{85.7}
\expandafter\def\csname cv@pm.TBHF3.e.S2.a2.fpr\endcsname{1.3}
\expandafter\def\csname cvd@pm.TBHF3.e.S2.a2.fpr\endcsname{12{,}997}
\expandafter\def\csname cv@pm.TBHF3.e.S2.a3\endcsname{59.3}
\expandafter\def\csname cvn@pm.TBHF3.e.S2.a3\endcsname{83}
\expandafter\def\csname cvd@pm.TBHF3.e.S2.a3\endcsname{140}
\expandafter\def\csname cvlo@pm.TBHF3.e.S2.a3\endcsname{50.7}
\expandafter\def\csname cvhi@pm.TBHF3.e.S2.a3\endcsname{67.5}
\expandafter\def\csname cv@pm.TBHF3.e.S2.a3.fpr\endcsname{0.12}
\expandafter\def\csname cvd@pm.TBHF3.e.S2.a3.fpr\endcsname{12{,}997}
\expandafter\def\csname cv@pm.TBHF3.e.S3.a2\endcsname{95.6}
\expandafter\def\csname cvn@pm.TBHF3.e.S3.a2\endcsname{129}
\expandafter\def\csname cvd@pm.TBHF3.e.S3.a2\endcsname{135}
\expandafter\def\csname cvlo@pm.TBHF3.e.S3.a2\endcsname{90.6}
\expandafter\def\csname cvhi@pm.TBHF3.e.S3.a2\endcsname{98.4}
\expandafter\def\csname cv@pm.TBHF3.e.S3.a2.fpr\endcsname{1.3}
\expandafter\def\csname cvd@pm.TBHF3.e.S3.a2.fpr\endcsname{12{,}997}
\expandafter\def\csname cv@pm.TBHF3.e.S3.a3\endcsname{89.6}
\expandafter\def\csname cvn@pm.TBHF3.e.S3.a3\endcsname{121}
\expandafter\def\csname cvd@pm.TBHF3.e.S3.a3\endcsname{135}
\expandafter\def\csname cvlo@pm.TBHF3.e.S3.a3\endcsname{83.2}
\expandafter\def\csname cvhi@pm.TBHF3.e.S3.a3\endcsname{94.2}
\expandafter\def\csname cv@pm.TBHF3.e.S3.a3.fpr\endcsname{0.12}
\expandafter\def\csname cvd@pm.TBHF3.e.S3.a3.fpr\endcsname{12{,}997}
\expandafter\def\csname cv@pm.TBHF3.e.S4.a2\endcsname{6.0}
\expandafter\def\csname cvn@pm.TBHF3.e.S4.a2\endcsname{3}
\expandafter\def\csname cvd@pm.TBHF3.e.S4.a2\endcsname{50}
\expandafter\def\csname cvlo@pm.TBHF3.e.S4.a2\endcsname{1.3}
\expandafter\def\csname cvhi@pm.TBHF3.e.S4.a2\endcsname{16.5}
\expandafter\def\csname cv@pm.TBHF3.e.S4.a2.fpr\endcsname{1.3}
\expandafter\def\csname cvd@pm.TBHF3.e.S4.a2.fpr\endcsname{12{,}997}
\expandafter\def\csname cv@pm.TBHF3.e.S4.a3\endcsname{2.0}
\expandafter\def\csname cvn@pm.TBHF3.e.S4.a3\endcsname{1}
\expandafter\def\csname cvd@pm.TBHF3.e.S4.a3\endcsname{50}
\expandafter\def\csname cvlo@pm.TBHF3.e.S4.a3\endcsname{0.051}
\expandafter\def\csname cvhi@pm.TBHF3.e.S4.a3\endcsname{10.6}
\expandafter\def\csname cv@pm.TBHF3.e.S4.a3.fpr\endcsname{0.12}
\expandafter\def\csname cvd@pm.TBHF3.e.S4.a3.fpr\endcsname{12{,}997}
\expandafter\def\csname cv@pm.TBKGWX4s.c.S0.a2\endcsname{21.6}
\expandafter\def\csname cvn@pm.TBKGWX4s.c.S0.a2\endcsname{25}
\expandafter\def\csname cvd@pm.TBKGWX4s.c.S0.a2\endcsname{116}
\expandafter\def\csname cvlo@pm.TBKGWX4s.c.S0.a2\endcsname{14.5}
\expandafter\def\csname cvhi@pm.TBKGWX4s.c.S0.a2\endcsname{30.1}
\expandafter\def\csname cv@pm.TBKGWX4s.c.S0.a2.fpr\endcsname{0.82}
\expandafter\def\csname cvd@pm.TBKGWX4s.c.S0.a2.fpr\endcsname{2{,}684}
\expandafter\def\csname cv@pm.TBKGWX4s.c.S0.a3\endcsname{5.2}
\expandafter\def\csname cvn@pm.TBKGWX4s.c.S0.a3\endcsname{6}
\expandafter\def\csname cvd@pm.TBKGWX4s.c.S0.a3\endcsname{116}
\expandafter\def\csname cvlo@pm.TBKGWX4s.c.S0.a3\endcsname{1.9}
\expandafter\def\csname cvhi@pm.TBKGWX4s.c.S0.a3\endcsname{10.9}
\expandafter\def\csname cv@pm.TBKGWX4s.c.S0.a3.fpr\endcsname{0}
\expandafter\def\csname cvd@pm.TBKGWX4s.c.S0.a3.fpr\endcsname{2{,}684}
\expandafter\def\csname cv@pm.TBKGWX4s.c.S1.a2\endcsname{19.0}
\expandafter\def\csname cvn@pm.TBKGWX4s.c.S1.a2\endcsname{22}
\expandafter\def\csname cvd@pm.TBKGWX4s.c.S1.a2\endcsname{116}
\expandafter\def\csname cvlo@pm.TBKGWX4s.c.S1.a2\endcsname{12.3}
\expandafter\def\csname cvhi@pm.TBKGWX4s.c.S1.a2\endcsname{27.3}
\expandafter\def\csname cv@pm.TBKGWX4s.c.S1.a2.fpr\endcsname{0.82}
\expandafter\def\csname cvd@pm.TBKGWX4s.c.S1.a2.fpr\endcsname{2{,}684}
\expandafter\def\csname cv@pm.TBKGWX4s.c.S1.a3\endcsname{3.4}
\expandafter\def\csname cvn@pm.TBKGWX4s.c.S1.a3\endcsname{4}
\expandafter\def\csname cvd@pm.TBKGWX4s.c.S1.a3\endcsname{116}
\expandafter\def\csname cvlo@pm.TBKGWX4s.c.S1.a3\endcsname{0.95}
\expandafter\def\csname cvhi@pm.TBKGWX4s.c.S1.a3\endcsname{8.6}
\expandafter\def\csname cv@pm.TBKGWX4s.c.S1.a3.fpr\endcsname{0}
\expandafter\def\csname cvd@pm.TBKGWX4s.c.S1.a3.fpr\endcsname{2{,}684}
\expandafter\def\csname cv@pm.TBKGWX4s.e.S0.a2\endcsname{100.0}
\expandafter\def\csname cvn@pm.TBKGWX4s.e.S0.a2\endcsname{149}
\expandafter\def\csname cvd@pm.TBKGWX4s.e.S0.a2\endcsname{149}
\expandafter\def\csname cvlo@pm.TBKGWX4s.e.S0.a2\endcsname{97.6}
\expandafter\def\csname cvhi@pm.TBKGWX4s.e.S0.a2\endcsname{100}
\expandafter\def\csname cv@pm.TBKGWX4s.e.S0.a2.fpr\endcsname{0.82}
\expandafter\def\csname cvd@pm.TBKGWX4s.e.S0.a2.fpr\endcsname{12{,}997}
\expandafter\def\csname cv@pm.TBKGWX4s.e.S0.a3\endcsname{100.0}
\expandafter\def\csname cvn@pm.TBKGWX4s.e.S0.a3\endcsname{149}
\expandafter\def\csname cvd@pm.TBKGWX4s.e.S0.a3\endcsname{149}
\expandafter\def\csname cvlo@pm.TBKGWX4s.e.S0.a3\endcsname{97.6}
\expandafter\def\csname cvhi@pm.TBKGWX4s.e.S0.a3\endcsname{100}
\expandafter\def\csname cv@pm.TBKGWX4s.e.S0.a3.fpr\endcsname{0.077}
\expandafter\def\csname cvd@pm.TBKGWX4s.e.S0.a3.fpr\endcsname{12{,}997}
\expandafter\def\csname cv@pm.TBKGWX4s.e.S1.a2\endcsname{100.0}
\expandafter\def\csname cvn@pm.TBKGWX4s.e.S1.a2\endcsname{149}
\expandafter\def\csname cvd@pm.TBKGWX4s.e.S1.a2\endcsname{149}
\expandafter\def\csname cvlo@pm.TBKGWX4s.e.S1.a2\endcsname{97.6}
\expandafter\def\csname cvhi@pm.TBKGWX4s.e.S1.a2\endcsname{100}
\expandafter\def\csname cv@pm.TBKGWX4s.e.S1.a2.fpr\endcsname{0.82}
\expandafter\def\csname cvd@pm.TBKGWX4s.e.S1.a2.fpr\endcsname{12{,}997}
\expandafter\def\csname cv@pm.TBKGWX4s.e.S1.a3\endcsname{100.0}
\expandafter\def\csname cvn@pm.TBKGWX4s.e.S1.a3\endcsname{149}
\expandafter\def\csname cvd@pm.TBKGWX4s.e.S1.a3\endcsname{149}
\expandafter\def\csname cvlo@pm.TBKGWX4s.e.S1.a3\endcsname{97.6}
\expandafter\def\csname cvhi@pm.TBKGWX4s.e.S1.a3\endcsname{100}
\expandafter\def\csname cv@pm.TBKGWX4s.e.S1.a3.fpr\endcsname{0.077}
\expandafter\def\csname cvd@pm.TBKGWX4s.e.S1.a3.fpr\endcsname{12{,}997}
\expandafter\def\csname cv@pm.TBKGWX4s.e.S2.a2\endcsname{74.8}
\expandafter\def\csname cvn@pm.TBKGWX4s.e.S2.a2\endcsname{104}
\expandafter\def\csname cvd@pm.TBKGWX4s.e.S2.a2\endcsname{139}
\expandafter\def\csname cvlo@pm.TBKGWX4s.e.S2.a2\endcsname{66.8}
\expandafter\def\csname cvhi@pm.TBKGWX4s.e.S2.a2\endcsname{81.8}
\expandafter\def\csname cv@pm.TBKGWX4s.e.S2.a2.fpr\endcsname{0.82}
\expandafter\def\csname cvd@pm.TBKGWX4s.e.S2.a2.fpr\endcsname{12{,}997}
\expandafter\def\csname cv@pm.TBKGWX4s.e.S2.a3\endcsname{61.9}
\expandafter\def\csname cvn@pm.TBKGWX4s.e.S2.a3\endcsname{86}
\expandafter\def\csname cvd@pm.TBKGWX4s.e.S2.a3\endcsname{139}
\expandafter\def\csname cvlo@pm.TBKGWX4s.e.S2.a3\endcsname{53.3}
\expandafter\def\csname cvhi@pm.TBKGWX4s.e.S2.a3\endcsname{70.0}
\expandafter\def\csname cv@pm.TBKGWX4s.e.S2.a3.fpr\endcsname{0.077}
\expandafter\def\csname cvd@pm.TBKGWX4s.e.S2.a3.fpr\endcsname{12{,}997}
\expandafter\def\csname cv@pm.TBKGWX4s.e.S3.a2\endcsname{91.2}
\expandafter\def\csname cvn@pm.TBKGWX4s.e.S3.a2\endcsname{125}
\expandafter\def\csname cvd@pm.TBKGWX4s.e.S3.a2\endcsname{137}
\expandafter\def\csname cvlo@pm.TBKGWX4s.e.S3.a2\endcsname{85.2}
\expandafter\def\csname cvhi@pm.TBKGWX4s.e.S3.a2\endcsname{95.4}
\expandafter\def\csname cv@pm.TBKGWX4s.e.S3.a2.fpr\endcsname{0.82}
\expandafter\def\csname cvd@pm.TBKGWX4s.e.S3.a2.fpr\endcsname{12{,}997}
\expandafter\def\csname cv@pm.TBKGWX4s.e.S3.a3\endcsname{88.3}
\expandafter\def\csname cvn@pm.TBKGWX4s.e.S3.a3\endcsname{121}
\expandafter\def\csname cvd@pm.TBKGWX4s.e.S3.a3\endcsname{137}
\expandafter\def\csname cvlo@pm.TBKGWX4s.e.S3.a3\endcsname{81.7}
\expandafter\def\csname cvhi@pm.TBKGWX4s.e.S3.a3\endcsname{93.2}
\expandafter\def\csname cv@pm.TBKGWX4s.e.S3.a3.fpr\endcsname{0.077}
\expandafter\def\csname cvd@pm.TBKGWX4s.e.S3.a3.fpr\endcsname{12{,}997}
\expandafter\def\csname cv@pm.TBKGWX4s.e.S4.a2\endcsname{10.0}
\expandafter\def\csname cvn@pm.TBKGWX4s.e.S4.a2\endcsname{5}
\expandafter\def\csname cvd@pm.TBKGWX4s.e.S4.a2\endcsname{50}
\expandafter\def\csname cvlo@pm.TBKGWX4s.e.S4.a2\endcsname{3.3}
\expandafter\def\csname cvhi@pm.TBKGWX4s.e.S4.a2\endcsname{21.8}
\expandafter\def\csname cv@pm.TBKGWX4s.e.S4.a2.fpr\endcsname{0.82}
\expandafter\def\csname cvd@pm.TBKGWX4s.e.S4.a2.fpr\endcsname{12{,}997}
\expandafter\def\csname cv@pm.TBKGWX4s.e.S4.a3\endcsname{2.0}
\expandafter\def\csname cvn@pm.TBKGWX4s.e.S4.a3\endcsname{1}
\expandafter\def\csname cvd@pm.TBKGWX4s.e.S4.a3\endcsname{50}
\expandafter\def\csname cvlo@pm.TBKGWX4s.e.S4.a3\endcsname{0.051}
\expandafter\def\csname cvhi@pm.TBKGWX4s.e.S4.a3\endcsname{10.6}
\expandafter\def\csname cv@pm.TBKGWX4s.e.S4.a3.fpr\endcsname{0.077}
\expandafter\def\csname cvd@pm.TBKGWX4s.e.S4.a3.fpr\endcsname{12{,}997}
\expandafter\def\csname cv@pm.TBMLEXP.c.S0.a2\endcsname{43.6}
\expandafter\def\csname cvn@pm.TBMLEXP.c.S0.a2\endcsname{48}
\expandafter\def\csname cvd@pm.TBMLEXP.c.S0.a2\endcsname{110}
\expandafter\def\csname cvlo@pm.TBMLEXP.c.S0.a2\endcsname{34.2}
\expandafter\def\csname cvhi@pm.TBMLEXP.c.S0.a2\endcsname{53.4}
\expandafter\def\csname cv@pm.TBMLEXP.c.S0.a2.fpr\endcsname{1.1}
\expandafter\def\csname cvd@pm.TBMLEXP.c.S0.a2.fpr\endcsname{2{,}684}
\expandafter\def\csname cv@pm.TBMLEXP.c.S0.a3\endcsname{32.7}
\expandafter\def\csname cvn@pm.TBMLEXP.c.S0.a3\endcsname{36}
\expandafter\def\csname cvd@pm.TBMLEXP.c.S0.a3\endcsname{110}
\expandafter\def\csname cvlo@pm.TBMLEXP.c.S0.a3\endcsname{24.1}
\expandafter\def\csname cvhi@pm.TBMLEXP.c.S0.a3\endcsname{42.3}
\expandafter\def\csname cv@pm.TBMLEXP.c.S0.a3.fpr\endcsname{0.15}
\expandafter\def\csname cvd@pm.TBMLEXP.c.S0.a3.fpr\endcsname{2{,}684}
\expandafter\def\csname cv@pm.TBMLEXP.c.S1.a2\endcsname{36.4}
\expandafter\def\csname cvn@pm.TBMLEXP.c.S1.a2\endcsname{40}
\expandafter\def\csname cvd@pm.TBMLEXP.c.S1.a2\endcsname{110}
\expandafter\def\csname cvlo@pm.TBMLEXP.c.S1.a2\endcsname{27.4}
\expandafter\def\csname cvhi@pm.TBMLEXP.c.S1.a2\endcsname{46.1}
\expandafter\def\csname cv@pm.TBMLEXP.c.S1.a2.fpr\endcsname{1.1}
\expandafter\def\csname cvd@pm.TBMLEXP.c.S1.a2.fpr\endcsname{2{,}684}
\expandafter\def\csname cv@pm.TBMLEXP.c.S1.a3\endcsname{26.4}
\expandafter\def\csname cvn@pm.TBMLEXP.c.S1.a3\endcsname{29}
\expandafter\def\csname cvd@pm.TBMLEXP.c.S1.a3\endcsname{110}
\expandafter\def\csname cvlo@pm.TBMLEXP.c.S1.a3\endcsname{18.4}
\expandafter\def\csname cvhi@pm.TBMLEXP.c.S1.a3\endcsname{35.6}
\expandafter\def\csname cv@pm.TBMLEXP.c.S1.a3.fpr\endcsname{0.15}
\expandafter\def\csname cvd@pm.TBMLEXP.c.S1.a3.fpr\endcsname{2{,}684}
\expandafter\def\csname cv@pm.TBMLEXP.c.S5.a2\endcsname{23.6}
\expandafter\def\csname cvn@pm.TBMLEXP.c.S5.a2\endcsname{26}
\expandafter\def\csname cvd@pm.TBMLEXP.c.S5.a2\endcsname{110}
\expandafter\def\csname cvlo@pm.TBMLEXP.c.S5.a2\endcsname{16.1}
\expandafter\def\csname cvhi@pm.TBMLEXP.c.S5.a2\endcsname{32.7}
\expandafter\def\csname cv@pm.TBMLEXP.c.S5.a2.fpr\endcsname{1.4}
\expandafter\def\csname cvd@pm.TBMLEXP.c.S5.a2.fpr\endcsname{2{,}643}
\expandafter\def\csname cv@pm.TBMLEXP.c.S5.a3\endcsname{10.0}
\expandafter\def\csname cvn@pm.TBMLEXP.c.S5.a3\endcsname{11}
\expandafter\def\csname cvd@pm.TBMLEXP.c.S5.a3\endcsname{110}
\expandafter\def\csname cvlo@pm.TBMLEXP.c.S5.a3\endcsname{5.1}
\expandafter\def\csname cvhi@pm.TBMLEXP.c.S5.a3\endcsname{17.2}
\expandafter\def\csname cv@pm.TBMLEXP.c.S5.a3.fpr\endcsname{0}
\expandafter\def\csname cvd@pm.TBMLEXP.c.S5.a3.fpr\endcsname{2{,}643}
\expandafter\def\csname cv@pm.TBMLEXP.c.S6.a2\endcsname{2.7}
\expandafter\def\csname cvn@pm.TBMLEXP.c.S6.a2\endcsname{3}
\expandafter\def\csname cvd@pm.TBMLEXP.c.S6.a2\endcsname{110}
\expandafter\def\csname cvlo@pm.TBMLEXP.c.S6.a2\endcsname{0.57}
\expandafter\def\csname cvhi@pm.TBMLEXP.c.S6.a2\endcsname{7.8}
\expandafter\def\csname cv@pm.TBMLEXP.c.S6.a2.fpr\endcsname{1.2}
\expandafter\def\csname cvd@pm.TBMLEXP.c.S6.a2.fpr\endcsname{2{,}703}
\expandafter\def\csname cv@pm.TBMLEXP.c.S6.a3\endcsname{0.91}
\expandafter\def\csname cvn@pm.TBMLEXP.c.S6.a3\endcsname{1}
\expandafter\def\csname cvd@pm.TBMLEXP.c.S6.a3\endcsname{110}
\expandafter\def\csname cvlo@pm.TBMLEXP.c.S6.a3\endcsname{0.023}
\expandafter\def\csname cvhi@pm.TBMLEXP.c.S6.a3\endcsname{5.0}
\expandafter\def\csname cv@pm.TBMLEXP.c.S6.a3.fpr\endcsname{0.30}
\expandafter\def\csname cvd@pm.TBMLEXP.c.S6.a3.fpr\endcsname{2{,}703}
\expandafter\def\csname cv@pm.TBMLEXP.e.S0.a2\endcsname{100.0}
\expandafter\def\csname cvn@pm.TBMLEXP.e.S0.a2\endcsname{150}
\expandafter\def\csname cvd@pm.TBMLEXP.e.S0.a2\endcsname{150}
\expandafter\def\csname cvlo@pm.TBMLEXP.e.S0.a2\endcsname{97.6}
\expandafter\def\csname cvhi@pm.TBMLEXP.e.S0.a2\endcsname{100}
\expandafter\def\csname cv@pm.TBMLEXP.e.S0.a2.fpr\endcsname{0.93}
\expandafter\def\csname cvd@pm.TBMLEXP.e.S0.a2.fpr\endcsname{12{,}997}
\expandafter\def\csname cv@pm.TBMLEXP.e.S0.a3\endcsname{100.0}
\expandafter\def\csname cvn@pm.TBMLEXP.e.S0.a3\endcsname{150}
\expandafter\def\csname cvd@pm.TBMLEXP.e.S0.a3\endcsname{150}
\expandafter\def\csname cvlo@pm.TBMLEXP.e.S0.a3\endcsname{97.6}
\expandafter\def\csname cvhi@pm.TBMLEXP.e.S0.a3\endcsname{100}
\expandafter\def\csname cv@pm.TBMLEXP.e.S0.a3.fpr\endcsname{0.085}
\expandafter\def\csname cvd@pm.TBMLEXP.e.S0.a3.fpr\endcsname{12{,}997}
\expandafter\def\csname cv@pm.TBMLEXP.e.S1.a2\endcsname{100.0}
\expandafter\def\csname cvn@pm.TBMLEXP.e.S1.a2\endcsname{150}
\expandafter\def\csname cvd@pm.TBMLEXP.e.S1.a2\endcsname{150}
\expandafter\def\csname cvlo@pm.TBMLEXP.e.S1.a2\endcsname{97.6}
\expandafter\def\csname cvhi@pm.TBMLEXP.e.S1.a2\endcsname{100}
\expandafter\def\csname cv@pm.TBMLEXP.e.S1.a2.fpr\endcsname{0.93}
\expandafter\def\csname cvd@pm.TBMLEXP.e.S1.a2.fpr\endcsname{12{,}997}
\expandafter\def\csname cv@pm.TBMLEXP.e.S1.a3\endcsname{100.0}
\expandafter\def\csname cvn@pm.TBMLEXP.e.S1.a3\endcsname{150}
\expandafter\def\csname cvd@pm.TBMLEXP.e.S1.a3\endcsname{150}
\expandafter\def\csname cvlo@pm.TBMLEXP.e.S1.a3\endcsname{97.6}
\expandafter\def\csname cvhi@pm.TBMLEXP.e.S1.a3\endcsname{100}
\expandafter\def\csname cv@pm.TBMLEXP.e.S1.a3.fpr\endcsname{0.085}
\expandafter\def\csname cvd@pm.TBMLEXP.e.S1.a3.fpr\endcsname{12{,}997}
\expandafter\def\csname cv@pm.TBMLEXP.e.S2.a2\endcsname{99.3}
\expandafter\def\csname cvn@pm.TBMLEXP.e.S2.a2\endcsname{138}
\expandafter\def\csname cvd@pm.TBMLEXP.e.S2.a2\endcsname{139}
\expandafter\def\csname cvlo@pm.TBMLEXP.e.S2.a2\endcsname{96.1}
\expandafter\def\csname cvhi@pm.TBMLEXP.e.S2.a2\endcsname{100.0}
\expandafter\def\csname cv@pm.TBMLEXP.e.S2.a2.fpr\endcsname{0.93}
\expandafter\def\csname cvd@pm.TBMLEXP.e.S2.a2.fpr\endcsname{12{,}997}
\expandafter\def\csname cv@pm.TBMLEXP.e.S2.a3\endcsname{97.1}
\expandafter\def\csname cvn@pm.TBMLEXP.e.S2.a3\endcsname{135}
\expandafter\def\csname cvd@pm.TBMLEXP.e.S2.a3\endcsname{139}
\expandafter\def\csname cvlo@pm.TBMLEXP.e.S2.a3\endcsname{92.8}
\expandafter\def\csname cvhi@pm.TBMLEXP.e.S2.a3\endcsname{99.2}
\expandafter\def\csname cv@pm.TBMLEXP.e.S2.a3.fpr\endcsname{0.085}
\expandafter\def\csname cvd@pm.TBMLEXP.e.S2.a3.fpr\endcsname{12{,}997}
\expandafter\def\csname cv@pm.TBMLEXP.e.S3.a2\endcsname{99.3}
\expandafter\def\csname cvn@pm.TBMLEXP.e.S3.a2\endcsname{137}
\expandafter\def\csname cvd@pm.TBMLEXP.e.S3.a2\endcsname{138}
\expandafter\def\csname cvlo@pm.TBMLEXP.e.S3.a2\endcsname{96.0}
\expandafter\def\csname cvhi@pm.TBMLEXP.e.S3.a2\endcsname{100.0}
\expandafter\def\csname cv@pm.TBMLEXP.e.S3.a2.fpr\endcsname{0.93}
\expandafter\def\csname cvd@pm.TBMLEXP.e.S3.a2.fpr\endcsname{12{,}997}
\expandafter\def\csname cv@pm.TBMLEXP.e.S3.a3\endcsname{99.3}
\expandafter\def\csname cvn@pm.TBMLEXP.e.S3.a3\endcsname{137}
\expandafter\def\csname cvd@pm.TBMLEXP.e.S3.a3\endcsname{138}
\expandafter\def\csname cvlo@pm.TBMLEXP.e.S3.a3\endcsname{96.0}
\expandafter\def\csname cvhi@pm.TBMLEXP.e.S3.a3\endcsname{100.0}
\expandafter\def\csname cv@pm.TBMLEXP.e.S3.a3.fpr\endcsname{0.085}
\expandafter\def\csname cvd@pm.TBMLEXP.e.S3.a3.fpr\endcsname{12{,}997}
\expandafter\def\csname cv@pm.TBMLEXP.e.S4.a2\endcsname{2.0}
\expandafter\def\csname cvn@pm.TBMLEXP.e.S4.a2\endcsname{1}
\expandafter\def\csname cvd@pm.TBMLEXP.e.S4.a2\endcsname{50}
\expandafter\def\csname cvlo@pm.TBMLEXP.e.S4.a2\endcsname{0.051}
\expandafter\def\csname cvhi@pm.TBMLEXP.e.S4.a2\endcsname{10.6}
\expandafter\def\csname cv@pm.TBMLEXP.e.S4.a2.fpr\endcsname{0.93}
\expandafter\def\csname cvd@pm.TBMLEXP.e.S4.a2.fpr\endcsname{12{,}997}
\expandafter\def\csname cv@pm.TBMLEXP.e.S4.a3\endcsname{2.0}
\expandafter\def\csname cvn@pm.TBMLEXP.e.S4.a3\endcsname{1}
\expandafter\def\csname cvd@pm.TBMLEXP.e.S4.a3\endcsname{50}
\expandafter\def\csname cvlo@pm.TBMLEXP.e.S4.a3\endcsname{0.051}
\expandafter\def\csname cvhi@pm.TBMLEXP.e.S4.a3\endcsname{10.6}
\expandafter\def\csname cv@pm.TBMLEXP.e.S4.a3.fpr\endcsname{0.085}
\expandafter\def\csname cvd@pm.TBMLEXP.e.S4.a3.fpr\endcsname{12{,}997}
\expandafter\def\csname cv@pm.TBMLKGW4.c.S0.a2\endcsname{33.7}
\expandafter\def\csname cvn@pm.TBMLKGW4.c.S0.a2\endcsname{32}
\expandafter\def\csname cvd@pm.TBMLKGW4.c.S0.a2\endcsname{95}
\expandafter\def\csname cvlo@pm.TBMLKGW4.c.S0.a2\endcsname{24.3}
\expandafter\def\csname cvhi@pm.TBMLKGW4.c.S0.a2\endcsname{44.1}
\expandafter\def\csname cv@pm.TBMLKGW4.c.S0.a2.fpr\endcsname{1.0}
\expandafter\def\csname cvd@pm.TBMLKGW4.c.S0.a2.fpr\endcsname{2{,}684}
\expandafter\def\csname cv@pm.TBMLKGW4.c.S0.a3\endcsname{21.1}
\expandafter\def\csname cvn@pm.TBMLKGW4.c.S0.a3\endcsname{20}
\expandafter\def\csname cvd@pm.TBMLKGW4.c.S0.a3\endcsname{95}
\expandafter\def\csname cvlo@pm.TBMLKGW4.c.S0.a3\endcsname{13.4}
\expandafter\def\csname cvhi@pm.TBMLKGW4.c.S0.a3\endcsname{30.6}
\expandafter\def\csname cv@pm.TBMLKGW4.c.S0.a3.fpr\endcsname{0.11}
\expandafter\def\csname cvd@pm.TBMLKGW4.c.S0.a3.fpr\endcsname{2{,}684}
\expandafter\def\csname cv@pm.TBMLKGW4.c.S1.a2\endcsname{31.6}
\expandafter\def\csname cvn@pm.TBMLKGW4.c.S1.a2\endcsname{30}
\expandafter\def\csname cvd@pm.TBMLKGW4.c.S1.a2\endcsname{95}
\expandafter\def\csname cvlo@pm.TBMLKGW4.c.S1.a2\endcsname{22.4}
\expandafter\def\csname cvhi@pm.TBMLKGW4.c.S1.a2\endcsname{41.9}
\expandafter\def\csname cv@pm.TBMLKGW4.c.S1.a2.fpr\endcsname{1.0}
\expandafter\def\csname cvd@pm.TBMLKGW4.c.S1.a2.fpr\endcsname{2{,}684}
\expandafter\def\csname cv@pm.TBMLKGW4.c.S1.a3\endcsname{12.6}
\expandafter\def\csname cvn@pm.TBMLKGW4.c.S1.a3\endcsname{12}
\expandafter\def\csname cvd@pm.TBMLKGW4.c.S1.a3\endcsname{95}
\expandafter\def\csname cvlo@pm.TBMLKGW4.c.S1.a3\endcsname{6.7}
\expandafter\def\csname cvhi@pm.TBMLKGW4.c.S1.a3\endcsname{21.0}
\expandafter\def\csname cv@pm.TBMLKGW4.c.S1.a3.fpr\endcsname{0.11}
\expandafter\def\csname cvd@pm.TBMLKGW4.c.S1.a3.fpr\endcsname{2{,}684}
\expandafter\def\csname cv@pm.TBMLKGW4.c.S5.a2\endcsname{7.4}
\expandafter\def\csname cvn@pm.TBMLKGW4.c.S5.a2\endcsname{7}
\expandafter\def\csname cvd@pm.TBMLKGW4.c.S5.a2\endcsname{95}
\expandafter\def\csname cvlo@pm.TBMLKGW4.c.S5.a2\endcsname{3.0}
\expandafter\def\csname cvhi@pm.TBMLKGW4.c.S5.a2\endcsname{14.6}
\expandafter\def\csname cv@pm.TBMLKGW4.c.S5.a2.fpr\endcsname{0.98}
\expandafter\def\csname cvd@pm.TBMLKGW4.c.S5.a2.fpr\endcsname{2{,}643}
\expandafter\def\csname cv@pm.TBMLKGW4.c.S5.a3\endcsname{4.2}
\expandafter\def\csname cvn@pm.TBMLKGW4.c.S5.a3\endcsname{4}
\expandafter\def\csname cvd@pm.TBMLKGW4.c.S5.a3\endcsname{95}
\expandafter\def\csname cvlo@pm.TBMLKGW4.c.S5.a3\endcsname{1.2}
\expandafter\def\csname cvhi@pm.TBMLKGW4.c.S5.a3\endcsname{10.4}
\expandafter\def\csname cv@pm.TBMLKGW4.c.S5.a3.fpr\endcsname{0.15}
\expandafter\def\csname cvd@pm.TBMLKGW4.c.S5.a3.fpr\endcsname{2{,}643}
\expandafter\def\csname cv@pm.TBMLKGW4.c.S6.a2\endcsname{6.3}
\expandafter\def\csname cvn@pm.TBMLKGW4.c.S6.a2\endcsname{6}
\expandafter\def\csname cvd@pm.TBMLKGW4.c.S6.a2\endcsname{95}
\expandafter\def\csname cvlo@pm.TBMLKGW4.c.S6.a2\endcsname{2.4}
\expandafter\def\csname cvhi@pm.TBMLKGW4.c.S6.a2\endcsname{13.2}
\expandafter\def\csname cv@pm.TBMLKGW4.c.S6.a2.fpr\endcsname{0.81}
\expandafter\def\csname cvd@pm.TBMLKGW4.c.S6.a2.fpr\endcsname{2{,}703}
\expandafter\def\csname cv@pm.TBMLKGW4.c.S6.a3\endcsname{2.1}
\expandafter\def\csname cvn@pm.TBMLKGW4.c.S6.a3\endcsname{2}
\expandafter\def\csname cvd@pm.TBMLKGW4.c.S6.a3\endcsname{95}
\expandafter\def\csname cvlo@pm.TBMLKGW4.c.S6.a3\endcsname{0.26}
\expandafter\def\csname cvhi@pm.TBMLKGW4.c.S6.a3\endcsname{7.4}
\expandafter\def\csname cv@pm.TBMLKGW4.c.S6.a3.fpr\endcsname{0.074}
\expandafter\def\csname cvd@pm.TBMLKGW4.c.S6.a3.fpr\endcsname{2{,}703}
\expandafter\def\csname cv@pm.TBMLKGW4.e.S0.a2\endcsname{100.0}
\expandafter\def\csname cvn@pm.TBMLKGW4.e.S0.a2\endcsname{149}
\expandafter\def\csname cvd@pm.TBMLKGW4.e.S0.a2\endcsname{149}
\expandafter\def\csname cvlo@pm.TBMLKGW4.e.S0.a2\endcsname{97.6}
\expandafter\def\csname cvhi@pm.TBMLKGW4.e.S0.a2\endcsname{100}
\expandafter\def\csname cv@pm.TBMLKGW4.e.S0.a2.fpr\endcsname{0.95}
\expandafter\def\csname cvd@pm.TBMLKGW4.e.S0.a2.fpr\endcsname{12{,}997}
\expandafter\def\csname cv@pm.TBMLKGW4.e.S0.a3\endcsname{100.0}
\expandafter\def\csname cvn@pm.TBMLKGW4.e.S0.a3\endcsname{149}
\expandafter\def\csname cvd@pm.TBMLKGW4.e.S0.a3\endcsname{149}
\expandafter\def\csname cvlo@pm.TBMLKGW4.e.S0.a3\endcsname{97.6}
\expandafter\def\csname cvhi@pm.TBMLKGW4.e.S0.a3\endcsname{100}
\expandafter\def\csname cv@pm.TBMLKGW4.e.S0.a3.fpr\endcsname{0.13}
\expandafter\def\csname cvd@pm.TBMLKGW4.e.S0.a3.fpr\endcsname{12{,}997}
\expandafter\def\csname cv@pm.TBMLKGW4.e.S1.a2\endcsname{100.0}
\expandafter\def\csname cvn@pm.TBMLKGW4.e.S1.a2\endcsname{149}
\expandafter\def\csname cvd@pm.TBMLKGW4.e.S1.a2\endcsname{149}
\expandafter\def\csname cvlo@pm.TBMLKGW4.e.S1.a2\endcsname{97.6}
\expandafter\def\csname cvhi@pm.TBMLKGW4.e.S1.a2\endcsname{100}
\expandafter\def\csname cv@pm.TBMLKGW4.e.S1.a2.fpr\endcsname{0.95}
\expandafter\def\csname cvd@pm.TBMLKGW4.e.S1.a2.fpr\endcsname{12{,}997}
\expandafter\def\csname cv@pm.TBMLKGW4.e.S1.a3\endcsname{100.0}
\expandafter\def\csname cvn@pm.TBMLKGW4.e.S1.a3\endcsname{149}
\expandafter\def\csname cvd@pm.TBMLKGW4.e.S1.a3\endcsname{149}
\expandafter\def\csname cvlo@pm.TBMLKGW4.e.S1.a3\endcsname{97.6}
\expandafter\def\csname cvhi@pm.TBMLKGW4.e.S1.a3\endcsname{100}
\expandafter\def\csname cv@pm.TBMLKGW4.e.S1.a3.fpr\endcsname{0.13}
\expandafter\def\csname cvd@pm.TBMLKGW4.e.S1.a3.fpr\endcsname{12{,}997}
\expandafter\def\csname cv@pm.TBMLKGW4.e.S2.a2\endcsname{80.7}
\expandafter\def\csname cvn@pm.TBMLKGW4.e.S2.a2\endcsname{113}
\expandafter\def\csname cvd@pm.TBMLKGW4.e.S2.a2\endcsname{140}
\expandafter\def\csname cvlo@pm.TBMLKGW4.e.S2.a2\endcsname{73.2}
\expandafter\def\csname cvhi@pm.TBMLKGW4.e.S2.a2\endcsname{86.9}
\expandafter\def\csname cv@pm.TBMLKGW4.e.S2.a2.fpr\endcsname{0.95}
\expandafter\def\csname cvd@pm.TBMLKGW4.e.S2.a2.fpr\endcsname{12{,}997}
\expandafter\def\csname cv@pm.TBMLKGW4.e.S2.a3\endcsname{61.4}
\expandafter\def\csname cvn@pm.TBMLKGW4.e.S2.a3\endcsname{86}
\expandafter\def\csname cvd@pm.TBMLKGW4.e.S2.a3\endcsname{140}
\expandafter\def\csname cvlo@pm.TBMLKGW4.e.S2.a3\endcsname{52.8}
\expandafter\def\csname cvhi@pm.TBMLKGW4.e.S2.a3\endcsname{69.5}
\expandafter\def\csname cv@pm.TBMLKGW4.e.S2.a3.fpr\endcsname{0.13}
\expandafter\def\csname cvd@pm.TBMLKGW4.e.S2.a3.fpr\endcsname{12{,}997}
\expandafter\def\csname cv@pm.TBMLKGW4.e.S3.a2\endcsname{98.6}
\expandafter\def\csname cvn@pm.TBMLKGW4.e.S3.a2\endcsname{136}
\expandafter\def\csname cvd@pm.TBMLKGW4.e.S3.a2\endcsname{138}
\expandafter\def\csname cvlo@pm.TBMLKGW4.e.S3.a2\endcsname{94.9}
\expandafter\def\csname cvhi@pm.TBMLKGW4.e.S3.a2\endcsname{99.8}
\expandafter\def\csname cv@pm.TBMLKGW4.e.S3.a2.fpr\endcsname{0.95}
\expandafter\def\csname cvd@pm.TBMLKGW4.e.S3.a2.fpr\endcsname{12{,}997}
\expandafter\def\csname cv@pm.TBMLKGW4.e.S3.a3\endcsname{94.9}
\expandafter\def\csname cvn@pm.TBMLKGW4.e.S3.a3\endcsname{131}
\expandafter\def\csname cvd@pm.TBMLKGW4.e.S3.a3\endcsname{138}
\expandafter\def\csname cvlo@pm.TBMLKGW4.e.S3.a3\endcsname{89.8}
\expandafter\def\csname cvhi@pm.TBMLKGW4.e.S3.a3\endcsname{97.9}
\expandafter\def\csname cv@pm.TBMLKGW4.e.S3.a3.fpr\endcsname{0.13}
\expandafter\def\csname cvd@pm.TBMLKGW4.e.S3.a3.fpr\endcsname{12{,}997}
\expandafter\def\csname cv@pm.TBMLKGW4.e.S4.a2\endcsname{0.0}
\expandafter\def\csname cvn@pm.TBMLKGW4.e.S4.a2\endcsname{0}
\expandafter\def\csname cvd@pm.TBMLKGW4.e.S4.a2\endcsname{50}
\expandafter\def\csname cvlo@pm.TBMLKGW4.e.S4.a2\endcsname{0}
\expandafter\def\csname cvhi@pm.TBMLKGW4.e.S4.a2\endcsname{7.1}
\expandafter\def\csname cv@pm.TBMLKGW4.e.S4.a2.fpr\endcsname{0.95}
\expandafter\def\csname cvd@pm.TBMLKGW4.e.S4.a2.fpr\endcsname{12{,}997}
\expandafter\def\csname cv@pm.TBMLKGW4.e.S4.a3\endcsname{0.0}
\expandafter\def\csname cvn@pm.TBMLKGW4.e.S4.a3\endcsname{0}
\expandafter\def\csname cvd@pm.TBMLKGW4.e.S4.a3\endcsname{50}
\expandafter\def\csname cvlo@pm.TBMLKGW4.e.S4.a3\endcsname{0}
\expandafter\def\csname cvhi@pm.TBMLKGW4.e.S4.a3\endcsname{7.1}
\expandafter\def\csname cv@pm.TBMLKGW4.e.S4.a3.fpr\endcsname{0.13}
\expandafter\def\csname cvd@pm.TBMLKGW4.e.S4.a3.fpr\endcsname{12{,}997}
\expandafter\def\csname cv@pm.TBMLUNI4.c.S0.a2\endcsname{42.2}
\expandafter\def\csname cvn@pm.TBMLUNI4.c.S0.a2\endcsname{46}
\expandafter\def\csname cvd@pm.TBMLUNI4.c.S0.a2\endcsname{109}
\expandafter\def\csname cvlo@pm.TBMLUNI4.c.S0.a2\endcsname{32.8}
\expandafter\def\csname cvhi@pm.TBMLUNI4.c.S0.a2\endcsname{52.0}
\expandafter\def\csname cv@pm.TBMLUNI4.c.S0.a2.fpr\endcsname{1.0}
\expandafter\def\csname cvd@pm.TBMLUNI4.c.S0.a2.fpr\endcsname{2{,}684}
\expandafter\def\csname cv@pm.TBMLUNI4.c.S0.a3\endcsname{20.2}
\expandafter\def\csname cvn@pm.TBMLUNI4.c.S0.a3\endcsname{22}
\expandafter\def\csname cvd@pm.TBMLUNI4.c.S0.a3\endcsname{109}
\expandafter\def\csname cvlo@pm.TBMLUNI4.c.S0.a3\endcsname{13.1}
\expandafter\def\csname cvhi@pm.TBMLUNI4.c.S0.a3\endcsname{28.9}
\expandafter\def\csname cv@pm.TBMLUNI4.c.S0.a3.fpr\endcsname{0.075}
\expandafter\def\csname cvd@pm.TBMLUNI4.c.S0.a3.fpr\endcsname{2{,}684}
\expandafter\def\csname cv@pm.TBMLUNI4.c.S1.a2\endcsname{44.0}
\expandafter\def\csname cvn@pm.TBMLUNI4.c.S1.a2\endcsname{48}
\expandafter\def\csname cvd@pm.TBMLUNI4.c.S1.a2\endcsname{109}
\expandafter\def\csname cvlo@pm.TBMLUNI4.c.S1.a2\endcsname{34.5}
\expandafter\def\csname cvhi@pm.TBMLUNI4.c.S1.a2\endcsname{53.9}
\expandafter\def\csname cv@pm.TBMLUNI4.c.S1.a2.fpr\endcsname{1.0}
\expandafter\def\csname cvd@pm.TBMLUNI4.c.S1.a2.fpr\endcsname{2{,}684}
\expandafter\def\csname cv@pm.TBMLUNI4.c.S1.a3\endcsname{15.6}
\expandafter\def\csname cvn@pm.TBMLUNI4.c.S1.a3\endcsname{17}
\expandafter\def\csname cvd@pm.TBMLUNI4.c.S1.a3\endcsname{109}
\expandafter\def\csname cvlo@pm.TBMLUNI4.c.S1.a3\endcsname{9.4}
\expandafter\def\csname cvhi@pm.TBMLUNI4.c.S1.a3\endcsname{23.8}
\expandafter\def\csname cv@pm.TBMLUNI4.c.S1.a3.fpr\endcsname{0.075}
\expandafter\def\csname cvd@pm.TBMLUNI4.c.S1.a3.fpr\endcsname{2{,}684}
\expandafter\def\csname cv@pm.TBMLUNI4.c.S5.a2\endcsname{22.2}
\expandafter\def\csname cvn@pm.TBMLUNI4.c.S5.a2\endcsname{24}
\expandafter\def\csname cvd@pm.TBMLUNI4.c.S5.a2\endcsname{108}
\expandafter\def\csname cvlo@pm.TBMLUNI4.c.S5.a2\endcsname{14.8}
\expandafter\def\csname cvhi@pm.TBMLUNI4.c.S5.a2\endcsname{31.2}
\expandafter\def\csname cv@pm.TBMLUNI4.c.S5.a2.fpr\endcsname{1.1}
\expandafter\def\csname cvd@pm.TBMLUNI4.c.S5.a2.fpr\endcsname{2{,}643}
\expandafter\def\csname cv@pm.TBMLUNI4.c.S5.a3\endcsname{2.8}
\expandafter\def\csname cvn@pm.TBMLUNI4.c.S5.a3\endcsname{3}
\expandafter\def\csname cvd@pm.TBMLUNI4.c.S5.a3\endcsname{108}
\expandafter\def\csname cvlo@pm.TBMLUNI4.c.S5.a3\endcsname{0.58}
\expandafter\def\csname cvhi@pm.TBMLUNI4.c.S5.a3\endcsname{7.9}
\expandafter\def\csname cv@pm.TBMLUNI4.c.S5.a3.fpr\endcsname{0.076}
\expandafter\def\csname cvd@pm.TBMLUNI4.c.S5.a3.fpr\endcsname{2{,}643}
\expandafter\def\csname cv@pm.TBMLUNI4.c.S6.a2\endcsname{5.6}
\expandafter\def\csname cvn@pm.TBMLUNI4.c.S6.a2\endcsname{6}
\expandafter\def\csname cvd@pm.TBMLUNI4.c.S6.a2\endcsname{108}
\expandafter\def\csname cvlo@pm.TBMLUNI4.c.S6.a2\endcsname{2.1}
\expandafter\def\csname cvhi@pm.TBMLUNI4.c.S6.a2\endcsname{11.7}
\expandafter\def\csname cv@pm.TBMLUNI4.c.S6.a2.fpr\endcsname{1.1}
\expandafter\def\csname cvd@pm.TBMLUNI4.c.S6.a2.fpr\endcsname{2{,}703}
\expandafter\def\csname cv@pm.TBMLUNI4.c.S6.a3\endcsname{0.93}
\expandafter\def\csname cvn@pm.TBMLUNI4.c.S6.a3\endcsname{1}
\expandafter\def\csname cvd@pm.TBMLUNI4.c.S6.a3\endcsname{108}
\expandafter\def\csname cvlo@pm.TBMLUNI4.c.S6.a3\endcsname{0.023}
\expandafter\def\csname cvhi@pm.TBMLUNI4.c.S6.a3\endcsname{5.1}
\expandafter\def\csname cv@pm.TBMLUNI4.c.S6.a3.fpr\endcsname{0.11}
\expandafter\def\csname cvd@pm.TBMLUNI4.c.S6.a3.fpr\endcsname{2{,}703}
\expandafter\def\csname cv@pm.TBMLUNI4.e.S0.a2\endcsname{99.3}
\expandafter\def\csname cvn@pm.TBMLUNI4.e.S0.a2\endcsname{146}
\expandafter\def\csname cvd@pm.TBMLUNI4.e.S0.a2\endcsname{147}
\expandafter\def\csname cvlo@pm.TBMLUNI4.e.S0.a2\endcsname{96.3}
\expandafter\def\csname cvhi@pm.TBMLUNI4.e.S0.a2\endcsname{100.0}
\expandafter\def\csname cv@pm.TBMLUNI4.e.S0.a2.fpr\endcsname{1.0}
\expandafter\def\csname cvd@pm.TBMLUNI4.e.S0.a2.fpr\endcsname{12{,}997}
\expandafter\def\csname cv@pm.TBMLUNI4.e.S0.a3\endcsname{99.3}
\expandafter\def\csname cvn@pm.TBMLUNI4.e.S0.a3\endcsname{146}
\expandafter\def\csname cvd@pm.TBMLUNI4.e.S0.a3\endcsname{147}
\expandafter\def\csname cvlo@pm.TBMLUNI4.e.S0.a3\endcsname{96.3}
\expandafter\def\csname cvhi@pm.TBMLUNI4.e.S0.a3\endcsname{100.0}
\expandafter\def\csname cv@pm.TBMLUNI4.e.S0.a3.fpr\endcsname{0.062}
\expandafter\def\csname cvd@pm.TBMLUNI4.e.S0.a3.fpr\endcsname{12{,}997}
\expandafter\def\csname cv@pm.TBMLUNI4.e.S1.a2\endcsname{98.6}
\expandafter\def\csname cvn@pm.TBMLUNI4.e.S1.a2\endcsname{145}
\expandafter\def\csname cvd@pm.TBMLUNI4.e.S1.a2\endcsname{147}
\expandafter\def\csname cvlo@pm.TBMLUNI4.e.S1.a2\endcsname{95.2}
\expandafter\def\csname cvhi@pm.TBMLUNI4.e.S1.a2\endcsname{99.8}
\expandafter\def\csname cv@pm.TBMLUNI4.e.S1.a2.fpr\endcsname{1.0}
\expandafter\def\csname cvd@pm.TBMLUNI4.e.S1.a2.fpr\endcsname{12{,}997}
\expandafter\def\csname cv@pm.TBMLUNI4.e.S1.a3\endcsname{98.6}
\expandafter\def\csname cvn@pm.TBMLUNI4.e.S1.a3\endcsname{145}
\expandafter\def\csname cvd@pm.TBMLUNI4.e.S1.a3\endcsname{147}
\expandafter\def\csname cvlo@pm.TBMLUNI4.e.S1.a3\endcsname{95.2}
\expandafter\def\csname cvhi@pm.TBMLUNI4.e.S1.a3\endcsname{99.8}
\expandafter\def\csname cv@pm.TBMLUNI4.e.S1.a3.fpr\endcsname{0.062}
\expandafter\def\csname cvd@pm.TBMLUNI4.e.S1.a3.fpr\endcsname{12{,}997}
\expandafter\def\csname cv@pm.TBMLUNI4.e.S2.a2\endcsname{64.0}
\expandafter\def\csname cvn@pm.TBMLUNI4.e.S2.a2\endcsname{89}
\expandafter\def\csname cvd@pm.TBMLUNI4.e.S2.a2\endcsname{139}
\expandafter\def\csname cvlo@pm.TBMLUNI4.e.S2.a2\endcsname{55.5}
\expandafter\def\csname cvhi@pm.TBMLUNI4.e.S2.a2\endcsname{72.0}
\expandafter\def\csname cv@pm.TBMLUNI4.e.S2.a2.fpr\endcsname{1.0}
\expandafter\def\csname cvd@pm.TBMLUNI4.e.S2.a2.fpr\endcsname{12{,}997}
\expandafter\def\csname cv@pm.TBMLUNI4.e.S2.a3\endcsname{45.3}
\expandafter\def\csname cvn@pm.TBMLUNI4.e.S2.a3\endcsname{63}
\expandafter\def\csname cvd@pm.TBMLUNI4.e.S2.a3\endcsname{139}
\expandafter\def\csname cvlo@pm.TBMLUNI4.e.S2.a3\endcsname{36.9}
\expandafter\def\csname cvhi@pm.TBMLUNI4.e.S2.a3\endcsname{54.0}
\expandafter\def\csname cv@pm.TBMLUNI4.e.S2.a3.fpr\endcsname{0.062}
\expandafter\def\csname cvd@pm.TBMLUNI4.e.S2.a3.fpr\endcsname{12{,}997}
\expandafter\def\csname cv@pm.TBMLUNI4.e.S3.a2\endcsname{82.2}
\expandafter\def\csname cvn@pm.TBMLUNI4.e.S3.a2\endcsname{111}
\expandafter\def\csname cvd@pm.TBMLUNI4.e.S3.a2\endcsname{135}
\expandafter\def\csname cvlo@pm.TBMLUNI4.e.S3.a2\endcsname{74.7}
\expandafter\def\csname cvhi@pm.TBMLUNI4.e.S3.a2\endcsname{88.3}
\expandafter\def\csname cv@pm.TBMLUNI4.e.S3.a2.fpr\endcsname{1.0}
\expandafter\def\csname cvd@pm.TBMLUNI4.e.S3.a2.fpr\endcsname{12{,}997}
\expandafter\def\csname cv@pm.TBMLUNI4.e.S3.a3\endcsname{71.1}
\expandafter\def\csname cvn@pm.TBMLUNI4.e.S3.a3\endcsname{96}
\expandafter\def\csname cvd@pm.TBMLUNI4.e.S3.a3\endcsname{135}
\expandafter\def\csname cvlo@pm.TBMLUNI4.e.S3.a3\endcsname{62.7}
\expandafter\def\csname cvhi@pm.TBMLUNI4.e.S3.a3\endcsname{78.6}
\expandafter\def\csname cv@pm.TBMLUNI4.e.S3.a3.fpr\endcsname{0.062}
\expandafter\def\csname cvd@pm.TBMLUNI4.e.S3.a3.fpr\endcsname{12{,}997}
\expandafter\def\csname cv@pm.TBMLUNI4.e.S4.a2\endcsname{0.0}
\expandafter\def\csname cvn@pm.TBMLUNI4.e.S4.a2\endcsname{0}
\expandafter\def\csname cvd@pm.TBMLUNI4.e.S4.a2\endcsname{50}
\expandafter\def\csname cvlo@pm.TBMLUNI4.e.S4.a2\endcsname{0}
\expandafter\def\csname cvhi@pm.TBMLUNI4.e.S4.a2\endcsname{7.1}
\expandafter\def\csname cv@pm.TBMLUNI4.e.S4.a2.fpr\endcsname{1.0}
\expandafter\def\csname cvd@pm.TBMLUNI4.e.S4.a2.fpr\endcsname{12{,}997}
\expandafter\def\csname cv@pm.TBMLUNI4.e.S4.a3\endcsname{0.0}
\expandafter\def\csname cvn@pm.TBMLUNI4.e.S4.a3\endcsname{0}
\expandafter\def\csname cvd@pm.TBMLUNI4.e.S4.a3\endcsname{50}
\expandafter\def\csname cvlo@pm.TBMLUNI4.e.S4.a3\endcsname{0}
\expandafter\def\csname cvhi@pm.TBMLUNI4.e.S4.a3\endcsname{7.1}
\expandafter\def\csname cv@pm.TBMLUNI4.e.S4.a3.fpr\endcsname{0.062}
\expandafter\def\csname cvd@pm.TBMLUNI4.e.S4.a3.fpr\endcsname{12{,}997}
\expandafter\def\csname cv@pm.UNI6.c.S0.a2\endcsname{24.8}
\expandafter\def\csname cvn@pm.UNI6.c.S0.a2\endcsname{27}
\expandafter\def\csname cvd@pm.UNI6.c.S0.a2\endcsname{109}
\expandafter\def\csname cvlo@pm.UNI6.c.S0.a2\endcsname{17.0}
\expandafter\def\csname cvhi@pm.UNI6.c.S0.a2\endcsname{34.0}
\expandafter\def\csname cv@pm.UNI6.c.S0.a2.fpr\endcsname{1.2}
\expandafter\def\csname cvd@pm.UNI6.c.S0.a2.fpr\endcsname{2{,}684}
\expandafter\def\csname cv@pm.UNI6.c.S0.a3\endcsname{16.5}
\expandafter\def\csname cvn@pm.UNI6.c.S0.a3\endcsname{18}
\expandafter\def\csname cvd@pm.UNI6.c.S0.a3\endcsname{109}
\expandafter\def\csname cvlo@pm.UNI6.c.S0.a3\endcsname{10.1}
\expandafter\def\csname cvhi@pm.UNI6.c.S0.a3\endcsname{24.8}
\expandafter\def\csname cv@pm.UNI6.c.S0.a3.fpr\endcsname{0.22}
\expandafter\def\csname cvd@pm.UNI6.c.S0.a3.fpr\endcsname{2{,}684}
\expandafter\def\csname cv@pm.UNI6.c.S1.a2\endcsname{12.8}
\expandafter\def\csname cvn@pm.UNI6.c.S1.a2\endcsname{14}
\expandafter\def\csname cvd@pm.UNI6.c.S1.a2\endcsname{109}
\expandafter\def\csname cvlo@pm.UNI6.c.S1.a2\endcsname{7.2}
\expandafter\def\csname cvhi@pm.UNI6.c.S1.a2\endcsname{20.6}
\expandafter\def\csname cv@pm.UNI6.c.S1.a2.fpr\endcsname{1.2}
\expandafter\def\csname cvd@pm.UNI6.c.S1.a2.fpr\endcsname{2{,}684}
\expandafter\def\csname cv@pm.UNI6.c.S1.a3\endcsname{9.2}
\expandafter\def\csname cvn@pm.UNI6.c.S1.a3\endcsname{10}
\expandafter\def\csname cvd@pm.UNI6.c.S1.a3\endcsname{109}
\expandafter\def\csname cvlo@pm.UNI6.c.S1.a3\endcsname{4.5}
\expandafter\def\csname cvhi@pm.UNI6.c.S1.a3\endcsname{16.2}
\expandafter\def\csname cv@pm.UNI6.c.S1.a3.fpr\endcsname{0.22}
\expandafter\def\csname cvd@pm.UNI6.c.S1.a3.fpr\endcsname{2{,}684}
\expandafter\def\csname cv@pm.UNI6.c.S5.a2\endcsname{13.9}
\expandafter\def\csname cvn@pm.UNI6.c.S5.a2\endcsname{15}
\expandafter\def\csname cvd@pm.UNI6.c.S5.a2\endcsname{108}
\expandafter\def\csname cvlo@pm.UNI6.c.S5.a2\endcsname{8.0}
\expandafter\def\csname cvhi@pm.UNI6.c.S5.a2\endcsname{21.9}
\expandafter\def\csname cv@pm.UNI6.c.S5.a2.fpr\endcsname{1.1}
\expandafter\def\csname cvd@pm.UNI6.c.S5.a2.fpr\endcsname{2{,}643}
\expandafter\def\csname cv@pm.UNI6.c.S5.a3\endcsname{4.6}
\expandafter\def\csname cvn@pm.UNI6.c.S5.a3\endcsname{5}
\expandafter\def\csname cvd@pm.UNI6.c.S5.a3\endcsname{108}
\expandafter\def\csname cvlo@pm.UNI6.c.S5.a3\endcsname{1.5}
\expandafter\def\csname cvhi@pm.UNI6.c.S5.a3\endcsname{10.5}
\expandafter\def\csname cv@pm.UNI6.c.S5.a3.fpr\endcsname{0.23}
\expandafter\def\csname cvd@pm.UNI6.c.S5.a3.fpr\endcsname{2{,}643}
\expandafter\def\csname cv@pm.UNI6.c.S6.a2\endcsname{1.9}
\expandafter\def\csname cvn@pm.UNI6.c.S6.a2\endcsname{2}
\expandafter\def\csname cvd@pm.UNI6.c.S6.a2\endcsname{108}
\expandafter\def\csname cvlo@pm.UNI6.c.S6.a2\endcsname{0.23}
\expandafter\def\csname cvhi@pm.UNI6.c.S6.a2\endcsname{6.5}
\expandafter\def\csname cv@pm.UNI6.c.S6.a2.fpr\endcsname{0.63}
\expandafter\def\csname cvd@pm.UNI6.c.S6.a2.fpr\endcsname{2{,}703}
\expandafter\def\csname cv@pm.UNI6.c.S6.a3\endcsname{0.0}
\expandafter\def\csname cvn@pm.UNI6.c.S6.a3\endcsname{0}
\expandafter\def\csname cvd@pm.UNI6.c.S6.a3\endcsname{108}
\expandafter\def\csname cvlo@pm.UNI6.c.S6.a3\endcsname{0}
\expandafter\def\csname cvhi@pm.UNI6.c.S6.a3\endcsname{3.4}
\expandafter\def\csname cv@pm.UNI6.c.S6.a3.fpr\endcsname{0.11}
\expandafter\def\csname cvd@pm.UNI6.c.S6.a3.fpr\endcsname{2{,}703}
\expandafter\def\csname cv@pm.UNI6.e.S0.a2\endcsname{99.3}
\expandafter\def\csname cvn@pm.UNI6.e.S0.a2\endcsname{146}
\expandafter\def\csname cvd@pm.UNI6.e.S0.a2\endcsname{147}
\expandafter\def\csname cvlo@pm.UNI6.e.S0.a2\endcsname{96.3}
\expandafter\def\csname cvhi@pm.UNI6.e.S0.a2\endcsname{100.0}
\expandafter\def\csname cv@pm.UNI6.e.S0.a2.fpr\endcsname{0.78}
\expandafter\def\csname cvd@pm.UNI6.e.S0.a2.fpr\endcsname{12{,}997}
\expandafter\def\csname cv@pm.UNI6.e.S0.a3\endcsname{98.6}
\expandafter\def\csname cvn@pm.UNI6.e.S0.a3\endcsname{145}
\expandafter\def\csname cvd@pm.UNI6.e.S0.a3\endcsname{147}
\expandafter\def\csname cvlo@pm.UNI6.e.S0.a3\endcsname{95.2}
\expandafter\def\csname cvhi@pm.UNI6.e.S0.a3\endcsname{99.8}
\expandafter\def\csname cv@pm.UNI6.e.S0.a3.fpr\endcsname{0.062}
\expandafter\def\csname cvd@pm.UNI6.e.S0.a3.fpr\endcsname{12{,}997}
\expandafter\def\csname cv@pm.UNI6.e.S1.a2\endcsname{95.2}
\expandafter\def\csname cvn@pm.UNI6.e.S1.a2\endcsname{140}
\expandafter\def\csname cvd@pm.UNI6.e.S1.a2\endcsname{147}
\expandafter\def\csname cvlo@pm.UNI6.e.S1.a2\endcsname{90.4}
\expandafter\def\csname cvhi@pm.UNI6.e.S1.a2\endcsname{98.1}
\expandafter\def\csname cv@pm.UNI6.e.S1.a2.fpr\endcsname{0.78}
\expandafter\def\csname cvd@pm.UNI6.e.S1.a2.fpr\endcsname{12{,}997}
\expandafter\def\csname cv@pm.UNI6.e.S1.a3\endcsname{93.2}
\expandafter\def\csname cvn@pm.UNI6.e.S1.a3\endcsname{137}
\expandafter\def\csname cvd@pm.UNI6.e.S1.a3\endcsname{147}
\expandafter\def\csname cvlo@pm.UNI6.e.S1.a3\endcsname{87.8}
\expandafter\def\csname cvhi@pm.UNI6.e.S1.a3\endcsname{96.7}
\expandafter\def\csname cv@pm.UNI6.e.S1.a3.fpr\endcsname{0.062}
\expandafter\def\csname cvd@pm.UNI6.e.S1.a3.fpr\endcsname{12{,}997}
\expandafter\def\csname cv@pm.UNI6.e.S2.a2\endcsname{31.7}
\expandafter\def\csname cvn@pm.UNI6.e.S2.a2\endcsname{44}
\expandafter\def\csname cvd@pm.UNI6.e.S2.a2\endcsname{139}
\expandafter\def\csname cvlo@pm.UNI6.e.S2.a2\endcsname{24.0}
\expandafter\def\csname cvhi@pm.UNI6.e.S2.a2\endcsname{40.1}
\expandafter\def\csname cv@pm.UNI6.e.S2.a2.fpr\endcsname{0.78}
\expandafter\def\csname cvd@pm.UNI6.e.S2.a2.fpr\endcsname{12{,}997}
\expandafter\def\csname cv@pm.UNI6.e.S2.a3\endcsname{15.1}
\expandafter\def\csname cvn@pm.UNI6.e.S2.a3\endcsname{21}
\expandafter\def\csname cvd@pm.UNI6.e.S2.a3\endcsname{139}
\expandafter\def\csname cvlo@pm.UNI6.e.S2.a3\endcsname{9.6}
\expandafter\def\csname cvhi@pm.UNI6.e.S2.a3\endcsname{22.2}
\expandafter\def\csname cv@pm.UNI6.e.S2.a3.fpr\endcsname{0.062}
\expandafter\def\csname cvd@pm.UNI6.e.S2.a3.fpr\endcsname{12{,}997}
\expandafter\def\csname cv@pm.UNI6.e.S3.a2\endcsname{54.8}
\expandafter\def\csname cvn@pm.UNI6.e.S3.a2\endcsname{74}
\expandafter\def\csname cvd@pm.UNI6.e.S3.a2\endcsname{135}
\expandafter\def\csname cvlo@pm.UNI6.e.S3.a2\endcsname{46.0}
\expandafter\def\csname cvhi@pm.UNI6.e.S3.a2\endcsname{63.4}
\expandafter\def\csname cv@pm.UNI6.e.S3.a2.fpr\endcsname{0.78}
\expandafter\def\csname cvd@pm.UNI6.e.S3.a2.fpr\endcsname{12{,}997}
\expandafter\def\csname cv@pm.UNI6.e.S3.a3\endcsname{40.7}
\expandafter\def\csname cvn@pm.UNI6.e.S3.a3\endcsname{55}
\expandafter\def\csname cvd@pm.UNI6.e.S3.a3\endcsname{135}
\expandafter\def\csname cvlo@pm.UNI6.e.S3.a3\endcsname{32.4}
\expandafter\def\csname cvhi@pm.UNI6.e.S3.a3\endcsname{49.5}
\expandafter\def\csname cv@pm.UNI6.e.S3.a3.fpr\endcsname{0.062}
\expandafter\def\csname cvd@pm.UNI6.e.S3.a3.fpr\endcsname{12{,}997}
\expandafter\def\csname cv@pm.UNI6.e.S4.a2\endcsname{0.0}
\expandafter\def\csname cvn@pm.UNI6.e.S4.a2\endcsname{0}
\expandafter\def\csname cvd@pm.UNI6.e.S4.a2\endcsname{50}
\expandafter\def\csname cvlo@pm.UNI6.e.S4.a2\endcsname{0}
\expandafter\def\csname cvhi@pm.UNI6.e.S4.a2\endcsname{7.1}
\expandafter\def\csname cv@pm.UNI6.e.S4.a2.fpr\endcsname{0.78}
\expandafter\def\csname cvd@pm.UNI6.e.S4.a2.fpr\endcsname{12{,}997}
\expandafter\def\csname cv@pm.UNI6.e.S4.a3\endcsname{0.0}
\expandafter\def\csname cvn@pm.UNI6.e.S4.a3\endcsname{0}
\expandafter\def\csname cvd@pm.UNI6.e.S4.a3\endcsname{50}
\expandafter\def\csname cvlo@pm.UNI6.e.S4.a3\endcsname{0}
\expandafter\def\csname cvhi@pm.UNI6.e.S4.a3\endcsname{7.1}
\expandafter\def\csname cv@pm.UNI6.e.S4.a3.fpr\endcsname{0.062}
\expandafter\def\csname cvd@pm.UNI6.e.S4.a3.fpr\endcsname{12{,}997}
\expandafter\def\csname cv@pm.UNIdyn.c.S0.a2\endcsname{43.1}
\expandafter\def\csname cvn@pm.UNIdyn.c.S0.a2\endcsname{47}
\expandafter\def\csname cvd@pm.UNIdyn.c.S0.a2\endcsname{109}
\expandafter\def\csname cvlo@pm.UNIdyn.c.S0.a2\endcsname{33.7}
\expandafter\def\csname cvhi@pm.UNIdyn.c.S0.a2\endcsname{53.0}
\expandafter\def\csname cv@pm.UNIdyn.c.S0.a2.fpr\endcsname{0.97}
\expandafter\def\csname cvd@pm.UNIdyn.c.S0.a2.fpr\endcsname{2{,}684}
\expandafter\def\csname cv@pm.UNIdyn.c.S0.a3\endcsname{20.2}
\expandafter\def\csname cvn@pm.UNIdyn.c.S0.a3\endcsname{22}
\expandafter\def\csname cvd@pm.UNIdyn.c.S0.a3\endcsname{109}
\expandafter\def\csname cvlo@pm.UNIdyn.c.S0.a3\endcsname{13.1}
\expandafter\def\csname cvhi@pm.UNIdyn.c.S0.a3\endcsname{28.9}
\expandafter\def\csname cv@pm.UNIdyn.c.S0.a3.fpr\endcsname{0.075}
\expandafter\def\csname cvd@pm.UNIdyn.c.S0.a3.fpr\endcsname{2{,}684}
\expandafter\def\csname cv@pm.UNIdyn.c.S1.a2\endcsname{44.0}
\expandafter\def\csname cvn@pm.UNIdyn.c.S1.a2\endcsname{48}
\expandafter\def\csname cvd@pm.UNIdyn.c.S1.a2\endcsname{109}
\expandafter\def\csname cvlo@pm.UNIdyn.c.S1.a2\endcsname{34.5}
\expandafter\def\csname cvhi@pm.UNIdyn.c.S1.a2\endcsname{53.9}
\expandafter\def\csname cv@pm.UNIdyn.c.S1.a2.fpr\endcsname{0.97}
\expandafter\def\csname cvd@pm.UNIdyn.c.S1.a2.fpr\endcsname{2{,}684}
\expandafter\def\csname cv@pm.UNIdyn.c.S1.a3\endcsname{16.5}
\expandafter\def\csname cvn@pm.UNIdyn.c.S1.a3\endcsname{18}
\expandafter\def\csname cvd@pm.UNIdyn.c.S1.a3\endcsname{109}
\expandafter\def\csname cvlo@pm.UNIdyn.c.S1.a3\endcsname{10.1}
\expandafter\def\csname cvhi@pm.UNIdyn.c.S1.a3\endcsname{24.8}
\expandafter\def\csname cv@pm.UNIdyn.c.S1.a3.fpr\endcsname{0.075}
\expandafter\def\csname cvd@pm.UNIdyn.c.S1.a3.fpr\endcsname{2{,}684}
\expandafter\def\csname cv@pm.UNIdyn.c.S5.a2\endcsname{22.2}
\expandafter\def\csname cvn@pm.UNIdyn.c.S5.a2\endcsname{24}
\expandafter\def\csname cvd@pm.UNIdyn.c.S5.a2\endcsname{108}
\expandafter\def\csname cvlo@pm.UNIdyn.c.S5.a2\endcsname{14.8}
\expandafter\def\csname cvhi@pm.UNIdyn.c.S5.a2\endcsname{31.2}
\expandafter\def\csname cv@pm.UNIdyn.c.S5.a2.fpr\endcsname{1.2}
\expandafter\def\csname cvd@pm.UNIdyn.c.S5.a2.fpr\endcsname{2{,}643}
\expandafter\def\csname cv@pm.UNIdyn.c.S5.a3\endcsname{2.8}
\expandafter\def\csname cvn@pm.UNIdyn.c.S5.a3\endcsname{3}
\expandafter\def\csname cvd@pm.UNIdyn.c.S5.a3\endcsname{108}
\expandafter\def\csname cvlo@pm.UNIdyn.c.S5.a3\endcsname{0.58}
\expandafter\def\csname cvhi@pm.UNIdyn.c.S5.a3\endcsname{7.9}
\expandafter\def\csname cv@pm.UNIdyn.c.S5.a3.fpr\endcsname{0.076}
\expandafter\def\csname cvd@pm.UNIdyn.c.S5.a3.fpr\endcsname{2{,}643}
\expandafter\def\csname cv@pm.UNIdyn.c.S6.a2\endcsname{5.6}
\expandafter\def\csname cvn@pm.UNIdyn.c.S6.a2\endcsname{6}
\expandafter\def\csname cvd@pm.UNIdyn.c.S6.a2\endcsname{108}
\expandafter\def\csname cvlo@pm.UNIdyn.c.S6.a2\endcsname{2.1}
\expandafter\def\csname cvhi@pm.UNIdyn.c.S6.a2\endcsname{11.7}
\expandafter\def\csname cv@pm.UNIdyn.c.S6.a2.fpr\endcsname{1.00}
\expandafter\def\csname cvd@pm.UNIdyn.c.S6.a2.fpr\endcsname{2{,}703}
\expandafter\def\csname cv@pm.UNIdyn.c.S6.a3\endcsname{0.0}
\expandafter\def\csname cvn@pm.UNIdyn.c.S6.a3\endcsname{0}
\expandafter\def\csname cvd@pm.UNIdyn.c.S6.a3\endcsname{108}
\expandafter\def\csname cvlo@pm.UNIdyn.c.S6.a3\endcsname{0}
\expandafter\def\csname cvhi@pm.UNIdyn.c.S6.a3\endcsname{3.4}
\expandafter\def\csname cv@pm.UNIdyn.c.S6.a3.fpr\endcsname{0.074}
\expandafter\def\csname cvd@pm.UNIdyn.c.S6.a3.fpr\endcsname{2{,}703}
\expandafter\def\csname cv@pm.UNIdyn.e.S0.a2\endcsname{99.3}
\expandafter\def\csname cvn@pm.UNIdyn.e.S0.a2\endcsname{146}
\expandafter\def\csname cvd@pm.UNIdyn.e.S0.a2\endcsname{147}
\expandafter\def\csname cvlo@pm.UNIdyn.e.S0.a2\endcsname{96.3}
\expandafter\def\csname cvhi@pm.UNIdyn.e.S0.a2\endcsname{100.0}
\expandafter\def\csname cv@pm.UNIdyn.e.S0.a2.fpr\endcsname{1.1}
\expandafter\def\csname cvd@pm.UNIdyn.e.S0.a2.fpr\endcsname{12{,}997}
\expandafter\def\csname cv@pm.UNIdyn.e.S0.a3\endcsname{99.3}
\expandafter\def\csname cvn@pm.UNIdyn.e.S0.a3\endcsname{146}
\expandafter\def\csname cvd@pm.UNIdyn.e.S0.a3\endcsname{147}
\expandafter\def\csname cvlo@pm.UNIdyn.e.S0.a3\endcsname{96.3}
\expandafter\def\csname cvhi@pm.UNIdyn.e.S0.a3\endcsname{100.0}
\expandafter\def\csname cv@pm.UNIdyn.e.S0.a3.fpr\endcsname{0.062}
\expandafter\def\csname cvd@pm.UNIdyn.e.S0.a3.fpr\endcsname{12{,}997}
\expandafter\def\csname cv@pm.UNIdyn.e.S1.a2\endcsname{98.6}
\expandafter\def\csname cvn@pm.UNIdyn.e.S1.a2\endcsname{145}
\expandafter\def\csname cvd@pm.UNIdyn.e.S1.a2\endcsname{147}
\expandafter\def\csname cvlo@pm.UNIdyn.e.S1.a2\endcsname{95.2}
\expandafter\def\csname cvhi@pm.UNIdyn.e.S1.a2\endcsname{99.8}
\expandafter\def\csname cv@pm.UNIdyn.e.S1.a2.fpr\endcsname{1.1}
\expandafter\def\csname cvd@pm.UNIdyn.e.S1.a2.fpr\endcsname{12{,}997}
\expandafter\def\csname cv@pm.UNIdyn.e.S1.a3\endcsname{98.6}
\expandafter\def\csname cvn@pm.UNIdyn.e.S1.a3\endcsname{145}
\expandafter\def\csname cvd@pm.UNIdyn.e.S1.a3\endcsname{147}
\expandafter\def\csname cvlo@pm.UNIdyn.e.S1.a3\endcsname{95.2}
\expandafter\def\csname cvhi@pm.UNIdyn.e.S1.a3\endcsname{99.8}
\expandafter\def\csname cv@pm.UNIdyn.e.S1.a3.fpr\endcsname{0.062}
\expandafter\def\csname cvd@pm.UNIdyn.e.S1.a3.fpr\endcsname{12{,}997}
\expandafter\def\csname cv@pm.UNIdyn.e.S2.a2\endcsname{64.7}
\expandafter\def\csname cvn@pm.UNIdyn.e.S2.a2\endcsname{90}
\expandafter\def\csname cvd@pm.UNIdyn.e.S2.a2\endcsname{139}
\expandafter\def\csname cvlo@pm.UNIdyn.e.S2.a2\endcsname{56.2}
\expandafter\def\csname cvhi@pm.UNIdyn.e.S2.a2\endcsname{72.7}
\expandafter\def\csname cv@pm.UNIdyn.e.S2.a2.fpr\endcsname{1.1}
\expandafter\def\csname cvd@pm.UNIdyn.e.S2.a2.fpr\endcsname{12{,}997}
\expandafter\def\csname cv@pm.UNIdyn.e.S2.a3\endcsname{45.3}
\expandafter\def\csname cvn@pm.UNIdyn.e.S2.a3\endcsname{63}
\expandafter\def\csname cvd@pm.UNIdyn.e.S2.a3\endcsname{139}
\expandafter\def\csname cvlo@pm.UNIdyn.e.S2.a3\endcsname{36.9}
\expandafter\def\csname cvhi@pm.UNIdyn.e.S2.a3\endcsname{54.0}
\expandafter\def\csname cv@pm.UNIdyn.e.S2.a3.fpr\endcsname{0.062}
\expandafter\def\csname cvd@pm.UNIdyn.e.S2.a3.fpr\endcsname{12{,}997}
\expandafter\def\csname cv@pm.UNIdyn.e.S3.a2\endcsname{83.7}
\expandafter\def\csname cvn@pm.UNIdyn.e.S3.a2\endcsname{113}
\expandafter\def\csname cvd@pm.UNIdyn.e.S3.a2\endcsname{135}
\expandafter\def\csname cvlo@pm.UNIdyn.e.S3.a2\endcsname{76.4}
\expandafter\def\csname cvhi@pm.UNIdyn.e.S3.a2\endcsname{89.5}
\expandafter\def\csname cv@pm.UNIdyn.e.S3.a2.fpr\endcsname{1.1}
\expandafter\def\csname cvd@pm.UNIdyn.e.S3.a2.fpr\endcsname{12{,}997}
\expandafter\def\csname cv@pm.UNIdyn.e.S3.a3\endcsname{71.1}
\expandafter\def\csname cvn@pm.UNIdyn.e.S3.a3\endcsname{96}
\expandafter\def\csname cvd@pm.UNIdyn.e.S3.a3\endcsname{135}
\expandafter\def\csname cvlo@pm.UNIdyn.e.S3.a3\endcsname{62.7}
\expandafter\def\csname cvhi@pm.UNIdyn.e.S3.a3\endcsname{78.6}
\expandafter\def\csname cv@pm.UNIdyn.e.S3.a3.fpr\endcsname{0.062}
\expandafter\def\csname cvd@pm.UNIdyn.e.S3.a3.fpr\endcsname{12{,}997}
\expandafter\def\csname cv@pm.UNIdyn.e.S4.a2\endcsname{0.0}
\expandafter\def\csname cvn@pm.UNIdyn.e.S4.a2\endcsname{0}
\expandafter\def\csname cvd@pm.UNIdyn.e.S4.a2\endcsname{50}
\expandafter\def\csname cvlo@pm.UNIdyn.e.S4.a2\endcsname{0}
\expandafter\def\csname cvhi@pm.UNIdyn.e.S4.a2\endcsname{7.1}
\expandafter\def\csname cv@pm.UNIdyn.e.S4.a2.fpr\endcsname{1.1}
\expandafter\def\csname cvd@pm.UNIdyn.e.S4.a2.fpr\endcsname{12{,}997}
\expandafter\def\csname cv@pm.UNIdyn.e.S4.a3\endcsname{0.0}
\expandafter\def\csname cvn@pm.UNIdyn.e.S4.a3\endcsname{0}
\expandafter\def\csname cvd@pm.UNIdyn.e.S4.a3\endcsname{50}
\expandafter\def\csname cvlo@pm.UNIdyn.e.S4.a3\endcsname{0}
\expandafter\def\csname cvhi@pm.UNIdyn.e.S4.a3\endcsname{7.1}
\expandafter\def\csname cv@pm.UNIdyn.e.S4.a3.fpr\endcsname{0.062}
\expandafter\def\csname cvd@pm.UNIdyn.e.S4.a3.fpr\endcsname{12{,}997}
\expandafter\def\csname cv@ppv.HF3.c.pi1\endcsname{10.1}
\expandafter\def\csname cv@ppv.HF3.c.pi1.honest\endcsname{89.9}
\expandafter\def\csname cv@ppv.HF3.c.pi10\endcsname{55.2}
\expandafter\def\csname cv@ppv.HF3.c.pi10.honest\endcsname{44.8}
\expandafter\def\csname cv@ppv.HF3.e.pi1\endcsname{53.2}
\expandafter\def\csname cv@ppv.HF3.e.pi1.honest\endcsname{46.8}
\expandafter\def\csname cv@ppv.HF3.e.pi10\endcsname{92.6}
\expandafter\def\csname cv@ppv.HF3.e.pi10.honest\endcsname{7.4}
\expandafter\def\csname cv@ppv.KGWX4.c.pi1\endcsname{15.1}
\expandafter\def\csname cv@ppv.KGWX4.c.pi1.honest\endcsname{84.9}
\expandafter\def\csname cv@ppv.KGWX4.c.pi10\endcsname{66.1}
\expandafter\def\csname cv@ppv.KGWX4.c.pi10.honest\endcsname{33.9}
\expandafter\def\csname cv@ppv.KGWX4.e.pi1\endcsname{96.3}
\expandafter\def\csname cv@ppv.KGWX4.e.pi1.honest\endcsname{3.7}
\expandafter\def\csname cv@ppv.KGWX4.e.pi10\endcsname{99.7}
\expandafter\def\csname cv@ppv.KGWX4.e.pi10.honest\endcsname{0.35}
\expandafter\def\csname cv@ppv.MLEXP.c.pi1\endcsname{92.8}
\expandafter\def\csname cv@ppv.MLEXP.c.pi1.honest\endcsname{7.2}
\expandafter\def\csname cv@ppv.MLEXP.c.pi10\endcsname{99.3}
\expandafter\def\csname cv@ppv.MLEXP.c.pi10.honest\endcsname{0.70}
\expandafter\def\csname cv@ppv.MLEXP.e.pi1\endcsname{98.5}
\expandafter\def\csname cv@ppv.MLEXP.e.pi1.honest\endcsname{1.5}
\expandafter\def\csname cv@ppv.MLEXP.e.pi10\endcsname{99.9}
\expandafter\def\csname cv@ppv.MLEXP.e.pi10.honest\endcsname{0.14}
\expandafter\def\csname cv@ppv.MLKGW4.c.pi1\endcsname{34.5}
\expandafter\def\csname cv@ppv.MLKGW4.c.pi1.honest\endcsname{65.5}
\expandafter\def\csname cv@ppv.MLKGW4.c.pi10\endcsname{85.3}
\expandafter\def\csname cv@ppv.MLKGW4.c.pi10.honest\endcsname{14.7}
\expandafter\def\csname cv@ppv.MLKGW4.e.pi1\endcsname{93.3}
\expandafter\def\csname cv@ppv.MLKGW4.e.pi1.honest\endcsname{6.7}
\expandafter\def\csname cv@ppv.MLKGW4.e.pi10\endcsname{99.3}
\expandafter\def\csname cv@ppv.MLKGW4.e.pi10.honest\endcsname{0.65}
\expandafter\def\csname cv@ppv.MLSYN.c.pi1\endcsname{16.7}
\expandafter\def\csname cv@ppv.MLSYN.c.pi1.honest\endcsname{83.3}
\expandafter\def\csname cv@ppv.MLSYN.c.pi10\endcsname{68.7}
\expandafter\def\csname cv@ppv.MLSYN.c.pi10.honest\endcsname{31.3}
\expandafter\def\csname cv@ppv.MLSYN.e.pi1\endcsname{98.1}
\expandafter\def\csname cv@ppv.MLSYN.e.pi1.honest\endcsname{1.9}
\expandafter\def\csname cv@ppv.MLSYN.e.pi10\endcsname{99.8}
\expandafter\def\csname cv@ppv.MLSYN.e.pi10.honest\endcsname{0.17}
\expandafter\def\csname cv@ppv.MLUNI4.c.pi1\endcsname{50.6}
\expandafter\def\csname cv@ppv.MLUNI4.c.pi1.honest\endcsname{49.4}
\expandafter\def\csname cv@ppv.MLUNI4.c.pi10\endcsname{91.8}
\expandafter\def\csname cv@ppv.MLUNI4.c.pi10.honest\endcsname{8.2}
\expandafter\def\csname cv@ppv.MLUNI4.e.pi1\endcsname{67.4}
\expandafter\def\csname cv@ppv.MLUNI4.e.pi1.honest\endcsname{32.6}
\expandafter\def\csname cv@ppv.MLUNI4.e.pi10\endcsname{95.8}
\expandafter\def\csname cv@ppv.MLUNI4.e.pi10.honest\endcsname{4.2}
\expandafter\def\csname cv@ppv.SYNF.c.pi1\endcsname{84.3}
\expandafter\def\csname cv@ppv.SYNF.c.pi1.honest\endcsname{15.7}
\expandafter\def\csname cv@ppv.SYNF.c.pi10\endcsname{98.3}
\expandafter\def\csname cv@ppv.SYNF.c.pi10.honest\endcsname{1.7}
\expandafter\def\csname cv@ppv.SYNF.e.pi1\endcsname{93.9}
\expandafter\def\csname cv@ppv.SYNF.e.pi1.honest\endcsname{6.1}
\expandafter\def\csname cv@ppv.SYNF.e.pi10\endcsname{99.4}
\expandafter\def\csname cv@ppv.SYNF.e.pi10.honest\endcsname{0.59}
\expandafter\def\csname cv@ppv.TBHF3.c.pi1\endcsname{85.8}
\expandafter\def\csname cv@ppv.TBHF3.c.pi1.honest\endcsname{14.2}
\expandafter\def\csname cv@ppv.TBHF3.c.pi10\endcsname{98.5}
\expandafter\def\csname cv@ppv.TBHF3.c.pi10.honest\endcsname{1.5}
\expandafter\def\csname cv@ppv.TBHF3.e.pi1\endcsname{89.1}
\expandafter\def\csname cv@ppv.TBHF3.e.pi1.honest\endcsname{10.9}
\expandafter\def\csname cv@ppv.TBHF3.e.pi10\endcsname{98.9}
\expandafter\def\csname cv@ppv.TBHF3.e.pi10.honest\endcsname{1.1}
\expandafter\def\csname cv@ppv.TBMLEXP.c.pi1\endcsname{100}
\expandafter\def\csname cv@ppv.TBMLEXP.c.pi1.honest\endcsname{0}
\expandafter\def\csname cv@ppv.TBMLEXP.c.pi10\endcsname{100}
\expandafter\def\csname cv@ppv.TBMLEXP.c.pi10.honest\endcsname{0}
\expandafter\def\csname cv@ppv.TBMLEXP.e.pi1\endcsname{98.5}
\expandafter\def\csname cv@ppv.TBMLEXP.e.pi1.honest\endcsname{1.5}
\expandafter\def\csname cv@ppv.TBMLEXP.e.pi10\endcsname{99.9}
\expandafter\def\csname cv@ppv.TBMLEXP.e.pi10.honest\endcsname{0.14}
\expandafter\def\csname cv@ppv.TBMLKGW4.c.pi1\endcsname{100}
\expandafter\def\csname cv@ppv.TBMLKGW4.c.pi1.honest\endcsname{0}
\expandafter\def\csname cv@ppv.TBMLKGW4.c.pi10\endcsname{100}
\expandafter\def\csname cv@ppv.TBMLKGW4.c.pi10.honest\endcsname{0}
\expandafter\def\csname cv@ppv.TBMLKGW4.e.pi1\endcsname{99.6}
\expandafter\def\csname cv@ppv.TBMLKGW4.e.pi1.honest\endcsname{0.38}
\expandafter\def\csname cv@ppv.TBMLKGW4.e.pi10\endcsname{100.0}
\expandafter\def\csname cv@ppv.TBMLKGW4.e.pi10.honest\endcsname{0.035}
\expandafter\def\csname cv@ppv.UNI6.c.pi1\endcsname{100}
\expandafter\def\csname cv@ppv.UNI6.c.pi1.honest\endcsname{0}
\expandafter\def\csname cv@ppv.UNI6.c.pi10\endcsname{100}
\expandafter\def\csname cv@ppv.UNI6.c.pi10.honest\endcsname{0}
\expandafter\def\csname cv@ppv.UNI6.e.pi1\endcsname{97.7}
\expandafter\def\csname cv@ppv.UNI6.e.pi1.honest\endcsname{2.3}
\expandafter\def\csname cv@ppv.UNI6.e.pi10\endcsname{99.8}
\expandafter\def\csname cv@ppv.UNI6.e.pi10.honest\endcsname{0.21}
\expandafter\def\csname cv@ppv.UNIdyn.c.pi1\endcsname{100}
\expandafter\def\csname cv@ppv.UNIdyn.c.pi1.honest\endcsname{0}
\expandafter\def\csname cv@ppv.UNIdyn.c.pi10\endcsname{100}
\expandafter\def\csname cv@ppv.UNIdyn.c.pi10.honest\endcsname{0}
\expandafter\def\csname cv@ppv.UNIdyn.e.pi1\endcsname{100}
\expandafter\def\csname cv@ppv.UNIdyn.e.pi1.honest\endcsname{0}
\expandafter\def\csname cv@ppv.UNIdyn.e.pi10\endcsname{100}
\expandafter\def\csname cv@ppv.UNIdyn.e.pi10.honest\endcsname{0}
\expandafter\def\csname cv@r2.codenet.HF3.oe.q0\endcsname{1.3}
\expandafter\def\csname cv@r2.codenet.HF3.oe.q4\endcsname{33.0}
\expandafter\def\csname cv@r2.codenet.HF3.rises_in_all_terciles\endcsname{1}
\expandafter\def\csname cv@r2.codenet.KGWX4.oe.q0\endcsname{5.0}
\expandafter\def\csname cv@r2.codenet.KGWX4.oe.q4\endcsname{125}
\expandafter\def\csname cv@r2.codenet.KGWX4.rises_in_all_terciles\endcsname{1}
\expandafter\def\csname cv@r2.codenet.MLEXP.oe.q0\endcsname{0}
\expandafter\def\csname cv@r2.codenet.MLEXP.oe.q4\endcsname{39.1}
\expandafter\def\csname cv@r2.codenet.MLEXP.rises_in_all_terciles\endcsname{1}
\expandafter\def\csname cv@r2.codenet.MLKGW4.oe.q0\endcsname{0}
\expandafter\def\csname cv@r2.codenet.MLKGW4.oe.q4\endcsname{777}
\expandafter\def\csname cv@r2.codenet.MLKGW4.rises_in_all_terciles\endcsname{1}
\expandafter\def\csname cv@r2.codenet.MLSYN.oe.q0\endcsname{0.98}
\expandafter\def\csname cv@r2.codenet.MLSYN.oe.q4\endcsname{0.89}
\expandafter\def\csname cv@r2.codenet.MLSYN.rises_in_all_terciles\endcsname{0}
\expandafter\def\csname cv@r2.codenet.MLUNI4.oe.q0\endcsname{78.4}
\expandafter\def\csname cv@r2.codenet.MLUNI4.oe.q4\endcsname{4{,}565}
\expandafter\def\csname cv@r2.codenet.MLUNI4.rises_in_all_terciles\endcsname{1}
\expandafter\def\csname cv@r2.codenet.UNI6.oe.q4\endcsname{70{,}109{,}465}
\expandafter\def\csname cv@r2.codenet.UNI6.rises_in_all_terciles\endcsname{1}
\expandafter\def\csname cv@r2.codenet.class30.avgrate\endcsname{44.0}
\expandafter\def\csname cv@r2.codenet.class30.max\endcsname{72.3}
\expandafter\def\csname cv@r2.codenet.class30.mean\endcsname{40.5}
\expandafter\def\csname cv@r2.codenet.class30.min\endcsname{3.3}
\expandafter\def\csname cv@r2.codenet.logit.loglen_sd\endcsname{0.07}
\expandafter\def\csname cvlo@r2.codenet.logit.loglen_sd\endcsname{0.01}
\expandafter\def\csname cvhi@r2.codenet.logit.loglen_sd\endcsname{0.13}
\expandafter\def\csname cv@r2.codenet.logit.rep_sd\endcsname{0.87}
\expandafter\def\csname cvlo@r2.codenet.logit.rep_sd\endcsname{0.83}
\expandafter\def\csname cvhi@r2.codenet.logit.rep_sd\endcsname{0.92}
\expandafter\def\csname cv@r2.codenet.rep_mean\endcsname{23.4}
\expandafter\def\csname cvd@r2.codenet.rep_mean\endcsname{5{,}368}
\expandafter\def\csname cv@r2.ellipse.HF3.oe.q0\endcsname{2.5}
\expandafter\def\csname cv@r2.ellipse.HF3.oe.q4\endcsname{15.7}
\expandafter\def\csname cv@r2.ellipse.HF3.rises_in_all_terciles\endcsname{1}
\expandafter\def\csname cv@r2.ellipse.KGWX4.oe.q0\endcsname{62.2}
\expandafter\def\csname cv@r2.ellipse.KGWX4.oe.q4\endcsname{236}
\expandafter\def\csname cv@r2.ellipse.KGWX4.rises_in_all_terciles\endcsname{1}
\expandafter\def\csname cv@r2.ellipse.MLEXP.oe.q0\endcsname{0}
\expandafter\def\csname cv@r2.ellipse.MLEXP.oe.q4\endcsname{12.2}
\expandafter\def\csname cv@r2.ellipse.MLEXP.rises_in_all_terciles\endcsname{0}
\expandafter\def\csname cv@r2.ellipse.MLKGW4.oe.q0\endcsname{4.4}
\expandafter\def\csname cv@r2.ellipse.MLKGW4.oe.q4\endcsname{181}
\expandafter\def\csname cv@r2.ellipse.MLKGW4.rises_in_all_terciles\endcsname{1}
\expandafter\def\csname cv@r2.ellipse.MLSYN.oe.q0\endcsname{1.2}
\expandafter\def\csname cv@r2.ellipse.MLSYN.oe.q4\endcsname{1.9}
\expandafter\def\csname cv@r2.ellipse.MLSYN.rises_in_all_terciles\endcsname{0}
\expandafter\def\csname cv@r2.ellipse.MLUNI4.oe.q0\endcsname{857}
\expandafter\def\csname cv@r2.ellipse.MLUNI4.oe.q4\endcsname{3{,}307}
\expandafter\def\csname cv@r2.ellipse.MLUNI4.rises_in_all_terciles\endcsname{1}
\expandafter\def\csname cv@r2.ellipse.UNI6.oe.q0\endcsname{2{,}600{,}129}
\expandafter\def\csname cv@r2.ellipse.UNI6.oe.q4\endcsname{38{,}996{,}257}
\expandafter\def\csname cv@r2.ellipse.UNI6.rises_in_all_terciles\endcsname{1}
\expandafter\def\csname cv@r2.ellipse.class30.avgrate\endcsname{30.7}
\expandafter\def\csname cv@r2.ellipse.class30.max\endcsname{59.1}
\expandafter\def\csname cv@r2.ellipse.class30.mean\endcsname{29.1}
\expandafter\def\csname cv@r2.ellipse.class30.min\endcsname{10.4}
\expandafter\def\csname cv@r2.ellipse.lenprof.rho\endcsname{0.27}
\expandafter\def\csname cv@r2.ellipse.logit.loglen_sd\endcsname{0.04}
\expandafter\def\csname cvlo@r2.ellipse.logit.loglen_sd\endcsname{$-$0.02}
\expandafter\def\csname cvhi@r2.ellipse.logit.loglen_sd\endcsname{0.11}
\expandafter\def\csname cv@r2.ellipse.logit.rep_sd\endcsname{0.56}
\expandafter\def\csname cvlo@r2.ellipse.logit.rep_sd\endcsname{0.52}
\expandafter\def\csname cvhi@r2.ellipse.logit.rep_sd\endcsname{0.61}
\expandafter\def\csname cv@r2.ellipse.rep_mean\endcsname{21.1}
\expandafter\def\csname cvd@r2.ellipse.rep_mean\endcsname{5{,}719}
\expandafter\def\csname cv@r2.persuade.HF3.oe.q0\endcsname{1.9}
\expandafter\def\csname cv@r2.persuade.HF3.oe.q4\endcsname{11.8}
\expandafter\def\csname cv@r2.persuade.HF3.rises_in_all_terciles\endcsname{1}
\expandafter\def\csname cv@r2.persuade.KGWX4.oe.q0\endcsname{24.3}
\expandafter\def\csname cv@r2.persuade.KGWX4.oe.q4\endcsname{201}
\expandafter\def\csname cv@r2.persuade.KGWX4.rises_in_all_terciles\endcsname{1}
\expandafter\def\csname cv@r2.persuade.MLEXP.oe.q0\endcsname{1.9}
\expandafter\def\csname cv@r2.persuade.MLEXP.oe.q4\endcsname{3.1}
\expandafter\def\csname cv@r2.persuade.MLEXP.rises_in_all_terciles\endcsname{0}
\expandafter\def\csname cv@r2.persuade.MLKGW4.oe.q0\endcsname{2.9}
\expandafter\def\csname cv@r2.persuade.MLKGW4.oe.q4\endcsname{64.9}
\expandafter\def\csname cv@r2.persuade.MLKGW4.rises_in_all_terciles\endcsname{1}
\expandafter\def\csname cv@r2.persuade.MLSYN.oe.q0\endcsname{0.84}
\expandafter\def\csname cv@r2.persuade.MLSYN.oe.q4\endcsname{0.53}
\expandafter\def\csname cv@r2.persuade.MLSYN.rises_in_all_terciles\endcsname{0}
\expandafter\def\csname cv@r2.persuade.MLUNI4.oe.q0\endcsname{419}
\expandafter\def\csname cv@r2.persuade.MLUNI4.oe.q4\endcsname{2{,}509}
\expandafter\def\csname cv@r2.persuade.MLUNI4.rises_in_all_terciles\endcsname{1}
\expandafter\def\csname cv@r2.persuade.UNI6.oe.q0\endcsname{309{,}472}
\expandafter\def\csname cv@r2.persuade.UNI6.oe.q4\endcsname{16{,}747{,}011}
\expandafter\def\csname cv@r2.persuade.UNI6.rises_in_all_terciles\endcsname{1}
\expandafter\def\csname cv@r2.persuade.class30.avgrate\endcsname{23.4}
\expandafter\def\csname cv@r2.persuade.class30.max\endcsname{53.9}
\expandafter\def\csname cv@r2.persuade.class30.mean\endcsname{22.3}
\expandafter\def\csname cv@r2.persuade.class30.min\endcsname{6.5}
\expandafter\def\csname cv@r2.persuade.logit.ELL\endcsname{$-$0.18}
\expandafter\def\csname cvlo@r2.persuade.logit.ELL\endcsname{$-$0.30}
\expandafter\def\csname cvhi@r2.persuade.logit.ELL\endcsname{$-$0.09}
\expandafter\def\csname cv@r2.persuade.logit.loglen_sd\endcsname{0.11}
\expandafter\def\csname cvlo@r2.persuade.logit.loglen_sd\endcsname{0.07}
\expandafter\def\csname cvhi@r2.persuade.logit.loglen_sd\endcsname{0.14}
\expandafter\def\csname cv@r2.persuade.logit.rep_sd\endcsname{0.52}
\expandafter\def\csname cvlo@r2.persuade.logit.rep_sd\endcsname{0.49}
\expandafter\def\csname cvhi@r2.persuade.logit.rep_sd\endcsname{0.56}
\expandafter\def\csname cv@r2.persuade.rep_mean\endcsname{15.8}
\expandafter\def\csname cvd@r2.persuade.rep_mean\endcsname{25{,}993}
\expandafter\def\csname cv@s.hf.a0.0001.m0.c.S0\endcsname{6.5}
\expandafter\def\csname cvn@s.hf.a0.0001.m0.c.S0\endcsname{7}
\expandafter\def\csname cvd@s.hf.a0.0001.m0.c.S0\endcsname{108}
\expandafter\def\csname cv@s.hf.a0.0001.m0.c.S1\endcsname{4.6}
\expandafter\def\csname cvn@s.hf.a0.0001.m0.c.S1\endcsname{5}
\expandafter\def\csname cvd@s.hf.a0.0001.m0.c.S1\endcsname{108}
\expandafter\def\csname cv@s.hf.a0.0001.m0.c.S5\endcsname{0.0}
\expandafter\def\csname cvn@s.hf.a0.0001.m0.c.S5\endcsname{0}
\expandafter\def\csname cvd@s.hf.a0.0001.m0.c.S5\endcsname{108}
\expandafter\def\csname cv@s.hf.a0.0001.m0.c.S6\endcsname{0.0}
\expandafter\def\csname cvn@s.hf.a0.0001.m0.c.S6\endcsname{0}
\expandafter\def\csname cvd@s.hf.a0.0001.m0.c.S6\endcsname{108}
\expandafter\def\csname cv@s.hf.a0.0001.m0.codenet.abstain\endcsname{0}
\expandafter\def\csname cvd@s.hf.a0.0001.m0.codenet.abstain\endcsname{5{,}368}
\expandafter\def\csname cv@s.hf.a0.0001.m0.codenet.ka\endcsname{0.0028}
\expandafter\def\csname cvd@s.hf.a0.0001.m0.codenet.ka\endcsname{5{,}368}
\expandafter\def\csname cv@s.hf.a0.0001.m0.e.S0\endcsname{100.0}
\expandafter\def\csname cvn@s.hf.a0.0001.m0.e.S0\endcsname{149}
\expandafter\def\csname cvd@s.hf.a0.0001.m0.e.S0\endcsname{149}
\expandafter\def\csname cv@s.hf.a0.0001.m0.e.S1\endcsname{98.7}
\expandafter\def\csname cvn@s.hf.a0.0001.m0.e.S1\endcsname{147}
\expandafter\def\csname cvd@s.hf.a0.0001.m0.e.S1\endcsname{149}
\expandafter\def\csname cv@s.hf.a0.0001.m0.e.S2\endcsname{42.1}
\expandafter\def\csname cvn@s.hf.a0.0001.m0.e.S2\endcsname{59}
\expandafter\def\csname cvd@s.hf.a0.0001.m0.e.S2\endcsname{140}
\expandafter\def\csname cv@s.hf.a0.0001.m0.e.S3\endcsname{82.2}
\expandafter\def\csname cvn@s.hf.a0.0001.m0.e.S3\endcsname{111}
\expandafter\def\csname cvd@s.hf.a0.0001.m0.e.S3\endcsname{135}
\expandafter\def\csname cv@s.hf.a0.0001.m0.e.S4\endcsname{0.0}
\expandafter\def\csname cvn@s.hf.a0.0001.m0.e.S4\endcsname{0}
\expandafter\def\csname cvd@s.hf.a0.0001.m0.e.S4\endcsname{50}
\expandafter\def\csname cv@s.hf.a0.0001.m0.persuade.abstain\endcsname{0}
\expandafter\def\csname cvd@s.hf.a0.0001.m0.persuade.abstain\endcsname{25{,}993}
\expandafter\def\csname cv@s.hf.a0.0001.m0.persuade.ka\endcsname{0.0069}
\expandafter\def\csname cvd@s.hf.a0.0001.m0.persuade.ka\endcsname{25{,}993}
\expandafter\def\csname cv@s.hf.a0.0001.m100.c.S0\endcsname{6.5}
\expandafter\def\csname cvn@s.hf.a0.0001.m100.c.S0\endcsname{7}
\expandafter\def\csname cvd@s.hf.a0.0001.m100.c.S0\endcsname{108}
\expandafter\def\csname cv@s.hf.a0.0001.m100.c.S1\endcsname{3.7}
\expandafter\def\csname cvn@s.hf.a0.0001.m100.c.S1\endcsname{4}
\expandafter\def\csname cvd@s.hf.a0.0001.m100.c.S1\endcsname{108}
\expandafter\def\csname cv@s.hf.a0.0001.m100.c.S5\endcsname{0.0}
\expandafter\def\csname cvn@s.hf.a0.0001.m100.c.S5\endcsname{0}
\expandafter\def\csname cvd@s.hf.a0.0001.m100.c.S5\endcsname{108}
\expandafter\def\csname cv@s.hf.a0.0001.m100.c.S6\endcsname{0.0}
\expandafter\def\csname cvn@s.hf.a0.0001.m100.c.S6\endcsname{0}
\expandafter\def\csname cvd@s.hf.a0.0001.m100.c.S6\endcsname{108}
\expandafter\def\csname cv@s.hf.a0.0001.m100.codenet.abstain\endcsname{53.4}
\expandafter\def\csname cvd@s.hf.a0.0001.m100.codenet.abstain\endcsname{5{,}368}
\expandafter\def\csname cv@s.hf.a0.0001.m100.codenet.ka\endcsname{0}
\expandafter\def\csname cvd@s.hf.a0.0001.m100.codenet.ka\endcsname{5{,}368}
\expandafter\def\csname cv@s.hf.a0.0001.m100.e.S0\endcsname{100.0}
\expandafter\def\csname cvn@s.hf.a0.0001.m100.e.S0\endcsname{149}
\expandafter\def\csname cvd@s.hf.a0.0001.m100.e.S0\endcsname{149}
\expandafter\def\csname cv@s.hf.a0.0001.m100.e.S1\endcsname{98.7}
\expandafter\def\csname cvn@s.hf.a0.0001.m100.e.S1\endcsname{147}
\expandafter\def\csname cvd@s.hf.a0.0001.m100.e.S1\endcsname{149}
\expandafter\def\csname cv@s.hf.a0.0001.m100.e.S2\endcsname{41.4}
\expandafter\def\csname cvn@s.hf.a0.0001.m100.e.S2\endcsname{58}
\expandafter\def\csname cvd@s.hf.a0.0001.m100.e.S2\endcsname{140}
\expandafter\def\csname cv@s.hf.a0.0001.m100.e.S3\endcsname{81.5}
\expandafter\def\csname cvn@s.hf.a0.0001.m100.e.S3\endcsname{110}
\expandafter\def\csname cvd@s.hf.a0.0001.m100.e.S3\endcsname{135}
\expandafter\def\csname cv@s.hf.a0.0001.m100.e.S4\endcsname{0.0}
\expandafter\def\csname cvn@s.hf.a0.0001.m100.e.S4\endcsname{0}
\expandafter\def\csname cvd@s.hf.a0.0001.m100.e.S4\endcsname{50}
\expandafter\def\csname cv@s.hf.a0.0001.m100.persuade.abstain\endcsname{0.0077}
\expandafter\def\csname cvd@s.hf.a0.0001.m100.persuade.abstain\endcsname{25{,}993}
\expandafter\def\csname cv@s.hf.a0.0001.m100.persuade.ka\endcsname{0.0069}
\expandafter\def\csname cvd@s.hf.a0.0001.m100.persuade.ka\endcsname{25{,}993}
\expandafter\def\csname cv@s.hf.a0.0001.m200.c.S0\endcsname{1.9}
\expandafter\def\csname cvn@s.hf.a0.0001.m200.c.S0\endcsname{2}
\expandafter\def\csname cvd@s.hf.a0.0001.m200.c.S0\endcsname{108}
\expandafter\def\csname cv@s.hf.a0.0001.m200.c.S1\endcsname{1.9}
\expandafter\def\csname cvn@s.hf.a0.0001.m200.c.S1\endcsname{2}
\expandafter\def\csname cvd@s.hf.a0.0001.m200.c.S1\endcsname{108}
\expandafter\def\csname cv@s.hf.a0.0001.m200.c.S5\endcsname{0.0}
\expandafter\def\csname cvn@s.hf.a0.0001.m200.c.S5\endcsname{0}
\expandafter\def\csname cvd@s.hf.a0.0001.m200.c.S5\endcsname{108}
\expandafter\def\csname cv@s.hf.a0.0001.m200.c.S6\endcsname{0.0}
\expandafter\def\csname cvn@s.hf.a0.0001.m200.c.S6\endcsname{0}
\expandafter\def\csname cvd@s.hf.a0.0001.m200.c.S6\endcsname{108}
\expandafter\def\csname cv@s.hf.a0.0001.m200.codenet.abstain\endcsname{84.7}
\expandafter\def\csname cvd@s.hf.a0.0001.m200.codenet.abstain\endcsname{5{,}368}
\expandafter\def\csname cv@s.hf.a0.0001.m200.codenet.ka\endcsname{0}
\expandafter\def\csname cvd@s.hf.a0.0001.m200.codenet.ka\endcsname{5{,}368}
\expandafter\def\csname cv@s.hf.a0.0001.m200.e.S0\endcsname{98.7}
\expandafter\def\csname cvn@s.hf.a0.0001.m200.e.S0\endcsname{147}
\expandafter\def\csname cvd@s.hf.a0.0001.m200.e.S0\endcsname{149}
\expandafter\def\csname cv@s.hf.a0.0001.m200.e.S1\endcsname{90.6}
\expandafter\def\csname cvn@s.hf.a0.0001.m200.e.S1\endcsname{135}
\expandafter\def\csname cvd@s.hf.a0.0001.m200.e.S1\endcsname{149}
\expandafter\def\csname cv@s.hf.a0.0001.m200.e.S2\endcsname{37.1}
\expandafter\def\csname cvn@s.hf.a0.0001.m200.e.S2\endcsname{52}
\expandafter\def\csname cvd@s.hf.a0.0001.m200.e.S2\endcsname{140}
\expandafter\def\csname cv@s.hf.a0.0001.m200.e.S3\endcsname{71.1}
\expandafter\def\csname cvn@s.hf.a0.0001.m200.e.S3\endcsname{96}
\expandafter\def\csname cvd@s.hf.a0.0001.m200.e.S3\endcsname{135}
\expandafter\def\csname cv@s.hf.a0.0001.m200.e.S4\endcsname{0.0}
\expandafter\def\csname cvn@s.hf.a0.0001.m200.e.S4\endcsname{0}
\expandafter\def\csname cvd@s.hf.a0.0001.m200.e.S4\endcsname{50}
\expandafter\def\csname cv@s.hf.a0.0001.m200.persuade.abstain\endcsname{8.6}
\expandafter\def\csname cvd@s.hf.a0.0001.m200.persuade.abstain\endcsname{25{,}993}
\expandafter\def\csname cv@s.hf.a0.0001.m200.persuade.ka\endcsname{0.0065}
\expandafter\def\csname cvd@s.hf.a0.0001.m200.persuade.ka\endcsname{25{,}993}
\expandafter\def\csname cv@s.hf.a0.0001.m50.c.S0\endcsname{6.5}
\expandafter\def\csname cvn@s.hf.a0.0001.m50.c.S0\endcsname{7}
\expandafter\def\csname cvd@s.hf.a0.0001.m50.c.S0\endcsname{108}
\expandafter\def\csname cv@s.hf.a0.0001.m50.c.S1\endcsname{4.6}
\expandafter\def\csname cvn@s.hf.a0.0001.m50.c.S1\endcsname{5}
\expandafter\def\csname cvd@s.hf.a0.0001.m50.c.S1\endcsname{108}
\expandafter\def\csname cv@s.hf.a0.0001.m50.c.S5\endcsname{0.0}
\expandafter\def\csname cvn@s.hf.a0.0001.m50.c.S5\endcsname{0}
\expandafter\def\csname cvd@s.hf.a0.0001.m50.c.S5\endcsname{108}
\expandafter\def\csname cv@s.hf.a0.0001.m50.c.S6\endcsname{0.0}
\expandafter\def\csname cvn@s.hf.a0.0001.m50.c.S6\endcsname{0}
\expandafter\def\csname cvd@s.hf.a0.0001.m50.c.S6\endcsname{108}
\expandafter\def\csname cv@s.hf.a0.0001.m50.codenet.abstain\endcsname{21.3}
\expandafter\def\csname cvd@s.hf.a0.0001.m50.codenet.abstain\endcsname{5{,}368}
\expandafter\def\csname cv@s.hf.a0.0001.m50.codenet.ka\endcsname{0.00093}
\expandafter\def\csname cvd@s.hf.a0.0001.m50.codenet.ka\endcsname{5{,}368}
\expandafter\def\csname cv@s.hf.a0.0001.m50.e.S0\endcsname{100.0}
\expandafter\def\csname cvn@s.hf.a0.0001.m50.e.S0\endcsname{149}
\expandafter\def\csname cvd@s.hf.a0.0001.m50.e.S0\endcsname{149}
\expandafter\def\csname cv@s.hf.a0.0001.m50.e.S1\endcsname{98.7}
\expandafter\def\csname cvn@s.hf.a0.0001.m50.e.S1\endcsname{147}
\expandafter\def\csname cvd@s.hf.a0.0001.m50.e.S1\endcsname{149}
\expandafter\def\csname cv@s.hf.a0.0001.m50.e.S2\endcsname{42.1}
\expandafter\def\csname cvn@s.hf.a0.0001.m50.e.S2\endcsname{59}
\expandafter\def\csname cvd@s.hf.a0.0001.m50.e.S2\endcsname{140}
\expandafter\def\csname cv@s.hf.a0.0001.m50.e.S3\endcsname{82.2}
\expandafter\def\csname cvn@s.hf.a0.0001.m50.e.S3\endcsname{111}
\expandafter\def\csname cvd@s.hf.a0.0001.m50.e.S3\endcsname{135}
\expandafter\def\csname cv@s.hf.a0.0001.m50.e.S4\endcsname{0.0}
\expandafter\def\csname cvn@s.hf.a0.0001.m50.e.S4\endcsname{0}
\expandafter\def\csname cvd@s.hf.a0.0001.m50.e.S4\endcsname{50}
\expandafter\def\csname cv@s.hf.a0.0001.m50.persuade.abstain\endcsname{0}
\expandafter\def\csname cvd@s.hf.a0.0001.m50.persuade.abstain\endcsname{25{,}993}
\expandafter\def\csname cv@s.hf.a0.0001.m50.persuade.ka\endcsname{0.0069}
\expandafter\def\csname cvd@s.hf.a0.0001.m50.persuade.ka\endcsname{25{,}993}
\expandafter\def\csname cv@s.hf.a0.001.m0.c.S0\endcsname{9.3}
\expandafter\def\csname cvn@s.hf.a0.001.m0.c.S0\endcsname{10}
\expandafter\def\csname cvd@s.hf.a0.001.m0.c.S0\endcsname{108}
\expandafter\def\csname cv@s.hf.a0.001.m0.c.S1\endcsname{7.4}
\expandafter\def\csname cvn@s.hf.a0.001.m0.c.S1\endcsname{8}
\expandafter\def\csname cvd@s.hf.a0.001.m0.c.S1\endcsname{108}
\expandafter\def\csname cv@s.hf.a0.001.m0.c.S5\endcsname{1.9}
\expandafter\def\csname cvn@s.hf.a0.001.m0.c.S5\endcsname{2}
\expandafter\def\csname cvd@s.hf.a0.001.m0.c.S5\endcsname{108}
\expandafter\def\csname cv@s.hf.a0.001.m0.c.S6\endcsname{0.0}
\expandafter\def\csname cvn@s.hf.a0.001.m0.c.S6\endcsname{0}
\expandafter\def\csname cvd@s.hf.a0.001.m0.c.S6\endcsname{108}
\expandafter\def\csname cv@s.hf.a0.001.m0.codenet.abstain\endcsname{0}
\expandafter\def\csname cvd@s.hf.a0.001.m0.codenet.abstain\endcsname{5{,}368}
\expandafter\def\csname cv@s.hf.a0.001.m0.codenet.ka\endcsname{0.051}
\expandafter\def\csname cvd@s.hf.a0.001.m0.codenet.ka\endcsname{5{,}368}
\expandafter\def\csname cv@s.hf.a0.001.m0.e.S0\endcsname{100.0}
\expandafter\def\csname cvn@s.hf.a0.001.m0.e.S0\endcsname{149}
\expandafter\def\csname cvd@s.hf.a0.001.m0.e.S0\endcsname{149}
\expandafter\def\csname cv@s.hf.a0.001.m0.e.S1\endcsname{100.0}
\expandafter\def\csname cvn@s.hf.a0.001.m0.e.S1\endcsname{149}
\expandafter\def\csname cvd@s.hf.a0.001.m0.e.S1\endcsname{149}
\expandafter\def\csname cv@s.hf.a0.001.m0.e.S2\endcsname{58.6}
\expandafter\def\csname cvn@s.hf.a0.001.m0.e.S2\endcsname{82}
\expandafter\def\csname cvd@s.hf.a0.001.m0.e.S2\endcsname{140}
\expandafter\def\csname cv@s.hf.a0.001.m0.e.S3\endcsname{88.9}
\expandafter\def\csname cvn@s.hf.a0.001.m0.e.S3\endcsname{120}
\expandafter\def\csname cvd@s.hf.a0.001.m0.e.S3\endcsname{135}
\expandafter\def\csname cv@s.hf.a0.001.m0.e.S4\endcsname{2.0}
\expandafter\def\csname cvn@s.hf.a0.001.m0.e.S4\endcsname{1}
\expandafter\def\csname cvd@s.hf.a0.001.m0.e.S4\endcsname{50}
\expandafter\def\csname cv@s.hf.a0.001.m0.persuade.abstain\endcsname{0}
\expandafter\def\csname cvd@s.hf.a0.001.m0.persuade.abstain\endcsname{25{,}993}
\expandafter\def\csname cv@s.hf.a0.001.m0.persuade.ka\endcsname{0.068}
\expandafter\def\csname cvd@s.hf.a0.001.m0.persuade.ka\endcsname{25{,}993}
\expandafter\def\csname cv@s.hf.a0.001.m100.c.S0\endcsname{9.3}
\expandafter\def\csname cvn@s.hf.a0.001.m100.c.S0\endcsname{10}
\expandafter\def\csname cvd@s.hf.a0.001.m100.c.S0\endcsname{108}
\expandafter\def\csname cv@s.hf.a0.001.m100.c.S1\endcsname{5.6}
\expandafter\def\csname cvn@s.hf.a0.001.m100.c.S1\endcsname{6}
\expandafter\def\csname cvd@s.hf.a0.001.m100.c.S1\endcsname{108}
\expandafter\def\csname cv@s.hf.a0.001.m100.c.S5\endcsname{1.9}
\expandafter\def\csname cvn@s.hf.a0.001.m100.c.S5\endcsname{2}
\expandafter\def\csname cvd@s.hf.a0.001.m100.c.S5\endcsname{108}
\expandafter\def\csname cv@s.hf.a0.001.m100.c.S6\endcsname{0.0}
\expandafter\def\csname cvn@s.hf.a0.001.m100.c.S6\endcsname{0}
\expandafter\def\csname cvd@s.hf.a0.001.m100.c.S6\endcsname{108}
\expandafter\def\csname cv@s.hf.a0.001.m100.codenet.abstain\endcsname{53.4}
\expandafter\def\csname cvd@s.hf.a0.001.m100.codenet.abstain\endcsname{5{,}368}
\expandafter\def\csname cv@s.hf.a0.001.m100.codenet.ka\endcsname{0.022}
\expandafter\def\csname cvd@s.hf.a0.001.m100.codenet.ka\endcsname{5{,}368}
\expandafter\def\csname cv@s.hf.a0.001.m100.e.S0\endcsname{100.0}
\expandafter\def\csname cvn@s.hf.a0.001.m100.e.S0\endcsname{149}
\expandafter\def\csname cvd@s.hf.a0.001.m100.e.S0\endcsname{149}
\expandafter\def\csname cv@s.hf.a0.001.m100.e.S1\endcsname{100.0}
\expandafter\def\csname cvn@s.hf.a0.001.m100.e.S1\endcsname{149}
\expandafter\def\csname cvd@s.hf.a0.001.m100.e.S1\endcsname{149}
\expandafter\def\csname cv@s.hf.a0.001.m100.e.S2\endcsname{56.4}
\expandafter\def\csname cvn@s.hf.a0.001.m100.e.S2\endcsname{79}
\expandafter\def\csname cvd@s.hf.a0.001.m100.e.S2\endcsname{140}
\expandafter\def\csname cv@s.hf.a0.001.m100.e.S3\endcsname{86.7}
\expandafter\def\csname cvn@s.hf.a0.001.m100.e.S3\endcsname{117}
\expandafter\def\csname cvd@s.hf.a0.001.m100.e.S3\endcsname{135}
\expandafter\def\csname cv@s.hf.a0.001.m100.e.S4\endcsname{2.0}
\expandafter\def\csname cvn@s.hf.a0.001.m100.e.S4\endcsname{1}
\expandafter\def\csname cvd@s.hf.a0.001.m100.e.S4\endcsname{50}
\expandafter\def\csname cv@s.hf.a0.001.m100.persuade.abstain\endcsname{0.0077}
\expandafter\def\csname cvd@s.hf.a0.001.m100.persuade.abstain\endcsname{25{,}993}
\expandafter\def\csname cv@s.hf.a0.001.m100.persuade.ka\endcsname{0.068}
\expandafter\def\csname cvd@s.hf.a0.001.m100.persuade.ka\endcsname{25{,}993}
\expandafter\def\csname cv@s.hf.a0.001.m200.c.S0\endcsname{2.8}
\expandafter\def\csname cvn@s.hf.a0.001.m200.c.S0\endcsname{3}
\expandafter\def\csname cvd@s.hf.a0.001.m200.c.S0\endcsname{108}
\expandafter\def\csname cv@s.hf.a0.001.m200.c.S1\endcsname{1.9}
\expandafter\def\csname cvn@s.hf.a0.001.m200.c.S1\endcsname{2}
\expandafter\def\csname cvd@s.hf.a0.001.m200.c.S1\endcsname{108}
\expandafter\def\csname cv@s.hf.a0.001.m200.c.S5\endcsname{0.93}
\expandafter\def\csname cvn@s.hf.a0.001.m200.c.S5\endcsname{1}
\expandafter\def\csname cvd@s.hf.a0.001.m200.c.S5\endcsname{108}
\expandafter\def\csname cv@s.hf.a0.001.m200.c.S6\endcsname{0.0}
\expandafter\def\csname cvn@s.hf.a0.001.m200.c.S6\endcsname{0}
\expandafter\def\csname cvd@s.hf.a0.001.m200.c.S6\endcsname{108}
\expandafter\def\csname cv@s.hf.a0.001.m200.codenet.abstain\endcsname{84.7}
\expandafter\def\csname cvd@s.hf.a0.001.m200.codenet.abstain\endcsname{5{,}368}
\expandafter\def\csname cv@s.hf.a0.001.m200.codenet.ka\endcsname{0.0084}
\expandafter\def\csname cvd@s.hf.a0.001.m200.codenet.ka\endcsname{5{,}368}
\expandafter\def\csname cv@s.hf.a0.001.m200.e.S0\endcsname{98.7}
\expandafter\def\csname cvn@s.hf.a0.001.m200.e.S0\endcsname{147}
\expandafter\def\csname cvd@s.hf.a0.001.m200.e.S0\endcsname{149}
\expandafter\def\csname cv@s.hf.a0.001.m200.e.S1\endcsname{90.6}
\expandafter\def\csname cvn@s.hf.a0.001.m200.e.S1\endcsname{135}
\expandafter\def\csname cvd@s.hf.a0.001.m200.e.S1\endcsname{149}
\expandafter\def\csname cv@s.hf.a0.001.m200.e.S2\endcsname{50.0}
\expandafter\def\csname cvn@s.hf.a0.001.m200.e.S2\endcsname{70}
\expandafter\def\csname cvd@s.hf.a0.001.m200.e.S2\endcsname{140}
\expandafter\def\csname cv@s.hf.a0.001.m200.e.S3\endcsname{73.3}
\expandafter\def\csname cvn@s.hf.a0.001.m200.e.S3\endcsname{99}
\expandafter\def\csname cvd@s.hf.a0.001.m200.e.S3\endcsname{135}
\expandafter\def\csname cv@s.hf.a0.001.m200.e.S4\endcsname{2.0}
\expandafter\def\csname cvn@s.hf.a0.001.m200.e.S4\endcsname{1}
\expandafter\def\csname cvd@s.hf.a0.001.m200.e.S4\endcsname{50}
\expandafter\def\csname cv@s.hf.a0.001.m200.persuade.abstain\endcsname{8.6}
\expandafter\def\csname cvd@s.hf.a0.001.m200.persuade.abstain\endcsname{25{,}993}
\expandafter\def\csname cv@s.hf.a0.001.m200.persuade.ka\endcsname{0.063}
\expandafter\def\csname cvd@s.hf.a0.001.m200.persuade.ka\endcsname{25{,}993}
\expandafter\def\csname cv@s.hf.a0.001.m50.c.S0\endcsname{9.3}
\expandafter\def\csname cvn@s.hf.a0.001.m50.c.S0\endcsname{10}
\expandafter\def\csname cvd@s.hf.a0.001.m50.c.S0\endcsname{108}
\expandafter\def\csname cv@s.hf.a0.001.m50.c.S1\endcsname{7.4}
\expandafter\def\csname cvn@s.hf.a0.001.m50.c.S1\endcsname{8}
\expandafter\def\csname cvd@s.hf.a0.001.m50.c.S1\endcsname{108}
\expandafter\def\csname cv@s.hf.a0.001.m50.c.S5\endcsname{1.9}
\expandafter\def\csname cvn@s.hf.a0.001.m50.c.S5\endcsname{2}
\expandafter\def\csname cvd@s.hf.a0.001.m50.c.S5\endcsname{108}
\expandafter\def\csname cv@s.hf.a0.001.m50.c.S6\endcsname{0.0}
\expandafter\def\csname cvn@s.hf.a0.001.m50.c.S6\endcsname{0}
\expandafter\def\csname cvd@s.hf.a0.001.m50.c.S6\endcsname{108}
\expandafter\def\csname cv@s.hf.a0.001.m50.codenet.abstain\endcsname{21.3}
\expandafter\def\csname cvd@s.hf.a0.001.m50.codenet.abstain\endcsname{5{,}368}
\expandafter\def\csname cv@s.hf.a0.001.m50.codenet.ka\endcsname{0.038}
\expandafter\def\csname cvd@s.hf.a0.001.m50.codenet.ka\endcsname{5{,}368}
\expandafter\def\csname cv@s.hf.a0.001.m50.e.S0\endcsname{100.0}
\expandafter\def\csname cvn@s.hf.a0.001.m50.e.S0\endcsname{149}
\expandafter\def\csname cvd@s.hf.a0.001.m50.e.S0\endcsname{149}
\expandafter\def\csname cv@s.hf.a0.001.m50.e.S1\endcsname{100.0}
\expandafter\def\csname cvn@s.hf.a0.001.m50.e.S1\endcsname{149}
\expandafter\def\csname cvd@s.hf.a0.001.m50.e.S1\endcsname{149}
\expandafter\def\csname cv@s.hf.a0.001.m50.e.S2\endcsname{57.9}
\expandafter\def\csname cvn@s.hf.a0.001.m50.e.S2\endcsname{81}
\expandafter\def\csname cvd@s.hf.a0.001.m50.e.S2\endcsname{140}
\expandafter\def\csname cv@s.hf.a0.001.m50.e.S3\endcsname{88.1}
\expandafter\def\csname cvn@s.hf.a0.001.m50.e.S3\endcsname{119}
\expandafter\def\csname cvd@s.hf.a0.001.m50.e.S3\endcsname{135}
\expandafter\def\csname cv@s.hf.a0.001.m50.e.S4\endcsname{2.0}
\expandafter\def\csname cvn@s.hf.a0.001.m50.e.S4\endcsname{1}
\expandafter\def\csname cvd@s.hf.a0.001.m50.e.S4\endcsname{50}
\expandafter\def\csname cv@s.hf.a0.001.m50.persuade.abstain\endcsname{0}
\expandafter\def\csname cvd@s.hf.a0.001.m50.persuade.abstain\endcsname{25{,}993}
\expandafter\def\csname cv@s.hf.a0.001.m50.persuade.ka\endcsname{0.068}
\expandafter\def\csname cvd@s.hf.a0.001.m50.persuade.ka\endcsname{25{,}993}
\expandafter\def\csname cv@s.hf.a0.01.m0.c.S0\endcsname{25.0}
\expandafter\def\csname cvn@s.hf.a0.01.m0.c.S0\endcsname{27}
\expandafter\def\csname cvd@s.hf.a0.01.m0.c.S0\endcsname{108}
\expandafter\def\csname cv@s.hf.a0.01.m0.c.S1\endcsname{17.6}
\expandafter\def\csname cvn@s.hf.a0.01.m0.c.S1\endcsname{19}
\expandafter\def\csname cvd@s.hf.a0.01.m0.c.S1\endcsname{108}
\expandafter\def\csname cv@s.hf.a0.01.m0.c.S5\endcsname{3.7}
\expandafter\def\csname cvn@s.hf.a0.01.m0.c.S5\endcsname{4}
\expandafter\def\csname cvd@s.hf.a0.01.m0.c.S5\endcsname{108}
\expandafter\def\csname cv@s.hf.a0.01.m0.c.S6\endcsname{0.0}
\expandafter\def\csname cvn@s.hf.a0.01.m0.c.S6\endcsname{0}
\expandafter\def\csname cvd@s.hf.a0.01.m0.c.S6\endcsname{108}
\expandafter\def\csname cv@s.hf.a0.01.m0.codenet.abstain\endcsname{0}
\expandafter\def\csname cvd@s.hf.a0.01.m0.codenet.abstain\endcsname{5{,}368}
\expandafter\def\csname cv@s.hf.a0.01.m0.codenet.ka\endcsname{0.65}
\expandafter\def\csname cvd@s.hf.a0.01.m0.codenet.ka\endcsname{5{,}368}
\expandafter\def\csname cv@s.hf.a0.01.m0.e.S0\endcsname{100.0}
\expandafter\def\csname cvn@s.hf.a0.01.m0.e.S0\endcsname{149}
\expandafter\def\csname cvd@s.hf.a0.01.m0.e.S0\endcsname{149}
\expandafter\def\csname cv@s.hf.a0.01.m0.e.S1\endcsname{100.0}
\expandafter\def\csname cvn@s.hf.a0.01.m0.e.S1\endcsname{149}
\expandafter\def\csname cvd@s.hf.a0.01.m0.e.S1\endcsname{149}
\expandafter\def\csname cv@s.hf.a0.01.m0.e.S2\endcsname{76.4}
\expandafter\def\csname cvn@s.hf.a0.01.m0.e.S2\endcsname{107}
\expandafter\def\csname cvd@s.hf.a0.01.m0.e.S2\endcsname{140}
\expandafter\def\csname cv@s.hf.a0.01.m0.e.S3\endcsname{94.8}
\expandafter\def\csname cvn@s.hf.a0.01.m0.e.S3\endcsname{128}
\expandafter\def\csname cvd@s.hf.a0.01.m0.e.S3\endcsname{135}
\expandafter\def\csname cv@s.hf.a0.01.m0.e.S4\endcsname{6.0}
\expandafter\def\csname cvn@s.hf.a0.01.m0.e.S4\endcsname{3}
\expandafter\def\csname cvd@s.hf.a0.01.m0.e.S4\endcsname{50}
\expandafter\def\csname cv@s.hf.a0.01.m0.persuade.abstain\endcsname{0}
\expandafter\def\csname cvd@s.hf.a0.01.m0.persuade.abstain\endcsname{25{,}993}
\expandafter\def\csname cv@s.hf.a0.01.m0.persuade.ka\endcsname{0.69}
\expandafter\def\csname cvd@s.hf.a0.01.m0.persuade.ka\endcsname{25{,}993}
\expandafter\def\csname cv@s.hf.a0.01.m100.c.S0\endcsname{24.1}
\expandafter\def\csname cvn@s.hf.a0.01.m100.c.S0\endcsname{26}
\expandafter\def\csname cvd@s.hf.a0.01.m100.c.S0\endcsname{108}
\expandafter\def\csname cv@s.hf.a0.01.m100.c.S1\endcsname{12.0}
\expandafter\def\csname cvn@s.hf.a0.01.m100.c.S1\endcsname{13}
\expandafter\def\csname cvd@s.hf.a0.01.m100.c.S1\endcsname{108}
\expandafter\def\csname cv@s.hf.a0.01.m100.c.S5\endcsname{3.7}
\expandafter\def\csname cvn@s.hf.a0.01.m100.c.S5\endcsname{4}
\expandafter\def\csname cvd@s.hf.a0.01.m100.c.S5\endcsname{108}
\expandafter\def\csname cv@s.hf.a0.01.m100.c.S6\endcsname{0.0}
\expandafter\def\csname cvn@s.hf.a0.01.m100.c.S6\endcsname{0}
\expandafter\def\csname cvd@s.hf.a0.01.m100.c.S6\endcsname{108}
\expandafter\def\csname cv@s.hf.a0.01.m100.codenet.abstain\endcsname{53.4}
\expandafter\def\csname cvd@s.hf.a0.01.m100.codenet.abstain\endcsname{5{,}368}
\expandafter\def\csname cv@s.hf.a0.01.m100.codenet.ka\endcsname{0.33}
\expandafter\def\csname cvd@s.hf.a0.01.m100.codenet.ka\endcsname{5{,}368}
\expandafter\def\csname cv@s.hf.a0.01.m100.e.S0\endcsname{100.0}
\expandafter\def\csname cvn@s.hf.a0.01.m100.e.S0\endcsname{149}
\expandafter\def\csname cvd@s.hf.a0.01.m100.e.S0\endcsname{149}
\expandafter\def\csname cv@s.hf.a0.01.m100.e.S1\endcsname{100.0}
\expandafter\def\csname cvn@s.hf.a0.01.m100.e.S1\endcsname{149}
\expandafter\def\csname cvd@s.hf.a0.01.m100.e.S1\endcsname{149}
\expandafter\def\csname cv@s.hf.a0.01.m100.e.S2\endcsname{73.6}
\expandafter\def\csname cvn@s.hf.a0.01.m100.e.S2\endcsname{103}
\expandafter\def\csname cvd@s.hf.a0.01.m100.e.S2\endcsname{140}
\expandafter\def\csname cv@s.hf.a0.01.m100.e.S3\endcsname{91.1}
\expandafter\def\csname cvn@s.hf.a0.01.m100.e.S3\endcsname{123}
\expandafter\def\csname cvd@s.hf.a0.01.m100.e.S3\endcsname{135}
\expandafter\def\csname cv@s.hf.a0.01.m100.e.S4\endcsname{6.0}
\expandafter\def\csname cvn@s.hf.a0.01.m100.e.S4\endcsname{3}
\expandafter\def\csname cvd@s.hf.a0.01.m100.e.S4\endcsname{50}
\expandafter\def\csname cv@s.hf.a0.01.m100.persuade.abstain\endcsname{0.0077}
\expandafter\def\csname cvd@s.hf.a0.01.m100.persuade.abstain\endcsname{25{,}993}
\expandafter\def\csname cv@s.hf.a0.01.m100.persuade.ka\endcsname{0.69}
\expandafter\def\csname cvd@s.hf.a0.01.m100.persuade.ka\endcsname{25{,}993}
\expandafter\def\csname cv@s.hf.a0.01.m200.c.S0\endcsname{7.4}
\expandafter\def\csname cvn@s.hf.a0.01.m200.c.S0\endcsname{8}
\expandafter\def\csname cvd@s.hf.a0.01.m200.c.S0\endcsname{108}
\expandafter\def\csname cv@s.hf.a0.01.m200.c.S1\endcsname{3.7}
\expandafter\def\csname cvn@s.hf.a0.01.m200.c.S1\endcsname{4}
\expandafter\def\csname cvd@s.hf.a0.01.m200.c.S1\endcsname{108}
\expandafter\def\csname cv@s.hf.a0.01.m200.c.S5\endcsname{2.8}
\expandafter\def\csname cvn@s.hf.a0.01.m200.c.S5\endcsname{3}
\expandafter\def\csname cvd@s.hf.a0.01.m200.c.S5\endcsname{108}
\expandafter\def\csname cv@s.hf.a0.01.m200.c.S6\endcsname{0.0}
\expandafter\def\csname cvn@s.hf.a0.01.m200.c.S6\endcsname{0}
\expandafter\def\csname cvd@s.hf.a0.01.m200.c.S6\endcsname{108}
\expandafter\def\csname cv@s.hf.a0.01.m200.codenet.abstain\endcsname{84.7}
\expandafter\def\csname cvd@s.hf.a0.01.m200.codenet.abstain\endcsname{5{,}368}
\expandafter\def\csname cv@s.hf.a0.01.m200.codenet.ka\endcsname{0.10}
\expandafter\def\csname cvd@s.hf.a0.01.m200.codenet.ka\endcsname{5{,}368}
\expandafter\def\csname cv@s.hf.a0.01.m200.e.S0\endcsname{98.7}
\expandafter\def\csname cvn@s.hf.a0.01.m200.e.S0\endcsname{147}
\expandafter\def\csname cvd@s.hf.a0.01.m200.e.S0\endcsname{149}
\expandafter\def\csname cv@s.hf.a0.01.m200.e.S1\endcsname{90.6}
\expandafter\def\csname cvn@s.hf.a0.01.m200.e.S1\endcsname{135}
\expandafter\def\csname cvd@s.hf.a0.01.m200.e.S1\endcsname{149}
\expandafter\def\csname cv@s.hf.a0.01.m200.e.S2\endcsname{65.0}
\expandafter\def\csname cvn@s.hf.a0.01.m200.e.S2\endcsname{91}
\expandafter\def\csname cvd@s.hf.a0.01.m200.e.S2\endcsname{140}
\expandafter\def\csname cv@s.hf.a0.01.m200.e.S3\endcsname{76.3}
\expandafter\def\csname cvn@s.hf.a0.01.m200.e.S3\endcsname{103}
\expandafter\def\csname cvd@s.hf.a0.01.m200.e.S3\endcsname{135}
\expandafter\def\csname cv@s.hf.a0.01.m200.e.S4\endcsname{6.0}
\expandafter\def\csname cvn@s.hf.a0.01.m200.e.S4\endcsname{3}
\expandafter\def\csname cvd@s.hf.a0.01.m200.e.S4\endcsname{50}
\expandafter\def\csname cv@s.hf.a0.01.m200.persuade.abstain\endcsname{8.6}
\expandafter\def\csname cvd@s.hf.a0.01.m200.persuade.abstain\endcsname{25{,}993}
\expandafter\def\csname cv@s.hf.a0.01.m200.persuade.ka\endcsname{0.63}
\expandafter\def\csname cvd@s.hf.a0.01.m200.persuade.ka\endcsname{25{,}993}
\expandafter\def\csname cv@s.hf.a0.01.m50.c.S0\endcsname{25.0}
\expandafter\def\csname cvn@s.hf.a0.01.m50.c.S0\endcsname{27}
\expandafter\def\csname cvd@s.hf.a0.01.m50.c.S0\endcsname{108}
\expandafter\def\csname cv@s.hf.a0.01.m50.c.S1\endcsname{16.7}
\expandafter\def\csname cvn@s.hf.a0.01.m50.c.S1\endcsname{18}
\expandafter\def\csname cvd@s.hf.a0.01.m50.c.S1\endcsname{108}
\expandafter\def\csname cv@s.hf.a0.01.m50.c.S5\endcsname{3.7}
\expandafter\def\csname cvn@s.hf.a0.01.m50.c.S5\endcsname{4}
\expandafter\def\csname cvd@s.hf.a0.01.m50.c.S5\endcsname{108}
\expandafter\def\csname cv@s.hf.a0.01.m50.c.S6\endcsname{0.0}
\expandafter\def\csname cvn@s.hf.a0.01.m50.c.S6\endcsname{0}
\expandafter\def\csname cvd@s.hf.a0.01.m50.c.S6\endcsname{108}
\expandafter\def\csname cv@s.hf.a0.01.m50.codenet.abstain\endcsname{21.3}
\expandafter\def\csname cvd@s.hf.a0.01.m50.codenet.abstain\endcsname{5{,}368}
\expandafter\def\csname cv@s.hf.a0.01.m50.codenet.ka\endcsname{0.51}
\expandafter\def\csname cvd@s.hf.a0.01.m50.codenet.ka\endcsname{5{,}368}
\expandafter\def\csname cv@s.hf.a0.01.m50.e.S0\endcsname{100.0}
\expandafter\def\csname cvn@s.hf.a0.01.m50.e.S0\endcsname{149}
\expandafter\def\csname cvd@s.hf.a0.01.m50.e.S0\endcsname{149}
\expandafter\def\csname cv@s.hf.a0.01.m50.e.S1\endcsname{100.0}
\expandafter\def\csname cvn@s.hf.a0.01.m50.e.S1\endcsname{149}
\expandafter\def\csname cvd@s.hf.a0.01.m50.e.S1\endcsname{149}
\expandafter\def\csname cv@s.hf.a0.01.m50.e.S2\endcsname{75.7}
\expandafter\def\csname cvn@s.hf.a0.01.m50.e.S2\endcsname{106}
\expandafter\def\csname cvd@s.hf.a0.01.m50.e.S2\endcsname{140}
\expandafter\def\csname cv@s.hf.a0.01.m50.e.S3\endcsname{94.1}
\expandafter\def\csname cvn@s.hf.a0.01.m50.e.S3\endcsname{127}
\expandafter\def\csname cvd@s.hf.a0.01.m50.e.S3\endcsname{135}
\expandafter\def\csname cv@s.hf.a0.01.m50.e.S4\endcsname{6.0}
\expandafter\def\csname cvn@s.hf.a0.01.m50.e.S4\endcsname{3}
\expandafter\def\csname cvd@s.hf.a0.01.m50.e.S4\endcsname{50}
\expandafter\def\csname cv@s.hf.a0.01.m50.persuade.abstain\endcsname{0}
\expandafter\def\csname cvd@s.hf.a0.01.m50.persuade.abstain\endcsname{25{,}993}
\expandafter\def\csname cv@s.hf.a0.01.m50.persuade.ka\endcsname{0.69}
\expandafter\def\csname cvd@s.hf.a0.01.m50.persuade.ka\endcsname{25{,}993}
\expandafter\def\csname cv@s.hf.a1e5.m0.c.S0\endcsname{3.7}
\expandafter\def\csname cvn@s.hf.a1e5.m0.c.S0\endcsname{4}
\expandafter\def\csname cvd@s.hf.a1e5.m0.c.S0\endcsname{108}
\expandafter\def\csname cv@s.hf.a1e5.m0.c.S1\endcsname{1.9}
\expandafter\def\csname cvn@s.hf.a1e5.m0.c.S1\endcsname{2}
\expandafter\def\csname cvd@s.hf.a1e5.m0.c.S1\endcsname{108}
\expandafter\def\csname cv@s.hf.a1e5.m0.c.S5\endcsname{0.0}
\expandafter\def\csname cvn@s.hf.a1e5.m0.c.S5\endcsname{0}
\expandafter\def\csname cvd@s.hf.a1e5.m0.c.S5\endcsname{108}
\expandafter\def\csname cv@s.hf.a1e5.m0.c.S6\endcsname{0.0}
\expandafter\def\csname cvn@s.hf.a1e5.m0.c.S6\endcsname{0}
\expandafter\def\csname cvd@s.hf.a1e5.m0.c.S6\endcsname{108}
\expandafter\def\csname cv@s.hf.a1e5.m0.codenet.abstain\endcsname{0}
\expandafter\def\csname cvd@s.hf.a1e5.m0.codenet.abstain\endcsname{5{,}368}
\expandafter\def\csname cv@s.hf.a1e5.m0.codenet.ka\endcsname{0}
\expandafter\def\csname cvd@s.hf.a1e5.m0.codenet.ka\endcsname{5{,}368}
\expandafter\def\csname cv@s.hf.a1e5.m0.e.S0\endcsname{99.3}
\expandafter\def\csname cvn@s.hf.a1e5.m0.e.S0\endcsname{148}
\expandafter\def\csname cvd@s.hf.a1e5.m0.e.S0\endcsname{149}
\expandafter\def\csname cv@s.hf.a1e5.m0.e.S1\endcsname{98.7}
\expandafter\def\csname cvn@s.hf.a1e5.m0.e.S1\endcsname{147}
\expandafter\def\csname cvd@s.hf.a1e5.m0.e.S1\endcsname{149}
\expandafter\def\csname cv@s.hf.a1e5.m0.e.S2\endcsname{30.7}
\expandafter\def\csname cvn@s.hf.a1e5.m0.e.S2\endcsname{43}
\expandafter\def\csname cvd@s.hf.a1e5.m0.e.S2\endcsname{140}
\expandafter\def\csname cv@s.hf.a1e5.m0.e.S3\endcsname{75.6}
\expandafter\def\csname cvn@s.hf.a1e5.m0.e.S3\endcsname{102}
\expandafter\def\csname cvd@s.hf.a1e5.m0.e.S3\endcsname{135}
\expandafter\def\csname cv@s.hf.a1e5.m0.e.S4\endcsname{0.0}
\expandafter\def\csname cvn@s.hf.a1e5.m0.e.S4\endcsname{0}
\expandafter\def\csname cvd@s.hf.a1e5.m0.e.S4\endcsname{50}
\expandafter\def\csname cv@s.hf.a1e5.m0.persuade.abstain\endcsname{0}
\expandafter\def\csname cvd@s.hf.a1e5.m0.persuade.abstain\endcsname{25{,}993}
\expandafter\def\csname cv@s.hf.a1e5.m0.persuade.ka\endcsname{0.0012}
\expandafter\def\csname cvd@s.hf.a1e5.m0.persuade.ka\endcsname{25{,}993}
\expandafter\def\csname cv@s.hf.a1e5.m100.c.S0\endcsname{3.7}
\expandafter\def\csname cvn@s.hf.a1e5.m100.c.S0\endcsname{4}
\expandafter\def\csname cvd@s.hf.a1e5.m100.c.S0\endcsname{108}
\expandafter\def\csname cv@s.hf.a1e5.m100.c.S1\endcsname{1.9}
\expandafter\def\csname cvn@s.hf.a1e5.m100.c.S1\endcsname{2}
\expandafter\def\csname cvd@s.hf.a1e5.m100.c.S1\endcsname{108}
\expandafter\def\csname cv@s.hf.a1e5.m100.c.S5\endcsname{0.0}
\expandafter\def\csname cvn@s.hf.a1e5.m100.c.S5\endcsname{0}
\expandafter\def\csname cvd@s.hf.a1e5.m100.c.S5\endcsname{108}
\expandafter\def\csname cv@s.hf.a1e5.m100.c.S6\endcsname{0.0}
\expandafter\def\csname cvn@s.hf.a1e5.m100.c.S6\endcsname{0}
\expandafter\def\csname cvd@s.hf.a1e5.m100.c.S6\endcsname{108}
\expandafter\def\csname cv@s.hf.a1e5.m100.codenet.abstain\endcsname{53.4}
\expandafter\def\csname cvd@s.hf.a1e5.m100.codenet.abstain\endcsname{5{,}368}
\expandafter\def\csname cv@s.hf.a1e5.m100.codenet.ka\endcsname{0}
\expandafter\def\csname cvd@s.hf.a1e5.m100.codenet.ka\endcsname{5{,}368}
\expandafter\def\csname cv@s.hf.a1e5.m100.e.S0\endcsname{99.3}
\expandafter\def\csname cvn@s.hf.a1e5.m100.e.S0\endcsname{148}
\expandafter\def\csname cvd@s.hf.a1e5.m100.e.S0\endcsname{149}
\expandafter\def\csname cv@s.hf.a1e5.m100.e.S1\endcsname{98.7}
\expandafter\def\csname cvn@s.hf.a1e5.m100.e.S1\endcsname{147}
\expandafter\def\csname cvd@s.hf.a1e5.m100.e.S1\endcsname{149}
\expandafter\def\csname cv@s.hf.a1e5.m100.e.S2\endcsname{30.0}
\expandafter\def\csname cvn@s.hf.a1e5.m100.e.S2\endcsname{42}
\expandafter\def\csname cvd@s.hf.a1e5.m100.e.S2\endcsname{140}
\expandafter\def\csname cv@s.hf.a1e5.m100.e.S3\endcsname{74.8}
\expandafter\def\csname cvn@s.hf.a1e5.m100.e.S3\endcsname{101}
\expandafter\def\csname cvd@s.hf.a1e5.m100.e.S3\endcsname{135}
\expandafter\def\csname cv@s.hf.a1e5.m100.e.S4\endcsname{0.0}
\expandafter\def\csname cvn@s.hf.a1e5.m100.e.S4\endcsname{0}
\expandafter\def\csname cvd@s.hf.a1e5.m100.e.S4\endcsname{50}
\expandafter\def\csname cv@s.hf.a1e5.m100.persuade.abstain\endcsname{0.0077}
\expandafter\def\csname cvd@s.hf.a1e5.m100.persuade.abstain\endcsname{25{,}993}
\expandafter\def\csname cv@s.hf.a1e5.m100.persuade.ka\endcsname{0.0012}
\expandafter\def\csname cvd@s.hf.a1e5.m100.persuade.ka\endcsname{25{,}993}
\expandafter\def\csname cv@s.hf.a1e5.m200.c.S0\endcsname{0.93}
\expandafter\def\csname cvn@s.hf.a1e5.m200.c.S0\endcsname{1}
\expandafter\def\csname cvd@s.hf.a1e5.m200.c.S0\endcsname{108}
\expandafter\def\csname cv@s.hf.a1e5.m200.c.S1\endcsname{0.93}
\expandafter\def\csname cvn@s.hf.a1e5.m200.c.S1\endcsname{1}
\expandafter\def\csname cvd@s.hf.a1e5.m200.c.S1\endcsname{108}
\expandafter\def\csname cv@s.hf.a1e5.m200.c.S5\endcsname{0.0}
\expandafter\def\csname cvn@s.hf.a1e5.m200.c.S5\endcsname{0}
\expandafter\def\csname cvd@s.hf.a1e5.m200.c.S5\endcsname{108}
\expandafter\def\csname cv@s.hf.a1e5.m200.c.S6\endcsname{0.0}
\expandafter\def\csname cvn@s.hf.a1e5.m200.c.S6\endcsname{0}
\expandafter\def\csname cvd@s.hf.a1e5.m200.c.S6\endcsname{108}
\expandafter\def\csname cv@s.hf.a1e5.m200.codenet.abstain\endcsname{84.7}
\expandafter\def\csname cvd@s.hf.a1e5.m200.codenet.abstain\endcsname{5{,}368}
\expandafter\def\csname cv@s.hf.a1e5.m200.codenet.ka\endcsname{0}
\expandafter\def\csname cvd@s.hf.a1e5.m200.codenet.ka\endcsname{5{,}368}
\expandafter\def\csname cv@s.hf.a1e5.m200.e.S0\endcsname{98.0}
\expandafter\def\csname cvn@s.hf.a1e5.m200.e.S0\endcsname{146}
\expandafter\def\csname cvd@s.hf.a1e5.m200.e.S0\endcsname{149}
\expandafter\def\csname cv@s.hf.a1e5.m200.e.S1\endcsname{90.6}
\expandafter\def\csname cvn@s.hf.a1e5.m200.e.S1\endcsname{135}
\expandafter\def\csname cvd@s.hf.a1e5.m200.e.S1\endcsname{149}
\expandafter\def\csname cv@s.hf.a1e5.m200.e.S2\endcsname{27.9}
\expandafter\def\csname cvn@s.hf.a1e5.m200.e.S2\endcsname{39}
\expandafter\def\csname cvd@s.hf.a1e5.m200.e.S2\endcsname{140}
\expandafter\def\csname cv@s.hf.a1e5.m200.e.S3\endcsname{66.7}
\expandafter\def\csname cvn@s.hf.a1e5.m200.e.S3\endcsname{90}
\expandafter\def\csname cvd@s.hf.a1e5.m200.e.S3\endcsname{135}
\expandafter\def\csname cv@s.hf.a1e5.m200.e.S4\endcsname{0.0}
\expandafter\def\csname cvn@s.hf.a1e5.m200.e.S4\endcsname{0}
\expandafter\def\csname cvd@s.hf.a1e5.m200.e.S4\endcsname{50}
\expandafter\def\csname cv@s.hf.a1e5.m200.persuade.abstain\endcsname{8.6}
\expandafter\def\csname cvd@s.hf.a1e5.m200.persuade.abstain\endcsname{25{,}993}
\expandafter\def\csname cv@s.hf.a1e5.m200.persuade.ka\endcsname{0.00096}
\expandafter\def\csname cvd@s.hf.a1e5.m200.persuade.ka\endcsname{25{,}993}
\expandafter\def\csname cv@s.hf.a1e5.m50.c.S0\endcsname{3.7}
\expandafter\def\csname cvn@s.hf.a1e5.m50.c.S0\endcsname{4}
\expandafter\def\csname cvd@s.hf.a1e5.m50.c.S0\endcsname{108}
\expandafter\def\csname cv@s.hf.a1e5.m50.c.S1\endcsname{1.9}
\expandafter\def\csname cvn@s.hf.a1e5.m50.c.S1\endcsname{2}
\expandafter\def\csname cvd@s.hf.a1e5.m50.c.S1\endcsname{108}
\expandafter\def\csname cv@s.hf.a1e5.m50.c.S5\endcsname{0.0}
\expandafter\def\csname cvn@s.hf.a1e5.m50.c.S5\endcsname{0}
\expandafter\def\csname cvd@s.hf.a1e5.m50.c.S5\endcsname{108}
\expandafter\def\csname cv@s.hf.a1e5.m50.c.S6\endcsname{0.0}
\expandafter\def\csname cvn@s.hf.a1e5.m50.c.S6\endcsname{0}
\expandafter\def\csname cvd@s.hf.a1e5.m50.c.S6\endcsname{108}
\expandafter\def\csname cv@s.hf.a1e5.m50.codenet.abstain\endcsname{21.3}
\expandafter\def\csname cvd@s.hf.a1e5.m50.codenet.abstain\endcsname{5{,}368}
\expandafter\def\csname cv@s.hf.a1e5.m50.codenet.ka\endcsname{0}
\expandafter\def\csname cvd@s.hf.a1e5.m50.codenet.ka\endcsname{5{,}368}
\expandafter\def\csname cv@s.hf.a1e5.m50.e.S0\endcsname{99.3}
\expandafter\def\csname cvn@s.hf.a1e5.m50.e.S0\endcsname{148}
\expandafter\def\csname cvd@s.hf.a1e5.m50.e.S0\endcsname{149}
\expandafter\def\csname cv@s.hf.a1e5.m50.e.S1\endcsname{98.7}
\expandafter\def\csname cvn@s.hf.a1e5.m50.e.S1\endcsname{147}
\expandafter\def\csname cvd@s.hf.a1e5.m50.e.S1\endcsname{149}
\expandafter\def\csname cv@s.hf.a1e5.m50.e.S2\endcsname{30.7}
\expandafter\def\csname cvn@s.hf.a1e5.m50.e.S2\endcsname{43}
\expandafter\def\csname cvd@s.hf.a1e5.m50.e.S2\endcsname{140}
\expandafter\def\csname cv@s.hf.a1e5.m50.e.S3\endcsname{75.6}
\expandafter\def\csname cvn@s.hf.a1e5.m50.e.S3\endcsname{102}
\expandafter\def\csname cvd@s.hf.a1e5.m50.e.S3\endcsname{135}
\expandafter\def\csname cv@s.hf.a1e5.m50.e.S4\endcsname{0.0}
\expandafter\def\csname cvn@s.hf.a1e5.m50.e.S4\endcsname{0}
\expandafter\def\csname cvd@s.hf.a1e5.m50.e.S4\endcsname{50}
\expandafter\def\csname cv@s.hf.a1e5.m50.persuade.abstain\endcsname{0}
\expandafter\def\csname cvd@s.hf.a1e5.m50.persuade.abstain\endcsname{25{,}993}
\expandafter\def\csname cv@s.hf.a1e5.m50.persuade.ka\endcsname{0.0012}
\expandafter\def\csname cvd@s.hf.a1e5.m50.persuade.ka\endcsname{25{,}993}
\expandafter\def\csname cv@s.kgwx.a0.0001.m0.c.S0\endcsname{25.9}
\expandafter\def\csname cvn@s.kgwx.a0.0001.m0.c.S0\endcsname{30}
\expandafter\def\csname cvd@s.kgwx.a0.0001.m0.c.S0\endcsname{116}
\expandafter\def\csname cv@s.kgwx.a0.0001.m0.c.S1\endcsname{17.2}
\expandafter\def\csname cvn@s.kgwx.a0.0001.m0.c.S1\endcsname{20}
\expandafter\def\csname cvd@s.kgwx.a0.0001.m0.c.S1\endcsname{116}
\expandafter\def\csname cv@s.kgwx.a0.0001.m0.c.S5\endcsname{16.4}
\expandafter\def\csname cvn@s.kgwx.a0.0001.m0.c.S5\endcsname{19}
\expandafter\def\csname cvd@s.kgwx.a0.0001.m0.c.S5\endcsname{116}
\expandafter\def\csname cv@s.kgwx.a0.0001.m0.c.S6\endcsname{0.0}
\expandafter\def\csname cvn@s.kgwx.a0.0001.m0.c.S6\endcsname{0}
\expandafter\def\csname cvd@s.kgwx.a0.0001.m0.c.S6\endcsname{116}
\expandafter\def\csname cv@s.kgwx.a0.0001.m0.codenet.abstain\endcsname{0}
\expandafter\def\csname cvd@s.kgwx.a0.0001.m0.codenet.abstain\endcsname{5{,}368}
\expandafter\def\csname cv@s.kgwx.a0.0001.m0.codenet.ka\endcsname{0.29}
\expandafter\def\csname cvd@s.kgwx.a0.0001.m0.codenet.ka\endcsname{5{,}368}
\expandafter\def\csname cv@s.kgwx.a0.0001.m0.e.S0\endcsname{100.0}
\expandafter\def\csname cvn@s.kgwx.a0.0001.m0.e.S0\endcsname{149}
\expandafter\def\csname cvd@s.kgwx.a0.0001.m0.e.S0\endcsname{149}
\expandafter\def\csname cv@s.kgwx.a0.0001.m0.e.S1\endcsname{99.3}
\expandafter\def\csname cvn@s.kgwx.a0.0001.m0.e.S1\endcsname{148}
\expandafter\def\csname cvd@s.kgwx.a0.0001.m0.e.S1\endcsname{149}
\expandafter\def\csname cv@s.kgwx.a0.0001.m0.e.S2\endcsname{44.6}
\expandafter\def\csname cvn@s.kgwx.a0.0001.m0.e.S2\endcsname{62}
\expandafter\def\csname cvd@s.kgwx.a0.0001.m0.e.S2\endcsname{139}
\expandafter\def\csname cv@s.kgwx.a0.0001.m0.e.S3\endcsname{81.0}
\expandafter\def\csname cvn@s.kgwx.a0.0001.m0.e.S3\endcsname{111}
\expandafter\def\csname cvd@s.kgwx.a0.0001.m0.e.S3\endcsname{137}
\expandafter\def\csname cv@s.kgwx.a0.0001.m0.e.S4\endcsname{8.0}
\expandafter\def\csname cvn@s.kgwx.a0.0001.m0.e.S4\endcsname{4}
\expandafter\def\csname cvd@s.kgwx.a0.0001.m0.e.S4\endcsname{50}
\expandafter\def\csname cv@s.kgwx.a0.0001.m0.persuade.abstain\endcsname{0}
\expandafter\def\csname cvd@s.kgwx.a0.0001.m0.persuade.abstain\endcsname{25{,}993}
\expandafter\def\csname cv@s.kgwx.a0.0001.m0.persuade.ka\endcsname{0.65}
\expandafter\def\csname cvd@s.kgwx.a0.0001.m0.persuade.ka\endcsname{25{,}993}
\expandafter\def\csname cv@s.kgwx.a0.0001.m100.c.S0\endcsname{24.1}
\expandafter\def\csname cvn@s.kgwx.a0.0001.m100.c.S0\endcsname{28}
\expandafter\def\csname cvd@s.kgwx.a0.0001.m100.c.S0\endcsname{116}
\expandafter\def\csname cv@s.kgwx.a0.0001.m100.c.S1\endcsname{15.5}
\expandafter\def\csname cvn@s.kgwx.a0.0001.m100.c.S1\endcsname{18}
\expandafter\def\csname cvd@s.kgwx.a0.0001.m100.c.S1\endcsname{116}
\expandafter\def\csname cv@s.kgwx.a0.0001.m100.c.S5\endcsname{14.7}
\expandafter\def\csname cvn@s.kgwx.a0.0001.m100.c.S5\endcsname{17}
\expandafter\def\csname cvd@s.kgwx.a0.0001.m100.c.S5\endcsname{116}
\expandafter\def\csname cv@s.kgwx.a0.0001.m100.c.S6\endcsname{0.0}
\expandafter\def\csname cvn@s.kgwx.a0.0001.m100.c.S6\endcsname{0}
\expandafter\def\csname cvd@s.kgwx.a0.0001.m100.c.S6\endcsname{116}
\expandafter\def\csname cv@s.kgwx.a0.0001.m100.codenet.abstain\endcsname{45.7}
\expandafter\def\csname cvd@s.kgwx.a0.0001.m100.codenet.abstain\endcsname{5{,}368}
\expandafter\def\csname cv@s.kgwx.a0.0001.m100.codenet.ka\endcsname{0.25}
\expandafter\def\csname cvd@s.kgwx.a0.0001.m100.codenet.ka\endcsname{5{,}368}
\expandafter\def\csname cv@s.kgwx.a0.0001.m100.e.S0\endcsname{100.0}
\expandafter\def\csname cvn@s.kgwx.a0.0001.m100.e.S0\endcsname{149}
\expandafter\def\csname cvd@s.kgwx.a0.0001.m100.e.S0\endcsname{149}
\expandafter\def\csname cv@s.kgwx.a0.0001.m100.e.S1\endcsname{99.3}
\expandafter\def\csname cvn@s.kgwx.a0.0001.m100.e.S1\endcsname{148}
\expandafter\def\csname cvd@s.kgwx.a0.0001.m100.e.S1\endcsname{149}
\expandafter\def\csname cv@s.kgwx.a0.0001.m100.e.S2\endcsname{44.6}
\expandafter\def\csname cvn@s.kgwx.a0.0001.m100.e.S2\endcsname{62}
\expandafter\def\csname cvd@s.kgwx.a0.0001.m100.e.S2\endcsname{139}
\expandafter\def\csname cv@s.kgwx.a0.0001.m100.e.S3\endcsname{81.0}
\expandafter\def\csname cvn@s.kgwx.a0.0001.m100.e.S3\endcsname{111}
\expandafter\def\csname cvd@s.kgwx.a0.0001.m100.e.S3\endcsname{137}
\expandafter\def\csname cv@s.kgwx.a0.0001.m100.e.S4\endcsname{8.0}
\expandafter\def\csname cvn@s.kgwx.a0.0001.m100.e.S4\endcsname{4}
\expandafter\def\csname cvd@s.kgwx.a0.0001.m100.e.S4\endcsname{50}
\expandafter\def\csname cv@s.kgwx.a0.0001.m100.persuade.abstain\endcsname{0.0077}
\expandafter\def\csname cvd@s.kgwx.a0.0001.m100.persuade.abstain\endcsname{25{,}993}
\expandafter\def\csname cv@s.kgwx.a0.0001.m100.persuade.ka\endcsname{0.65}
\expandafter\def\csname cvd@s.kgwx.a0.0001.m100.persuade.ka\endcsname{25{,}993}
\expandafter\def\csname cv@s.kgwx.a0.0001.m200.c.S0\endcsname{20.7}
\expandafter\def\csname cvn@s.kgwx.a0.0001.m200.c.S0\endcsname{24}
\expandafter\def\csname cvd@s.kgwx.a0.0001.m200.c.S0\endcsname{116}
\expandafter\def\csname cv@s.kgwx.a0.0001.m200.c.S1\endcsname{7.8}
\expandafter\def\csname cvn@s.kgwx.a0.0001.m200.c.S1\endcsname{9}
\expandafter\def\csname cvd@s.kgwx.a0.0001.m200.c.S1\endcsname{116}
\expandafter\def\csname cv@s.kgwx.a0.0001.m200.c.S5\endcsname{6.9}
\expandafter\def\csname cvn@s.kgwx.a0.0001.m200.c.S5\endcsname{8}
\expandafter\def\csname cvd@s.kgwx.a0.0001.m200.c.S5\endcsname{116}
\expandafter\def\csname cv@s.kgwx.a0.0001.m200.c.S6\endcsname{0.0}
\expandafter\def\csname cvn@s.kgwx.a0.0001.m200.c.S6\endcsname{0}
\expandafter\def\csname cvd@s.kgwx.a0.0001.m200.c.S6\endcsname{116}
\expandafter\def\csname cv@s.kgwx.a0.0001.m200.codenet.abstain\endcsname{75.5}
\expandafter\def\csname cvd@s.kgwx.a0.0001.m200.codenet.abstain\endcsname{5{,}368}
\expandafter\def\csname cv@s.kgwx.a0.0001.m200.codenet.ka\endcsname{0.17}
\expandafter\def\csname cvd@s.kgwx.a0.0001.m200.codenet.ka\endcsname{5{,}368}
\expandafter\def\csname cv@s.kgwx.a0.0001.m200.e.S0\endcsname{98.0}
\expandafter\def\csname cvn@s.kgwx.a0.0001.m200.e.S0\endcsname{146}
\expandafter\def\csname cvd@s.kgwx.a0.0001.m200.e.S0\endcsname{149}
\expandafter\def\csname cv@s.kgwx.a0.0001.m200.e.S1\endcsname{91.9}
\expandafter\def\csname cvn@s.kgwx.a0.0001.m200.e.S1\endcsname{137}
\expandafter\def\csname cvd@s.kgwx.a0.0001.m200.e.S1\endcsname{149}
\expandafter\def\csname cv@s.kgwx.a0.0001.m200.e.S2\endcsname{36.7}
\expandafter\def\csname cvn@s.kgwx.a0.0001.m200.e.S2\endcsname{51}
\expandafter\def\csname cvd@s.kgwx.a0.0001.m200.e.S2\endcsname{139}
\expandafter\def\csname cv@s.kgwx.a0.0001.m200.e.S3\endcsname{67.9}
\expandafter\def\csname cvn@s.kgwx.a0.0001.m200.e.S3\endcsname{93}
\expandafter\def\csname cvd@s.kgwx.a0.0001.m200.e.S3\endcsname{137}
\expandafter\def\csname cv@s.kgwx.a0.0001.m200.e.S4\endcsname{8.0}
\expandafter\def\csname cvn@s.kgwx.a0.0001.m200.e.S4\endcsname{4}
\expandafter\def\csname cvd@s.kgwx.a0.0001.m200.e.S4\endcsname{50}
\expandafter\def\csname cv@s.kgwx.a0.0001.m200.persuade.abstain\endcsname{4.7}
\expandafter\def\csname cvd@s.kgwx.a0.0001.m200.persuade.abstain\endcsname{25{,}993}
\expandafter\def\csname cv@s.kgwx.a0.0001.m200.persuade.ka\endcsname{0.65}
\expandafter\def\csname cvd@s.kgwx.a0.0001.m200.persuade.ka\endcsname{25{,}993}
\expandafter\def\csname cv@s.kgwx.a0.0001.m50.c.S0\endcsname{25.9}
\expandafter\def\csname cvn@s.kgwx.a0.0001.m50.c.S0\endcsname{30}
\expandafter\def\csname cvd@s.kgwx.a0.0001.m50.c.S0\endcsname{116}
\expandafter\def\csname cv@s.kgwx.a0.0001.m50.c.S1\endcsname{17.2}
\expandafter\def\csname cvn@s.kgwx.a0.0001.m50.c.S1\endcsname{20}
\expandafter\def\csname cvd@s.kgwx.a0.0001.m50.c.S1\endcsname{116}
\expandafter\def\csname cv@s.kgwx.a0.0001.m50.c.S5\endcsname{16.4}
\expandafter\def\csname cvn@s.kgwx.a0.0001.m50.c.S5\endcsname{19}
\expandafter\def\csname cvd@s.kgwx.a0.0001.m50.c.S5\endcsname{116}
\expandafter\def\csname cv@s.kgwx.a0.0001.m50.c.S6\endcsname{0.0}
\expandafter\def\csname cvn@s.kgwx.a0.0001.m50.c.S6\endcsname{0}
\expandafter\def\csname cvd@s.kgwx.a0.0001.m50.c.S6\endcsname{116}
\expandafter\def\csname cv@s.kgwx.a0.0001.m50.codenet.abstain\endcsname{19.4}
\expandafter\def\csname cvd@s.kgwx.a0.0001.m50.codenet.abstain\endcsname{5{,}368}
\expandafter\def\csname cv@s.kgwx.a0.0001.m50.codenet.ka\endcsname{0.27}
\expandafter\def\csname cvd@s.kgwx.a0.0001.m50.codenet.ka\endcsname{5{,}368}
\expandafter\def\csname cv@s.kgwx.a0.0001.m50.e.S0\endcsname{100.0}
\expandafter\def\csname cvn@s.kgwx.a0.0001.m50.e.S0\endcsname{149}
\expandafter\def\csname cvd@s.kgwx.a0.0001.m50.e.S0\endcsname{149}
\expandafter\def\csname cv@s.kgwx.a0.0001.m50.e.S1\endcsname{99.3}
\expandafter\def\csname cvn@s.kgwx.a0.0001.m50.e.S1\endcsname{148}
\expandafter\def\csname cvd@s.kgwx.a0.0001.m50.e.S1\endcsname{149}
\expandafter\def\csname cv@s.kgwx.a0.0001.m50.e.S2\endcsname{44.6}
\expandafter\def\csname cvn@s.kgwx.a0.0001.m50.e.S2\endcsname{62}
\expandafter\def\csname cvd@s.kgwx.a0.0001.m50.e.S2\endcsname{139}
\expandafter\def\csname cv@s.kgwx.a0.0001.m50.e.S3\endcsname{81.0}
\expandafter\def\csname cvn@s.kgwx.a0.0001.m50.e.S3\endcsname{111}
\expandafter\def\csname cvd@s.kgwx.a0.0001.m50.e.S3\endcsname{137}
\expandafter\def\csname cv@s.kgwx.a0.0001.m50.e.S4\endcsname{8.0}
\expandafter\def\csname cvn@s.kgwx.a0.0001.m50.e.S4\endcsname{4}
\expandafter\def\csname cvd@s.kgwx.a0.0001.m50.e.S4\endcsname{50}
\expandafter\def\csname cv@s.kgwx.a0.0001.m50.persuade.abstain\endcsname{0}
\expandafter\def\csname cvd@s.kgwx.a0.0001.m50.persuade.abstain\endcsname{25{,}993}
\expandafter\def\csname cv@s.kgwx.a0.0001.m50.persuade.ka\endcsname{0.65}
\expandafter\def\csname cvd@s.kgwx.a0.0001.m50.persuade.ka\endcsname{25{,}993}
\expandafter\def\csname cv@s.kgwx.a0.001.m0.c.S0\endcsname{39.7}
\expandafter\def\csname cvn@s.kgwx.a0.001.m0.c.S0\endcsname{46}
\expandafter\def\csname cvd@s.kgwx.a0.001.m0.c.S0\endcsname{116}
\expandafter\def\csname cv@s.kgwx.a0.001.m0.c.S1\endcsname{28.4}
\expandafter\def\csname cvn@s.kgwx.a0.001.m0.c.S1\endcsname{33}
\expandafter\def\csname cvd@s.kgwx.a0.001.m0.c.S1\endcsname{116}
\expandafter\def\csname cv@s.kgwx.a0.001.m0.c.S5\endcsname{22.4}
\expandafter\def\csname cvn@s.kgwx.a0.001.m0.c.S5\endcsname{26}
\expandafter\def\csname cvd@s.kgwx.a0.001.m0.c.S5\endcsname{116}
\expandafter\def\csname cv@s.kgwx.a0.001.m0.c.S6\endcsname{0.86}
\expandafter\def\csname cvn@s.kgwx.a0.001.m0.c.S6\endcsname{1}
\expandafter\def\csname cvd@s.kgwx.a0.001.m0.c.S6\endcsname{116}
\expandafter\def\csname cv@s.kgwx.a0.001.m0.codenet.abstain\endcsname{0}
\expandafter\def\csname cvd@s.kgwx.a0.001.m0.codenet.abstain\endcsname{5{,}368}
\expandafter\def\csname cv@s.kgwx.a0.001.m0.codenet.ka\endcsname{0.94}
\expandafter\def\csname cvd@s.kgwx.a0.001.m0.codenet.ka\endcsname{5{,}368}
\expandafter\def\csname cv@s.kgwx.a0.001.m0.e.S0\endcsname{100.0}
\expandafter\def\csname cvn@s.kgwx.a0.001.m0.e.S0\endcsname{149}
\expandafter\def\csname cvd@s.kgwx.a0.001.m0.e.S0\endcsname{149}
\expandafter\def\csname cv@s.kgwx.a0.001.m0.e.S1\endcsname{100.0}
\expandafter\def\csname cvn@s.kgwx.a0.001.m0.e.S1\endcsname{149}
\expandafter\def\csname cvd@s.kgwx.a0.001.m0.e.S1\endcsname{149}
\expandafter\def\csname cv@s.kgwx.a0.001.m0.e.S2\endcsname{60.4}
\expandafter\def\csname cvn@s.kgwx.a0.001.m0.e.S2\endcsname{84}
\expandafter\def\csname cvd@s.kgwx.a0.001.m0.e.S2\endcsname{139}
\expandafter\def\csname cv@s.kgwx.a0.001.m0.e.S3\endcsname{86.1}
\expandafter\def\csname cvn@s.kgwx.a0.001.m0.e.S3\endcsname{118}
\expandafter\def\csname cvd@s.kgwx.a0.001.m0.e.S3\endcsname{137}
\expandafter\def\csname cv@s.kgwx.a0.001.m0.e.S4\endcsname{8.0}
\expandafter\def\csname cvn@s.kgwx.a0.001.m0.e.S4\endcsname{4}
\expandafter\def\csname cvd@s.kgwx.a0.001.m0.e.S4\endcsname{50}
\expandafter\def\csname cv@s.kgwx.a0.001.m0.persuade.abstain\endcsname{0}
\expandafter\def\csname cvd@s.kgwx.a0.001.m0.persuade.abstain\endcsname{25{,}993}
\expandafter\def\csname cv@s.kgwx.a0.001.m0.persuade.ka\endcsname{1.9}
\expandafter\def\csname cvd@s.kgwx.a0.001.m0.persuade.ka\endcsname{25{,}993}
\expandafter\def\csname cv@s.kgwx.a0.001.m100.c.S0\endcsname{37.1}
\expandafter\def\csname cvn@s.kgwx.a0.001.m100.c.S0\endcsname{43}
\expandafter\def\csname cvd@s.kgwx.a0.001.m100.c.S0\endcsname{116}
\expandafter\def\csname cv@s.kgwx.a0.001.m100.c.S1\endcsname{24.1}
\expandafter\def\csname cvn@s.kgwx.a0.001.m100.c.S1\endcsname{28}
\expandafter\def\csname cvd@s.kgwx.a0.001.m100.c.S1\endcsname{116}
\expandafter\def\csname cv@s.kgwx.a0.001.m100.c.S5\endcsname{19.8}
\expandafter\def\csname cvn@s.kgwx.a0.001.m100.c.S5\endcsname{23}
\expandafter\def\csname cvd@s.kgwx.a0.001.m100.c.S5\endcsname{116}
\expandafter\def\csname cv@s.kgwx.a0.001.m100.c.S6\endcsname{0.86}
\expandafter\def\csname cvn@s.kgwx.a0.001.m100.c.S6\endcsname{1}
\expandafter\def\csname cvd@s.kgwx.a0.001.m100.c.S6\endcsname{116}
\expandafter\def\csname cv@s.kgwx.a0.001.m100.codenet.abstain\endcsname{45.7}
\expandafter\def\csname cvd@s.kgwx.a0.001.m100.codenet.abstain\endcsname{5{,}368}
\expandafter\def\csname cv@s.kgwx.a0.001.m100.codenet.ka\endcsname{0.76}
\expandafter\def\csname cvd@s.kgwx.a0.001.m100.codenet.ka\endcsname{5{,}368}
\expandafter\def\csname cv@s.kgwx.a0.001.m100.e.S0\endcsname{100.0}
\expandafter\def\csname cvn@s.kgwx.a0.001.m100.e.S0\endcsname{149}
\expandafter\def\csname cvd@s.kgwx.a0.001.m100.e.S0\endcsname{149}
\expandafter\def\csname cv@s.kgwx.a0.001.m100.e.S1\endcsname{100.0}
\expandafter\def\csname cvn@s.kgwx.a0.001.m100.e.S1\endcsname{149}
\expandafter\def\csname cvd@s.kgwx.a0.001.m100.e.S1\endcsname{149}
\expandafter\def\csname cv@s.kgwx.a0.001.m100.e.S2\endcsname{57.6}
\expandafter\def\csname cvn@s.kgwx.a0.001.m100.e.S2\endcsname{80}
\expandafter\def\csname cvd@s.kgwx.a0.001.m100.e.S2\endcsname{139}
\expandafter\def\csname cv@s.kgwx.a0.001.m100.e.S3\endcsname{83.2}
\expandafter\def\csname cvn@s.kgwx.a0.001.m100.e.S3\endcsname{114}
\expandafter\def\csname cvd@s.kgwx.a0.001.m100.e.S3\endcsname{137}
\expandafter\def\csname cv@s.kgwx.a0.001.m100.e.S4\endcsname{8.0}
\expandafter\def\csname cvn@s.kgwx.a0.001.m100.e.S4\endcsname{4}
\expandafter\def\csname cvd@s.kgwx.a0.001.m100.e.S4\endcsname{50}
\expandafter\def\csname cv@s.kgwx.a0.001.m100.persuade.abstain\endcsname{0.0077}
\expandafter\def\csname cvd@s.kgwx.a0.001.m100.persuade.abstain\endcsname{25{,}993}
\expandafter\def\csname cv@s.kgwx.a0.001.m100.persuade.ka\endcsname{1.9}
\expandafter\def\csname cvd@s.kgwx.a0.001.m100.persuade.ka\endcsname{25{,}993}
\expandafter\def\csname cv@s.kgwx.a0.001.m200.c.S0\endcsname{24.1}
\expandafter\def\csname cvn@s.kgwx.a0.001.m200.c.S0\endcsname{28}
\expandafter\def\csname cvd@s.kgwx.a0.001.m200.c.S0\endcsname{116}
\expandafter\def\csname cv@s.kgwx.a0.001.m200.c.S1\endcsname{10.3}
\expandafter\def\csname cvn@s.kgwx.a0.001.m200.c.S1\endcsname{12}
\expandafter\def\csname cvd@s.kgwx.a0.001.m200.c.S1\endcsname{116}
\expandafter\def\csname cv@s.kgwx.a0.001.m200.c.S5\endcsname{9.5}
\expandafter\def\csname cvn@s.kgwx.a0.001.m200.c.S5\endcsname{11}
\expandafter\def\csname cvd@s.kgwx.a0.001.m200.c.S5\endcsname{116}
\expandafter\def\csname cv@s.kgwx.a0.001.m200.c.S6\endcsname{0.86}
\expandafter\def\csname cvn@s.kgwx.a0.001.m200.c.S6\endcsname{1}
\expandafter\def\csname cvd@s.kgwx.a0.001.m200.c.S6\endcsname{116}
\expandafter\def\csname cv@s.kgwx.a0.001.m200.codenet.abstain\endcsname{75.5}
\expandafter\def\csname cvd@s.kgwx.a0.001.m200.codenet.abstain\endcsname{5{,}368}
\expandafter\def\csname cv@s.kgwx.a0.001.m200.codenet.ka\endcsname{0.48}
\expandafter\def\csname cvd@s.kgwx.a0.001.m200.codenet.ka\endcsname{5{,}368}
\expandafter\def\csname cv@s.kgwx.a0.001.m200.e.S0\endcsname{98.0}
\expandafter\def\csname cvn@s.kgwx.a0.001.m200.e.S0\endcsname{146}
\expandafter\def\csname cvd@s.kgwx.a0.001.m200.e.S0\endcsname{149}
\expandafter\def\csname cv@s.kgwx.a0.001.m200.e.S1\endcsname{91.9}
\expandafter\def\csname cvn@s.kgwx.a0.001.m200.e.S1\endcsname{137}
\expandafter\def\csname cvd@s.kgwx.a0.001.m200.e.S1\endcsname{149}
\expandafter\def\csname cv@s.kgwx.a0.001.m200.e.S2\endcsname{49.6}
\expandafter\def\csname cvn@s.kgwx.a0.001.m200.e.S2\endcsname{69}
\expandafter\def\csname cvd@s.kgwx.a0.001.m200.e.S2\endcsname{139}
\expandafter\def\csname cv@s.kgwx.a0.001.m200.e.S3\endcsname{69.3}
\expandafter\def\csname cvn@s.kgwx.a0.001.m200.e.S3\endcsname{95}
\expandafter\def\csname cvd@s.kgwx.a0.001.m200.e.S3\endcsname{137}
\expandafter\def\csname cv@s.kgwx.a0.001.m200.e.S4\endcsname{8.0}
\expandafter\def\csname cvn@s.kgwx.a0.001.m200.e.S4\endcsname{4}
\expandafter\def\csname cvd@s.kgwx.a0.001.m200.e.S4\endcsname{50}
\expandafter\def\csname cv@s.kgwx.a0.001.m200.persuade.abstain\endcsname{4.7}
\expandafter\def\csname cvd@s.kgwx.a0.001.m200.persuade.abstain\endcsname{25{,}993}
\expandafter\def\csname cv@s.kgwx.a0.001.m200.persuade.ka\endcsname{1.8}
\expandafter\def\csname cvd@s.kgwx.a0.001.m200.persuade.ka\endcsname{25{,}993}
\expandafter\def\csname cv@s.kgwx.a0.001.m50.c.S0\endcsname{38.8}
\expandafter\def\csname cvn@s.kgwx.a0.001.m50.c.S0\endcsname{45}
\expandafter\def\csname cvd@s.kgwx.a0.001.m50.c.S0\endcsname{116}
\expandafter\def\csname cv@s.kgwx.a0.001.m50.c.S1\endcsname{27.6}
\expandafter\def\csname cvn@s.kgwx.a0.001.m50.c.S1\endcsname{32}
\expandafter\def\csname cvd@s.kgwx.a0.001.m50.c.S1\endcsname{116}
\expandafter\def\csname cv@s.kgwx.a0.001.m50.c.S5\endcsname{22.4}
\expandafter\def\csname cvn@s.kgwx.a0.001.m50.c.S5\endcsname{26}
\expandafter\def\csname cvd@s.kgwx.a0.001.m50.c.S5\endcsname{116}
\expandafter\def\csname cv@s.kgwx.a0.001.m50.c.S6\endcsname{0.86}
\expandafter\def\csname cvn@s.kgwx.a0.001.m50.c.S6\endcsname{1}
\expandafter\def\csname cvd@s.kgwx.a0.001.m50.c.S6\endcsname{116}
\expandafter\def\csname cv@s.kgwx.a0.001.m50.codenet.abstain\endcsname{19.4}
\expandafter\def\csname cvd@s.kgwx.a0.001.m50.codenet.abstain\endcsname{5{,}368}
\expandafter\def\csname cv@s.kgwx.a0.001.m50.codenet.ka\endcsname{0.88}
\expandafter\def\csname cvd@s.kgwx.a0.001.m50.codenet.ka\endcsname{5{,}368}
\expandafter\def\csname cv@s.kgwx.a0.001.m50.e.S0\endcsname{100.0}
\expandafter\def\csname cvn@s.kgwx.a0.001.m50.e.S0\endcsname{149}
\expandafter\def\csname cvd@s.kgwx.a0.001.m50.e.S0\endcsname{149}
\expandafter\def\csname cv@s.kgwx.a0.001.m50.e.S1\endcsname{100.0}
\expandafter\def\csname cvn@s.kgwx.a0.001.m50.e.S1\endcsname{149}
\expandafter\def\csname cvd@s.kgwx.a0.001.m50.e.S1\endcsname{149}
\expandafter\def\csname cv@s.kgwx.a0.001.m50.e.S2\endcsname{59.7}
\expandafter\def\csname cvn@s.kgwx.a0.001.m50.e.S2\endcsname{83}
\expandafter\def\csname cvd@s.kgwx.a0.001.m50.e.S2\endcsname{139}
\expandafter\def\csname cv@s.kgwx.a0.001.m50.e.S3\endcsname{85.4}
\expandafter\def\csname cvn@s.kgwx.a0.001.m50.e.S3\endcsname{117}
\expandafter\def\csname cvd@s.kgwx.a0.001.m50.e.S3\endcsname{137}
\expandafter\def\csname cv@s.kgwx.a0.001.m50.e.S4\endcsname{8.0}
\expandafter\def\csname cvn@s.kgwx.a0.001.m50.e.S4\endcsname{4}
\expandafter\def\csname cvd@s.kgwx.a0.001.m50.e.S4\endcsname{50}
\expandafter\def\csname cv@s.kgwx.a0.001.m50.persuade.abstain\endcsname{0}
\expandafter\def\csname cvd@s.kgwx.a0.001.m50.persuade.abstain\endcsname{25{,}993}
\expandafter\def\csname cv@s.kgwx.a0.001.m50.persuade.ka\endcsname{1.9}
\expandafter\def\csname cvd@s.kgwx.a0.001.m50.persuade.ka\endcsname{25{,}993}
\expandafter\def\csname cv@s.kgwx.a0.01.m0.c.S0\endcsname{51.7}
\expandafter\def\csname cvn@s.kgwx.a0.01.m0.c.S0\endcsname{60}
\expandafter\def\csname cvd@s.kgwx.a0.01.m0.c.S0\endcsname{116}
\expandafter\def\csname cv@s.kgwx.a0.01.m0.c.S1\endcsname{43.1}
\expandafter\def\csname cvn@s.kgwx.a0.01.m0.c.S1\endcsname{50}
\expandafter\def\csname cvd@s.kgwx.a0.01.m0.c.S1\endcsname{116}
\expandafter\def\csname cv@s.kgwx.a0.01.m0.c.S5\endcsname{37.9}
\expandafter\def\csname cvn@s.kgwx.a0.01.m0.c.S5\endcsname{44}
\expandafter\def\csname cvd@s.kgwx.a0.01.m0.c.S5\endcsname{116}
\expandafter\def\csname cv@s.kgwx.a0.01.m0.c.S6\endcsname{1.7}
\expandafter\def\csname cvn@s.kgwx.a0.01.m0.c.S6\endcsname{2}
\expandafter\def\csname cvd@s.kgwx.a0.01.m0.c.S6\endcsname{116}
\expandafter\def\csname cv@s.kgwx.a0.01.m0.codenet.abstain\endcsname{0}
\expandafter\def\csname cvd@s.kgwx.a0.01.m0.codenet.abstain\endcsname{5{,}368}
\expandafter\def\csname cv@s.kgwx.a0.01.m0.codenet.ka\endcsname{3.2}
\expandafter\def\csname cvd@s.kgwx.a0.01.m0.codenet.ka\endcsname{5{,}368}
\expandafter\def\csname cv@s.kgwx.a0.01.m0.e.S0\endcsname{100.0}
\expandafter\def\csname cvn@s.kgwx.a0.01.m0.e.S0\endcsname{149}
\expandafter\def\csname cvd@s.kgwx.a0.01.m0.e.S0\endcsname{149}
\expandafter\def\csname cv@s.kgwx.a0.01.m0.e.S1\endcsname{100.0}
\expandafter\def\csname cvn@s.kgwx.a0.01.m0.e.S1\endcsname{149}
\expandafter\def\csname cvd@s.kgwx.a0.01.m0.e.S1\endcsname{149}
\expandafter\def\csname cv@s.kgwx.a0.01.m0.e.S2\endcsname{77.0}
\expandafter\def\csname cvn@s.kgwx.a0.01.m0.e.S2\endcsname{107}
\expandafter\def\csname cvd@s.kgwx.a0.01.m0.e.S2\endcsname{139}
\expandafter\def\csname cv@s.kgwx.a0.01.m0.e.S3\endcsname{89.8}
\expandafter\def\csname cvn@s.kgwx.a0.01.m0.e.S3\endcsname{123}
\expandafter\def\csname cvd@s.kgwx.a0.01.m0.e.S3\endcsname{137}
\expandafter\def\csname cv@s.kgwx.a0.01.m0.e.S4\endcsname{24.0}
\expandafter\def\csname cvn@s.kgwx.a0.01.m0.e.S4\endcsname{12}
\expandafter\def\csname cvd@s.kgwx.a0.01.m0.e.S4\endcsname{50}
\expandafter\def\csname cv@s.kgwx.a0.01.m0.persuade.abstain\endcsname{0}
\expandafter\def\csname cvd@s.kgwx.a0.01.m0.persuade.abstain\endcsname{25{,}993}
\expandafter\def\csname cv@s.kgwx.a0.01.m0.persuade.ka\endcsname{5.7}
\expandafter\def\csname cvd@s.kgwx.a0.01.m0.persuade.ka\endcsname{25{,}993}
\expandafter\def\csname cv@s.kgwx.a0.01.m100.c.S0\endcsname{46.6}
\expandafter\def\csname cvn@s.kgwx.a0.01.m100.c.S0\endcsname{54}
\expandafter\def\csname cvd@s.kgwx.a0.01.m100.c.S0\endcsname{116}
\expandafter\def\csname cv@s.kgwx.a0.01.m100.c.S1\endcsname{31.0}
\expandafter\def\csname cvn@s.kgwx.a0.01.m100.c.S1\endcsname{36}
\expandafter\def\csname cvd@s.kgwx.a0.01.m100.c.S1\endcsname{116}
\expandafter\def\csname cv@s.kgwx.a0.01.m100.c.S5\endcsname{28.4}
\expandafter\def\csname cvn@s.kgwx.a0.01.m100.c.S5\endcsname{33}
\expandafter\def\csname cvd@s.kgwx.a0.01.m100.c.S5\endcsname{116}
\expandafter\def\csname cv@s.kgwx.a0.01.m100.c.S6\endcsname{1.7}
\expandafter\def\csname cvn@s.kgwx.a0.01.m100.c.S6\endcsname{2}
\expandafter\def\csname cvd@s.kgwx.a0.01.m100.c.S6\endcsname{116}
\expandafter\def\csname cv@s.kgwx.a0.01.m100.codenet.abstain\endcsname{45.7}
\expandafter\def\csname cvd@s.kgwx.a0.01.m100.codenet.abstain\endcsname{5{,}368}
\expandafter\def\csname cv@s.kgwx.a0.01.m100.codenet.ka\endcsname{2.3}
\expandafter\def\csname cvd@s.kgwx.a0.01.m100.codenet.ka\endcsname{5{,}368}
\expandafter\def\csname cv@s.kgwx.a0.01.m100.e.S0\endcsname{100.0}
\expandafter\def\csname cvn@s.kgwx.a0.01.m100.e.S0\endcsname{149}
\expandafter\def\csname cvd@s.kgwx.a0.01.m100.e.S0\endcsname{149}
\expandafter\def\csname cv@s.kgwx.a0.01.m100.e.S1\endcsname{100.0}
\expandafter\def\csname cvn@s.kgwx.a0.01.m100.e.S1\endcsname{149}
\expandafter\def\csname cvd@s.kgwx.a0.01.m100.e.S1\endcsname{149}
\expandafter\def\csname cv@s.kgwx.a0.01.m100.e.S2\endcsname{71.9}
\expandafter\def\csname cvn@s.kgwx.a0.01.m100.e.S2\endcsname{100}
\expandafter\def\csname cvd@s.kgwx.a0.01.m100.e.S2\endcsname{139}
\expandafter\def\csname cv@s.kgwx.a0.01.m100.e.S3\endcsname{83.9}
\expandafter\def\csname cvn@s.kgwx.a0.01.m100.e.S3\endcsname{115}
\expandafter\def\csname cvd@s.kgwx.a0.01.m100.e.S3\endcsname{137}
\expandafter\def\csname cv@s.kgwx.a0.01.m100.e.S4\endcsname{24.0}
\expandafter\def\csname cvn@s.kgwx.a0.01.m100.e.S4\endcsname{12}
\expandafter\def\csname cvd@s.kgwx.a0.01.m100.e.S4\endcsname{50}
\expandafter\def\csname cv@s.kgwx.a0.01.m100.persuade.abstain\endcsname{0.0077}
\expandafter\def\csname cvd@s.kgwx.a0.01.m100.persuade.abstain\endcsname{25{,}993}
\expandafter\def\csname cv@s.kgwx.a0.01.m100.persuade.ka\endcsname{5.7}
\expandafter\def\csname cvd@s.kgwx.a0.01.m100.persuade.ka\endcsname{25{,}993}
\expandafter\def\csname cv@s.kgwx.a0.01.m200.c.S0\endcsname{26.7}
\expandafter\def\csname cvn@s.kgwx.a0.01.m200.c.S0\endcsname{31}
\expandafter\def\csname cvd@s.kgwx.a0.01.m200.c.S0\endcsname{116}
\expandafter\def\csname cv@s.kgwx.a0.01.m200.c.S1\endcsname{11.2}
\expandafter\def\csname cvn@s.kgwx.a0.01.m200.c.S1\endcsname{13}
\expandafter\def\csname cvd@s.kgwx.a0.01.m200.c.S1\endcsname{116}
\expandafter\def\csname cv@s.kgwx.a0.01.m200.c.S5\endcsname{11.2}
\expandafter\def\csname cvn@s.kgwx.a0.01.m200.c.S5\endcsname{13}
\expandafter\def\csname cvd@s.kgwx.a0.01.m200.c.S5\endcsname{116}
\expandafter\def\csname cv@s.kgwx.a0.01.m200.c.S6\endcsname{0.86}
\expandafter\def\csname cvn@s.kgwx.a0.01.m200.c.S6\endcsname{1}
\expandafter\def\csname cvd@s.kgwx.a0.01.m200.c.S6\endcsname{116}
\expandafter\def\csname cv@s.kgwx.a0.01.m200.codenet.abstain\endcsname{75.5}
\expandafter\def\csname cvd@s.kgwx.a0.01.m200.codenet.abstain\endcsname{5{,}368}
\expandafter\def\csname cv@s.kgwx.a0.01.m200.codenet.ka\endcsname{1.3}
\expandafter\def\csname cvd@s.kgwx.a0.01.m200.codenet.ka\endcsname{5{,}368}
\expandafter\def\csname cv@s.kgwx.a0.01.m200.e.S0\endcsname{98.0}
\expandafter\def\csname cvn@s.kgwx.a0.01.m200.e.S0\endcsname{146}
\expandafter\def\csname cvd@s.kgwx.a0.01.m200.e.S0\endcsname{149}
\expandafter\def\csname cv@s.kgwx.a0.01.m200.e.S1\endcsname{91.9}
\expandafter\def\csname cvn@s.kgwx.a0.01.m200.e.S1\endcsname{137}
\expandafter\def\csname cvd@s.kgwx.a0.01.m200.e.S1\endcsname{149}
\expandafter\def\csname cv@s.kgwx.a0.01.m200.e.S2\endcsname{62.6}
\expandafter\def\csname cvn@s.kgwx.a0.01.m200.e.S2\endcsname{87}
\expandafter\def\csname cvd@s.kgwx.a0.01.m200.e.S2\endcsname{139}
\expandafter\def\csname cv@s.kgwx.a0.01.m200.e.S3\endcsname{70.1}
\expandafter\def\csname cvn@s.kgwx.a0.01.m200.e.S3\endcsname{96}
\expandafter\def\csname cvd@s.kgwx.a0.01.m200.e.S3\endcsname{137}
\expandafter\def\csname cv@s.kgwx.a0.01.m200.e.S4\endcsname{24.0}
\expandafter\def\csname cvn@s.kgwx.a0.01.m200.e.S4\endcsname{12}
\expandafter\def\csname cvd@s.kgwx.a0.01.m200.e.S4\endcsname{50}
\expandafter\def\csname cv@s.kgwx.a0.01.m200.persuade.abstain\endcsname{4.7}
\expandafter\def\csname cvd@s.kgwx.a0.01.m200.persuade.abstain\endcsname{25{,}993}
\expandafter\def\csname cv@s.kgwx.a0.01.m200.persuade.ka\endcsname{5.6}
\expandafter\def\csname cvd@s.kgwx.a0.01.m200.persuade.ka\endcsname{25{,}993}
\expandafter\def\csname cv@s.kgwx.a0.01.m50.c.S0\endcsname{50.9}
\expandafter\def\csname cvn@s.kgwx.a0.01.m50.c.S0\endcsname{59}
\expandafter\def\csname cvd@s.kgwx.a0.01.m50.c.S0\endcsname{116}
\expandafter\def\csname cv@s.kgwx.a0.01.m50.c.S1\endcsname{38.8}
\expandafter\def\csname cvn@s.kgwx.a0.01.m50.c.S1\endcsname{45}
\expandafter\def\csname cvd@s.kgwx.a0.01.m50.c.S1\endcsname{116}
\expandafter\def\csname cv@s.kgwx.a0.01.m50.c.S5\endcsname{36.2}
\expandafter\def\csname cvn@s.kgwx.a0.01.m50.c.S5\endcsname{42}
\expandafter\def\csname cvd@s.kgwx.a0.01.m50.c.S5\endcsname{116}
\expandafter\def\csname cv@s.kgwx.a0.01.m50.c.S6\endcsname{1.7}
\expandafter\def\csname cvn@s.kgwx.a0.01.m50.c.S6\endcsname{2}
\expandafter\def\csname cvd@s.kgwx.a0.01.m50.c.S6\endcsname{116}
\expandafter\def\csname cv@s.kgwx.a0.01.m50.codenet.abstain\endcsname{19.4}
\expandafter\def\csname cvd@s.kgwx.a0.01.m50.codenet.abstain\endcsname{5{,}368}
\expandafter\def\csname cv@s.kgwx.a0.01.m50.codenet.ka\endcsname{2.9}
\expandafter\def\csname cvd@s.kgwx.a0.01.m50.codenet.ka\endcsname{5{,}368}
\expandafter\def\csname cv@s.kgwx.a0.01.m50.e.S0\endcsname{100.0}
\expandafter\def\csname cvn@s.kgwx.a0.01.m50.e.S0\endcsname{149}
\expandafter\def\csname cvd@s.kgwx.a0.01.m50.e.S0\endcsname{149}
\expandafter\def\csname cv@s.kgwx.a0.01.m50.e.S1\endcsname{100.0}
\expandafter\def\csname cvn@s.kgwx.a0.01.m50.e.S1\endcsname{149}
\expandafter\def\csname cvd@s.kgwx.a0.01.m50.e.S1\endcsname{149}
\expandafter\def\csname cv@s.kgwx.a0.01.m50.e.S2\endcsname{74.8}
\expandafter\def\csname cvn@s.kgwx.a0.01.m50.e.S2\endcsname{104}
\expandafter\def\csname cvd@s.kgwx.a0.01.m50.e.S2\endcsname{139}
\expandafter\def\csname cv@s.kgwx.a0.01.m50.e.S3\endcsname{87.6}
\expandafter\def\csname cvn@s.kgwx.a0.01.m50.e.S3\endcsname{120}
\expandafter\def\csname cvd@s.kgwx.a0.01.m50.e.S3\endcsname{137}
\expandafter\def\csname cv@s.kgwx.a0.01.m50.e.S4\endcsname{24.0}
\expandafter\def\csname cvn@s.kgwx.a0.01.m50.e.S4\endcsname{12}
\expandafter\def\csname cvd@s.kgwx.a0.01.m50.e.S4\endcsname{50}
\expandafter\def\csname cv@s.kgwx.a0.01.m50.persuade.abstain\endcsname{0}
\expandafter\def\csname cvd@s.kgwx.a0.01.m50.persuade.abstain\endcsname{25{,}993}
\expandafter\def\csname cv@s.kgwx.a0.01.m50.persuade.ka\endcsname{5.7}
\expandafter\def\csname cvd@s.kgwx.a0.01.m50.persuade.ka\endcsname{25{,}993}
\expandafter\def\csname cv@s.kgwx.a1e5.m0.c.S0\endcsname{18.1}
\expandafter\def\csname cvn@s.kgwx.a1e5.m0.c.S0\endcsname{21}
\expandafter\def\csname cvd@s.kgwx.a1e5.m0.c.S0\endcsname{116}
\expandafter\def\csname cv@s.kgwx.a1e5.m0.c.S1\endcsname{12.1}
\expandafter\def\csname cvn@s.kgwx.a1e5.m0.c.S1\endcsname{14}
\expandafter\def\csname cvd@s.kgwx.a1e5.m0.c.S1\endcsname{116}
\expandafter\def\csname cv@s.kgwx.a1e5.m0.c.S5\endcsname{9.5}
\expandafter\def\csname cvn@s.kgwx.a1e5.m0.c.S5\endcsname{11}
\expandafter\def\csname cvd@s.kgwx.a1e5.m0.c.S5\endcsname{116}
\expandafter\def\csname cv@s.kgwx.a1e5.m0.c.S6\endcsname{0.0}
\expandafter\def\csname cvn@s.kgwx.a1e5.m0.c.S6\endcsname{0}
\expandafter\def\csname cvd@s.kgwx.a1e5.m0.c.S6\endcsname{116}
\expandafter\def\csname cv@s.kgwx.a1e5.m0.codenet.abstain\endcsname{0}
\expandafter\def\csname cvd@s.kgwx.a1e5.m0.codenet.abstain\endcsname{5{,}368}
\expandafter\def\csname cv@s.kgwx.a1e5.m0.codenet.ka\endcsname{0.11}
\expandafter\def\csname cvd@s.kgwx.a1e5.m0.codenet.ka\endcsname{5{,}368}
\expandafter\def\csname cv@s.kgwx.a1e5.m0.e.S0\endcsname{100.0}
\expandafter\def\csname cvn@s.kgwx.a1e5.m0.e.S0\endcsname{149}
\expandafter\def\csname cvd@s.kgwx.a1e5.m0.e.S0\endcsname{149}
\expandafter\def\csname cv@s.kgwx.a1e5.m0.e.S1\endcsname{99.3}
\expandafter\def\csname cvn@s.kgwx.a1e5.m0.e.S1\endcsname{148}
\expandafter\def\csname cvd@s.kgwx.a1e5.m0.e.S1\endcsname{149}
\expandafter\def\csname cv@s.kgwx.a1e5.m0.e.S2\endcsname{33.1}
\expandafter\def\csname cvn@s.kgwx.a1e5.m0.e.S2\endcsname{46}
\expandafter\def\csname cvd@s.kgwx.a1e5.m0.e.S2\endcsname{139}
\expandafter\def\csname cv@s.kgwx.a1e5.m0.e.S3\endcsname{70.8}
\expandafter\def\csname cvn@s.kgwx.a1e5.m0.e.S3\endcsname{97}
\expandafter\def\csname cvd@s.kgwx.a1e5.m0.e.S3\endcsname{137}
\expandafter\def\csname cv@s.kgwx.a1e5.m0.e.S4\endcsname{0.0}
\expandafter\def\csname cvn@s.kgwx.a1e5.m0.e.S4\endcsname{0}
\expandafter\def\csname cvd@s.kgwx.a1e5.m0.e.S4\endcsname{50}
\expandafter\def\csname cv@s.kgwx.a1e5.m0.persuade.abstain\endcsname{0}
\expandafter\def\csname cvd@s.kgwx.a1e5.m0.persuade.abstain\endcsname{25{,}993}
\expandafter\def\csname cv@s.kgwx.a1e5.m0.persuade.ka\endcsname{0.25}
\expandafter\def\csname cvd@s.kgwx.a1e5.m0.persuade.ka\endcsname{25{,}993}
\expandafter\def\csname cv@s.kgwx.a1e5.m100.c.S0\endcsname{16.4}
\expandafter\def\csname cvn@s.kgwx.a1e5.m100.c.S0\endcsname{19}
\expandafter\def\csname cvd@s.kgwx.a1e5.m100.c.S0\endcsname{116}
\expandafter\def\csname cv@s.kgwx.a1e5.m100.c.S1\endcsname{11.2}
\expandafter\def\csname cvn@s.kgwx.a1e5.m100.c.S1\endcsname{13}
\expandafter\def\csname cvd@s.kgwx.a1e5.m100.c.S1\endcsname{116}
\expandafter\def\csname cv@s.kgwx.a1e5.m100.c.S5\endcsname{8.6}
\expandafter\def\csname cvn@s.kgwx.a1e5.m100.c.S5\endcsname{10}
\expandafter\def\csname cvd@s.kgwx.a1e5.m100.c.S5\endcsname{116}
\expandafter\def\csname cv@s.kgwx.a1e5.m100.c.S6\endcsname{0.0}
\expandafter\def\csname cvn@s.kgwx.a1e5.m100.c.S6\endcsname{0}
\expandafter\def\csname cvd@s.kgwx.a1e5.m100.c.S6\endcsname{116}
\expandafter\def\csname cv@s.kgwx.a1e5.m100.codenet.abstain\endcsname{45.7}
\expandafter\def\csname cvd@s.kgwx.a1e5.m100.codenet.abstain\endcsname{5{,}368}
\expandafter\def\csname cv@s.kgwx.a1e5.m100.codenet.ka\endcsname{0.10}
\expandafter\def\csname cvd@s.kgwx.a1e5.m100.codenet.ka\endcsname{5{,}368}
\expandafter\def\csname cv@s.kgwx.a1e5.m100.e.S0\endcsname{100.0}
\expandafter\def\csname cvn@s.kgwx.a1e5.m100.e.S0\endcsname{149}
\expandafter\def\csname cvd@s.kgwx.a1e5.m100.e.S0\endcsname{149}
\expandafter\def\csname cv@s.kgwx.a1e5.m100.e.S1\endcsname{99.3}
\expandafter\def\csname cvn@s.kgwx.a1e5.m100.e.S1\endcsname{148}
\expandafter\def\csname cvd@s.kgwx.a1e5.m100.e.S1\endcsname{149}
\expandafter\def\csname cv@s.kgwx.a1e5.m100.e.S2\endcsname{33.1}
\expandafter\def\csname cvn@s.kgwx.a1e5.m100.e.S2\endcsname{46}
\expandafter\def\csname cvd@s.kgwx.a1e5.m100.e.S2\endcsname{139}
\expandafter\def\csname cv@s.kgwx.a1e5.m100.e.S3\endcsname{70.8}
\expandafter\def\csname cvn@s.kgwx.a1e5.m100.e.S3\endcsname{97}
\expandafter\def\csname cvd@s.kgwx.a1e5.m100.e.S3\endcsname{137}
\expandafter\def\csname cv@s.kgwx.a1e5.m100.e.S4\endcsname{0.0}
\expandafter\def\csname cvn@s.kgwx.a1e5.m100.e.S4\endcsname{0}
\expandafter\def\csname cvd@s.kgwx.a1e5.m100.e.S4\endcsname{50}
\expandafter\def\csname cv@s.kgwx.a1e5.m100.persuade.abstain\endcsname{0.0077}
\expandafter\def\csname cvd@s.kgwx.a1e5.m100.persuade.abstain\endcsname{25{,}993}
\expandafter\def\csname cv@s.kgwx.a1e5.m100.persuade.ka\endcsname{0.25}
\expandafter\def\csname cvd@s.kgwx.a1e5.m100.persuade.ka\endcsname{25{,}993}
\expandafter\def\csname cv@s.kgwx.a1e5.m200.c.S0\endcsname{13.8}
\expandafter\def\csname cvn@s.kgwx.a1e5.m200.c.S0\endcsname{16}
\expandafter\def\csname cvd@s.kgwx.a1e5.m200.c.S0\endcsname{116}
\expandafter\def\csname cv@s.kgwx.a1e5.m200.c.S1\endcsname{4.3}
\expandafter\def\csname cvn@s.kgwx.a1e5.m200.c.S1\endcsname{5}
\expandafter\def\csname cvd@s.kgwx.a1e5.m200.c.S1\endcsname{116}
\expandafter\def\csname cv@s.kgwx.a1e5.m200.c.S5\endcsname{4.3}
\expandafter\def\csname cvn@s.kgwx.a1e5.m200.c.S5\endcsname{5}
\expandafter\def\csname cvd@s.kgwx.a1e5.m200.c.S5\endcsname{116}
\expandafter\def\csname cv@s.kgwx.a1e5.m200.c.S6\endcsname{0.0}
\expandafter\def\csname cvn@s.kgwx.a1e5.m200.c.S6\endcsname{0}
\expandafter\def\csname cvd@s.kgwx.a1e5.m200.c.S6\endcsname{116}
\expandafter\def\csname cv@s.kgwx.a1e5.m200.codenet.abstain\endcsname{75.5}
\expandafter\def\csname cvd@s.kgwx.a1e5.m200.codenet.abstain\endcsname{5{,}368}
\expandafter\def\csname cv@s.kgwx.a1e5.m200.codenet.ka\endcsname{0.079}
\expandafter\def\csname cvd@s.kgwx.a1e5.m200.codenet.ka\endcsname{5{,}368}
\expandafter\def\csname cv@s.kgwx.a1e5.m200.e.S0\endcsname{98.0}
\expandafter\def\csname cvn@s.kgwx.a1e5.m200.e.S0\endcsname{146}
\expandafter\def\csname cvd@s.kgwx.a1e5.m200.e.S0\endcsname{149}
\expandafter\def\csname cv@s.kgwx.a1e5.m200.e.S1\endcsname{91.9}
\expandafter\def\csname cvn@s.kgwx.a1e5.m200.e.S1\endcsname{137}
\expandafter\def\csname cvd@s.kgwx.a1e5.m200.e.S1\endcsname{149}
\expandafter\def\csname cv@s.kgwx.a1e5.m200.e.S2\endcsname{28.8}
\expandafter\def\csname cvn@s.kgwx.a1e5.m200.e.S2\endcsname{40}
\expandafter\def\csname cvd@s.kgwx.a1e5.m200.e.S2\endcsname{139}
\expandafter\def\csname cv@s.kgwx.a1e5.m200.e.S3\endcsname{63.5}
\expandafter\def\csname cvn@s.kgwx.a1e5.m200.e.S3\endcsname{87}
\expandafter\def\csname cvd@s.kgwx.a1e5.m200.e.S3\endcsname{137}
\expandafter\def\csname cv@s.kgwx.a1e5.m200.e.S4\endcsname{0.0}
\expandafter\def\csname cvn@s.kgwx.a1e5.m200.e.S4\endcsname{0}
\expandafter\def\csname cvd@s.kgwx.a1e5.m200.e.S4\endcsname{50}
\expandafter\def\csname cv@s.kgwx.a1e5.m200.persuade.abstain\endcsname{4.7}
\expandafter\def\csname cvd@s.kgwx.a1e5.m200.persuade.abstain\endcsname{25{,}993}
\expandafter\def\csname cv@s.kgwx.a1e5.m200.persuade.ka\endcsname{0.24}
\expandafter\def\csname cvd@s.kgwx.a1e5.m200.persuade.ka\endcsname{25{,}993}
\expandafter\def\csname cv@s.kgwx.a1e5.m50.c.S0\endcsname{18.1}
\expandafter\def\csname cvn@s.kgwx.a1e5.m50.c.S0\endcsname{21}
\expandafter\def\csname cvd@s.kgwx.a1e5.m50.c.S0\endcsname{116}
\expandafter\def\csname cv@s.kgwx.a1e5.m50.c.S1\endcsname{12.1}
\expandafter\def\csname cvn@s.kgwx.a1e5.m50.c.S1\endcsname{14}
\expandafter\def\csname cvd@s.kgwx.a1e5.m50.c.S1\endcsname{116}
\expandafter\def\csname cv@s.kgwx.a1e5.m50.c.S5\endcsname{9.5}
\expandafter\def\csname cvn@s.kgwx.a1e5.m50.c.S5\endcsname{11}
\expandafter\def\csname cvd@s.kgwx.a1e5.m50.c.S5\endcsname{116}
\expandafter\def\csname cv@s.kgwx.a1e5.m50.c.S6\endcsname{0.0}
\expandafter\def\csname cvn@s.kgwx.a1e5.m50.c.S6\endcsname{0}
\expandafter\def\csname cvd@s.kgwx.a1e5.m50.c.S6\endcsname{116}
\expandafter\def\csname cv@s.kgwx.a1e5.m50.codenet.abstain\endcsname{19.4}
\expandafter\def\csname cvd@s.kgwx.a1e5.m50.codenet.abstain\endcsname{5{,}368}
\expandafter\def\csname cv@s.kgwx.a1e5.m50.codenet.ka\endcsname{0.11}
\expandafter\def\csname cvd@s.kgwx.a1e5.m50.codenet.ka\endcsname{5{,}368}
\expandafter\def\csname cv@s.kgwx.a1e5.m50.e.S0\endcsname{100.0}
\expandafter\def\csname cvn@s.kgwx.a1e5.m50.e.S0\endcsname{149}
\expandafter\def\csname cvd@s.kgwx.a1e5.m50.e.S0\endcsname{149}
\expandafter\def\csname cv@s.kgwx.a1e5.m50.e.S1\endcsname{99.3}
\expandafter\def\csname cvn@s.kgwx.a1e5.m50.e.S1\endcsname{148}
\expandafter\def\csname cvd@s.kgwx.a1e5.m50.e.S1\endcsname{149}
\expandafter\def\csname cv@s.kgwx.a1e5.m50.e.S2\endcsname{33.1}
\expandafter\def\csname cvn@s.kgwx.a1e5.m50.e.S2\endcsname{46}
\expandafter\def\csname cvd@s.kgwx.a1e5.m50.e.S2\endcsname{139}
\expandafter\def\csname cv@s.kgwx.a1e5.m50.e.S3\endcsname{70.8}
\expandafter\def\csname cvn@s.kgwx.a1e5.m50.e.S3\endcsname{97}
\expandafter\def\csname cvd@s.kgwx.a1e5.m50.e.S3\endcsname{137}
\expandafter\def\csname cv@s.kgwx.a1e5.m50.e.S4\endcsname{0.0}
\expandafter\def\csname cvn@s.kgwx.a1e5.m50.e.S4\endcsname{0}
\expandafter\def\csname cvd@s.kgwx.a1e5.m50.e.S4\endcsname{50}
\expandafter\def\csname cv@s.kgwx.a1e5.m50.persuade.abstain\endcsname{0}
\expandafter\def\csname cvd@s.kgwx.a1e5.m50.persuade.abstain\endcsname{25{,}993}
\expandafter\def\csname cv@s.kgwx.a1e5.m50.persuade.ka\endcsname{0.25}
\expandafter\def\csname cvd@s.kgwx.a1e5.m50.persuade.ka\endcsname{25{,}993}
\expandafter\def\csname cv@sg.ellipse.HF3.rho\endcsname{0.0085}
\expandafter\def\csname cv@sg.ellipse.HF3.rho_p\endcsname{0.52}
\expandafter\def\csname cv@sg.ellipse.KGWX4.rho\endcsname{0.025}
\expandafter\def\csname cv@sg.ellipse.KGWX4.rho_p\endcsname{0.055}
\expandafter\def\csname cv@sg.ellipse.MLEXP.rho\endcsname{$-$0.014}
\expandafter\def\csname cv@sg.ellipse.MLEXP.rho_p\endcsname{0.29}
\expandafter\def\csname cv@sg.ellipse.MLKGW4.rho\endcsname{$-$0.030}
\expandafter\def\csname cv@sg.ellipse.MLKGW4.rho_p\endcsname{0.022}
\expandafter\def\csname cv@sg.ellipse.MLSYN.rho\endcsname{$-$0.068}
\expandafter\def\csname cv@sg.ellipse.MLSYN.rho_p\endcsname{<0.0001}
\expandafter\def\csname cv@sg.ellipse.MLUNI4.rho\endcsname{0.089}
\expandafter\def\csname cv@sg.ellipse.MLUNI4.rho_p\endcsname{<0.0001}
\expandafter\def\csname cv@sg.ellipse.UNI6.rho\endcsname{0.039}
\expandafter\def\csname cv@sg.ellipse.UNI6.rho_p\endcsname{0.0035}
\expandafter\def\csname cv@sg.ellipse.maxrho\endcsname{0.089}
\expandafter\def\csname cv@sg.ellipse.minrho\endcsname{$-$0.068}
\expandafter\def\csname cv@t07.HF3\endcsname{1.7}
\expandafter\def\csname cvn@t07.HF3\endcsname{2}
\expandafter\def\csname cvd@t07.HF3\endcsname{118}
\expandafter\def\csname cvlo@t07.HF3\endcsname{0.21}
\expandafter\def\csname cvhi@t07.HF3\endcsname{6.0}
\expandafter\def\csname cv@t07.MLKGW4\endcsname{15.7}
\expandafter\def\csname cvn@t07.MLKGW4\endcsname{20}
\expandafter\def\csname cvd@t07.MLKGW4\endcsname{127}
\expandafter\def\csname cvlo@t07.MLKGW4\endcsname{9.9}
\expandafter\def\csname cvhi@t07.MLKGW4\endcsname{23.3}
\expandafter\def\csname cv@t07.TBHF3\endcsname{0.0}
\expandafter\def\csname cvn@t07.TBHF3\endcsname{0}
\expandafter\def\csname cvd@t07.TBHF3\endcsname{118}
\expandafter\def\csname cvlo@t07.TBHF3\endcsname{0}
\expandafter\def\csname cvhi@t07.TBHF3\endcsname{3.1}
\expandafter\def\csname cv@t07.TBMLKGW4\endcsname{1.6}
\expandafter\def\csname cvn@t07.TBMLKGW4\endcsname{2}
\expandafter\def\csname cvd@t07.TBMLKGW4\endcsname{127}
\expandafter\def\csname cvlo@t07.TBMLKGW4\endcsname{0.19}
\expandafter\def\csname cvhi@t07.TBMLKGW4\endcsname{5.6}
\expandafter\def\csname cv@t07.hf.valid\endcsname{118}
\expandafter\def\csname cv@t07.mlkgw.valid\endcsname{127}
\expandafter\def\csname cv@tf519.mismatch_all\endcsname{0}
\expandafter\def\csname cv@tf519.mismatch_uni\endcsname{0}
\expandafter\def\csname cv@tf519.n\endcsname{600}

%% file: sec/abstract.tex
\begin{abstract}
Schools may use a detector to flag writing as AI-generated. Text watermarks promise that honest writing is almost never flagged. We audit seven shipped decision rules from four public sources on text written before AI chatbots: U.S. school essays by English learners and their classmates, and accepted programming-contest submissions. We also generate watermarked text for the same tasks. Rules that count repeated token pairs flag honest text well above their own reference rates; the Transformers rule flags about one program in fifty and one essay in a hundred, against a nominal one in seven hundred. Except under SynthID, the excess rises with repetition. We find no excess for English learners relative to classmates. We find three release defects: an ineffective de-duplication switch that was later fixed but remains off by default, a seeding function that maps many 4-grams to one seed, and a cutoff that ignores length. At the nominal level, corrected tests remove most of the excess at little cost on clean essays. With our small generators, no rule catches more than half of clean watermarked programs.
\end{abstract}

%% file: sec/intro.tex
\section{Introduction}
\label{sec:intro}

Two students hand in essays on the same assignment: should students be required to do community service? One is an English learner. The teacher screens both essays with the default watermark detector in an open-source library. Under the detector's statistical model, its cutoff flags an essay written without the watermark key with probability \cv{h.persuade.HF3.nominal}\%: a little over one out of a thousand honest essays. We ran that detector on pre-2022 student essays. Under a random key it flags \cv{h.persuade.HF3.ka}\% of them. On programming submissions from before 2021 it flags \cv{h.codenet.HF3.ka}\%, so a teacher who checks \cv{d.class} independent honest programs under a random key sees at least one flag \cv{r2.codenet.class30.mean}\% of the time on average over keys. In the essays we studied, the learner is no more likely to be flagged than the classmate. For this detector, the risk rises with repetition, which is more common in code than in essays.

A live SynthID-Text experiment covered nearly \cv{lit.synthid.responses_m} million responses of a production chatbot~\cite{dathathri2024synthid}. In a 2026 analysis of Article 50 of the EU AI Act, Nemecek et al.\ distinguish machine-readable marking from the ability to verify a watermark~\cite{euaiact2026}. Public libraries ship ready-made detectors~\cite{pan2024markllm}.

The reference model treats the scored events in an honest text as independent. A green-list event acts like a coin flip. Repetition can count the same outcome again. Three Bricks~\cite{fernandez2023threebricks} showed on Wikipedia that the resulting false alarms exceed the nominal rate, and gave a fix: score each (context, token) pair once and use an exact test. Later work analysed the mechanism on C4~\cite{cai2025collision} and reported more false positives on benchmark code~\cite{signature2026}. Separately, classifier-based AI detectors flag non-native English writers far more often than native ones~\cite{liang2023biased}, and their scores depend on writing and editing style~\cite{styleconfound2026}. Watermarks are offered as the fair alternative, because they test a key rather than a style~\cite{kirchenbauer2023}. Do releases apply the fix by default? How often would they flag the submissions a teacher checks?

In this paper, we audit seven shipped decision rules from four public sources, together with the corrected tests published for them, on human writing from before AI chatbots were widely available. We use \cv{d.persuade.n} school essays, including essays by English learners and their classmates on the same assignments, and accepted programming-contest submissions. Wikipedia, regulatory text, scientific abstracts and parliamentary speeches in six languages serve as controls. We run each detector with its own code, under its default key and under many other keys. We compare flags with reference predictions for the same documents. We then generate watermarked essays and programs for the same tasks, apply simulated student edits, and measure what each shipped rule and each existing corrected test catches.

Of the seven shipped rules, we find that \cv{holm.p1.code} flag honest code significantly more often than their own reference models predict, by factors from about ten to more than a thousand (far more for the $z>6$ rule). We find that \cv{holm.p1.essay} also over-flag essays, by smaller factors except for the KGW repository's rule. For the Transformers rule, the excess grows with how often a text repeats a token pair, also within bands of text length. This association is consistent with code suffering more than essays under most rules. In this corpus, English learners repeat about as much as their classmates and are not flagged more often. Other rules over-flag for other reasons: seed collisions, a length-blind cutoff, or a context-free green list. Different keys flag different writers, and the rate itself varies widely from key to key, so the average across keys need not describe the rate for a particular key. Where they exist, the Three Bricks correction and the SynthID authors' exact test remove most of the excess; for Unigram they leave a small one, and the KGW repository's rule has no published correction. At the shipped nominal level, the corrections for the Transformers and EXP rules keep almost the same detection on clean and mixed essays. With our small generators at default strengths, no rule catches more than half of clean watermarked programs. The correction lowers that further at the shipped level, although in a held-out comparison at a matched false-alarm rate the de-duplicated statistic catches at least as much. Reformatting and renaming remove most of the rest. We identify three problems in the releases themselves. The de-duplication switch of the Transformers detector had no effect in the release we audited; a later release fixed it, but the switch is still off by default. The original KGW code de-duplicates 4-grams, but its seeding function gives many different 4-grams the same seed. MarkLLM's SynthID port uses a cutoff that ignores text length.

Prior work identified the repetition problem and proposed a fix~\cite{fernandez2023threebricks}. We test whether shipped defaults use it and measure both errors on the same tasks.

We make three contributions. First, we audit seven shipped rules on pre-2022 essays and code, with key-averaged rates, a comparison with each rule's reference model, a learner contrast on the same assignments and an analysis of repetition (Section~\ref{sec:fa}). Second, we evaluate the shipped rules and their published corrections on watermarked text for the same tasks, at shipped cutoffs and at matched false-alarm rates (Section~\ref{sec:misses}). Third, we build a qualified, pre-registered measurement instrument, and report the three release-level problems above, found by reading the code and confirmed by measurement (Sections~\ref{sec:background} to~\ref{sec:fa}).

%% file: sec/background.tex
\section{Watermark Detection and the Cutoffs That Ship}
\label{sec:background}

\paragraph{How a detector decides.}
In the KGW scheme~\cite{kirchenbauer2023}, a pseudorandom function of the previous token splits the vocabulary into a green fraction $\gamma$ and a red remainder; the releases we study use a keyed variant. Generation adds a bias to green logits. The detector tokenizes a text, counts how many of its $T$ scored tokens are green, and computes $z=(S-\gamma T)\,/\,(T\gamma(1-\gamma))^{1/2}$. It flags the text if $z$ exceeds a cutoff. Unigram~\cite{zhao2024unigram} uses the same green list at each position. The EXP detector scores $-\log(1-r_t)$, where $r_t$ is a keyed uniform draw for the chosen token, and compares the sum with a gamma distribution~\cite{fernandez2023threebricks}. Kuditipudi et al.\ study a related sampling scheme with a different detection test~\cite{kuditipudi2023}. SynthID-Text~\cite{dathathri2024synthid} scores keyed binary g-values from a tournament over candidate tokens.

These tests share one premise. For a text written without the key, the scored events are independent draws from a known reference distribution; for green-list schemes each is a coin flip that lands green with probability $\gamma$. The KGW authors state the consequence directly: false positives are improbable regardless of how a person writes~\cite{kirchenbauer2023}. The premise fails when a text repeats itself. If the pair (previous token, token) occurs ten times, its green or red outcome is counted ten times, and the count has a larger variance than the test assumes. Three Bricks showed this on Wikipedia and proposed a fix: score each (context, token) tuple once and use an exact tail probability~\cite{fernandez2023threebricks}. Later work analyses pseudorandom collisions~\cite{cai2025collision}, checks the de-duplicated exact null on C4 human text~\cite{cai2025collision,prevalence2026}, and lists a higher false-positive rate for KGW on MBPP code than on C4~\cite{signature2026}.

\paragraph{What ships.}
We read the code of four public sources that ship decision rules: Transformers~\cite{transformers2020}, MarkLLM~\cite{pan2024markllm}, and the KGW and Unigram authors' repositories. Table~\ref{tab:releases} lists the seven rules they ship by default. The SynthID authors' repository supplies the exact SynthID test that we use as a corrected comparator. Five of the seven rules count each occurrence of a repeated pair, so the repetition fix is not active. The Transformers detector offers an \texttt{ignore\_repeated\_ngrams} switch, but in the release we audited (5.15.0) the switch has no effect. It collects $n$-grams as tensor objects, which Python hashes by identity, so repeats are not merged. After an upstream report, release 5.19.0 fixed this in October 2026. The switch still defaults to off and the cutoff to $z>3$, so the shipped default rule is unchanged; we also report the fixed switch as a separate rule (HF3-fix). MarkLLM's SynthID port flags a text when its mean g-value exceeds a fixed $0.52$, whatever the length. The SynthID authors' own repository replaced mean scoring with an exact binomial test in October 2026. Besides MarkLLM's SynthID port, which skips repeated contexts, only the original KGW repository de-duplicates by default, and it de-duplicates 4-grams. Its default ``selfhash'' seeding, however, derives each seed from the minimum of a hash over the four tokens. Many different 4-grams that share the last token and the minimizing token therefore share one seed and one green or red outcome, and de-duplicating 4-grams does not merge them (Section~\ref{sec:fa}).

\begin{table}[t]
\centering\small
\setlength{\tabcolsep}{3pt}
\resizebox{\columnwidth}{!}{\begin{tabular}{@{}llll@{}}
\toprule
ID & Release & Shipped rule & Repeats \\
\midrule
HF3 & Transformers & $z>3$, $\gamma=0.25$ & counted \\
KGWX4 & KGW repo & $z>4$, $\gamma=0.25$, selfhash & once per 4-gram \\
MLKGW4 & MarkLLM & $z>4$, $\gamma=0.5$ & counted \\
MLUNI4 & MarkLLM & Unigram, $z>4$ & counted \\
UNI6 & Unigram repo & $z>6$, $\geq 200$ tokens & counted \\
MLEXP & MarkLLM & EXP, $p<10^{-4}$ & counted \\
MLSYN & MarkLLM & SynthID, mean $>0.52$ & masked \\
\bottomrule
\end{tabular}}
\caption{Shipped default rules (source lines in App.~\ref{app:releases}). ``Counted'': a repeated (context, token) pair is scored at each occurrence; ``masked'': repeated SynthID contexts are skipped, but the cutoff ignores length.}
\label{tab:releases}
\end{table}

\paragraph{The decision and the threat model.}
We study a school, course or platform that flags a submission, or labels a text as AI-generated, when the detector fires at its shipped cutoff. Two errors matter. A false alarm flags an honest writer. It can lead to an accusation if a school treats a flag as proof. A miss lets AI text through, either unchanged or after the editing a student might do: shortening it, pasting AI paragraphs into their own essay, paraphrasing it, or reformatting code. We do not study attackers who know the key or forge a watermark, and we test no hosted detection service.

%% file: sec/design.tex
\section{Measurement Design}
\label{sec:design}

\paragraph{Honest writing.}
We use pre-chatbot texts as proxies for honest work. The two primary populations resemble school submissions. \emph{Essays}: PERSUADE~2.0~\cite{crossley2024persuade} contains \cv{d.persuade.n} argumentative essays by U.S.\ students in grades 6 to 12 on \cv{d.persuade.prompts} assignments. It adds scores to the essays of PERSUADE~1.0, which formed the core of a Kaggle competition in the winter of 2021--2022. English-language learners wrote \cv{d.persuade.ELL} of the essays and other students \cv{d.persuade.nonELL}; \cv{d.persuade.unknown} essays have no label and count only in overall rates. \emph{Code}: we take \cv{d.codenet.n} accepted Python submissions to online judges from CodeNet~\cite{codenet2021}. They cover \cv{d.codenet.problems} problems, with at most one submission per user per problem and three per user overall, and were submitted no later than 2020. Five secondary populations cover other genres: \cv{d.ellipse.n} further learner essays from ELLIPSE~\cite{crossley2023ellipse}, Wikipedia articles from WikiText-103~\cite{wikitext2016}, Federal Register rule abstracts from 2018, arXiv abstracts from before 2021, and content-matched Europarl passages~\cite{koehn2005europarl} in six languages. The data are public, with research-compatible licences (Appendix~\ref{app:data}). We tokenize each text with the generator's tokenizer and score its first \cv{d.maxtok} tokens. We exclude texts shorter than \cv{d.mintok} tokens (\cv{d.codenet.excl} code submissions).

\paragraph{Detectors and keys.}
We run the seven shipped rules of Table~\ref{tab:releases} with each source's own scoring code, on the generator's tokenizer. The Unigram authors' script defaults to another model's tokenizer, so UNI6 is their decision rule ($z>6$, at least 200 tokens) applied to MarkLLM's Unigram green list, not their pipeline end to end; shorter texts count as not flagged. We pair each rule with the corrected test that already exists for it: the Three Bricks correction~\cite{fernandez2023threebricks} at the shipped rule's nominal level (prefix ``TB-''), the Unigram authors' unique-token threshold (UNIdyn), or the SynthID authors' exact frequentist test (SYNF, at $p<10^{-3}$). A deployer would choose its own key, so we also score each text under \cv{d.keys} keys (\cv{d.keys_exp} for EXP, whose scoring is costly). The key-averaged false-alarm rate gives equal weight to each study document and sampled key. Keys are the integers $1$ to \cv{d.keys}; the default key is reported separately. For key averaging we use fast re-implementations, which reproduce the releases exactly on the documents we checked (Section~\ref{sec:qualify}).

\paragraph{Watermarked text from the same tasks.}
To measure misses under the same conditions, we generate watermarked essays and programs for the same assignments and problems, with each release's own generation code. Qwen2.5-1.5B-Instruct~\cite{qwen25} writes essays from the PERSUADE assignment text, a grade, a stance and a target length, and Qwen2.5-Coder-1.5B-Instruct~\cite{qwen25coder} writes programs from the CodeNet problem statement (\cv{d.pos_per_genre} of each per release; same tokenizer; temperature $1.0$). Only generated tokens are scored. We keep programs that parse as Python but do not check that they solve the task. Appendix~\ref{app:flow} gives the settings and counts. We then edit the text the way a student might. We truncate it to the length of a random human submission for the same task (S1). We replace the leading paragraphs of a random human essay for the same assignment with AI paragraphs until AI text makes up at least a quarter (S2) or half (S3) of the tokens; whole paragraphs overshoot, so the mean AI share is \cv{p.HF3.e.S2.share}\% and \cv{p.HF3.e.S3.share}\%. We paraphrase it with the same model without a watermark (S4, \cv{d.para_n} per release). For code, we parse and unparse the program (S5), and also rename its identifiers (S6).

\paragraph{Reference model and tests.}
For each rule, we compare the observed flag count $O$ with $E_0=\sum_d P_0(\text{flag}\mid T_d)$, the flag count the rule's reference model predicts for the same documents. $P_0$ is the exact probability that the rule fires when the $T_d$ events it scores in document $d$ are independent draws: binomial green counts for KGW and Unigram rules (over unique tuples for the corrected tests), a gamma sum for EXP, and binomial g-values for SynthID. $O/E_0$ separates over-flagging caused by the text from approximation error of the cutoff. The reference model ignores two small effects: seed collisions between distinct contexts, and the fixed size of a green list, which makes counts over distinct tokens hypergeometric rather than binomial (a variance ratio above $0.993$ at our lengths). We test $O/E_0\le 1$ with a one-sided bootstrap over \cv{d.boot} document resamples, holding keys fixed, and apply Holm correction over the \cv{holm.p1.tests} pre-registered tests. As a further check we also resample whole problems or assignments (Appendix~\ref{app:robust}). We froze a pre-registration before running any detector on these data, and four amendments before the measurements they govern (Appendix~\ref{app:prereg}).

\paragraph{Qualifying the instrument.}
\label{sec:qualify}
Before measuring, we scored \cv{d.null_n} sequences of uniformly random tokens at each of two lengths ($200$ and $500$), where the reference model holds up to seed collisions. In \cv{g0.null.pass} of \cv{g0.null.total} rule-and-length cells, the 99\% Clopper--Pearson interval~\cite{clopper1934} of the observed flag rate contained the reference rate. At the code-like lengths of $60$ and $120$ tokens, where we also checked HF3-fix and the exploratory arm, \cv{g0s.pass} of \cv{g0s.cells} cells pass; the exception is MarkLLM's SynthID rule at $60$ tokens, which flags fewer texts than predicted (\cv{g0s.mlsyn60.O} vs.\ \cv{g0s.mlsyn60.E0}). These checks can reveal implementation errors at rates near $10^{-3}$; they cannot validate tails below about $10^{-4}$. Each shipped rule detected \cv{g0.pos.min_tpr}\% of the \cv{g0.pos.n} clean 300-token watermarked generations per family on generic prompts. Our key-averaging scorers matched the released code (\cv{g0.parity.mismatch} mismatches in \cv{g0.parity.checks} checks), and reruns were identical. On the \cv{g0.hf_noop.n} random sequences, the de-duplication switch of Transformers 5.15.0 returned the same counts as the default in \cv{g0.hf_noop.identical} cases. Release 5.19.0 with the switch off matched our counts, and with the switch on matched our unique-pair counts, with \cv{tf519.mismatch_uni} mismatches in \cv{tf519.n} documents.

%% file: sec/falsealarms.tex
\section{False Alarms on Honest Writing}
\label{sec:fa}

\input{sec/tab_fa}

Table~\ref{tab:fa} reports each rule's key-averaged false-alarm rate and observed-to-expected flag ratio on the two primary populations.

\paragraph{Shipped defaults over-flag honest code.}
We start with the \cvd{h.codenet.HF3.ka} contest submissions. Under a random key, the Transformers detector at its default cutoff flags \cv{h.codenet.HF3.ka}\% of them (95\% CI \cvlo{h.codenet.HF3.ka}--\cvhi{h.codenet.HF3.ka}). That is \cv{h.codenet.HF3.ratio} times what its reference model predicts. Under the default key it flags \cvn{h.codenet.HF3.def} of \cvd{h.codenet.HF3.def} submissions. Its cutoff corresponds to a Gaussian tail of \cv{h.codenet.HF3.nominal}\% of honest documents. The cutoff of MarkLLM's KGW rule corresponds to \cv{h.codenet.MLKGW4.nominal}\% of honest documents. It flags \cv{h.codenet.MLKGW4.ka}\% of the same submissions, \cv{h.codenet.MLKGW4.ratio} times its expectation. MarkLLM's Unigram rule flags \cv{h.codenet.MLUNI4.ka}\% of the submissions. The Unigram authors' own rule uses a cutoff of $z>6$, a nominal rate near one in a billion, and still flags \cv{h.codenet.UNI6.ka}\%. MarkLLM's EXP rule, with a nominal level of $10^{-4}$, flags \cv{h.codenet.MLEXP.ka}\% of the submissions, \cv{h.codenet.MLEXP.ratio} times its reference prediction. We pre-registered \cv{holm.p1.tests} tests (seven rules on two populations). After Holm correction, \cv{holm.p1.reject} of them show a significant excess: \cv{holm.p1.code} on code and \cv{holm.p1.essay} on essays. The exceptions are MarkLLM's SynthID rule, discussed below, and EXP on essays (\cv{h.persuade.MLEXP.ratio} times on few flags).

\paragraph{Essays: smaller excess and no clear learner penalty.}
On the \cvd{h.persuade.HF3.ka} student essays most of the same rules over-flag less; the KGW repository's rule, discussed below, is the exception. The Transformers rule flags \cv{h.persuade.HF3.ka}\% (\cv{h.persuade.HF3.ratio} times its expectation; \cvn{h.persuade.HF3.def} essays under the default key). MarkLLM's KGW rule flags \cv{h.persuade.MLKGW4.ka}\% of the essays and its Unigram rule \cv{h.persuade.MLUNI4.ka}\%. Consider a teacher who checks a class of \cv{d.class} honest essays with the Transformers default under one random key. If essays are independent given the key, the chance that at least one of the essays is flagged is \cv{r2.persuade.class30.mean}\% on average over keys, from \cv{r2.persuade.class30.min}\% to \cv{r2.persuade.class30.max}\% depending on the key. For \cv{d.class} honest programs it is \cv{r2.codenet.class30.mean}\% (\cv{r2.codenet.class30.min}\% to \cv{r2.codenet.class30.max}\%).

We expected English learners to bear more of these false alarms, as they do with classifier detectors~\cite{liang2023biased}. We do not see that penalty here. Under the Transformers rule, \cv{h.persuade.HF3.ELL.ka}\% of the \cvd{h.persuade.HF3.ELL.def} learner essays are flagged, and \cv{h.persuade.HF3.nonELL.ka}\% of the \cvd{h.persuade.HF3.nonELL.def} essays by their classmates (difference \cv{h.persuade.HF3.disp.diff} points, 95\% CI \cvlo{h.persuade.HF3.disp.diff} to \cvhi{h.persuade.HF3.disp.diff}). Under MarkLLM's Unigram rule, learner essays are flagged significantly \emph{less} often (\cv{h.persuade.MLUNI4.ELL.ka}\% vs.\ \cv{h.persuade.MLUNI4.nonELL.ka}\% of the same groups). Of the seven shipped rules, \cv{holm.p2.reject} show a learner difference that survives Holm correction: MarkLLM's Unigram rule and the KGW repository's rule. Both flag learners less (KGW repository: \cv{h.persuade.KGWX4.ELL.ka}\% vs.\ \cv{h.persuade.KGWX4.nonELL.ka}\% of the essays in each group). The last column of Table~\ref{tab:fa} lists the differences for each rule. Within assignments, averaged over the \cv{lr.HF3.prompts} assignments with at least 20 learner essays, the learner minus classmate difference under the Transformers rule is \cv{lr.HF3.within} points (95\% CI \cvlo{lr.HF3.within} to \cvhi{lr.HF3.within}, resampling assignments). The picture also holds within terciles of essay length (Appendix~\ref{app:robust}). A small learner excess is not ruled out by these intervals, but a large one is. Three rules show small positive learner differences that are not significant (Table~\ref{tab:fa}). These are U.S. school students, unlike the adult TOEFL writers of the classifier study.

\paragraph{Not the same writers each time.}
Changing the key changes which submissions are flagged. Under the Transformers rule, \cvn{h.codenet.HF3.anykey} of \cvd{h.codenet.HF3.anykey} code submissions (\cv{h.codenet.HF3.anykey}\%) are flagged under at least one of the \cv{d.keys} keys. None of them is flagged under half the keys or more (\cvn{h.codenet.HF3.persist} of \cvd{h.codenet.HF3.persist}), while the rate per key ranges from \cv{ks.codenet.HF3.min}\% to \cv{ks.codenet.HF3.max}\% of the submissions. A different key changes which honest writers are flagged and how many, but under each of the \cv{d.keys} keys some are.

\paragraph{False alarms rise with repetition.}
We measure each document's repetition share: the fraction of its (previous token, token) pairs that already occurred earlier in the same document, or of its tokens for the context-free Unigram rules. False alarms rise with it. Under the Transformers rule, code submissions in the lowest fifth of repetition share (mean \cv{m.codenet.HF3.q0.rep}\%) are flagged at \cv{m.codenet.HF3.q0.ka}\%. Of those in the highest fifth (mean \cv{m.codenet.HF3.q4.rep}\%), \cv{m.codenet.HF3.q4.ka}\% are flagged. Essays show the same gradient, from \cv{m.persuade.HF3.q0.ka}\% of essays in the lowest fifth to \cv{m.persuade.HF3.q4.ka}\% in the highest. Code repeats more than prose (mean share \cv{m.codenet.HF3.rep}\% vs.\ \cv{m.persuade.HF3.rep}\% for all essays), which is consistent with its higher false-alarm rate. Learners and their classmates repeat about equally (a mean share of \cv{m.persuade.HF3.repELL}\% vs.\ \cv{m.persuade.HF3.repnon}\% of pairs), which is consistent with their similar rates. We also fit a fractional logistic model of each labelled essay's flag rate. One standard deviation of repetition share raises the log-odds by \cv{m.persuade.HF3.coef} (95\% CI \cvlo{m.persuade.HF3.coef}--\cvhi{m.persuade.HF3.coef}), and the learner coefficient is slightly negative (\cv{m.persuade.HF3.coefELL}). Adding log length barely changes the repetition coefficient (\cv{r2.persuade.logit.rep_sd}; on code \cv{r2.codenet.logit.rep_sd}). The excess itself, $O/E_0$, also rises with repetition: from \cv{r2.codenet.HF3.oe.q0} to \cv{r2.codenet.HF3.oe.q4} times across code quintiles for the Transformers rule, and from \cv{r2.persuade.KGWX4.oe.q0} to \cv{r2.persuade.KGWX4.oe.q4} times across essay quintiles for the KGW repository's rule. The rise holds within each tercile of length for each shipped rule except MarkLLM's SynthID rule, which skips repeated contexts, and EXP on essays, which has few flags (Appendix~\ref{app:robust}). Task and genre also differ, so the relationship is an association.

\paragraph{Other honest text.}
False-alarm rates also vary across the secondary populations (Table~\ref{tab:secondary} in the appendix). The Transformers rule flags \cv{h.wiki.HF3.ka}\% of long Wikipedia articles, \cv{h.fedreg.HF3.ka}\% of regulatory abstracts, \cv{h.arxiv.HF3.ka}\% of scientific abstracts, and \cv{h.ep_en.HF3.ka}\% of English and \cv{h.ep_fi.HF3.ka}\% of Finnish Europarl passages. ELLIPSE learner essays are flagged more often than PERSUADE essays (Transformers rule: \cv{h.ellipse.HF3.ka}\% of \cvd{h.ellipse.HF3.ka}), but they also repeat more (mean share \cv{r2.ellipse.rep_mean}\% vs.\ \cv{r2.persuade.rep_mean}\%). Within ELLIPSE, the rank correlations between proficiency and an essay's key-averaged flag rate lie between \cv{sg.ellipse.minrho} and \cv{sg.ellipse.maxrho} across the shipped rules, a weak relation. The most negative is MarkLLM's SynthID rule (\cv{sg.ellipse.MLSYN.rho}), whose cutoff favours short texts; lower-proficiency essays are shorter (rank correlation of length and proficiency \cv{r2.ellipse.lenprof.rho}). With OPT's smaller vocabulary, the Transformers rule flags \cv{opt.codenet_opt.HF3.ka}\% of the same code, while its corrected test shows no significant excess.

\paragraph{A cutoff that ignores length.}
MarkLLM's SynthID rule matches its reference model on both populations: the model predicts the length effect, but that does not make the cutoff suitable. It flags \cv{h.codenet.MLSYN.ka}\% of code and \cv{h.persuade.MLSYN.ka}\% of essays. A fixed cutoff on the mean g-value admits more chance excursions in short texts, and code submissions are short (a median of \cv{d.codenet.medtok} tokens, against \cv{d.persuade.medtok} for essays). The SynthID authors' exact test at $p<10^{-3}$ flags \cv{h.codenet.SYNF.ka}\% of code.

\paragraph{A de-duplicated default that still over-flags.}
The original KGW repository's default rule counts each 4-gram once. Yet it flags \cv{h.persuade.KGWX4.ka}\% of essays, \cv{h.ellipse.KGWX4.ka}\% of the learner essays in ELLIPSE and \cv{h.codenet.KGWX4.ka}\% of code. These are \cv{h.persuade.KGWX4.ratio}, \cv{h.ellipse.KGWX4.ratio} and \cv{h.codenet.KGWX4.ratio} times its expectation. The cause is its seeding function. Distinct 4-grams that share their last token and the token with the smallest hash get the same seed, so their outcomes repeat even though the 4-grams differ. We pre-registered an exploratory arm after this result. It counts each distinct (seed, token) pair once instead, and flags \cv{h.persuade.TBKGWX4s.ka}\% of essays and \cv{h.codenet.TBKGWX4s.ka}\% of code over \cv{h.persuade.TBKGWX4s.keys} keys, and its excess is no longer significant, although with so few flags the interval is wide (upper bound \cvhi{h.persuade.TBKGWX4s.ratio} times on essays).

\paragraph{The existing fixes remove most of the excess.}
The corrected tests in the lower half of Table~\ref{tab:fa} show no significant excess over their reference models on either population, except the two Unigram tests. Absence of significance is not proof of calibration. Ratios below one, as for TB-HF3, show that the discrete exact tests are conservative, so corrected and shipped rules at the same nominal level differ in effective strictness. The repaired switch of Transformers 5.19 (HF3-fix) flags \cv{h.codenet.HF3fix.ka}\% of code submissions and \cv{h.persuade.HF3fix.ka}\% of essays, below its reference prediction. Scoring each (previous token, token) pair once with an exact test brings the Transformers rule from \cv{h.codenet.HF3.ka}\% to \cv{h.codenet.TBHF3.ka}\% of code submissions. The exception is Unigram, whose green list ignores context. Counting unique tokens still leaves an excess of \cv{h.codenet.TBMLUNI4.ratio} times on code, as Three Bricks observed for the context-free case~\cite{fernandez2023threebricks}.

\input{sec/tab_tpr}

%% file: sec/tab_fa.tex
\begin{table}[t]
\centering\small
\setlength{\tabcolsep}{2.2pt}
\resizebox{\columnwidth}{!}{%
\begin{tabular}{@{}lrrrrrr@{}}
\toprule
 & Nominal & \multicolumn{2}{c}{Essays} & \multicolumn{2}{c}{Code} & ELL$-$non \\
\cmidrule(lr){3-4}\cmidrule(lr){5-6}
Rule & \% & FPR \% & $O/E_0$ & FPR \% & $O/E_0$ & pp \\
\midrule
\multicolumn{7}{@{}l}{\emph{Shipped rules}} \\
HF3 & \cv{h.persuade.HF3.nominal} & \cv{h.persuade.HF3.ka} & \cv{h.persuade.HF3.ratio}$\times$ & \cv{h.codenet.HF3.ka} & \cv{h.codenet.HF3.ratio}$\times$ & \cv{h.persuade.HF3.disp.diff} \\
KGWX4 & \cv{h.persuade.KGWX4.nominal} & \cv{h.persuade.KGWX4.ka} & \cv{h.persuade.KGWX4.ratio}$\times$ & \cv{h.codenet.KGWX4.ka} & \cv{h.codenet.KGWX4.ratio}$\times$ & \cv{h.persuade.KGWX4.disp.diff} \\
MLKGW4 & \cv{h.persuade.MLKGW4.nominal} & \cv{h.persuade.MLKGW4.ka} & \cv{h.persuade.MLKGW4.ratio}$\times$ & \cv{h.codenet.MLKGW4.ka} & \cv{h.codenet.MLKGW4.ratio}$\times$ & \cv{h.persuade.MLKGW4.disp.diff} \\
MLUNI4 & \cv{h.persuade.MLUNI4.nominal} & \cv{h.persuade.MLUNI4.ka} & \cv{h.persuade.MLUNI4.ratio}$\times$ & \cv{h.codenet.MLUNI4.ka} & \cv{h.codenet.MLUNI4.ratio}$\times$ & \cv{h.persuade.MLUNI4.disp.diff} \\
UNI6 & $10^{-7}$ & \cv{h.persuade.UNI6.ka} & $>10^{5}\times$ & \cv{h.codenet.UNI6.ka} & $>10^{5}\times$ & \cv{h.persuade.UNI6.disp.diff} \\
MLEXP & \cv{h.persuade.MLEXP.nominal} & \cv{h.persuade.MLEXP.ka} & \cv{h.persuade.MLEXP.ratio}$\times$ & \cv{h.codenet.MLEXP.ka} & \cv{h.codenet.MLEXP.ratio}$\times$ & \cv{h.persuade.MLEXP.disp.diff} \\
MLSYN & -- & \cv{h.persuade.MLSYN.ka} & \cv{h.persuade.MLSYN.ratio}$\times$ & \cv{h.codenet.MLSYN.ka} & \cv{h.codenet.MLSYN.ratio}$\times$ & \cv{h.persuade.MLSYN.disp.diff} \\
\multicolumn{7}{@{}l}{\emph{Corrected rules}} \\
HF3-fix$^\ddagger$ & \cv{h.persuade.HF3fix.nominal} & \cv{h.persuade.HF3fix.ka} & \cv{h.persuade.HF3fix.ratio}$\times$ & \cv{h.codenet.HF3fix.ka} & \cv{h.codenet.HF3fix.ratio}$\times$ & -- \\
TB-HF3 & \cv{h.persuade.TBHF3.nominal} & \cv{h.persuade.TBHF3.ka} & \cv{h.persuade.TBHF3.ratio}$\times$ & \cv{h.codenet.TBHF3.ka} & \cv{h.codenet.TBHF3.ratio}$\times$ & \cv{h.persuade.TBHF3.disp.diff} \\
TB-KGWX4s$^\dagger$ & \cv{h.persuade.TBKGWX4s.nominal} & \cv{h.persuade.TBKGWX4s.ka} & \cv{h.persuade.TBKGWX4s.ratio}$\times$ & \cv{h.codenet.TBKGWX4s.ka} & \cv{h.codenet.TBKGWX4s.ratio}$\times$ & \cv{h.persuade.TBKGWX4s.disp.diff} \\
TB-MLKGW4 & \cv{h.persuade.TBMLKGW4.nominal} & \cv{h.persuade.TBMLKGW4.ka} & \cv{h.persuade.TBMLKGW4.ratio}$\times$ & \cv{h.codenet.TBMLKGW4.ka} & \cv{h.codenet.TBMLKGW4.ratio}$\times$ & \cv{h.persuade.TBMLKGW4.disp.diff} \\
UNIdyn & \cv{h.persuade.UNIdyn.nominal} & \cv{h.persuade.UNIdyn.ka} & \cv{h.persuade.UNIdyn.ratio}$\times$ & \cv{h.codenet.UNIdyn.ka} & \cv{h.codenet.UNIdyn.ratio}$\times$ & \cv{h.persuade.UNIdyn.disp.diff} \\
TB-MLUNI4 & \cv{h.persuade.TBMLUNI4.nominal} & \cv{h.persuade.TBMLUNI4.ka} & \cv{h.persuade.TBMLUNI4.ratio}$\times$ & \cv{h.codenet.TBMLUNI4.ka} & \cv{h.codenet.TBMLUNI4.ratio}$\times$ & \cv{h.persuade.TBMLUNI4.disp.diff} \\
TB-MLEXP & \cv{h.persuade.TBMLEXP.nominal} & \cv{h.persuade.TBMLEXP.ka} & \cv{h.persuade.TBMLEXP.ratio}$\times$ & \cv{h.codenet.TBMLEXP.ka} & \cv{h.codenet.TBMLEXP.ratio}$\times$ & \cv{h.persuade.TBMLEXP.disp.diff} \\
SYNF & \cv{h.persuade.SYNF.nominal} & \cv{h.persuade.SYNF.ka} & \cv{h.persuade.SYNF.ratio}$\times$ & \cv{h.codenet.SYNF.ka} & \cv{h.codenet.SYNF.ratio}$\times$ & \cv{h.persuade.SYNF.disp.diff} \\
SYNF4 & \cv{h.persuade.SYNF4.nominal} & \cv{h.persuade.SYNF4.ka} & \cv{h.persuade.SYNF4.ratio}$\times$ & \cv{h.codenet.SYNF4.ka} & \cv{h.codenet.SYNF4.ratio}$\times$ & \cv{h.persuade.SYNF4.disp.diff} \\
\bottomrule
\end{tabular}}
\caption{False alarms on honest writing, averaged over keys. FPR is the share of documents flagged, averaged over keys (essays: \cvd{h.persuade.HF3.ka} PERSUADE essays; code: \cvd{h.codenet.HF3.ka} CodeNet submissions). $O/E_0$ divides the number of observed flags by the number the reference model predicts for these same documents at their observed lengths. It does not use the nominal Gaussian tail as its denominator. The last column is the English-learner minus non-learner difference in essay FPR, in percentage points (\cvd{h.persuade.HF3.ELL.def} learner and \cvd{h.persuade.HF3.nonELL.def} non-learner essays). Rules use \cv{d.keys} keys; EXP rules and the exploratory arm use \cv{d.keys_exp}. $^\dagger$Exploratory arm, pre-registered after the KGWX4 result. $^\ddagger$Transformers 5.19 with the repaired de-duplication switch on ($z>3$ over unique pairs); post hoc.}
\label{tab:fa}
\end{table}

%% file: sec/tab_tpr.tex
\begin{table*}[t]
\centering\small
\begin{tabular}{@{}lrrrrrrrrr@{}}
\toprule
 & \multicolumn{5}{c}{Essays} & \multicolumn{4}{c}{Code} \\
\cmidrule(lr){2-6}\cmidrule(lr){7-10}
Rule & clean & length & S2 ($\geq$25\%) & S3 ($\geq$50\%) & paraphrase & clean & length & reformat & +rename \\
\midrule
\multicolumn{10}{@{}l}{\emph{Transformers}} \\
HF3 & \cv{p.HF3.e.S0} & \cv{p.HF3.e.S1} & \cv{p.HF3.e.S2} & \cv{p.HF3.e.S3} & \cv{p.HF3.e.S4} & \cv{p.HF3.c.S0} & \cv{p.HF3.c.S1} & \cv{p.HF3.c.S5} & \cv{p.HF3.c.S6} \\
TB-HF3 & \cv{p.TBHF3.e.S0} & \cv{p.TBHF3.e.S1} & \cv{p.TBHF3.e.S2} & \cv{p.TBHF3.e.S3} & \cv{p.TBHF3.e.S4} & \cv{p.TBHF3.c.S0} & \cv{p.TBHF3.c.S1} & \cv{p.TBHF3.c.S5} & \cv{p.TBHF3.c.S6} \\
\multicolumn{10}{@{}l}{\emph{KGW repo}} \\
KGWX4 & \cv{p.KGWX4.e.S0} & \cv{p.KGWX4.e.S1} & \cv{p.KGWX4.e.S2} & \cv{p.KGWX4.e.S3} & \cv{p.KGWX4.e.S4} & \cv{p.KGWX4.c.S0} & \cv{p.KGWX4.c.S1} & \cv{p.KGWX4.c.S5} & \cv{p.KGWX4.c.S6} \\
TB-KGWX4s$^\dagger$ & \cv{p.TBKGWX4s.e.S0} & \cv{p.TBKGWX4s.e.S1} & \cv{p.TBKGWX4s.e.S2} & \cv{p.TBKGWX4s.e.S3} & \cv{p.TBKGWX4s.e.S4} & \cv{p.TBKGWX4s.c.S0} & \cv{p.TBKGWX4s.c.S1} & \cv{p.TBKGWX4s.c.S5} & \cv{p.TBKGWX4s.c.S6} \\
\multicolumn{10}{@{}l}{\emph{MarkLLM KGW}} \\
MLKGW4 & \cv{p.MLKGW4.e.S0} & \cv{p.MLKGW4.e.S1} & \cv{p.MLKGW4.e.S2} & \cv{p.MLKGW4.e.S3} & \cv{p.MLKGW4.e.S4} & \cv{p.MLKGW4.c.S0} & \cv{p.MLKGW4.c.S1} & \cv{p.MLKGW4.c.S5} & \cv{p.MLKGW4.c.S6} \\
TB-MLKGW4 & \cv{p.TBMLKGW4.e.S0} & \cv{p.TBMLKGW4.e.S1} & \cv{p.TBMLKGW4.e.S2} & \cv{p.TBMLKGW4.e.S3} & \cv{p.TBMLKGW4.e.S4} & \cv{p.TBMLKGW4.c.S0} & \cv{p.TBMLKGW4.c.S1} & \cv{p.TBMLKGW4.c.S5} & \cv{p.TBMLKGW4.c.S6} \\
\multicolumn{10}{@{}l}{\emph{Unigram}} \\
MLUNI4 & \cv{p.MLUNI4.e.S0} & \cv{p.MLUNI4.e.S1} & \cv{p.MLUNI4.e.S2} & \cv{p.MLUNI4.e.S3} & \cv{p.MLUNI4.e.S4} & \cv{p.MLUNI4.c.S0} & \cv{p.MLUNI4.c.S1} & \cv{p.MLUNI4.c.S5} & \cv{p.MLUNI4.c.S6} \\
UNI6 & \cv{p.UNI6.e.S0} & \cv{p.UNI6.e.S1} & \cv{p.UNI6.e.S2} & \cv{p.UNI6.e.S3} & \cv{p.UNI6.e.S4} & \cv{p.UNI6.c.S0} & \cv{p.UNI6.c.S1} & \cv{p.UNI6.c.S5} & \cv{p.UNI6.c.S6} \\
UNIdyn & \cv{p.UNIdyn.e.S0} & \cv{p.UNIdyn.e.S1} & \cv{p.UNIdyn.e.S2} & \cv{p.UNIdyn.e.S3} & \cv{p.UNIdyn.e.S4} & \cv{p.UNIdyn.c.S0} & \cv{p.UNIdyn.c.S1} & \cv{p.UNIdyn.c.S5} & \cv{p.UNIdyn.c.S6} \\
TB-MLUNI4 & \cv{p.TBMLUNI4.e.S0} & \cv{p.TBMLUNI4.e.S1} & \cv{p.TBMLUNI4.e.S2} & \cv{p.TBMLUNI4.e.S3} & \cv{p.TBMLUNI4.e.S4} & \cv{p.TBMLUNI4.c.S0} & \cv{p.TBMLUNI4.c.S1} & \cv{p.TBMLUNI4.c.S5} & \cv{p.TBMLUNI4.c.S6} \\
\multicolumn{10}{@{}l}{\emph{EXP}} \\
MLEXP & \cv{p.MLEXP.e.S0} & \cv{p.MLEXP.e.S1} & \cv{p.MLEXP.e.S2} & \cv{p.MLEXP.e.S3} & \cv{p.MLEXP.e.S4} & \cv{p.MLEXP.c.S0} & \cv{p.MLEXP.c.S1} & \cv{p.MLEXP.c.S5} & \cv{p.MLEXP.c.S6} \\
TB-MLEXP & \cv{p.TBMLEXP.e.S0} & \cv{p.TBMLEXP.e.S1} & \cv{p.TBMLEXP.e.S2} & \cv{p.TBMLEXP.e.S3} & \cv{p.TBMLEXP.e.S4} & \cv{p.TBMLEXP.c.S0} & \cv{p.TBMLEXP.c.S1} & \cv{p.TBMLEXP.c.S5} & \cv{p.TBMLEXP.c.S6} \\
\multicolumn{10}{@{}l}{\emph{SynthID}} \\
MLSYN & \cv{p.MLSYN.e.S0} & \cv{p.MLSYN.e.S1} & \cv{p.MLSYN.e.S2} & \cv{p.MLSYN.e.S3} & \cv{p.MLSYN.e.S4} & \cv{p.MLSYN.c.S0} & \cv{p.MLSYN.c.S1} & \cv{p.MLSYN.c.S5} & \cv{p.MLSYN.c.S6} \\
SYNF & \cv{p.SYNF.e.S0} & \cv{p.SYNF.e.S1} & \cv{p.SYNF.e.S2} & \cv{p.SYNF.e.S3} & \cv{p.SYNF.e.S4} & \cv{p.SYNF.c.S0} & \cv{p.SYNF.c.S1} & \cv{p.SYNF.c.S5} & \cv{p.SYNF.c.S6} \\
\bottomrule
\end{tabular}
\caption{Detection rate (\%) of watermarked text at each rule's own cutoff, default key. Each family's rules score that family's generations: \cvd{p.HF3.e.S0} valid essays and \cvd{p.HF3.c.S0} valid programs for the Transformers family; Table~\ref{tab:flow} gives each family's counts. S2/S3: at least a quarter/half AI text (mean \cv{p.HF3.e.S2.share}\%/\cv{p.HF3.e.S3.share}\%); ``+rename'': renaming after reformatting. The denominator includes all texts scored in that cell, whether or not the clean version was flagged. Intervals are wide: e.g., HF3 on clean code \cv{p.HF3.c.S0}\% (95\% CI \cvlo{p.HF3.c.S0}--\cvhi{p.HF3.c.S0}).}
\label{tab:tpr}
\end{table*}

%% file: sec/misses.tex
\section{Misses and the Price of Correction}
\label{sec:misses}

Table~\ref{tab:tpr} reports detection on watermarked texts generated for the same tasks as the honest texts.

\paragraph{Detection on clean and edited essays.}
Each rule catches nearly all clean watermarked essays. Truncating an essay to the length of a human essay for the same assignment changes little for most rules (Transformers rule: \cv{p.HF3.e.S0}\% clean, \cv{p.HF3.e.S1}\% length-matched); the Unigram authors' rule, which needs 200 tokens, drops to \cv{p.UNI6.e.S1}\%. Mixing is harder. Of the S2 essays, whose AI share is at least a quarter, the Transformers rule catches \cv{p.HF3.e.S2}\% and MarkLLM's KGW rule \cv{p.MLKGW4.e.S2}\%. The EXP family holds up best, catching \cv{p.MLEXP.e.S2}\% of the mixed essays; since each family uses its own generation settings, such differences reflect the watermark and the test together. In our paraphrase arm, the same small model without a watermark removes nearly all detection (Transformers rule: \cvn{p.HF3.e.S4} of \cvd{p.HF3.e.S4}).

\paragraph{Detection on code.}
Code is low-entropy text, which plausibly leaves the generator little room to prefer green tokens; at temperature $0.7$ it falls further (App.~\ref{app:flow}). At its shipped cutoff, the Transformers rule catches \cv{p.HF3.c.S0}\% of clean watermarked programs, MarkLLM's KGW rule \cv{p.MLKGW4.c.S0}\% and EXP \cv{p.MLEXP.c.S0}\%. Reformatting a program (parse and unparse) lowers these rates (Transformers rule: \cv{p.HF3.c.S5}\% of the programs). After identifiers are also renamed, almost nothing is detected. Under the default key, the shipped Transformers rule flags \cv{h.codenet.HF3.def}\% of honest submissions and catches \cv{p.HF3.c.S0}\% of unedited watermarked ones. As a two-class illustration, suppose one submission in ten were watermarked AI output and the rest honest. Then \cv{ppv.HF3.c.pi10.honest}\% of the rule's flags would land on honest students; at one in a hundred, \cv{ppv.HF3.c.pi1.honest}\%.

\paragraph{Detection at the shipped nominal level.}
At the shipped nominal level, the corrected tests for the Transformers and EXP rules cost almost nothing on essays. The Three Bricks version of the Transformers rule catches \cv{p.TBHF3.e.S0}\% of clean essays and \cv{p.TBHF3.e.S2}\% of S2 essays, against \cv{p.HF3.e.S2}\% for the shipped rule, while its false alarms fall from \cv{h.persuade.HF3.ka}\% to \cv{h.persuade.TBHF3.ka}\%. Corrections that count far fewer events lose more: on S2 essays, MarkLLM's Unigram rule catches \cv{p.MLUNI4.e.S2}\% and its unique-token version \cv{p.TBMLUNI4.e.S2}\%. The loss is larger on code: detection of clean programs falls from \cv{p.HF3.c.S0}\% to \cv{p.TBHF3.c.S0}\% for the Transformers rule, and by \cv{loss.MLUNI4.code} points for MarkLLM's Unigram rule.

\paragraph{At a matched false-alarm rate.}
Matching false-alarm rates helps separate a weaker statistic from a stricter cutoff. We split the honest documents at random into halves, set each statistic's threshold under the default key so that it flags $1\%$ of the calibration half, and evaluate on the other half. On the \cvd{pm.HF3.c.S0.a2.fpr} held-out submissions the thresholds flag \cv{pm.TBHF3.c.S0.a2.fpr}\% (corrected) and \cv{pm.HF3.c.S0.a2.fpr}\% (shipped); the discrete exact statistic cannot hit $1\%$ exactly. At these near-matched rates, the corrected Transformers statistic catches \cv{pm.TBHF3.c.S0.a2}\% of clean watermarked programs (95\% CI \cvlo{pm.TBHF3.c.S0.a2}--\cvhi{pm.TBHF3.c.S0.a2}) and the shipped statistic \cv{pm.HF3.c.S0.a2}\% (\cvlo{pm.HF3.c.S0.a2}--\cvhi{pm.HF3.c.S0.a2}). Of the S2 essays, the two catch \cv{pm.TBHF3.e.S2.a2}\% and \cv{pm.HF3.e.S2.a2}\%. The intervals overlap, but in this comparison the corrected statistic is at least not clearly worse: the correction loses detection at the shipped level mainly because its effective cutoff is stricter. Thresholds for essay positives are calibrated on essays, so the shipped statistic at a $1\%$ essay false-alarm rate is slightly looser than $z>3$.

\paragraph{Choosing a rule.}
Table~\ref{tab:sens} in Appendix~\ref{app:sens} varies the corrected Transformers rule. We lower $\alpha$ from the shipped level of \cv{h.persuade.HF3.nominal}\% to $10^{-4}$. Key-averaged false alarms then fall to \cv{s.hf.a0.0001.m0.persuade.ka}\% of essays and \cv{s.hf.a0.0001.m0.codenet.ka}\% of code, and clean essays are still caught at \cv{s.hf.a0.0001.m0.e.S0}\%. This also lowers detection: \cv{s.hf.a0.0001.m0.e.S2}\% of S2 essays are caught, against \cv{p.HF3.e.S2}\% for the shipped rule, and \cv{s.hf.a0.0001.m0.c.S0}\% of clean programs. Abstaining on texts with fewer than \cv{d.minpairs} unique pairs removes most false alarms and most detection on code. For a decision that accuses a person, we would still use the de-duplicated exact test at $\alpha=10^{-4}$ or below, report how many texts were too short to decide, and not act on a flag on code alone: a missed watermark costs less than a false accusation.

%% file: sec/related.tex
\section{Related Work}
\label{sec:related}

\paragraph{False alarms of watermark detectors.}
The original KGW evaluation found at most one false positive per few hundred news texts at $z=4$~\cite{kirchenbauer2023}. Three Bricks showed that the $z$-test exceeds its nominal rate on Wikipedia and that scoring unique (context, token) tuples with exact $p$-values restores it, except at context width zero, where the corrected rate stays slightly underestimated~\cite{fernandez2023threebricks}. Cai et al.\ analyse pseudorandom collisions and confirm the de-duplication fix on C4~\cite{cai2025collision}. Signature filtering lists a higher false-positive rate for KGW on MBPP code than on C4 and shows that masking repeated contexts lowers detection on code~\cite{signature2026}. Calibration of exact tests has been checked on C4, ELI5 answers, chat replies and Wikipedia~\cite{prevalence2026,gof2025,publicdetect2026,automark2026}, and WaterBench reports true-negative rates on task sets that are English apart from one code task~\cite{tu2024waterbench}. A forensic study found few false positives on short paraphrased controls except for MarkLLM's SynthID detector~\cite{forensic2026}, and unwatermarked models that copy watermarked context can trigger detectors~\cite{inputrep2025}. These studies focus on a domain, benchmark or scheme. Unlike work deriving efficient tests~\cite{statframework2024}, we measure released defaults on submissions tied to a decision.

\paragraph{Detection in the classroom and fairness.}
An evaluation of classifier detectors found they were not reliable for academic use~\cite{weberwulff2023} and flag non-native English essays (TOEFL essays by adults) far more often than native ones~\cite{liang2023biased}, and a large study of academic manuscripts finds that detector scores depend on editing style~\cite{styleconfound2026}. A conformal framework studies watermark detection of AI-edited TOEFL and native essays~\cite{classroom2025}, and deployment papers urge audits by language, task and population~\cite{deploysok2026,diversestudents2026,whoflagged2026}. We compare learner groups on shared assignments.

\paragraph{Misses under transformation.}
Paraphrase, human rewriting, copy-paste mixing, translation and short length lower detection~\cite{kirchenbauer2024reliability,piet2023mmw,waterpark2024,mixed2024,humanedits2024,translation2024,steam2025,crosslingrobust2025}, and a code study found that semantics-preserving edits can weaken detection~\cite{suresh2024codewm}. Separate evaluations report differences across language families~\cite{crossling2026}. Code-specific schemes such as SWEET~\cite{lee2024sweet} and CodeIP~\cite{codeip2024} target low-entropy code; we test only general-purpose schemes. We test shipped cutoffs and measure both errors on the same tasks.

%% file: sec/conclusion.tex
\section{Conclusion}
\label{sec:conclusion}
A key-based detector can still over-flag. Most shipped rules count repeated token pairs and flag honest code, and to a lesser degree honest essays, above their own reference rates. In our U.S. school essays, learners were not flagged more often than classmates. Where corrections exist, they remove most of the excess at little cost on essays at the nominal level, and with our small generators no rule catches more than half of clean watermarked programs. Libraries should default to de-duplicated exact tests for green-list and EXP schemes despite the loss on code. Unigram and seed collisions need further work. Deployers should measure false alarms locally and treat a flag as a reason to review, not proof.

%% file: sec/limitations.tex
\section*{Limitations}
Our negatives are proxies for honest work, not certified authorship labels. Texts written before late 2022 are very unlikely to contain output of the watermarked models we test, but they are not a random sample of what a school or platform receives today. CodeNet contains contest solutions, not course assignments. Our problem-level resampling only partly addresses the duplication documented in code corpora~\cite{allamanis2019dup}. PERSUADE covers U.S.\ schools and uses the dataset creators' learner labels.

Our primary analysis uses one tokenizer family, with OPT as a single check. False-alarm rates depend on the tokenizer, and a deployer may change the cutoff or the key; averaging over keys does not tell us what would happen at an untested cutoff. We do not test any production or hosted detection service, so we make no claim about how a vendor's deployed detector behaves. A production presence audit asks a different question: whether a model marks its outputs when the auditor does not have the detection key~\cite{productionaudit2026}. We use known keys to flag whole documents. We do not identify a user across keys~\cite{multiuse2025} or estimate the watermarked share of a mixed document~\cite{proportion2025}.

Our watermarked positives come from two 1.5B-parameter open models sampled at temperature $1.0$ (with a check at $0.7$) on our own prompts. Larger or differently tuned models produce text with different entropy, and detection rates will differ. Our edits (truncation, paragraph mixing, paraphrase by the same small model, code reformatting and renaming) are simulations; we did not observe real students. We check that generated programs parse, not that they solve the task.

When few documents are flagged, the estimated rate has a wide interval. With a few thousand documents per population, we cannot rule out small inflations of rules whose nominal rate is below $10^{-4}$. Key averaging narrows the intervals but does not remove the dependence between keys that share one document.

%% file: sec/ethics.tex
\section*{Ethical Considerations}
The corpora are public and licensed for research (Appendix~\ref{app:data}); we collected no new data from people and did not contact anyone. PERSUADE and ELLIPSE carry demographic labels assigned by their creators; we use only the English-learner label and report group-level rates, not individual essays. We ran the detectors locally and tested no hosted service. Our finding that one library's de-duplication switch has no effect concerns public open-source code; we describe the cause so that maintainers and users can check it. The measurements show that shipped detectors can flag honest writing and that the false-alarm rate varies across populations. A flag alone should not be used to accuse a writer.

%% file: sec/appendix.tex
\input{sec/app_releases}

\section{Data, Licences and Eligibility}
\label{app:data}
\begin{table*}[t]
\centering\small
\resizebox{\textwidth}{!}{%
\begin{tabular}{@{}lrrll@{}}
\toprule
Population & Scored & Median tokens & Source & Licence \\
\midrule
PERSUADE 2.0 essays & \cv{d.persuade.n} & \cv{d.persuade.medtok} & PERSUADE 2.0 train and test~\cite{crossley2024persuade} & CC BY 4.0 \\
CodeNet Python submissions & \cv{d.codenet.n} & \cv{d.codenet.medtok} & CodeNet~\cite{codenet2021} (accepted, before 2021) & repository Apache-2.0 \\
ELLIPSE learner essays & \cv{d.ellipse.n} & \cv{d.ellipse.medtok} & ELLIPSE~\cite{crossley2023ellipse}, minus PERSUADE overlap & CC BY 4.0 \\
Wikipedia articles & \cv{d.wiki.n} & \cv{d.wiki.medtok} & WikiText-103 raw~\cite{wikitext2016}, detokenized & CC BY-SA 3.0 \\
Federal Register abstracts & \cv{d.fedreg.n} & \cv{d.fedreg.medtok} & Federal Register API, 2018 final rules & U.S.\ government work \\
arXiv abstracts & \cv{d.arxiv.n} & \cv{d.arxiv.medtok} & arXiv metadata, IDs 0704--2012 & CC0 1.0 \\
Europarl passages (each of six languages) & \cv{d.ep_en.n} & \cv{d.ep_en.medtok} (en) & Europarl~\cite{koehn2005europarl}, eight aligned sentences & no known restrictions \\
\bottomrule
\end{tabular}}
\caption{Human populations. Documents shorter than \cv{d.mintok} tokens are excluded; documents are scored on their first \cv{d.maxtok} tokens.}
\label{tab:data}
\end{table*}

We use the PERSUADE corpus label for learner status (\cv{d.persuade.ELL} learners, \cv{d.persuade.nonELL} non-learners, \cv{d.persuade.unknown} missing or blank); essays with a missing label count only in the overall rate. One essay identifier occurs in both the train and test files, and one WikiText article title occurs twice; we keep one copy of each. ELLIPSE essays whose first 300 characters match a PERSUADE essay (\cv{d.ellipse.overlap}) are removed. CodeNet keeps at most one submission per user per problem and three per user overall; \cv{d.codenet.excl} submissions shorter than \cv{d.mintok} tokens are excluded. Europarl passages are blocks of eight consecutive German--English sentence pairs whose English side occurs in every other language pair, so the six language versions carry the same content.

\section{Watermarked Text: Generation and Sample Flow}
\label{app:flow}
\input{sec/tab_flow}
Each family generates \cv{d.pos_per_genre} essays and \cv{d.pos_per_genre} programs with its own watermarking code and default strength: Transformers $\gamma=0.25$, bias $2.0$; KGW repository $\gamma=0.25$, $\delta=2.0$, selfhash; MarkLLM KGW and Unigram $\gamma=0.5$, $\delta=2.0$; EXP distortion-free with a four-token prefix; SynthID non-distortionary with 30 tournament layers and five-token contexts. Generation uses EXP through a logits processor that reproduces MarkLLM's sampling, with chat prompts that state the assignment or problem. Only generated tokens are scored. For code we take the first fenced block of the response; programs that do not parse as Python are excluded from all code cells. S1 truncates to the length of a random human text for the same task. S2 and S3 replace the leading paragraphs of a random human essay for the same assignment with AI paragraphs until AI tokens make up at least a quarter or a half of the essay; because whole paragraphs are replaced, the mean AI share is \cv{p.HF3.e.S2.share}\% in S2 and \cv{p.HF3.e.S3.share}\% in S3 (Transformers family). S5 parses and unparses a program; S6 also renames its local identifiers. Rates in Table~\ref{tab:tpr} are unconditional on the clean result. As a post hoc check of the sampling temperature, we regenerated the programs of two families at temperature $0.7$. Detection fell: the Transformers rule catches \cv{t07.HF3}\% of \cvd{t07.HF3} valid programs (TB-HF3 \cv{t07.TBHF3}\%) and MarkLLM's KGW rule \cv{t07.MLKGW4}\% of \cvd{t07.MLKGW4} (TB-MLKGW4 \cv{t07.TBMLKGW4}\%), against \cv{p.HF3.c.S0}\% and \cv{p.MLKGW4.c.S0}\% at temperature $1.0$.

\section{Additional Checks}
\label{app:robust}
\input{sec/tab_robust}
\input{sec/tab_rep}
We added these checks after the main analysis. Table~\ref{tab:rep} shows that the excess $O/E_0$ rises with repetition share for each shipped rule except MarkLLM's SynthID rule, also within terciles of length, apart from EXP on essays, where flags are few. Resampling whole assignments or problems (Table~\ref{tab:robust}) widens the intervals, and the shipped rules with significant document-level excess keep a lower bound above one on code. Within terciles of essay length, learners and their classmates are flagged at similar rates under the Transformers rule (\cv{lr.HF3.t0.ELL}\% vs.\ \cv{lr.HF3.t0.nonELL}\%, \cv{lr.HF3.t1.ELL}\% vs.\ \cv{lr.HF3.t1.nonELL}\%, \cv{lr.HF3.t2.ELL}\% vs.\ \cv{lr.HF3.t2.nonELL}\% of the essays in each tercile). Restricted to the \cv{opt.codenet_opt.HF3.n} CodeNet submissions that are eligible under both tokenizers (of \cv{opt.codenet_opt.HF3.nall} under OPT), the OPT results are those quoted in Section~\ref{sec:fa}.

\section{Sensitivity of the Corrected Rule}
\label{app:sens}
\input{sec/tab_sens}
Table~\ref{tab:sens} varies the significance level $\alpha$ of the de-duplicated Transformers test and a minimum number of unique pairs below which it abstains (abstentions count as not flagged). False-alarm rates are key-averaged over \cv{d.keys} keys; detection rates use the default key. At $\alpha=10^{-4}$ the essay rate rests on few flags, so its interval is wide relative to the estimate.

\section{Secondary Populations}
\label{app:secondary}
\input{sec/tab_secondary}
ELLIPSE learner essays are flagged more often than PERSUADE essays under most shipped rules, but not under the corrected TB-HF3; they differ from PERSUADE in prompts, length and repetition (Section~\ref{sec:fa}), so the difference cannot be attributed to learner status. The OPT tokenizer yields more tokens per program, so fewer CodeNet programs fall below the 30-token minimum; the OPT rows use only programs eligible under both tokenizers.

\section{Pre-registration and Amendments}
\label{app:prereg}
We froze the protocol (populations, rules, keys, metrics, primary tests with Holm correction, predictions and the outcome that would count against us) before running any detector on the study data, and recorded its SHA-256 hash (prefix \texttt{b6e5c2492db5b787}), which identifies the protocol we will release. Four amendments were frozen before the measurements they govern. The first records that the Transformers de-duplication switch is a no-op on a toy example, and defines the SynthID exact test on MarkLLM's g-values because the SynthID repository changed its keying. The second generates watermarked text in bfloat16. The third and fourth reduce the number of watermarked texts to \cv{d.pos_per_genre} essays and \cv{d.pos_per_genre} programs per release, because CPU generation was slower than planned. One exploratory arm (de-duplication of KGW seeds) was added after the KGW repository's default rule was seen to over-flag, and is labelled as such. The fixed Transformers switch (HF3-fix), the cluster resampling, the within-assignment and length-stratified learner contrasts, and the OPT intersection were added after review and are post hoc. Three pre-registered predictions failed: English learners were not flagged more than their classmates under the Transformers rule; MarkLLM's SynthID rule did not flag more essays than the SynthID authors' exact test at $p<10^{-3}$; and some rules we had counted as corrected were not calibrated on essays: the KGW repository's shipped 4-gram de-duplicated rule (KGWX4) and both unique-token Unigram tests. The later exploratory seed-level arm (TB-KGWX4s) shows no significant excess. The predictions that held were the large excess of MarkLLM's Unigram rule, the significant excess of the Transformers rule on both populations, the excess of MarkLLM's KGW rule on code, and the small loss in essay detection from the corrections, with larger losses on code.

%% file: sec/app_releases.tex
\section{Release Defaults and Source Lines}
\label{app:releases}
Table~\ref{tab:sources} identifies the release we ran and the lines that define each default. We checked those lines in the pinned commits.

\begin{table*}[t]
\centering\scriptsize
\begin{tabular}{@{}lp{0.27\textwidth}p{0.6\textwidth}@{}}
\toprule
ID & Release (version or commit) & Source of the shipped rule \\
\midrule
HF3 & Transformers 5.15.0, \texttt{WatermarkDetector} & \texttt{generation/watermarking.py}: \texttt{ignore\_repeated\_ngrams: bool = False} (l.~128), \texttt{z\_threshold: float = 3.0} (l.~194) \\
HF3 (switch) & same & l.~160: \texttt{collections.Counter(ngram\_tensors[batch\_idx])} counts tensors by identity \\
HF3-fix & Transformers 5.19.0 (Oct.\ 2026) & l.~162: \texttt{Counter(tuple(ngram) ...)}; default still \texttt{False}, $z>3$ \\
KGWX4-nd & lm-watermarking @8292251 & KGWX4 with \texttt{ignore\_repeated\_ngrams=False} (ablation) \\
KGWX4 & lm-watermarking @8292251 & \texttt{extended\_watermark\_processor.py}: \texttt{selfhash} (l.~38), \texttt{z\_threshold=4.0} (l.~219), \texttt{ignore\_repeated\_ngrams=True} (l.~221) \\
MLKGW4 & MarkLLM @8ba5d09 & \texttt{config/KGW.json}: \texttt{"z\_threshold": 4.0}; \texttt{watermark/kgw/kgw.py} l.~246 \\
MLUNI4 & MarkLLM @8ba5d09 & \texttt{config/Unigram.json}: \texttt{"z\_threshold": 4.0}; \texttt{watermark/unigram/unigram.py} l.~201 \\
UNI6 & Unigram-Watermark @b96cdb4 & \texttt{run\_detect.py}: \texttt{--threshold} default \texttt{6.0} (l.~51), \texttt{--test\_min\_tokens} default \texttt{200} (l.~54) \\
MLEXP & MarkLLM @8ba5d09 & \texttt{config/EXP.json}: \texttt{"threshold": 1e-4}; \texttt{watermark/exp/exp.py} l.~183 \\
MLSYN & MarkLLM @8ba5d09 & \texttt{config/SynthID.json}: \texttt{"threshold": 0.52}; \texttt{watermark/synthid/synthid.py} l.~565 \\
SYNF & synthid-text @6452fbb & \texttt{detector\_frequentist.py}: exact binomial $p$-value (mean scoring removed in commit 756448c), applied to MarkLLM g-values, $p<10^{-3}$ \\
SYNF4 & same & as SYNF at $p<10^{-4}$ \\
\bottomrule
\end{tabular}
\caption{Where each shipped rule is defined in the release we ran. A later Transformers fix (October 30, 2026) corrects the reported $p$-value; the flag decision, which thresholds $z$, is unaffected.}
\label{tab:sources}
\end{table*}

%% file: sec/tab_flow.tex
\begin{table}[h]
\centering\small
\setlength{\tabcolsep}{2.5pt}
\resizebox{\columnwidth}{!}{%
\begin{tabular}{@{}lrrrrrrr@{}}
\toprule
 & \multicolumn{5}{c}{Essays} & \multicolumn{2}{c}{Code} \\
\cmidrule(lr){2-6}\cmidrule(lr){7-8}
Family & gen. & valid & S2 & S3 & S4 & gen. & valid/S5/S6 \\
\midrule
Transformers & \cv{d.pos_per_genre} & \cvd{p.HF3.e.S0} & \cvd{p.HF3.e.S2} & \cvd{p.HF3.e.S3} & \cvd{p.HF3.e.S4} & \cv{d.pos_per_genre} & \cvd{p.HF3.c.S0} \\
KGW repo & \cv{d.pos_per_genre} & \cvd{p.KGWX4.e.S0} & \cvd{p.KGWX4.e.S2} & \cvd{p.KGWX4.e.S3} & \cvd{p.KGWX4.e.S4} & \cv{d.pos_per_genre} & \cvd{p.KGWX4.c.S0} \\
MarkLLM KGW & \cv{d.pos_per_genre} & \cvd{p.MLKGW4.e.S0} & \cvd{p.MLKGW4.e.S2} & \cvd{p.MLKGW4.e.S3} & \cvd{p.MLKGW4.e.S4} & \cv{d.pos_per_genre} & \cvd{p.MLKGW4.c.S0} \\
MarkLLM Unigram & \cv{d.pos_per_genre} & \cvd{p.MLUNI4.e.S0} & \cvd{p.MLUNI4.e.S2} & \cvd{p.MLUNI4.e.S3} & \cvd{p.MLUNI4.e.S4} & \cv{d.pos_per_genre} & \cvd{p.MLUNI4.c.S0} \\
MarkLLM EXP & \cv{d.pos_per_genre} & \cvd{p.MLEXP.e.S0} & \cvd{p.MLEXP.e.S2} & \cvd{p.MLEXP.e.S3} & \cvd{p.MLEXP.e.S4} & \cv{d.pos_per_genre} & \cvd{p.MLEXP.c.S0} \\
MarkLLM SynthID & \cv{d.pos_per_genre} & \cvd{p.MLSYN.e.S0} & \cvd{p.MLSYN.e.S2} & \cvd{p.MLSYN.e.S3} & \cvd{p.MLSYN.e.S4} & \cv{d.pos_per_genre} & \cvd{p.MLSYN.c.S0} \\
\bottomrule
\end{tabular}}
\caption{Watermarked texts per family: generated, valid (essays: non-empty; code: the extracted block parses as Python), and scored under each edit. S1 uses the valid set. S2/S3 exist only when the paired human essay has enough paragraphs; S4 paraphrases the first \cv{d.para_n} valid essays.}
\label{tab:flow}
\end{table}

%% file: sec/tab_robust.tex
\begin{table}[h]
\centering\small
\setlength{\tabcolsep}{3pt}
\resizebox{\columnwidth}{!}{%
\begin{tabular}{@{}lrlrl@{}}
\toprule
 & \multicolumn{2}{c}{Essays (by assignment)} & \multicolumn{2}{c}{Code (by problem)} \\
Rule & $O/E_0$ & 95\% CI & $O/E_0$ & 95\% CI \\
\midrule
HF3 & \cv{cl.persuade.HF3.ratio}$\times$ & [\cvlo{cl.persuade.HF3.ratio}, \cvhi{cl.persuade.HF3.ratio}] & \cv{cl.codenet.HF3.ratio}$\times$ & [\cvlo{cl.codenet.HF3.ratio}, \cvhi{cl.codenet.HF3.ratio}] \\
KGWX4 & \cv{cl.persuade.KGWX4.ratio}$\times$ & [\cvlo{cl.persuade.KGWX4.ratio}, \cvhi{cl.persuade.KGWX4.ratio}] & \cv{cl.codenet.KGWX4.ratio}$\times$ & [\cvlo{cl.codenet.KGWX4.ratio}, \cvhi{cl.codenet.KGWX4.ratio}] \\
MLKGW4 & \cv{cl.persuade.MLKGW4.ratio}$\times$ & [\cvlo{cl.persuade.MLKGW4.ratio}, \cvhi{cl.persuade.MLKGW4.ratio}] & \cv{cl.codenet.MLKGW4.ratio}$\times$ & [\cvlo{cl.codenet.MLKGW4.ratio}, \cvhi{cl.codenet.MLKGW4.ratio}] \\
MLUNI4 & \cv{cl.persuade.MLUNI4.ratio}$\times$ & [\cvlo{cl.persuade.MLUNI4.ratio}, \cvhi{cl.persuade.MLUNI4.ratio}] & \cv{cl.codenet.MLUNI4.ratio}$\times$ & [\cvlo{cl.codenet.MLUNI4.ratio}, \cvhi{cl.codenet.MLUNI4.ratio}] \\
UNI6 & $>10^{5}\times$ & $[>10^{5}]$ & $>10^{5}\times$ & $[>10^{5}]$ \\
MLEXP & \cv{cl.persuade.MLEXP.ratio}$\times$ & [\cvlo{cl.persuade.MLEXP.ratio}, \cvhi{cl.persuade.MLEXP.ratio}] & \cv{cl.codenet.MLEXP.ratio}$\times$ & [\cvlo{cl.codenet.MLEXP.ratio}, \cvhi{cl.codenet.MLEXP.ratio}] \\
MLSYN & \cv{cl.persuade.MLSYN.ratio}$\times$ & [\cvlo{cl.persuade.MLSYN.ratio}, \cvhi{cl.persuade.MLSYN.ratio}] & \cv{cl.codenet.MLSYN.ratio}$\times$ & [\cvlo{cl.codenet.MLSYN.ratio}, \cvhi{cl.codenet.MLSYN.ratio}] \\
TB-HF3 & \cv{cl.persuade.TBHF3.ratio}$\times$ & [\cvlo{cl.persuade.TBHF3.ratio}, \cvhi{cl.persuade.TBHF3.ratio}] & \cv{cl.codenet.TBHF3.ratio}$\times$ & [\cvlo{cl.codenet.TBHF3.ratio}, \cvhi{cl.codenet.TBHF3.ratio}] \\
\bottomrule
\end{tabular}}
\caption{Cluster bootstrap of $O/E_0$ (\cv{cl.persuade.HF3.clusters} assignments; \cv{cl.codenet.HF3.clusters} problems; 2,000 resamples of whole clusters).}
\label{tab:robust}
\end{table}

%% file: sec/tab_rep.tex
\begin{table}[h]
\centering\small
\setlength{\tabcolsep}{2pt}
\resizebox{\columnwidth}{!}{%
\begin{tabular}{@{}lrrcrrcrrc@{}}
\toprule
 & \multicolumn{3}{c}{PERSUADE} & \multicolumn{3}{c}{CodeNet} & \multicolumn{3}{c}{ELLIPSE} \\
\cmidrule(lr){2-4}\cmidrule(lr){5-7}\cmidrule(lr){8-10}
Rule & Q1 & Q5 & terc. & Q1 & Q5 & terc. & Q1 & Q5 & terc. \\
\midrule
HF3 & \cv{r2.persuade.HF3.oe.q0}$\times$ & \cv{r2.persuade.HF3.oe.q4}$\times$ & yes & \cv{r2.codenet.HF3.oe.q0}$\times$ & \cv{r2.codenet.HF3.oe.q4}$\times$ & yes & \cv{r2.ellipse.HF3.oe.q0}$\times$ & \cv{r2.ellipse.HF3.oe.q4}$\times$ & yes \\
KGWX4 & \cv{r2.persuade.KGWX4.oe.q0}$\times$ & \cv{r2.persuade.KGWX4.oe.q4}$\times$ & yes & \cv{r2.codenet.KGWX4.oe.q0}$\times$ & \cv{r2.codenet.KGWX4.oe.q4}$\times$ & yes & \cv{r2.ellipse.KGWX4.oe.q0}$\times$ & \cv{r2.ellipse.KGWX4.oe.q4}$\times$ & yes \\
MLKGW4 & \cv{r2.persuade.MLKGW4.oe.q0}$\times$ & \cv{r2.persuade.MLKGW4.oe.q4}$\times$ & yes & \cv{r2.codenet.MLKGW4.oe.q0}$\times$ & \cv{r2.codenet.MLKGW4.oe.q4}$\times$ & yes & \cv{r2.ellipse.MLKGW4.oe.q0}$\times$ & \cv{r2.ellipse.MLKGW4.oe.q4}$\times$ & yes \\
MLUNI4 & \cv{r2.persuade.MLUNI4.oe.q0}$\times$ & \cv{r2.persuade.MLUNI4.oe.q4}$\times$ & yes & \cv{r2.codenet.MLUNI4.oe.q0}$\times$ & \cv{r2.codenet.MLUNI4.oe.q4}$\times$ & yes & \cv{r2.ellipse.MLUNI4.oe.q0}$\times$ & \cv{r2.ellipse.MLUNI4.oe.q4}$\times$ & yes \\
UNI6 & $>10^{5}\times$ & $>10^{5}\times$ & yes & -- & $>10^{5}\times$ & yes & $>10^{5}\times$ & $>10^{5}\times$ & yes \\
MLEXP & \cv{r2.persuade.MLEXP.oe.q0}$\times$ & \cv{r2.persuade.MLEXP.oe.q4}$\times$ & no & \cv{r2.codenet.MLEXP.oe.q0}$\times$ & \cv{r2.codenet.MLEXP.oe.q4}$\times$ & yes & \cv{r2.ellipse.MLEXP.oe.q0}$\times$ & \cv{r2.ellipse.MLEXP.oe.q4}$\times$ & no \\
MLSYN & \cv{r2.persuade.MLSYN.oe.q0}$\times$ & \cv{r2.persuade.MLSYN.oe.q4}$\times$ & no & \cv{r2.codenet.MLSYN.oe.q0}$\times$ & \cv{r2.codenet.MLSYN.oe.q4}$\times$ & no & \cv{r2.ellipse.MLSYN.oe.q0}$\times$ & \cv{r2.ellipse.MLSYN.oe.q4}$\times$ & no \\
\bottomrule
\end{tabular}}
\caption{$O/E_0$ in the lowest (Q1) and highest (Q5) fifth of repetition share (token repetition for Unigram rules, pair repetition otherwise). ``terc.'' states whether Q5 exceeds Q1 in each length tercile.}
\label{tab:rep}
\end{table}

%% file: sec/tab_sens.tex
\begin{table}[t]
\centering\small
\setlength{\tabcolsep}{2.5pt}
\resizebox{\columnwidth}{!}{%
\begin{tabular}{@{}rrrrrrrrr@{}}
\toprule
 & & \multicolumn{2}{c}{FPR \%} & \multicolumn{3}{c}{Essays TPR \%} & \multicolumn{2}{c}{Code TPR \%} \\
\cmidrule(lr){3-4}\cmidrule(lr){5-7}\cmidrule(lr){8-9}
$\alpha$ & min & essays & code & clean & S2 & S3 & clean & len. \\
\midrule
$10^{-2}$ & 0 & \cv{s.hf.a0.01.m0.persuade.ka} & \cv{s.hf.a0.01.m0.codenet.ka} & \cv{s.hf.a0.01.m0.e.S0} & \cv{s.hf.a0.01.m0.e.S2} & \cv{s.hf.a0.01.m0.e.S3} & \cv{s.hf.a0.01.m0.c.S0} & \cv{s.hf.a0.01.m0.c.S1} \\
$10^{-2}$ & 200 & \cv{s.hf.a0.01.m200.persuade.ka} & \cv{s.hf.a0.01.m200.codenet.ka} & \cv{s.hf.a0.01.m200.e.S0} & \cv{s.hf.a0.01.m200.e.S2} & \cv{s.hf.a0.01.m200.e.S3} & \cv{s.hf.a0.01.m200.c.S0} & \cv{s.hf.a0.01.m200.c.S1} \\
$10^{-3}$ & 0 & \cv{s.hf.a0.001.m0.persuade.ka} & \cv{s.hf.a0.001.m0.codenet.ka} & \cv{s.hf.a0.001.m0.e.S0} & \cv{s.hf.a0.001.m0.e.S2} & \cv{s.hf.a0.001.m0.e.S3} & \cv{s.hf.a0.001.m0.c.S0} & \cv{s.hf.a0.001.m0.c.S1} \\
$10^{-3}$ & 200 & \cv{s.hf.a0.001.m200.persuade.ka} & \cv{s.hf.a0.001.m200.codenet.ka} & \cv{s.hf.a0.001.m200.e.S0} & \cv{s.hf.a0.001.m200.e.S2} & \cv{s.hf.a0.001.m200.e.S3} & \cv{s.hf.a0.001.m200.c.S0} & \cv{s.hf.a0.001.m200.c.S1} \\
$10^{-4}$ & 0 & \cv{s.hf.a0.0001.m0.persuade.ka} & \cv{s.hf.a0.0001.m0.codenet.ka} & \cv{s.hf.a0.0001.m0.e.S0} & \cv{s.hf.a0.0001.m0.e.S2} & \cv{s.hf.a0.0001.m0.e.S3} & \cv{s.hf.a0.0001.m0.c.S0} & \cv{s.hf.a0.0001.m0.c.S1} \\
$10^{-4}$ & 200 & \cv{s.hf.a0.0001.m200.persuade.ka} & \cv{s.hf.a0.0001.m200.codenet.ka} & \cv{s.hf.a0.0001.m200.e.S0} & \cv{s.hf.a0.0001.m200.e.S2} & \cv{s.hf.a0.0001.m200.e.S3} & \cv{s.hf.a0.0001.m200.c.S0} & \cv{s.hf.a0.0001.m200.c.S1} \\
$10^{-5}$ & 0 & \cv{s.hf.a1e5.m0.persuade.ka} & \cv{s.hf.a1e5.m0.codenet.ka} & \cv{s.hf.a1e5.m0.e.S0} & \cv{s.hf.a1e5.m0.e.S2} & \cv{s.hf.a1e5.m0.e.S3} & \cv{s.hf.a1e5.m0.c.S0} & \cv{s.hf.a1e5.m0.c.S1} \\
$10^{-5}$ & 200 & \cv{s.hf.a1e5.m200.persuade.ka} & \cv{s.hf.a1e5.m200.codenet.ka} & \cv{s.hf.a1e5.m200.e.S0} & \cv{s.hf.a1e5.m200.e.S2} & \cv{s.hf.a1e5.m200.e.S3} & \cv{s.hf.a1e5.m200.c.S0} & \cv{s.hf.a1e5.m200.c.S1} \\
\bottomrule
\end{tabular}}
\caption{Sensitivity of the corrected Transformers rule (unique pairs, exact test) to its level $\alpha$ and to a minimum number of unique scored pairs below which it abstains (``min''). FPR is key-averaged on the same \cvd{h.persuade.HF3.ka} essays and \cvd{h.codenet.HF3.ka} programs as Table~\ref{tab:fa}; TPR is the share of scored Transformers-family watermarked texts flagged in each cell (counts in Table~\ref{tab:flow}).}
\label{tab:sens}
\end{table}

%% file: sec/tab_secondary.tex
\begin{table*}[t]
\centering\small
\begin{tabular}{@{}lrrrrrrrr@{}}
\toprule
Population & $n$ & HF3 & KGWX4 & MLKGW4 & MLUNI4 & MLEXP & MLSYN & TB-HF3 \\
\midrule
PERSUADE essays & \cv{h.persuade.HF3.n} & \cv{h.persuade.HF3.ka} & \cv{h.persuade.KGWX4.ka} & \cv{h.persuade.MLKGW4.ka} & \cv{h.persuade.MLUNI4.ka} & \cv{h.persuade.MLEXP.ka} & \cv{h.persuade.MLSYN.ka} & \cv{h.persuade.TBHF3.ka} \\
ELLIPSE learner essays & \cv{h.ellipse.HF3.n} & \cv{h.ellipse.HF3.ka} & \cv{h.ellipse.KGWX4.ka} & \cv{h.ellipse.MLKGW4.ka} & \cv{h.ellipse.MLUNI4.ka} & \cv{h.ellipse.MLEXP.ka} & \cv{h.ellipse.MLSYN.ka} & \cv{h.ellipse.TBHF3.ka} \\
CodeNet code & \cv{h.codenet.HF3.n} & \cv{h.codenet.HF3.ka} & \cv{h.codenet.KGWX4.ka} & \cv{h.codenet.MLKGW4.ka} & \cv{h.codenet.MLUNI4.ka} & \cv{h.codenet.MLEXP.ka} & \cv{h.codenet.MLSYN.ka} & \cv{h.codenet.TBHF3.ka} \\
Wikipedia & \cv{h.wiki.HF3.n} & \cv{h.wiki.HF3.ka} & \cv{h.wiki.KGWX4.ka}$^*$ & \cv{h.wiki.MLKGW4.ka} & \cv{h.wiki.MLUNI4.ka} & \cv{h.wiki.MLEXP.ka} & \cv{h.wiki.MLSYN.ka} & \cv{h.wiki.TBHF3.ka} \\
Federal Register & \cv{h.fedreg.HF3.n} & \cv{h.fedreg.HF3.ka} & \cv{h.fedreg.KGWX4.ka}$^*$ & \cv{h.fedreg.MLKGW4.ka} & \cv{h.fedreg.MLUNI4.ka} & \cv{h.fedreg.MLEXP.ka} & \cv{h.fedreg.MLSYN.ka} & \cv{h.fedreg.TBHF3.ka} \\
arXiv abstracts & \cv{h.arxiv.HF3.n} & \cv{h.arxiv.HF3.ka} & \cv{h.arxiv.KGWX4.ka}$^*$ & \cv{h.arxiv.MLKGW4.ka} & \cv{h.arxiv.MLUNI4.ka} & \cv{h.arxiv.MLEXP.ka} & \cv{h.arxiv.MLSYN.ka} & \cv{h.arxiv.TBHF3.ka} \\
Europarl en & \cv{h.ep_en.HF3.n} & \cv{h.ep_en.HF3.ka} & \cv{h.ep_en.KGWX4.ka}$^*$ & \cv{h.ep_en.MLKGW4.ka} & \cv{h.ep_en.MLUNI4.ka} & \cv{h.ep_en.MLEXP.ka} & \cv{h.ep_en.MLSYN.ka} & \cv{h.ep_en.TBHF3.ka} \\
Europarl de & \cv{h.ep_de.HF3.n} & \cv{h.ep_de.HF3.ka} & \cv{h.ep_de.KGWX4.ka}$^*$ & \cv{h.ep_de.MLKGW4.ka} & \cv{h.ep_de.MLUNI4.ka} & \cv{h.ep_de.MLEXP.ka} & \cv{h.ep_de.MLSYN.ka} & \cv{h.ep_de.TBHF3.ka} \\
Europarl es & \cv{h.ep_es.HF3.n} & \cv{h.ep_es.HF3.ka} & \cv{h.ep_es.KGWX4.ka}$^*$ & \cv{h.ep_es.MLKGW4.ka} & \cv{h.ep_es.MLUNI4.ka} & \cv{h.ep_es.MLEXP.ka} & \cv{h.ep_es.MLSYN.ka} & \cv{h.ep_es.TBHF3.ka} \\
Europarl fi & \cv{h.ep_fi.HF3.n} & \cv{h.ep_fi.HF3.ka} & \cv{h.ep_fi.KGWX4.ka}$^*$ & \cv{h.ep_fi.MLKGW4.ka} & \cv{h.ep_fi.MLUNI4.ka} & \cv{h.ep_fi.MLEXP.ka} & \cv{h.ep_fi.MLSYN.ka} & \cv{h.ep_fi.TBHF3.ka} \\
Europarl fr & \cv{h.ep_fr.HF3.n} & \cv{h.ep_fr.HF3.ka} & \cv{h.ep_fr.KGWX4.ka}$^*$ & \cv{h.ep_fr.MLKGW4.ka} & \cv{h.ep_fr.MLUNI4.ka} & \cv{h.ep_fr.MLEXP.ka} & \cv{h.ep_fr.MLSYN.ka} & \cv{h.ep_fr.TBHF3.ka} \\
Europarl it & \cv{h.ep_it.HF3.n} & \cv{h.ep_it.HF3.ka} & \cv{h.ep_it.KGWX4.ka}$^*$ & \cv{h.ep_it.MLKGW4.ka} & \cv{h.ep_it.MLUNI4.ka} & \cv{h.ep_it.MLEXP.ka} & \cv{h.ep_it.MLSYN.ka} & \cv{h.ep_it.TBHF3.ka} \\
PERSUADE, OPT tokenizer & \cv{opt.persuade_opt.HF3.n} & \cv{opt.persuade_opt.HF3.ka} & -- & -- & \cv{opt.persuade_opt.MLUNI4.ka} & -- & -- & \cv{opt.persuade_opt.TBHF3.ka} \\
CodeNet, OPT tokenizer & \cv{opt.codenet_opt.HF3.n} & \cv{opt.codenet_opt.HF3.ka} & -- & -- & \cv{opt.codenet_opt.MLUNI4.ka} & -- & -- & \cv{opt.codenet_opt.TBHF3.ka} \\
\bottomrule
\end{tabular}
\caption{False-alarm rate (\%) of shipped rules and of the corrected Transformers rule (TB-HF3) on each population. Key-averaged over \cv{d.keys} keys (\cv{d.keys_exp} for MLEXP), except KGWX4 on Wikipedia, Federal Register, arXiv and Europarl ($^*$: default key only). The OPT rows re-tokenize, with the GPT-2 vocabulary of OPT-1.3b, the documents that are eligible under both tokenizers; only the rules that need no other model state are run there. ``--'': not run.}
\label{tab:secondary}
\end{table*}